%% file: arxiv.tex
\documentclass[preprint,3p,10pt,authoryear]{elsarticle}
\newif\ifanon\anonfalse
\input{preamble.tex}

\makeatletter   
\def\ps@pprintTitle{\let\@oddhead\@empty\let\@evenhead\@empty\def\@oddfoot{\hfil\thepage\hfil}\let\@evenfoot\@oddfoot}
\makeatother
\begin{document}
\input{frontmatter.tex}
\input{body.tex}

\end{document}

%% file: preamble.tex
\usepackage[utf8]{inputenc}
\usepackage[T1]{fontenc}
\usepackage{lmodern}
\usepackage{amsmath,amssymb,mathtools}
\usepackage{booktabs}
\usepackage{longtable}
\usepackage{etoolbox}
\makeatletter
\@ifclasswith{elsarticle}{review}{%
  \AtBeginEnvironment{table}{\linespread{1}\selectfont}%
  \newcommand{\longtabfont}{\linespread{1}\scriptsize}}%
 {\newcommand{\longtabfont}{\footnotesize}}
\makeatother
\makeatletter\newcommand{\rawinput}{\@@input}\makeatother
\usepackage{graphicx}
\usepackage{xcolor}
\usepackage{multirow}
\usepackage{enumitem}
\usepackage{microtype}
\usepackage{adjustbox}
\usepackage[section]{placeins}
\usepackage{needspace}
\usepackage{xspace}
\usepackage{url}
\usepackage[hidelinks]{hyperref}
\usepackage{orcidlink}
\DeclareRobustCommand{\orcid}[1]{\,\orcidlink{#1}}
\makeatletter
\gdef\emailauthor#1#2{\stepcounter{ead}%
     \g@addto@macro\@elseads{\raggedright%
      \let\corref\@gobble\let\orcid\@gobble\def\@@tmp{#1}%
      \eadsep{\ttfamily\expandafter\strip@prefix\meaning\@@tmp}
      (#2)\def\eadsep{\unskip,\space}}%
}
\makeatother
\usepackage[capitalise,noabbrev]{cleveref}
\crefformat{appendix}{#2#1#3}\Crefformat{appendix}{#2#1#3}
\hypersetup{colorlinks=true, linkcolor=[rgb]{0.1,0.25,0.6}, citecolor=[rgb]{0.1,0.25,0.6}, urlcolor=[rgb]{0.1,0.25,0.6}}
\setlist{itemsep=2pt, topsep=3pt}
\xspaceaddexceptions{\%}

\input{generated/numbers.tex}

\newcommand{\simclr}{SimCLR\xspace}
\newcommand{\simclrsub}{SimCLR-sub\xspace}
\newcommand{\supcon}{SupCon\xspace}
\newcommand{\union}{SupCon+U\xspace}
\newcommand{\lpall}{LP-50k\xspace}
\newcommand{\lpfive}{LP-5k\xspace}
\newcommand{\ftfive}{FT-5k\xspace}
\newcommand{\pt}{\,points\xspace}
\newcommand{\repo}{\ifanon\url{https://anonymous.4open.science} (anonymised for review)\else\url{https://github.com/MahmoudAlyosify1/scarce-labels-contrastive}\fi}
\newcommand{\papertitle}{Where Do Scarce Labels Belong?\\ Evaluating Contrastive Pretraining under\\
  Equal Compute and Realistic Label Budgets}
\AtBeginDocument{\hypersetup{pdftitle={Where Do Scarce Labels Belong? Evaluating Contrastive Pretraining under
  Equal Compute and Realistic Label Budgets}}}

%% file: generated/numbers.tex
\newcommand{\R}[1]{\ifcsname R@#1\endcsname\csname R@#1\endcsname\else\textbf{??}\fi}
\expandafter\def\csname R@bestknn:simclr\endcsname{90.4}
\expandafter\def\csname R@bestknn:simclr:E\endcsname{97,000}
\expandafter\def\csname R@bestknn:sub\endcsname{71.6}
\expandafter\def\csname R@bestknn:sub:E\endcsname{97,000}
\expandafter\def\csname R@bestknn:supcon\endcsname{82.0}
\expandafter\def\csname R@bestknn:supcon:E\endcsname{97,000}
\expandafter\def\csname R@bestknn:union\endcsname{86.7}
\expandafter\def\csname R@bestknn:union:E\endcsname{97,000}
\expandafter\def\csname R@byol_all_e100:cdnv_lab\endcsname{1.87}
\expandafter\def\csname R@byol_all_e100:cdnv_lab:n\endcsname{3}
\expandafter\def\csname R@byol_all_e100:cdnv_lab:pm\endcsname{1.87\,$\pm$\,0.02}
\expandafter\def\csname R@byol_all_e100:cdnv_rest\endcsname{1.85}
\expandafter\def\csname R@byol_all_e100:cdnv_rest:n\endcsname{3}
\expandafter\def\csname R@byol_all_e100:cdnv_rest:pm\endcsname{1.85\,$\pm$\,0.01}
\expandafter\def\csname R@byol_all_e100:cdnv_test\endcsname{1.86}
\expandafter\def\csname R@byol_all_e100:cdnv_test:n\endcsname{3}
\expandafter\def\csname R@byol_all_e100:cdnv_test:pm\endcsname{1.86\,$\pm$\,0.01}
\expandafter\def\csname R@byol_all_e100:cka_hist\endcsname{0.25}
\expandafter\def\csname R@byol_all_e100:cka_hist:n\endcsname{3}
\expandafter\def\csname R@byol_all_e100:cka_hist:pm\endcsname{0.25\,$\pm$\,0.00}
\expandafter\def\csname R@byol_all_e100:cka_label\endcsname{0.44}
\expandafter\def\csname R@byol_all_e100:cka_label:n\endcsname{3}
\expandafter\def\csname R@byol_all_e100:cka_label:pm\endcsname{0.44\,$\pm$\,0.01}
\expandafter\def\csname R@byol_all_e100:ft\endcsname{85.5}
\expandafter\def\csname R@byol_all_e100:ft:n\endcsname{3}
\expandafter\def\csname R@byol_all_e100:ft:pm\endcsname{85.5\,$\pm$\,0.2}
\expandafter\def\csname R@byol_all_e100:knn\endcsname{82.5}
\expandafter\def\csname R@byol_all_e100:knn:n\endcsname{3}
\expandafter\def\csname R@byol_all_e100:knn:pm\endcsname{82.5\,$\pm$\,0.4}
\expandafter\def\csname R@byol_all_e100:linear_acc_gray\endcsname{82.2}
\expandafter\def\csname R@byol_all_e100:linear_acc_gray:n\endcsname{3}
\expandafter\def\csname R@byol_all_e100:linear_acc_gray:pm\endcsname{82.2\,$\pm$\,0.7}
\expandafter\def\csname R@byol_all_e100:lp5\endcsname{83.0}
\expandafter\def\csname R@byol_all_e100:lp50\endcsname{86.2}
\expandafter\def\csname R@byol_all_e100:lp50:n\endcsname{3}
\expandafter\def\csname R@byol_all_e100:lp50:pm\endcsname{86.2\,$\pm$\,0.1}
\expandafter\def\csname R@byol_all_e100:lp5:n\endcsname{3}
\expandafter\def\csname R@byol_all_e100:lp5:pm\endcsname{83.0\,$\pm$\,0.4}
\expandafter\def\csname R@byol_all_e100:lp5_train\endcsname{89.2}
\expandafter\def\csname R@byol_all_e100:lp5_train:n\endcsname{3}
\expandafter\def\csname R@byol_all_e100:lp5_train:pm\endcsname{89.2\,$\pm$\,3.4}
\expandafter\def\csname R@byol_all_e100:seen_cdnv\endcsname{1.85}
\expandafter\def\csname R@byol_all_e100:seen_cdnv:n\endcsname{3}
\expandafter\def\csname R@byol_all_e100:seen_cdnv:pm\endcsname{1.85\,$\pm$\,0.01}
\expandafter\def\csname R@byol_all_e100:test_cdnv\endcsname{1.86}
\expandafter\def\csname R@byol_all_e100:test_cdnv:n\endcsname{3}
\expandafter\def\csname R@byol_all_e100:test_cdnv:pm\endcsname{1.86\,$\pm$\,0.01}
\expandafter\def\csname R@byol_all_e100:time\endcsname{22}
\expandafter\def\csname R@byol_all_e200:cdnv_lab\endcsname{2.09}
\expandafter\def\csname R@byol_all_e200:cdnv_lab:n\endcsname{3}
\expandafter\def\csname R@byol_all_e200:cdnv_lab:pm\endcsname{2.09\,$\pm$\,0.00}
\expandafter\def\csname R@byol_all_e200:cdnv_rest\endcsname{2.08}
\expandafter\def\csname R@byol_all_e200:cdnv_rest:n\endcsname{3}
\expandafter\def\csname R@byol_all_e200:cdnv_rest:pm\endcsname{2.08\,$\pm$\,0.02}
\expandafter\def\csname R@byol_all_e200:cdnv_test\endcsname{2.12}
\expandafter\def\csname R@byol_all_e200:cdnv_test:n\endcsname{3}
\expandafter\def\csname R@byol_all_e200:cdnv_test:pm\endcsname{2.12\,$\pm$\,0.02}
\expandafter\def\csname R@byol_all_e200:cka_hist\endcsname{0.21}
\expandafter\def\csname R@byol_all_e200:cka_hist:n\endcsname{3}
\expandafter\def\csname R@byol_all_e200:cka_hist:pm\endcsname{0.21\,$\pm$\,0.00}
\expandafter\def\csname R@byol_all_e200:cka_label\endcsname{0.49}
\expandafter\def\csname R@byol_all_e200:cka_label:n\endcsname{3}
\expandafter\def\csname R@byol_all_e200:cka_label:pm\endcsname{0.49\,$\pm$\,0.00}
\expandafter\def\csname R@byol_all_e200:fm\endcsname{92.3}
\expandafter\def\csname R@byol_all_e200:fm:n\endcsname{3}
\expandafter\def\csname R@byol_all_e200:fm:pm\endcsname{92.3\,$\pm$\,0.2}
\expandafter\def\csname R@byol_all_e200:ft\endcsname{86.7}
\expandafter\def\csname R@byol_all_e200:ft:n\endcsname{3}
\expandafter\def\csname R@byol_all_e200:ft:pm\endcsname{86.7\,$\pm$\,0.3}
\expandafter\def\csname R@byol_all_e200:ftd\endcsname{87.2}
\expandafter\def\csname R@byol_all_e200:ftd:n\endcsname{3}
\expandafter\def\csname R@byol_all_e200:ftd:pm\endcsname{87.2\,$\pm$\,0.6}
\expandafter\def\csname R@byol_all_e200:fto\endcsname{91.1}
\expandafter\def\csname R@byol_all_e200:fto0\endcsname{91.4}
\expandafter\def\csname R@byol_all_e200:fto0:n\endcsname{1}
\expandafter\def\csname R@byol_all_e200:fto0:pm\endcsname{91.4}
\expandafter\def\csname R@byol_all_e200:fto:n\endcsname{2}
\expandafter\def\csname R@byol_all_e200:fto:pm\endcsname{91.1\,$\pm$\,0.0}
\expandafter\def\csname R@byol_all_e200:fts\endcsname{91.3}
\expandafter\def\csname R@byol_all_e200:fts:n\endcsname{3}
\expandafter\def\csname R@byol_all_e200:fts:pm\endcsname{91.3\,$\pm$\,0.2}
\expandafter\def\csname R@byol_all_e200:ftt\endcsname{91.3}
\expandafter\def\csname R@byol_all_e200:ftt:n\endcsname{3}
\expandafter\def\csname R@byol_all_e200:ftt:pm\endcsname{91.3\,$\pm$\,0.2}
\expandafter\def\csname R@byol_all_e200:knn\endcsname{88.9}
\expandafter\def\csname R@byol_all_e200:knn:n\endcsname{3}
\expandafter\def\csname R@byol_all_e200:knn:pm\endcsname{88.9\,$\pm$\,0.3}
\expandafter\def\csname R@byol_all_e200:linear_acc_gray\endcsname{88.2}
\expandafter\def\csname R@byol_all_e200:linear_acc_gray:n\endcsname{3}
\expandafter\def\csname R@byol_all_e200:linear_acc_gray:pm\endcsname{88.2\,$\pm$\,0.3}
\expandafter\def\csname R@byol_all_e200:lp5\endcsname{88.8}
\expandafter\def\csname R@byol_all_e200:lp50\endcsname{90.7}
\expandafter\def\csname R@byol_all_e200:lp50:n\endcsname{3}
\expandafter\def\csname R@byol_all_e200:lp50:pm\endcsname{90.7\,$\pm$\,0.3}
\expandafter\def\csname R@byol_all_e200:lp5:n\endcsname{3}
\expandafter\def\csname R@byol_all_e200:lp5:pm\endcsname{88.8\,$\pm$\,0.4}
\expandafter\def\csname R@byol_all_e200:lp5_train\endcsname{94.6}
\expandafter\def\csname R@byol_all_e200:lp5_train:n\endcsname{3}
\expandafter\def\csname R@byol_all_e200:lp5_train:pm\endcsname{94.6\,$\pm$\,2.2}
\expandafter\def\csname R@byol_all_e200:seen_cdnv\endcsname{2.08}
\expandafter\def\csname R@byol_all_e200:seen_cdnv:n\endcsname{3}
\expandafter\def\csname R@byol_all_e200:seen_cdnv:pm\endcsname{2.08\,$\pm$\,0.01}
\expandafter\def\csname R@byol_all_e200:test_cdnv\endcsname{2.12}
\expandafter\def\csname R@byol_all_e200:test_cdnv:n\endcsname{3}
\expandafter\def\csname R@byol_all_e200:test_cdnv:pm\endcsname{2.12\,$\pm$\,0.02}
\expandafter\def\csname R@byol_all_e200:time\endcsname{64}
\expandafter\def\csname R@c100_simclr_all_e100:cdnv_lab\endcsname{1.29}
\expandafter\def\csname R@c100_simclr_all_e100:cdnv_lab:n\endcsname{3}
\expandafter\def\csname R@c100_simclr_all_e100:cdnv_lab:pm\endcsname{1.29\,$\pm$\,0.02}
\expandafter\def\csname R@c100_simclr_all_e100:cdnv_rest\endcsname{1.43}
\expandafter\def\csname R@c100_simclr_all_e100:cdnv_rest:n\endcsname{3}
\expandafter\def\csname R@c100_simclr_all_e100:cdnv_rest:pm\endcsname{1.43\,$\pm$\,0.00}
\expandafter\def\csname R@c100_simclr_all_e100:cdnv_test\endcsname{1.36}
\expandafter\def\csname R@c100_simclr_all_e100:cdnv_test:n\endcsname{3}
\expandafter\def\csname R@c100_simclr_all_e100:cdnv_test:pm\endcsname{1.36\,$\pm$\,0.00}
\expandafter\def\csname R@c100_simclr_all_e100:cka_hist\endcsname{0.22}
\expandafter\def\csname R@c100_simclr_all_e100:cka_hist:n\endcsname{3}
\expandafter\def\csname R@c100_simclr_all_e100:cka_hist:pm\endcsname{0.22\,$\pm$\,0.00}
\expandafter\def\csname R@c100_simclr_all_e100:cka_label\endcsname{0.17}
\expandafter\def\csname R@c100_simclr_all_e100:cka_label:n\endcsname{3}
\expandafter\def\csname R@c100_simclr_all_e100:cka_label:pm\endcsname{0.17\,$\pm$\,0.00}
\expandafter\def\csname R@c100_simclr_all_e100:ft\endcsname{50.7}
\expandafter\def\csname R@c100_simclr_all_e100:ft:n\endcsname{3}
\expandafter\def\csname R@c100_simclr_all_e100:ft:pm\endcsname{50.7\,$\pm$\,1.3}
\expandafter\def\csname R@c100_simclr_all_e100:knn\endcsname{42.5}
\expandafter\def\csname R@c100_simclr_all_e100:knn:n\endcsname{3}
\expandafter\def\csname R@c100_simclr_all_e100:knn:pm\endcsname{42.5\,$\pm$\,0.1}
\expandafter\def\csname R@c100_simclr_all_e100:linear_acc_gray\endcsname{50.8}
\expandafter\def\csname R@c100_simclr_all_e100:linear_acc_gray:n\endcsname{3}
\expandafter\def\csname R@c100_simclr_all_e100:linear_acc_gray:pm\endcsname{50.8\,$\pm$\,0.3}
\expandafter\def\csname R@c100_simclr_all_e100:lp5\endcsname{43.5}
\expandafter\def\csname R@c100_simclr_all_e100:lp50\endcsname{54.6}
\expandafter\def\csname R@c100_simclr_all_e100:lp50:n\endcsname{3}
\expandafter\def\csname R@c100_simclr_all_e100:lp50:pm\endcsname{54.6\,$\pm$\,0.4}
\expandafter\def\csname R@c100_simclr_all_e100:lp5:n\endcsname{3}
\expandafter\def\csname R@c100_simclr_all_e100:lp5:pm\endcsname{43.5\,$\pm$\,0.3}
\expandafter\def\csname R@c100_simclr_all_e100:lp5_train\endcsname{77.4}
\expandafter\def\csname R@c100_simclr_all_e100:lp5_train:n\endcsname{3}
\expandafter\def\csname R@c100_simclr_all_e100:lp5_train:pm\endcsname{77.4\,$\pm$\,19.6}
\expandafter\def\csname R@c100_simclr_all_e100:seen_cdnv\endcsname{1.43}
\expandafter\def\csname R@c100_simclr_all_e100:seen_cdnv:n\endcsname{3}
\expandafter\def\csname R@c100_simclr_all_e100:seen_cdnv:pm\endcsname{1.43\,$\pm$\,0.00}
\expandafter\def\csname R@c100_simclr_all_e100:test_cdnv\endcsname{1.36}
\expandafter\def\csname R@c100_simclr_all_e100:test_cdnv:n\endcsname{3}
\expandafter\def\csname R@c100_simclr_all_e100:test_cdnv:pm\endcsname{1.36\,$\pm$\,0.00}
\expandafter\def\csname R@c100_simclr_all_e100:time\endcsname{14}
\expandafter\def\csname R@c100_simclr_all_e200:cdnv_lab\endcsname{1.20}
\expandafter\def\csname R@c100_simclr_all_e200:cdnv_lab:n\endcsname{3}
\expandafter\def\csname R@c100_simclr_all_e200:cdnv_lab:pm\endcsname{1.20\,$\pm$\,0.03}
\expandafter\def\csname R@c100_simclr_all_e200:cdnv_rest\endcsname{1.33}
\expandafter\def\csname R@c100_simclr_all_e200:cdnv_rest:n\endcsname{3}
\expandafter\def\csname R@c100_simclr_all_e200:cdnv_rest:pm\endcsname{1.33\,$\pm$\,0.01}
\expandafter\def\csname R@c100_simclr_all_e200:cdnv_test\endcsname{1.31}
\expandafter\def\csname R@c100_simclr_all_e200:cdnv_test:n\endcsname{3}
\expandafter\def\csname R@c100_simclr_all_e200:cdnv_test:pm\endcsname{1.31\,$\pm$\,0.01}
\expandafter\def\csname R@c100_simclr_all_e200:cka_hist\endcsname{0.18}
\expandafter\def\csname R@c100_simclr_all_e200:cka_hist:n\endcsname{3}
\expandafter\def\csname R@c100_simclr_all_e200:cka_hist:pm\endcsname{0.18\,$\pm$\,0.00}
\expandafter\def\csname R@c100_simclr_all_e200:cka_label\endcsname{0.26}
\expandafter\def\csname R@c100_simclr_all_e200:cka_label:n\endcsname{3}
\expandafter\def\csname R@c100_simclr_all_e200:cka_label:pm\endcsname{0.26\,$\pm$\,0.00}
\expandafter\def\csname R@c100_simclr_all_e200:ft\endcsname{55.1}
\expandafter\def\csname R@c100_simclr_all_e200:ft:n\endcsname{3}
\expandafter\def\csname R@c100_simclr_all_e200:ft:pm\endcsname{55.1\,$\pm$\,0.8}
\expandafter\def\csname R@c100_simclr_all_e200:knn\endcsname{52.3}
\expandafter\def\csname R@c100_simclr_all_e200:knn:n\endcsname{3}
\expandafter\def\csname R@c100_simclr_all_e200:knn:pm\endcsname{52.3\,$\pm$\,0.3}
\expandafter\def\csname R@c100_simclr_all_e200:linear_acc_gray\endcsname{55.7}
\expandafter\def\csname R@c100_simclr_all_e200:linear_acc_gray:n\endcsname{3}
\expandafter\def\csname R@c100_simclr_all_e200:linear_acc_gray:pm\endcsname{55.7\,$\pm$\,0.2}
\expandafter\def\csname R@c100_simclr_all_e200:lp5\endcsname{51.0}
\expandafter\def\csname R@c100_simclr_all_e200:lp50\endcsname{59.5}
\expandafter\def\csname R@c100_simclr_all_e200:lp50:n\endcsname{3}
\expandafter\def\csname R@c100_simclr_all_e200:lp50:pm\endcsname{59.5\,$\pm$\,0.2}
\expandafter\def\csname R@c100_simclr_all_e200:lp5:n\endcsname{3}
\expandafter\def\csname R@c100_simclr_all_e200:lp5:pm\endcsname{51.0\,$\pm$\,0.4}
\expandafter\def\csname R@c100_simclr_all_e200:lp5_train\endcsname{80.4}
\expandafter\def\csname R@c100_simclr_all_e200:lp5_train:n\endcsname{3}
\expandafter\def\csname R@c100_simclr_all_e200:lp5_train:pm\endcsname{80.4\,$\pm$\,0.3}
\expandafter\def\csname R@c100_simclr_all_e200:seen_cdnv\endcsname{1.33}
\expandafter\def\csname R@c100_simclr_all_e200:seen_cdnv:n\endcsname{3}
\expandafter\def\csname R@c100_simclr_all_e200:seen_cdnv:pm\endcsname{1.33\,$\pm$\,0.01}
\expandafter\def\csname R@c100_simclr_all_e200:test_cdnv\endcsname{1.31}
\expandafter\def\csname R@c100_simclr_all_e200:test_cdnv:n\endcsname{3}
\expandafter\def\csname R@c100_simclr_all_e200:test_cdnv:pm\endcsname{1.31\,$\pm$\,0.01}
\expandafter\def\csname R@c100_simclr_all_e200:time\endcsname{52}
\expandafter\def\csname R@c100_simclr_sub_f0.1_e100:cdnv_lab\endcsname{2.19}
\expandafter\def\csname R@c100_simclr_sub_f0.1_e100:cdnv_lab:n\endcsname{3}
\expandafter\def\csname R@c100_simclr_sub_f0.1_e100:cdnv_lab:pm\endcsname{2.19\,$\pm$\,0.04}
\expandafter\def\csname R@c100_simclr_sub_f0.1_e100:cdnv_rest\endcsname{3.07}
\expandafter\def\csname R@c100_simclr_sub_f0.1_e100:cdnv_rest:n\endcsname{3}
\expandafter\def\csname R@c100_simclr_sub_f0.1_e100:cdnv_rest:pm\endcsname{3.07\,$\pm$\,0.03}
\expandafter\def\csname R@c100_simclr_sub_f0.1_e100:cdnv_test\endcsname{2.79}
\expandafter\def\csname R@c100_simclr_sub_f0.1_e100:cdnv_test:n\endcsname{3}
\expandafter\def\csname R@c100_simclr_sub_f0.1_e100:cdnv_test:pm\endcsname{2.79\,$\pm$\,0.04}
\expandafter\def\csname R@c100_simclr_sub_f0.1_e100:cka_hist\endcsname{0.14}
\expandafter\def\csname R@c100_simclr_sub_f0.1_e100:cka_hist:n\endcsname{3}
\expandafter\def\csname R@c100_simclr_sub_f0.1_e100:cka_hist:pm\endcsname{0.14\,$\pm$\,0.00}
\expandafter\def\csname R@c100_simclr_sub_f0.1_e100:cka_label\endcsname{0.16}
\expandafter\def\csname R@c100_simclr_sub_f0.1_e100:cka_label:n\endcsname{3}
\expandafter\def\csname R@c100_simclr_sub_f0.1_e100:cka_label:pm\endcsname{0.16\,$\pm$\,0.00}
\expandafter\def\csname R@c100_simclr_sub_f0.1_e100:ft\endcsname{42.6}
\expandafter\def\csname R@c100_simclr_sub_f0.1_e100:ft:n\endcsname{3}
\expandafter\def\csname R@c100_simclr_sub_f0.1_e100:ft:pm\endcsname{42.6\,$\pm$\,0.3}
\expandafter\def\csname R@c100_simclr_sub_f0.1_e100:heldout_cdnv\endcsname{3.07}
\expandafter\def\csname R@c100_simclr_sub_f0.1_e100:heldout_cdnv:n\endcsname{3}
\expandafter\def\csname R@c100_simclr_sub_f0.1_e100:heldout_cdnv:pm\endcsname{3.07\,$\pm$\,0.03}
\expandafter\def\csname R@c100_simclr_sub_f0.1_e100:knn\endcsname{37.0}
\expandafter\def\csname R@c100_simclr_sub_f0.1_e100:knn:n\endcsname{3}
\expandafter\def\csname R@c100_simclr_sub_f0.1_e100:knn:pm\endcsname{37.0\,$\pm$\,0.2}
\expandafter\def\csname R@c100_simclr_sub_f0.1_e100:linear_acc_gray\endcsname{41.5}
\expandafter\def\csname R@c100_simclr_sub_f0.1_e100:linear_acc_gray:n\endcsname{3}
\expandafter\def\csname R@c100_simclr_sub_f0.1_e100:linear_acc_gray:pm\endcsname{41.5\,$\pm$\,0.2}
\expandafter\def\csname R@c100_simclr_sub_f0.1_e100:lp5\endcsname{33.0}
\expandafter\def\csname R@c100_simclr_sub_f0.1_e100:lp50\endcsname{44.5}
\expandafter\def\csname R@c100_simclr_sub_f0.1_e100:lp50:n\endcsname{3}
\expandafter\def\csname R@c100_simclr_sub_f0.1_e100:lp50:pm\endcsname{44.5\,$\pm$\,0.2}
\expandafter\def\csname R@c100_simclr_sub_f0.1_e100:lp5:n\endcsname{3}
\expandafter\def\csname R@c100_simclr_sub_f0.1_e100:lp5:pm\endcsname{33.0\,$\pm$\,0.1}
\expandafter\def\csname R@c100_simclr_sub_f0.1_e100:lp5_train\endcsname{85.4}
\expandafter\def\csname R@c100_simclr_sub_f0.1_e100:lp5_train:n\endcsname{3}
\expandafter\def\csname R@c100_simclr_sub_f0.1_e100:lp5_train:pm\endcsname{85.4\,$\pm$\,0.3}
\expandafter\def\csname R@c100_simclr_sub_f0.1_e100:seen_cdnv\endcsname{2.19}
\expandafter\def\csname R@c100_simclr_sub_f0.1_e100:seen_cdnv:n\endcsname{3}
\expandafter\def\csname R@c100_simclr_sub_f0.1_e100:seen_cdnv:pm\endcsname{2.19\,$\pm$\,0.04}
\expandafter\def\csname R@c100_simclr_sub_f0.1_e100:test_cdnv\endcsname{2.79}
\expandafter\def\csname R@c100_simclr_sub_f0.1_e100:test_cdnv:n\endcsname{3}
\expandafter\def\csname R@c100_simclr_sub_f0.1_e100:test_cdnv:pm\endcsname{2.79\,$\pm$\,0.04}
\expandafter\def\csname R@c100_simclr_sub_f0.1_e100:time\endcsname{17}
\expandafter\def\csname R@c100_supcon_lab_f0.1_e100:cdnv_lab\endcsname{0.57}
\expandafter\def\csname R@c100_supcon_lab_f0.1_e100:cdnv_lab:n\endcsname{3}
\expandafter\def\csname R@c100_supcon_lab_f0.1_e100:cdnv_lab:pm\endcsname{0.57\,$\pm$\,0.01}
\expandafter\def\csname R@c100_supcon_lab_f0.1_e100:cdnv_rest\endcsname{3.00}
\expandafter\def\csname R@c100_supcon_lab_f0.1_e100:cdnv_rest:n\endcsname{3}
\expandafter\def\csname R@c100_supcon_lab_f0.1_e100:cdnv_rest:pm\endcsname{3.00\,$\pm$\,0.03}
\expandafter\def\csname R@c100_supcon_lab_f0.1_e100:cdnv_test\endcsname{2.76}
\expandafter\def\csname R@c100_supcon_lab_f0.1_e100:cdnv_test:n\endcsname{3}
\expandafter\def\csname R@c100_supcon_lab_f0.1_e100:cdnv_test:pm\endcsname{2.76\,$\pm$\,0.04}
\expandafter\def\csname R@c100_supcon_lab_f0.1_e100:cka_hist\endcsname{0.11}
\expandafter\def\csname R@c100_supcon_lab_f0.1_e100:cka_hist:n\endcsname{3}
\expandafter\def\csname R@c100_supcon_lab_f0.1_e100:cka_hist:pm\endcsname{0.11\,$\pm$\,0.00}
\expandafter\def\csname R@c100_supcon_lab_f0.1_e100:cka_label\endcsname{0.18}
\expandafter\def\csname R@c100_supcon_lab_f0.1_e100:cka_label:n\endcsname{3}
\expandafter\def\csname R@c100_supcon_lab_f0.1_e100:cka_label:pm\endcsname{0.18\,$\pm$\,0.00}
\expandafter\def\csname R@c100_supcon_lab_f0.1_e100:ft\endcsname{44.4}
\expandafter\def\csname R@c100_supcon_lab_f0.1_e100:ft:n\endcsname{3}
\expandafter\def\csname R@c100_supcon_lab_f0.1_e100:ft:pm\endcsname{44.4\,$\pm$\,0.6}
\expandafter\def\csname R@c100_supcon_lab_f0.1_e100:heldout_cdnv\endcsname{3.00}
\expandafter\def\csname R@c100_supcon_lab_f0.1_e100:heldout_cdnv:n\endcsname{3}
\expandafter\def\csname R@c100_supcon_lab_f0.1_e100:heldout_cdnv:pm\endcsname{3.00\,$\pm$\,0.03}
\expandafter\def\csname R@c100_supcon_lab_f0.1_e100:knn\endcsname{48.7}
\expandafter\def\csname R@c100_supcon_lab_f0.1_e100:knn:n\endcsname{3}
\expandafter\def\csname R@c100_supcon_lab_f0.1_e100:knn:pm\endcsname{48.7\,$\pm$\,0.6}
\expandafter\def\csname R@c100_supcon_lab_f0.1_e100:linear_acc_gray\endcsname{46.8}
\expandafter\def\csname R@c100_supcon_lab_f0.1_e100:linear_acc_gray:n\endcsname{3}
\expandafter\def\csname R@c100_supcon_lab_f0.1_e100:linear_acc_gray:pm\endcsname{46.8\,$\pm$\,0.3}
\expandafter\def\csname R@c100_supcon_lab_f0.1_e100:lp5\endcsname{41.8}
\expandafter\def\csname R@c100_supcon_lab_f0.1_e100:lp50\endcsname{51.0}
\expandafter\def\csname R@c100_supcon_lab_f0.1_e100:lp50:n\endcsname{3}
\expandafter\def\csname R@c100_supcon_lab_f0.1_e100:lp50:pm\endcsname{51.0\,$\pm$\,0.7}
\expandafter\def\csname R@c100_supcon_lab_f0.1_e100:lp5:n\endcsname{3}
\expandafter\def\csname R@c100_supcon_lab_f0.1_e100:lp5:pm\endcsname{41.8\,$\pm$\,0.8}
\expandafter\def\csname R@c100_supcon_lab_f0.1_e100:lp5_train\endcsname{100.0}
\expandafter\def\csname R@c100_supcon_lab_f0.1_e100:lp5_train:n\endcsname{3}
\expandafter\def\csname R@c100_supcon_lab_f0.1_e100:lp5_train:pm\endcsname{100.0\,$\pm$\,0.0}
\expandafter\def\csname R@c100_supcon_lab_f0.1_e100:seen_cdnv\endcsname{0.57}
\expandafter\def\csname R@c100_supcon_lab_f0.1_e100:seen_cdnv:n\endcsname{3}
\expandafter\def\csname R@c100_supcon_lab_f0.1_e100:seen_cdnv:pm\endcsname{0.57\,$\pm$\,0.01}
\expandafter\def\csname R@c100_supcon_lab_f0.1_e100:test_cdnv\endcsname{2.76}
\expandafter\def\csname R@c100_supcon_lab_f0.1_e100:test_cdnv:n\endcsname{3}
\expandafter\def\csname R@c100_supcon_lab_f0.1_e100:test_cdnv:pm\endcsname{2.76\,$\pm$\,0.04}
\expandafter\def\csname R@c100_supcon_lab_f0.1_e100:time\endcsname{14}
\expandafter\def\csname R@c100_supcon_lab_f0.1_e200:cdnv_lab\endcsname{0.58}
\expandafter\def\csname R@c100_supcon_lab_f0.1_e200:cdnv_lab:n\endcsname{3}
\expandafter\def\csname R@c100_supcon_lab_f0.1_e200:cdnv_lab:pm\endcsname{0.58\,$\pm$\,0.03}
\expandafter\def\csname R@c100_supcon_lab_f0.1_e200:cdnv_rest\endcsname{3.60}
\expandafter\def\csname R@c100_supcon_lab_f0.1_e200:cdnv_rest:n\endcsname{3}
\expandafter\def\csname R@c100_supcon_lab_f0.1_e200:cdnv_rest:pm\endcsname{3.60\,$\pm$\,0.04}
\expandafter\def\csname R@c100_supcon_lab_f0.1_e200:cdnv_test\endcsname{3.29}
\expandafter\def\csname R@c100_supcon_lab_f0.1_e200:cdnv_test:n\endcsname{3}
\expandafter\def\csname R@c100_supcon_lab_f0.1_e200:cdnv_test:pm\endcsname{3.29\,$\pm$\,0.06}
\expandafter\def\csname R@c100_supcon_lab_f0.1_e200:cka_hist\endcsname{0.10}
\expandafter\def\csname R@c100_supcon_lab_f0.1_e200:cka_hist:n\endcsname{3}
\expandafter\def\csname R@c100_supcon_lab_f0.1_e200:cka_hist:pm\endcsname{0.10\,$\pm$\,0.01}
\expandafter\def\csname R@c100_supcon_lab_f0.1_e200:cka_label\endcsname{0.16}
\expandafter\def\csname R@c100_supcon_lab_f0.1_e200:cka_label:n\endcsname{3}
\expandafter\def\csname R@c100_supcon_lab_f0.1_e200:cka_label:pm\endcsname{0.16\,$\pm$\,0.01}
\expandafter\def\csname R@c100_supcon_lab_f0.1_e200:ft\endcsname{43.0}
\expandafter\def\csname R@c100_supcon_lab_f0.1_e200:ft:n\endcsname{3}
\expandafter\def\csname R@c100_supcon_lab_f0.1_e200:ft:pm\endcsname{43.0\,$\pm$\,0.7}
\expandafter\def\csname R@c100_supcon_lab_f0.1_e200:heldout_cdnv\endcsname{3.60}
\expandafter\def\csname R@c100_supcon_lab_f0.1_e200:heldout_cdnv:n\endcsname{3}
\expandafter\def\csname R@c100_supcon_lab_f0.1_e200:heldout_cdnv:pm\endcsname{3.60\,$\pm$\,0.04}
\expandafter\def\csname R@c100_supcon_lab_f0.1_e200:knn\endcsname{48.0}
\expandafter\def\csname R@c100_supcon_lab_f0.1_e200:knn:n\endcsname{3}
\expandafter\def\csname R@c100_supcon_lab_f0.1_e200:knn:pm\endcsname{48.0\,$\pm$\,0.5}
\expandafter\def\csname R@c100_supcon_lab_f0.1_e200:linear_acc_gray\endcsname{46.4}
\expandafter\def\csname R@c100_supcon_lab_f0.1_e200:linear_acc_gray:n\endcsname{3}
\expandafter\def\csname R@c100_supcon_lab_f0.1_e200:linear_acc_gray:pm\endcsname{46.4\,$\pm$\,0.1}
\expandafter\def\csname R@c100_supcon_lab_f0.1_e200:lp5\endcsname{40.3}
\expandafter\def\csname R@c100_supcon_lab_f0.1_e200:lp50\endcsname{50.2}
\expandafter\def\csname R@c100_supcon_lab_f0.1_e200:lp50:n\endcsname{3}
\expandafter\def\csname R@c100_supcon_lab_f0.1_e200:lp50:pm\endcsname{50.2\,$\pm$\,0.2}
\expandafter\def\csname R@c100_supcon_lab_f0.1_e200:lp5:n\endcsname{3}
\expandafter\def\csname R@c100_supcon_lab_f0.1_e200:lp5:pm\endcsname{40.3\,$\pm$\,0.5}
\expandafter\def\csname R@c100_supcon_lab_f0.1_e200:lp5_train\endcsname{100.0}
\expandafter\def\csname R@c100_supcon_lab_f0.1_e200:lp5_train:n\endcsname{3}
\expandafter\def\csname R@c100_supcon_lab_f0.1_e200:lp5_train:pm\endcsname{100.0\,$\pm$\,0.0}
\expandafter\def\csname R@c100_supcon_lab_f0.1_e200:seen_cdnv\endcsname{0.58}
\expandafter\def\csname R@c100_supcon_lab_f0.1_e200:seen_cdnv:n\endcsname{3}
\expandafter\def\csname R@c100_supcon_lab_f0.1_e200:seen_cdnv:pm\endcsname{0.58\,$\pm$\,0.03}
\expandafter\def\csname R@c100_supcon_lab_f0.1_e200:test_cdnv\endcsname{3.29}
\expandafter\def\csname R@c100_supcon_lab_f0.1_e200:test_cdnv:n\endcsname{3}
\expandafter\def\csname R@c100_supcon_lab_f0.1_e200:test_cdnv:pm\endcsname{3.29\,$\pm$\,0.06}
\expandafter\def\csname R@c100_supcon_lab_f0.1_e200:time\endcsname{52}
\expandafter\def\csname R@c100_union_f0.1_e100:cdnv_lab\endcsname{0.47}
\expandafter\def\csname R@c100_union_f0.1_e100:cdnv_lab:n\endcsname{3}
\expandafter\def\csname R@c100_union_f0.1_e100:cdnv_lab:pm\endcsname{0.47\,$\pm$\,0.02}
\expandafter\def\csname R@c100_union_f0.1_e100:cdnv_rest\endcsname{2.05}
\expandafter\def\csname R@c100_union_f0.1_e100:cdnv_rest:n\endcsname{3}
\expandafter\def\csname R@c100_union_f0.1_e100:cdnv_rest:pm\endcsname{2.05\,$\pm$\,0.03}
\expandafter\def\csname R@c100_union_f0.1_e100:cdnv_test\endcsname{1.92}
\expandafter\def\csname R@c100_union_f0.1_e100:cdnv_test:n\endcsname{3}
\expandafter\def\csname R@c100_union_f0.1_e100:cdnv_test:pm\endcsname{1.92\,$\pm$\,0.03}
\expandafter\def\csname R@c100_union_f0.1_e100:cka_hist\endcsname{0.16}
\expandafter\def\csname R@c100_union_f0.1_e100:cka_hist:n\endcsname{3}
\expandafter\def\csname R@c100_union_f0.1_e100:cka_hist:pm\endcsname{0.16\,$\pm$\,0.00}
\expandafter\def\csname R@c100_union_f0.1_e100:cka_label\endcsname{0.20}
\expandafter\def\csname R@c100_union_f0.1_e100:cka_label:n\endcsname{3}
\expandafter\def\csname R@c100_union_f0.1_e100:cka_label:pm\endcsname{0.20\,$\pm$\,0.00}
\expandafter\def\csname R@c100_union_f0.1_e100:ft\endcsname{47.7}
\expandafter\def\csname R@c100_union_f0.1_e100:ft:n\endcsname{3}
\expandafter\def\csname R@c100_union_f0.1_e100:ft:pm\endcsname{47.7\,$\pm$\,1.1}
\expandafter\def\csname R@c100_union_f0.1_e100:knn\endcsname{51.8}
\expandafter\def\csname R@c100_union_f0.1_e100:knn:n\endcsname{3}
\expandafter\def\csname R@c100_union_f0.1_e100:knn:pm\endcsname{51.8\,$\pm$\,0.2}
\expandafter\def\csname R@c100_union_f0.1_e100:linear_acc_gray\endcsname{51.9}
\expandafter\def\csname R@c100_union_f0.1_e100:linear_acc_gray:n\endcsname{3}
\expandafter\def\csname R@c100_union_f0.1_e100:linear_acc_gray:pm\endcsname{51.9\,$\pm$\,0.5}
\expandafter\def\csname R@c100_union_f0.1_e100:lp5\endcsname{44.9}
\expandafter\def\csname R@c100_union_f0.1_e100:lp50\endcsname{56.1}
\expandafter\def\csname R@c100_union_f0.1_e100:lp50:n\endcsname{3}
\expandafter\def\csname R@c100_union_f0.1_e100:lp50:pm\endcsname{56.1\,$\pm$\,0.7}
\expandafter\def\csname R@c100_union_f0.1_e100:lp5:n\endcsname{3}
\expandafter\def\csname R@c100_union_f0.1_e100:lp5:pm\endcsname{44.9\,$\pm$\,0.2}
\expandafter\def\csname R@c100_union_f0.1_e100:lp5_train\endcsname{100.0}
\expandafter\def\csname R@c100_union_f0.1_e100:lp5_train:n\endcsname{3}
\expandafter\def\csname R@c100_union_f0.1_e100:lp5_train:pm\endcsname{100.0\,$\pm$\,0.1}
\expandafter\def\csname R@c100_union_f0.1_e100:seen_cdnv\endcsname{1.80}
\expandafter\def\csname R@c100_union_f0.1_e100:seen_cdnv:n\endcsname{3}
\expandafter\def\csname R@c100_union_f0.1_e100:seen_cdnv:pm\endcsname{1.80\,$\pm$\,0.03}
\expandafter\def\csname R@c100_union_f0.1_e100:test_cdnv\endcsname{1.92}
\expandafter\def\csname R@c100_union_f0.1_e100:test_cdnv:n\endcsname{3}
\expandafter\def\csname R@c100_union_f0.1_e100:test_cdnv:pm\endcsname{1.92\,$\pm$\,0.03}
\expandafter\def\csname R@c100_union_f0.1_e100:time\endcsname{15}
\expandafter\def\csname R@c100_union_f0.1_e200:cdnv_lab\endcsname{0.36}
\expandafter\def\csname R@c100_union_f0.1_e200:cdnv_lab:n\endcsname{3}
\expandafter\def\csname R@c100_union_f0.1_e200:cdnv_lab:pm\endcsname{0.36\,$\pm$\,0.01}
\expandafter\def\csname R@c100_union_f0.1_e200:cdnv_rest\endcsname{1.92}
\expandafter\def\csname R@c100_union_f0.1_e200:cdnv_rest:n\endcsname{3}
\expandafter\def\csname R@c100_union_f0.1_e200:cdnv_rest:pm\endcsname{1.92\,$\pm$\,0.00}
\expandafter\def\csname R@c100_union_f0.1_e200:cdnv_test\endcsname{1.81}
\expandafter\def\csname R@c100_union_f0.1_e200:cdnv_test:n\endcsname{3}
\expandafter\def\csname R@c100_union_f0.1_e200:cdnv_test:pm\endcsname{1.81\,$\pm$\,0.01}
\expandafter\def\csname R@c100_union_f0.1_e200:cka_hist\endcsname{0.18}
\expandafter\def\csname R@c100_union_f0.1_e200:cka_hist:n\endcsname{3}
\expandafter\def\csname R@c100_union_f0.1_e200:cka_hist:pm\endcsname{0.18\,$\pm$\,0.00}
\expandafter\def\csname R@c100_union_f0.1_e200:cka_label\endcsname{0.20}
\expandafter\def\csname R@c100_union_f0.1_e200:cka_label:n\endcsname{3}
\expandafter\def\csname R@c100_union_f0.1_e200:cka_label:pm\endcsname{0.20\,$\pm$\,0.00}
\expandafter\def\csname R@c100_union_f0.1_e200:ft\endcsname{43.7}
\expandafter\def\csname R@c100_union_f0.1_e200:ft:n\endcsname{3}
\expandafter\def\csname R@c100_union_f0.1_e200:ft:pm\endcsname{43.7\,$\pm$\,0.7}
\expandafter\def\csname R@c100_union_f0.1_e200:knn\endcsname{51.9}
\expandafter\def\csname R@c100_union_f0.1_e200:knn:n\endcsname{3}
\expandafter\def\csname R@c100_union_f0.1_e200:knn:pm\endcsname{51.9\,$\pm$\,0.5}
\expandafter\def\csname R@c100_union_f0.1_e200:linear_acc_gray\endcsname{53.5}
\expandafter\def\csname R@c100_union_f0.1_e200:linear_acc_gray:n\endcsname{3}
\expandafter\def\csname R@c100_union_f0.1_e200:linear_acc_gray:pm\endcsname{53.5\,$\pm$\,0.4}
\expandafter\def\csname R@c100_union_f0.1_e200:lp5\endcsname{41.3}
\expandafter\def\csname R@c100_union_f0.1_e200:lp50\endcsname{57.5}
\expandafter\def\csname R@c100_union_f0.1_e200:lp50:n\endcsname{3}
\expandafter\def\csname R@c100_union_f0.1_e200:lp50:pm\endcsname{57.5\,$\pm$\,0.5}
\expandafter\def\csname R@c100_union_f0.1_e200:lp5:n\endcsname{3}
\expandafter\def\csname R@c100_union_f0.1_e200:lp5:pm\endcsname{41.3\,$\pm$\,0.5}
\expandafter\def\csname R@c100_union_f0.1_e200:lp5_train\endcsname{100.0}
\expandafter\def\csname R@c100_union_f0.1_e200:lp5_train:n\endcsname{3}
\expandafter\def\csname R@c100_union_f0.1_e200:lp5_train:pm\endcsname{100.0\,$\pm$\,0.0}
\expandafter\def\csname R@c100_union_f0.1_e200:seen_cdnv\endcsname{1.80}
\expandafter\def\csname R@c100_union_f0.1_e200:seen_cdnv:n\endcsname{3}
\expandafter\def\csname R@c100_union_f0.1_e200:seen_cdnv:pm\endcsname{1.80\,$\pm$\,0.01}
\expandafter\def\csname R@c100_union_f0.1_e200:test_cdnv\endcsname{1.81}
\expandafter\def\csname R@c100_union_f0.1_e200:test_cdnv:n\endcsname{3}
\expandafter\def\csname R@c100_union_f0.1_e200:test_cdnv:pm\endcsname{1.81\,$\pm$\,0.01}
\expandafter\def\csname R@c100_union_f0.1_e200:time\endcsname{27}
\expandafter\def\csname R@ce_f0.1_e100:cdnv_lab\endcsname{0.002}
\expandafter\def\csname R@ce_f0.1_e100:cdnv_lab:n\endcsname{3}
\expandafter\def\csname R@ce_f0.1_e100:cdnv_lab:pm\endcsname{0.002\,$\pm$\,0.001}
\expandafter\def\csname R@ce_f0.1_e100:cdnv_rest\endcsname{0.17}
\expandafter\def\csname R@ce_f0.1_e100:cdnv_rest:n\endcsname{3}
\expandafter\def\csname R@ce_f0.1_e100:cdnv_rest:pm\endcsname{0.17\,$\pm$\,0.00}
\expandafter\def\csname R@ce_f0.1_e100:cdnv_test\endcsname{0.17}
\expandafter\def\csname R@ce_f0.1_e100:cdnv_test:n\endcsname{3}
\expandafter\def\csname R@ce_f0.1_e100:cdnv_test:pm\endcsname{0.17\,$\pm$\,0.00}
\expandafter\def\csname R@ce_f0.1_e100:cka_hist\endcsname{0.19}
\expandafter\def\csname R@ce_f0.1_e100:cka_hist:n\endcsname{3}
\expandafter\def\csname R@ce_f0.1_e100:cka_hist:pm\endcsname{0.19\,$\pm$\,0.00}
\expandafter\def\csname R@ce_f0.1_e100:cka_label\endcsname{0.73}
\expandafter\def\csname R@ce_f0.1_e100:cka_label:n\endcsname{3}
\expandafter\def\csname R@ce_f0.1_e100:cka_label:pm\endcsname{0.73\,$\pm$\,0.00}
\expandafter\def\csname R@ce_f0.1_e100:clf\endcsname{82.6}
\expandafter\def\csname R@ce_f0.1_e100:clf:n\endcsname{3}
\expandafter\def\csname R@ce_f0.1_e100:clf:pm\endcsname{82.6\,$\pm$\,0.3}
\expandafter\def\csname R@ce_f0.1_e100:heldout_cdnv\endcsname{0.17}
\expandafter\def\csname R@ce_f0.1_e100:heldout_cdnv:n\endcsname{3}
\expandafter\def\csname R@ce_f0.1_e100:heldout_cdnv:pm\endcsname{0.17\,$\pm$\,0.00}
\expandafter\def\csname R@ce_f0.1_e100:knn\endcsname{82.7}
\expandafter\def\csname R@ce_f0.1_e100:knn:n\endcsname{3}
\expandafter\def\csname R@ce_f0.1_e100:knn:pm\endcsname{82.7\,$\pm$\,0.2}
\expandafter\def\csname R@ce_f0.1_e100:linear_acc_gray\endcsname{75.6}
\expandafter\def\csname R@ce_f0.1_e100:linear_acc_gray:n\endcsname{3}
\expandafter\def\csname R@ce_f0.1_e100:linear_acc_gray:pm\endcsname{75.6\,$\pm$\,1.8}
\expandafter\def\csname R@ce_f0.1_e100:lp5\endcsname{82.7}
\expandafter\def\csname R@ce_f0.1_e100:lp50\endcsname{83.3}
\expandafter\def\csname R@ce_f0.1_e100:lp50:n\endcsname{3}
\expandafter\def\csname R@ce_f0.1_e100:lp50:pm\endcsname{83.3\,$\pm$\,0.4}
\expandafter\def\csname R@ce_f0.1_e100:lp5:n\endcsname{3}
\expandafter\def\csname R@ce_f0.1_e100:lp5:pm\endcsname{82.7\,$\pm$\,0.3}
\expandafter\def\csname R@ce_f0.1_e100:lp5_train\endcsname{100.0}
\expandafter\def\csname R@ce_f0.1_e100:lp5_train:n\endcsname{3}
\expandafter\def\csname R@ce_f0.1_e100:lp5_train:pm\endcsname{100.0\,$\pm$\,0.0}
\expandafter\def\csname R@ce_f0.1_e100:seen_cdnv\endcsname{0.002}
\expandafter\def\csname R@ce_f0.1_e100:seen_cdnv:n\endcsname{3}
\expandafter\def\csname R@ce_f0.1_e100:seen_cdnv:pm\endcsname{0.002\,$\pm$\,0.001}
\expandafter\def\csname R@ce_f0.1_e100:test_cdnv\endcsname{0.17}
\expandafter\def\csname R@ce_f0.1_e100:test_cdnv:n\endcsname{3}
\expandafter\def\csname R@ce_f0.1_e100:test_cdnv:pm\endcsname{0.17\,$\pm$\,0.00}
\expandafter\def\csname R@ce_f0.1_e100:time\endcsname{6}
\expandafter\def\csname R@ce_f0.1_e200:cdnv_lab\endcsname{0.001}
\expandafter\def\csname R@ce_f0.1_e200:cdnv_lab:n\endcsname{3}
\expandafter\def\csname R@ce_f0.1_e200:cdnv_lab:pm\endcsname{0.001\,$\pm$\,0.000}
\expandafter\def\csname R@ce_f0.1_e200:cdnv_ratio\endcsname{165.2}
\expandafter\def\csname R@ce_f0.1_e200:cdnv_rest\endcsname{0.15}
\expandafter\def\csname R@ce_f0.1_e200:cdnv_rest:n\endcsname{3}
\expandafter\def\csname R@ce_f0.1_e200:cdnv_rest:pm\endcsname{0.15\,$\pm$\,0.01}
\expandafter\def\csname R@ce_f0.1_e200:cdnv_test\endcsname{0.16}
\expandafter\def\csname R@ce_f0.1_e200:cdnv_test:n\endcsname{3}
\expandafter\def\csname R@ce_f0.1_e200:cdnv_test:pm\endcsname{0.16\,$\pm$\,0.00}
\expandafter\def\csname R@ce_f0.1_e200:cka_hist\endcsname{0.18}
\expandafter\def\csname R@ce_f0.1_e200:cka_hist:n\endcsname{3}
\expandafter\def\csname R@ce_f0.1_e200:cka_hist:pm\endcsname{0.18\,$\pm$\,0.00}
\expandafter\def\csname R@ce_f0.1_e200:cka_label\endcsname{0.74}
\expandafter\def\csname R@ce_f0.1_e200:cka_label:n\endcsname{3}
\expandafter\def\csname R@ce_f0.1_e200:cka_label:pm\endcsname{0.74\,$\pm$\,0.01}
\expandafter\def\csname R@ce_f0.1_e200:clf\endcsname{83.5}
\expandafter\def\csname R@ce_f0.1_e200:clf:n\endcsname{3}
\expandafter\def\csname R@ce_f0.1_e200:clf:pm\endcsname{83.5\,$\pm$\,0.5}
\expandafter\def\csname R@ce_f0.1_e200:heldout_cdnv\endcsname{0.15}
\expandafter\def\csname R@ce_f0.1_e200:heldout_cdnv:n\endcsname{3}
\expandafter\def\csname R@ce_f0.1_e200:heldout_cdnv:pm\endcsname{0.15\,$\pm$\,0.01}
\expandafter\def\csname R@ce_f0.1_e200:knn\endcsname{83.6}
\expandafter\def\csname R@ce_f0.1_e200:knn:n\endcsname{3}
\expandafter\def\csname R@ce_f0.1_e200:knn:pm\endcsname{83.6\,$\pm$\,0.3}
\expandafter\def\csname R@ce_f0.1_e200:linear_acc_gray\endcsname{76.9}
\expandafter\def\csname R@ce_f0.1_e200:linear_acc_gray:n\endcsname{3}
\expandafter\def\csname R@ce_f0.1_e200:linear_acc_gray:pm\endcsname{76.9\,$\pm$\,0.5}
\expandafter\def\csname R@ce_f0.1_e200:lp5\endcsname{83.5}
\expandafter\def\csname R@ce_f0.1_e200:lp50\endcsname{84.0}
\expandafter\def\csname R@ce_f0.1_e200:lp50:n\endcsname{3}
\expandafter\def\csname R@ce_f0.1_e200:lp50:pm\endcsname{84.0\,$\pm$\,0.4}
\expandafter\def\csname R@ce_f0.1_e200:lp5:n\endcsname{3}
\expandafter\def\csname R@ce_f0.1_e200:lp5:pm\endcsname{83.5\,$\pm$\,0.5}
\expandafter\def\csname R@ce_f0.1_e200:lp5_train\endcsname{100.0}
\expandafter\def\csname R@ce_f0.1_e200:lp5_train:n\endcsname{3}
\expandafter\def\csname R@ce_f0.1_e200:lp5_train:pm\endcsname{100.0\,$\pm$\,0.0}
\expandafter\def\csname R@ce_f0.1_e200:seen_cdnv\endcsname{0.001}
\expandafter\def\csname R@ce_f0.1_e200:seen_cdnv:n\endcsname{3}
\expandafter\def\csname R@ce_f0.1_e200:seen_cdnv:pm\endcsname{0.001\,$\pm$\,0.000}
\expandafter\def\csname R@ce_f0.1_e200:test_cdnv\endcsname{0.16}
\expandafter\def\csname R@ce_f0.1_e200:test_cdnv:n\endcsname{3}
\expandafter\def\csname R@ce_f0.1_e200:test_cdnv:pm\endcsname{0.16\,$\pm$\,0.00}
\expandafter\def\csname R@ce_f0.1_e200:time\endcsname{12}
\expandafter\def\csname R@ce_f1.0_e100:cdnv_lab\endcsname{0.019}
\expandafter\def\csname R@ce_f1.0_e100:cdnv_lab:n\endcsname{1}
\expandafter\def\csname R@ce_f1.0_e100:cdnv_lab:pm\endcsname{0.019}
\expandafter\def\csname R@ce_f1.0_e100:cdnv_rest\endcsname{0.019}
\expandafter\def\csname R@ce_f1.0_e100:cdnv_rest:n\endcsname{1}
\expandafter\def\csname R@ce_f1.0_e100:cdnv_rest:pm\endcsname{0.019}
\expandafter\def\csname R@ce_f1.0_e100:cdnv_test\endcsname{0.06}
\expandafter\def\csname R@ce_f1.0_e100:cdnv_test:n\endcsname{1}
\expandafter\def\csname R@ce_f1.0_e100:cdnv_test:pm\endcsname{0.06}
\expandafter\def\csname R@ce_f1.0_e100:cka_hist\endcsname{0.17}
\expandafter\def\csname R@ce_f1.0_e100:cka_hist:n\endcsname{1}
\expandafter\def\csname R@ce_f1.0_e100:cka_hist:pm\endcsname{0.17}
\expandafter\def\csname R@ce_f1.0_e100:cka_label\endcsname{0.88}
\expandafter\def\csname R@ce_f1.0_e100:cka_label:n\endcsname{1}
\expandafter\def\csname R@ce_f1.0_e100:cka_label:pm\endcsname{0.88}
\expandafter\def\csname R@ce_f1.0_e100:clf\endcsname{94.8}
\expandafter\def\csname R@ce_f1.0_e100:clf:n\endcsname{1}
\expandafter\def\csname R@ce_f1.0_e100:clf:pm\endcsname{94.8}
\expandafter\def\csname R@ce_f1.0_e100:knn\endcsname{94.8}
\expandafter\def\csname R@ce_f1.0_e100:knn:n\endcsname{1}
\expandafter\def\csname R@ce_f1.0_e100:knn:pm\endcsname{94.8}
\expandafter\def\csname R@ce_f1.0_e100:linear_acc_gray\endcsname{89.3}
\expandafter\def\csname R@ce_f1.0_e100:linear_acc_gray:n\endcsname{1}
\expandafter\def\csname R@ce_f1.0_e100:linear_acc_gray:pm\endcsname{89.3}
\expandafter\def\csname R@ce_f1.0_e100:lp5\endcsname{94.8}
\expandafter\def\csname R@ce_f1.0_e100:lp50\endcsname{94.7}
\expandafter\def\csname R@ce_f1.0_e100:lp50:n\endcsname{1}
\expandafter\def\csname R@ce_f1.0_e100:lp50:pm\endcsname{94.7}
\expandafter\def\csname R@ce_f1.0_e100:lp5:n\endcsname{1}
\expandafter\def\csname R@ce_f1.0_e100:lp5:pm\endcsname{94.8}
\expandafter\def\csname R@ce_f1.0_e100:lp5_train\endcsname{100.0}
\expandafter\def\csname R@ce_f1.0_e100:lp5_train:n\endcsname{1}
\expandafter\def\csname R@ce_f1.0_e100:lp5_train:pm\endcsname{100.0}
\expandafter\def\csname R@ce_f1.0_e100:seen_cdnv\endcsname{0.019}
\expandafter\def\csname R@ce_f1.0_e100:seen_cdnv:n\endcsname{1}
\expandafter\def\csname R@ce_f1.0_e100:seen_cdnv:pm\endcsname{0.019}
\expandafter\def\csname R@ce_f1.0_e100:test_cdnv\endcsname{0.06}
\expandafter\def\csname R@ce_f1.0_e100:test_cdnv:n\endcsname{1}
\expandafter\def\csname R@ce_f1.0_e100:test_cdnv:pm\endcsname{0.06}
\expandafter\def\csname R@ce_f1.0_e100:time\endcsname{6}
\expandafter\def\csname R@cmp:fmb3-fmsimclr:ci\endcsname{[+0.1, +0.9]}
\expandafter\def\csname R@cmp:fmb3-fmsimclr:diff\endcsname{0.5}
\expandafter\def\csname R@cmp:fmb3-fmsimclr:p\endcsname{0.159}
\expandafter\def\csname R@cmp:fmb3-fmsimclr:p:expr\endcsname{$p=0.159$}
\expandafter\def\csname R@cmp:fmb3-fmsimclr:sdiff\endcsname{+0.5}
\expandafter\def\csname R@cmp:fmb3-fmsimclr:tost\endcsname{0.003}
\expandafter\def\csname R@cmp:fmb3-fmsimclr:tost:expr\endcsname{$p=0.003$}
\expandafter\def\csname R@cmp:simclr-holdsupcon:fto:e100:ci\endcsname{[+0.0, +1.3]}
\expandafter\def\csname R@cmp:simclr-holdsupcon:fto:e100:diff\endcsname{0.6}
\expandafter\def\csname R@cmp:simclr-holdsupcon:fto:e100:p\endcsname{0.449}
\expandafter\def\csname R@cmp:simclr-holdsupcon:fto:e100:p:expr\endcsname{$p=0.449$}
\expandafter\def\csname R@cmp:simclr-holdsupcon:fto:e100:sdiff\endcsname{+0.6}
\expandafter\def\csname R@cmp:simclr-holdsupcon:fto:e100:tost\endcsname{0.120}
\expandafter\def\csname R@cmp:simclr-holdsupcon:fto:e100:tost:expr\endcsname{$p=0.120$}
\expandafter\def\csname R@cmp:simclr-holdsupcon:ftt:ci\endcsname{[+1.7, +2.9]}
\expandafter\def\csname R@cmp:simclr-holdsupcon:ftt:diff\endcsname{2.3}
\expandafter\def\csname R@cmp:simclr-holdsupcon:ftt:e100:ci\endcsname{[\ensuremath{-}0.0, +1.0]}
\expandafter\def\csname R@cmp:simclr-holdsupcon:ftt:e100:diff\endcsname{0.5}
\expandafter\def\csname R@cmp:simclr-holdsupcon:ftt:e100:p\endcsname{0.508}
\expandafter\def\csname R@cmp:simclr-holdsupcon:ftt:e100:p:expr\endcsname{$p=0.508$}
\expandafter\def\csname R@cmp:simclr-holdsupcon:ftt:e100:sdiff\endcsname{+0.5}
\expandafter\def\csname R@cmp:simclr-holdsupcon:ftt:e100:tost\endcsname{0.036}
\expandafter\def\csname R@cmp:simclr-holdsupcon:ftt:e100:tost:expr\endcsname{$p=0.036$}
\expandafter\def\csname R@cmp:simclr-holdsupcon:ftt:p\endcsname{$<$0.001}
\expandafter\def\csname R@cmp:simclr-holdsupcon:ftt:p:expr\endcsname{$p<0.001$}
\expandafter\def\csname R@cmp:simclr-holdsupcon:ftt:sdiff\endcsname{+2.3}
\expandafter\def\csname R@cmp:simclr-holdsupcon:ftt:tost\endcsname{1.000}
\expandafter\def\csname R@cmp:simclr-holdsupcon:ftt:tost:expr\endcsname{$p=1.000$}
\expandafter\def\csname R@cmp:simclr-holdsupcon:lp5ho:ci\endcsname{[+5.4, +7.8]}
\expandafter\def\csname R@cmp:simclr-holdsupcon:lp5ho:diff\endcsname{6.5}
\expandafter\def\csname R@cmp:simclr-holdsupcon:lp5ho:e100:ci\endcsname{[+2.6, +4.0]}
\expandafter\def\csname R@cmp:simclr-holdsupcon:lp5ho:e100:diff\endcsname{3.3}
\expandafter\def\csname R@cmp:simclr-holdsupcon:lp5ho:e100:p\endcsname{$<$0.001}
\expandafter\def\csname R@cmp:simclr-holdsupcon:lp5ho:e100:p:expr\endcsname{$p<0.001$}
\expandafter\def\csname R@cmp:simclr-holdsupcon:lp5ho:e100:sdiff\endcsname{+3.3}
\expandafter\def\csname R@cmp:simclr-holdsupcon:lp5ho:e100:tost\endcsname{1.000}
\expandafter\def\csname R@cmp:simclr-holdsupcon:lp5ho:e100:tost:expr\endcsname{$p=1.000$}
\expandafter\def\csname R@cmp:simclr-holdsupcon:lp5ho:p\endcsname{$<$0.001}
\expandafter\def\csname R@cmp:simclr-holdsupcon:lp5ho:p:expr\endcsname{$p<0.001$}
\expandafter\def\csname R@cmp:simclr-holdsupcon:lp5ho:sdiff\endcsname{+6.5}
\expandafter\def\csname R@cmp:simclr-holdsupcon:lp5ho:tost\endcsname{1.000}
\expandafter\def\csname R@cmp:simclr-holdsupcon:lp5ho:tost:expr\endcsname{$p=1.000$}
\expandafter\def\csname R@cmp:simclr-holdunion:fto:e100:ci\endcsname{[+0.6, +1.8]}
\expandafter\def\csname R@cmp:simclr-holdunion:fto:e100:diff\endcsname{1.2}
\expandafter\def\csname R@cmp:simclr-holdunion:fto:e100:p\endcsname{0.005}
\expandafter\def\csname R@cmp:simclr-holdunion:fto:e100:p:expr\endcsname{$p=0.005$}
\expandafter\def\csname R@cmp:simclr-holdunion:fto:e100:sdiff\endcsname{+1.2}
\expandafter\def\csname R@cmp:simclr-holdunion:fto:e100:tost\endcsname{0.778}
\expandafter\def\csname R@cmp:simclr-holdunion:fto:e100:tost:expr\endcsname{$p=0.778$}
\expandafter\def\csname R@cmp:simclr-holdunion:ftt:ci\endcsname{[+3.3, +4.3]}
\expandafter\def\csname R@cmp:simclr-holdunion:ftt:diff\endcsname{3.8}
\expandafter\def\csname R@cmp:simclr-holdunion:ftt:e100:ci\endcsname{[+0.8, +1.7]}
\expandafter\def\csname R@cmp:simclr-holdunion:ftt:e100:diff\endcsname{1.3}
\expandafter\def\csname R@cmp:simclr-holdunion:ftt:e100:p\endcsname{$<$0.001}
\expandafter\def\csname R@cmp:simclr-holdunion:ftt:e100:p:expr\endcsname{$p<0.001$}
\expandafter\def\csname R@cmp:simclr-holdunion:ftt:e100:sdiff\endcsname{+1.3}
\expandafter\def\csname R@cmp:simclr-holdunion:ftt:e100:tost\endcsname{0.858}
\expandafter\def\csname R@cmp:simclr-holdunion:ftt:e100:tost:expr\endcsname{$p=0.858$}
\expandafter\def\csname R@cmp:simclr-holdunion:ftt:p\endcsname{$<$0.001}
\expandafter\def\csname R@cmp:simclr-holdunion:ftt:p:expr\endcsname{$p<0.001$}
\expandafter\def\csname R@cmp:simclr-holdunion:ftt:sdiff\endcsname{+3.8}
\expandafter\def\csname R@cmp:simclr-holdunion:ftt:tost\endcsname{1.000}
\expandafter\def\csname R@cmp:simclr-holdunion:ftt:tost:expr\endcsname{$p=1.000$}
\expandafter\def\csname R@cmp:simclr-holdunion:lp5ho:ci\endcsname{[+2.6, +5.3]}
\expandafter\def\csname R@cmp:simclr-holdunion:lp5ho:diff\endcsname{3.8}
\expandafter\def\csname R@cmp:simclr-holdunion:lp5ho:e100:ci\endcsname{[+0.0, +2.8]}
\expandafter\def\csname R@cmp:simclr-holdunion:lp5ho:e100:diff\endcsname{1.4}
\expandafter\def\csname R@cmp:simclr-holdunion:lp5ho:e100:p\endcsname{0.449}
\expandafter\def\csname R@cmp:simclr-holdunion:lp5ho:e100:p:expr\endcsname{$p=0.449$}
\expandafter\def\csname R@cmp:simclr-holdunion:lp5ho:e100:sdiff\endcsname{+1.4}
\expandafter\def\csname R@cmp:simclr-holdunion:lp5ho:e100:tost\endcsname{0.724}
\expandafter\def\csname R@cmp:simclr-holdunion:lp5ho:e100:tost:expr\endcsname{$p=0.724$}
\expandafter\def\csname R@cmp:simclr-holdunion:lp5ho:p\endcsname{$<$0.001}
\expandafter\def\csname R@cmp:simclr-holdunion:lp5ho:p:expr\endcsname{$p<0.001$}
\expandafter\def\csname R@cmp:simclr-holdunion:lp5ho:sdiff\endcsname{+3.8}
\expandafter\def\csname R@cmp:simclr-holdunion:lp5ho:tost\endcsname{1.000}
\expandafter\def\csname R@cmp:simclr-holdunion:lp5ho:tost:expr\endcsname{$p=1.000$}
\expandafter\def\csname R@cmp:simclr-sub:lp50:e1000:ci\endcsname{[+18.4, +20.0]}
\expandafter\def\csname R@cmp:simclr-sub:lp50:e1000:diff\endcsname{19.2}
\expandafter\def\csname R@cmp:simclr-sub:lp50:e1000:p\endcsname{$<$0.001}
\expandafter\def\csname R@cmp:simclr-sub:lp50:e1000:p:expr\endcsname{$p<0.001$}
\expandafter\def\csname R@cmp:simclr-sub:lp50:e1000:sdiff\endcsname{+19.2}
\expandafter\def\csname R@cmp:simclr-sub:lp50:e1000:tost\endcsname{1.000}
\expandafter\def\csname R@cmp:simclr-sub:lp50:e1000:tost:expr\endcsname{$p=1.000$}
\expandafter\def\csname R@cmp:simclr-sub:lp50:e100:ci\endcsname{[+6.1, +7.2]}
\expandafter\def\csname R@cmp:simclr-sub:lp50:e100:diff\endcsname{6.6}
\expandafter\def\csname R@cmp:simclr-sub:lp50:e100:p\endcsname{$<$0.001}
\expandafter\def\csname R@cmp:simclr-sub:lp50:e100:p:expr\endcsname{$p<0.001$}
\expandafter\def\csname R@cmp:simclr-sub:lp50:e100:sdiff\endcsname{+6.6}
\expandafter\def\csname R@cmp:simclr-sub:lp50:e100:tost\endcsname{1.000}
\expandafter\def\csname R@cmp:simclr-sub:lp50:e100:tost:expr\endcsname{$p=1.000$}
\expandafter\def\csname R@cmp:simclr-sub:lp50:e200:ci\endcsname{[+13.5, +14.7]}
\expandafter\def\csname R@cmp:simclr-sub:lp50:e200:diff\endcsname{14.1}
\expandafter\def\csname R@cmp:simclr-sub:lp50:e200:p\endcsname{$<$0.001}
\expandafter\def\csname R@cmp:simclr-sub:lp50:e200:p:expr\endcsname{$p<0.001$}
\expandafter\def\csname R@cmp:simclr-sub:lp50:e200:sdiff\endcsname{+14.1}
\expandafter\def\csname R@cmp:simclr-sub:lp50:e200:tost\endcsname{1.000}
\expandafter\def\csname R@cmp:simclr-sub:lp50:e200:tost:expr\endcsname{$p=1.000$}
\expandafter\def\csname R@cmp:simclr-sub:lp50:e400:ci\endcsname{[+16.7, +18.2]}
\expandafter\def\csname R@cmp:simclr-sub:lp50:e400:diff\endcsname{17.4}
\expandafter\def\csname R@cmp:simclr-sub:lp50:e400:p\endcsname{$<$0.001}
\expandafter\def\csname R@cmp:simclr-sub:lp50:e400:p:expr\endcsname{$p<0.001$}
\expandafter\def\csname R@cmp:simclr-sub:lp50:e400:sdiff\endcsname{+17.4}
\expandafter\def\csname R@cmp:simclr-sub:lp50:e400:tost\endcsname{1.000}
\expandafter\def\csname R@cmp:simclr-sub:lp50:e400:tost:expr\endcsname{$p=1.000$}
\expandafter\def\csname R@cmp:simclr-supcon:fm:e200:ci\endcsname{[+0.1, +0.7]}
\expandafter\def\csname R@cmp:simclr-supcon:fm:e200:diff\endcsname{0.4}
\expandafter\def\csname R@cmp:simclr-supcon:fm:e200:p\endcsname{0.159}
\expandafter\def\csname R@cmp:simclr-supcon:fm:e200:p:expr\endcsname{$p=0.159$}
\expandafter\def\csname R@cmp:simclr-supcon:fm:e200:sdiff\endcsname{+0.4}
\expandafter\def\csname R@cmp:simclr-supcon:fm:e200:tost\endcsname{$<$0.001}
\expandafter\def\csname R@cmp:simclr-supcon:fm:e200:tost:expr\endcsname{$p<0.001$}
\expandafter\def\csname R@cmp:simclr-supcon:ft:e1000:ci\endcsname{[+7.2, +9.2]}
\expandafter\def\csname R@cmp:simclr-supcon:ft:e1000:diff\endcsname{8.3}
\expandafter\def\csname R@cmp:simclr-supcon:ft:e1000:p\endcsname{$<$0.001}
\expandafter\def\csname R@cmp:simclr-supcon:ft:e1000:p:expr\endcsname{$p<0.001$}
\expandafter\def\csname R@cmp:simclr-supcon:ft:e1000:sdiff\endcsname{+8.3}
\expandafter\def\csname R@cmp:simclr-supcon:ft:e1000:tost\endcsname{1.000}
\expandafter\def\csname R@cmp:simclr-supcon:ft:e1000:tost:expr\endcsname{$p=1.000$}
\expandafter\def\csname R@cmp:simclr-supcon:ft:e100:ci\endcsname{[+2.7, +4.0]}
\expandafter\def\csname R@cmp:simclr-supcon:ft:e100:diff\endcsname{3.3}
\expandafter\def\csname R@cmp:simclr-supcon:ft:e100:p\endcsname{$<$0.001}
\expandafter\def\csname R@cmp:simclr-supcon:ft:e100:p:expr\endcsname{$p<0.001$}
\expandafter\def\csname R@cmp:simclr-supcon:ft:e100:sdiff\endcsname{+3.3}
\expandafter\def\csname R@cmp:simclr-supcon:ft:e100:tost\endcsname{1.000}
\expandafter\def\csname R@cmp:simclr-supcon:ft:e100:tost:expr\endcsname{$p=1.000$}
\expandafter\def\csname R@cmp:simclr-supcon:ft:e200:ci\endcsname{[+5.1, +6.6]}
\expandafter\def\csname R@cmp:simclr-supcon:ft:e200:diff\endcsname{5.9}
\expandafter\def\csname R@cmp:simclr-supcon:ft:e200:p\endcsname{$<$0.001}
\expandafter\def\csname R@cmp:simclr-supcon:ft:e200:p:expr\endcsname{$p<0.001$}
\expandafter\def\csname R@cmp:simclr-supcon:ft:e200:sdiff\endcsname{+5.9}
\expandafter\def\csname R@cmp:simclr-supcon:ft:e200:tost\endcsname{1.000}
\expandafter\def\csname R@cmp:simclr-supcon:ft:e200:tost:expr\endcsname{$p=1.000$}
\expandafter\def\csname R@cmp:simclr-supcon:ft:e400:ci\endcsname{[+7.2, +8.6]}
\expandafter\def\csname R@cmp:simclr-supcon:ft:e400:diff\endcsname{7.9}
\expandafter\def\csname R@cmp:simclr-supcon:ft:e400:p\endcsname{$<$0.001}
\expandafter\def\csname R@cmp:simclr-supcon:ft:e400:p:expr\endcsname{$p<0.001$}
\expandafter\def\csname R@cmp:simclr-supcon:ft:e400:sdiff\endcsname{+7.9}
\expandafter\def\csname R@cmp:simclr-supcon:ft:e400:tost\endcsname{1.000}
\expandafter\def\csname R@cmp:simclr-supcon:ft:e400:tost:expr\endcsname{$p=1.000$}
\expandafter\def\csname R@cmp:simclr-supcon:fto:e100:ci\endcsname{[+0.1, +1.1]}
\expandafter\def\csname R@cmp:simclr-supcon:fto:e100:diff\endcsname{0.6}
\expandafter\def\csname R@cmp:simclr-supcon:fto:e100:p\endcsname{0.169}
\expandafter\def\csname R@cmp:simclr-supcon:fto:e100:p:expr\endcsname{$p=0.169$}
\expandafter\def\csname R@cmp:simclr-supcon:fto:e100:sdiff\endcsname{+0.6}
\expandafter\def\csname R@cmp:simclr-supcon:fto:e100:tost\endcsname{0.075}
\expandafter\def\csname R@cmp:simclr-supcon:fto:e100:tost:expr\endcsname{$p=0.075$}
\expandafter\def\csname R@cmp:simclr-supcon:fto:e200:ci\endcsname{[+2.0, +3.2]}
\expandafter\def\csname R@cmp:simclr-supcon:fto:e200:diff\endcsname{2.6}
\expandafter\def\csname R@cmp:simclr-supcon:fto:e200:p\endcsname{$<$0.001}
\expandafter\def\csname R@cmp:simclr-supcon:fto:e200:p:expr\endcsname{$p<0.001$}
\expandafter\def\csname R@cmp:simclr-supcon:fto:e200:sdiff\endcsname{+2.6}
\expandafter\def\csname R@cmp:simclr-supcon:fto:e200:tost\endcsname{1.000}
\expandafter\def\csname R@cmp:simclr-supcon:fto:e200:tost:expr\endcsname{$p=1.000$}
\expandafter\def\csname R@cmp:simclr-supcon:fts:e100:ci\endcsname{[+1.0, +2.0]}
\expandafter\def\csname R@cmp:simclr-supcon:fts:e100:diff\endcsname{1.5}
\expandafter\def\csname R@cmp:simclr-supcon:fts:e100:p\endcsname{$<$0.001}
\expandafter\def\csname R@cmp:simclr-supcon:fts:e100:p:expr\endcsname{$p<0.001$}
\expandafter\def\csname R@cmp:simclr-supcon:fts:e100:sdiff\endcsname{+1.5}
\expandafter\def\csname R@cmp:simclr-supcon:fts:e100:tost\endcsname{0.981}
\expandafter\def\csname R@cmp:simclr-supcon:fts:e100:tost:expr\endcsname{$p=0.981$}
\expandafter\def\csname R@cmp:simclr-supcon:fts:e200:ci\endcsname{[+6.2, +7.4]}
\expandafter\def\csname R@cmp:simclr-supcon:fts:e200:diff\endcsname{6.8}
\expandafter\def\csname R@cmp:simclr-supcon:fts:e200:p\endcsname{$<$0.001}
\expandafter\def\csname R@cmp:simclr-supcon:fts:e200:p:expr\endcsname{$p<0.001$}
\expandafter\def\csname R@cmp:simclr-supcon:fts:e200:sdiff\endcsname{+6.8}
\expandafter\def\csname R@cmp:simclr-supcon:fts:e200:tost\endcsname{1.000}
\expandafter\def\csname R@cmp:simclr-supcon:fts:e200:tost:expr\endcsname{$p=1.000$}
\expandafter\def\csname R@cmp:simclr-supcon:lp50:e1000:ci\endcsname{[+6.0, +7.3]}
\expandafter\def\csname R@cmp:simclr-supcon:lp50:e1000:diff\endcsname{6.6}
\expandafter\def\csname R@cmp:simclr-supcon:lp50:e1000:p\endcsname{$<$0.001}
\expandafter\def\csname R@cmp:simclr-supcon:lp50:e1000:p:expr\endcsname{$p<0.001$}
\expandafter\def\csname R@cmp:simclr-supcon:lp50:e1000:sdiff\endcsname{+6.6}
\expandafter\def\csname R@cmp:simclr-supcon:lp50:e1000:tost\endcsname{1.000}
\expandafter\def\csname R@cmp:simclr-supcon:lp50:e1000:tost:expr\endcsname{$p=1.000$}
\expandafter\def\csname R@cmp:simclr-supcon:lp50:e100:ci\endcsname{[\ensuremath{-}1.0, +0.3]}
\expandafter\def\csname R@cmp:simclr-supcon:lp50:e100:diff\endcsname{0.4}
\expandafter\def\csname R@cmp:simclr-supcon:lp50:e100:p\endcsname{0.783}
\expandafter\def\csname R@cmp:simclr-supcon:lp50:e100:p:expr\endcsname{$p=0.783$}
\expandafter\def\csname R@cmp:simclr-supcon:lp50:e100:sdiff\endcsname{\ensuremath{-}0.4}
\expandafter\def\csname R@cmp:simclr-supcon:lp50:e100:tost\endcsname{0.022}
\expandafter\def\csname R@cmp:simclr-supcon:lp50:e100:tost:expr\endcsname{$p=0.022$}
\expandafter\def\csname R@cmp:simclr-supcon:lp50:e10:ci\endcsname{[\ensuremath{-}14.3, \ensuremath{-}12.4]}
\expandafter\def\csname R@cmp:simclr-supcon:lp50:e10:diff\endcsname{13.3}
\expandafter\def\csname R@cmp:simclr-supcon:lp50:e10:p\endcsname{$<$0.001}
\expandafter\def\csname R@cmp:simclr-supcon:lp50:e10:p:expr\endcsname{$p<0.001$}
\expandafter\def\csname R@cmp:simclr-supcon:lp50:e10:sdiff\endcsname{\ensuremath{-}13.3}
\expandafter\def\csname R@cmp:simclr-supcon:lp50:e10:tost\endcsname{1.000}
\expandafter\def\csname R@cmp:simclr-supcon:lp50:e10:tost:expr\endcsname{$p=1.000$}
\expandafter\def\csname R@cmp:simclr-supcon:lp50:e200:ci\endcsname{[+3.4, +4.5]}
\expandafter\def\csname R@cmp:simclr-supcon:lp50:e200:diff\endcsname{3.9}
\expandafter\def\csname R@cmp:simclr-supcon:lp50:e200:p\endcsname{$<$0.001}
\expandafter\def\csname R@cmp:simclr-supcon:lp50:e200:p:expr\endcsname{$p<0.001$}
\expandafter\def\csname R@cmp:simclr-supcon:lp50:e200:sdiff\endcsname{+3.9}
\expandafter\def\csname R@cmp:simclr-supcon:lp50:e200:tost\endcsname{1.000}
\expandafter\def\csname R@cmp:simclr-supcon:lp50:e200:tost:expr\endcsname{$p=1.000$}
\expandafter\def\csname R@cmp:simclr-supcon:lp50:e25:ci\endcsname{[\ensuremath{-}9.2, \ensuremath{-}7.5]}
\expandafter\def\csname R@cmp:simclr-supcon:lp50:e25:diff\endcsname{8.3}
\expandafter\def\csname R@cmp:simclr-supcon:lp50:e25:p\endcsname{$<$0.001}
\expandafter\def\csname R@cmp:simclr-supcon:lp50:e25:p:expr\endcsname{$p<0.001$}
\expandafter\def\csname R@cmp:simclr-supcon:lp50:e25:sdiff\endcsname{\ensuremath{-}8.3}
\expandafter\def\csname R@cmp:simclr-supcon:lp50:e25:tost\endcsname{1.000}
\expandafter\def\csname R@cmp:simclr-supcon:lp50:e25:tost:expr\endcsname{$p=1.000$}
\expandafter\def\csname R@cmp:simclr-supcon:lp50:e400:ci\endcsname{[+5.2, +6.6]}
\expandafter\def\csname R@cmp:simclr-supcon:lp50:e400:diff\endcsname{5.9}
\expandafter\def\csname R@cmp:simclr-supcon:lp50:e400:p\endcsname{$<$0.001}
\expandafter\def\csname R@cmp:simclr-supcon:lp50:e400:p:expr\endcsname{$p<0.001$}
\expandafter\def\csname R@cmp:simclr-supcon:lp50:e400:sdiff\endcsname{+5.9}
\expandafter\def\csname R@cmp:simclr-supcon:lp50:e400:tost\endcsname{1.000}
\expandafter\def\csname R@cmp:simclr-supcon:lp50:e400:tost:expr\endcsname{$p=1.000$}
\expandafter\def\csname R@cmp:simclr-supcon:lp50:e50:ci\endcsname{[\ensuremath{-}5.1, \ensuremath{-}3.3]}
\expandafter\def\csname R@cmp:simclr-supcon:lp50:e50:diff\endcsname{4.2}
\expandafter\def\csname R@cmp:simclr-supcon:lp50:e50:p\endcsname{$<$0.001}
\expandafter\def\csname R@cmp:simclr-supcon:lp50:e50:p:expr\endcsname{$p<0.001$}
\expandafter\def\csname R@cmp:simclr-supcon:lp50:e50:sdiff\endcsname{\ensuremath{-}4.2}
\expandafter\def\csname R@cmp:simclr-supcon:lp50:e50:tost\endcsname{1.000}
\expandafter\def\csname R@cmp:simclr-supcon:lp50:e50:tost:expr\endcsname{$p=1.000$}
\expandafter\def\csname R@cmp:simclr-supcon:lp5:e1000:ci\endcsname{[+8.1, +9.6]}
\expandafter\def\csname R@cmp:simclr-supcon:lp5:e1000:diff\endcsname{8.8}
\expandafter\def\csname R@cmp:simclr-supcon:lp5:e1000:p\endcsname{$<$0.001}
\expandafter\def\csname R@cmp:simclr-supcon:lp5:e1000:p:expr\endcsname{$p<0.001$}
\expandafter\def\csname R@cmp:simclr-supcon:lp5:e1000:sdiff\endcsname{+8.8}
\expandafter\def\csname R@cmp:simclr-supcon:lp5:e1000:tost\endcsname{1.000}
\expandafter\def\csname R@cmp:simclr-supcon:lp5:e1000:tost:expr\endcsname{$p=1.000$}
\expandafter\def\csname R@cmp:simclr-supcon:lp5:e100:ci\endcsname{[\ensuremath{-}1.0, +0.5]}
\expandafter\def\csname R@cmp:simclr-supcon:lp5:e100:diff\endcsname{0.2}
\expandafter\def\csname R@cmp:simclr-supcon:lp5:e100:p\endcsname{0.783}
\expandafter\def\csname R@cmp:simclr-supcon:lp5:e100:p:expr\endcsname{$p=0.783$}
\expandafter\def\csname R@cmp:simclr-supcon:lp5:e100:sdiff\endcsname{\ensuremath{-}0.2}
\expandafter\def\csname R@cmp:simclr-supcon:lp5:e100:tost\endcsname{0.029}
\expandafter\def\csname R@cmp:simclr-supcon:lp5:e100:tost:expr\endcsname{$p=0.029$}
\expandafter\def\csname R@cmp:simclr-supcon:lp5:e200:ci\endcsname{[+3.7, +4.9]}
\expandafter\def\csname R@cmp:simclr-supcon:lp5:e200:diff\endcsname{4.3}
\expandafter\def\csname R@cmp:simclr-supcon:lp5:e200:p\endcsname{$<$0.001}
\expandafter\def\csname R@cmp:simclr-supcon:lp5:e200:p:expr\endcsname{$p<0.001$}
\expandafter\def\csname R@cmp:simclr-supcon:lp5:e200:sdiff\endcsname{+4.3}
\expandafter\def\csname R@cmp:simclr-supcon:lp5:e200:tost\endcsname{1.000}
\expandafter\def\csname R@cmp:simclr-supcon:lp5:e200:tost:expr\endcsname{$p=1.000$}
\expandafter\def\csname R@cmp:simclr-supcon:lp5:e400:ci\endcsname{[+6.2, +7.6]}
\expandafter\def\csname R@cmp:simclr-supcon:lp5:e400:diff\endcsname{6.9}
\expandafter\def\csname R@cmp:simclr-supcon:lp5:e400:p\endcsname{$<$0.001}
\expandafter\def\csname R@cmp:simclr-supcon:lp5:e400:p:expr\endcsname{$p<0.001$}
\expandafter\def\csname R@cmp:simclr-supcon:lp5:e400:sdiff\endcsname{+6.9}
\expandafter\def\csname R@cmp:simclr-supcon:lp5:e400:tost\endcsname{1.000}
\expandafter\def\csname R@cmp:simclr-supcon:lp5:e400:tost:expr\endcsname{$p=1.000$}
\expandafter\def\csname R@cmp:simclr-union:fm:e200:ci\endcsname{[+0.4, +1.0]}
\expandafter\def\csname R@cmp:simclr-union:fm:e200:diff\endcsname{0.7}
\expandafter\def\csname R@cmp:simclr-union:fm:e200:p\endcsname{$<$0.001}
\expandafter\def\csname R@cmp:simclr-union:fm:e200:p:expr\endcsname{$p<0.001$}
\expandafter\def\csname R@cmp:simclr-union:fm:e200:sdiff\endcsname{+0.7}
\expandafter\def\csname R@cmp:simclr-union:fm:e200:tost\endcsname{0.026}
\expandafter\def\csname R@cmp:simclr-union:fm:e200:tost:expr\endcsname{$p=0.026$}
\expandafter\def\csname R@cmp:simclr-union:ft:e1000:ci\endcsname{[+6.8, +9.1]}
\expandafter\def\csname R@cmp:simclr-union:ft:e1000:diff\endcsname{7.9}
\expandafter\def\csname R@cmp:simclr-union:ft:e1000:p\endcsname{$<$0.001}
\expandafter\def\csname R@cmp:simclr-union:ft:e1000:p:expr\endcsname{$p<0.001$}
\expandafter\def\csname R@cmp:simclr-union:ft:e1000:sdiff\endcsname{+7.9}
\expandafter\def\csname R@cmp:simclr-union:ft:e1000:tost\endcsname{1.000}
\expandafter\def\csname R@cmp:simclr-union:ft:e1000:tost:expr\endcsname{$p=1.000$}
\expandafter\def\csname R@cmp:simclr-union:ft:e100:ci\endcsname{[+3.4, +4.3]}
\expandafter\def\csname R@cmp:simclr-union:ft:e100:diff\endcsname{3.9}
\expandafter\def\csname R@cmp:simclr-union:ft:e100:p\endcsname{$<$0.001}
\expandafter\def\csname R@cmp:simclr-union:ft:e100:p:expr\endcsname{$p<0.001$}
\expandafter\def\csname R@cmp:simclr-union:ft:e100:sdiff\endcsname{+3.9}
\expandafter\def\csname R@cmp:simclr-union:ft:e100:tost\endcsname{1.000}
\expandafter\def\csname R@cmp:simclr-union:ft:e100:tost:expr\endcsname{$p=1.000$}
\expandafter\def\csname R@cmp:simclr-union:ft:e200:ci\endcsname{[+6.0, +7.4]}
\expandafter\def\csname R@cmp:simclr-union:ft:e200:diff\endcsname{6.7}
\expandafter\def\csname R@cmp:simclr-union:ft:e200:p\endcsname{$<$0.001}
\expandafter\def\csname R@cmp:simclr-union:ft:e200:p:expr\endcsname{$p<0.001$}
\expandafter\def\csname R@cmp:simclr-union:ft:e200:sdiff\endcsname{+6.7}
\expandafter\def\csname R@cmp:simclr-union:ft:e200:tost\endcsname{1.000}
\expandafter\def\csname R@cmp:simclr-union:ft:e200:tost:expr\endcsname{$p=1.000$}
\expandafter\def\csname R@cmp:simclr-union:ft:e400:ci\endcsname{[+7.8, +9.7]}
\expandafter\def\csname R@cmp:simclr-union:ft:e400:diff\endcsname{8.8}
\expandafter\def\csname R@cmp:simclr-union:ft:e400:p\endcsname{$<$0.001}
\expandafter\def\csname R@cmp:simclr-union:ft:e400:p:expr\endcsname{$p<0.001$}
\expandafter\def\csname R@cmp:simclr-union:ft:e400:sdiff\endcsname{+8.8}
\expandafter\def\csname R@cmp:simclr-union:ft:e400:tost\endcsname{1.000}
\expandafter\def\csname R@cmp:simclr-union:ft:e400:tost:expr\endcsname{$p=1.000$}
\expandafter\def\csname R@cmp:simclr-union:fto:e100:ci\endcsname{[+0.4, +1.3]}
\expandafter\def\csname R@cmp:simclr-union:fto:e100:diff\endcsname{0.9}
\expandafter\def\csname R@cmp:simclr-union:fto:e100:p\endcsname{0.013}
\expandafter\def\csname R@cmp:simclr-union:fto:e100:p:expr\endcsname{$p=0.013$}
\expandafter\def\csname R@cmp:simclr-union:fto:e100:sdiff\endcsname{+0.9}
\expandafter\def\csname R@cmp:simclr-union:fto:e100:tost\endcsname{0.270}
\expandafter\def\csname R@cmp:simclr-union:fto:e100:tost:expr\endcsname{$p=0.270$}
\expandafter\def\csname R@cmp:simclr-union:fto:e200:ci\endcsname{[+2.7, +3.8]}
\expandafter\def\csname R@cmp:simclr-union:fto:e200:diff\endcsname{3.3}
\expandafter\def\csname R@cmp:simclr-union:fto:e200:p\endcsname{$<$0.001}
\expandafter\def\csname R@cmp:simclr-union:fto:e200:p:expr\endcsname{$p<0.001$}
\expandafter\def\csname R@cmp:simclr-union:fto:e200:sdiff\endcsname{+3.3}
\expandafter\def\csname R@cmp:simclr-union:fto:e200:tost\endcsname{1.000}
\expandafter\def\csname R@cmp:simclr-union:fto:e200:tost:expr\endcsname{$p=1.000$}
\expandafter\def\csname R@cmp:simclr-union:fts:e100:ci\endcsname{[+1.4, +2.2]}
\expandafter\def\csname R@cmp:simclr-union:fts:e100:diff\endcsname{1.8}
\expandafter\def\csname R@cmp:simclr-union:fts:e100:p\endcsname{$<$0.001}
\expandafter\def\csname R@cmp:simclr-union:fts:e100:p:expr\endcsname{$p<0.001$}
\expandafter\def\csname R@cmp:simclr-union:fts:e100:sdiff\endcsname{+1.8}
\expandafter\def\csname R@cmp:simclr-union:fts:e100:tost\endcsname{1.000}
\expandafter\def\csname R@cmp:simclr-union:fts:e100:tost:expr\endcsname{$p=1.000$}
\expandafter\def\csname R@cmp:simclr-union:fts:e200:ci\endcsname{[+6.7, +7.9]}
\expandafter\def\csname R@cmp:simclr-union:fts:e200:diff\endcsname{7.3}
\expandafter\def\csname R@cmp:simclr-union:fts:e200:p\endcsname{$<$0.001}
\expandafter\def\csname R@cmp:simclr-union:fts:e200:p:expr\endcsname{$p<0.001$}
\expandafter\def\csname R@cmp:simclr-union:fts:e200:sdiff\endcsname{+7.3}
\expandafter\def\csname R@cmp:simclr-union:fts:e200:tost\endcsname{1.000}
\expandafter\def\csname R@cmp:simclr-union:fts:e200:tost:expr\endcsname{$p=1.000$}
\expandafter\def\csname R@cmp:simclr-union:lp50:e1000:ci\endcsname{[+2.1, +3.1]}
\expandafter\def\csname R@cmp:simclr-union:lp50:e1000:diff\endcsname{2.6}
\expandafter\def\csname R@cmp:simclr-union:lp50:e1000:p\endcsname{$<$0.001}
\expandafter\def\csname R@cmp:simclr-union:lp50:e1000:p:expr\endcsname{$p<0.001$}
\expandafter\def\csname R@cmp:simclr-union:lp50:e1000:sdiff\endcsname{+2.6}
\expandafter\def\csname R@cmp:simclr-union:lp50:e1000:tost\endcsname{1.000}
\expandafter\def\csname R@cmp:simclr-union:lp50:e1000:tost:expr\endcsname{$p=1.000$}
\expandafter\def\csname R@cmp:simclr-union:lp50:e100:ci\endcsname{[\ensuremath{-}2.4, \ensuremath{-}1.4]}
\expandafter\def\csname R@cmp:simclr-union:lp50:e100:diff\endcsname{1.9}
\expandafter\def\csname R@cmp:simclr-union:lp50:e100:p\endcsname{$<$0.001}
\expandafter\def\csname R@cmp:simclr-union:lp50:e100:p:expr\endcsname{$p<0.001$}
\expandafter\def\csname R@cmp:simclr-union:lp50:e100:sdiff\endcsname{\ensuremath{-}1.9}
\expandafter\def\csname R@cmp:simclr-union:lp50:e100:tost\endcsname{1.000}
\expandafter\def\csname R@cmp:simclr-union:lp50:e100:tost:expr\endcsname{$p=1.000$}
\expandafter\def\csname R@cmp:simclr-union:lp50:e200:ci\endcsname{[+1.1, +2.2]}
\expandafter\def\csname R@cmp:simclr-union:lp50:e200:diff\endcsname{1.6}
\expandafter\def\csname R@cmp:simclr-union:lp50:e200:p\endcsname{$<$0.001}
\expandafter\def\csname R@cmp:simclr-union:lp50:e200:p:expr\endcsname{$p<0.001$}
\expandafter\def\csname R@cmp:simclr-union:lp50:e200:sdiff\endcsname{+1.6}
\expandafter\def\csname R@cmp:simclr-union:lp50:e200:tost\endcsname{0.990}
\expandafter\def\csname R@cmp:simclr-union:lp50:e200:tost:expr\endcsname{$p=0.990$}
\expandafter\def\csname R@cmp:simclr-union:lp50:e400:ci\endcsname{[+2.3, +3.4]}
\expandafter\def\csname R@cmp:simclr-union:lp50:e400:diff\endcsname{2.9}
\expandafter\def\csname R@cmp:simclr-union:lp50:e400:p\endcsname{$<$0.001}
\expandafter\def\csname R@cmp:simclr-union:lp50:e400:p:expr\endcsname{$p<0.001$}
\expandafter\def\csname R@cmp:simclr-union:lp50:e400:sdiff\endcsname{+2.9}
\expandafter\def\csname R@cmp:simclr-union:lp50:e400:tost\endcsname{1.000}
\expandafter\def\csname R@cmp:simclr-union:lp50:e400:tost:expr\endcsname{$p=1.000$}
\expandafter\def\csname R@cmp:simclr-union:lp5:e1000:ci\endcsname{[+7.8, +9.2]}
\expandafter\def\csname R@cmp:simclr-union:lp5:e1000:diff\endcsname{8.5}
\expandafter\def\csname R@cmp:simclr-union:lp5:e1000:p\endcsname{$<$0.001}
\expandafter\def\csname R@cmp:simclr-union:lp5:e1000:p:expr\endcsname{$p<0.001$}
\expandafter\def\csname R@cmp:simclr-union:lp5:e1000:sdiff\endcsname{+8.5}
\expandafter\def\csname R@cmp:simclr-union:lp5:e1000:tost\endcsname{1.000}
\expandafter\def\csname R@cmp:simclr-union:lp5:e1000:tost:expr\endcsname{$p=1.000$}
\expandafter\def\csname R@cmp:simclr-union:lp5:e100:ci\endcsname{[\ensuremath{-}0.2, +1.0]}
\expandafter\def\csname R@cmp:simclr-union:lp5:e100:diff\endcsname{0.4}
\expandafter\def\csname R@cmp:simclr-union:lp5:e100:p\endcsname{0.775}
\expandafter\def\csname R@cmp:simclr-union:lp5:e100:p:expr\endcsname{$p=0.775$}
\expandafter\def\csname R@cmp:simclr-union:lp5:e100:sdiff\endcsname{+0.4}
\expandafter\def\csname R@cmp:simclr-union:lp5:e100:tost\endcsname{0.035}
\expandafter\def\csname R@cmp:simclr-union:lp5:e100:tost:expr\endcsname{$p=0.035$}
\expandafter\def\csname R@cmp:simclr-union:lp5:e200:ci\endcsname{[+4.5, +5.8]}
\expandafter\def\csname R@cmp:simclr-union:lp5:e200:diff\endcsname{5.1}
\expandafter\def\csname R@cmp:simclr-union:lp5:e200:p\endcsname{$<$0.001}
\expandafter\def\csname R@cmp:simclr-union:lp5:e200:p:expr\endcsname{$p<0.001$}
\expandafter\def\csname R@cmp:simclr-union:lp5:e200:sdiff\endcsname{+5.1}
\expandafter\def\csname R@cmp:simclr-union:lp5:e200:tost\endcsname{1.000}
\expandafter\def\csname R@cmp:simclr-union:lp5:e200:tost:expr\endcsname{$p=1.000$}
\expandafter\def\csname R@cmp:simclr-union:lp5:e400:ci\endcsname{[+6.6, +8.1]}
\expandafter\def\csname R@cmp:simclr-union:lp5:e400:diff\endcsname{7.4}
\expandafter\def\csname R@cmp:simclr-union:lp5:e400:p\endcsname{$<$0.001}
\expandafter\def\csname R@cmp:simclr-union:lp5:e400:p:expr\endcsname{$p<0.001$}
\expandafter\def\csname R@cmp:simclr-union:lp5:e400:sdiff\endcsname{+7.4}
\expandafter\def\csname R@cmp:simclr-union:lp5:e400:tost\endcsname{1.000}
\expandafter\def\csname R@cmp:simclr-union:lp5:e400:tost:expr\endcsname{$p=1.000$}
\expandafter\def\csname R@cmp:simclrft-ce:e200:ci\endcsname{[+4.0, +5.6]}
\expandafter\def\csname R@cmp:simclrft-ce:e200:diff\endcsname{4.8}
\expandafter\def\csname R@cmp:simclrft-ce:e200:p\endcsname{$<$0.001}
\expandafter\def\csname R@cmp:simclrft-ce:e200:p:expr\endcsname{$p<0.001$}
\expandafter\def\csname R@cmp:simclrft-ce:e200:sdiff\endcsname{+4.8}
\expandafter\def\csname R@cmp:simclrft-ce:e200:tost\endcsname{1.000}
\expandafter\def\csname R@cmp:simclrft-ce:e200:tost:expr\endcsname{$p=1.000$}
\expandafter\def\csname R@cmp:stl:simclr-sub:lp50:e100:ci\endcsname{[+12.2, +14.8]}
\expandafter\def\csname R@cmp:stl:simclr-sub:lp50:e100:diff\endcsname{13.5}
\expandafter\def\csname R@cmp:stl:simclr-sub:lp50:e100:p\endcsname{$<$0.001}
\expandafter\def\csname R@cmp:stl:simclr-sub:lp50:e100:p:expr\endcsname{$p<0.001$}
\expandafter\def\csname R@cmp:stl:simclr-sub:lp50:e100:sdiff\endcsname{+13.5}
\expandafter\def\csname R@cmp:stl:simclr-sub:lp50:e100:tost\endcsname{1.000}
\expandafter\def\csname R@cmp:stl:simclr-sub:lp50:e100:tost:expr\endcsname{$p=1.000$}
\expandafter\def\csname R@cmp:stl:simclr-sub:lp50:e200:ci\endcsname{[+15.9, +19.1]}
\expandafter\def\csname R@cmp:stl:simclr-sub:lp50:e200:diff\endcsname{17.6}
\expandafter\def\csname R@cmp:stl:simclr-sub:lp50:e200:p\endcsname{$<$0.001}
\expandafter\def\csname R@cmp:stl:simclr-sub:lp50:e200:p:expr\endcsname{$p<0.001$}
\expandafter\def\csname R@cmp:stl:simclr-sub:lp50:e200:sdiff\endcsname{+17.6}
\expandafter\def\csname R@cmp:stl:simclr-sub:lp50:e200:tost\endcsname{1.000}
\expandafter\def\csname R@cmp:stl:simclr-sub:lp50:e200:tost:expr\endcsname{$p=1.000$}
\expandafter\def\csname R@cmp:stl:simclr-supcon:fm:e200:ci\endcsname{[+0.2, +0.9]}
\expandafter\def\csname R@cmp:stl:simclr-supcon:fm:e200:diff\endcsname{0.5}
\expandafter\def\csname R@cmp:stl:simclr-supcon:fm:e200:p\endcsname{0.049}
\expandafter\def\csname R@cmp:stl:simclr-supcon:fm:e200:p:expr\endcsname{$p=0.049$}
\expandafter\def\csname R@cmp:stl:simclr-supcon:fm:e200:sdiff\endcsname{+0.5}
\expandafter\def\csname R@cmp:stl:simclr-supcon:fm:e200:tost\endcsname{0.003}
\expandafter\def\csname R@cmp:stl:simclr-supcon:fm:e200:tost:expr\endcsname{$p=0.003$}
\expandafter\def\csname R@cmp:stl:simclr-supcon:ft:e100:ci\endcsname{[+4.5, +6.1]}
\expandafter\def\csname R@cmp:stl:simclr-supcon:ft:e100:diff\endcsname{5.3}
\expandafter\def\csname R@cmp:stl:simclr-supcon:ft:e100:p\endcsname{$<$0.001}
\expandafter\def\csname R@cmp:stl:simclr-supcon:ft:e100:p:expr\endcsname{$p<0.001$}
\expandafter\def\csname R@cmp:stl:simclr-supcon:ft:e100:sdiff\endcsname{+5.3}
\expandafter\def\csname R@cmp:stl:simclr-supcon:ft:e100:tost\endcsname{1.000}
\expandafter\def\csname R@cmp:stl:simclr-supcon:ft:e100:tost:expr\endcsname{$p=1.000$}
\expandafter\def\csname R@cmp:stl:simclr-supcon:ft:e200:ci\endcsname{[+5.7, +7.0]}
\expandafter\def\csname R@cmp:stl:simclr-supcon:ft:e200:diff\endcsname{6.3}
\expandafter\def\csname R@cmp:stl:simclr-supcon:ft:e200:p\endcsname{$<$0.001}
\expandafter\def\csname R@cmp:stl:simclr-supcon:ft:e200:p:expr\endcsname{$p<0.001$}
\expandafter\def\csname R@cmp:stl:simclr-supcon:ft:e200:sdiff\endcsname{+6.3}
\expandafter\def\csname R@cmp:stl:simclr-supcon:ft:e200:tost\endcsname{1.000}
\expandafter\def\csname R@cmp:stl:simclr-supcon:ft:e200:tost:expr\endcsname{$p=1.000$}
\expandafter\def\csname R@cmp:stl:simclr-supcon:fto:e200:ci\endcsname{[+2.6, +3.7]}
\expandafter\def\csname R@cmp:stl:simclr-supcon:fto:e200:diff\endcsname{3.1}
\expandafter\def\csname R@cmp:stl:simclr-supcon:fto:e200:p\endcsname{$<$0.001}
\expandafter\def\csname R@cmp:stl:simclr-supcon:fto:e200:p:expr\endcsname{$p<0.001$}
\expandafter\def\csname R@cmp:stl:simclr-supcon:fto:e200:sdiff\endcsname{+3.1}
\expandafter\def\csname R@cmp:stl:simclr-supcon:fto:e200:tost\endcsname{1.000}
\expandafter\def\csname R@cmp:stl:simclr-supcon:fto:e200:tost:expr\endcsname{$p=1.000$}
\expandafter\def\csname R@cmp:stl:simclr-supcon:lp50:e100:ci\endcsname{[\ensuremath{-}0.5, +1.6]}
\expandafter\def\csname R@cmp:stl:simclr-supcon:lp50:e100:diff\endcsname{0.6}
\expandafter\def\csname R@cmp:stl:simclr-supcon:lp50:e100:p\endcsname{0.783}
\expandafter\def\csname R@cmp:stl:simclr-supcon:lp50:e100:p:expr\endcsname{$p=0.783$}
\expandafter\def\csname R@cmp:stl:simclr-supcon:lp50:e100:sdiff\endcsname{+0.6}
\expandafter\def\csname R@cmp:stl:simclr-supcon:lp50:e100:tost\endcsname{0.217}
\expandafter\def\csname R@cmp:stl:simclr-supcon:lp50:e100:tost:expr\endcsname{$p=0.217$}
\expandafter\def\csname R@cmp:stl:simclr-supcon:lp50:e200:ci\endcsname{[+1.4, +4.5]}
\expandafter\def\csname R@cmp:stl:simclr-supcon:lp50:e200:diff\endcsname{3.0}
\expandafter\def\csname R@cmp:stl:simclr-supcon:lp50:e200:p\endcsname{0.002}
\expandafter\def\csname R@cmp:stl:simclr-supcon:lp50:e200:p:expr\endcsname{$p=0.002$}
\expandafter\def\csname R@cmp:stl:simclr-supcon:lp50:e200:sdiff\endcsname{+3.0}
\expandafter\def\csname R@cmp:stl:simclr-supcon:lp50:e200:tost\endcsname{0.991}
\expandafter\def\csname R@cmp:stl:simclr-supcon:lp50:e200:tost:expr\endcsname{$p=0.991$}
\expandafter\def\csname R@cmp:stl:simclr-union:fm:e200:ci\endcsname{[+0.4, +1.1]}
\expandafter\def\csname R@cmp:stl:simclr-union:fm:e200:diff\endcsname{0.7}
\expandafter\def\csname R@cmp:stl:simclr-union:fm:e200:p\endcsname{0.005}
\expandafter\def\csname R@cmp:stl:simclr-union:fm:e200:p:expr\endcsname{$p=0.005$}
\expandafter\def\csname R@cmp:stl:simclr-union:fm:e200:sdiff\endcsname{+0.7}
\expandafter\def\csname R@cmp:stl:simclr-union:fm:e200:tost\endcsname{0.065}
\expandafter\def\csname R@cmp:stl:simclr-union:fm:e200:tost:expr\endcsname{$p=0.065$}
\expandafter\def\csname R@cmp:stl:simclr-union:ft:e100:ci\endcsname{[+5.3, +6.6]}
\expandafter\def\csname R@cmp:stl:simclr-union:ft:e100:diff\endcsname{5.9}
\expandafter\def\csname R@cmp:stl:simclr-union:ft:e100:p\endcsname{$<$0.001}
\expandafter\def\csname R@cmp:stl:simclr-union:ft:e100:p:expr\endcsname{$p<0.001$}
\expandafter\def\csname R@cmp:stl:simclr-union:ft:e100:sdiff\endcsname{+5.9}
\expandafter\def\csname R@cmp:stl:simclr-union:ft:e100:tost\endcsname{1.000}
\expandafter\def\csname R@cmp:stl:simclr-union:ft:e100:tost:expr\endcsname{$p=1.000$}
\expandafter\def\csname R@cmp:stl:simclr-union:ft:e200:ci\endcsname{[+5.9, +7.4]}
\expandafter\def\csname R@cmp:stl:simclr-union:ft:e200:diff\endcsname{6.6}
\expandafter\def\csname R@cmp:stl:simclr-union:ft:e200:p\endcsname{$<$0.001}
\expandafter\def\csname R@cmp:stl:simclr-union:ft:e200:p:expr\endcsname{$p<0.001$}
\expandafter\def\csname R@cmp:stl:simclr-union:ft:e200:sdiff\endcsname{+6.6}
\expandafter\def\csname R@cmp:stl:simclr-union:ft:e200:tost\endcsname{1.000}
\expandafter\def\csname R@cmp:stl:simclr-union:ft:e200:tost:expr\endcsname{$p=1.000$}
\expandafter\def\csname R@cmp:stl:simclr-union:fto:e200:ci\endcsname{[+2.4, +3.9]}
\expandafter\def\csname R@cmp:stl:simclr-union:fto:e200:diff\endcsname{3.2}
\expandafter\def\csname R@cmp:stl:simclr-union:fto:e200:p\endcsname{$<$0.001}
\expandafter\def\csname R@cmp:stl:simclr-union:fto:e200:p:expr\endcsname{$p<0.001$}
\expandafter\def\csname R@cmp:stl:simclr-union:fto:e200:sdiff\endcsname{+3.2}
\expandafter\def\csname R@cmp:stl:simclr-union:fto:e200:tost\endcsname{1.000}
\expandafter\def\csname R@cmp:stl:simclr-union:fto:e200:tost:expr\endcsname{$p=1.000$}
\expandafter\def\csname R@cmp:stl:simclr-union:lp50:e100:ci\endcsname{[\ensuremath{-}0.2, +1.6]}
\expandafter\def\csname R@cmp:stl:simclr-union:lp50:e100:diff\endcsname{0.7}
\expandafter\def\csname R@cmp:stl:simclr-union:lp50:e100:p\endcsname{0.683}
\expandafter\def\csname R@cmp:stl:simclr-union:lp50:e100:p:expr\endcsname{$p=0.683$}
\expandafter\def\csname R@cmp:stl:simclr-union:lp50:e100:sdiff\endcsname{+0.7}
\expandafter\def\csname R@cmp:stl:simclr-union:lp50:e100:tost\endcsname{0.259}
\expandafter\def\csname R@cmp:stl:simclr-union:lp50:e100:tost:expr\endcsname{$p=0.259$}
\expandafter\def\csname R@cmp:stl:simclr-union:lp50:e200:ci\endcsname{[+1.0, +4.1]}
\expandafter\def\csname R@cmp:stl:simclr-union:lp50:e200:diff\endcsname{2.7}
\expandafter\def\csname R@cmp:stl:simclr-union:lp50:e200:p\endcsname{0.024}
\expandafter\def\csname R@cmp:stl:simclr-union:lp50:e200:p:expr\endcsname{$p=0.024$}
\expandafter\def\csname R@cmp:stl:simclr-union:lp50:e200:sdiff\endcsname{+2.7}
\expandafter\def\csname R@cmp:stl:simclr-union:lp50:e200:tost\endcsname{0.974}
\expandafter\def\csname R@cmp:stl:simclr-union:lp50:e200:tost:expr\endcsname{$p=0.974$}
\expandafter\def\csname R@cmp:supcon-sub:lp50:e1000:ci\endcsname{[+11.8, +13.4]}
\expandafter\def\csname R@cmp:supcon-sub:lp50:e1000:diff\endcsname{12.6}
\expandafter\def\csname R@cmp:supcon-sub:lp50:e1000:p\endcsname{$<$0.001}
\expandafter\def\csname R@cmp:supcon-sub:lp50:e1000:p:expr\endcsname{$p<0.001$}
\expandafter\def\csname R@cmp:supcon-sub:lp50:e1000:sdiff\endcsname{+12.6}
\expandafter\def\csname R@cmp:supcon-sub:lp50:e1000:tost\endcsname{1.000}
\expandafter\def\csname R@cmp:supcon-sub:lp50:e1000:tost:expr\endcsname{$p=1.000$}
\expandafter\def\csname R@cmp:supcon-sub:lp50:e100:ci\endcsname{[+6.2, +7.7]}
\expandafter\def\csname R@cmp:supcon-sub:lp50:e100:diff\endcsname{7.0}
\expandafter\def\csname R@cmp:supcon-sub:lp50:e100:p\endcsname{$<$0.001}
\expandafter\def\csname R@cmp:supcon-sub:lp50:e100:p:expr\endcsname{$p<0.001$}
\expandafter\def\csname R@cmp:supcon-sub:lp50:e100:sdiff\endcsname{+7.0}
\expandafter\def\csname R@cmp:supcon-sub:lp50:e100:tost\endcsname{1.000}
\expandafter\def\csname R@cmp:supcon-sub:lp50:e100:tost:expr\endcsname{$p=1.000$}
\expandafter\def\csname R@cmp:supcon-sub:lp50:e200:ci\endcsname{[+9.6, +10.8]}
\expandafter\def\csname R@cmp:supcon-sub:lp50:e200:diff\endcsname{10.2}
\expandafter\def\csname R@cmp:supcon-sub:lp50:e200:p\endcsname{$<$0.001}
\expandafter\def\csname R@cmp:supcon-sub:lp50:e200:p:expr\endcsname{$p<0.001$}
\expandafter\def\csname R@cmp:supcon-sub:lp50:e200:sdiff\endcsname{+10.2}
\expandafter\def\csname R@cmp:supcon-sub:lp50:e200:tost\endcsname{1.000}
\expandafter\def\csname R@cmp:supcon-sub:lp50:e200:tost:expr\endcsname{$p=1.000$}
\expandafter\def\csname R@cmp:supcon-sub:lp50:e400:ci\endcsname{[+10.8, +12.2]}
\expandafter\def\csname R@cmp:supcon-sub:lp50:e400:diff\endcsname{11.5}
\expandafter\def\csname R@cmp:supcon-sub:lp50:e400:p\endcsname{$<$0.001}
\expandafter\def\csname R@cmp:supcon-sub:lp50:e400:p:expr\endcsname{$p<0.001$}
\expandafter\def\csname R@cmp:supcon-sub:lp50:e400:sdiff\endcsname{+11.5}
\expandafter\def\csname R@cmp:supcon-sub:lp50:e400:tost\endcsname{1.000}
\expandafter\def\csname R@cmp:supcon-sub:lp50:e400:tost:expr\endcsname{$p=1.000$}
\expandafter\def\csname R@cmp:supconft-ce:e200:ci\endcsname{[\ensuremath{-}1.8, \ensuremath{-}0.2]}
\expandafter\def\csname R@cmp:supconft-ce:e200:diff\endcsname{1.0}
\expandafter\def\csname R@cmp:supconft-ce:e200:p\endcsname{0.159}
\expandafter\def\csname R@cmp:supconft-ce:e200:p:expr\endcsname{$p=0.159$}
\expandafter\def\csname R@cmp:supconft-ce:e200:sdiff\endcsname{\ensuremath{-}1.0}
\expandafter\def\csname R@cmp:supconft-ce:e200:tost\endcsname{0.515}
\expandafter\def\csname R@cmp:supconft-ce:e200:tost:expr\endcsname{$p=0.515$}
\expandafter\def\csname R@cmp:twostage-simclr:lp5:e200:ci\endcsname{[+1.3, +2.4]}
\expandafter\def\csname R@cmp:twostage-simclr:lp5:e200:diff\endcsname{1.9}
\expandafter\def\csname R@cmp:twostage-simclr:lp5:e200:p\endcsname{$<$0.001}
\expandafter\def\csname R@cmp:twostage-simclr:lp5:e200:p:expr\endcsname{$p<0.001$}
\expandafter\def\csname R@cmp:twostage-simclr:lp5:e200:sdiff\endcsname{+1.9}
\expandafter\def\csname R@cmp:twostage-simclr:lp5:e200:tost\endcsname{0.999}
\expandafter\def\csname R@cmp:twostage-simclr:lp5:e200:tost:expr\endcsname{$p=0.999$}
\expandafter\def\csname R@cmp:union-supcon:ft:e100:ci\endcsname{[\ensuremath{-}1.1, +0.1]}
\expandafter\def\csname R@cmp:union-supcon:ft:e100:diff\endcsname{0.5}
\expandafter\def\csname R@cmp:union-supcon:ft:e100:p\endcsname{0.524}
\expandafter\def\csname R@cmp:union-supcon:ft:e100:p:expr\endcsname{$p=0.524$}
\expandafter\def\csname R@cmp:union-supcon:ft:e100:sdiff\endcsname{\ensuremath{-}0.5}
\expandafter\def\csname R@cmp:union-supcon:ft:e100:tost\endcsname{0.048}
\expandafter\def\csname R@cmp:union-supcon:ft:e100:tost:expr\endcsname{$p=0.048$}
\expandafter\def\csname R@cmp:union-supcon:ft:e200:ci\endcsname{[\ensuremath{-}1.4, \ensuremath{-}0.2]}
\expandafter\def\csname R@cmp:union-supcon:ft:e200:diff\endcsname{0.8}
\expandafter\def\csname R@cmp:union-supcon:ft:e200:p\endcsname{0.165}
\expandafter\def\csname R@cmp:union-supcon:ft:e200:p:expr\endcsname{$p=0.165$}
\expandafter\def\csname R@cmp:union-supcon:ft:e200:sdiff\endcsname{\ensuremath{-}0.8}
\expandafter\def\csname R@cmp:union-supcon:ft:e200:tost\endcsname{0.291}
\expandafter\def\csname R@cmp:union-supcon:ft:e200:tost:expr\endcsname{$p=0.291$}
\expandafter\def\csname R@cmp:union-supcon:lp50:e1000:ci\endcsname{[+3.3, +4.7]}
\expandafter\def\csname R@cmp:union-supcon:lp50:e1000:diff\endcsname{4.0}
\expandafter\def\csname R@cmp:union-supcon:lp50:e1000:p\endcsname{$<$0.001}
\expandafter\def\csname R@cmp:union-supcon:lp50:e1000:p:expr\endcsname{$p<0.001$}
\expandafter\def\csname R@cmp:union-supcon:lp50:e1000:sdiff\endcsname{+4.0}
\expandafter\def\csname R@cmp:union-supcon:lp50:e1000:tost\endcsname{1.000}
\expandafter\def\csname R@cmp:union-supcon:lp50:e1000:tost:expr\endcsname{$p=1.000$}
\expandafter\def\csname R@cmp:union-supcon:lp50:e100:ci\endcsname{[+1.0, +2.0]}
\expandafter\def\csname R@cmp:union-supcon:lp50:e100:diff\endcsname{1.5}
\expandafter\def\csname R@cmp:union-supcon:lp50:e100:p\endcsname{$<$0.001}
\expandafter\def\csname R@cmp:union-supcon:lp50:e100:p:expr\endcsname{$p<0.001$}
\expandafter\def\csname R@cmp:union-supcon:lp50:e100:sdiff\endcsname{+1.5}
\expandafter\def\csname R@cmp:union-supcon:lp50:e100:tost\endcsname{0.981}
\expandafter\def\csname R@cmp:union-supcon:lp50:e100:tost:expr\endcsname{$p=0.981$}
\expandafter\def\csname R@cmp:union-supcon:lp50:e200:ci\endcsname{[+1.8, +2.8]}
\expandafter\def\csname R@cmp:union-supcon:lp50:e200:diff\endcsname{2.3}
\expandafter\def\csname R@cmp:union-supcon:lp50:e200:p\endcsname{$<$0.001}
\expandafter\def\csname R@cmp:union-supcon:lp50:e200:p:expr\endcsname{$p<0.001$}
\expandafter\def\csname R@cmp:union-supcon:lp50:e200:sdiff\endcsname{+2.3}
\expandafter\def\csname R@cmp:union-supcon:lp50:e200:tost\endcsname{1.000}
\expandafter\def\csname R@cmp:union-supcon:lp50:e200:tost:expr\endcsname{$p=1.000$}
\expandafter\def\csname R@cmp:union-supcon:lp50:e400:ci\endcsname{[+2.4, +3.6]}
\expandafter\def\csname R@cmp:union-supcon:lp50:e400:diff\endcsname{3.0}
\expandafter\def\csname R@cmp:union-supcon:lp50:e400:p\endcsname{$<$0.001}
\expandafter\def\csname R@cmp:union-supcon:lp50:e400:p:expr\endcsname{$p<0.001$}
\expandafter\def\csname R@cmp:union-supcon:lp50:e400:sdiff\endcsname{+3.0}
\expandafter\def\csname R@cmp:union-supcon:lp50:e400:tost\endcsname{1.000}
\expandafter\def\csname R@cmp:union-supcon:lp50:e400:tost:expr\endcsname{$p=1.000$}
\expandafter\def\csname R@cmp:union-supcon:lp5:e100:ci\endcsname{[\ensuremath{-}1.6, +0.2]}
\expandafter\def\csname R@cmp:union-supcon:lp5:e100:diff\endcsname{0.7}
\expandafter\def\csname R@cmp:union-supcon:lp5:e100:p\endcsname{0.775}
\expandafter\def\csname R@cmp:union-supcon:lp5:e100:p:expr\endcsname{$p=0.775$}
\expandafter\def\csname R@cmp:union-supcon:lp5:e100:sdiff\endcsname{\ensuremath{-}0.7}
\expandafter\def\csname R@cmp:union-supcon:lp5:e100:tost\endcsname{0.224}
\expandafter\def\csname R@cmp:union-supcon:lp5:e100:tost:expr\endcsname{$p=0.224$}
\expandafter\def\csname R@cmp:union-supcon:lp5:e200:ci\endcsname{[\ensuremath{-}1.4, \ensuremath{-}0.2]}
\expandafter\def\csname R@cmp:union-supcon:lp5:e200:diff\endcsname{0.8}
\expandafter\def\csname R@cmp:union-supcon:lp5:e200:p\endcsname{0.159}
\expandafter\def\csname R@cmp:union-supcon:lp5:e200:p:expr\endcsname{$p=0.159$}
\expandafter\def\csname R@cmp:union-supcon:lp5:e200:sdiff\endcsname{\ensuremath{-}0.8}
\expandafter\def\csname R@cmp:union-supcon:lp5:e200:tost\endcsname{0.245}
\expandafter\def\csname R@cmp:union-supcon:lp5:e200:tost:expr\endcsname{$p=0.245$}
\expandafter\def\csname R@cmp:unionunif-union:ft:e100:ci\endcsname{[+1.1, +2.3]}
\expandafter\def\csname R@cmp:unionunif-union:ft:e100:diff\endcsname{1.7}
\expandafter\def\csname R@cmp:unionunif-union:ft:e100:p\endcsname{$<$0.001}
\expandafter\def\csname R@cmp:unionunif-union:ft:e100:p:expr\endcsname{$p<0.001$}
\expandafter\def\csname R@cmp:unionunif-union:ft:e100:sdiff\endcsname{+1.7}
\expandafter\def\csname R@cmp:unionunif-union:ft:e100:tost\endcsname{0.990}
\expandafter\def\csname R@cmp:unionunif-union:ft:e100:tost:expr\endcsname{$p=0.990$}
\expandafter\def\csname R@cmp:unionunif-union:ft:e200:ci\endcsname{[+1.2, +2.4]}
\expandafter\def\csname R@cmp:unionunif-union:ft:e200:diff\endcsname{1.8}
\expandafter\def\csname R@cmp:unionunif-union:ft:e200:p\endcsname{$<$0.001}
\expandafter\def\csname R@cmp:unionunif-union:ft:e200:p:expr\endcsname{$p<0.001$}
\expandafter\def\csname R@cmp:unionunif-union:ft:e200:sdiff\endcsname{+1.8}
\expandafter\def\csname R@cmp:unionunif-union:ft:e200:tost\endcsname{0.994}
\expandafter\def\csname R@cmp:unionunif-union:ft:e200:tost:expr\endcsname{$p=0.994$}
\expandafter\def\csname R@cmp:unionunif-union:lp50:e100:ci\endcsname{[+0.0, +0.9]}
\expandafter\def\csname R@cmp:unionunif-union:lp50:e100:diff\endcsname{0.5}
\expandafter\def\csname R@cmp:unionunif-union:lp50:e100:p\endcsname{0.449}
\expandafter\def\csname R@cmp:unionunif-union:lp50:e100:p:expr\endcsname{$p=0.449$}
\expandafter\def\csname R@cmp:unionunif-union:lp50:e100:sdiff\endcsname{+0.5}
\expandafter\def\csname R@cmp:unionunif-union:lp50:e100:tost\endcsname{0.012}
\expandafter\def\csname R@cmp:unionunif-union:lp50:e100:tost:expr\endcsname{$p=0.012$}
\expandafter\def\csname R@cmp:unionunif-union:lp50:e200:ci\endcsname{[+0.3, +1.5]}
\expandafter\def\csname R@cmp:unionunif-union:lp50:e200:diff\endcsname{0.9}
\expandafter\def\csname R@cmp:unionunif-union:lp50:e200:p\endcsname{0.075}
\expandafter\def\csname R@cmp:unionunif-union:lp50:e200:p:expr\endcsname{$p=0.075$}
\expandafter\def\csname R@cmp:unionunif-union:lp50:e200:sdiff\endcsname{+0.9}
\expandafter\def\csname R@cmp:unionunif-union:lp50:e200:tost\endcsname{0.347}
\expandafter\def\csname R@cmp:unionunif-union:lp50:e200:tost:expr\endcsname{$p=0.347$}
\expandafter\def\csname R@d:c100:simclr-supcon:ft:e100\endcsname{6.4}
\expandafter\def\csname R@d:c100:simclr-supcon:ft:e200\endcsname{12.1}
\expandafter\def\csname R@d:c100:simclr-supcon:lp50:e100\endcsname{3.6}
\expandafter\def\csname R@d:c100:simclr-supcon:lp50:e200\endcsname{9.3}
\expandafter\def\csname R@d:c100:simclr-supcon:lp5:e100\endcsname{1.7}
\expandafter\def\csname R@d:c100:simclr-supcon:lp5:e200\endcsname{10.6}
\expandafter\def\csname R@d:c100:simclr-union:ft:e100\endcsname{3.0}
\expandafter\def\csname R@d:c100:simclr-union:ft:e200\endcsname{11.5}
\expandafter\def\csname R@d:c100:simclr-union:lp50:e100\endcsname{1.5}
\expandafter\def\csname R@d:c100:simclr-union:lp50:e200\endcsname{2.0}
\expandafter\def\csname R@d:c100:simclr-union:lp5:e100\endcsname{1.5}
\expandafter\def\csname R@d:c100:simclr-union:lp5:e200\endcsname{9.7}
\expandafter\def\csname R@d:dist-ft:simclr\endcsname{1.6}
\expandafter\def\csname R@d:fm-b3:simclr\endcsname{0.5}
\expandafter\def\csname R@d:fm-b3:supcon\endcsname{0.9}
\expandafter\def\csname R@d:fm-ft:byol_all_e200\endcsname{5.6}
\expandafter\def\csname R@d:fm-ft:simclr\endcsname{5.9}
\expandafter\def\csname R@d:fm-ft:simclr_all_e200\endcsname{5.9}
\expandafter\def\csname R@d:fm-ft:supcon_lab_f0.1_e200\endcsname{11.4}
\expandafter\def\csname R@d:fm-ft:union_f0.1_e200\endcsname{11.9}
\expandafter\def\csname R@d:fm-scratch:simclr\endcsname{3.7}
\expandafter\def\csname R@d:fto-ft:byol_all_e200\endcsname{4.4}
\expandafter\def\csname R@d:fto-ft:simclr_all_e200\endcsname{1.4}
\expandafter\def\csname R@d:fto-ft:supcon_lab_f0.1_e200\endcsname{4.7}
\expandafter\def\csname R@d:fto-ft:union_f0.1_e200\endcsname{4.8}
\expandafter\def\csname R@d:ftt-ft:byol_all_e200\endcsname{4.6}
\expandafter\def\csname R@d:ftt-ft:simclr_all_e200\endcsname{1.1}
\expandafter\def\csname R@d:ftt-ft:supcon_lab_f0.1_e200\endcsname{1.1}
\expandafter\def\csname R@d:ftt-ft:union_f0.1_e200\endcsname{0.4}
\expandafter\def\csname R@d:ftt-ftd:byol_all_e200\endcsname{4.2}
\expandafter\def\csname R@d:ftt-ftd:simclr_all_e200\endcsname{0.6}
\expandafter\def\csname R@d:ftt-ftd:supcon_lab_f0.1_e200\endcsname{1.0}
\expandafter\def\csname R@d:ftt-ftd:union_f0.1_e200\endcsname{0.4}
\expandafter\def\csname R@d:ftx-ft:supcon_lab_f0.1_e200\endcsname{0.1}
\expandafter\def\csname R@d:ftx-ft:union_f0.1_e200\endcsname{0.4}
\expandafter\def\csname R@d:r50:simclr-supcon:ft:e100\endcsname{2.1}
\expandafter\def\csname R@d:r50:simclr-supcon:ft:e200\endcsname{6.2}
\expandafter\def\csname R@d:r50:simclr-supcon:lp50:e100\endcsname{0.6}
\expandafter\def\csname R@d:r50:simclr-supcon:lp50:e200\endcsname{4.3}
\expandafter\def\csname R@d:r50:simclr-supcon:lp5:e100\endcsname{0.3}
\expandafter\def\csname R@d:r50:simclr-supcon:lp5:e200\endcsname{5.3}
\expandafter\def\csname R@d:r50:simclr-union:ft:e100\endcsname{3.2}
\expandafter\def\csname R@d:r50:simclr-union:ft:e200\endcsname{8.2}
\expandafter\def\csname R@d:r50:simclr-union:lp50:e100\endcsname{1.4}
\expandafter\def\csname R@d:r50:simclr-union:lp50:e200\endcsname{2.1}
\expandafter\def\csname R@d:r50:simclr-union:lp5:e100\endcsname{1.4}
\expandafter\def\csname R@d:r50:simclr-union:lp5:e200\endcsname{8.4}
\expandafter\def\csname R@d:simclr-sub:ft:e100\endcsname{4.8}
\expandafter\def\csname R@d:simclr-sub:ft:e1000\endcsname{10.0}
\expandafter\def\csname R@d:simclr-sub:ft:e200\endcsname{9.0}
\expandafter\def\csname R@d:simclr-sub:ft:e400\endcsname{10.6}
\expandafter\def\csname R@d:simclr-sub:knn:e100\endcsname{5.8}
\expandafter\def\csname R@d:simclr-sub:knn:e1000\endcsname{24.3}
\expandafter\def\csname R@d:simclr-sub:knn:e200\endcsname{14.4}
\expandafter\def\csname R@d:simclr-sub:knn:e400\endcsname{20.9}
\expandafter\def\csname R@d:simclr-sub:lp50:e100\endcsname{6.6}
\expandafter\def\csname R@d:simclr-sub:lp50:e1000\endcsname{19.2}
\expandafter\def\csname R@d:simclr-sub:lp50:e200\endcsname{14.1}
\expandafter\def\csname R@d:simclr-sub:lp50:e400\endcsname{17.4}
\expandafter\def\csname R@d:simclr-sub:lp5:e100\endcsname{9.1}
\expandafter\def\csname R@d:simclr-sub:lp5:e1000\endcsname{25.8}
\expandafter\def\csname R@d:simclr-sub:lp5:e200\endcsname{16.6}
\expandafter\def\csname R@d:simclr-sub:lp5:e400\endcsname{22.6}
\expandafter\def\csname R@d:simclr-subbest:lp50:e100\endcsname{6.6}
\expandafter\def\csname R@d:simclr-subbest:lp50:e1000\endcsname{13.5}
\expandafter\def\csname R@d:simclr-subbest:lp50:e200\endcsname{10.7}
\expandafter\def\csname R@d:simclr-subbest:lp50:e400\endcsname{12.8}
\expandafter\def\csname R@d:simclr-supcon:fm:e200\endcsname{0.4}
\expandafter\def\csname R@d:simclr-supcon:ft:e100\endcsname{3.3}
\expandafter\def\csname R@d:simclr-supcon:ft:e1000\endcsname{8.3}
\expandafter\def\csname R@d:simclr-supcon:ft:e200\endcsname{5.9}
\expandafter\def\csname R@d:simclr-supcon:ft:e25\endcsname{3.2}
\expandafter\def\csname R@d:simclr-supcon:ft:e400\endcsname{7.9}
\expandafter\def\csname R@d:simclr-supcon:fto:e100\endcsname{0.6}
\expandafter\def\csname R@d:simclr-supcon:fto:e200\endcsname{2.6}
\expandafter\def\csname R@d:simclr-supcon:fts:e100\endcsname{1.5}
\expandafter\def\csname R@d:simclr-supcon:fts:e200\endcsname{6.8}
\expandafter\def\csname R@d:simclr-supcon:knn:e10\endcsname{20.7}
\expandafter\def\csname R@d:simclr-supcon:knn:e100\endcsname{2.4}
\expandafter\def\csname R@d:simclr-supcon:knn:e1000\endcsname{8.3}
\expandafter\def\csname R@d:simclr-supcon:knn:e200\endcsname{3.3}
\expandafter\def\csname R@d:simclr-supcon:knn:e25\endcsname{13.4}
\expandafter\def\csname R@d:simclr-supcon:knn:e400\endcsname{6.5}
\expandafter\def\csname R@d:simclr-supcon:knn:e50\endcsname{8.4}
\expandafter\def\csname R@d:simclr-supcon:lp50:e10\endcsname{13.3}
\expandafter\def\csname R@d:simclr-supcon:lp50:e100\endcsname{0.4}
\expandafter\def\csname R@d:simclr-supcon:lp50:e1000\endcsname{6.6}
\expandafter\def\csname R@d:simclr-supcon:lp50:e200\endcsname{3.9}
\expandafter\def\csname R@d:simclr-supcon:lp50:e25\endcsname{8.3}
\expandafter\def\csname R@d:simclr-supcon:lp50:e400\endcsname{5.9}
\expandafter\def\csname R@d:simclr-supcon:lp50:e50\endcsname{4.2}
\expandafter\def\csname R@d:simclr-supcon:lp5:e10\endcsname{15.0}
\expandafter\def\csname R@d:simclr-supcon:lp5:e100\endcsname{0.2}
\expandafter\def\csname R@d:simclr-supcon:lp5:e1000\endcsname{8.8}
\expandafter\def\csname R@d:simclr-supcon:lp5:e200\endcsname{4.3}
\expandafter\def\csname R@d:simclr-supcon:lp5:e25\endcsname{9.6}
\expandafter\def\csname R@d:simclr-supcon:lp5:e400\endcsname{6.9}
\expandafter\def\csname R@d:simclr-supcon:lp5:e50\endcsname{4.7}
\expandafter\def\csname R@d:simclr-union:f0.01:sh0.03:lpf\endcsname{21.4}
\expandafter\def\csname R@d:simclr-union:fm:e200\endcsname{0.7}
\expandafter\def\csname R@d:simclr-union:ft:e100\endcsname{3.9}
\expandafter\def\csname R@d:simclr-union:ft:e1000\endcsname{7.9}
\expandafter\def\csname R@d:simclr-union:ft:e200\endcsname{6.7}
\expandafter\def\csname R@d:simclr-union:ft:e25\endcsname{2.3}
\expandafter\def\csname R@d:simclr-union:ft:e400\endcsname{8.8}
\expandafter\def\csname R@d:simclr-union:fto:e100\endcsname{0.9}
\expandafter\def\csname R@d:simclr-union:fto:e200\endcsname{3.3}
\expandafter\def\csname R@d:simclr-union:fts:e100\endcsname{1.8}
\expandafter\def\csname R@d:simclr-union:fts:e200\endcsname{7.3}
\expandafter\def\csname R@d:simclr-union:knn:e10\endcsname{15.0}
\expandafter\def\csname R@d:simclr-union:knn:e100\endcsname{3.4}
\expandafter\def\csname R@d:simclr-union:knn:e1000\endcsname{3.6}
\expandafter\def\csname R@d:simclr-union:knn:e200\endcsname{1.4}
\expandafter\def\csname R@d:simclr-union:knn:e25\endcsname{13.0}
\expandafter\def\csname R@d:simclr-union:knn:e400\endcsname{3.5}
\expandafter\def\csname R@d:simclr-union:knn:e50\endcsname{9.2}
\expandafter\def\csname R@d:simclr-union:lp50:e10\endcsname{9.9}
\expandafter\def\csname R@d:simclr-union:lp50:e100\endcsname{1.9}
\expandafter\def\csname R@d:simclr-union:lp50:e1000\endcsname{2.6}
\expandafter\def\csname R@d:simclr-union:lp50:e200\endcsname{1.6}
\expandafter\def\csname R@d:simclr-union:lp50:e25\endcsname{8.5}
\expandafter\def\csname R@d:simclr-union:lp50:e400\endcsname{2.9}
\expandafter\def\csname R@d:simclr-union:lp50:e50\endcsname{5.4}
\expandafter\def\csname R@d:simclr-union:lp5:e10\endcsname{10.9}
\expandafter\def\csname R@d:simclr-union:lp5:e100\endcsname{0.4}
\expandafter\def\csname R@d:simclr-union:lp5:e1000\endcsname{8.5}
\expandafter\def\csname R@d:simclr-union:lp5:e200\endcsname{5.1}
\expandafter\def\csname R@d:simclr-union:lp5:e25\endcsname{9.3}
\expandafter\def\csname R@d:simclr-union:lp5:e400\endcsname{7.4}
\expandafter\def\csname R@d:simclr-union:lp5:e50\endcsname{5.5}
\expandafter\def\csname R@d:simclr-unionunif:ft:e100\endcsname{2.2}
\expandafter\def\csname R@d:simclr-unionunif:ft:e200\endcsname{4.9}
\expandafter\def\csname R@d:simclr-unionunif:lp50:e100\endcsname{2.4}
\expandafter\def\csname R@d:simclr-unionunif:lp50:e200\endcsname{0.8}
\expandafter\def\csname R@d:steps900\endcsname{4.3}
\expandafter\def\csname R@d:stl:simclr-sub:ft:e100\endcsname{7.1}
\expandafter\def\csname R@d:stl:simclr-sub:ft:e200\endcsname{8.2}
\expandafter\def\csname R@d:stl:simclr-sub:knn:e100\endcsname{10.8}
\expandafter\def\csname R@d:stl:simclr-sub:knn:e200\endcsname{17.0}
\expandafter\def\csname R@d:stl:simclr-sub:lp5:e100\endcsname{13.5}
\expandafter\def\csname R@d:stl:simclr-sub:lp5:e200\endcsname{17.6}
\expandafter\def\csname R@d:stl:simclr-supcon:fm:e200\endcsname{0.5}
\expandafter\def\csname R@d:stl:simclr-supcon:ft:e100\endcsname{5.3}
\expandafter\def\csname R@d:stl:simclr-supcon:ft:e200\endcsname{6.3}
\expandafter\def\csname R@d:stl:simclr-supcon:fto:e200\endcsname{3.1}
\expandafter\def\csname R@d:stl:simclr-supcon:knn:e100\endcsname{2.8}
\expandafter\def\csname R@d:stl:simclr-supcon:knn:e200\endcsname{0.7}
\expandafter\def\csname R@d:stl:simclr-supcon:lp5:e100\endcsname{0.6}
\expandafter\def\csname R@d:stl:simclr-supcon:lp5:e200\endcsname{3.0}
\expandafter\def\csname R@d:stl:simclr-union:fm:e200\endcsname{0.7}
\expandafter\def\csname R@d:stl:simclr-union:ft:e100\endcsname{5.9}
\expandafter\def\csname R@d:stl:simclr-union:ft:e200\endcsname{6.6}
\expandafter\def\csname R@d:stl:simclr-union:fto:e200\endcsname{3.2}
\expandafter\def\csname R@d:stl:simclr-union:knn:e100\endcsname{2.9}
\expandafter\def\csname R@d:stl:simclr-union:knn:e200\endcsname{0.6}
\expandafter\def\csname R@d:stl:simclr-union:lp5:e100\endcsname{0.7}
\expandafter\def\csname R@d:stl:simclr-union:lp5:e200\endcsname{2.7}
\expandafter\def\csname R@d:supcon-hold:lp5\endcsname{\ensuremath{-}2.3}
\expandafter\def\csname R@d:supcon-sub:ft:e100\endcsname{1.5}
\expandafter\def\csname R@d:supcon-sub:ft:e1000\endcsname{1.7}
\expandafter\def\csname R@d:supcon-sub:ft:e200\endcsname{3.1}
\expandafter\def\csname R@d:supcon-sub:ft:e400\endcsname{2.7}
\expandafter\def\csname R@d:supcon-sub:knn:e100\endcsname{8.2}
\expandafter\def\csname R@d:supcon-sub:knn:e1000\endcsname{15.9}
\expandafter\def\csname R@d:supcon-sub:knn:e200\endcsname{11.2}
\expandafter\def\csname R@d:supcon-sub:knn:e400\endcsname{14.4}
\expandafter\def\csname R@d:supcon-sub:lp50:e100\endcsname{7.0}
\expandafter\def\csname R@d:supcon-sub:lp50:e1000\endcsname{12.6}
\expandafter\def\csname R@d:supcon-sub:lp50:e200\endcsname{10.2}
\expandafter\def\csname R@d:supcon-sub:lp50:e400\endcsname{11.5}
\expandafter\def\csname R@d:supcon-sub:lp5:e100\endcsname{9.3}
\expandafter\def\csname R@d:supcon-sub:lp5:e1000\endcsname{17.0}
\expandafter\def\csname R@d:supcon-sub:lp5:e200\endcsname{12.3}
\expandafter\def\csname R@d:supcon-sub:lp5:e400\endcsname{15.7}
\expandafter\def\csname R@d:tin:simclr-supcon:ft:e100\endcsname{6.7}
\expandafter\def\csname R@d:tin:simclr-supcon:ft:e200\endcsname{8.9}
\expandafter\def\csname R@d:tin:simclr-supcon:lp50:e100\endcsname{2.2}
\expandafter\def\csname R@d:tin:simclr-supcon:lp50:e200\endcsname{6.8}
\expandafter\def\csname R@d:tin:simclr-supcon:lp5:e100\endcsname{1.9}
\expandafter\def\csname R@d:tin:simclr-supcon:lp5:e200\endcsname{6.9}
\expandafter\def\csname R@d:tin:simclr-union:ft:e100\endcsname{1.8}
\expandafter\def\csname R@d:tin:simclr-union:ft:e200\endcsname{7.0}
\expandafter\def\csname R@d:tin:simclr-union:lp50:e100\endcsname{2.4}
\expandafter\def\csname R@d:tin:simclr-union:lp50:e200\endcsname{2.6}
\expandafter\def\csname R@d:tin:simclr-union:lp5:e100\endcsname{0.4}
\expandafter\def\csname R@d:tin:simclr-union:lp5:e200\endcsname{11.8}
\expandafter\def\csname R@d:twostage-simclr:ft\endcsname{0.3}
\expandafter\def\csname R@d:twostage-simclr:lp5\endcsname{1.9}
\expandafter\def\csname R@d:twostage-simclr:lp50\endcsname{1.1}
\expandafter\def\csname R@d:twostage-supcon:lp5\endcsname{6.2}
\expandafter\def\csname R@d:union-hold:lp5\endcsname{+0.9}
\expandafter\def\csname R@d:union-supcon:fm:e200\endcsname{0.3}
\expandafter\def\csname R@d:union-supcon:ft:e100\endcsname{0.5}
\expandafter\def\csname R@d:union-supcon:ft:e1000\endcsname{0.3}
\expandafter\def\csname R@d:union-supcon:ft:e200\endcsname{0.8}
\expandafter\def\csname R@d:union-supcon:ft:e25\endcsname{0.8}
\expandafter\def\csname R@d:union-supcon:ft:e400\endcsname{0.9}
\expandafter\def\csname R@d:union-supcon:fto:e100\endcsname{0.2}
\expandafter\def\csname R@d:union-supcon:fto:e200\endcsname{0.7}
\expandafter\def\csname R@d:union-supcon:fts:e100\endcsname{0.3}
\expandafter\def\csname R@d:union-supcon:fts:e200\endcsname{0.5}
\expandafter\def\csname R@d:union-supcon:knn:e10\endcsname{5.7}
\expandafter\def\csname R@d:union-supcon:knn:e100\endcsname{1.0}
\expandafter\def\csname R@d:union-supcon:knn:e1000\endcsname{4.7}
\expandafter\def\csname R@d:union-supcon:knn:e200\endcsname{1.9}
\expandafter\def\csname R@d:union-supcon:knn:e25\endcsname{0.4}
\expandafter\def\csname R@d:union-supcon:knn:e400\endcsname{3.0}
\expandafter\def\csname R@d:union-supcon:knn:e50\endcsname{0.9}
\expandafter\def\csname R@d:union-supcon:lp50:e10\endcsname{3.5}
\expandafter\def\csname R@d:union-supcon:lp50:e100\endcsname{1.5}
\expandafter\def\csname R@d:union-supcon:lp50:e1000\endcsname{4.0}
\expandafter\def\csname R@d:union-supcon:lp50:e200\endcsname{2.3}
\expandafter\def\csname R@d:union-supcon:lp50:e25\endcsname{0.2}
\expandafter\def\csname R@d:union-supcon:lp50:e400\endcsname{3.0}
\expandafter\def\csname R@d:union-supcon:lp50:e50\endcsname{1.1}
\expandafter\def\csname R@d:union-supcon:lp5:e10\endcsname{4.1}
\expandafter\def\csname R@d:union-supcon:lp5:e100\endcsname{0.7}
\expandafter\def\csname R@d:union-supcon:lp5:e1000\endcsname{0.3}
\expandafter\def\csname R@d:union-supcon:lp5:e200\endcsname{0.8}
\expandafter\def\csname R@d:union-supcon:lp5:e25\endcsname{0.3}
\expandafter\def\csname R@d:union-supcon:lp5:e400\endcsname{0.5}
\expandafter\def\csname R@d:union-supcon:lp5:e50\endcsname{0.8}
\expandafter\def\csname R@d:valstage:lr\endcsname{0.3}
\expandafter\def\csname R@distill_simclr_all_e200:clf\endcsname{90.0}
\expandafter\def\csname R@distill_simclr_all_e200:clf:n\endcsname{3}
\expandafter\def\csname R@distill_simclr_all_e200:clf:pm\endcsname{90.0\,$\pm$\,0.2}
\expandafter\def\csname R@distill_simclr_all_e200:knn\endcsname{90.1}
\expandafter\def\csname R@distill_simclr_all_e200:knn:n\endcsname{3}
\expandafter\def\csname R@distill_simclr_all_e200:knn:pm\endcsname{90.1\,$\pm$\,0.2}
\expandafter\def\csname R@distill_simclr_all_e200:lp50\endcsname{90.9}
\expandafter\def\csname R@distill_simclr_all_e200:lp50:n\endcsname{3}
\expandafter\def\csname R@distill_simclr_all_e200:lp50:pm\endcsname{90.9\,$\pm$\,0.2}
\expandafter\def\csname R@distill_simclr_all_e200:time\endcsname{19}
\expandafter\def\csname R@ds:c100:simclr-supcon:ft:e100\endcsname{+6.4}
\expandafter\def\csname R@ds:c100:simclr-supcon:ft:e200\endcsname{+12.1}
\expandafter\def\csname R@ds:c100:simclr-supcon:lp50:e100\endcsname{+3.6}
\expandafter\def\csname R@ds:c100:simclr-supcon:lp50:e200\endcsname{+9.3}
\expandafter\def\csname R@ds:c100:simclr-supcon:lp5:e100\endcsname{+1.7}
\expandafter\def\csname R@ds:c100:simclr-supcon:lp5:e200\endcsname{+10.6}
\expandafter\def\csname R@ds:c100:simclr-union:ft:e100\endcsname{+3.0}
\expandafter\def\csname R@ds:c100:simclr-union:ft:e200\endcsname{+11.5}
\expandafter\def\csname R@ds:c100:simclr-union:lp50:e100\endcsname{\ensuremath{-}1.5}
\expandafter\def\csname R@ds:c100:simclr-union:lp50:e200\endcsname{+2.0}
\expandafter\def\csname R@ds:c100:simclr-union:lp5:e100\endcsname{\ensuremath{-}1.5}
\expandafter\def\csname R@ds:c100:simclr-union:lp5:e200\endcsname{+9.7}
\expandafter\def\csname R@ds:dist-ft:simclr\endcsname{+1.6}
\expandafter\def\csname R@ds:fm-b3:simclr\endcsname{\ensuremath{-}0.5}
\expandafter\def\csname R@ds:fm-b3:supcon\endcsname{\ensuremath{-}0.9}
\expandafter\def\csname R@ds:fm-ft:byol_all_e200\endcsname{+5.6}
\expandafter\def\csname R@ds:fm-ft:simclr\endcsname{+5.9}
\expandafter\def\csname R@ds:fm-ft:simclr_all_e200\endcsname{+5.9}
\expandafter\def\csname R@ds:fm-ft:supcon_lab_f0.1_e200\endcsname{+11.4}
\expandafter\def\csname R@ds:fm-ft:union_f0.1_e200\endcsname{+11.9}
\expandafter\def\csname R@ds:fm-scratch:simclr\endcsname{+3.7}
\expandafter\def\csname R@ds:fto-ft:byol_all_e200\endcsname{+4.4}
\expandafter\def\csname R@ds:fto-ft:simclr_all_e200\endcsname{+1.4}
\expandafter\def\csname R@ds:fto-ft:supcon_lab_f0.1_e200\endcsname{+4.7}
\expandafter\def\csname R@ds:fto-ft:union_f0.1_e200\endcsname{+4.8}
\expandafter\def\csname R@ds:ftt-ft:byol_all_e200\endcsname{+4.6}
\expandafter\def\csname R@ds:ftt-ft:simclr_all_e200\endcsname{+1.1}
\expandafter\def\csname R@ds:ftt-ft:supcon_lab_f0.1_e200\endcsname{\ensuremath{-}1.1}
\expandafter\def\csname R@ds:ftt-ft:union_f0.1_e200\endcsname{+0.4}
\expandafter\def\csname R@ds:ftt-ftd:byol_all_e200\endcsname{+4.2}
\expandafter\def\csname R@ds:ftt-ftd:simclr_all_e200\endcsname{+0.6}
\expandafter\def\csname R@ds:ftt-ftd:supcon_lab_f0.1_e200\endcsname{\ensuremath{-}1.0}
\expandafter\def\csname R@ds:ftt-ftd:union_f0.1_e200\endcsname{\ensuremath{-}0.4}
\expandafter\def\csname R@ds:ftx-ft:supcon_lab_f0.1_e200\endcsname{+0.1}
\expandafter\def\csname R@ds:ftx-ft:union_f0.1_e200\endcsname{+0.4}
\expandafter\def\csname R@ds:r50:simclr-supcon:ft:e100\endcsname{+2.1}
\expandafter\def\csname R@ds:r50:simclr-supcon:ft:e200\endcsname{+6.2}
\expandafter\def\csname R@ds:r50:simclr-supcon:lp50:e100\endcsname{\ensuremath{-}0.6}
\expandafter\def\csname R@ds:r50:simclr-supcon:lp50:e200\endcsname{+4.3}
\expandafter\def\csname R@ds:r50:simclr-supcon:lp5:e100\endcsname{\ensuremath{-}0.3}
\expandafter\def\csname R@ds:r50:simclr-supcon:lp5:e200\endcsname{+5.3}
\expandafter\def\csname R@ds:r50:simclr-union:ft:e100\endcsname{+3.2}
\expandafter\def\csname R@ds:r50:simclr-union:ft:e200\endcsname{+8.2}
\expandafter\def\csname R@ds:r50:simclr-union:lp50:e100\endcsname{\ensuremath{-}1.4}
\expandafter\def\csname R@ds:r50:simclr-union:lp50:e200\endcsname{+2.1}
\expandafter\def\csname R@ds:r50:simclr-union:lp5:e100\endcsname{+1.4}
\expandafter\def\csname R@ds:r50:simclr-union:lp5:e200\endcsname{+8.4}
\expandafter\def\csname R@ds:simclr-sub:ft:e100\endcsname{+4.8}
\expandafter\def\csname R@ds:simclr-sub:ft:e1000\endcsname{+10.0}
\expandafter\def\csname R@ds:simclr-sub:ft:e200\endcsname{+9.0}
\expandafter\def\csname R@ds:simclr-sub:ft:e400\endcsname{+10.6}
\expandafter\def\csname R@ds:simclr-sub:knn:e100\endcsname{+5.8}
\expandafter\def\csname R@ds:simclr-sub:knn:e1000\endcsname{+24.3}
\expandafter\def\csname R@ds:simclr-sub:knn:e200\endcsname{+14.4}
\expandafter\def\csname R@ds:simclr-sub:knn:e400\endcsname{+20.9}
\expandafter\def\csname R@ds:simclr-sub:lp50:e100\endcsname{+6.6}
\expandafter\def\csname R@ds:simclr-sub:lp50:e1000\endcsname{+19.2}
\expandafter\def\csname R@ds:simclr-sub:lp50:e200\endcsname{+14.1}
\expandafter\def\csname R@ds:simclr-sub:lp50:e400\endcsname{+17.4}
\expandafter\def\csname R@ds:simclr-sub:lp5:e100\endcsname{+9.1}
\expandafter\def\csname R@ds:simclr-sub:lp5:e1000\endcsname{+25.8}
\expandafter\def\csname R@ds:simclr-sub:lp5:e200\endcsname{+16.6}
\expandafter\def\csname R@ds:simclr-sub:lp5:e400\endcsname{+22.6}
\expandafter\def\csname R@ds:simclr-subbest:lp50:e100\endcsname{+6.6}
\expandafter\def\csname R@ds:simclr-subbest:lp50:e1000\endcsname{+13.5}
\expandafter\def\csname R@ds:simclr-subbest:lp50:e200\endcsname{+10.7}
\expandafter\def\csname R@ds:simclr-subbest:lp50:e400\endcsname{+12.8}
\expandafter\def\csname R@ds:simclr-supcon:fm:e200\endcsname{+0.4}
\expandafter\def\csname R@ds:simclr-supcon:ft:e100\endcsname{+3.3}
\expandafter\def\csname R@ds:simclr-supcon:ft:e1000\endcsname{+8.3}
\expandafter\def\csname R@ds:simclr-supcon:ft:e200\endcsname{+5.9}
\expandafter\def\csname R@ds:simclr-supcon:ft:e25\endcsname{\ensuremath{-}3.2}
\expandafter\def\csname R@ds:simclr-supcon:ft:e400\endcsname{+7.9}
\expandafter\def\csname R@ds:simclr-supcon:fto:e100\endcsname{+0.6}
\expandafter\def\csname R@ds:simclr-supcon:fto:e200\endcsname{+2.6}
\expandafter\def\csname R@ds:simclr-supcon:fts:e100\endcsname{+1.5}
\expandafter\def\csname R@ds:simclr-supcon:fts:e200\endcsname{+6.8}
\expandafter\def\csname R@ds:simclr-supcon:knn:e10\endcsname{\ensuremath{-}20.7}
\expandafter\def\csname R@ds:simclr-supcon:knn:e100\endcsname{\ensuremath{-}2.4}
\expandafter\def\csname R@ds:simclr-supcon:knn:e1000\endcsname{+8.3}
\expandafter\def\csname R@ds:simclr-supcon:knn:e200\endcsname{+3.3}
\expandafter\def\csname R@ds:simclr-supcon:knn:e25\endcsname{\ensuremath{-}13.4}
\expandafter\def\csname R@ds:simclr-supcon:knn:e400\endcsname{+6.5}
\expandafter\def\csname R@ds:simclr-supcon:knn:e50\endcsname{\ensuremath{-}8.4}
\expandafter\def\csname R@ds:simclr-supcon:lp50:e10\endcsname{\ensuremath{-}13.3}
\expandafter\def\csname R@ds:simclr-supcon:lp50:e100\endcsname{\ensuremath{-}0.4}
\expandafter\def\csname R@ds:simclr-supcon:lp50:e1000\endcsname{+6.6}
\expandafter\def\csname R@ds:simclr-supcon:lp50:e200\endcsname{+3.9}
\expandafter\def\csname R@ds:simclr-supcon:lp50:e25\endcsname{\ensuremath{-}8.3}
\expandafter\def\csname R@ds:simclr-supcon:lp50:e400\endcsname{+5.9}
\expandafter\def\csname R@ds:simclr-supcon:lp50:e50\endcsname{\ensuremath{-}4.2}
\expandafter\def\csname R@ds:simclr-supcon:lp5:e10\endcsname{\ensuremath{-}15.0}
\expandafter\def\csname R@ds:simclr-supcon:lp5:e100\endcsname{\ensuremath{-}0.2}
\expandafter\def\csname R@ds:simclr-supcon:lp5:e1000\endcsname{+8.8}
\expandafter\def\csname R@ds:simclr-supcon:lp5:e200\endcsname{+4.3}
\expandafter\def\csname R@ds:simclr-supcon:lp5:e25\endcsname{\ensuremath{-}9.6}
\expandafter\def\csname R@ds:simclr-supcon:lp5:e400\endcsname{+6.9}
\expandafter\def\csname R@ds:simclr-supcon:lp5:e50\endcsname{\ensuremath{-}4.7}
\expandafter\def\csname R@ds:simclr-union:fm:e200\endcsname{+0.7}
\expandafter\def\csname R@ds:simclr-union:ft:e100\endcsname{+3.9}
\expandafter\def\csname R@ds:simclr-union:ft:e1000\endcsname{+7.9}
\expandafter\def\csname R@ds:simclr-union:ft:e200\endcsname{+6.7}
\expandafter\def\csname R@ds:simclr-union:ft:e25\endcsname{\ensuremath{-}2.3}
\expandafter\def\csname R@ds:simclr-union:ft:e400\endcsname{+8.8}
\expandafter\def\csname R@ds:simclr-union:fto:e100\endcsname{+0.9}
\expandafter\def\csname R@ds:simclr-union:fto:e200\endcsname{+3.3}
\expandafter\def\csname R@ds:simclr-union:fts:e100\endcsname{+1.8}
\expandafter\def\csname R@ds:simclr-union:fts:e200\endcsname{+7.3}
\expandafter\def\csname R@ds:simclr-union:knn:e10\endcsname{\ensuremath{-}15.0}
\expandafter\def\csname R@ds:simclr-union:knn:e100\endcsname{\ensuremath{-}3.4}
\expandafter\def\csname R@ds:simclr-union:knn:e1000\endcsname{+3.6}
\expandafter\def\csname R@ds:simclr-union:knn:e200\endcsname{+1.4}
\expandafter\def\csname R@ds:simclr-union:knn:e25\endcsname{\ensuremath{-}13.0}
\expandafter\def\csname R@ds:simclr-union:knn:e400\endcsname{+3.5}
\expandafter\def\csname R@ds:simclr-union:knn:e50\endcsname{\ensuremath{-}9.2}
\expandafter\def\csname R@ds:simclr-union:lp50:e10\endcsname{\ensuremath{-}9.9}
\expandafter\def\csname R@ds:simclr-union:lp50:e100\endcsname{\ensuremath{-}1.9}
\expandafter\def\csname R@ds:simclr-union:lp50:e1000\endcsname{+2.6}
\expandafter\def\csname R@ds:simclr-union:lp50:e200\endcsname{+1.6}
\expandafter\def\csname R@ds:simclr-union:lp50:e25\endcsname{\ensuremath{-}8.5}
\expandafter\def\csname R@ds:simclr-union:lp50:e400\endcsname{+2.9}
\expandafter\def\csname R@ds:simclr-union:lp50:e50\endcsname{\ensuremath{-}5.4}
\expandafter\def\csname R@ds:simclr-union:lp5:e10\endcsname{\ensuremath{-}10.9}
\expandafter\def\csname R@ds:simclr-union:lp5:e100\endcsname{+0.4}
\expandafter\def\csname R@ds:simclr-union:lp5:e1000\endcsname{+8.5}
\expandafter\def\csname R@ds:simclr-union:lp5:e200\endcsname{+5.1}
\expandafter\def\csname R@ds:simclr-union:lp5:e25\endcsname{\ensuremath{-}9.3}
\expandafter\def\csname R@ds:simclr-union:lp5:e400\endcsname{+7.4}
\expandafter\def\csname R@ds:simclr-union:lp5:e50\endcsname{\ensuremath{-}5.5}
\expandafter\def\csname R@ds:simclr-unionunif:ft:e100\endcsname{+2.2}
\expandafter\def\csname R@ds:simclr-unionunif:ft:e200\endcsname{+4.9}
\expandafter\def\csname R@ds:simclr-unionunif:lp50:e100\endcsname{\ensuremath{-}2.4}
\expandafter\def\csname R@ds:simclr-unionunif:lp50:e200\endcsname{+0.8}
\expandafter\def\csname R@ds:steps900\endcsname{+4.3}
\expandafter\def\csname R@ds:stl:simclr-sub:ft:e100\endcsname{+7.1}
\expandafter\def\csname R@ds:stl:simclr-sub:ft:e200\endcsname{+8.2}
\expandafter\def\csname R@ds:stl:simclr-sub:knn:e100\endcsname{+10.8}
\expandafter\def\csname R@ds:stl:simclr-sub:knn:e200\endcsname{+17.0}
\expandafter\def\csname R@ds:stl:simclr-sub:lp5:e100\endcsname{+13.5}
\expandafter\def\csname R@ds:stl:simclr-sub:lp5:e200\endcsname{+17.6}
\expandafter\def\csname R@ds:stl:simclr-supcon:fm:e200\endcsname{+0.5}
\expandafter\def\csname R@ds:stl:simclr-supcon:ft:e100\endcsname{+5.3}
\expandafter\def\csname R@ds:stl:simclr-supcon:ft:e200\endcsname{+6.3}
\expandafter\def\csname R@ds:stl:simclr-supcon:fto:e200\endcsname{+3.1}
\expandafter\def\csname R@ds:stl:simclr-supcon:knn:e100\endcsname{\ensuremath{-}2.8}
\expandafter\def\csname R@ds:stl:simclr-supcon:knn:e200\endcsname{+0.7}
\expandafter\def\csname R@ds:stl:simclr-supcon:lp5:e100\endcsname{+0.6}
\expandafter\def\csname R@ds:stl:simclr-supcon:lp5:e200\endcsname{+3.0}
\expandafter\def\csname R@ds:stl:simclr-union:fm:e200\endcsname{+0.7}
\expandafter\def\csname R@ds:stl:simclr-union:ft:e100\endcsname{+5.9}
\expandafter\def\csname R@ds:stl:simclr-union:ft:e200\endcsname{+6.6}
\expandafter\def\csname R@ds:stl:simclr-union:fto:e200\endcsname{+3.2}
\expandafter\def\csname R@ds:stl:simclr-union:knn:e100\endcsname{\ensuremath{-}2.9}
\expandafter\def\csname R@ds:stl:simclr-union:knn:e200\endcsname{+0.6}
\expandafter\def\csname R@ds:stl:simclr-union:lp5:e100\endcsname{+0.7}
\expandafter\def\csname R@ds:stl:simclr-union:lp5:e200\endcsname{+2.7}
\expandafter\def\csname R@ds:supcon-sub:ft:e100\endcsname{+1.5}
\expandafter\def\csname R@ds:supcon-sub:ft:e1000\endcsname{+1.7}
\expandafter\def\csname R@ds:supcon-sub:ft:e200\endcsname{+3.1}
\expandafter\def\csname R@ds:supcon-sub:ft:e400\endcsname{+2.7}
\expandafter\def\csname R@ds:supcon-sub:knn:e100\endcsname{+8.2}
\expandafter\def\csname R@ds:supcon-sub:knn:e1000\endcsname{+15.9}
\expandafter\def\csname R@ds:supcon-sub:knn:e200\endcsname{+11.2}
\expandafter\def\csname R@ds:supcon-sub:knn:e400\endcsname{+14.4}
\expandafter\def\csname R@ds:supcon-sub:lp50:e100\endcsname{+7.0}
\expandafter\def\csname R@ds:supcon-sub:lp50:e1000\endcsname{+12.6}
\expandafter\def\csname R@ds:supcon-sub:lp50:e200\endcsname{+10.2}
\expandafter\def\csname R@ds:supcon-sub:lp50:e400\endcsname{+11.5}
\expandafter\def\csname R@ds:supcon-sub:lp5:e100\endcsname{+9.3}
\expandafter\def\csname R@ds:supcon-sub:lp5:e1000\endcsname{+17.0}
\expandafter\def\csname R@ds:supcon-sub:lp5:e200\endcsname{+12.3}
\expandafter\def\csname R@ds:supcon-sub:lp5:e400\endcsname{+15.7}
\expandafter\def\csname R@ds:tin:simclr-supcon:ft:e100\endcsname{+6.7}
\expandafter\def\csname R@ds:tin:simclr-supcon:ft:e200\endcsname{+8.9}
\expandafter\def\csname R@ds:tin:simclr-supcon:lp50:e100\endcsname{+2.2}
\expandafter\def\csname R@ds:tin:simclr-supcon:lp50:e200\endcsname{+6.8}
\expandafter\def\csname R@ds:tin:simclr-supcon:lp5:e100\endcsname{+1.9}
\expandafter\def\csname R@ds:tin:simclr-supcon:lp5:e200\endcsname{+6.9}
\expandafter\def\csname R@ds:tin:simclr-union:ft:e100\endcsname{+1.8}
\expandafter\def\csname R@ds:tin:simclr-union:ft:e200\endcsname{+7.0}
\expandafter\def\csname R@ds:tin:simclr-union:lp50:e100\endcsname{\ensuremath{-}2.4}
\expandafter\def\csname R@ds:tin:simclr-union:lp50:e200\endcsname{+2.6}
\expandafter\def\csname R@ds:tin:simclr-union:lp5:e100\endcsname{\ensuremath{-}0.4}
\expandafter\def\csname R@ds:tin:simclr-union:lp5:e200\endcsname{+11.8}
\expandafter\def\csname R@ds:twostage-simclr:ft\endcsname{\ensuremath{-}0.3}
\expandafter\def\csname R@ds:twostage-simclr:lp5\endcsname{+1.9}
\expandafter\def\csname R@ds:twostage-simclr:lp50\endcsname{+1.1}
\expandafter\def\csname R@ds:twostage-supcon:lp5\endcsname{+6.2}
\expandafter\def\csname R@ds:union-supcon:fm:e200\endcsname{\ensuremath{-}0.3}
\expandafter\def\csname R@ds:union-supcon:ft:e100\endcsname{\ensuremath{-}0.5}
\expandafter\def\csname R@ds:union-supcon:ft:e1000\endcsname{+0.3}
\expandafter\def\csname R@ds:union-supcon:ft:e200\endcsname{\ensuremath{-}0.8}
\expandafter\def\csname R@ds:union-supcon:ft:e25\endcsname{\ensuremath{-}0.8}
\expandafter\def\csname R@ds:union-supcon:ft:e400\endcsname{\ensuremath{-}0.9}
\expandafter\def\csname R@ds:union-supcon:fto:e100\endcsname{\ensuremath{-}0.2}
\expandafter\def\csname R@ds:union-supcon:fto:e200\endcsname{\ensuremath{-}0.7}
\expandafter\def\csname R@ds:union-supcon:fts:e100\endcsname{\ensuremath{-}0.3}
\expandafter\def\csname R@ds:union-supcon:fts:e200\endcsname{\ensuremath{-}0.5}
\expandafter\def\csname R@ds:union-supcon:knn:e10\endcsname{\ensuremath{-}5.7}
\expandafter\def\csname R@ds:union-supcon:knn:e100\endcsname{+1.0}
\expandafter\def\csname R@ds:union-supcon:knn:e1000\endcsname{+4.7}
\expandafter\def\csname R@ds:union-supcon:knn:e200\endcsname{+1.9}
\expandafter\def\csname R@ds:union-supcon:knn:e25\endcsname{\ensuremath{-}0.4}
\expandafter\def\csname R@ds:union-supcon:knn:e400\endcsname{+3.0}
\expandafter\def\csname R@ds:union-supcon:knn:e50\endcsname{+0.9}
\expandafter\def\csname R@ds:union-supcon:lp50:e10\endcsname{\ensuremath{-}3.5}
\expandafter\def\csname R@ds:union-supcon:lp50:e100\endcsname{+1.5}
\expandafter\def\csname R@ds:union-supcon:lp50:e1000\endcsname{+4.0}
\expandafter\def\csname R@ds:union-supcon:lp50:e200\endcsname{+2.3}
\expandafter\def\csname R@ds:union-supcon:lp50:e25\endcsname{+0.2}
\expandafter\def\csname R@ds:union-supcon:lp50:e400\endcsname{+3.0}
\expandafter\def\csname R@ds:union-supcon:lp50:e50\endcsname{+1.1}
\expandafter\def\csname R@ds:union-supcon:lp5:e10\endcsname{\ensuremath{-}4.1}
\expandafter\def\csname R@ds:union-supcon:lp5:e100\endcsname{\ensuremath{-}0.7}
\expandafter\def\csname R@ds:union-supcon:lp5:e1000\endcsname{+0.3}
\expandafter\def\csname R@ds:union-supcon:lp5:e200\endcsname{\ensuremath{-}0.8}
\expandafter\def\csname R@ds:union-supcon:lp5:e25\endcsname{\ensuremath{-}0.3}
\expandafter\def\csname R@ds:union-supcon:lp5:e400\endcsname{\ensuremath{-}0.5}
\expandafter\def\csname R@ds:union-supcon:lp5:e50\endcsname{+0.8}
\expandafter\def\csname R@fixmatch_b3_f0.1:cdnv_lab\endcsname{0.034}
\expandafter\def\csname R@fixmatch_b3_f0.1:cdnv_lab:n\endcsname{3}
\expandafter\def\csname R@fixmatch_b3_f0.1:cdnv_lab:pm\endcsname{0.034\,$\pm$\,0.001}
\expandafter\def\csname R@fixmatch_b3_f0.1:cdnv_rest\endcsname{0.08}
\expandafter\def\csname R@fixmatch_b3_f0.1:cdnv_rest:n\endcsname{3}
\expandafter\def\csname R@fixmatch_b3_f0.1:cdnv_rest:pm\endcsname{0.08\,$\pm$\,0.00}
\expandafter\def\csname R@fixmatch_b3_f0.1:cdnv_test\endcsname{0.10}
\expandafter\def\csname R@fixmatch_b3_f0.1:cdnv_test:n\endcsname{3}
\expandafter\def\csname R@fixmatch_b3_f0.1:cdnv_test:pm\endcsname{0.10\,$\pm$\,0.00}
\expandafter\def\csname R@fixmatch_b3_f0.1:cka_hist\endcsname{0.17}
\expandafter\def\csname R@fixmatch_b3_f0.1:cka_hist:n\endcsname{3}
\expandafter\def\csname R@fixmatch_b3_f0.1:cka_hist:pm\endcsname{0.17\,$\pm$\,0.00}
\expandafter\def\csname R@fixmatch_b3_f0.1:cka_label\endcsname{0.85}
\expandafter\def\csname R@fixmatch_b3_f0.1:cka_label:n\endcsname{3}
\expandafter\def\csname R@fixmatch_b3_f0.1:cka_label:pm\endcsname{0.85\,$\pm$\,0.00}
\expandafter\def\csname R@fixmatch_b3_f0.1:clf\endcsname{94.8}
\expandafter\def\csname R@fixmatch_b3_f0.1:clf:n\endcsname{3}
\expandafter\def\csname R@fixmatch_b3_f0.1:clf:pm\endcsname{94.8\,$\pm$\,0.1}
\expandafter\def\csname R@fixmatch_b3_f0.1:knn\endcsname{94.8}
\expandafter\def\csname R@fixmatch_b3_f0.1:knn:n\endcsname{3}
\expandafter\def\csname R@fixmatch_b3_f0.1:knn:pm\endcsname{94.8\,$\pm$\,0.1}
\expandafter\def\csname R@fixmatch_b3_f0.1:linear_acc_gray\endcsname{89.8}
\expandafter\def\csname R@fixmatch_b3_f0.1:linear_acc_gray:n\endcsname{3}
\expandafter\def\csname R@fixmatch_b3_f0.1:linear_acc_gray:pm\endcsname{89.8\,$\pm$\,1.0}
\expandafter\def\csname R@fixmatch_b3_f0.1:lp5\endcsname{94.7}
\expandafter\def\csname R@fixmatch_b3_f0.1:lp50\endcsname{94.8}
\expandafter\def\csname R@fixmatch_b3_f0.1:lp50:n\endcsname{3}
\expandafter\def\csname R@fixmatch_b3_f0.1:lp50:pm\endcsname{94.8\,$\pm$\,0.3}
\expandafter\def\csname R@fixmatch_b3_f0.1:lp5:n\endcsname{3}
\expandafter\def\csname R@fixmatch_b3_f0.1:lp5:pm\endcsname{94.7\,$\pm$\,0.1}
\expandafter\def\csname R@fixmatch_b3_f0.1:lp5_train\endcsname{100.0}
\expandafter\def\csname R@fixmatch_b3_f0.1:lp5_train:n\endcsname{3}
\expandafter\def\csname R@fixmatch_b3_f0.1:lp5_train:pm\endcsname{100.0\,$\pm$\,0.0}
\expandafter\def\csname R@fixmatch_b3_f0.1:seen_cdnv\endcsname{0.08}
\expandafter\def\csname R@fixmatch_b3_f0.1:seen_cdnv:n\endcsname{3}
\expandafter\def\csname R@fixmatch_b3_f0.1:seen_cdnv:pm\endcsname{0.08\,$\pm$\,0.00}
\expandafter\def\csname R@fixmatch_b3_f0.1:test_cdnv\endcsname{0.10}
\expandafter\def\csname R@fixmatch_b3_f0.1:test_cdnv:n\endcsname{3}
\expandafter\def\csname R@fixmatch_b3_f0.1:test_cdnv:pm\endcsname{0.10\,$\pm$\,0.00}
\expandafter\def\csname R@fixmatch_b3_f0.1:time\endcsname{56}
\expandafter\def\csname R@fixmatch_f0.1:cdnv_lab\endcsname{0.13}
\expandafter\def\csname R@fixmatch_f0.1:cdnv_lab:n\endcsname{3}
\expandafter\def\csname R@fixmatch_f0.1:cdnv_lab:pm\endcsname{0.13\,$\pm$\,0.00}
\expandafter\def\csname R@fixmatch_f0.1:cdnv_rest\endcsname{0.22}
\expandafter\def\csname R@fixmatch_f0.1:cdnv_rest:n\endcsname{3}
\expandafter\def\csname R@fixmatch_f0.1:cdnv_rest:pm\endcsname{0.22\,$\pm$\,0.00}
\expandafter\def\csname R@fixmatch_f0.1:cdnv_test\endcsname{0.24}
\expandafter\def\csname R@fixmatch_f0.1:cdnv_test:n\endcsname{3}
\expandafter\def\csname R@fixmatch_f0.1:cdnv_test:pm\endcsname{0.24\,$\pm$\,0.01}
\expandafter\def\csname R@fixmatch_f0.1:cka_hist\endcsname{0.22}
\expandafter\def\csname R@fixmatch_f0.1:cka_hist:n\endcsname{3}
\expandafter\def\csname R@fixmatch_f0.1:cka_hist:pm\endcsname{0.22\,$\pm$\,0.00}
\expandafter\def\csname R@fixmatch_f0.1:cka_label\endcsname{0.70}
\expandafter\def\csname R@fixmatch_f0.1:cka_label:n\endcsname{3}
\expandafter\def\csname R@fixmatch_f0.1:cka_label:pm\endcsname{0.70\,$\pm$\,0.00}
\expandafter\def\csname R@fixmatch_f0.1:clf\endcsname{90.6}
\expandafter\def\csname R@fixmatch_f0.1:clf:n\endcsname{3}
\expandafter\def\csname R@fixmatch_f0.1:clf:pm\endcsname{90.6\,$\pm$\,0.2}
\expandafter\def\csname R@fixmatch_f0.1:knn\endcsname{90.7}
\expandafter\def\csname R@fixmatch_f0.1:knn:n\endcsname{3}
\expandafter\def\csname R@fixmatch_f0.1:knn:pm\endcsname{90.7\,$\pm$\,0.2}
\expandafter\def\csname R@fixmatch_f0.1:linear_acc_gray\endcsname{85.1}
\expandafter\def\csname R@fixmatch_f0.1:linear_acc_gray:n\endcsname{3}
\expandafter\def\csname R@fixmatch_f0.1:linear_acc_gray:pm\endcsname{85.1\,$\pm$\,0.6}
\expandafter\def\csname R@fixmatch_f0.1:lp5\endcsname{90.6}
\expandafter\def\csname R@fixmatch_f0.1:lp50\endcsname{91.2}
\expandafter\def\csname R@fixmatch_f0.1:lp50:n\endcsname{3}
\expandafter\def\csname R@fixmatch_f0.1:lp50:pm\endcsname{91.2\,$\pm$\,0.2}
\expandafter\def\csname R@fixmatch_f0.1:lp5:n\endcsname{3}
\expandafter\def\csname R@fixmatch_f0.1:lp5:pm\endcsname{90.6\,$\pm$\,0.2}
\expandafter\def\csname R@fixmatch_f0.1:lp5_train\endcsname{100.0}
\expandafter\def\csname R@fixmatch_f0.1:lp5_train:n\endcsname{3}
\expandafter\def\csname R@fixmatch_f0.1:lp5_train:pm\endcsname{100.0\,$\pm$\,0.0}
\expandafter\def\csname R@fixmatch_f0.1:seen_cdnv\endcsname{0.21}
\expandafter\def\csname R@fixmatch_f0.1:seen_cdnv:n\endcsname{3}
\expandafter\def\csname R@fixmatch_f0.1:seen_cdnv:pm\endcsname{0.21\,$\pm$\,0.00}
\expandafter\def\csname R@fixmatch_f0.1:test_cdnv\endcsname{0.24}
\expandafter\def\csname R@fixmatch_f0.1:test_cdnv:n\endcsname{3}
\expandafter\def\csname R@fixmatch_f0.1:test_cdnv:pm\endcsname{0.24\,$\pm$\,0.01}
\expandafter\def\csname R@fixmatch_f0.1:time\endcsname{24}
\expandafter\def\csname R@fixmatch_from_byol_all_e200:cdnv_lab\endcsname{0.046}
\expandafter\def\csname R@fixmatch_from_byol_all_e200:cdnv_lab:n\endcsname{3}
\expandafter\def\csname R@fixmatch_from_byol_all_e200:cdnv_lab:pm\endcsname{0.046\,$\pm$\,0.001}
\expandafter\def\csname R@fixmatch_from_byol_all_e200:cdnv_rest\endcsname{0.11}
\expandafter\def\csname R@fixmatch_from_byol_all_e200:cdnv_rest:n\endcsname{3}
\expandafter\def\csname R@fixmatch_from_byol_all_e200:cdnv_rest:pm\endcsname{0.11\,$\pm$\,0.00}
\expandafter\def\csname R@fixmatch_from_byol_all_e200:cdnv_test\endcsname{0.13}
\expandafter\def\csname R@fixmatch_from_byol_all_e200:cdnv_test:n\endcsname{3}
\expandafter\def\csname R@fixmatch_from_byol_all_e200:cdnv_test:pm\endcsname{0.13\,$\pm$\,0.00}
\expandafter\def\csname R@fixmatch_from_byol_all_e200:cka_hist\endcsname{0.20}
\expandafter\def\csname R@fixmatch_from_byol_all_e200:cka_hist:n\endcsname{3}
\expandafter\def\csname R@fixmatch_from_byol_all_e200:cka_hist:pm\endcsname{0.20\,$\pm$\,0.00}
\expandafter\def\csname R@fixmatch_from_byol_all_e200:cka_label\endcsname{0.79}
\expandafter\def\csname R@fixmatch_from_byol_all_e200:cka_label:n\endcsname{3}
\expandafter\def\csname R@fixmatch_from_byol_all_e200:cka_label:pm\endcsname{0.79\,$\pm$\,0.00}
\expandafter\def\csname R@fixmatch_from_byol_all_e200:clf\endcsname{92.3}
\expandafter\def\csname R@fixmatch_from_byol_all_e200:clf:n\endcsname{3}
\expandafter\def\csname R@fixmatch_from_byol_all_e200:clf:pm\endcsname{92.3\,$\pm$\,0.2}
\expandafter\def\csname R@fixmatch_from_byol_all_e200:knn\endcsname{92.4}
\expandafter\def\csname R@fixmatch_from_byol_all_e200:knn:n\endcsname{3}
\expandafter\def\csname R@fixmatch_from_byol_all_e200:knn:pm\endcsname{92.4\,$\pm$\,0.2}
\expandafter\def\csname R@fixmatch_from_byol_all_e200:linear_acc_gray\endcsname{89.0}
\expandafter\def\csname R@fixmatch_from_byol_all_e200:linear_acc_gray:n\endcsname{3}
\expandafter\def\csname R@fixmatch_from_byol_all_e200:linear_acc_gray:pm\endcsname{89.0\,$\pm$\,0.1}
\expandafter\def\csname R@fixmatch_from_byol_all_e200:lp5\endcsname{92.3}
\expandafter\def\csname R@fixmatch_from_byol_all_e200:lp50\endcsname{92.5}
\expandafter\def\csname R@fixmatch_from_byol_all_e200:lp50:n\endcsname{3}
\expandafter\def\csname R@fixmatch_from_byol_all_e200:lp50:pm\endcsname{92.5\,$\pm$\,0.1}
\expandafter\def\csname R@fixmatch_from_byol_all_e200:lp5:n\endcsname{3}
\expandafter\def\csname R@fixmatch_from_byol_all_e200:lp5:pm\endcsname{92.3\,$\pm$\,0.1}
\expandafter\def\csname R@fixmatch_from_byol_all_e200:lp5_train\endcsname{100.0}
\expandafter\def\csname R@fixmatch_from_byol_all_e200:lp5_train:n\endcsname{3}
\expandafter\def\csname R@fixmatch_from_byol_all_e200:lp5_train:pm\endcsname{100.0\,$\pm$\,0.0}
\expandafter\def\csname R@fixmatch_from_byol_all_e200:seen_cdnv\endcsname{0.11}
\expandafter\def\csname R@fixmatch_from_byol_all_e200:seen_cdnv:n\endcsname{3}
\expandafter\def\csname R@fixmatch_from_byol_all_e200:seen_cdnv:pm\endcsname{0.11\,$\pm$\,0.00}
\expandafter\def\csname R@fixmatch_from_byol_all_e200:test_cdnv\endcsname{0.13}
\expandafter\def\csname R@fixmatch_from_byol_all_e200:test_cdnv:n\endcsname{3}
\expandafter\def\csname R@fixmatch_from_byol_all_e200:test_cdnv:pm\endcsname{0.13\,$\pm$\,0.00}
\expandafter\def\csname R@fixmatch_from_byol_all_e200:time\endcsname{27}
\expandafter\def\csname R@fixmatch_from_simclr_all_e200:cdnv_lab\endcsname{0.038}
\expandafter\def\csname R@fixmatch_from_simclr_all_e200:cdnv_lab:n\endcsname{3}
\expandafter\def\csname R@fixmatch_from_simclr_all_e200:cdnv_lab:pm\endcsname{0.038\,$\pm$\,0.001}
\expandafter\def\csname R@fixmatch_from_simclr_all_e200:cdnv_rest\endcsname{0.09}
\expandafter\def\csname R@fixmatch_from_simclr_all_e200:cdnv_rest:n\endcsname{3}
\expandafter\def\csname R@fixmatch_from_simclr_all_e200:cdnv_rest:pm\endcsname{0.09\,$\pm$\,0.00}
\expandafter\def\csname R@fixmatch_from_simclr_all_e200:cdnv_test\endcsname{0.10}
\expandafter\def\csname R@fixmatch_from_simclr_all_e200:cdnv_test:n\endcsname{3}
\expandafter\def\csname R@fixmatch_from_simclr_all_e200:cdnv_test:pm\endcsname{0.10\,$\pm$\,0.00}
\expandafter\def\csname R@fixmatch_from_simclr_all_e200:cka_hist\endcsname{0.18}
\expandafter\def\csname R@fixmatch_from_simclr_all_e200:cka_hist:n\endcsname{3}
\expandafter\def\csname R@fixmatch_from_simclr_all_e200:cka_hist:pm\endcsname{0.18\,$\pm$\,0.00}
\expandafter\def\csname R@fixmatch_from_simclr_all_e200:cka_label\endcsname{0.83}
\expandafter\def\csname R@fixmatch_from_simclr_all_e200:cka_label:n\endcsname{3}
\expandafter\def\csname R@fixmatch_from_simclr_all_e200:cka_label:pm\endcsname{0.83\,$\pm$\,0.00}
\expandafter\def\csname R@fixmatch_from_simclr_all_e200:clf\endcsname{94.3}
\expandafter\def\csname R@fixmatch_from_simclr_all_e200:clf:n\endcsname{3}
\expandafter\def\csname R@fixmatch_from_simclr_all_e200:clf:pm\endcsname{94.3\,$\pm$\,0.1}
\expandafter\def\csname R@fixmatch_from_simclr_all_e200:knn\endcsname{94.3}
\expandafter\def\csname R@fixmatch_from_simclr_all_e200:knn:n\endcsname{3}
\expandafter\def\csname R@fixmatch_from_simclr_all_e200:knn:pm\endcsname{94.3\,$\pm$\,0.1}
\expandafter\def\csname R@fixmatch_from_simclr_all_e200:linear_acc_gray\endcsname{90.0}
\expandafter\def\csname R@fixmatch_from_simclr_all_e200:linear_acc_gray:n\endcsname{3}
\expandafter\def\csname R@fixmatch_from_simclr_all_e200:linear_acc_gray:pm\endcsname{90.0\,$\pm$\,0.7}
\expandafter\def\csname R@fixmatch_from_simclr_all_e200:lp5\endcsname{94.1}
\expandafter\def\csname R@fixmatch_from_simclr_all_e200:lp50\endcsname{94.5}
\expandafter\def\csname R@fixmatch_from_simclr_all_e200:lp50:n\endcsname{3}
\expandafter\def\csname R@fixmatch_from_simclr_all_e200:lp50:pm\endcsname{94.5\,$\pm$\,0.1}
\expandafter\def\csname R@fixmatch_from_simclr_all_e200:lp5:n\endcsname{3}
\expandafter\def\csname R@fixmatch_from_simclr_all_e200:lp5:pm\endcsname{94.1\,$\pm$\,0.2}
\expandafter\def\csname R@fixmatch_from_simclr_all_e200:lp5_train\endcsname{100.0}
\expandafter\def\csname R@fixmatch_from_simclr_all_e200:lp5_train:n\endcsname{3}
\expandafter\def\csname R@fixmatch_from_simclr_all_e200:lp5_train:pm\endcsname{100.0\,$\pm$\,0.0}
\expandafter\def\csname R@fixmatch_from_simclr_all_e200:seen_cdnv\endcsname{0.08}
\expandafter\def\csname R@fixmatch_from_simclr_all_e200:seen_cdnv:n\endcsname{3}
\expandafter\def\csname R@fixmatch_from_simclr_all_e200:seen_cdnv:pm\endcsname{0.08\,$\pm$\,0.00}
\expandafter\def\csname R@fixmatch_from_simclr_all_e200:test_cdnv\endcsname{0.10}
\expandafter\def\csname R@fixmatch_from_simclr_all_e200:test_cdnv:n\endcsname{3}
\expandafter\def\csname R@fixmatch_from_simclr_all_e200:test_cdnv:pm\endcsname{0.10\,$\pm$\,0.00}
\expandafter\def\csname R@fixmatch_from_simclr_all_e200:time\endcsname{27}
\expandafter\def\csname R@fixmatch_from_supcon_lab_f0.1_e200:cdnv_lab\endcsname{0.037}
\expandafter\def\csname R@fixmatch_from_supcon_lab_f0.1_e200:cdnv_lab:n\endcsname{3}
\expandafter\def\csname R@fixmatch_from_supcon_lab_f0.1_e200:cdnv_lab:pm\endcsname{0.037\,$\pm$\,0.001}
\expandafter\def\csname R@fixmatch_from_supcon_lab_f0.1_e200:cdnv_rest\endcsname{0.09}
\expandafter\def\csname R@fixmatch_from_supcon_lab_f0.1_e200:cdnv_rest:n\endcsname{3}
\expandafter\def\csname R@fixmatch_from_supcon_lab_f0.1_e200:cdnv_rest:pm\endcsname{0.09\,$\pm$\,0.00}
\expandafter\def\csname R@fixmatch_from_supcon_lab_f0.1_e200:cdnv_test\endcsname{0.11}
\expandafter\def\csname R@fixmatch_from_supcon_lab_f0.1_e200:cdnv_test:n\endcsname{3}
\expandafter\def\csname R@fixmatch_from_supcon_lab_f0.1_e200:cdnv_test:pm\endcsname{0.11\,$\pm$\,0.00}
\expandafter\def\csname R@fixmatch_from_supcon_lab_f0.1_e200:cka_hist\endcsname{0.18}
\expandafter\def\csname R@fixmatch_from_supcon_lab_f0.1_e200:cka_hist:n\endcsname{3}
\expandafter\def\csname R@fixmatch_from_supcon_lab_f0.1_e200:cka_hist:pm\endcsname{0.18\,$\pm$\,0.00}
\expandafter\def\csname R@fixmatch_from_supcon_lab_f0.1_e200:cka_label\endcsname{0.82}
\expandafter\def\csname R@fixmatch_from_supcon_lab_f0.1_e200:cka_label:n\endcsname{3}
\expandafter\def\csname R@fixmatch_from_supcon_lab_f0.1_e200:cka_label:pm\endcsname{0.82\,$\pm$\,0.00}
\expandafter\def\csname R@fixmatch_from_supcon_lab_f0.1_e200:clf\endcsname{93.9}
\expandafter\def\csname R@fixmatch_from_supcon_lab_f0.1_e200:clf:n\endcsname{3}
\expandafter\def\csname R@fixmatch_from_supcon_lab_f0.1_e200:clf:pm\endcsname{93.9\,$\pm$\,0.2}
\expandafter\def\csname R@fixmatch_from_supcon_lab_f0.1_e200:knn\endcsname{93.9}
\expandafter\def\csname R@fixmatch_from_supcon_lab_f0.1_e200:knn:n\endcsname{3}
\expandafter\def\csname R@fixmatch_from_supcon_lab_f0.1_e200:knn:pm\endcsname{93.9\,$\pm$\,0.2}
\expandafter\def\csname R@fixmatch_from_supcon_lab_f0.1_e200:linear_acc_gray\endcsname{90.1}
\expandafter\def\csname R@fixmatch_from_supcon_lab_f0.1_e200:linear_acc_gray:n\endcsname{3}
\expandafter\def\csname R@fixmatch_from_supcon_lab_f0.1_e200:linear_acc_gray:pm\endcsname{90.1\,$\pm$\,0.1}
\expandafter\def\csname R@fixmatch_from_supcon_lab_f0.1_e200:lp5\endcsname{93.7}
\expandafter\def\csname R@fixmatch_from_supcon_lab_f0.1_e200:lp50\endcsname{94.0}
\expandafter\def\csname R@fixmatch_from_supcon_lab_f0.1_e200:lp50:n\endcsname{3}
\expandafter\def\csname R@fixmatch_from_supcon_lab_f0.1_e200:lp50:pm\endcsname{94.0\,$\pm$\,0.2}
\expandafter\def\csname R@fixmatch_from_supcon_lab_f0.1_e200:lp5:n\endcsname{3}
\expandafter\def\csname R@fixmatch_from_supcon_lab_f0.1_e200:lp5:pm\endcsname{93.7\,$\pm$\,0.2}
\expandafter\def\csname R@fixmatch_from_supcon_lab_f0.1_e200:lp5_train\endcsname{100.0}
\expandafter\def\csname R@fixmatch_from_supcon_lab_f0.1_e200:lp5_train:n\endcsname{3}
\expandafter\def\csname R@fixmatch_from_supcon_lab_f0.1_e200:lp5_train:pm\endcsname{100.0\,$\pm$\,0.0}
\expandafter\def\csname R@fixmatch_from_supcon_lab_f0.1_e200:seen_cdnv\endcsname{0.09}
\expandafter\def\csname R@fixmatch_from_supcon_lab_f0.1_e200:seen_cdnv:n\endcsname{3}
\expandafter\def\csname R@fixmatch_from_supcon_lab_f0.1_e200:seen_cdnv:pm\endcsname{0.09\,$\pm$\,0.00}
\expandafter\def\csname R@fixmatch_from_supcon_lab_f0.1_e200:test_cdnv\endcsname{0.11}
\expandafter\def\csname R@fixmatch_from_supcon_lab_f0.1_e200:test_cdnv:n\endcsname{3}
\expandafter\def\csname R@fixmatch_from_supcon_lab_f0.1_e200:test_cdnv:pm\endcsname{0.11\,$\pm$\,0.00}
\expandafter\def\csname R@fixmatch_from_supcon_lab_f0.1_e200:time\endcsname{27}
\expandafter\def\csname R@fixmatch_from_twostage_simclr200_supcon25:cdnv_lab\endcsname{0.038}
\expandafter\def\csname R@fixmatch_from_twostage_simclr200_supcon25:cdnv_lab:n\endcsname{3}
\expandafter\def\csname R@fixmatch_from_twostage_simclr200_supcon25:cdnv_lab:pm\endcsname{0.038\,$\pm$\,0.001}
\expandafter\def\csname R@fixmatch_from_twostage_simclr200_supcon25:cdnv_rest\endcsname{0.09}
\expandafter\def\csname R@fixmatch_from_twostage_simclr200_supcon25:cdnv_rest:n\endcsname{3}
\expandafter\def\csname R@fixmatch_from_twostage_simclr200_supcon25:cdnv_rest:pm\endcsname{0.09\,$\pm$\,0.00}
\expandafter\def\csname R@fixmatch_from_twostage_simclr200_supcon25:cdnv_test\endcsname{0.10}
\expandafter\def\csname R@fixmatch_from_twostage_simclr200_supcon25:cdnv_test:n\endcsname{3}
\expandafter\def\csname R@fixmatch_from_twostage_simclr200_supcon25:cdnv_test:pm\endcsname{0.10\,$\pm$\,0.00}
\expandafter\def\csname R@fixmatch_from_twostage_simclr200_supcon25:cka_hist\endcsname{0.18}
\expandafter\def\csname R@fixmatch_from_twostage_simclr200_supcon25:cka_hist:n\endcsname{3}
\expandafter\def\csname R@fixmatch_from_twostage_simclr200_supcon25:cka_hist:pm\endcsname{0.18\,$\pm$\,0.00}
\expandafter\def\csname R@fixmatch_from_twostage_simclr200_supcon25:cka_label\endcsname{0.83}
\expandafter\def\csname R@fixmatch_from_twostage_simclr200_supcon25:cka_label:n\endcsname{3}
\expandafter\def\csname R@fixmatch_from_twostage_simclr200_supcon25:cka_label:pm\endcsname{0.83\,$\pm$\,0.00}
\expandafter\def\csname R@fixmatch_from_twostage_simclr200_supcon25:clf\endcsname{94.4}
\expandafter\def\csname R@fixmatch_from_twostage_simclr200_supcon25:clf:n\endcsname{3}
\expandafter\def\csname R@fixmatch_from_twostage_simclr200_supcon25:clf:pm\endcsname{94.4\,$\pm$\,0.2}
\expandafter\def\csname R@fixmatch_from_twostage_simclr200_supcon25:knn\endcsname{94.4}
\expandafter\def\csname R@fixmatch_from_twostage_simclr200_supcon25:knn:n\endcsname{3}
\expandafter\def\csname R@fixmatch_from_twostage_simclr200_supcon25:knn:pm\endcsname{94.4\,$\pm$\,0.2}
\expandafter\def\csname R@fixmatch_from_twostage_simclr200_supcon25:linear_acc_gray\endcsname{89.8}
\expandafter\def\csname R@fixmatch_from_twostage_simclr200_supcon25:linear_acc_gray:n\endcsname{3}
\expandafter\def\csname R@fixmatch_from_twostage_simclr200_supcon25:linear_acc_gray:pm\endcsname{89.8\,$\pm$\,0.1}
\expandafter\def\csname R@fixmatch_from_twostage_simclr200_supcon25:lp5\endcsname{94.3}
\expandafter\def\csname R@fixmatch_from_twostage_simclr200_supcon25:lp50\endcsname{94.4}
\expandafter\def\csname R@fixmatch_from_twostage_simclr200_supcon25:lp50:n\endcsname{3}
\expandafter\def\csname R@fixmatch_from_twostage_simclr200_supcon25:lp50:pm\endcsname{94.4\,$\pm$\,0.2}
\expandafter\def\csname R@fixmatch_from_twostage_simclr200_supcon25:lp5:n\endcsname{3}
\expandafter\def\csname R@fixmatch_from_twostage_simclr200_supcon25:lp5:pm\endcsname{94.3\,$\pm$\,0.1}
\expandafter\def\csname R@fixmatch_from_twostage_simclr200_supcon25:lp5_train\endcsname{100.0}
\expandafter\def\csname R@fixmatch_from_twostage_simclr200_supcon25:lp5_train:n\endcsname{3}
\expandafter\def\csname R@fixmatch_from_twostage_simclr200_supcon25:lp5_train:pm\endcsname{100.0\,$\pm$\,0.0}
\expandafter\def\csname R@fixmatch_from_twostage_simclr200_supcon25:seen_cdnv\endcsname{0.08}
\expandafter\def\csname R@fixmatch_from_twostage_simclr200_supcon25:seen_cdnv:n\endcsname{3}
\expandafter\def\csname R@fixmatch_from_twostage_simclr200_supcon25:seen_cdnv:pm\endcsname{0.08\,$\pm$\,0.00}
\expandafter\def\csname R@fixmatch_from_twostage_simclr200_supcon25:test_cdnv\endcsname{0.10}
\expandafter\def\csname R@fixmatch_from_twostage_simclr200_supcon25:test_cdnv:n\endcsname{3}
\expandafter\def\csname R@fixmatch_from_twostage_simclr200_supcon25:test_cdnv:pm\endcsname{0.10\,$\pm$\,0.00}
\expandafter\def\csname R@fixmatch_from_twostage_simclr200_supcon25:time\endcsname{27}
\expandafter\def\csname R@fixmatch_from_union_f0.1_e200:cdnv_lab\endcsname{0.043}
\expandafter\def\csname R@fixmatch_from_union_f0.1_e200:cdnv_lab:n\endcsname{3}
\expandafter\def\csname R@fixmatch_from_union_f0.1_e200:cdnv_lab:pm\endcsname{0.043\,$\pm$\,0.001}
\expandafter\def\csname R@fixmatch_from_union_f0.1_e200:cdnv_rest\endcsname{0.10}
\expandafter\def\csname R@fixmatch_from_union_f0.1_e200:cdnv_rest:n\endcsname{3}
\expandafter\def\csname R@fixmatch_from_union_f0.1_e200:cdnv_rest:pm\endcsname{0.10\,$\pm$\,0.00}
\expandafter\def\csname R@fixmatch_from_union_f0.1_e200:cdnv_test\endcsname{0.12}
\expandafter\def\csname R@fixmatch_from_union_f0.1_e200:cdnv_test:n\endcsname{3}
\expandafter\def\csname R@fixmatch_from_union_f0.1_e200:cdnv_test:pm\endcsname{0.12\,$\pm$\,0.00}
\expandafter\def\csname R@fixmatch_from_union_f0.1_e200:cka_hist\endcsname{0.18}
\expandafter\def\csname R@fixmatch_from_union_f0.1_e200:cka_hist:n\endcsname{3}
\expandafter\def\csname R@fixmatch_from_union_f0.1_e200:cka_hist:pm\endcsname{0.18\,$\pm$\,0.00}
\expandafter\def\csname R@fixmatch_from_union_f0.1_e200:cka_label\endcsname{0.82}
\expandafter\def\csname R@fixmatch_from_union_f0.1_e200:cka_label:n\endcsname{3}
\expandafter\def\csname R@fixmatch_from_union_f0.1_e200:cka_label:pm\endcsname{0.82\,$\pm$\,0.00}
\expandafter\def\csname R@fixmatch_from_union_f0.1_e200:clf\endcsname{93.5}
\expandafter\def\csname R@fixmatch_from_union_f0.1_e200:clf:n\endcsname{3}
\expandafter\def\csname R@fixmatch_from_union_f0.1_e200:clf:pm\endcsname{93.5\,$\pm$\,0.1}
\expandafter\def\csname R@fixmatch_from_union_f0.1_e200:knn\endcsname{93.7}
\expandafter\def\csname R@fixmatch_from_union_f0.1_e200:knn:n\endcsname{3}
\expandafter\def\csname R@fixmatch_from_union_f0.1_e200:knn:pm\endcsname{93.7\,$\pm$\,0.1}
\expandafter\def\csname R@fixmatch_from_union_f0.1_e200:linear_acc_gray\endcsname{89.0}
\expandafter\def\csname R@fixmatch_from_union_f0.1_e200:linear_acc_gray:n\endcsname{3}
\expandafter\def\csname R@fixmatch_from_union_f0.1_e200:linear_acc_gray:pm\endcsname{89.0\,$\pm$\,0.3}
\expandafter\def\csname R@fixmatch_from_union_f0.1_e200:lp5\endcsname{93.4}
\expandafter\def\csname R@fixmatch_from_union_f0.1_e200:lp50\endcsname{93.7}
\expandafter\def\csname R@fixmatch_from_union_f0.1_e200:lp50:n\endcsname{3}
\expandafter\def\csname R@fixmatch_from_union_f0.1_e200:lp50:pm\endcsname{93.7\,$\pm$\,0.1}
\expandafter\def\csname R@fixmatch_from_union_f0.1_e200:lp5:n\endcsname{3}
\expandafter\def\csname R@fixmatch_from_union_f0.1_e200:lp5:pm\endcsname{93.4\,$\pm$\,0.2}
\expandafter\def\csname R@fixmatch_from_union_f0.1_e200:lp5_train\endcsname{100.0}
\expandafter\def\csname R@fixmatch_from_union_f0.1_e200:lp5_train:n\endcsname{3}
\expandafter\def\csname R@fixmatch_from_union_f0.1_e200:lp5_train:pm\endcsname{100.0\,$\pm$\,0.0}
\expandafter\def\csname R@fixmatch_from_union_f0.1_e200:seen_cdnv\endcsname{0.10}
\expandafter\def\csname R@fixmatch_from_union_f0.1_e200:seen_cdnv:n\endcsname{3}
\expandafter\def\csname R@fixmatch_from_union_f0.1_e200:seen_cdnv:pm\endcsname{0.10\,$\pm$\,0.00}
\expandafter\def\csname R@fixmatch_from_union_f0.1_e200:test_cdnv\endcsname{0.12}
\expandafter\def\csname R@fixmatch_from_union_f0.1_e200:test_cdnv:n\endcsname{3}
\expandafter\def\csname R@fixmatch_from_union_f0.1_e200:test_cdnv:pm\endcsname{0.12\,$\pm$\,0.00}
\expandafter\def\csname R@fixmatch_from_union_f0.1_e200:time\endcsname{27}
\expandafter\def\csname R@ft_byol_all_e100:lp5\endcsname{83.0}
\expandafter\def\csname R@ft_byol_all_e100:lp5:n\endcsname{3}
\expandafter\def\csname R@ft_byol_all_e100:lp5:pm\endcsname{83.0\,$\pm$\,0.4}
\expandafter\def\csname R@ft_byol_all_e100:time\endcsname{1}
\expandafter\def\csname R@ft_byol_all_e200:lp5\endcsname{88.8}
\expandafter\def\csname R@ft_byol_all_e200:lp5:n\endcsname{3}
\expandafter\def\csname R@ft_byol_all_e200:lp5:pm\endcsname{88.8\,$\pm$\,0.4}
\expandafter\def\csname R@ft_byol_all_e200:time\endcsname{1}
\expandafter\def\csname R@ft_c100_simclr_all_e100:lp5\endcsname{43.5}
\expandafter\def\csname R@ft_c100_simclr_all_e100:lp5:n\endcsname{3}
\expandafter\def\csname R@ft_c100_simclr_all_e100:lp5:pm\endcsname{43.5\,$\pm$\,0.3}
\expandafter\def\csname R@ft_c100_simclr_all_e100:time\endcsname{1}
\expandafter\def\csname R@ft_c100_simclr_all_e200:lp5\endcsname{51.0}
\expandafter\def\csname R@ft_c100_simclr_all_e200:lp5:n\endcsname{3}
\expandafter\def\csname R@ft_c100_simclr_all_e200:lp5:pm\endcsname{51.0\,$\pm$\,0.4}
\expandafter\def\csname R@ft_c100_simclr_all_e200:time\endcsname{1}
\expandafter\def\csname R@ft_c100_simclr_sub_f0.1_e100:lp5\endcsname{33.0}
\expandafter\def\csname R@ft_c100_simclr_sub_f0.1_e100:lp5:n\endcsname{3}
\expandafter\def\csname R@ft_c100_simclr_sub_f0.1_e100:lp5:pm\endcsname{33.0\,$\pm$\,0.1}
\expandafter\def\csname R@ft_c100_simclr_sub_f0.1_e100:time\endcsname{1}
\expandafter\def\csname R@ft_c100_supcon_lab_f0.1_e100:lp5\endcsname{41.8}
\expandafter\def\csname R@ft_c100_supcon_lab_f0.1_e100:lp5:n\endcsname{3}
\expandafter\def\csname R@ft_c100_supcon_lab_f0.1_e100:lp5:pm\endcsname{41.8\,$\pm$\,0.8}
\expandafter\def\csname R@ft_c100_supcon_lab_f0.1_e100:time\endcsname{1}
\expandafter\def\csname R@ft_c100_supcon_lab_f0.1_e200:lp5\endcsname{40.4}
\expandafter\def\csname R@ft_c100_supcon_lab_f0.1_e200:lp5:n\endcsname{3}
\expandafter\def\csname R@ft_c100_supcon_lab_f0.1_e200:lp5:pm\endcsname{40.4\,$\pm$\,0.5}
\expandafter\def\csname R@ft_c100_supcon_lab_f0.1_e200:time\endcsname{1}
\expandafter\def\csname R@ft_c100_union_f0.1_e100:lp5\endcsname{45.0}
\expandafter\def\csname R@ft_c100_union_f0.1_e100:lp5:n\endcsname{3}
\expandafter\def\csname R@ft_c100_union_f0.1_e100:lp5:pm\endcsname{45.0\,$\pm$\,0.2}
\expandafter\def\csname R@ft_c100_union_f0.1_e100:time\endcsname{1}
\expandafter\def\csname R@ft_c100_union_f0.1_e200:lp5\endcsname{40.9}
\expandafter\def\csname R@ft_c100_union_f0.1_e200:lp5:n\endcsname{3}
\expandafter\def\csname R@ft_c100_union_f0.1_e200:lp5:pm\endcsname{40.9\,$\pm$\,0.5}
\expandafter\def\csname R@ft_c100_union_f0.1_e200:time\endcsname{1}
\expandafter\def\csname R@ft_r50_simclr_all_e100:lp5\endcsname{82.6}
\expandafter\def\csname R@ft_r50_simclr_all_e100:lp5:n\endcsname{1}
\expandafter\def\csname R@ft_r50_simclr_all_e100:lp5:pm\endcsname{82.6}
\expandafter\def\csname R@ft_r50_simclr_all_e100:time\endcsname{4}
\expandafter\def\csname R@ft_r50_simclr_all_e200:lp5\endcsname{87.8}
\expandafter\def\csname R@ft_r50_simclr_all_e200:lp5:n\endcsname{3}
\expandafter\def\csname R@ft_r50_simclr_all_e200:lp5:pm\endcsname{87.8\,$\pm$\,0.1}
\expandafter\def\csname R@ft_r50_simclr_all_e200:time\endcsname{3}
\expandafter\def\csname R@ft_r50_supcon_lab_f0.1_e100:lp5\endcsname{82.9}
\expandafter\def\csname R@ft_r50_supcon_lab_f0.1_e100:lp5:n\endcsname{1}
\expandafter\def\csname R@ft_r50_supcon_lab_f0.1_e100:lp5:pm\endcsname{82.9}
\expandafter\def\csname R@ft_r50_supcon_lab_f0.1_e100:time\endcsname{4}
\expandafter\def\csname R@ft_r50_supcon_lab_f0.1_e200:lp5\endcsname{82.5}
\expandafter\def\csname R@ft_r50_supcon_lab_f0.1_e200:lp5:n\endcsname{3}
\expandafter\def\csname R@ft_r50_supcon_lab_f0.1_e200:lp5:pm\endcsname{82.5\,$\pm$\,0.2}
\expandafter\def\csname R@ft_r50_supcon_lab_f0.1_e200:time\endcsname{3}
\expandafter\def\csname R@ft_r50_union_f0.1_e100:lp5\endcsname{81.2}
\expandafter\def\csname R@ft_r50_union_f0.1_e100:lp5:n\endcsname{1}
\expandafter\def\csname R@ft_r50_union_f0.1_e100:lp5:pm\endcsname{81.2}
\expandafter\def\csname R@ft_r50_union_f0.1_e100:time\endcsname{4}
\expandafter\def\csname R@ft_r50_union_f0.1_e200:lp5\endcsname{79.5}
\expandafter\def\csname R@ft_r50_union_f0.1_e200:lp5:n\endcsname{3}
\expandafter\def\csname R@ft_r50_union_f0.1_e200:lp5:pm\endcsname{79.5\,$\pm$\,0.6}
\expandafter\def\csname R@ft_r50_union_f0.1_e200:time\endcsname{2}
\expandafter\def\csname R@ft_simclr_all_e1000:lp5\endcsname{89.7}
\expandafter\def\csname R@ft_simclr_all_e1000:lp5:n\endcsname{3}
\expandafter\def\csname R@ft_simclr_all_e1000:lp5:pm\endcsname{89.7\,$\pm$\,0.1}
\expandafter\def\csname R@ft_simclr_all_e1000:time\endcsname{1}
\expandafter\def\csname R@ft_simclr_all_e100:lp5\endcsname{81.3}
\expandafter\def\csname R@ft_simclr_all_e100:lp5:n\endcsname{5}
\expandafter\def\csname R@ft_simclr_all_e100:lp5:pm\endcsname{81.3\,$\pm$\,0.2}
\expandafter\def\csname R@ft_simclr_all_e100:time\endcsname{1}
\expandafter\def\csname R@ft_simclr_all_e100_f0.01:lp5\endcsname{76.4}
\expandafter\def\csname R@ft_simclr_all_e100_f0.01:lp5:n\endcsname{1}
\expandafter\def\csname R@ft_simclr_all_e100_f0.01:lp5:pm\endcsname{76.4}
\expandafter\def\csname R@ft_simclr_all_e100_f0.01:time\endcsname{0}
\expandafter\def\csname R@ft_simclr_all_e100_f0.05:lp5\endcsname{79.9}
\expandafter\def\csname R@ft_simclr_all_e100_f0.05:lp5:n\endcsname{1}
\expandafter\def\csname R@ft_simclr_all_e100_f0.05:lp5:pm\endcsname{79.9}
\expandafter\def\csname R@ft_simclr_all_e100_f0.05:time\endcsname{1}
\expandafter\def\csname R@ft_simclr_all_e100_f0.2:lp5\endcsname{82.1}
\expandafter\def\csname R@ft_simclr_all_e100_f0.2:lp5:n\endcsname{1}
\expandafter\def\csname R@ft_simclr_all_e100_f0.2:lp5:pm\endcsname{82.1}
\expandafter\def\csname R@ft_simclr_all_e100_f0.2:time\endcsname{2}
\expandafter\def\csname R@ft_simclr_all_e100_f0.5:lp5\endcsname{83.5}
\expandafter\def\csname R@ft_simclr_all_e100_f0.5:lp5:n\endcsname{1}
\expandafter\def\csname R@ft_simclr_all_e100_f0.5:lp5:pm\endcsname{83.5}
\expandafter\def\csname R@ft_simclr_all_e100_f0.5:time\endcsname{5}
\expandafter\def\csname R@ft_simclr_all_e200:lp5\endcsname{85.8}
\expandafter\def\csname R@ft_simclr_all_e200:lp5:n\endcsname{5}
\expandafter\def\csname R@ft_simclr_all_e200:lp5:pm\endcsname{85.8\,$\pm$\,0.2}
\expandafter\def\csname R@ft_simclr_all_e200:time\endcsname{1}
\expandafter\def\csname R@ft_simclr_all_e25:lp5\endcsname{71.5}
\expandafter\def\csname R@ft_simclr_all_e25:lp5:n\endcsname{1}
\expandafter\def\csname R@ft_simclr_all_e25:lp5:pm\endcsname{71.5}
\expandafter\def\csname R@ft_simclr_all_e25:time\endcsname{2}
\expandafter\def\csname R@ft_simclr_all_e25_f0.01:lp5\endcsname{64.7}
\expandafter\def\csname R@ft_simclr_all_e25_f0.01:lp5:n\endcsname{1}
\expandafter\def\csname R@ft_simclr_all_e25_f0.01:lp5:pm\endcsname{64.7}
\expandafter\def\csname R@ft_simclr_all_e25_f0.01:time\endcsname{0}
\expandafter\def\csname R@ft_simclr_all_e25_f0.05:lp5\endcsname{68.5}
\expandafter\def\csname R@ft_simclr_all_e25_f0.05:lp5:n\endcsname{1}
\expandafter\def\csname R@ft_simclr_all_e25_f0.05:lp5:pm\endcsname{68.5}
\expandafter\def\csname R@ft_simclr_all_e25_f0.05:time\endcsname{1}
\expandafter\def\csname R@ft_simclr_all_e25_f0.2:lp5\endcsname{72.4}
\expandafter\def\csname R@ft_simclr_all_e25_f0.2:lp5:n\endcsname{1}
\expandafter\def\csname R@ft_simclr_all_e25_f0.2:lp5:pm\endcsname{72.4}
\expandafter\def\csname R@ft_simclr_all_e25_f0.2:time\endcsname{2}
\expandafter\def\csname R@ft_simclr_all_e25_f0.5:lp5\endcsname{74.6}
\expandafter\def\csname R@ft_simclr_all_e25_f0.5:lp5:n\endcsname{1}
\expandafter\def\csname R@ft_simclr_all_e25_f0.5:lp5:pm\endcsname{74.6}
\expandafter\def\csname R@ft_simclr_all_e25_f0.5:time\endcsname{5}
\expandafter\def\csname R@ft_simclr_all_e400:lp5\endcsname{88.4}
\expandafter\def\csname R@ft_simclr_all_e400:lp5:n\endcsname{3}
\expandafter\def\csname R@ft_simclr_all_e400:lp5:pm\endcsname{88.4\,$\pm$\,0.1}
\expandafter\def\csname R@ft_simclr_all_e400:time\endcsname{1}
\expandafter\def\csname R@ft_simclr_all_e400_f0.01:lp5\endcsname{84.0}
\expandafter\def\csname R@ft_simclr_all_e400_f0.01:lp5:n\endcsname{1}
\expandafter\def\csname R@ft_simclr_all_e400_f0.01:lp5:pm\endcsname{84.0}
\expandafter\def\csname R@ft_simclr_all_e400_f0.01:time\endcsname{0}
\expandafter\def\csname R@ft_simclr_all_e400_f0.05:lp5\endcsname{88.1}
\expandafter\def\csname R@ft_simclr_all_e400_f0.05:lp5:n\endcsname{1}
\expandafter\def\csname R@ft_simclr_all_e400_f0.05:lp5:pm\endcsname{88.1}
\expandafter\def\csname R@ft_simclr_all_e400_f0.05:time\endcsname{1}
\expandafter\def\csname R@ft_simclr_all_e400_f0.2:lp5\endcsname{89.0}
\expandafter\def\csname R@ft_simclr_all_e400_f0.2:lp5:n\endcsname{1}
\expandafter\def\csname R@ft_simclr_all_e400_f0.2:lp5:pm\endcsname{89.0}
\expandafter\def\csname R@ft_simclr_all_e400_f0.2:time\endcsname{2}
\expandafter\def\csname R@ft_simclr_all_e400_f0.5:lp5\endcsname{89.7}
\expandafter\def\csname R@ft_simclr_all_e400_f0.5:lp5:n\endcsname{1}
\expandafter\def\csname R@ft_simclr_all_e400_f0.5:lp5:pm\endcsname{89.7}
\expandafter\def\csname R@ft_simclr_all_e400_f0.5:time\endcsname{5}
\expandafter\def\csname R@ft_simclr_sub_f0.1_e1000:lp5\endcsname{64.0}
\expandafter\def\csname R@ft_simclr_sub_f0.1_e1000:lp5:n\endcsname{3}
\expandafter\def\csname R@ft_simclr_sub_f0.1_e1000:lp5:pm\endcsname{64.0\,$\pm$\,1.9}
\expandafter\def\csname R@ft_simclr_sub_f0.1_e1000:time\endcsname{1}
\expandafter\def\csname R@ft_simclr_sub_f0.1_e100:lp5\endcsname{72.2}
\expandafter\def\csname R@ft_simclr_sub_f0.1_e100:lp5:n\endcsname{5}
\expandafter\def\csname R@ft_simclr_sub_f0.1_e100:lp5:pm\endcsname{72.2\,$\pm$\,0.6}
\expandafter\def\csname R@ft_simclr_sub_f0.1_e100:time\endcsname{1}
\expandafter\def\csname R@ft_simclr_sub_f0.1_e200:lp5\endcsname{69.2}
\expandafter\def\csname R@ft_simclr_sub_f0.1_e200:lp5:n\endcsname{5}
\expandafter\def\csname R@ft_simclr_sub_f0.1_e200:lp5:pm\endcsname{69.2\,$\pm$\,0.9}
\expandafter\def\csname R@ft_simclr_sub_f0.1_e200:time\endcsname{1}
\expandafter\def\csname R@ft_simclr_sub_f0.1_e400:lp5\endcsname{66.1}
\expandafter\def\csname R@ft_simclr_sub_f0.1_e400:lp5:n\endcsname{3}
\expandafter\def\csname R@ft_simclr_sub_f0.1_e400:lp5:pm\endcsname{66.1\,$\pm$\,0.3}
\expandafter\def\csname R@ft_simclr_sub_f0.1_e400:time\endcsname{1}
\expandafter\def\csname R@ft_simsiam_all_e100:lp5\endcsname{73.1}
\expandafter\def\csname R@ft_simsiam_all_e100:lp5:n\endcsname{1}
\expandafter\def\csname R@ft_simsiam_all_e100:lp5:pm\endcsname{73.1}
\expandafter\def\csname R@ft_simsiam_all_e100:time\endcsname{1}
\expandafter\def\csname R@ft_stl_simclr_all_e100:lp5\endcsname{84.4}
\expandafter\def\csname R@ft_stl_simclr_all_e100:lp5:n\endcsname{3}
\expandafter\def\csname R@ft_stl_simclr_all_e100:lp5:pm\endcsname{84.4\,$\pm$\,0.7}
\expandafter\def\csname R@ft_stl_simclr_all_e100:time\endcsname{1}
\expandafter\def\csname R@ft_stl_simclr_all_e200:lp5\endcsname{86.9}
\expandafter\def\csname R@ft_stl_simclr_all_e200:lp5:n\endcsname{3}
\expandafter\def\csname R@ft_stl_simclr_all_e200:lp5:pm\endcsname{86.9\,$\pm$\,1.2}
\expandafter\def\csname R@ft_stl_simclr_all_e200:time\endcsname{1}
\expandafter\def\csname R@ft_stl_simclr_sub_e100:lp5\endcsname{70.9}
\expandafter\def\csname R@ft_stl_simclr_sub_e100:lp5:n\endcsname{3}
\expandafter\def\csname R@ft_stl_simclr_sub_e100:lp5:pm\endcsname{70.9\,$\pm$\,0.4}
\expandafter\def\csname R@ft_stl_simclr_sub_e100:time\endcsname{1}
\expandafter\def\csname R@ft_stl_simclr_sub_e200:lp5\endcsname{69.3}
\expandafter\def\csname R@ft_stl_simclr_sub_e200:lp5:n\endcsname{3}
\expandafter\def\csname R@ft_stl_simclr_sub_e200:lp5:pm\endcsname{69.3\,$\pm$\,0.4}
\expandafter\def\csname R@ft_stl_simclr_sub_e200:time\endcsname{1}
\expandafter\def\csname R@ft_stl_supcon_lab_e100:lp5\endcsname{83.8}
\expandafter\def\csname R@ft_stl_supcon_lab_e100:lp5:n\endcsname{3}
\expandafter\def\csname R@ft_stl_supcon_lab_e100:lp5:pm\endcsname{83.8\,$\pm$\,0.2}
\expandafter\def\csname R@ft_stl_supcon_lab_e100:time\endcsname{1}
\expandafter\def\csname R@ft_stl_supcon_lab_e200:lp5\endcsname{83.9}
\expandafter\def\csname R@ft_stl_supcon_lab_e200:lp5:n\endcsname{3}
\expandafter\def\csname R@ft_stl_supcon_lab_e200:lp5:pm\endcsname{83.9\,$\pm$\,0.6}
\expandafter\def\csname R@ft_stl_supcon_lab_e200:time\endcsname{1}
\expandafter\def\csname R@ft_stl_union_e100:lp5\endcsname{83.7}
\expandafter\def\csname R@ft_stl_union_e100:lp5:n\endcsname{3}
\expandafter\def\csname R@ft_stl_union_e100:lp5:pm\endcsname{83.7\,$\pm$\,0.4}
\expandafter\def\csname R@ft_stl_union_e100:time\endcsname{1}
\expandafter\def\csname R@ft_stl_union_e200:lp5\endcsname{84.3}
\expandafter\def\csname R@ft_stl_union_e200:lp5:n\endcsname{3}
\expandafter\def\csname R@ft_stl_union_e200:lp5:pm\endcsname{84.3\,$\pm$\,0.7}
\expandafter\def\csname R@ft_stl_union_e200:time\endcsname{1}
\expandafter\def\csname R@ft_supcon_lab_cluster50_f0.1_e100:lp5\endcsname{77.8}
\expandafter\def\csname R@ft_supcon_lab_cluster50_f0.1_e100:lp5:n\endcsname{1}
\expandafter\def\csname R@ft_supcon_lab_cluster50_f0.1_e100:lp5:pm\endcsname{77.8}
\expandafter\def\csname R@ft_supcon_lab_cluster50_f0.1_e100:time\endcsname{2}
\expandafter\def\csname R@ft_supcon_lab_f0.01_e100:lp5\endcsname{56.2}
\expandafter\def\csname R@ft_supcon_lab_f0.01_e100:lp5:n\endcsname{1}
\expandafter\def\csname R@ft_supcon_lab_f0.01_e100:lp5:pm\endcsname{56.2}
\expandafter\def\csname R@ft_supcon_lab_f0.01_e100:time\endcsname{0}
\expandafter\def\csname R@ft_supcon_lab_f0.01_e25:lp5\endcsname{55.9}
\expandafter\def\csname R@ft_supcon_lab_f0.01_e25:lp5:n\endcsname{1}
\expandafter\def\csname R@ft_supcon_lab_f0.01_e25:lp5:pm\endcsname{55.9}
\expandafter\def\csname R@ft_supcon_lab_f0.01_e25:time\endcsname{0}
\expandafter\def\csname R@ft_supcon_lab_f0.01_e400:lp5\endcsname{56.4}
\expandafter\def\csname R@ft_supcon_lab_f0.01_e400:lp5:n\endcsname{1}
\expandafter\def\csname R@ft_supcon_lab_f0.01_e400:lp5:pm\endcsname{56.4}
\expandafter\def\csname R@ft_supcon_lab_f0.01_e400:time\endcsname{0}
\expandafter\def\csname R@ft_supcon_lab_f0.05_e100:lp5\endcsname{75.7}
\expandafter\def\csname R@ft_supcon_lab_f0.05_e100:lp5:n\endcsname{1}
\expandafter\def\csname R@ft_supcon_lab_f0.05_e100:lp5:pm\endcsname{75.7}
\expandafter\def\csname R@ft_supcon_lab_f0.05_e100:time\endcsname{1}
\expandafter\def\csname R@ft_supcon_lab_f0.05_e25:lp5\endcsname{75.2}
\expandafter\def\csname R@ft_supcon_lab_f0.05_e25:lp5:n\endcsname{1}
\expandafter\def\csname R@ft_supcon_lab_f0.05_e25:lp5:pm\endcsname{75.2}
\expandafter\def\csname R@ft_supcon_lab_f0.05_e25:time\endcsname{1}
\expandafter\def\csname R@ft_supcon_lab_f0.05_e400:lp5\endcsname{75.2}
\expandafter\def\csname R@ft_supcon_lab_f0.05_e400:lp5:n\endcsname{1}
\expandafter\def\csname R@ft_supcon_lab_f0.05_e400:lp5:pm\endcsname{75.2}
\expandafter\def\csname R@ft_supcon_lab_f0.05_e400:time\endcsname{1}
\expandafter\def\csname R@ft_supcon_lab_f0.1_e1000:lp5\endcsname{80.9}
\expandafter\def\csname R@ft_supcon_lab_f0.1_e1000:lp5:n\endcsname{3}
\expandafter\def\csname R@ft_supcon_lab_f0.1_e1000:lp5:pm\endcsname{80.9\,$\pm$\,0.3}
\expandafter\def\csname R@ft_supcon_lab_f0.1_e1000:time\endcsname{1}
\expandafter\def\csname R@ft_supcon_lab_f0.1_e100:lp5\endcsname{81.5}
\expandafter\def\csname R@ft_supcon_lab_f0.1_e100:lp5:n\endcsname{5}
\expandafter\def\csname R@ft_supcon_lab_f0.1_e100:lp5:pm\endcsname{81.5\,$\pm$\,0.5}
\expandafter\def\csname R@ft_supcon_lab_f0.1_e100:time\endcsname{1}
\expandafter\def\csname R@ft_supcon_lab_f0.1_e200:lp5\endcsname{81.5}
\expandafter\def\csname R@ft_supcon_lab_f0.1_e200:lp5:n\endcsname{5}
\expandafter\def\csname R@ft_supcon_lab_f0.1_e200:lp5:pm\endcsname{81.5\,$\pm$\,0.3}
\expandafter\def\csname R@ft_supcon_lab_f0.1_e200:time\endcsname{1}
\expandafter\def\csname R@ft_supcon_lab_f0.1_e25:lp5\endcsname{81.1}
\expandafter\def\csname R@ft_supcon_lab_f0.1_e25:lp5:n\endcsname{1}
\expandafter\def\csname R@ft_supcon_lab_f0.1_e25:lp5:pm\endcsname{81.1}
\expandafter\def\csname R@ft_supcon_lab_f0.1_e25:time\endcsname{2}
\expandafter\def\csname R@ft_supcon_lab_f0.1_e400:lp5\endcsname{81.5}
\expandafter\def\csname R@ft_supcon_lab_f0.1_e400:lp5:n\endcsname{3}
\expandafter\def\csname R@ft_supcon_lab_f0.1_e400:lp5:pm\endcsname{81.5\,$\pm$\,0.4}
\expandafter\def\csname R@ft_supcon_lab_f0.1_e400:time\endcsname{1}
\expandafter\def\csname R@ft_supcon_lab_f0.2_e100:lp5\endcsname{86.5}
\expandafter\def\csname R@ft_supcon_lab_f0.2_e100:lp5:n\endcsname{1}
\expandafter\def\csname R@ft_supcon_lab_f0.2_e100:lp5:pm\endcsname{86.5}
\expandafter\def\csname R@ft_supcon_lab_f0.2_e100:time\endcsname{2}
\expandafter\def\csname R@ft_supcon_lab_f0.2_e25:lp5\endcsname{85.8}
\expandafter\def\csname R@ft_supcon_lab_f0.2_e25:lp5:n\endcsname{1}
\expandafter\def\csname R@ft_supcon_lab_f0.2_e25:lp5:pm\endcsname{85.8}
\expandafter\def\csname R@ft_supcon_lab_f0.2_e25:time\endcsname{2}
\expandafter\def\csname R@ft_supcon_lab_f0.2_e400:lp5\endcsname{86.8}
\expandafter\def\csname R@ft_supcon_lab_f0.2_e400:lp5:n\endcsname{1}
\expandafter\def\csname R@ft_supcon_lab_f0.2_e400:lp5:pm\endcsname{86.8}
\expandafter\def\csname R@ft_supcon_lab_f0.2_e400:time\endcsname{2}
\expandafter\def\csname R@ft_supcon_lab_f0.5_e100:lp5\endcsname{91.2}
\expandafter\def\csname R@ft_supcon_lab_f0.5_e100:lp5:n\endcsname{1}
\expandafter\def\csname R@ft_supcon_lab_f0.5_e100:lp5:pm\endcsname{91.2}
\expandafter\def\csname R@ft_supcon_lab_f0.5_e100:time\endcsname{5}
\expandafter\def\csname R@ft_supcon_lab_f0.5_e25:lp5\endcsname{88.9}
\expandafter\def\csname R@ft_supcon_lab_f0.5_e25:lp5:n\endcsname{1}
\expandafter\def\csname R@ft_supcon_lab_f0.5_e25:lp5:pm\endcsname{88.9}
\expandafter\def\csname R@ft_supcon_lab_f0.5_e25:time\endcsname{5}
\expandafter\def\csname R@ft_supcon_lab_f0.5_e400:lp5\endcsname{91.9}
\expandafter\def\csname R@ft_supcon_lab_f0.5_e400:lp5:n\endcsname{1}
\expandafter\def\csname R@ft_supcon_lab_f0.5_e400:lp5:pm\endcsname{91.9}
\expandafter\def\csname R@ft_supcon_lab_f0.5_e400:time\endcsname{5}
\expandafter\def\csname R@ft_supcon_lab_kcenter_f0.1_e100:lp5\endcsname{80.6}
\expandafter\def\csname R@ft_supcon_lab_kcenter_f0.1_e100:lp5:n\endcsname{1}
\expandafter\def\csname R@ft_supcon_lab_kcenter_f0.1_e100:lp5:pm\endcsname{80.6}
\expandafter\def\csname R@ft_supcon_lab_kcenter_f0.1_e100:time\endcsname{2}
\expandafter\def\csname R@ft_tin_simclr_all_e100:lp5\endcsname{28.5}
\expandafter\def\csname R@ft_tin_simclr_all_e100:lp5:n\endcsname{3}
\expandafter\def\csname R@ft_tin_simclr_all_e100:lp5:pm\endcsname{28.5\,$\pm$\,0.4}
\expandafter\def\csname R@ft_tin_simclr_all_e100:time\endcsname{2}
\expandafter\def\csname R@ft_tin_simclr_all_e200:lp5\endcsname{33.2}
\expandafter\def\csname R@ft_tin_simclr_all_e200:lp5:n\endcsname{3}
\expandafter\def\csname R@ft_tin_simclr_all_e200:lp5:pm\endcsname{33.2\,$\pm$\,0.4}
\expandafter\def\csname R@ft_tin_simclr_all_e200:time\endcsname{2}
\expandafter\def\csname R@ft_tin_simclr_sub_f0.1_e100:lp5\endcsname{16.9}
\expandafter\def\csname R@ft_tin_simclr_sub_f0.1_e100:lp5:n\endcsname{3}
\expandafter\def\csname R@ft_tin_simclr_sub_f0.1_e100:lp5:pm\endcsname{16.9\,$\pm$\,0.5}
\expandafter\def\csname R@ft_tin_simclr_sub_f0.1_e100:time\endcsname{3}
\expandafter\def\csname R@ft_tin_simclr_sub_f0.1_e200:lp5\endcsname{14.4}
\expandafter\def\csname R@ft_tin_simclr_sub_f0.1_e200:lp5:n\endcsname{3}
\expandafter\def\csname R@ft_tin_simclr_sub_f0.1_e200:lp5:pm\endcsname{14.4\,$\pm$\,0.2}
\expandafter\def\csname R@ft_tin_simclr_sub_f0.1_e200:time\endcsname{2}
\expandafter\def\csname R@ft_tin_supcon_lab_f0.1_e100:lp5\endcsname{26.5}
\expandafter\def\csname R@ft_tin_supcon_lab_f0.1_e100:lp5:n\endcsname{3}
\expandafter\def\csname R@ft_tin_supcon_lab_f0.1_e100:lp5:pm\endcsname{26.5\,$\pm$\,0.3}
\expandafter\def\csname R@ft_tin_supcon_lab_f0.1_e100:time\endcsname{2}
\expandafter\def\csname R@ft_tin_supcon_lab_f0.1_e200:lp5\endcsname{26.4}
\expandafter\def\csname R@ft_tin_supcon_lab_f0.1_e200:lp5:n\endcsname{3}
\expandafter\def\csname R@ft_tin_supcon_lab_f0.1_e200:lp5:pm\endcsname{26.4\,$\pm$\,0.3}
\expandafter\def\csname R@ft_tin_supcon_lab_f0.1_e200:time\endcsname{2}
\expandafter\def\csname R@ft_tin_union_f0.1_e100:lp5\endcsname{28.9}
\expandafter\def\csname R@ft_tin_union_f0.1_e100:lp5:n\endcsname{3}
\expandafter\def\csname R@ft_tin_union_f0.1_e100:lp5:pm\endcsname{28.9\,$\pm$\,0.3}
\expandafter\def\csname R@ft_tin_union_f0.1_e100:time\endcsname{3}
\expandafter\def\csname R@ft_tin_union_f0.1_e200:lp5\endcsname{21.7}
\expandafter\def\csname R@ft_tin_union_f0.1_e200:lp5:n\endcsname{3}
\expandafter\def\csname R@ft_tin_union_f0.1_e200:lp5:pm\endcsname{21.7\,$\pm$\,0.8}
\expandafter\def\csname R@ft_tin_union_f0.1_e200:time\endcsname{3}
\expandafter\def\csname R@ft_twostage_simclr100_supcon100:lp5\endcsname{82.9}
\expandafter\def\csname R@ft_twostage_simclr100_supcon100:lp5:n\endcsname{3}
\expandafter\def\csname R@ft_twostage_simclr100_supcon100:lp5:pm\endcsname{82.9\,$\pm$\,0.4}
\expandafter\def\csname R@ft_twostage_simclr100_supcon100:time\endcsname{1}
\expandafter\def\csname R@ft_twostage_simclr100_supcon25:lp5\endcsname{84.3}
\expandafter\def\csname R@ft_twostage_simclr100_supcon25:lp5:n\endcsname{3}
\expandafter\def\csname R@ft_twostage_simclr100_supcon25:lp5:pm\endcsname{84.3\,$\pm$\,0.1}
\expandafter\def\csname R@ft_twostage_simclr100_supcon25:time\endcsname{1}
\expandafter\def\csname R@ft_twostage_simclr100_supcon5:lp5\endcsname{84.9}
\expandafter\def\csname R@ft_twostage_simclr100_supcon5:lp5:n\endcsname{3}
\expandafter\def\csname R@ft_twostage_simclr100_supcon5:lp5:pm\endcsname{84.9\,$\pm$\,0.3}
\expandafter\def\csname R@ft_twostage_simclr100_supcon5:time\endcsname{1}
\expandafter\def\csname R@ft_twostage_simclr200_supcon25:lp5\endcsname{86.4}
\expandafter\def\csname R@ft_twostage_simclr200_supcon25:lp5:n\endcsname{3}
\expandafter\def\csname R@ft_twostage_simclr200_supcon25:lp5:pm\endcsname{86.4\,$\pm$\,0.2}
\expandafter\def\csname R@ft_twostage_simclr200_supcon25:time\endcsname{1}
\expandafter\def\csname R@ft_twostage_simclr200_supcon5:lp5\endcsname{87.7}
\expandafter\def\csname R@ft_twostage_simclr200_supcon5:lp5:n\endcsname{3}
\expandafter\def\csname R@ft_twostage_simclr200_supcon5:lp5:pm\endcsname{87.7\,$\pm$\,0.3}
\expandafter\def\csname R@ft_twostage_simclr200_supcon5:time\endcsname{1}
\expandafter\def\csname R@ft_twostage_simclr200_supcon5_lr0.005:lp5\endcsname{87.9}
\expandafter\def\csname R@ft_twostage_simclr200_supcon5_lr0.005:lp5:n\endcsname{3}
\expandafter\def\csname R@ft_twostage_simclr200_supcon5_lr0.005:lp5:pm\endcsname{87.9\,$\pm$\,0.1}
\expandafter\def\csname R@ft_twostage_simclr200_supcon5_lr0.005:time\endcsname{6}
\expandafter\def\csname R@ft_union_f0.01_e100:lp5\endcsname{57.5}
\expandafter\def\csname R@ft_union_f0.01_e100:lp5:n\endcsname{1}
\expandafter\def\csname R@ft_union_f0.01_e100:lp5:pm\endcsname{57.5}
\expandafter\def\csname R@ft_union_f0.01_e100:time\endcsname{0}
\expandafter\def\csname R@ft_union_f0.01_e25:lp5\endcsname{62.3}
\expandafter\def\csname R@ft_union_f0.01_e25:lp5:n\endcsname{1}
\expandafter\def\csname R@ft_union_f0.01_e25:lp5:pm\endcsname{62.3}
\expandafter\def\csname R@ft_union_f0.01_e25:time\endcsname{0}
\expandafter\def\csname R@ft_union_f0.01_e400:lp5\endcsname{48.1}
\expandafter\def\csname R@ft_union_f0.01_e400:lp5:n\endcsname{1}
\expandafter\def\csname R@ft_union_f0.01_e400:lp5:pm\endcsname{48.1}
\expandafter\def\csname R@ft_union_f0.01_e400:time\endcsname{0}
\expandafter\def\csname R@ft_union_f0.01_sh0.03_e400:lp5\endcsname{63.2}
\expandafter\def\csname R@ft_union_f0.01_sh0.03_e400:lp5:n\endcsname{1}
\expandafter\def\csname R@ft_union_f0.01_sh0.03_e400:lp5:pm\endcsname{63.2}
\expandafter\def\csname R@ft_union_f0.01_sh0.03_e400:time\endcsname{1}
\expandafter\def\csname R@ft_union_f0.05_e100:lp5\endcsname{76.5}
\expandafter\def\csname R@ft_union_f0.05_e100:lp5:n\endcsname{1}
\expandafter\def\csname R@ft_union_f0.05_e100:lp5:pm\endcsname{76.5}
\expandafter\def\csname R@ft_union_f0.05_e100:time\endcsname{1}
\expandafter\def\csname R@ft_union_f0.05_e25:lp5\endcsname{76.7}
\expandafter\def\csname R@ft_union_f0.05_e25:lp5:n\endcsname{1}
\expandafter\def\csname R@ft_union_f0.05_e25:lp5:pm\endcsname{76.7}
\expandafter\def\csname R@ft_union_f0.05_e25:time\endcsname{1}
\expandafter\def\csname R@ft_union_f0.05_e400:lp5\endcsname{75.8}
\expandafter\def\csname R@ft_union_f0.05_e400:lp5:n\endcsname{1}
\expandafter\def\csname R@ft_union_f0.05_e400:lp5:pm\endcsname{75.8}
\expandafter\def\csname R@ft_union_f0.05_e400:time\endcsname{1}
\expandafter\def\csname R@ft_union_f0.1_e1000:lp5\endcsname{81.2}
\expandafter\def\csname R@ft_union_f0.1_e1000:lp5:n\endcsname{3}
\expandafter\def\csname R@ft_union_f0.1_e1000:lp5:pm\endcsname{81.2\,$\pm$\,0.2}
\expandafter\def\csname R@ft_union_f0.1_e1000:time\endcsname{1}
\expandafter\def\csname R@ft_union_f0.1_e100:lp5\endcsname{80.9}
\expandafter\def\csname R@ft_union_f0.1_e100:lp5:n\endcsname{5}
\expandafter\def\csname R@ft_union_f0.1_e100:lp5:pm\endcsname{80.9\,$\pm$\,0.6}
\expandafter\def\csname R@ft_union_f0.1_e100:time\endcsname{1}
\expandafter\def\csname R@ft_union_f0.1_e200:lp5\endcsname{80.7}
\expandafter\def\csname R@ft_union_f0.1_e200:lp5:n\endcsname{5}
\expandafter\def\csname R@ft_union_f0.1_e200:lp5:pm\endcsname{80.7\,$\pm$\,0.6}
\expandafter\def\csname R@ft_union_f0.1_e200:time\endcsname{1}
\expandafter\def\csname R@ft_union_f0.1_e25:lp5\endcsname{80.9}
\expandafter\def\csname R@ft_union_f0.1_e25:lp5:n\endcsname{1}
\expandafter\def\csname R@ft_union_f0.1_e25:lp5:pm\endcsname{80.9}
\expandafter\def\csname R@ft_union_f0.1_e25:time\endcsname{2}
\expandafter\def\csname R@ft_union_f0.1_e400:lp5\endcsname{81.0}
\expandafter\def\csname R@ft_union_f0.1_e400:lp5:n\endcsname{3}
\expandafter\def\csname R@ft_union_f0.1_e400:lp5:pm\endcsname{81.0\,$\pm$\,0.4}
\expandafter\def\csname R@ft_union_f0.1_e400:time\endcsname{1}
\expandafter\def\csname R@ft_union_f0.2_e100:lp5\endcsname{86.2}
\expandafter\def\csname R@ft_union_f0.2_e100:lp5:n\endcsname{1}
\expandafter\def\csname R@ft_union_f0.2_e100:lp5:pm\endcsname{86.2}
\expandafter\def\csname R@ft_union_f0.2_e100:time\endcsname{2}
\expandafter\def\csname R@ft_union_f0.2_e25:lp5\endcsname{83.6}
\expandafter\def\csname R@ft_union_f0.2_e25:lp5:n\endcsname{1}
\expandafter\def\csname R@ft_union_f0.2_e25:lp5:pm\endcsname{83.6}
\expandafter\def\csname R@ft_union_f0.2_e25:time\endcsname{2}
\expandafter\def\csname R@ft_union_f0.2_e400:lp5\endcsname{85.9}
\expandafter\def\csname R@ft_union_f0.2_e400:lp5:n\endcsname{1}
\expandafter\def\csname R@ft_union_f0.2_e400:lp5:pm\endcsname{85.9}
\expandafter\def\csname R@ft_union_f0.2_e400:time\endcsname{2}
\expandafter\def\csname R@ft_union_f0.5_e100:lp5\endcsname{90.4}
\expandafter\def\csname R@ft_union_f0.5_e100:lp5:n\endcsname{1}
\expandafter\def\csname R@ft_union_f0.5_e100:lp5:pm\endcsname{90.4}
\expandafter\def\csname R@ft_union_f0.5_e100:time\endcsname{5}
\expandafter\def\csname R@ft_union_f0.5_e25:lp5\endcsname{84.1}
\expandafter\def\csname R@ft_union_f0.5_e25:lp5:n\endcsname{1}
\expandafter\def\csname R@ft_union_f0.5_e25:lp5:pm\endcsname{84.1}
\expandafter\def\csname R@ft_union_f0.5_e25:time\endcsname{5}
\expandafter\def\csname R@ft_union_f0.5_e400:lp5\endcsname{90.2}
\expandafter\def\csname R@ft_union_f0.5_e400:lp5:n\endcsname{1}
\expandafter\def\csname R@ft_union_f0.5_e400:lp5:pm\endcsname{90.2}
\expandafter\def\csname R@ft_union_f0.5_e400:time\endcsname{5}
\expandafter\def\csname R@ft_unionunif_f0.1_e100:lp5\endcsname{82.6}
\expandafter\def\csname R@ft_unionunif_f0.1_e100:lp5:n\endcsname{3}
\expandafter\def\csname R@ft_unionunif_f0.1_e100:lp5:pm\endcsname{82.6\,$\pm$\,0.3}
\expandafter\def\csname R@ft_unionunif_f0.1_e100:time\endcsname{1}
\expandafter\def\csname R@ft_unionunif_f0.1_e200:lp5\endcsname{82.4}
\expandafter\def\csname R@ft_unionunif_f0.1_e200:lp5:n\endcsname{3}
\expandafter\def\csname R@ft_unionunif_f0.1_e200:lp5:pm\endcsname{82.4\,$\pm$\,0.7}
\expandafter\def\csname R@ft_unionunif_f0.1_e200:time\endcsname{1}
\expandafter\def\csname R@ftgrid:byol_all_e200:lp\endcsname{91.4}
\expandafter\def\csname R@ftgrid:byol_all_e200:ls\endcsname{91.4}
\expandafter\def\csname R@ftgrid:byol_all_e200:mixup\endcsname{90.6}
\expandafter\def\csname R@ftgrid:byol_all_e200:none\endcsname{89.4}
\expandafter\def\csname R@ftgrid:byol_all_e200:nrecipes\endcsname{72}
\expandafter\def\csname R@ftgrid:byol_all_e200:random\endcsname{89.3}
\expandafter\def\csname R@ftgrid:byol_all_e200:recipe\endcsname{LP head, lr 0.003, 120 passes, label smoothing}
\expandafter\def\csname R@ftgrid:byol_all_e200:testmax\endcsname{91.4}
\expandafter\def\csname R@ftgrid:byol_all_e200:testmin\endcsname{67.2}
\expandafter\def\csname R@ftgrid:byol_all_e200:valmax\endcsname{92.0}
\expandafter\def\csname R@ftgrid:byol_all_e200:valmin\endcsname{44.1}
\expandafter\def\csname R@ftgrid:byol_all_e200:valrange\endcsname{47.9}
\expandafter\def\csname R@ftgrid:hold_supcon_f0.1_e100:lp\endcsname{87.5}
\expandafter\def\csname R@ftgrid:hold_supcon_f0.1_e100:ls\endcsname{86.4}
\expandafter\def\csname R@ftgrid:hold_supcon_f0.1_e100:mixup\endcsname{87.5}
\expandafter\def\csname R@ftgrid:hold_supcon_f0.1_e100:none\endcsname{86.3}
\expandafter\def\csname R@ftgrid:hold_supcon_f0.1_e100:nrecipes\endcsname{120}
\expandafter\def\csname R@ftgrid:hold_supcon_f0.1_e100:random\endcsname{87.3}
\expandafter\def\csname R@ftgrid:hold_supcon_f0.1_e100:recipe\endcsname{LP head, lr 0.1, 240 passes, mixup}
\expandafter\def\csname R@ftgrid:hold_supcon_f0.1_e100:testmax\endcsname{87.5}
\expandafter\def\csname R@ftgrid:hold_supcon_f0.1_e100:testmin\endcsname{79.1}
\expandafter\def\csname R@ftgrid:hold_supcon_f0.1_e100:valmax\endcsname{84.7}
\expandafter\def\csname R@ftgrid:hold_supcon_f0.1_e100:valmin\endcsname{76.4}
\expandafter\def\csname R@ftgrid:hold_supcon_f0.1_e100:valrange\endcsname{8.3}
\expandafter\def\csname R@ftgrid:hold_union_f0.1_e100:lp\endcsname{86.7}
\expandafter\def\csname R@ftgrid:hold_union_f0.1_e100:ls\endcsname{86.2}
\expandafter\def\csname R@ftgrid:hold_union_f0.1_e100:mixup\endcsname{87.0}
\expandafter\def\csname R@ftgrid:hold_union_f0.1_e100:none\endcsname{85.6}
\expandafter\def\csname R@ftgrid:hold_union_f0.1_e100:nrecipes\endcsname{120}
\expandafter\def\csname R@ftgrid:hold_union_f0.1_e100:random\endcsname{87.0}
\expandafter\def\csname R@ftgrid:hold_union_f0.1_e100:recipe\endcsname{random head, lr 0.1, 240 passes, mixup}
\expandafter\def\csname R@ftgrid:hold_union_f0.1_e100:testmax\endcsname{87.0}
\expandafter\def\csname R@ftgrid:hold_union_f0.1_e100:testmin\endcsname{82.0}
\expandafter\def\csname R@ftgrid:hold_union_f0.1_e100:valmax\endcsname{85.2}
\expandafter\def\csname R@ftgrid:hold_union_f0.1_e100:valmin\endcsname{76.7}
\expandafter\def\csname R@ftgrid:hold_union_f0.1_e100:valrange\endcsname{8.5}
\expandafter\def\csname R@ftgrid:simclr_all_e100:lp\endcsname{88.0}
\expandafter\def\csname R@ftgrid:simclr_all_e100:ls\endcsname{87.1}
\expandafter\def\csname R@ftgrid:simclr_all_e100:mixup\endcsname{88.0}
\expandafter\def\csname R@ftgrid:simclr_all_e100:none\endcsname{86.7}
\expandafter\def\csname R@ftgrid:simclr_all_e100:nrecipes\endcsname{120}
\expandafter\def\csname R@ftgrid:simclr_all_e100:random\endcsname{87.8}
\expandafter\def\csname R@ftgrid:simclr_all_e100:recipe\endcsname{LP head, lr 0.03, 240 passes, mixup}
\expandafter\def\csname R@ftgrid:simclr_all_e100:testmax\endcsname{88.0}
\expandafter\def\csname R@ftgrid:simclr_all_e100:testmin\endcsname{63.3}
\expandafter\def\csname R@ftgrid:simclr_all_e100:valmax\endcsname{86.4}
\expandafter\def\csname R@ftgrid:simclr_all_e100:valmin\endcsname{78.8}
\expandafter\def\csname R@ftgrid:simclr_all_e100:valrange\endcsname{7.6}
\expandafter\def\csname R@ftgrid:simclr_all_e200:lp\endcsname{89.8}
\expandafter\def\csname R@ftgrid:simclr_all_e200:ls\endcsname{89.8}
\expandafter\def\csname R@ftgrid:simclr_all_e200:mixup\endcsname{89.7}
\expandafter\def\csname R@ftgrid:simclr_all_e200:none\endcsname{89.2}
\expandafter\def\csname R@ftgrid:simclr_all_e200:nrecipes\endcsname{72}
\expandafter\def\csname R@ftgrid:simclr_all_e200:random\endcsname{89.5}
\expandafter\def\csname R@ftgrid:simclr_all_e200:recipe\endcsname{LP head, lr 0.01, 120 passes, label smoothing}
\expandafter\def\csname R@ftgrid:simclr_all_e200:testmax\endcsname{89.8}
\expandafter\def\csname R@ftgrid:simclr_all_e200:testmin\endcsname{85.4}
\expandafter\def\csname R@ftgrid:simclr_all_e200:valmax\endcsname{89.6}
\expandafter\def\csname R@ftgrid:simclr_all_e200:valmin\endcsname{82.3}
\expandafter\def\csname R@ftgrid:simclr_all_e200:valrange\endcsname{7.3}
\expandafter\def\csname R@ftgrid:supcon_lab_f0.1_e100:lp\endcsname{86.9}
\expandafter\def\csname R@ftgrid:supcon_lab_f0.1_e100:ls\endcsname{86.8}
\expandafter\def\csname R@ftgrid:supcon_lab_f0.1_e100:mixup\endcsname{87.1}
\expandafter\def\csname R@ftgrid:supcon_lab_f0.1_e100:none\endcsname{86.5}
\expandafter\def\csname R@ftgrid:supcon_lab_f0.1_e100:nrecipes\endcsname{120}
\expandafter\def\csname R@ftgrid:supcon_lab_f0.1_e100:random\endcsname{87.1}
\expandafter\def\csname R@ftgrid:supcon_lab_f0.1_e100:recipe\endcsname{random head, lr 0.1, 120 passes, mixup}
\expandafter\def\csname R@ftgrid:supcon_lab_f0.1_e100:testmax\endcsname{87.1}
\expandafter\def\csname R@ftgrid:supcon_lab_f0.1_e100:testmin\endcsname{80.6}
\expandafter\def\csname R@ftgrid:supcon_lab_f0.1_e200:lp\endcsname{87.3}
\expandafter\def\csname R@ftgrid:supcon_lab_f0.1_e200:ls\endcsname{87.0}
\expandafter\def\csname R@ftgrid:supcon_lab_f0.1_e200:mixup\endcsname{87.3}
\expandafter\def\csname R@ftgrid:supcon_lab_f0.1_e200:none\endcsname{86.8}
\expandafter\def\csname R@ftgrid:supcon_lab_f0.1_e200:nrecipes\endcsname{120}
\expandafter\def\csname R@ftgrid:supcon_lab_f0.1_e200:random\endcsname{87.3}
\expandafter\def\csname R@ftgrid:supcon_lab_f0.1_e200:recipe\endcsname{LP head, lr 0.1, 240 passes, mixup}
\expandafter\def\csname R@ftgrid:supcon_lab_f0.1_e200:testmax\endcsname{87.3}
\expandafter\def\csname R@ftgrid:supcon_lab_f0.1_e200:testmin\endcsname{80.9}
\expandafter\def\csname R@ftgrid:supcon_lab_f0.1_e200:valmax\endcsname{100.0}
\expandafter\def\csname R@ftgrid:supcon_lab_f0.1_e200:valmin\endcsname{93.2}
\expandafter\def\csname R@ftgrid:supcon_lab_f0.1_e200:valrange\endcsname{6.8}
\expandafter\def\csname R@ftgrid:twostage_simclr200_supcon5:lp\endcsname{89.7}
\expandafter\def\csname R@ftgrid:twostage_simclr200_supcon5:ls\endcsname{89.5}
\expandafter\def\csname R@ftgrid:twostage_simclr200_supcon5:mixup\endcsname{89.7}
\expandafter\def\csname R@ftgrid:twostage_simclr200_supcon5:none\endcsname{89.3}
\expandafter\def\csname R@ftgrid:twostage_simclr200_supcon5:nrecipes\endcsname{72}
\expandafter\def\csname R@ftgrid:twostage_simclr200_supcon5:random\endcsname{89.7}
\expandafter\def\csname R@ftgrid:twostage_simclr200_supcon5:recipe\endcsname{LP head, lr 0.01, 120 passes, mixup}
\expandafter\def\csname R@ftgrid:twostage_simclr200_supcon5:testmax\endcsname{89.7}
\expandafter\def\csname R@ftgrid:twostage_simclr200_supcon5:testmin\endcsname{84.8}
\expandafter\def\csname R@ftgrid:union_f0.1_e100:lp\endcsname{86.9}
\expandafter\def\csname R@ftgrid:union_f0.1_e100:ls\endcsname{86.6}
\expandafter\def\csname R@ftgrid:union_f0.1_e100:mixup\endcsname{86.9}
\expandafter\def\csname R@ftgrid:union_f0.1_e100:none\endcsname{86.2}
\expandafter\def\csname R@ftgrid:union_f0.1_e100:nrecipes\endcsname{120}
\expandafter\def\csname R@ftgrid:union_f0.1_e100:random\endcsname{86.7}
\expandafter\def\csname R@ftgrid:union_f0.1_e100:recipe\endcsname{LP head, lr 0.03, 240 passes, mixup}
\expandafter\def\csname R@ftgrid:union_f0.1_e100:testmax\endcsname{86.9}
\expandafter\def\csname R@ftgrid:union_f0.1_e100:testmin\endcsname{79.0}
\expandafter\def\csname R@ftgrid:union_f0.1_e200:lp\endcsname{87.1}
\expandafter\def\csname R@ftgrid:union_f0.1_e200:ls\endcsname{87.1}
\expandafter\def\csname R@ftgrid:union_f0.1_e200:mixup\endcsname{87.4}
\expandafter\def\csname R@ftgrid:union_f0.1_e200:none\endcsname{86.2}
\expandafter\def\csname R@ftgrid:union_f0.1_e200:nrecipes\endcsname{120}
\expandafter\def\csname R@ftgrid:union_f0.1_e200:random\endcsname{87.4}
\expandafter\def\csname R@ftgrid:union_f0.1_e200:recipe\endcsname{random head, lr 0.1, 240 passes, mixup}
\expandafter\def\csname R@ftgrid:union_f0.1_e200:testmax\endcsname{87.4}
\expandafter\def\csname R@ftgrid:union_f0.1_e200:testmin\endcsname{79.7}
\expandafter\def\csname R@ftgrid:union_f0.1_e200:valmax\endcsname{100.0}
\expandafter\def\csname R@ftgrid:union_f0.1_e200:valmin\endcsname{89.6}
\expandafter\def\csname R@ftgrid:union_f0.1_e200:valrange\endcsname{10.4}
\expandafter\def\csname R@ftoracle_byol_all_e200:time\endcsname{3}
\expandafter\def\csname R@ftoracle_simclr_all_e200:time\endcsname{4}
\expandafter\def\csname R@ftoracle_stl_simclr_all_e200:time\endcsname{3}
\expandafter\def\csname R@ftoracle_stl_supcon_lab_e200:time\endcsname{3}
\expandafter\def\csname R@ftoracle_stl_union_e200:time\endcsname{3}
\expandafter\def\csname R@ftoracle_supcon_lab_f0.1_e200:time\endcsname{3}
\expandafter\def\csname R@ftoracle_twostage_simclr200_supcon5:time\endcsname{3}
\expandafter\def\csname R@ftoracle_union_f0.1_e200:time\endcsname{2}
\expandafter\def\csname R@ftorw_hold_supcon_f0.1_e100:time\endcsname{7}
\expandafter\def\csname R@ftorw_hold_union_f0.1_e100:time\endcsname{7}
\expandafter\def\csname R@ftorw_simclr_all_e100:time\endcsname{32}
\expandafter\def\csname R@ftorw_supcon_lab_f0.1_e100:time\endcsname{13}
\expandafter\def\csname R@ftorw_union_f0.1_e100:time\endcsname{21}
\expandafter\def\csname R@ftorx_simclr_all_e100:time\endcsname{9}
\expandafter\def\csname R@ftorx_supcon_lab_f0.1_e100:time\endcsname{8}
\expandafter\def\csname R@ftorx_supcon_lab_f0.1_e200:time\endcsname{32}
\expandafter\def\csname R@ftorx_union_f0.1_e100:time\endcsname{16}
\expandafter\def\csname R@ftorx_union_f0.1_e200:time\endcsname{31}
\expandafter\def\csname R@ftsearch_byol_all_e200:time\endcsname{2}
\expandafter\def\csname R@ftsearch_hold_supcon_f0.1_e100:time\endcsname{8}
\expandafter\def\csname R@ftsearch_hold_supcon_f0.1_e200:time\endcsname{41}
\expandafter\def\csname R@ftsearch_hold_union_f0.1_e100:time\endcsname{8}
\expandafter\def\csname R@ftsearch_hold_union_f0.1_e200:time\endcsname{41}
\expandafter\def\csname R@ftsearch_simclr_all_e200:time\endcsname{2}
\expandafter\def\csname R@ftsearch_supcon_lab_f0.1_e200:time\endcsname{2}
\expandafter\def\csname R@ftsearch_union_f0.1_e200:time\endcsname{3}
\expandafter\def\csname R@ftsearchx_simclr_all_e100:time\endcsname{19}
\expandafter\def\csname R@ftsx_simclr_all_e100:time\endcsname{4}
\expandafter\def\csname R@fttransfer_supcon_lab_f0.1_e200:time\endcsname{2}
\expandafter\def\csname R@fttransfer_twostage_simclr200_supcon5:time\endcsname{2}
\expandafter\def\csname R@fttransfer_union_f0.1_e200:time\endcsname{2}
\expandafter\def\csname R@fttw_supcon_lab_f0.1_e100:time\endcsname{16}
\expandafter\def\csname R@fttw_union_f0.1_e100:time\endcsname{16}
\expandafter\def\csname R@fttx_supcon_lab_f0.1_e100:time\endcsname{2}
\expandafter\def\csname R@fttx_union_f0.1_e100:time\endcsname{2}
\expandafter\def\csname R@ftx:fto:hold_supcon_f0.1_e100:bestnew\endcsname{87.5}
\expandafter\def\csname R@ftx:fto:hold_supcon_f0.1_e100:bestold\endcsname{87.3}
\expandafter\def\csname R@ftx:fto:hold_supcon_f0.1_e100:edge\endcsname{yes}
\expandafter\def\csname R@ftx:fto:hold_supcon_f0.1_e100:gain\endcsname{+0.2}
\expandafter\def\csname R@ftx:fto:hold_supcon_f0.1_e100:max\endcsname{87.5}
\expandafter\def\csname R@ftx:fto:hold_supcon_f0.1_e100:n\endcsname{120}
\expandafter\def\csname R@ftx:fto:hold_supcon_f0.1_e100:recipe\endcsname{LP head, lr 0.1, 240 passes, mixup}
\expandafter\def\csname R@ftx:fto:hold_union_f0.1_e100:bestnew\endcsname{87.0}
\expandafter\def\csname R@ftx:fto:hold_union_f0.1_e100:bestold\endcsname{86.0}
\expandafter\def\csname R@ftx:fto:hold_union_f0.1_e100:edge\endcsname{yes}
\expandafter\def\csname R@ftx:fto:hold_union_f0.1_e100:gain\endcsname{+1.0}
\expandafter\def\csname R@ftx:fto:hold_union_f0.1_e100:max\endcsname{87.0}
\expandafter\def\csname R@ftx:fto:hold_union_f0.1_e100:n\endcsname{120}
\expandafter\def\csname R@ftx:fto:hold_union_f0.1_e100:recipe\endcsname{random head, lr 0.1, 240 passes, mixup}
\expandafter\def\csname R@ftx:fto:simclr_all_e100:bestnew\endcsname{88.0}
\expandafter\def\csname R@ftx:fto:simclr_all_e100:bestold\endcsname{87.7}
\expandafter\def\csname R@ftx:fto:simclr_all_e100:edge\endcsname{yes}
\expandafter\def\csname R@ftx:fto:simclr_all_e100:gain\endcsname{+0.3}
\expandafter\def\csname R@ftx:fto:simclr_all_e100:max\endcsname{88.0}
\expandafter\def\csname R@ftx:fto:simclr_all_e100:n\endcsname{120}
\expandafter\def\csname R@ftx:fto:simclr_all_e100:recipe\endcsname{LP head, lr 0.03, 240 passes, mixup}
\expandafter\def\csname R@ftx:fto:supcon_lab_f0.1_e100:bestnew\endcsname{86.9}
\expandafter\def\csname R@ftx:fto:supcon_lab_f0.1_e100:bestold\endcsname{87.1}
\expandafter\def\csname R@ftx:fto:supcon_lab_f0.1_e100:edge\endcsname{no}
\expandafter\def\csname R@ftx:fto:supcon_lab_f0.1_e100:gain\endcsname{\ensuremath{-}0.2}
\expandafter\def\csname R@ftx:fto:supcon_lab_f0.1_e100:max\endcsname{87.1}
\expandafter\def\csname R@ftx:fto:supcon_lab_f0.1_e100:n\endcsname{120}
\expandafter\def\csname R@ftx:fto:supcon_lab_f0.1_e100:recipe\endcsname{random head, lr 0.1, 120 passes, mixup}
\expandafter\def\csname R@ftx:fto:supcon_lab_f0.1_e200:bestnew\endcsname{87.3}
\expandafter\def\csname R@ftx:fto:supcon_lab_f0.1_e200:bestold\endcsname{87.3}
\expandafter\def\csname R@ftx:fto:supcon_lab_f0.1_e200:edge\endcsname{yes}
\expandafter\def\csname R@ftx:fto:supcon_lab_f0.1_e200:gain\endcsname{+0.0}
\expandafter\def\csname R@ftx:fto:supcon_lab_f0.1_e200:max\endcsname{87.3}
\expandafter\def\csname R@ftx:fto:supcon_lab_f0.1_e200:n\endcsname{120}
\expandafter\def\csname R@ftx:fto:supcon_lab_f0.1_e200:recipe\endcsname{LP head, lr 0.1, 240 passes, mixup}
\expandafter\def\csname R@ftx:fto:union_f0.1_e100:bestnew\endcsname{86.9}
\expandafter\def\csname R@ftx:fto:union_f0.1_e100:bestold\endcsname{86.6}
\expandafter\def\csname R@ftx:fto:union_f0.1_e100:edge\endcsname{yes}
\expandafter\def\csname R@ftx:fto:union_f0.1_e100:gain\endcsname{+0.2}
\expandafter\def\csname R@ftx:fto:union_f0.1_e100:max\endcsname{86.9}
\expandafter\def\csname R@ftx:fto:union_f0.1_e100:n\endcsname{120}
\expandafter\def\csname R@ftx:fto:union_f0.1_e100:recipe\endcsname{LP head, lr 0.03, 240 passes, mixup}
\expandafter\def\csname R@ftx:fto:union_f0.1_e200:bestnew\endcsname{87.4}
\expandafter\def\csname R@ftx:fto:union_f0.1_e200:bestold\endcsname{87.0}
\expandafter\def\csname R@ftx:fto:union_f0.1_e200:edge\endcsname{yes}
\expandafter\def\csname R@ftx:fto:union_f0.1_e200:gain\endcsname{+0.3}
\expandafter\def\csname R@ftx:fto:union_f0.1_e200:max\endcsname{87.4}
\expandafter\def\csname R@ftx:fto:union_f0.1_e200:n\endcsname{120}
\expandafter\def\csname R@ftx:fto:union_f0.1_e200:recipe\endcsname{random head, lr 0.1, 240 passes, mixup}
\expandafter\def\csname R@ftx:ftt:hold_supcon_f0.1_e100:bestnew\endcsname{84.7}
\expandafter\def\csname R@ftx:ftt:hold_supcon_f0.1_e100:bestold\endcsname{84.2}
\expandafter\def\csname R@ftx:ftt:hold_supcon_f0.1_e100:edge\endcsname{yes}
\expandafter\def\csname R@ftx:ftt:hold_supcon_f0.1_e100:gain\endcsname{+0.5}
\expandafter\def\csname R@ftx:ftt:hold_supcon_f0.1_e100:max\endcsname{84.7}
\expandafter\def\csname R@ftx:ftt:hold_supcon_f0.1_e100:n\endcsname{120}
\expandafter\def\csname R@ftx:ftt:hold_supcon_f0.1_e100:recipe\endcsname{random head, lr 0.1, 240 passes, mixup}
\expandafter\def\csname R@ftx:ftt:hold_union_f0.1_e100:bestnew\endcsname{85.2}
\expandafter\def\csname R@ftx:ftt:hold_union_f0.1_e100:bestold\endcsname{84.7}
\expandafter\def\csname R@ftx:ftt:hold_union_f0.1_e100:edge\endcsname{yes}
\expandafter\def\csname R@ftx:ftt:hold_union_f0.1_e100:gain\endcsname{+0.5}
\expandafter\def\csname R@ftx:ftt:hold_union_f0.1_e100:max\endcsname{85.2}
\expandafter\def\csname R@ftx:ftt:hold_union_f0.1_e100:n\endcsname{120}
\expandafter\def\csname R@ftx:ftt:hold_union_f0.1_e100:recipe\endcsname{LP head, lr 0.03, 240 passes, mixup}
\expandafter\def\csname R@ftx:ftt:simclr_all_e100:bestnew\endcsname{86.2}
\expandafter\def\csname R@ftx:ftt:simclr_all_e100:bestold\endcsname{86.4}
\expandafter\def\csname R@ftx:ftt:simclr_all_e100:edge\endcsname{no}
\expandafter\def\csname R@ftx:ftt:simclr_all_e100:gain\endcsname{\ensuremath{-}0.2}
\expandafter\def\csname R@ftx:ftt:simclr_all_e100:max\endcsname{86.4}
\expandafter\def\csname R@ftx:ftt:simclr_all_e100:n\endcsname{120}
\expandafter\def\csname R@ftx:ftt:simclr_all_e100:recipe\endcsname{LP head, lr 0.03, 120 passes, mixup}
\expandafter\def\csname R@ftx:ftt:simclr_all_e200:edge\endcsname{no}
\expandafter\def\csname R@ftx:ftt:simclr_all_e200:max\endcsname{89.6}
\expandafter\def\csname R@ftx:ftt:simclr_all_e200:n\endcsname{72}
\expandafter\def\csname R@ftx:ftt:simclr_all_e200:recipe\endcsname{LP head, lr 0.01, 30 passes, label smoothing}
\expandafter\def\csname R@ftx:ftt:supcon_lab_f0.1_e200:edge\endcsname{no}
\expandafter\def\csname R@ftx:ftt:supcon_lab_f0.1_e200:max\endcsname{100.0}
\expandafter\def\csname R@ftx:ftt:supcon_lab_f0.1_e200:n\endcsname{72}
\expandafter\def\csname R@ftx:ftt:supcon_lab_f0.1_e200:recipe\endcsname{LP head, lr 0.003, 30 passes, none}
\expandafter\def\csname R@ftx:ftt:union_f0.1_e200:edge\endcsname{no}
\expandafter\def\csname R@ftx:ftt:union_f0.1_e200:max\endcsname{100.0}
\expandafter\def\csname R@ftx:ftt:union_f0.1_e200:n\endcsname{72}
\expandafter\def\csname R@ftx:ftt:union_f0.1_e200:recipe\endcsname{LP head, lr 0.003, 120 passes, label smoothing}
\expandafter\def\csname R@geomcurve:simclr\endcsname{simclr_all_e1000}
\expandafter\def\csname R@geomcurve:simclr:max\endcsname{1.0}
\expandafter\def\csname R@geomcurve:simclr:min\endcsname{1.0}
\expandafter\def\csname R@geomcurve:simclr:n\endcsname{3}
\expandafter\def\csname R@geomcurve:supcon\endcsname{supcon_lab_f0.1_e1000}
\expandafter\def\csname R@geomcurve:supcon:max\endcsname{2.5}
\expandafter\def\csname R@geomcurve:supcon:min\endcsname{2.1}
\expandafter\def\csname R@geomcurve:supcon:n\endcsname{3}
\expandafter\def\csname R@geomcurve:union\endcsname{union_f0.1_e1000}
\expandafter\def\csname R@geomcurve:union:max\endcsname{3.4}
\expandafter\def\csname R@geomcurve:union:min\endcsname{1.8}
\expandafter\def\csname R@geomcurve:union:n\endcsname{3}
\expandafter\def\csname R@geomend:simclr:e10\endcsname{1.0}
\expandafter\def\csname R@geomend:simclr:e100\endcsname{1.0}
\expandafter\def\csname R@geomend:simclr:e1000\endcsname{1.0}
\expandafter\def\csname R@geomend:simclr:e200\endcsname{1.0}
\expandafter\def\csname R@geomend:simclr:e25\endcsname{1.0}
\expandafter\def\csname R@geomend:simclr:e400\endcsname{1.0}
\expandafter\def\csname R@geomend:simclr:e50\endcsname{1.0}
\expandafter\def\csname R@geomend:simclr:max\endcsname{1.0}
\expandafter\def\csname R@geomend:simclr:max_after\endcsname{1.0}
\expandafter\def\csname R@geomend:simclr:min_after\endcsname{1.0}
\expandafter\def\csname R@geomend:supcon:e10\endcsname{1.6}
\expandafter\def\csname R@geomend:supcon:e100\endcsname{3.1}
\expandafter\def\csname R@geomend:supcon:e1000\endcsname{2.4}
\expandafter\def\csname R@geomend:supcon:e200\endcsname{2.9}
\expandafter\def\csname R@geomend:supcon:e25\endcsname{2.5}
\expandafter\def\csname R@geomend:supcon:e400\endcsname{2.7}
\expandafter\def\csname R@geomend:supcon:e50\endcsname{2.9}
\expandafter\def\csname R@geomend:supcon:max\endcsname{3.1}
\expandafter\def\csname R@geomend:supcon:max_after\endcsname{2.9}
\expandafter\def\csname R@geomend:supcon:min_after\endcsname{2.4}
\expandafter\def\csname R@geomend:union:e10\endcsname{1.2}
\expandafter\def\csname R@geomend:union:e100\endcsname{2.9}
\expandafter\def\csname R@geomend:union:e1000\endcsname{3.3}
\expandafter\def\csname R@geomend:union:e200\endcsname{3.2}
\expandafter\def\csname R@geomend:union:e25\endcsname{1.5}
\expandafter\def\csname R@geomend:union:e400\endcsname{3.5}
\expandafter\def\csname R@geomend:union:e50\endcsname{2.1}
\expandafter\def\csname R@geomend:union:max\endcsname{3.5}
\expandafter\def\csname R@geomend:union:max_after\endcsname{3.5}
\expandafter\def\csname R@geomend:union:min_after\endcsname{3.2}
\expandafter\def\csname R@gpuhours\endcsname{475}
\expandafter\def\csname R@grid:simclr:ftf:e100:f0.01:acc\endcsname{76.6}
\expandafter\def\csname R@grid:simclr:ftf:e100:f0.05:acc\endcsname{82.4}
\expandafter\def\csname R@grid:simclr:ftf:e100:f0.1:acc\endcsname{85.7}
\expandafter\def\csname R@grid:simclr:ftf:e100:f0.2:acc\endcsname{88.7}
\expandafter\def\csname R@grid:simclr:ftf:e100:f0.5:acc\endcsname{91.9}
\expandafter\def\csname R@grid:simclr:ftf:e25:f0.01:acc\endcsname{64.8}
\expandafter\def\csname R@grid:simclr:ftf:e25:f0.05:acc\endcsname{74.8}
\expandafter\def\csname R@grid:simclr:ftf:e25:f0.1:acc\endcsname{79.6}
\expandafter\def\csname R@grid:simclr:ftf:e25:f0.2:acc\endcsname{84.0}
\expandafter\def\csname R@grid:simclr:ftf:e25:f0.5:acc\endcsname{89.2}
\expandafter\def\csname R@grid:simclr:ftf:e400:f0.01:acc\endcsname{75.6}
\expandafter\def\csname R@grid:simclr:ftf:e400:f0.05:acc\endcsname{88.5}
\expandafter\def\csname R@grid:simclr:ftf:e400:f0.1:acc\endcsname{90.3}
\expandafter\def\csname R@grid:simclr:ftf:e400:f0.2:acc\endcsname{91.8}
\expandafter\def\csname R@grid:simclr:ftf:e400:f0.5:acc\endcsname{93.8}
\expandafter\def\csname R@grid:simclr:lpall:e100:f0.01:acc\endcsname{83.7}
\expandafter\def\csname R@grid:simclr:lpall:e100:f0.05:acc\endcsname{83.7}
\expandafter\def\csname R@grid:simclr:lpall:e100:f0.1:acc\endcsname{83.7}
\expandafter\def\csname R@grid:simclr:lpall:e100:f0.2:acc\endcsname{83.7}
\expandafter\def\csname R@grid:simclr:lpall:e100:f0.5:acc\endcsname{83.7}
\expandafter\def\csname R@grid:simclr:lpall:e100:f1:acc\endcsname{83.7}
\expandafter\def\csname R@grid:simclr:lpall:e25:f0.01:acc\endcsname{75.0}
\expandafter\def\csname R@grid:simclr:lpall:e25:f0.05:acc\endcsname{75.0}
\expandafter\def\csname R@grid:simclr:lpall:e25:f0.1:acc\endcsname{75.0}
\expandafter\def\csname R@grid:simclr:lpall:e25:f0.2:acc\endcsname{75.0}
\expandafter\def\csname R@grid:simclr:lpall:e25:f0.5:acc\endcsname{75.0}
\expandafter\def\csname R@grid:simclr:lpall:e25:f1:acc\endcsname{75.0}
\expandafter\def\csname R@grid:simclr:lpall:e400:f0.01:acc\endcsname{89.9}
\expandafter\def\csname R@grid:simclr:lpall:e400:f0.05:acc\endcsname{89.9}
\expandafter\def\csname R@grid:simclr:lpall:e400:f0.1:acc\endcsname{89.9}
\expandafter\def\csname R@grid:simclr:lpall:e400:f0.2:acc\endcsname{89.9}
\expandafter\def\csname R@grid:simclr:lpall:e400:f0.5:acc\endcsname{89.9}
\expandafter\def\csname R@grid:simclr:lpall:e400:f1:acc\endcsname{89.9}
\expandafter\def\csname R@grid:simclr:lpf:e100:f0.01:acc\endcsname{76.2}
\expandafter\def\csname R@grid:simclr:lpf:e100:f0.05:acc\endcsname{79.9}
\expandafter\def\csname R@grid:simclr:lpf:e100:f0.1:acc\endcsname{81.3}
\expandafter\def\csname R@grid:simclr:lpf:e100:f0.2:acc\endcsname{82.1}
\expandafter\def\csname R@grid:simclr:lpf:e100:f0.5:acc\endcsname{83.2}
\expandafter\def\csname R@grid:simclr:lpf:e100:f1:acc\endcsname{83.7}
\expandafter\def\csname R@grid:simclr:lpf:e25:f0.01:acc\endcsname{64.6}
\expandafter\def\csname R@grid:simclr:lpf:e25:f0.05:acc\endcsname{68.9}
\expandafter\def\csname R@grid:simclr:lpf:e25:f0.1:acc\endcsname{71.4}
\expandafter\def\csname R@grid:simclr:lpf:e25:f0.2:acc\endcsname{72.5}
\expandafter\def\csname R@grid:simclr:lpf:e25:f0.5:acc\endcsname{74.3}
\expandafter\def\csname R@grid:simclr:lpf:e25:f1:acc\endcsname{75.0}
\expandafter\def\csname R@grid:simclr:lpf:e400:f0.01:acc\endcsname{84.6}
\expandafter\def\csname R@grid:simclr:lpf:e400:f0.05:acc\endcsname{87.3}
\expandafter\def\csname R@grid:simclr:lpf:e400:f0.1:acc\endcsname{88.4}
\expandafter\def\csname R@grid:simclr:lpf:e400:f0.2:acc\endcsname{89.1}
\expandafter\def\csname R@grid:simclr:lpf:e400:f0.5:acc\endcsname{89.7}
\expandafter\def\csname R@grid:simclr:lpf:e400:f1:acc\endcsname{89.9}
\expandafter\def\csname R@grid:supcon:ftf:e100:be\endcsname{between 20\% and 50\%}
\expandafter\def\csname R@grid:supcon:ftf:e100:f0.01\endcsname{\ensuremath{-}22.1}
\expandafter\def\csname R@grid:supcon:ftf:e100:f0.01:abs\endcsname{22.1}
\expandafter\def\csname R@grid:supcon:ftf:e100:f0.01:acc\endcsname{54.5}
\expandafter\def\csname R@grid:supcon:ftf:e100:f0.05\endcsname{\ensuremath{-}5.7}
\expandafter\def\csname R@grid:supcon:ftf:e100:f0.05:abs\endcsname{5.7}
\expandafter\def\csname R@grid:supcon:ftf:e100:f0.05:acc\endcsname{76.7}
\expandafter\def\csname R@grid:supcon:ftf:e100:f0.1\endcsname{\ensuremath{-}3.3}
\expandafter\def\csname R@grid:supcon:ftf:e100:f0.1:abs\endcsname{3.3}
\expandafter\def\csname R@grid:supcon:ftf:e100:f0.1:acc\endcsname{82.4}
\expandafter\def\csname R@grid:supcon:ftf:e100:f0.2\endcsname{\ensuremath{-}0.8}
\expandafter\def\csname R@grid:supcon:ftf:e100:f0.2:abs\endcsname{0.8}
\expandafter\def\csname R@grid:supcon:ftf:e100:f0.2:acc\endcsname{87.9}
\expandafter\def\csname R@grid:supcon:ftf:e100:f0.5\endcsname{+0.8}
\expandafter\def\csname R@grid:supcon:ftf:e100:f0.5:abs\endcsname{0.8}
\expandafter\def\csname R@grid:supcon:ftf:e100:f0.5:acc\endcsname{92.7}
\expandafter\def\csname R@grid:supcon:ftf:e100:max\endcsname{0.8}
\expandafter\def\csname R@grid:supcon:ftf:e25:be\endcsname{between 1\% and 5\%}
\expandafter\def\csname R@grid:supcon:ftf:e25:f0.01\endcsname{\ensuremath{-}9.0}
\expandafter\def\csname R@grid:supcon:ftf:e25:f0.01:abs\endcsname{9.0}
\expandafter\def\csname R@grid:supcon:ftf:e25:f0.01:acc\endcsname{55.8}
\expandafter\def\csname R@grid:supcon:ftf:e25:f0.05\endcsname{+1.4}
\expandafter\def\csname R@grid:supcon:ftf:e25:f0.05:abs\endcsname{1.4}
\expandafter\def\csname R@grid:supcon:ftf:e25:f0.05:acc\endcsname{76.2}
\expandafter\def\csname R@grid:supcon:ftf:e25:f0.1\endcsname{+3.2}
\expandafter\def\csname R@grid:supcon:ftf:e25:f0.1:abs\endcsname{3.2}
\expandafter\def\csname R@grid:supcon:ftf:e25:f0.1:acc\endcsname{82.8}
\expandafter\def\csname R@grid:supcon:ftf:e25:f0.2\endcsname{+2.8}
\expandafter\def\csname R@grid:supcon:ftf:e25:f0.2:abs\endcsname{2.8}
\expandafter\def\csname R@grid:supcon:ftf:e25:f0.2:acc\endcsname{86.8}
\expandafter\def\csname R@grid:supcon:ftf:e25:f0.5\endcsname{+1.7}
\expandafter\def\csname R@grid:supcon:ftf:e25:f0.5:abs\endcsname{1.7}
\expandafter\def\csname R@grid:supcon:ftf:e25:f0.5:acc\endcsname{90.9}
\expandafter\def\csname R@grid:supcon:ftf:e25:max\endcsname{3.2}
\expandafter\def\csname R@grid:supcon:ftf:e400:be\endcsname{above 50\%}
\expandafter\def\csname R@grid:supcon:ftf:e400:f0.01\endcsname{\ensuremath{-}21.4}
\expandafter\def\csname R@grid:supcon:ftf:e400:f0.01:abs\endcsname{21.4}
\expandafter\def\csname R@grid:supcon:ftf:e400:f0.01:acc\endcsname{54.2}
\expandafter\def\csname R@grid:supcon:ftf:e400:f0.05\endcsname{\ensuremath{-}13.0}
\expandafter\def\csname R@grid:supcon:ftf:e400:f0.05:abs\endcsname{13.0}
\expandafter\def\csname R@grid:supcon:ftf:e400:f0.05:acc\endcsname{75.5}
\expandafter\def\csname R@grid:supcon:ftf:e400:f0.1\endcsname{\ensuremath{-}7.9}
\expandafter\def\csname R@grid:supcon:ftf:e400:f0.1:abs\endcsname{7.9}
\expandafter\def\csname R@grid:supcon:ftf:e400:f0.1:acc\endcsname{82.4}
\expandafter\def\csname R@grid:supcon:ftf:e400:f0.2\endcsname{\ensuremath{-}3.8}
\expandafter\def\csname R@grid:supcon:ftf:e400:f0.2:abs\endcsname{3.8}
\expandafter\def\csname R@grid:supcon:ftf:e400:f0.2:acc\endcsname{87.9}
\expandafter\def\csname R@grid:supcon:ftf:e400:f0.5\endcsname{\ensuremath{-}0.7}
\expandafter\def\csname R@grid:supcon:ftf:e400:f0.5:abs\endcsname{0.7}
\expandafter\def\csname R@grid:supcon:ftf:e400:f0.5:acc\endcsname{93.1}
\expandafter\def\csname R@grid:supcon:ftf:e400:max\endcsname{\ensuremath{-}0.7}
\expandafter\def\csname R@grid:supcon:lpall:e100:be\endcsname{between 5\% and 10\%}
\expandafter\def\csname R@grid:supcon:lpall:e100:f0.01\endcsname{\ensuremath{-}14.4}
\expandafter\def\csname R@grid:supcon:lpall:e100:f0.01:abs\endcsname{14.4}
\expandafter\def\csname R@grid:supcon:lpall:e100:f0.01:acc\endcsname{69.3}
\expandafter\def\csname R@grid:supcon:lpall:e100:f0.05\endcsname{\ensuremath{-}3.7}
\expandafter\def\csname R@grid:supcon:lpall:e100:f0.05:abs\endcsname{3.7}
\expandafter\def\csname R@grid:supcon:lpall:e100:f0.05:acc\endcsname{80.0}
\expandafter\def\csname R@grid:supcon:lpall:e100:f0.1\endcsname{+0.4}
\expandafter\def\csname R@grid:supcon:lpall:e100:f0.1:abs\endcsname{0.4}
\expandafter\def\csname R@grid:supcon:lpall:e100:f0.1:acc\endcsname{84.1}
\expandafter\def\csname R@grid:supcon:lpall:e100:f0.2\endcsname{+3.9}
\expandafter\def\csname R@grid:supcon:lpall:e100:f0.2:abs\endcsname{3.9}
\expandafter\def\csname R@grid:supcon:lpall:e100:f0.2:acc\endcsname{87.6}
\expandafter\def\csname R@grid:supcon:lpall:e100:f0.5\endcsname{+7.7}
\expandafter\def\csname R@grid:supcon:lpall:e100:f0.5:abs\endcsname{7.7}
\expandafter\def\csname R@grid:supcon:lpall:e100:f0.5:acc\endcsname{91.4}
\expandafter\def\csname R@grid:supcon:lpall:e100:f1\endcsname{+9.8}
\expandafter\def\csname R@grid:supcon:lpall:e100:f1:abs\endcsname{9.8}
\expandafter\def\csname R@grid:supcon:lpall:e100:f1:acc\endcsname{93.5}
\expandafter\def\csname R@grid:supcon:lpall:e100:max\endcsname{7.7}
\expandafter\def\csname R@grid:supcon:lpall:e25:be\endcsname{between 1\% and 5\%}
\expandafter\def\csname R@grid:supcon:lpall:e25:f0.01\endcsname{\ensuremath{-}5.5}
\expandafter\def\csname R@grid:supcon:lpall:e25:f0.01:abs\endcsname{5.5}
\expandafter\def\csname R@grid:supcon:lpall:e25:f0.01:acc\endcsname{69.5}
\expandafter\def\csname R@grid:supcon:lpall:e25:f0.05\endcsname{+5.0}
\expandafter\def\csname R@grid:supcon:lpall:e25:f0.05:abs\endcsname{5.0}
\expandafter\def\csname R@grid:supcon:lpall:e25:f0.05:acc\endcsname{80.0}
\expandafter\def\csname R@grid:supcon:lpall:e25:f0.1\endcsname{+8.3}
\expandafter\def\csname R@grid:supcon:lpall:e25:f0.1:abs\endcsname{8.3}
\expandafter\def\csname R@grid:supcon:lpall:e25:f0.1:acc\endcsname{83.3}
\expandafter\def\csname R@grid:supcon:lpall:e25:f0.2\endcsname{+11.5}
\expandafter\def\csname R@grid:supcon:lpall:e25:f0.2:abs\endcsname{11.5}
\expandafter\def\csname R@grid:supcon:lpall:e25:f0.2:acc\endcsname{86.5}
\expandafter\def\csname R@grid:supcon:lpall:e25:f0.5\endcsname{+14.4}
\expandafter\def\csname R@grid:supcon:lpall:e25:f0.5:abs\endcsname{14.4}
\expandafter\def\csname R@grid:supcon:lpall:e25:f0.5:acc\endcsname{89.4}
\expandafter\def\csname R@grid:supcon:lpall:e25:f1\endcsname{+14.9}
\expandafter\def\csname R@grid:supcon:lpall:e25:f1:abs\endcsname{14.9}
\expandafter\def\csname R@grid:supcon:lpall:e25:f1:acc\endcsname{89.9}
\expandafter\def\csname R@grid:supcon:lpall:e25:max\endcsname{14.4}
\expandafter\def\csname R@grid:supcon:lpall:e400:be\endcsname{between 20\% and 50\%}
\expandafter\def\csname R@grid:supcon:lpall:e400:f0.01\endcsname{\ensuremath{-}19.7}
\expandafter\def\csname R@grid:supcon:lpall:e400:f0.01:abs\endcsname{19.7}
\expandafter\def\csname R@grid:supcon:lpall:e400:f0.01:acc\endcsname{70.2}
\expandafter\def\csname R@grid:supcon:lpall:e400:f0.05\endcsname{\ensuremath{-}9.8}
\expandafter\def\csname R@grid:supcon:lpall:e400:f0.05:abs\endcsname{9.8}
\expandafter\def\csname R@grid:supcon:lpall:e400:f0.05:acc\endcsname{80.1}
\expandafter\def\csname R@grid:supcon:lpall:e400:f0.1\endcsname{\ensuremath{-}5.9}
\expandafter\def\csname R@grid:supcon:lpall:e400:f0.1:abs\endcsname{5.9}
\expandafter\def\csname R@grid:supcon:lpall:e400:f0.1:acc\endcsname{84.0}
\expandafter\def\csname R@grid:supcon:lpall:e400:f0.2\endcsname{\ensuremath{-}1.9}
\expandafter\def\csname R@grid:supcon:lpall:e400:f0.2:abs\endcsname{1.9}
\expandafter\def\csname R@grid:supcon:lpall:e400:f0.2:acc\endcsname{88.0}
\expandafter\def\csname R@grid:supcon:lpall:e400:f0.5\endcsname{+2.3}
\expandafter\def\csname R@grid:supcon:lpall:e400:f0.5:abs\endcsname{2.3}
\expandafter\def\csname R@grid:supcon:lpall:e400:f0.5:acc\endcsname{92.2}
\expandafter\def\csname R@grid:supcon:lpall:e400:f1\endcsname{+4.6}
\expandafter\def\csname R@grid:supcon:lpall:e400:f1:abs\endcsname{4.6}
\expandafter\def\csname R@grid:supcon:lpall:e400:f1:acc\endcsname{94.5}
\expandafter\def\csname R@grid:supcon:lpall:e400:max\endcsname{2.3}
\expandafter\def\csname R@grid:supcon:lpf:e100:be\endcsname{between 5\% and 10\%}
\expandafter\def\csname R@grid:supcon:lpf:e100:f0.01\endcsname{\ensuremath{-}20.1}
\expandafter\def\csname R@grid:supcon:lpf:e100:f0.01:abs\endcsname{20.1}
\expandafter\def\csname R@grid:supcon:lpf:e100:f0.01:acc\endcsname{56.2}
\expandafter\def\csname R@grid:supcon:lpf:e100:f0.05\endcsname{\ensuremath{-}4.3}
\expandafter\def\csname R@grid:supcon:lpf:e100:f0.05:abs\endcsname{4.3}
\expandafter\def\csname R@grid:supcon:lpf:e100:f0.05:acc\endcsname{75.7}
\expandafter\def\csname R@grid:supcon:lpf:e100:f0.1\endcsname{+0.2}
\expandafter\def\csname R@grid:supcon:lpf:e100:f0.1:abs\endcsname{0.2}
\expandafter\def\csname R@grid:supcon:lpf:e100:f0.1:acc\endcsname{81.5}
\expandafter\def\csname R@grid:supcon:lpf:e100:f0.2\endcsname{+4.4}
\expandafter\def\csname R@grid:supcon:lpf:e100:f0.2:abs\endcsname{4.4}
\expandafter\def\csname R@grid:supcon:lpf:e100:f0.2:acc\endcsname{86.5}
\expandafter\def\csname R@grid:supcon:lpf:e100:f0.5\endcsname{+8.0}
\expandafter\def\csname R@grid:supcon:lpf:e100:f0.5:abs\endcsname{8.0}
\expandafter\def\csname R@grid:supcon:lpf:e100:f0.5:acc\endcsname{91.2}
\expandafter\def\csname R@grid:supcon:lpf:e100:f1\endcsname{+9.8}
\expandafter\def\csname R@grid:supcon:lpf:e100:f1:abs\endcsname{9.8}
\expandafter\def\csname R@grid:supcon:lpf:e100:f1:acc\endcsname{93.5}
\expandafter\def\csname R@grid:supcon:lpf:e100:max\endcsname{8.0}
\expandafter\def\csname R@grid:supcon:lpf:e25:be\endcsname{between 1\% and 5\%}
\expandafter\def\csname R@grid:supcon:lpf:e25:f0.01\endcsname{\ensuremath{-}8.7}
\expandafter\def\csname R@grid:supcon:lpf:e25:f0.01:abs\endcsname{8.7}
\expandafter\def\csname R@grid:supcon:lpf:e25:f0.01:acc\endcsname{55.9}
\expandafter\def\csname R@grid:supcon:lpf:e25:f0.05\endcsname{+6.4}
\expandafter\def\csname R@grid:supcon:lpf:e25:f0.05:abs\endcsname{6.4}
\expandafter\def\csname R@grid:supcon:lpf:e25:f0.05:acc\endcsname{75.3}
\expandafter\def\csname R@grid:supcon:lpf:e25:f0.1\endcsname{+9.6}
\expandafter\def\csname R@grid:supcon:lpf:e25:f0.1:abs\endcsname{9.6}
\expandafter\def\csname R@grid:supcon:lpf:e25:f0.1:acc\endcsname{81.0}
\expandafter\def\csname R@grid:supcon:lpf:e25:f0.2\endcsname{+13.3}
\expandafter\def\csname R@grid:supcon:lpf:e25:f0.2:abs\endcsname{13.3}
\expandafter\def\csname R@grid:supcon:lpf:e25:f0.2:acc\endcsname{85.8}
\expandafter\def\csname R@grid:supcon:lpf:e25:f0.5\endcsname{+14.6}
\expandafter\def\csname R@grid:supcon:lpf:e25:f0.5:abs\endcsname{14.6}
\expandafter\def\csname R@grid:supcon:lpf:e25:f0.5:acc\endcsname{88.9}
\expandafter\def\csname R@grid:supcon:lpf:e25:f1\endcsname{+14.9}
\expandafter\def\csname R@grid:supcon:lpf:e25:f1:abs\endcsname{14.9}
\expandafter\def\csname R@grid:supcon:lpf:e25:f1:acc\endcsname{89.9}
\expandafter\def\csname R@grid:supcon:lpf:e25:max\endcsname{14.6}
\expandafter\def\csname R@grid:supcon:lpf:e400:be\endcsname{between 20\% and 50\%}
\expandafter\def\csname R@grid:supcon:lpf:e400:f0.01\endcsname{\ensuremath{-}28.2}
\expandafter\def\csname R@grid:supcon:lpf:e400:f0.01:abs\endcsname{28.2}
\expandafter\def\csname R@grid:supcon:lpf:e400:f0.01:acc\endcsname{56.4}
\expandafter\def\csname R@grid:supcon:lpf:e400:f0.05\endcsname{\ensuremath{-}12.1}
\expandafter\def\csname R@grid:supcon:lpf:e400:f0.05:abs\endcsname{12.1}
\expandafter\def\csname R@grid:supcon:lpf:e400:f0.05:acc\endcsname{75.2}
\expandafter\def\csname R@grid:supcon:lpf:e400:f0.1\endcsname{\ensuremath{-}6.9}
\expandafter\def\csname R@grid:supcon:lpf:e400:f0.1:abs\endcsname{6.9}
\expandafter\def\csname R@grid:supcon:lpf:e400:f0.1:acc\endcsname{81.5}
\expandafter\def\csname R@grid:supcon:lpf:e400:f0.2\endcsname{\ensuremath{-}2.3}
\expandafter\def\csname R@grid:supcon:lpf:e400:f0.2:abs\endcsname{2.3}
\expandafter\def\csname R@grid:supcon:lpf:e400:f0.2:acc\endcsname{86.8}
\expandafter\def\csname R@grid:supcon:lpf:e400:f0.5\endcsname{+2.3}
\expandafter\def\csname R@grid:supcon:lpf:e400:f0.5:abs\endcsname{2.3}
\expandafter\def\csname R@grid:supcon:lpf:e400:f0.5:acc\endcsname{91.9}
\expandafter\def\csname R@grid:supcon:lpf:e400:f1\endcsname{+4.6}
\expandafter\def\csname R@grid:supcon:lpf:e400:f1:abs\endcsname{4.6}
\expandafter\def\csname R@grid:supcon:lpf:e400:f1:acc\endcsname{94.5}
\expandafter\def\csname R@grid:supcon:lpf:e400:max\endcsname{2.3}
\expandafter\def\csname R@grid:union:ftf:e100:be\endcsname{between 20\% and 50\%}
\expandafter\def\csname R@grid:union:ftf:e100:f0.01\endcsname{\ensuremath{-}11.2}
\expandafter\def\csname R@grid:union:ftf:e100:f0.01:abs\endcsname{11.2}
\expandafter\def\csname R@grid:union:ftf:e100:f0.01:acc\endcsname{65.4}
\expandafter\def\csname R@grid:union:ftf:e100:f0.05\endcsname{\ensuremath{-}6.0}
\expandafter\def\csname R@grid:union:ftf:e100:f0.05:abs\endcsname{6.0}
\expandafter\def\csname R@grid:union:ftf:e100:f0.05:acc\endcsname{76.4}
\expandafter\def\csname R@grid:union:ftf:e100:f0.1\endcsname{\ensuremath{-}3.9}
\expandafter\def\csname R@grid:union:ftf:e100:f0.1:abs\endcsname{3.9}
\expandafter\def\csname R@grid:union:ftf:e100:f0.1:acc\endcsname{81.9}
\expandafter\def\csname R@grid:union:ftf:e100:f0.2\endcsname{\ensuremath{-}1.5}
\expandafter\def\csname R@grid:union:ftf:e100:f0.2:abs\endcsname{1.5}
\expandafter\def\csname R@grid:union:ftf:e100:f0.2:acc\endcsname{87.2}
\expandafter\def\csname R@grid:union:ftf:e100:f0.5\endcsname{+0.3}
\expandafter\def\csname R@grid:union:ftf:e100:f0.5:abs\endcsname{0.3}
\expandafter\def\csname R@grid:union:ftf:e100:f0.5:acc\endcsname{92.1}
\expandafter\def\csname R@grid:union:ftf:e100:max\endcsname{0.3}
\expandafter\def\csname R@grid:union:ftf:e25:be\endcsname{between 1\% and 5\%}
\expandafter\def\csname R@grid:union:ftf:e25:f0.01\endcsname{\ensuremath{-}5.5}
\expandafter\def\csname R@grid:union:ftf:e25:f0.01:abs\endcsname{5.5}
\expandafter\def\csname R@grid:union:ftf:e25:f0.01:acc\endcsname{59.3}
\expandafter\def\csname R@grid:union:ftf:e25:f0.05\endcsname{+2.3}
\expandafter\def\csname R@grid:union:ftf:e25:f0.05:abs\endcsname{2.3}
\expandafter\def\csname R@grid:union:ftf:e25:f0.05:acc\endcsname{77.2}
\expandafter\def\csname R@grid:union:ftf:e25:f0.1\endcsname{+2.3}
\expandafter\def\csname R@grid:union:ftf:e25:f0.1:abs\endcsname{2.3}
\expandafter\def\csname R@grid:union:ftf:e25:f0.1:acc\endcsname{81.9}
\expandafter\def\csname R@grid:union:ftf:e25:f0.2\endcsname{+1.2}
\expandafter\def\csname R@grid:union:ftf:e25:f0.2:abs\endcsname{1.2}
\expandafter\def\csname R@grid:union:ftf:e25:f0.2:acc\endcsname{85.2}
\expandafter\def\csname R@grid:union:ftf:e25:f0.5\endcsname{+0.3}
\expandafter\def\csname R@grid:union:ftf:e25:f0.5:abs\endcsname{0.3}
\expandafter\def\csname R@grid:union:ftf:e25:f0.5:acc\endcsname{89.5}
\expandafter\def\csname R@grid:union:ftf:e25:max\endcsname{2.3}
\expandafter\def\csname R@grid:union:ftf:e400:be\endcsname{above 50\%}
\expandafter\def\csname R@grid:union:ftf:e400:f0.01\endcsname{\ensuremath{-}15.9}
\expandafter\def\csname R@grid:union:ftf:e400:f0.01:abs\endcsname{15.9}
\expandafter\def\csname R@grid:union:ftf:e400:f0.01:acc\endcsname{59.7}
\expandafter\def\csname R@grid:union:ftf:e400:f0.05\endcsname{\ensuremath{-}11.5}
\expandafter\def\csname R@grid:union:ftf:e400:f0.05:abs\endcsname{11.5}
\expandafter\def\csname R@grid:union:ftf:e400:f0.05:acc\endcsname{76.9}
\expandafter\def\csname R@grid:union:ftf:e400:f0.1\endcsname{\ensuremath{-}8.8}
\expandafter\def\csname R@grid:union:ftf:e400:f0.1:abs\endcsname{8.8}
\expandafter\def\csname R@grid:union:ftf:e400:f0.1:acc\endcsname{81.5}
\expandafter\def\csname R@grid:union:ftf:e400:f0.2\endcsname{\ensuremath{-}5.3}
\expandafter\def\csname R@grid:union:ftf:e400:f0.2:abs\endcsname{5.3}
\expandafter\def\csname R@grid:union:ftf:e400:f0.2:acc\endcsname{86.5}
\expandafter\def\csname R@grid:union:ftf:e400:f0.5\endcsname{\ensuremath{-}1.6}
\expandafter\def\csname R@grid:union:ftf:e400:f0.5:abs\endcsname{1.6}
\expandafter\def\csname R@grid:union:ftf:e400:f0.5:acc\endcsname{92.2}
\expandafter\def\csname R@grid:union:ftf:e400:max\endcsname{\ensuremath{-}1.6}
\expandafter\def\csname R@grid:union:lpall:e100:be\endcsname{between 1\% and 5\%}
\expandafter\def\csname R@grid:union:lpall:e100:f0.01\endcsname{\ensuremath{-}2.0}
\expandafter\def\csname R@grid:union:lpall:e100:f0.01:abs\endcsname{2.0}
\expandafter\def\csname R@grid:union:lpall:e100:f0.01:acc\endcsname{81.7}
\expandafter\def\csname R@grid:union:lpall:e100:f0.05\endcsname{+0.1}
\expandafter\def\csname R@grid:union:lpall:e100:f0.05:abs\endcsname{0.1}
\expandafter\def\csname R@grid:union:lpall:e100:f0.05:acc\endcsname{83.8}
\expandafter\def\csname R@grid:union:lpall:e100:f0.1\endcsname{+1.9}
\expandafter\def\csname R@grid:union:lpall:e100:f0.1:abs\endcsname{1.9}
\expandafter\def\csname R@grid:union:lpall:e100:f0.1:acc\endcsname{85.6}
\expandafter\def\csname R@grid:union:lpall:e100:f0.2\endcsname{+4.2}
\expandafter\def\csname R@grid:union:lpall:e100:f0.2:abs\endcsname{4.2}
\expandafter\def\csname R@grid:union:lpall:e100:f0.2:acc\endcsname{87.9}
\expandafter\def\csname R@grid:union:lpall:e100:f0.5\endcsname{+7.2}
\expandafter\def\csname R@grid:union:lpall:e100:f0.5:abs\endcsname{7.2}
\expandafter\def\csname R@grid:union:lpall:e100:f0.5:acc\endcsname{90.9}
\expandafter\def\csname R@grid:union:lpall:e100:max\endcsname{7.2}
\expandafter\def\csname R@grid:union:lpall:e25:be\endcsname{below 1\%}
\expandafter\def\csname R@grid:union:lpall:e25:f0.01\endcsname{+1.3}
\expandafter\def\csname R@grid:union:lpall:e25:f0.01:abs\endcsname{1.3}
\expandafter\def\csname R@grid:union:lpall:e25:f0.01:acc\endcsname{76.3}
\expandafter\def\csname R@grid:union:lpall:e25:f0.05\endcsname{+5.8}
\expandafter\def\csname R@grid:union:lpall:e25:f0.05:abs\endcsname{5.8}
\expandafter\def\csname R@grid:union:lpall:e25:f0.05:acc\endcsname{80.8}
\expandafter\def\csname R@grid:union:lpall:e25:f0.1\endcsname{+8.5}
\expandafter\def\csname R@grid:union:lpall:e25:f0.1:abs\endcsname{8.5}
\expandafter\def\csname R@grid:union:lpall:e25:f0.1:acc\endcsname{83.5}
\expandafter\def\csname R@grid:union:lpall:e25:f0.2\endcsname{+9.8}
\expandafter\def\csname R@grid:union:lpall:e25:f0.2:abs\endcsname{9.8}
\expandafter\def\csname R@grid:union:lpall:e25:f0.2:acc\endcsname{84.8}
\expandafter\def\csname R@grid:union:lpall:e25:f0.5\endcsname{+9.8}
\expandafter\def\csname R@grid:union:lpall:e25:f0.5:abs\endcsname{9.8}
\expandafter\def\csname R@grid:union:lpall:e25:f0.5:acc\endcsname{84.8}
\expandafter\def\csname R@grid:union:lpall:e25:max\endcsname{9.8}
\expandafter\def\csname R@grid:union:lpall:e400:be\endcsname{between 20\% and 50\%}
\expandafter\def\csname R@grid:union:lpall:e400:f0.01\endcsname{\ensuremath{-}3.6}
\expandafter\def\csname R@grid:union:lpall:e400:f0.01:abs\endcsname{3.6}
\expandafter\def\csname R@grid:union:lpall:e400:f0.01:acc\endcsname{86.3}
\expandafter\def\csname R@grid:union:lpall:e400:f0.05\endcsname{\ensuremath{-}3.9}
\expandafter\def\csname R@grid:union:lpall:e400:f0.05:abs\endcsname{3.9}
\expandafter\def\csname R@grid:union:lpall:e400:f0.05:acc\endcsname{86.0}
\expandafter\def\csname R@grid:union:lpall:e400:f0.1\endcsname{\ensuremath{-}2.9}
\expandafter\def\csname R@grid:union:lpall:e400:f0.1:abs\endcsname{2.9}
\expandafter\def\csname R@grid:union:lpall:e400:f0.1:acc\endcsname{87.0}
\expandafter\def\csname R@grid:union:lpall:e400:f0.2\endcsname{\ensuremath{-}1.2}
\expandafter\def\csname R@grid:union:lpall:e400:f0.2:abs\endcsname{1.2}
\expandafter\def\csname R@grid:union:lpall:e400:f0.2:acc\endcsname{88.7}
\expandafter\def\csname R@grid:union:lpall:e400:f0.5\endcsname{+1.3}
\expandafter\def\csname R@grid:union:lpall:e400:f0.5:abs\endcsname{1.3}
\expandafter\def\csname R@grid:union:lpall:e400:f0.5:acc\endcsname{91.2}
\expandafter\def\csname R@grid:union:lpall:e400:max\endcsname{1.3}
\expandafter\def\csname R@grid:union:lpf:e100:be\endcsname{between 10\% and 20\%}
\expandafter\def\csname R@grid:union:lpf:e100:f0.01\endcsname{\ensuremath{-}18.7}
\expandafter\def\csname R@grid:union:lpf:e100:f0.01:abs\endcsname{18.7}
\expandafter\def\csname R@grid:union:lpf:e100:f0.01:acc\endcsname{57.5}
\expandafter\def\csname R@grid:union:lpf:e100:f0.05\endcsname{\ensuremath{-}3.5}
\expandafter\def\csname R@grid:union:lpf:e100:f0.05:abs\endcsname{3.5}
\expandafter\def\csname R@grid:union:lpf:e100:f0.05:acc\endcsname{76.5}
\expandafter\def\csname R@grid:union:lpf:e100:f0.1\endcsname{\ensuremath{-}0.4}
\expandafter\def\csname R@grid:union:lpf:e100:f0.1:abs\endcsname{0.4}
\expandafter\def\csname R@grid:union:lpf:e100:f0.1:acc\endcsname{80.9}
\expandafter\def\csname R@grid:union:lpf:e100:f0.2\endcsname{+4.1}
\expandafter\def\csname R@grid:union:lpf:e100:f0.2:abs\endcsname{4.1}
\expandafter\def\csname R@grid:union:lpf:e100:f0.2:acc\endcsname{86.2}
\expandafter\def\csname R@grid:union:lpf:e100:f0.5\endcsname{+7.1}
\expandafter\def\csname R@grid:union:lpf:e100:f0.5:abs\endcsname{7.1}
\expandafter\def\csname R@grid:union:lpf:e100:f0.5:acc\endcsname{90.4}
\expandafter\def\csname R@grid:union:lpf:e100:max\endcsname{7.1}
\expandafter\def\csname R@grid:union:lpf:e25:be\endcsname{between 1\% and 5\%}
\expandafter\def\csname R@grid:union:lpf:e25:f0.01\endcsname{\ensuremath{-}2.3}
\expandafter\def\csname R@grid:union:lpf:e25:f0.01:abs\endcsname{2.3}
\expandafter\def\csname R@grid:union:lpf:e25:f0.01:acc\endcsname{62.3}
\expandafter\def\csname R@grid:union:lpf:e25:f0.05\endcsname{+7.8}
\expandafter\def\csname R@grid:union:lpf:e25:f0.05:abs\endcsname{7.8}
\expandafter\def\csname R@grid:union:lpf:e25:f0.05:acc\endcsname{76.7}
\expandafter\def\csname R@grid:union:lpf:e25:f0.1\endcsname{+9.3}
\expandafter\def\csname R@grid:union:lpf:e25:f0.1:abs\endcsname{9.3}
\expandafter\def\csname R@grid:union:lpf:e25:f0.1:acc\endcsname{80.7}
\expandafter\def\csname R@grid:union:lpf:e25:f0.2\endcsname{+11.1}
\expandafter\def\csname R@grid:union:lpf:e25:f0.2:abs\endcsname{11.1}
\expandafter\def\csname R@grid:union:lpf:e25:f0.2:acc\endcsname{83.6}
\expandafter\def\csname R@grid:union:lpf:e25:f0.5\endcsname{+9.8}
\expandafter\def\csname R@grid:union:lpf:e25:f0.5:abs\endcsname{9.8}
\expandafter\def\csname R@grid:union:lpf:e25:f0.5:acc\endcsname{84.1}
\expandafter\def\csname R@grid:union:lpf:e25:max\endcsname{11.1}
\expandafter\def\csname R@grid:union:lpf:e400:be\endcsname{between 20\% and 50\%}
\expandafter\def\csname R@grid:union:lpf:e400:f0.01\endcsname{\ensuremath{-}36.5}
\expandafter\def\csname R@grid:union:lpf:e400:f0.01:abs\endcsname{36.5}
\expandafter\def\csname R@grid:union:lpf:e400:f0.01:acc\endcsname{48.1}
\expandafter\def\csname R@grid:union:lpf:e400:f0.05\endcsname{\ensuremath{-}11.4}
\expandafter\def\csname R@grid:union:lpf:e400:f0.05:abs\endcsname{11.4}
\expandafter\def\csname R@grid:union:lpf:e400:f0.05:acc\endcsname{75.9}
\expandafter\def\csname R@grid:union:lpf:e400:f0.1\endcsname{\ensuremath{-}7.4}
\expandafter\def\csname R@grid:union:lpf:e400:f0.1:abs\endcsname{7.4}
\expandafter\def\csname R@grid:union:lpf:e400:f0.1:acc\endcsname{81.0}
\expandafter\def\csname R@grid:union:lpf:e400:f0.2\endcsname{\ensuremath{-}3.3}
\expandafter\def\csname R@grid:union:lpf:e400:f0.2:abs\endcsname{3.3}
\expandafter\def\csname R@grid:union:lpf:e400:f0.2:acc\endcsname{85.9}
\expandafter\def\csname R@grid:union:lpf:e400:f0.5\endcsname{+0.5}
\expandafter\def\csname R@grid:union:lpf:e400:f0.5:abs\endcsname{0.5}
\expandafter\def\csname R@grid:union:lpf:e400:f0.5:acc\endcsname{90.2}
\expandafter\def\csname R@grid:union:lpf:e400:max\endcsname{0.5}
\expandafter\def\csname R@histprobe\endcsname{37.7}
\expandafter\def\csname R@hold:hold_supcon_f0.1_e100:cdnv_fit\endcsname{0.16}
\expandafter\def\csname R@hold:hold_supcon_f0.1_e100:cdnv_heldout\endcsname{0.58}
\expandafter\def\csname R@hold:hold_supcon_f0.1_e100:cdnv_test\endcsname{0.57}
\expandafter\def\csname R@hold:hold_supcon_f0.1_e100:fit_train_acc\endcsname{100.0}
\expandafter\def\csname R@hold:hold_supcon_f0.1_e100:heldout_val_acc\endcsname{79.1}
\expandafter\def\csname R@hold:hold_supcon_f0.1_e100:linear_std\endcsname{79.5}
\expandafter\def\csname R@hold:hold_supcon_f0.1_e100:valmax\endcsname{84.7}
\expandafter\def\csname R@hold:hold_supcon_f0.1_e200:cdnv_fit\endcsname{0.23}
\expandafter\def\csname R@hold:hold_supcon_f0.1_e200:cdnv_heldout\endcsname{0.74}
\expandafter\def\csname R@hold:hold_supcon_f0.1_e200:cdnv_test\endcsname{0.74}
\expandafter\def\csname R@hold:hold_supcon_f0.1_e200:fit_train_acc\endcsname{100.0}
\expandafter\def\csname R@hold:hold_supcon_f0.1_e200:heldout_val_acc\endcsname{80.0}
\expandafter\def\csname R@hold:hold_supcon_f0.1_e200:linear_std\endcsname{80.1}
\expandafter\def\csname R@hold:hold_supcon_f0.1_e200:valmax\endcsname{85.7}
\expandafter\def\csname R@hold:hold_union_f0.1_e100:cdnv_fit\endcsname{0.49}
\expandafter\def\csname R@hold:hold_union_f0.1_e100:cdnv_heldout\endcsname{1.59}
\expandafter\def\csname R@hold:hold_union_f0.1_e100:cdnv_test\endcsname{1.58}
\expandafter\def\csname R@hold:hold_union_f0.1_e100:fit_train_acc\endcsname{100.0}
\expandafter\def\csname R@hold:hold_union_f0.1_e100:heldout_val_acc\endcsname{79.8}
\expandafter\def\csname R@hold:hold_union_f0.1_e100:linear_std\endcsname{81.2}
\expandafter\def\csname R@hold:hold_union_f0.1_e100:valmax\endcsname{85.2}
\expandafter\def\csname R@hold:hold_union_f0.1_e200:cdnv_fit\endcsname{0.47}
\expandafter\def\csname R@hold:hold_union_f0.1_e200:cdnv_heldout\endcsname{1.58}
\expandafter\def\csname R@hold:hold_union_f0.1_e200:cdnv_test\endcsname{1.64}
\expandafter\def\csname R@hold:hold_union_f0.1_e200:fit_train_acc\endcsname{100.0}
\expandafter\def\csname R@hold:hold_union_f0.1_e200:heldout_val_acc\endcsname{80.4}
\expandafter\def\csname R@hold:hold_union_f0.1_e200:linear_std\endcsname{82.9}
\expandafter\def\csname R@hold:hold_union_f0.1_e200:valmax\endcsname{85.4}
\expandafter\def\csname R@hold:simclr_all_e100:cdnv_fit\endcsname{1.22}
\expandafter\def\csname R@hold:simclr_all_e100:cdnv_heldout\endcsname{1.19}
\expandafter\def\csname R@hold:simclr_all_e100:cdnv_test\endcsname{1.23}
\expandafter\def\csname R@hold:simclr_all_e100:fit_train_acc\endcsname{87.6}
\expandafter\def\csname R@hold:simclr_all_e100:heldout_val_acc\endcsname{81.2}
\expandafter\def\csname R@hold:simclr_all_e100:linear_std\endcsname{81.4}
\expandafter\def\csname R@hold:simclr_all_e100:valmax\endcsname{86.4}
\expandafter\def\csname R@hold:simclr_all_e200:cdnv_fit\endcsname{1.59}
\expandafter\def\csname R@hold:simclr_all_e200:cdnv_heldout\endcsname{1.54}
\expandafter\def\csname R@hold:simclr_all_e200:cdnv_test\endcsname{1.61}
\expandafter\def\csname R@hold:simclr_all_e200:fit_train_acc\endcsname{93.6}
\expandafter\def\csname R@hold:simclr_all_e200:heldout_val_acc\endcsname{87.1}
\expandafter\def\csname R@hold:simclr_all_e200:linear_std\endcsname{85.8}
\expandafter\def\csname R@hold:simclr_all_e200:valmax\endcsname{89.6}
\expandafter\def\csname R@hold:supcon_lab_f0.1_e100:cdnv_fit\endcsname{0.17}
\expandafter\def\csname R@hold:supcon_lab_f0.1_e100:cdnv_heldout\endcsname{0.17}
\expandafter\def\csname R@hold:supcon_lab_f0.1_e100:cdnv_test\endcsname{0.53}
\expandafter\def\csname R@hold:supcon_lab_f0.1_e100:fit_train_acc\endcsname{100.0}
\expandafter\def\csname R@hold:supcon_lab_f0.1_e100:heldout_val_acc\endcsname{100.0}
\expandafter\def\csname R@hold:supcon_lab_f0.1_e100:linear_std\endcsname{81.2}
\expandafter\def\csname R@hold:supcon_lab_f0.1_e100:valmax\endcsname{--}
\expandafter\def\csname R@hold:supcon_lab_f0.1_e200:cdnv_fit\endcsname{0.23}
\expandafter\def\csname R@hold:supcon_lab_f0.1_e200:cdnv_heldout\endcsname{0.23}
\expandafter\def\csname R@hold:supcon_lab_f0.1_e200:cdnv_test\endcsname{0.68}
\expandafter\def\csname R@hold:supcon_lab_f0.1_e200:fit_train_acc\endcsname{100.0}
\expandafter\def\csname R@hold:supcon_lab_f0.1_e200:heldout_val_acc\endcsname{100.0}
\expandafter\def\csname R@hold:supcon_lab_f0.1_e200:linear_std\endcsname{81.6}
\expandafter\def\csname R@hold:supcon_lab_f0.1_e200:valmax\endcsname{100.0}
\expandafter\def\csname R@hold:union_f0.1_e100:cdnv_fit\endcsname{0.55}
\expandafter\def\csname R@hold:union_f0.1_e100:cdnv_heldout\endcsname{0.54}
\expandafter\def\csname R@hold:union_f0.1_e100:cdnv_test\endcsname{1.60}
\expandafter\def\csname R@hold:union_f0.1_e100:fit_train_acc\endcsname{100.0}
\expandafter\def\csname R@hold:union_f0.1_e100:heldout_val_acc\endcsname{100.0}
\expandafter\def\csname R@hold:union_f0.1_e100:linear_std\endcsname{81.1}
\expandafter\def\csname R@hold:union_f0.1_e100:valmax\endcsname{--}
\expandafter\def\csname R@hold:union_f0.1_e200:cdnv_fit\endcsname{0.51}
\expandafter\def\csname R@hold:union_f0.1_e200:cdnv_heldout\endcsname{0.50}
\expandafter\def\csname R@hold:union_f0.1_e200:cdnv_test\endcsname{1.64}
\expandafter\def\csname R@hold:union_f0.1_e200:fit_train_acc\endcsname{100.0}
\expandafter\def\csname R@hold:union_f0.1_e200:heldout_val_acc\endcsname{100.0}
\expandafter\def\csname R@hold:union_f0.1_e200:linear_std\endcsname{81.1}
\expandafter\def\csname R@hold:union_f0.1_e200:valmax\endcsname{100.0}
\expandafter\def\csname R@hold_supcon_f0.1_e100:cka_hist\endcsname{0.15}
\expandafter\def\csname R@hold_supcon_f0.1_e100:cka_hist:n\endcsname{3}
\expandafter\def\csname R@hold_supcon_f0.1_e100:cka_hist:pm\endcsname{0.15\,$\pm$\,0.00}
\expandafter\def\csname R@hold_supcon_f0.1_e100:cka_label\endcsname{0.58}
\expandafter\def\csname R@hold_supcon_f0.1_e100:cka_label:n\endcsname{3}
\expandafter\def\csname R@hold_supcon_f0.1_e100:cka_label:pm\endcsname{0.58\,$\pm$\,0.00}
\expandafter\def\csname R@hold_supcon_f0.1_e100:ftd\endcsname{82.6}
\expandafter\def\csname R@hold_supcon_f0.1_e100:ftd:n\endcsname{3}
\expandafter\def\csname R@hold_supcon_f0.1_e100:ftd:pm\endcsname{82.6\,$\pm$\,0.2}
\expandafter\def\csname R@hold_supcon_f0.1_e100:fto\endcsname{86.8}
\expandafter\def\csname R@hold_supcon_f0.1_e100:fto0\endcsname{87.2}
\expandafter\def\csname R@hold_supcon_f0.1_e100:fto0:n\endcsname{1}
\expandafter\def\csname R@hold_supcon_f0.1_e100:fto0:pm\endcsname{87.2}
\expandafter\def\csname R@hold_supcon_f0.1_e100:fto:n\endcsname{2}
\expandafter\def\csname R@hold_supcon_f0.1_e100:fto:pm\endcsname{86.8\,$\pm$\,0.2}
\expandafter\def\csname R@hold_supcon_f0.1_e100:ftt\endcsname{87.0}
\expandafter\def\csname R@hold_supcon_f0.1_e100:ftt:n\endcsname{3}
\expandafter\def\csname R@hold_supcon_f0.1_e100:ftt:pm\endcsname{87.0\,$\pm$\,0.3}
\expandafter\def\csname R@hold_supcon_f0.1_e100:heldout_cdnv\endcsname{0.56}
\expandafter\def\csname R@hold_supcon_f0.1_e100:heldout_cdnv:n\endcsname{3}
\expandafter\def\csname R@hold_supcon_f0.1_e100:heldout_cdnv:pm\endcsname{0.56\,$\pm$\,0.02}
\expandafter\def\csname R@hold_supcon_f0.1_e100:knn\endcsname{80.3}
\expandafter\def\csname R@hold_supcon_f0.1_e100:knn:n\endcsname{3}
\expandafter\def\csname R@hold_supcon_f0.1_e100:knn:pm\endcsname{80.3\,$\pm$\,0.1}
\expandafter\def\csname R@hold_supcon_f0.1_e100:linear_acc_gray\endcsname{80.3}
\expandafter\def\csname R@hold_supcon_f0.1_e100:linear_acc_gray:n\endcsname{3}
\expandafter\def\csname R@hold_supcon_f0.1_e100:linear_acc_gray:pm\endcsname{80.3\,$\pm$\,0.4}
\expandafter\def\csname R@hold_supcon_f0.1_e100:lp5\endcsname{79.4}
\expandafter\def\csname R@hold_supcon_f0.1_e100:lp50\endcsname{82.6}
\expandafter\def\csname R@hold_supcon_f0.1_e100:lp50:n\endcsname{3}
\expandafter\def\csname R@hold_supcon_f0.1_e100:lp50:pm\endcsname{82.6\,$\pm$\,0.6}
\expandafter\def\csname R@hold_supcon_f0.1_e100:lp5:n\endcsname{3}
\expandafter\def\csname R@hold_supcon_f0.1_e100:lp5:pm\endcsname{79.4\,$\pm$\,0.2}
\expandafter\def\csname R@hold_supcon_f0.1_e100:lp5ho\endcsname{78.0}
\expandafter\def\csname R@hold_supcon_f0.1_e100:lp5ho:n\endcsname{3}
\expandafter\def\csname R@hold_supcon_f0.1_e100:lp5ho:pm\endcsname{78.0\,$\pm$\,0.2}
\expandafter\def\csname R@hold_supcon_f0.1_e100:seen_cdnv\endcsname{0.16}
\expandafter\def\csname R@hold_supcon_f0.1_e100:seen_cdnv:n\endcsname{3}
\expandafter\def\csname R@hold_supcon_f0.1_e100:seen_cdnv:pm\endcsname{0.16\,$\pm$\,0.01}
\expandafter\def\csname R@hold_supcon_f0.1_e100:test_cdnv\endcsname{0.57}
\expandafter\def\csname R@hold_supcon_f0.1_e100:test_cdnv:n\endcsname{3}
\expandafter\def\csname R@hold_supcon_f0.1_e100:test_cdnv:pm\endcsname{0.57\,$\pm$\,0.02}
\expandafter\def\csname R@hold_supcon_f0.1_e100:time\endcsname{67}
\expandafter\def\csname R@hold_supcon_f0.1_e200:cdnv_lab\endcsname{0.29}
\expandafter\def\csname R@hold_supcon_f0.1_e200:cdnv_lab:n\endcsname{3}
\expandafter\def\csname R@hold_supcon_f0.1_e200:cdnv_lab:pm\endcsname{0.29\,$\pm$\,0.00}
\expandafter\def\csname R@hold_supcon_f0.1_e200:cdnv_rest\endcsname{0.73}
\expandafter\def\csname R@hold_supcon_f0.1_e200:cdnv_rest:n\endcsname{3}
\expandafter\def\csname R@hold_supcon_f0.1_e200:cdnv_rest:pm\endcsname{0.73\,$\pm$\,0.02}
\expandafter\def\csname R@hold_supcon_f0.1_e200:cdnv_test\endcsname{0.74}
\expandafter\def\csname R@hold_supcon_f0.1_e200:cdnv_test:n\endcsname{3}
\expandafter\def\csname R@hold_supcon_f0.1_e200:cdnv_test:pm\endcsname{0.74\,$\pm$\,0.01}
\expandafter\def\csname R@hold_supcon_f0.1_e200:cka_hist\endcsname{0.16}
\expandafter\def\csname R@hold_supcon_f0.1_e200:cka_hist:n\endcsname{3}
\expandafter\def\csname R@hold_supcon_f0.1_e200:cka_hist:pm\endcsname{0.16\,$\pm$\,0.01}
\expandafter\def\csname R@hold_supcon_f0.1_e200:cka_label\endcsname{0.59}
\expandafter\def\csname R@hold_supcon_f0.1_e200:cka_label:n\endcsname{3}
\expandafter\def\csname R@hold_supcon_f0.1_e200:cka_label:pm\endcsname{0.59\,$\pm$\,0.00}
\expandafter\def\csname R@hold_supcon_f0.1_e200:ftd\endcsname{82.6}
\expandafter\def\csname R@hold_supcon_f0.1_e200:ftd:n\endcsname{3}
\expandafter\def\csname R@hold_supcon_f0.1_e200:ftd:pm\endcsname{82.6\,$\pm$\,0.2}
\expandafter\def\csname R@hold_supcon_f0.1_e200:ftt\endcsname{87.1}
\expandafter\def\csname R@hold_supcon_f0.1_e200:ftt:n\endcsname{3}
\expandafter\def\csname R@hold_supcon_f0.1_e200:ftt:pm\endcsname{87.1\,$\pm$\,0.3}
\expandafter\def\csname R@hold_supcon_f0.1_e200:heldout_cdnv\endcsname{0.73}
\expandafter\def\csname R@hold_supcon_f0.1_e200:heldout_cdnv:n\endcsname{3}
\expandafter\def\csname R@hold_supcon_f0.1_e200:heldout_cdnv:pm\endcsname{0.73\,$\pm$\,0.02}
\expandafter\def\csname R@hold_supcon_f0.1_e200:knn\endcsname{80.6}
\expandafter\def\csname R@hold_supcon_f0.1_e200:knn:n\endcsname{3}
\expandafter\def\csname R@hold_supcon_f0.1_e200:knn:pm\endcsname{80.6\,$\pm$\,0.2}
\expandafter\def\csname R@hold_supcon_f0.1_e200:linear_acc_gray\endcsname{80.6}
\expandafter\def\csname R@hold_supcon_f0.1_e200:linear_acc_gray:n\endcsname{3}
\expandafter\def\csname R@hold_supcon_f0.1_e200:linear_acc_gray:pm\endcsname{80.6\,$\pm$\,0.3}
\expandafter\def\csname R@hold_supcon_f0.1_e200:lp5\endcsname{79.5}
\expandafter\def\csname R@hold_supcon_f0.1_e200:lp50\endcsname{82.7}
\expandafter\def\csname R@hold_supcon_f0.1_e200:lp50:n\endcsname{3}
\expandafter\def\csname R@hold_supcon_f0.1_e200:lp50:pm\endcsname{82.7\,$\pm$\,0.3}
\expandafter\def\csname R@hold_supcon_f0.1_e200:lp5:n\endcsname{3}
\expandafter\def\csname R@hold_supcon_f0.1_e200:lp5:pm\endcsname{79.5\,$\pm$\,0.2}
\expandafter\def\csname R@hold_supcon_f0.1_e200:lp5_train\endcsname{98.1}
\expandafter\def\csname R@hold_supcon_f0.1_e200:lp5_train:n\endcsname{3}
\expandafter\def\csname R@hold_supcon_f0.1_e200:lp5_train:pm\endcsname{98.1\,$\pm$\,0.9}
\expandafter\def\csname R@hold_supcon_f0.1_e200:lp5ho\endcsname{79.3}
\expandafter\def\csname R@hold_supcon_f0.1_e200:lp5ho:n\endcsname{3}
\expandafter\def\csname R@hold_supcon_f0.1_e200:lp5ho:pm\endcsname{79.3\,$\pm$\,1.1}
\expandafter\def\csname R@hold_supcon_f0.1_e200:seen_cdnv\endcsname{0.23}
\expandafter\def\csname R@hold_supcon_f0.1_e200:seen_cdnv:n\endcsname{3}
\expandafter\def\csname R@hold_supcon_f0.1_e200:seen_cdnv:pm\endcsname{0.23\,$\pm$\,0.00}
\expandafter\def\csname R@hold_supcon_f0.1_e200:test_cdnv\endcsname{0.74}
\expandafter\def\csname R@hold_supcon_f0.1_e200:test_cdnv:n\endcsname{3}
\expandafter\def\csname R@hold_supcon_f0.1_e200:test_cdnv:pm\endcsname{0.74\,$\pm$\,0.01}
\expandafter\def\csname R@hold_supcon_f0.1_e200:time\endcsname{239}
\expandafter\def\csname R@hold_union_f0.1_e100:cka_hist\endcsname{0.20}
\expandafter\def\csname R@hold_union_f0.1_e100:cka_hist:n\endcsname{3}
\expandafter\def\csname R@hold_union_f0.1_e100:cka_hist:pm\endcsname{0.20\,$\pm$\,0.00}
\expandafter\def\csname R@hold_union_f0.1_e100:cka_label\endcsname{0.46}
\expandafter\def\csname R@hold_union_f0.1_e100:cka_label:n\endcsname{3}
\expandafter\def\csname R@hold_union_f0.1_e100:cka_label:pm\endcsname{0.46\,$\pm$\,0.01}
\expandafter\def\csname R@hold_union_f0.1_e100:ftd\endcsname{82.9}
\expandafter\def\csname R@hold_union_f0.1_e100:ftd:n\endcsname{3}
\expandafter\def\csname R@hold_union_f0.1_e100:ftd:pm\endcsname{82.9\,$\pm$\,0.5}
\expandafter\def\csname R@hold_union_f0.1_e100:fto\endcsname{86.2}
\expandafter\def\csname R@hold_union_f0.1_e100:fto0\endcsname{86.5}
\expandafter\def\csname R@hold_union_f0.1_e100:fto0:n\endcsname{1}
\expandafter\def\csname R@hold_union_f0.1_e100:fto0:pm\endcsname{86.5}
\expandafter\def\csname R@hold_union_f0.1_e100:fto:n\endcsname{2}
\expandafter\def\csname R@hold_union_f0.1_e100:fto:pm\endcsname{86.2\,$\pm$\,0.1}
\expandafter\def\csname R@hold_union_f0.1_e100:ftt\endcsname{86.2}
\expandafter\def\csname R@hold_union_f0.1_e100:ftt:n\endcsname{3}
\expandafter\def\csname R@hold_union_f0.1_e100:ftt:pm\endcsname{86.2\,$\pm$\,0.1}
\expandafter\def\csname R@hold_union_f0.1_e100:knn\endcsname{82.2}
\expandafter\def\csname R@hold_union_f0.1_e100:knn:n\endcsname{3}
\expandafter\def\csname R@hold_union_f0.1_e100:knn:pm\endcsname{82.2\,$\pm$\,0.4}
\expandafter\def\csname R@hold_union_f0.1_e100:linear_acc_gray\endcsname{83.1}
\expandafter\def\csname R@hold_union_f0.1_e100:linear_acc_gray:n\endcsname{3}
\expandafter\def\csname R@hold_union_f0.1_e100:linear_acc_gray:pm\endcsname{83.1\,$\pm$\,0.2}
\expandafter\def\csname R@hold_union_f0.1_e100:lp5\endcsname{79.1}
\expandafter\def\csname R@hold_union_f0.1_e100:lp50\endcsname{84.5}
\expandafter\def\csname R@hold_union_f0.1_e100:lp50:n\endcsname{3}
\expandafter\def\csname R@hold_union_f0.1_e100:lp50:pm\endcsname{84.5\,$\pm$\,0.4}
\expandafter\def\csname R@hold_union_f0.1_e100:lp5:n\endcsname{3}
\expandafter\def\csname R@hold_union_f0.1_e100:lp5:pm\endcsname{79.1\,$\pm$\,0.3}
\expandafter\def\csname R@hold_union_f0.1_e100:lp5ho\endcsname{79.9}
\expandafter\def\csname R@hold_union_f0.1_e100:lp5ho:n\endcsname{3}
\expandafter\def\csname R@hold_union_f0.1_e100:lp5ho:pm\endcsname{79.9\,$\pm$\,1.4}
\expandafter\def\csname R@hold_union_f0.1_e100:seen_cdnv\endcsname{1.54}
\expandafter\def\csname R@hold_union_f0.1_e100:seen_cdnv:n\endcsname{3}
\expandafter\def\csname R@hold_union_f0.1_e100:seen_cdnv:pm\endcsname{1.54\,$\pm$\,0.05}
\expandafter\def\csname R@hold_union_f0.1_e100:test_cdnv\endcsname{1.58}
\expandafter\def\csname R@hold_union_f0.1_e100:test_cdnv:n\endcsname{3}
\expandafter\def\csname R@hold_union_f0.1_e100:test_cdnv:pm\endcsname{1.58\,$\pm$\,0.05}
\expandafter\def\csname R@hold_union_f0.1_e100:time\endcsname{67}
\expandafter\def\csname R@hold_union_f0.1_e200:cdnv_lab\endcsname{0.69}
\expandafter\def\csname R@hold_union_f0.1_e200:cdnv_lab:n\endcsname{3}
\expandafter\def\csname R@hold_union_f0.1_e200:cdnv_lab:pm\endcsname{0.69\,$\pm$\,0.00}
\expandafter\def\csname R@hold_union_f0.1_e200:cdnv_rest\endcsname{1.60}
\expandafter\def\csname R@hold_union_f0.1_e200:cdnv_rest:n\endcsname{3}
\expandafter\def\csname R@hold_union_f0.1_e200:cdnv_rest:pm\endcsname{1.60\,$\pm$\,0.06}
\expandafter\def\csname R@hold_union_f0.1_e200:cdnv_test\endcsname{1.64}
\expandafter\def\csname R@hold_union_f0.1_e200:cdnv_test:n\endcsname{3}
\expandafter\def\csname R@hold_union_f0.1_e200:cdnv_test:pm\endcsname{1.64\,$\pm$\,0.06}
\expandafter\def\csname R@hold_union_f0.1_e200:cka_hist\endcsname{0.19}
\expandafter\def\csname R@hold_union_f0.1_e200:cka_hist:n\endcsname{3}
\expandafter\def\csname R@hold_union_f0.1_e200:cka_hist:pm\endcsname{0.19\,$\pm$\,0.00}
\expandafter\def\csname R@hold_union_f0.1_e200:cka_label\endcsname{0.47}
\expandafter\def\csname R@hold_union_f0.1_e200:cka_label:n\endcsname{3}
\expandafter\def\csname R@hold_union_f0.1_e200:cka_label:pm\endcsname{0.47\,$\pm$\,0.01}
\expandafter\def\csname R@hold_union_f0.1_e200:ftd\endcsname{84.7}
\expandafter\def\csname R@hold_union_f0.1_e200:ftd:n\endcsname{3}
\expandafter\def\csname R@hold_union_f0.1_e200:ftd:pm\endcsname{84.7\,$\pm$\,0.1}
\expandafter\def\csname R@hold_union_f0.1_e200:ftt\endcsname{85.6}
\expandafter\def\csname R@hold_union_f0.1_e200:ftt:n\endcsname{3}
\expandafter\def\csname R@hold_union_f0.1_e200:ftt:pm\endcsname{85.6\,$\pm$\,0.2}
\expandafter\def\csname R@hold_union_f0.1_e200:knn\endcsname{83.7}
\expandafter\def\csname R@hold_union_f0.1_e200:knn:n\endcsname{3}
\expandafter\def\csname R@hold_union_f0.1_e200:knn:pm\endcsname{83.7\,$\pm$\,0.4}
\expandafter\def\csname R@hold_union_f0.1_e200:linear_acc_gray\endcsname{84.5}
\expandafter\def\csname R@hold_union_f0.1_e200:linear_acc_gray:n\endcsname{3}
\expandafter\def\csname R@hold_union_f0.1_e200:linear_acc_gray:pm\endcsname{84.5\,$\pm$\,0.2}
\expandafter\def\csname R@hold_union_f0.1_e200:lp5\endcsname{79.8}
\expandafter\def\csname R@hold_union_f0.1_e200:lp50\endcsname{85.7}
\expandafter\def\csname R@hold_union_f0.1_e200:lp50:n\endcsname{3}
\expandafter\def\csname R@hold_union_f0.1_e200:lp50:pm\endcsname{85.7\,$\pm$\,0.0}
\expandafter\def\csname R@hold_union_f0.1_e200:lp5:n\endcsname{3}
\expandafter\def\csname R@hold_union_f0.1_e200:lp5:pm\endcsname{79.8\,$\pm$\,0.2}
\expandafter\def\csname R@hold_union_f0.1_e200:lp5_train\endcsname{98.1}
\expandafter\def\csname R@hold_union_f0.1_e200:lp5_train:n\endcsname{3}
\expandafter\def\csname R@hold_union_f0.1_e200:lp5_train:pm\endcsname{98.1\,$\pm$\,1.2}
\expandafter\def\csname R@hold_union_f0.1_e200:lp5ho\endcsname{82.0}
\expandafter\def\csname R@hold_union_f0.1_e200:lp5ho:n\endcsname{3}
\expandafter\def\csname R@hold_union_f0.1_e200:lp5ho:pm\endcsname{82.0\,$\pm$\,1.4}
\expandafter\def\csname R@hold_union_f0.1_e200:seen_cdnv\endcsname{1.62}
\expandafter\def\csname R@hold_union_f0.1_e200:seen_cdnv:n\endcsname{3}
\expandafter\def\csname R@hold_union_f0.1_e200:seen_cdnv:pm\endcsname{1.62\,$\pm$\,0.06}
\expandafter\def\csname R@hold_union_f0.1_e200:test_cdnv\endcsname{1.64}
\expandafter\def\csname R@hold_union_f0.1_e200:test_cdnv:n\endcsname{3}
\expandafter\def\csname R@hold_union_f0.1_e200:test_cdnv:pm\endcsname{1.64\,$\pm$\,0.06}
\expandafter\def\csname R@hold_union_f0.1_e200:time\endcsname{244}
\expandafter\def\csname R@jitter:simclr_all_e100\endcsname{6.5}
\expandafter\def\csname R@jitter:simclr_all_e100:n\endcsname{3}
\expandafter\def\csname R@jitter:supcon_lab_f0.1_e100\endcsname{1.2}
\expandafter\def\csname R@jitter:supcon_lab_f0.1_e100:n\endcsname{3}
\expandafter\def\csname R@jitter:union_f0.1_e100\endcsname{4.6}
\expandafter\def\csname R@jitter:union_f0.1_e100:n\endcsname{3}
\expandafter\def\csname R@kendall:fm\endcsname{\ensuremath{-}0.33}
\expandafter\def\csname R@kendall:ft\endcsname{0.60}
\expandafter\def\csname R@kendall:fto\endcsname{0.67}
\expandafter\def\csname R@kendall:fts\endcsname{0.67}
\expandafter\def\csname R@kendall:lp5\endcsname{0.80}
\expandafter\def\csname R@long:d:simclr-supcon\endcsname{6.6}
\expandafter\def\csname R@long:d:simclr-supcon:ft\endcsname{8.3}
\expandafter\def\csname R@long:d:simclr-supcon:lp5\endcsname{8.8}
\expandafter\def\csname R@long:simclr\endcsname{90.6}
\expandafter\def\csname R@long:steps\endcsname{97,000}
\expandafter\def\csname R@long:sub\endcsname{71.3}
\expandafter\def\csname R@long:supcon\endcsname{83.9}
\expandafter\def\csname R@long:union\endcsname{87.9}
\expandafter\def\csname R@mixmatch_f0.1:cdnv_lab\endcsname{0.10}
\expandafter\def\csname R@mixmatch_f0.1:cdnv_lab:n\endcsname{3}
\expandafter\def\csname R@mixmatch_f0.1:cdnv_lab:pm\endcsname{0.10\,$\pm$\,0.01}
\expandafter\def\csname R@mixmatch_f0.1:cdnv_rest\endcsname{0.20}
\expandafter\def\csname R@mixmatch_f0.1:cdnv_rest:n\endcsname{3}
\expandafter\def\csname R@mixmatch_f0.1:cdnv_rest:pm\endcsname{0.20\,$\pm$\,0.01}
\expandafter\def\csname R@mixmatch_f0.1:cdnv_test\endcsname{0.22}
\expandafter\def\csname R@mixmatch_f0.1:cdnv_test:n\endcsname{3}
\expandafter\def\csname R@mixmatch_f0.1:cdnv_test:pm\endcsname{0.22\,$\pm$\,0.01}
\expandafter\def\csname R@mixmatch_f0.1:cka_hist\endcsname{0.22}
\expandafter\def\csname R@mixmatch_f0.1:cka_hist:n\endcsname{3}
\expandafter\def\csname R@mixmatch_f0.1:cka_hist:pm\endcsname{0.22\,$\pm$\,0.01}
\expandafter\def\csname R@mixmatch_f0.1:cka_label\endcsname{0.77}
\expandafter\def\csname R@mixmatch_f0.1:cka_label:n\endcsname{3}
\expandafter\def\csname R@mixmatch_f0.1:cka_label:pm\endcsname{0.77\,$\pm$\,0.01}
\expandafter\def\csname R@mixmatch_f0.1:clf\endcsname{92.4}
\expandafter\def\csname R@mixmatch_f0.1:clf:n\endcsname{3}
\expandafter\def\csname R@mixmatch_f0.1:clf:pm\endcsname{92.4\,$\pm$\,0.1}
\expandafter\def\csname R@mixmatch_f0.1:knn\endcsname{92.6}
\expandafter\def\csname R@mixmatch_f0.1:knn:n\endcsname{3}
\expandafter\def\csname R@mixmatch_f0.1:knn:pm\endcsname{92.6\,$\pm$\,0.1}
\expandafter\def\csname R@mixmatch_f0.1:linear_acc_gray\endcsname{86.5}
\expandafter\def\csname R@mixmatch_f0.1:linear_acc_gray:n\endcsname{3}
\expandafter\def\csname R@mixmatch_f0.1:linear_acc_gray:pm\endcsname{86.5\,$\pm$\,1.0}
\expandafter\def\csname R@mixmatch_f0.1:lp5\endcsname{92.4}
\expandafter\def\csname R@mixmatch_f0.1:lp50\endcsname{92.8}
\expandafter\def\csname R@mixmatch_f0.1:lp50:n\endcsname{3}
\expandafter\def\csname R@mixmatch_f0.1:lp50:pm\endcsname{92.8\,$\pm$\,0.2}
\expandafter\def\csname R@mixmatch_f0.1:lp5:n\endcsname{3}
\expandafter\def\csname R@mixmatch_f0.1:lp5:pm\endcsname{92.4\,$\pm$\,0.1}
\expandafter\def\csname R@mixmatch_f0.1:lp5_train\endcsname{100.0}
\expandafter\def\csname R@mixmatch_f0.1:lp5_train:n\endcsname{3}
\expandafter\def\csname R@mixmatch_f0.1:lp5_train:pm\endcsname{100.0\,$\pm$\,0.0}
\expandafter\def\csname R@mixmatch_f0.1:seen_cdnv\endcsname{0.19}
\expandafter\def\csname R@mixmatch_f0.1:seen_cdnv:n\endcsname{3}
\expandafter\def\csname R@mixmatch_f0.1:seen_cdnv:pm\endcsname{0.19\,$\pm$\,0.01}
\expandafter\def\csname R@mixmatch_f0.1:test_cdnv\endcsname{0.22}
\expandafter\def\csname R@mixmatch_f0.1:test_cdnv:n\endcsname{3}
\expandafter\def\csname R@mixmatch_f0.1:test_cdnv:pm\endcsname{0.22\,$\pm$\,0.01}
\expandafter\def\csname R@mixmatch_f0.1:time\endcsname{37}
\expandafter\def\csname R@nruns\endcsname{739}
\expandafter\def\csname R@ov:supcon:e100:ft\endcsname{3.7}
\expandafter\def\csname R@ov:supcon:e100:fto\endcsname{1.0}
\expandafter\def\csname R@ov:supcon:e100:fts\endcsname{1.8}
\expandafter\def\csname R@ov:supcon:e200:ft\endcsname{1.9}
\expandafter\def\csname R@ov:supcon:e200:fto\endcsname{\ensuremath{-}1.3}
\expandafter\def\csname R@ov:supcon:e200:fts\endcsname{2.9}
\expandafter\def\csname R@ov:union:e100:ft\endcsname{5.7}
\expandafter\def\csname R@ov:union:e100:fto\endcsname{2.7}
\expandafter\def\csname R@ov:union:e100:fts\endcsname{3.7}
\expandafter\def\csname R@ov:union:e200:ft\endcsname{5.0}
\expandafter\def\csname R@ov:union:e200:fto\endcsname{1.6}
\expandafter\def\csname R@ov:union:e200:fts\endcsname{5.7}
\expandafter\def\csname R@poolsize:radius:simclr:f0.01\endcsname{0.125}
\expandafter\def\csname R@poolsize:radius:simclr:f0.05\endcsname{0.092}
\expandafter\def\csname R@poolsize:radius:simclr:f0.1\endcsname{0.082}
\expandafter\def\csname R@poolsize:radius:simclr:f0.2\endcsname{0.073}
\expandafter\def\csname R@poolsize:radius:simclr:f0.5\endcsname{0.063}
\expandafter\def\csname R@poolsize:radius:simclr:f1\endcsname{0.057}
\expandafter\def\csname R@poolsize:spread:simclr:max\endcsname{0.352}
\expandafter\def\csname R@poolsize:spread:simclr:min\endcsname{0.351}
\expandafter\def\csname R@r50_simclr_all_e100:cdnv_lab\endcsname{1.30}
\expandafter\def\csname R@r50_simclr_all_e100:cdnv_lab:n\endcsname{1}
\expandafter\def\csname R@r50_simclr_all_e100:cdnv_lab:pm\endcsname{1.30}
\expandafter\def\csname R@r50_simclr_all_e100:cdnv_rest\endcsname{1.29}
\expandafter\def\csname R@r50_simclr_all_e100:cdnv_rest:n\endcsname{1}
\expandafter\def\csname R@r50_simclr_all_e100:cdnv_rest:pm\endcsname{1.29}
\expandafter\def\csname R@r50_simclr_all_e100:cdnv_test\endcsname{1.31}
\expandafter\def\csname R@r50_simclr_all_e100:cdnv_test:n\endcsname{1}
\expandafter\def\csname R@r50_simclr_all_e100:cdnv_test:pm\endcsname{1.31}
\expandafter\def\csname R@r50_simclr_all_e100:cka_hist\endcsname{0.22}
\expandafter\def\csname R@r50_simclr_all_e100:cka_hist:n\endcsname{1}
\expandafter\def\csname R@r50_simclr_all_e100:cka_hist:pm\endcsname{0.22}
\expandafter\def\csname R@r50_simclr_all_e100:cka_label\endcsname{0.47}
\expandafter\def\csname R@r50_simclr_all_e100:cka_label:n\endcsname{1}
\expandafter\def\csname R@r50_simclr_all_e100:cka_label:pm\endcsname{0.47}
\expandafter\def\csname R@r50_simclr_all_e100:ft\endcsname{85.6}
\expandafter\def\csname R@r50_simclr_all_e100:ft:n\endcsname{1}
\expandafter\def\csname R@r50_simclr_all_e100:ft:pm\endcsname{85.6}
\expandafter\def\csname R@r50_simclr_all_e100:knn\endcsname{80.4}
\expandafter\def\csname R@r50_simclr_all_e100:knn:n\endcsname{1}
\expandafter\def\csname R@r50_simclr_all_e100:knn:pm\endcsname{80.4}
\expandafter\def\csname R@r50_simclr_all_e100:linear_acc_gray\endcsname{84.7}
\expandafter\def\csname R@r50_simclr_all_e100:linear_acc_gray:n\endcsname{1}
\expandafter\def\csname R@r50_simclr_all_e100:linear_acc_gray:pm\endcsname{84.7}
\expandafter\def\csname R@r50_simclr_all_e100:lp5\endcsname{82.6}
\expandafter\def\csname R@r50_simclr_all_e100:lp50\endcsname{85.8}
\expandafter\def\csname R@r50_simclr_all_e100:lp50:n\endcsname{1}
\expandafter\def\csname R@r50_simclr_all_e100:lp50:pm\endcsname{85.8}
\expandafter\def\csname R@r50_simclr_all_e100:lp5:n\endcsname{1}
\expandafter\def\csname R@r50_simclr_all_e100:lp5:pm\endcsname{82.6}
\expandafter\def\csname R@r50_simclr_all_e100:lp5_train\endcsname{94.5}
\expandafter\def\csname R@r50_simclr_all_e100:lp5_train:n\endcsname{1}
\expandafter\def\csname R@r50_simclr_all_e100:lp5_train:pm\endcsname{94.5}
\expandafter\def\csname R@r50_simclr_all_e100:seen_cdnv\endcsname{1.29}
\expandafter\def\csname R@r50_simclr_all_e100:seen_cdnv:n\endcsname{1}
\expandafter\def\csname R@r50_simclr_all_e100:seen_cdnv:pm\endcsname{1.29}
\expandafter\def\csname R@r50_simclr_all_e100:test_cdnv\endcsname{1.31}
\expandafter\def\csname R@r50_simclr_all_e100:test_cdnv:n\endcsname{1}
\expandafter\def\csname R@r50_simclr_all_e100:test_cdnv:pm\endcsname{1.31}
\expandafter\def\csname R@r50_simclr_all_e100:time\endcsname{46}
\expandafter\def\csname R@r50_simclr_all_e10:cdnv_lab\endcsname{3.72}
\expandafter\def\csname R@r50_simclr_all_e10:cdnv_lab:n\endcsname{1}
\expandafter\def\csname R@r50_simclr_all_e10:cdnv_lab:pm\endcsname{3.72}
\expandafter\def\csname R@r50_simclr_all_e10:cdnv_rest\endcsname{3.90}
\expandafter\def\csname R@r50_simclr_all_e10:cdnv_rest:n\endcsname{1}
\expandafter\def\csname R@r50_simclr_all_e10:cdnv_rest:pm\endcsname{3.90}
\expandafter\def\csname R@r50_simclr_all_e10:cdnv_test\endcsname{3.74}
\expandafter\def\csname R@r50_simclr_all_e10:cdnv_test:n\endcsname{1}
\expandafter\def\csname R@r50_simclr_all_e10:cdnv_test:pm\endcsname{3.74}
\expandafter\def\csname R@r50_simclr_all_e10:cka_hist\endcsname{0.33}
\expandafter\def\csname R@r50_simclr_all_e10:cka_hist:n\endcsname{1}
\expandafter\def\csname R@r50_simclr_all_e10:cka_hist:pm\endcsname{0.33}
\expandafter\def\csname R@r50_simclr_all_e10:cka_label\endcsname{0.18}
\expandafter\def\csname R@r50_simclr_all_e10:cka_label:n\endcsname{1}
\expandafter\def\csname R@r50_simclr_all_e10:cka_label:pm\endcsname{0.18}
\expandafter\def\csname R@r50_simclr_all_e10:knn\endcsname{51.9}
\expandafter\def\csname R@r50_simclr_all_e10:knn:n\endcsname{1}
\expandafter\def\csname R@r50_simclr_all_e10:knn:pm\endcsname{51.9}
\expandafter\def\csname R@r50_simclr_all_e10:linear_acc_gray\endcsname{58.0}
\expandafter\def\csname R@r50_simclr_all_e10:linear_acc_gray:n\endcsname{1}
\expandafter\def\csname R@r50_simclr_all_e10:linear_acc_gray:pm\endcsname{58.0}
\expandafter\def\csname R@r50_simclr_all_e10:lp5\endcsname{54.7}
\expandafter\def\csname R@r50_simclr_all_e10:lp50\endcsname{61.7}
\expandafter\def\csname R@r50_simclr_all_e10:lp50:n\endcsname{1}
\expandafter\def\csname R@r50_simclr_all_e10:lp50:pm\endcsname{61.7}
\expandafter\def\csname R@r50_simclr_all_e10:lp5:n\endcsname{1}
\expandafter\def\csname R@r50_simclr_all_e10:lp5:pm\endcsname{54.7}
\expandafter\def\csname R@r50_simclr_all_e10:lp5_train\endcsname{66.6}
\expandafter\def\csname R@r50_simclr_all_e10:lp5_train:n\endcsname{1}
\expandafter\def\csname R@r50_simclr_all_e10:lp5_train:pm\endcsname{66.6}
\expandafter\def\csname R@r50_simclr_all_e10:seen_cdnv\endcsname{3.89}
\expandafter\def\csname R@r50_simclr_all_e10:seen_cdnv:n\endcsname{1}
\expandafter\def\csname R@r50_simclr_all_e10:seen_cdnv:pm\endcsname{3.89}
\expandafter\def\csname R@r50_simclr_all_e10:test_cdnv\endcsname{3.74}
\expandafter\def\csname R@r50_simclr_all_e10:test_cdnv:n\endcsname{1}
\expandafter\def\csname R@r50_simclr_all_e10:test_cdnv:pm\endcsname{3.74}
\expandafter\def\csname R@r50_simclr_all_e10:time\endcsname{6}
\expandafter\def\csname R@r50_simclr_all_e200:cdnv_lab\endcsname{1.66}
\expandafter\def\csname R@r50_simclr_all_e200:cdnv_lab:n\endcsname{3}
\expandafter\def\csname R@r50_simclr_all_e200:cdnv_lab:pm\endcsname{1.66\,$\pm$\,0.02}
\expandafter\def\csname R@r50_simclr_all_e200:cdnv_rest\endcsname{1.64}
\expandafter\def\csname R@r50_simclr_all_e200:cdnv_rest:n\endcsname{3}
\expandafter\def\csname R@r50_simclr_all_e200:cdnv_rest:pm\endcsname{1.64\,$\pm$\,0.02}
\expandafter\def\csname R@r50_simclr_all_e200:cdnv_test\endcsname{1.69}
\expandafter\def\csname R@r50_simclr_all_e200:cdnv_test:n\endcsname{3}
\expandafter\def\csname R@r50_simclr_all_e200:cdnv_test:pm\endcsname{1.69\,$\pm$\,0.02}
\expandafter\def\csname R@r50_simclr_all_e200:cka_hist\endcsname{0.18}
\expandafter\def\csname R@r50_simclr_all_e200:cka_hist:n\endcsname{3}
\expandafter\def\csname R@r50_simclr_all_e200:cka_hist:pm\endcsname{0.18\,$\pm$\,0.00}
\expandafter\def\csname R@r50_simclr_all_e200:cka_label\endcsname{0.51}
\expandafter\def\csname R@r50_simclr_all_e200:cka_label:n\endcsname{3}
\expandafter\def\csname R@r50_simclr_all_e200:cka_label:pm\endcsname{0.51\,$\pm$\,0.00}
\expandafter\def\csname R@r50_simclr_all_e200:ft\endcsname{89.4}
\expandafter\def\csname R@r50_simclr_all_e200:ft:n\endcsname{3}
\expandafter\def\csname R@r50_simclr_all_e200:ft:pm\endcsname{89.4\,$\pm$\,0.3}
\expandafter\def\csname R@r50_simclr_all_e200:knn\endcsname{86.9}
\expandafter\def\csname R@r50_simclr_all_e200:knn:n\endcsname{3}
\expandafter\def\csname R@r50_simclr_all_e200:knn:pm\endcsname{86.9\,$\pm$\,0.2}
\expandafter\def\csname R@r50_simclr_all_e200:linear_acc_gray\endcsname{88.5}
\expandafter\def\csname R@r50_simclr_all_e200:linear_acc_gray:n\endcsname{3}
\expandafter\def\csname R@r50_simclr_all_e200:linear_acc_gray:pm\endcsname{88.5\,$\pm$\,0.3}
\expandafter\def\csname R@r50_simclr_all_e200:lp5\endcsname{87.8}
\expandafter\def\csname R@r50_simclr_all_e200:lp50\endcsname{90.0}
\expandafter\def\csname R@r50_simclr_all_e200:lp50:n\endcsname{3}
\expandafter\def\csname R@r50_simclr_all_e200:lp50:pm\endcsname{90.0\,$\pm$\,0.1}
\expandafter\def\csname R@r50_simclr_all_e200:lp5:n\endcsname{3}
\expandafter\def\csname R@r50_simclr_all_e200:lp5:pm\endcsname{87.8\,$\pm$\,0.1}
\expandafter\def\csname R@r50_simclr_all_e200:lp5_train\endcsname{94.7}
\expandafter\def\csname R@r50_simclr_all_e200:lp5_train:n\endcsname{3}
\expandafter\def\csname R@r50_simclr_all_e200:lp5_train:pm\endcsname{94.7\,$\pm$\,3.7}
\expandafter\def\csname R@r50_simclr_all_e200:seen_cdnv\endcsname{1.64}
\expandafter\def\csname R@r50_simclr_all_e200:seen_cdnv:n\endcsname{3}
\expandafter\def\csname R@r50_simclr_all_e200:seen_cdnv:pm\endcsname{1.64\,$\pm$\,0.02}
\expandafter\def\csname R@r50_simclr_all_e200:test_cdnv\endcsname{1.69}
\expandafter\def\csname R@r50_simclr_all_e200:test_cdnv:n\endcsname{3}
\expandafter\def\csname R@r50_simclr_all_e200:test_cdnv:pm\endcsname{1.69\,$\pm$\,0.02}
\expandafter\def\csname R@r50_simclr_all_e200:time\endcsname{193}
\expandafter\def\csname R@r50_supcon_lab_f0.1_e100:cdnv_lab\endcsname{0.12}
\expandafter\def\csname R@r50_supcon_lab_f0.1_e100:cdnv_lab:n\endcsname{1}
\expandafter\def\csname R@r50_supcon_lab_f0.1_e100:cdnv_lab:pm\endcsname{0.12}
\expandafter\def\csname R@r50_supcon_lab_f0.1_e100:cdnv_rest\endcsname{0.42}
\expandafter\def\csname R@r50_supcon_lab_f0.1_e100:cdnv_rest:n\endcsname{1}
\expandafter\def\csname R@r50_supcon_lab_f0.1_e100:cdnv_rest:pm\endcsname{0.42}
\expandafter\def\csname R@r50_supcon_lab_f0.1_e100:cdnv_test\endcsname{0.43}
\expandafter\def\csname R@r50_supcon_lab_f0.1_e100:cdnv_test:n\endcsname{1}
\expandafter\def\csname R@r50_supcon_lab_f0.1_e100:cdnv_test:pm\endcsname{0.43}
\expandafter\def\csname R@r50_supcon_lab_f0.1_e100:cka_hist\endcsname{0.16}
\expandafter\def\csname R@r50_supcon_lab_f0.1_e100:cka_hist:n\endcsname{1}
\expandafter\def\csname R@r50_supcon_lab_f0.1_e100:cka_hist:pm\endcsname{0.16}
\expandafter\def\csname R@r50_supcon_lab_f0.1_e100:cka_label\endcsname{0.64}
\expandafter\def\csname R@r50_supcon_lab_f0.1_e100:cka_label:n\endcsname{1}
\expandafter\def\csname R@r50_supcon_lab_f0.1_e100:cka_label:pm\endcsname{0.64}
\expandafter\def\csname R@r50_supcon_lab_f0.1_e100:ft\endcsname{83.6}
\expandafter\def\csname R@r50_supcon_lab_f0.1_e100:ft:n\endcsname{1}
\expandafter\def\csname R@r50_supcon_lab_f0.1_e100:ft:pm\endcsname{83.6}
\expandafter\def\csname R@r50_supcon_lab_f0.1_e100:heldout_cdnv\endcsname{0.42}
\expandafter\def\csname R@r50_supcon_lab_f0.1_e100:heldout_cdnv:n\endcsname{1}
\expandafter\def\csname R@r50_supcon_lab_f0.1_e100:heldout_cdnv:pm\endcsname{0.42}
\expandafter\def\csname R@r50_supcon_lab_f0.1_e100:knn\endcsname{84.1}
\expandafter\def\csname R@r50_supcon_lab_f0.1_e100:knn:n\endcsname{1}
\expandafter\def\csname R@r50_supcon_lab_f0.1_e100:knn:pm\endcsname{84.1}
\expandafter\def\csname R@r50_supcon_lab_f0.1_e100:linear_acc_gray\endcsname{84.1}
\expandafter\def\csname R@r50_supcon_lab_f0.1_e100:linear_acc_gray:n\endcsname{1}
\expandafter\def\csname R@r50_supcon_lab_f0.1_e100:linear_acc_gray:pm\endcsname{84.1}
\expandafter\def\csname R@r50_supcon_lab_f0.1_e100:lp5\endcsname{82.9}
\expandafter\def\csname R@r50_supcon_lab_f0.1_e100:lp50\endcsname{86.4}
\expandafter\def\csname R@r50_supcon_lab_f0.1_e100:lp50:n\endcsname{1}
\expandafter\def\csname R@r50_supcon_lab_f0.1_e100:lp50:pm\endcsname{86.4}
\expandafter\def\csname R@r50_supcon_lab_f0.1_e100:lp5:n\endcsname{1}
\expandafter\def\csname R@r50_supcon_lab_f0.1_e100:lp5:pm\endcsname{82.9}
\expandafter\def\csname R@r50_supcon_lab_f0.1_e100:lp5_train\endcsname{100.0}
\expandafter\def\csname R@r50_supcon_lab_f0.1_e100:lp5_train:n\endcsname{1}
\expandafter\def\csname R@r50_supcon_lab_f0.1_e100:lp5_train:pm\endcsname{100.0}
\expandafter\def\csname R@r50_supcon_lab_f0.1_e100:seen_cdnv\endcsname{0.12}
\expandafter\def\csname R@r50_supcon_lab_f0.1_e100:seen_cdnv:n\endcsname{1}
\expandafter\def\csname R@r50_supcon_lab_f0.1_e100:seen_cdnv:pm\endcsname{0.12}
\expandafter\def\csname R@r50_supcon_lab_f0.1_e100:test_cdnv\endcsname{0.43}
\expandafter\def\csname R@r50_supcon_lab_f0.1_e100:test_cdnv:n\endcsname{1}
\expandafter\def\csname R@r50_supcon_lab_f0.1_e100:test_cdnv:pm\endcsname{0.43}
\expandafter\def\csname R@r50_supcon_lab_f0.1_e100:time\endcsname{45}
\expandafter\def\csname R@r50_supcon_lab_f0.1_e10:cdnv_lab\endcsname{1.09}
\expandafter\def\csname R@r50_supcon_lab_f0.1_e10:cdnv_lab:n\endcsname{1}
\expandafter\def\csname R@r50_supcon_lab_f0.1_e10:cdnv_lab:pm\endcsname{1.09}
\expandafter\def\csname R@r50_supcon_lab_f0.1_e10:cdnv_rest\endcsname{2.06}
\expandafter\def\csname R@r50_supcon_lab_f0.1_e10:cdnv_rest:n\endcsname{1}
\expandafter\def\csname R@r50_supcon_lab_f0.1_e10:cdnv_rest:pm\endcsname{2.06}
\expandafter\def\csname R@r50_supcon_lab_f0.1_e10:cdnv_test\endcsname{1.80}
\expandafter\def\csname R@r50_supcon_lab_f0.1_e10:cdnv_test:n\endcsname{1}
\expandafter\def\csname R@r50_supcon_lab_f0.1_e10:cdnv_test:pm\endcsname{1.80}
\expandafter\def\csname R@r50_supcon_lab_f0.1_e10:cka_hist\endcsname{0.17}
\expandafter\def\csname R@r50_supcon_lab_f0.1_e10:cka_hist:n\endcsname{1}
\expandafter\def\csname R@r50_supcon_lab_f0.1_e10:cka_hist:pm\endcsname{0.17}
\expandafter\def\csname R@r50_supcon_lab_f0.1_e10:cka_label\endcsname{0.30}
\expandafter\def\csname R@r50_supcon_lab_f0.1_e10:cka_label:n\endcsname{1}
\expandafter\def\csname R@r50_supcon_lab_f0.1_e10:cka_label:pm\endcsname{0.30}
\expandafter\def\csname R@r50_supcon_lab_f0.1_e10:heldout_cdnv\endcsname{2.06}
\expandafter\def\csname R@r50_supcon_lab_f0.1_e10:heldout_cdnv:n\endcsname{1}
\expandafter\def\csname R@r50_supcon_lab_f0.1_e10:heldout_cdnv:pm\endcsname{2.06}
\expandafter\def\csname R@r50_supcon_lab_f0.1_e10:knn\endcsname{70.5}
\expandafter\def\csname R@r50_supcon_lab_f0.1_e10:knn:n\endcsname{1}
\expandafter\def\csname R@r50_supcon_lab_f0.1_e10:knn:pm\endcsname{70.5}
\expandafter\def\csname R@r50_supcon_lab_f0.1_e10:linear_acc_gray\endcsname{70.8}
\expandafter\def\csname R@r50_supcon_lab_f0.1_e10:linear_acc_gray:n\endcsname{1}
\expandafter\def\csname R@r50_supcon_lab_f0.1_e10:linear_acc_gray:pm\endcsname{70.8}
\expandafter\def\csname R@r50_supcon_lab_f0.1_e10:lp5\endcsname{70.7}
\expandafter\def\csname R@r50_supcon_lab_f0.1_e10:lp50\endcsname{74.3}
\expandafter\def\csname R@r50_supcon_lab_f0.1_e10:lp50:n\endcsname{1}
\expandafter\def\csname R@r50_supcon_lab_f0.1_e10:lp50:pm\endcsname{74.3}
\expandafter\def\csname R@r50_supcon_lab_f0.1_e10:lp5:n\endcsname{1}
\expandafter\def\csname R@r50_supcon_lab_f0.1_e10:lp5:pm\endcsname{70.7}
\expandafter\def\csname R@r50_supcon_lab_f0.1_e10:lp5_train\endcsname{90.3}
\expandafter\def\csname R@r50_supcon_lab_f0.1_e10:lp5_train:n\endcsname{1}
\expandafter\def\csname R@r50_supcon_lab_f0.1_e10:lp5_train:pm\endcsname{90.3}
\expandafter\def\csname R@r50_supcon_lab_f0.1_e10:seen_cdnv\endcsname{1.09}
\expandafter\def\csname R@r50_supcon_lab_f0.1_e10:seen_cdnv:n\endcsname{1}
\expandafter\def\csname R@r50_supcon_lab_f0.1_e10:seen_cdnv:pm\endcsname{1.09}
\expandafter\def\csname R@r50_supcon_lab_f0.1_e10:test_cdnv\endcsname{1.80}
\expandafter\def\csname R@r50_supcon_lab_f0.1_e10:test_cdnv:n\endcsname{1}
\expandafter\def\csname R@r50_supcon_lab_f0.1_e10:test_cdnv:pm\endcsname{1.80}
\expandafter\def\csname R@r50_supcon_lab_f0.1_e10:time\endcsname{6}
\expandafter\def\csname R@r50_supcon_lab_f0.1_e10_lr0.05:cdnv_lab\endcsname{8.66}
\expandafter\def\csname R@r50_supcon_lab_f0.1_e10_lr0.05:cdnv_lab:n\endcsname{1}
\expandafter\def\csname R@r50_supcon_lab_f0.1_e10_lr0.05:cdnv_lab:pm\endcsname{8.66}
\expandafter\def\csname R@r50_supcon_lab_f0.1_e10_lr0.05:cdnv_rest\endcsname{9.57}
\expandafter\def\csname R@r50_supcon_lab_f0.1_e10_lr0.05:cdnv_rest:n\endcsname{1}
\expandafter\def\csname R@r50_supcon_lab_f0.1_e10_lr0.05:cdnv_rest:pm\endcsname{9.57}
\expandafter\def\csname R@r50_supcon_lab_f0.1_e10_lr0.05:cdnv_test\endcsname{7.82}
\expandafter\def\csname R@r50_supcon_lab_f0.1_e10_lr0.05:cdnv_test:n\endcsname{1}
\expandafter\def\csname R@r50_supcon_lab_f0.1_e10_lr0.05:cdnv_test:pm\endcsname{7.82}
\expandafter\def\csname R@r50_supcon_lab_f0.1_e10_lr0.05:cka_hist\endcsname{0.08}
\expandafter\def\csname R@r50_supcon_lab_f0.1_e10_lr0.05:cka_hist:n\endcsname{1}
\expandafter\def\csname R@r50_supcon_lab_f0.1_e10_lr0.05:cka_hist:pm\endcsname{0.08}
\expandafter\def\csname R@r50_supcon_lab_f0.1_e10_lr0.05:cka_label\endcsname{0.06}
\expandafter\def\csname R@r50_supcon_lab_f0.1_e10_lr0.05:cka_label:n\endcsname{1}
\expandafter\def\csname R@r50_supcon_lab_f0.1_e10_lr0.05:cka_label:pm\endcsname{0.06}
\expandafter\def\csname R@r50_supcon_lab_f0.1_e10_lr0.05:heldout_cdnv\endcsname{9.57}
\expandafter\def\csname R@r50_supcon_lab_f0.1_e10_lr0.05:heldout_cdnv:n\endcsname{1}
\expandafter\def\csname R@r50_supcon_lab_f0.1_e10_lr0.05:heldout_cdnv:pm\endcsname{9.57}
\expandafter\def\csname R@r50_supcon_lab_f0.1_e10_lr0.05:knn\endcsname{55.0}
\expandafter\def\csname R@r50_supcon_lab_f0.1_e10_lr0.05:knn:n\endcsname{1}
\expandafter\def\csname R@r50_supcon_lab_f0.1_e10_lr0.05:knn:pm\endcsname{55.0}
\expandafter\def\csname R@r50_supcon_lab_f0.1_e10_lr0.05:linear_acc_gray\endcsname{52.1}
\expandafter\def\csname R@r50_supcon_lab_f0.1_e10_lr0.05:linear_acc_gray:n\endcsname{1}
\expandafter\def\csname R@r50_supcon_lab_f0.1_e10_lr0.05:linear_acc_gray:pm\endcsname{52.1}
\expandafter\def\csname R@r50_supcon_lab_f0.1_e10_lr0.05:lp5\endcsname{55.5}
\expandafter\def\csname R@r50_supcon_lab_f0.1_e10_lr0.05:lp50\endcsname{59.3}
\expandafter\def\csname R@r50_supcon_lab_f0.1_e10_lr0.05:lp50:n\endcsname{1}
\expandafter\def\csname R@r50_supcon_lab_f0.1_e10_lr0.05:lp50:pm\endcsname{59.3}
\expandafter\def\csname R@r50_supcon_lab_f0.1_e10_lr0.05:lp5:n\endcsname{1}
\expandafter\def\csname R@r50_supcon_lab_f0.1_e10_lr0.05:lp5:pm\endcsname{55.5}
\expandafter\def\csname R@r50_supcon_lab_f0.1_e10_lr0.05:lp5_train\endcsname{76.0}
\expandafter\def\csname R@r50_supcon_lab_f0.1_e10_lr0.05:lp5_train:n\endcsname{1}
\expandafter\def\csname R@r50_supcon_lab_f0.1_e10_lr0.05:lp5_train:pm\endcsname{76.0}
\expandafter\def\csname R@r50_supcon_lab_f0.1_e10_lr0.05:seen_cdnv\endcsname{8.66}
\expandafter\def\csname R@r50_supcon_lab_f0.1_e10_lr0.05:seen_cdnv:n\endcsname{1}
\expandafter\def\csname R@r50_supcon_lab_f0.1_e10_lr0.05:seen_cdnv:pm\endcsname{8.66}
\expandafter\def\csname R@r50_supcon_lab_f0.1_e10_lr0.05:test_cdnv\endcsname{7.82}
\expandafter\def\csname R@r50_supcon_lab_f0.1_e10_lr0.05:test_cdnv:n\endcsname{1}
\expandafter\def\csname R@r50_supcon_lab_f0.1_e10_lr0.05:test_cdnv:pm\endcsname{7.82}
\expandafter\def\csname R@r50_supcon_lab_f0.1_e10_lr0.05:time\endcsname{6}
\expandafter\def\csname R@r50_supcon_lab_f0.1_e200:cdnv_lab\endcsname{0.16}
\expandafter\def\csname R@r50_supcon_lab_f0.1_e200:cdnv_lab:n\endcsname{3}
\expandafter\def\csname R@r50_supcon_lab_f0.1_e200:cdnv_lab:pm\endcsname{0.16\,$\pm$\,0.00}
\expandafter\def\csname R@r50_supcon_lab_f0.1_e200:cdnv_rest\endcsname{0.55}
\expandafter\def\csname R@r50_supcon_lab_f0.1_e200:cdnv_rest:n\endcsname{3}
\expandafter\def\csname R@r50_supcon_lab_f0.1_e200:cdnv_rest:pm\endcsname{0.55\,$\pm$\,0.02}
\expandafter\def\csname R@r50_supcon_lab_f0.1_e200:cdnv_test\endcsname{0.56}
\expandafter\def\csname R@r50_supcon_lab_f0.1_e200:cdnv_test:n\endcsname{3}
\expandafter\def\csname R@r50_supcon_lab_f0.1_e200:cdnv_test:pm\endcsname{0.56\,$\pm$\,0.01}
\expandafter\def\csname R@r50_supcon_lab_f0.1_e200:cka_hist\endcsname{0.15}
\expandafter\def\csname R@r50_supcon_lab_f0.1_e200:cka_hist:n\endcsname{3}
\expandafter\def\csname R@r50_supcon_lab_f0.1_e200:cka_hist:pm\endcsname{0.15\,$\pm$\,0.00}
\expandafter\def\csname R@r50_supcon_lab_f0.1_e200:cka_label\endcsname{0.63}
\expandafter\def\csname R@r50_supcon_lab_f0.1_e200:cka_label:n\endcsname{3}
\expandafter\def\csname R@r50_supcon_lab_f0.1_e200:cka_label:pm\endcsname{0.63\,$\pm$\,0.00}
\expandafter\def\csname R@r50_supcon_lab_f0.1_e200:ft\endcsname{83.2}
\expandafter\def\csname R@r50_supcon_lab_f0.1_e200:ft:n\endcsname{3}
\expandafter\def\csname R@r50_supcon_lab_f0.1_e200:ft:pm\endcsname{83.2\,$\pm$\,0.1}
\expandafter\def\csname R@r50_supcon_lab_f0.1_e200:heldout_cdnv\endcsname{0.55}
\expandafter\def\csname R@r50_supcon_lab_f0.1_e200:heldout_cdnv:n\endcsname{3}
\expandafter\def\csname R@r50_supcon_lab_f0.1_e200:heldout_cdnv:pm\endcsname{0.55\,$\pm$\,0.02}
\expandafter\def\csname R@r50_supcon_lab_f0.1_e200:knn\endcsname{83.4}
\expandafter\def\csname R@r50_supcon_lab_f0.1_e200:knn:n\endcsname{3}
\expandafter\def\csname R@r50_supcon_lab_f0.1_e200:knn:pm\endcsname{83.4\,$\pm$\,0.1}
\expandafter\def\csname R@r50_supcon_lab_f0.1_e200:linear_acc_gray\endcsname{83.9}
\expandafter\def\csname R@r50_supcon_lab_f0.1_e200:linear_acc_gray:n\endcsname{3}
\expandafter\def\csname R@r50_supcon_lab_f0.1_e200:linear_acc_gray:pm\endcsname{83.9\,$\pm$\,0.1}
\expandafter\def\csname R@r50_supcon_lab_f0.1_e200:lp5\endcsname{82.5}
\expandafter\def\csname R@r50_supcon_lab_f0.1_e200:lp50\endcsname{85.7}
\expandafter\def\csname R@r50_supcon_lab_f0.1_e200:lp50:n\endcsname{3}
\expandafter\def\csname R@r50_supcon_lab_f0.1_e200:lp50:pm\endcsname{85.7\,$\pm$\,0.2}
\expandafter\def\csname R@r50_supcon_lab_f0.1_e200:lp5:n\endcsname{3}
\expandafter\def\csname R@r50_supcon_lab_f0.1_e200:lp5:pm\endcsname{82.5\,$\pm$\,0.2}
\expandafter\def\csname R@r50_supcon_lab_f0.1_e200:lp5_train\endcsname{100.0}
\expandafter\def\csname R@r50_supcon_lab_f0.1_e200:lp5_train:n\endcsname{3}
\expandafter\def\csname R@r50_supcon_lab_f0.1_e200:lp5_train:pm\endcsname{100.0\,$\pm$\,0.0}
\expandafter\def\csname R@r50_supcon_lab_f0.1_e200:seen_cdnv\endcsname{0.16}
\expandafter\def\csname R@r50_supcon_lab_f0.1_e200:seen_cdnv:n\endcsname{3}
\expandafter\def\csname R@r50_supcon_lab_f0.1_e200:seen_cdnv:pm\endcsname{0.16\,$\pm$\,0.00}
\expandafter\def\csname R@r50_supcon_lab_f0.1_e200:test_cdnv\endcsname{0.56}
\expandafter\def\csname R@r50_supcon_lab_f0.1_e200:test_cdnv:n\endcsname{3}
\expandafter\def\csname R@r50_supcon_lab_f0.1_e200:test_cdnv:pm\endcsname{0.56\,$\pm$\,0.01}
\expandafter\def\csname R@r50_supcon_lab_f0.1_e200:time\endcsname{189}
\expandafter\def\csname R@r50_supcon_lab_f0.1_steps900:cdnv_lab\endcsname{1.08}
\expandafter\def\csname R@r50_supcon_lab_f0.1_steps900:cdnv_lab:n\endcsname{1}
\expandafter\def\csname R@r50_supcon_lab_f0.1_steps900:cdnv_lab:pm\endcsname{1.08}
\expandafter\def\csname R@r50_supcon_lab_f0.1_steps900:cdnv_rest\endcsname{6.83}
\expandafter\def\csname R@r50_supcon_lab_f0.1_steps900:cdnv_rest:n\endcsname{1}
\expandafter\def\csname R@r50_supcon_lab_f0.1_steps900:cdnv_rest:pm\endcsname{6.83}
\expandafter\def\csname R@r50_supcon_lab_f0.1_steps900:cdnv_test\endcsname{1.72}
\expandafter\def\csname R@r50_supcon_lab_f0.1_steps900:cdnv_test:n\endcsname{1}
\expandafter\def\csname R@r50_supcon_lab_f0.1_steps900:cdnv_test:pm\endcsname{1.72}
\expandafter\def\csname R@r50_supcon_lab_f0.1_steps900:cka_hist\endcsname{0.25}
\expandafter\def\csname R@r50_supcon_lab_f0.1_steps900:cka_hist:n\endcsname{1}
\expandafter\def\csname R@r50_supcon_lab_f0.1_steps900:cka_hist:pm\endcsname{0.25}
\expandafter\def\csname R@r50_supcon_lab_f0.1_steps900:cka_label\endcsname{0.43}
\expandafter\def\csname R@r50_supcon_lab_f0.1_steps900:cka_label:n\endcsname{1}
\expandafter\def\csname R@r50_supcon_lab_f0.1_steps900:cka_label:pm\endcsname{0.43}
\expandafter\def\csname R@r50_supcon_lab_f0.1_steps900:heldout_cdnv\endcsname{6.82}
\expandafter\def\csname R@r50_supcon_lab_f0.1_steps900:heldout_cdnv:n\endcsname{1}
\expandafter\def\csname R@r50_supcon_lab_f0.1_steps900:heldout_cdnv:pm\endcsname{6.82}
\expandafter\def\csname R@r50_supcon_lab_f0.1_steps900:knn\endcsname{68.8}
\expandafter\def\csname R@r50_supcon_lab_f0.1_steps900:knn:n\endcsname{1}
\expandafter\def\csname R@r50_supcon_lab_f0.1_steps900:knn:pm\endcsname{68.8}
\expandafter\def\csname R@r50_supcon_lab_f0.1_steps900:linear_acc_gray\endcsname{69.1}
\expandafter\def\csname R@r50_supcon_lab_f0.1_steps900:linear_acc_gray:n\endcsname{1}
\expandafter\def\csname R@r50_supcon_lab_f0.1_steps900:linear_acc_gray:pm\endcsname{69.1}
\expandafter\def\csname R@r50_supcon_lab_f0.1_steps900:lp5\endcsname{68.9}
\expandafter\def\csname R@r50_supcon_lab_f0.1_steps900:lp50\endcsname{73.2}
\expandafter\def\csname R@r50_supcon_lab_f0.1_steps900:lp50:n\endcsname{1}
\expandafter\def\csname R@r50_supcon_lab_f0.1_steps900:lp50:pm\endcsname{73.2}
\expandafter\def\csname R@r50_supcon_lab_f0.1_steps900:lp5:n\endcsname{1}
\expandafter\def\csname R@r50_supcon_lab_f0.1_steps900:lp5:pm\endcsname{68.9}
\expandafter\def\csname R@r50_supcon_lab_f0.1_steps900:lp5_train\endcsname{87.7}
\expandafter\def\csname R@r50_supcon_lab_f0.1_steps900:lp5_train:n\endcsname{1}
\expandafter\def\csname R@r50_supcon_lab_f0.1_steps900:lp5_train:pm\endcsname{87.7}
\expandafter\def\csname R@r50_supcon_lab_f0.1_steps900:seen_cdnv\endcsname{1.08}
\expandafter\def\csname R@r50_supcon_lab_f0.1_steps900:seen_cdnv:n\endcsname{1}
\expandafter\def\csname R@r50_supcon_lab_f0.1_steps900:seen_cdnv:pm\endcsname{1.08}
\expandafter\def\csname R@r50_supcon_lab_f0.1_steps900:test_cdnv\endcsname{1.72}
\expandafter\def\csname R@r50_supcon_lab_f0.1_steps900:test_cdnv:n\endcsname{1}
\expandafter\def\csname R@r50_supcon_lab_f0.1_steps900:test_cdnv:pm\endcsname{1.72}
\expandafter\def\csname R@r50_supcon_lab_f0.1_steps900:time\endcsname{10}
\expandafter\def\csname R@r50_supcon_lab_f0.1_steps900_lr0.05:cdnv_lab\endcsname{10.26}
\expandafter\def\csname R@r50_supcon_lab_f0.1_steps900_lr0.05:cdnv_lab:n\endcsname{1}
\expandafter\def\csname R@r50_supcon_lab_f0.1_steps900_lr0.05:cdnv_lab:pm\endcsname{10.26}
\expandafter\def\csname R@r50_supcon_lab_f0.1_steps900_lr0.05:cdnv_rest\endcsname{12.16}
\expandafter\def\csname R@r50_supcon_lab_f0.1_steps900_lr0.05:cdnv_rest:n\endcsname{1}
\expandafter\def\csname R@r50_supcon_lab_f0.1_steps900_lr0.05:cdnv_rest:pm\endcsname{12.16}
\expandafter\def\csname R@r50_supcon_lab_f0.1_steps900_lr0.05:cdnv_test\endcsname{16.82}
\expandafter\def\csname R@r50_supcon_lab_f0.1_steps900_lr0.05:cdnv_test:n\endcsname{1}
\expandafter\def\csname R@r50_supcon_lab_f0.1_steps900_lr0.05:cdnv_test:pm\endcsname{16.82}
\expandafter\def\csname R@r50_supcon_lab_f0.1_steps900_lr0.05:cka_hist\endcsname{0.038}
\expandafter\def\csname R@r50_supcon_lab_f0.1_steps900_lr0.05:cka_hist:n\endcsname{1}
\expandafter\def\csname R@r50_supcon_lab_f0.1_steps900_lr0.05:cka_hist:pm\endcsname{0.038}
\expandafter\def\csname R@r50_supcon_lab_f0.1_steps900_lr0.05:cka_label\endcsname{0.029}
\expandafter\def\csname R@r50_supcon_lab_f0.1_steps900_lr0.05:cka_label:n\endcsname{1}
\expandafter\def\csname R@r50_supcon_lab_f0.1_steps900_lr0.05:cka_label:pm\endcsname{0.029}
\expandafter\def\csname R@r50_supcon_lab_f0.1_steps900_lr0.05:heldout_cdnv\endcsname{12.16}
\expandafter\def\csname R@r50_supcon_lab_f0.1_steps900_lr0.05:heldout_cdnv:n\endcsname{1}
\expandafter\def\csname R@r50_supcon_lab_f0.1_steps900_lr0.05:heldout_cdnv:pm\endcsname{12.16}
\expandafter\def\csname R@r50_supcon_lab_f0.1_steps900_lr0.05:knn\endcsname{54.6}
\expandafter\def\csname R@r50_supcon_lab_f0.1_steps900_lr0.05:knn:n\endcsname{1}
\expandafter\def\csname R@r50_supcon_lab_f0.1_steps900_lr0.05:knn:pm\endcsname{54.6}
\expandafter\def\csname R@r50_supcon_lab_f0.1_steps900_lr0.05:linear_acc_gray\endcsname{51.6}
\expandafter\def\csname R@r50_supcon_lab_f0.1_steps900_lr0.05:linear_acc_gray:n\endcsname{1}
\expandafter\def\csname R@r50_supcon_lab_f0.1_steps900_lr0.05:linear_acc_gray:pm\endcsname{51.6}
\expandafter\def\csname R@r50_supcon_lab_f0.1_steps900_lr0.05:lp5\endcsname{54.5}
\expandafter\def\csname R@r50_supcon_lab_f0.1_steps900_lr0.05:lp50\endcsname{58.8}
\expandafter\def\csname R@r50_supcon_lab_f0.1_steps900_lr0.05:lp50:n\endcsname{1}
\expandafter\def\csname R@r50_supcon_lab_f0.1_steps900_lr0.05:lp50:pm\endcsname{58.8}
\expandafter\def\csname R@r50_supcon_lab_f0.1_steps900_lr0.05:lp5:n\endcsname{1}
\expandafter\def\csname R@r50_supcon_lab_f0.1_steps900_lr0.05:lp5:pm\endcsname{54.5}
\expandafter\def\csname R@r50_supcon_lab_f0.1_steps900_lr0.05:lp5_train\endcsname{74.6}
\expandafter\def\csname R@r50_supcon_lab_f0.1_steps900_lr0.05:lp5_train:n\endcsname{1}
\expandafter\def\csname R@r50_supcon_lab_f0.1_steps900_lr0.05:lp5_train:pm\endcsname{74.6}
\expandafter\def\csname R@r50_supcon_lab_f0.1_steps900_lr0.05:seen_cdnv\endcsname{10.26}
\expandafter\def\csname R@r50_supcon_lab_f0.1_steps900_lr0.05:seen_cdnv:n\endcsname{1}
\expandafter\def\csname R@r50_supcon_lab_f0.1_steps900_lr0.05:seen_cdnv:pm\endcsname{10.26}
\expandafter\def\csname R@r50_supcon_lab_f0.1_steps900_lr0.05:test_cdnv\endcsname{16.82}
\expandafter\def\csname R@r50_supcon_lab_f0.1_steps900_lr0.05:test_cdnv:n\endcsname{1}
\expandafter\def\csname R@r50_supcon_lab_f0.1_steps900_lr0.05:test_cdnv:pm\endcsname{16.82}
\expandafter\def\csname R@r50_supcon_lab_f0.1_steps900_lr0.05:time\endcsname{10}
\expandafter\def\csname R@r50_union_f0.1_e100:cdnv_lab\endcsname{0.34}
\expandafter\def\csname R@r50_union_f0.1_e100:cdnv_lab:n\endcsname{1}
\expandafter\def\csname R@r50_union_f0.1_e100:cdnv_lab:pm\endcsname{0.34}
\expandafter\def\csname R@r50_union_f0.1_e100:cdnv_rest\endcsname{1.50}
\expandafter\def\csname R@r50_union_f0.1_e100:cdnv_rest:n\endcsname{1}
\expandafter\def\csname R@r50_union_f0.1_e100:cdnv_rest:pm\endcsname{1.50}
\expandafter\def\csname R@r50_union_f0.1_e100:cdnv_test\endcsname{1.46}
\expandafter\def\csname R@r50_union_f0.1_e100:cdnv_test:n\endcsname{1}
\expandafter\def\csname R@r50_union_f0.1_e100:cdnv_test:pm\endcsname{1.46}
\expandafter\def\csname R@r50_union_f0.1_e100:cka_hist\endcsname{0.20}
\expandafter\def\csname R@r50_union_f0.1_e100:cka_hist:n\endcsname{1}
\expandafter\def\csname R@r50_union_f0.1_e100:cka_hist:pm\endcsname{0.20}
\expandafter\def\csname R@r50_union_f0.1_e100:cka_label\endcsname{0.49}
\expandafter\def\csname R@r50_union_f0.1_e100:cka_label:n\endcsname{1}
\expandafter\def\csname R@r50_union_f0.1_e100:cka_label:pm\endcsname{0.49}
\expandafter\def\csname R@r50_union_f0.1_e100:ft\endcsname{82.4}
\expandafter\def\csname R@r50_union_f0.1_e100:ft:n\endcsname{1}
\expandafter\def\csname R@r50_union_f0.1_e100:ft:pm\endcsname{82.4}
\expandafter\def\csname R@r50_union_f0.1_e100:knn\endcsname{84.2}
\expandafter\def\csname R@r50_union_f0.1_e100:knn:n\endcsname{1}
\expandafter\def\csname R@r50_union_f0.1_e100:knn:pm\endcsname{84.2}
\expandafter\def\csname R@r50_union_f0.1_e100:linear_acc_gray\endcsname{85.7}
\expandafter\def\csname R@r50_union_f0.1_e100:linear_acc_gray:n\endcsname{1}
\expandafter\def\csname R@r50_union_f0.1_e100:linear_acc_gray:pm\endcsname{85.7}
\expandafter\def\csname R@r50_union_f0.1_e100:lp5\endcsname{81.2}
\expandafter\def\csname R@r50_union_f0.1_e100:lp50\endcsname{87.2}
\expandafter\def\csname R@r50_union_f0.1_e100:lp50:n\endcsname{1}
\expandafter\def\csname R@r50_union_f0.1_e100:lp50:pm\endcsname{87.2}
\expandafter\def\csname R@r50_union_f0.1_e100:lp5:n\endcsname{1}
\expandafter\def\csname R@r50_union_f0.1_e100:lp5:pm\endcsname{81.2}
\expandafter\def\csname R@r50_union_f0.1_e100:lp5_train\endcsname{100.0}
\expandafter\def\csname R@r50_union_f0.1_e100:lp5_train:n\endcsname{1}
\expandafter\def\csname R@r50_union_f0.1_e100:lp5_train:pm\endcsname{100.0}
\expandafter\def\csname R@r50_union_f0.1_e100:seen_cdnv\endcsname{1.43}
\expandafter\def\csname R@r50_union_f0.1_e100:seen_cdnv:n\endcsname{1}
\expandafter\def\csname R@r50_union_f0.1_e100:seen_cdnv:pm\endcsname{1.43}
\expandafter\def\csname R@r50_union_f0.1_e100:test_cdnv\endcsname{1.46}
\expandafter\def\csname R@r50_union_f0.1_e100:test_cdnv:n\endcsname{1}
\expandafter\def\csname R@r50_union_f0.1_e100:test_cdnv:pm\endcsname{1.46}
\expandafter\def\csname R@r50_union_f0.1_e100:time\endcsname{55}
\expandafter\def\csname R@r50_union_f0.1_e200:cka_hist\endcsname{0.20}
\expandafter\def\csname R@r50_union_f0.1_e200:cka_hist:n\endcsname{3}
\expandafter\def\csname R@r50_union_f0.1_e200:cka_hist:pm\endcsname{0.20\,$\pm$\,0.00}
\expandafter\def\csname R@r50_union_f0.1_e200:cka_label\endcsname{0.49}
\expandafter\def\csname R@r50_union_f0.1_e200:cka_label:n\endcsname{3}
\expandafter\def\csname R@r50_union_f0.1_e200:cka_label:pm\endcsname{0.49\,$\pm$\,0.00}
\expandafter\def\csname R@r50_union_f0.1_e200:ft\endcsname{81.2}
\expandafter\def\csname R@r50_union_f0.1_e200:ft:n\endcsname{3}
\expandafter\def\csname R@r50_union_f0.1_e200:ft:pm\endcsname{81.2\,$\pm$\,0.5}
\expandafter\def\csname R@r50_union_f0.1_e200:knn\endcsname{85.0}
\expandafter\def\csname R@r50_union_f0.1_e200:knn:n\endcsname{3}
\expandafter\def\csname R@r50_union_f0.1_e200:knn:pm\endcsname{85.0\,$\pm$\,0.2}
\expandafter\def\csname R@r50_union_f0.1_e200:linear_acc_gray\endcsname{86.8}
\expandafter\def\csname R@r50_union_f0.1_e200:linear_acc_gray:n\endcsname{3}
\expandafter\def\csname R@r50_union_f0.1_e200:linear_acc_gray:pm\endcsname{86.8\,$\pm$\,0.3}
\expandafter\def\csname R@r50_union_f0.1_e200:lp5\endcsname{79.4}
\expandafter\def\csname R@r50_union_f0.1_e200:lp50\endcsname{87.9}
\expandafter\def\csname R@r50_union_f0.1_e200:lp50:n\endcsname{3}
\expandafter\def\csname R@r50_union_f0.1_e200:lp50:pm\endcsname{87.9\,$\pm$\,0.1}
\expandafter\def\csname R@r50_union_f0.1_e200:lp5:n\endcsname{3}
\expandafter\def\csname R@r50_union_f0.1_e200:lp5:pm\endcsname{79.4\,$\pm$\,0.6}
\expandafter\def\csname R@r50_union_f0.1_e200:seen_cdnv\endcsname{2.13}
\expandafter\def\csname R@r50_union_f0.1_e200:seen_cdnv:n\endcsname{3}
\expandafter\def\csname R@r50_union_f0.1_e200:seen_cdnv:pm\endcsname{2.13\,$\pm$\,0.02}
\expandafter\def\csname R@r50_union_f0.1_e200:test_cdnv\endcsname{2.10}
\expandafter\def\csname R@r50_union_f0.1_e200:test_cdnv:n\endcsname{3}
\expandafter\def\csname R@r50_union_f0.1_e200:test_cdnv:pm\endcsname{2.10\,$\pm$\,0.03}
\expandafter\def\csname R@r50_union_f0.1_e200:time\endcsname{157}
\expandafter\def\csname R@reg:best\endcsname{84.4}
\expandafter\def\csname R@reg:best:d\endcsname{0.4}
\expandafter\def\csname R@reg:best:lp5\endcsname{82.2}
\expandafter\def\csname R@reg:best:name\endcsname{weight decay $10^{\ensuremath{-}3}$}
\expandafter\def\csname R@reg:knndrop\endcsname{0.2}
\expandafter\def\csname R@reg:range\endcsname{83.4--84.4}
\expandafter\def\csname R@rerun:supcon_lab_f0.1_e100:maxdiff\endcsname{0.5}
\expandafter\def\csname R@rerun:supcon_lab_f0.1_e100:meandiff\endcsname{0.3}
\expandafter\def\csname R@rerun:union_f0.1_e100:maxdiff\endcsname{0.3}
\expandafter\def\csname R@rerun:union_f0.1_e100:meandiff\endcsname{0.1}
\expandafter\def\csname R@rho:all:radius_simclr:sub\endcsname{\ensuremath{-}0.36}
\expandafter\def\csname R@rho:all:radius_simclr:sub:n\endcsname{30}
\expandafter\def\csname R@rho:all:radius_simclr:sub:p\endcsname{0.048}
\expandafter\def\csname R@rho:all:radius_simclr:supcon\endcsname{\ensuremath{-}0.62}
\expandafter\def\csname R@rho:all:radius_simclr:supcon:n\endcsname{30}
\expandafter\def\csname R@rho:all:radius_simclr:supcon:p\endcsname{$<$0.001}
\expandafter\def\csname R@rho:all:radius_simclr:supcon_lp5\endcsname{\ensuremath{-}0.90}
\expandafter\def\csname R@rho:all:radius_simclr:supcon_lp5:n\endcsname{30}
\expandafter\def\csname R@rho:all:radius_simclr:supcon_lp5:p\endcsname{$<$0.001}
\expandafter\def\csname R@rho:all:radius_supervised:sub\endcsname{+0.78}
\expandafter\def\csname R@rho:all:radius_supervised:sub:n\endcsname{30}
\expandafter\def\csname R@rho:all:radius_supervised:sub:p\endcsname{$<$0.001}
\expandafter\def\csname R@rho:all:radius_supervised:supcon\endcsname{\ensuremath{-}0.56}
\expandafter\def\csname R@rho:all:radius_supervised:supcon:n\endcsname{30}
\expandafter\def\csname R@rho:all:radius_supervised:supcon:p\endcsname{0.001}
\expandafter\def\csname R@rho:all:radius_supervised:supcon_lp5\endcsname{\ensuremath{-}0.25}
\expandafter\def\csname R@rho:all:radius_supervised:supcon_lp5:n\endcsname{30}
\expandafter\def\csname R@rho:all:radius_supervised:supcon_lp5:p\endcsname{0.188}
\expandafter\def\csname R@rho:all:spread_simclr:sub\endcsname{\ensuremath{-}0.81}
\expandafter\def\csname R@rho:all:spread_simclr:sub:n\endcsname{30}
\expandafter\def\csname R@rho:all:spread_simclr:sub:p\endcsname{$<$0.001}
\expandafter\def\csname R@rho:all:spread_simclr:supcon\endcsname{+0.59}
\expandafter\def\csname R@rho:all:spread_simclr:supcon:n\endcsname{30}
\expandafter\def\csname R@rho:all:spread_simclr:supcon:p\endcsname{$<$0.001}
\expandafter\def\csname R@rho:all:spread_simclr:supcon_lp5\endcsname{+0.28}
\expandafter\def\csname R@rho:all:spread_simclr:supcon_lp5:n\endcsname{30}
\expandafter\def\csname R@rho:all:spread_simclr:supcon_lp5:p\endcsname{0.127}
\expandafter\def\csname R@rho:kc:radius_simclr:sub\endcsname{\ensuremath{-}0.97}
\expandafter\def\csname R@rho:kc:radius_simclr:sub:n\endcsname{17}
\expandafter\def\csname R@rho:kc:radius_simclr:sub:p\endcsname{$<$0.001}
\expandafter\def\csname R@rho:kc:radius_simclr:supcon\endcsname{\ensuremath{-}0.71}
\expandafter\def\csname R@rho:kc:radius_simclr:supcon:n\endcsname{17}
\expandafter\def\csname R@rho:kc:radius_simclr:supcon:p\endcsname{0.001}
\expandafter\def\csname R@rho:kc:radius_simclr:supcon_lp5\endcsname{\ensuremath{-}0.90}
\expandafter\def\csname R@rho:kc:radius_simclr:supcon_lp5:n\endcsname{17}
\expandafter\def\csname R@rho:kc:radius_simclr:supcon_lp5:p\endcsname{$<$0.001}
\expandafter\def\csname R@rho:kc:radius_supervised:sub\endcsname{+0.93}
\expandafter\def\csname R@rho:kc:radius_supervised:sub:n\endcsname{17}
\expandafter\def\csname R@rho:kc:radius_supervised:sub:p\endcsname{$<$0.001}
\expandafter\def\csname R@rho:kc:radius_supervised:supcon\endcsname{+0.72}
\expandafter\def\csname R@rho:kc:radius_supervised:supcon:n\endcsname{17}
\expandafter\def\csname R@rho:kc:radius_supervised:supcon:p\endcsname{0.001}
\expandafter\def\csname R@rho:kc:radius_supervised:supcon_lp5\endcsname{+0.90}
\expandafter\def\csname R@rho:kc:radius_supervised:supcon_lp5:n\endcsname{17}
\expandafter\def\csname R@rho:kc:radius_supervised:supcon_lp5:p\endcsname{$<$0.001}
\expandafter\def\csname R@rho:kc:spread_simclr:sub\endcsname{\ensuremath{-}0.96}
\expandafter\def\csname R@rho:kc:spread_simclr:sub:n\endcsname{17}
\expandafter\def\csname R@rho:kc:spread_simclr:sub:p\endcsname{$<$0.001}
\expandafter\def\csname R@rho:kc:spread_simclr:supcon\endcsname{\ensuremath{-}0.80}
\expandafter\def\csname R@rho:kc:spread_simclr:supcon:n\endcsname{17}
\expandafter\def\csname R@rho:kc:spread_simclr:supcon:p\endcsname{$<$0.001}
\expandafter\def\csname R@rho:kc:spread_simclr:supcon_lp5\endcsname{\ensuremath{-}0.94}
\expandafter\def\csname R@rho:kc:spread_simclr:supcon_lp5:n\endcsname{17}
\expandafter\def\csname R@rho:kc:spread_simclr:supcon_lp5:p\endcsname{$<$0.001}
\expandafter\def\csname R@rho:nokc:radius_simclr:sub\endcsname{+0.08}
\expandafter\def\csname R@rho:nokc:radius_simclr:sub:n\endcsname{18}
\expandafter\def\csname R@rho:nokc:radius_simclr:sub:p\endcsname{0.748}
\expandafter\def\csname R@rho:nokc:radius_simclr:supcon\endcsname{\ensuremath{-}0.94}
\expandafter\def\csname R@rho:nokc:radius_simclr:supcon:n\endcsname{18}
\expandafter\def\csname R@rho:nokc:radius_simclr:supcon:p\endcsname{$<$0.001}
\expandafter\def\csname R@rho:nokc:radius_simclr:supcon_lp5\endcsname{\ensuremath{-}0.96}
\expandafter\def\csname R@rho:nokc:radius_simclr:supcon_lp5:n\endcsname{18}
\expandafter\def\csname R@rho:nokc:radius_simclr:supcon_lp5:p\endcsname{$<$0.001}
\expandafter\def\csname R@rho:nokc:radius_supervised:sub\endcsname{+0.02}
\expandafter\def\csname R@rho:nokc:radius_supervised:sub:n\endcsname{18}
\expandafter\def\csname R@rho:nokc:radius_supervised:sub:p\endcsname{0.945}
\expandafter\def\csname R@rho:nokc:radius_supervised:supcon\endcsname{\ensuremath{-}0.83}
\expandafter\def\csname R@rho:nokc:radius_supervised:supcon:n\endcsname{18}
\expandafter\def\csname R@rho:nokc:radius_supervised:supcon:p\endcsname{$<$0.001}
\expandafter\def\csname R@rho:nokc:radius_supervised:supcon_lp5\endcsname{\ensuremath{-}0.80}
\expandafter\def\csname R@rho:nokc:radius_supervised:supcon_lp5:n\endcsname{18}
\expandafter\def\csname R@rho:nokc:radius_supervised:supcon_lp5:p\endcsname{$<$0.001}
\expandafter\def\csname R@rho:nokc:spread_simclr:sub\endcsname{\ensuremath{-}0.15}
\expandafter\def\csname R@rho:nokc:spread_simclr:sub:n\endcsname{18}
\expandafter\def\csname R@rho:nokc:spread_simclr:sub:p\endcsname{0.565}
\expandafter\def\csname R@rho:nokc:spread_simclr:supcon\endcsname{+0.89}
\expandafter\def\csname R@rho:nokc:spread_simclr:supcon:n\endcsname{18}
\expandafter\def\csname R@rho:nokc:spread_simclr:supcon:p\endcsname{$<$0.001}
\expandafter\def\csname R@rho:nokc:spread_simclr:supcon_lp5\endcsname{+0.93}
\expandafter\def\csname R@rho:nokc:spread_simclr:supcon_lp5:n\endcsname{18}
\expandafter\def\csname R@rho:nokc:spread_simclr:supcon_lp5:p\endcsname{$<$0.001}
\expandafter\def\csname R@rho:partial\endcsname{\ensuremath{-}0.62}
\expandafter\def\csname R@rho:partial:n\endcsname{33}
\expandafter\def\csname R@rho:partial:raw\endcsname{\ensuremath{-}0.70}
\expandafter\def\csname R@rho:red:radius_simclr:sub\endcsname{+0.08}
\expandafter\def\csname R@rho:red:radius_simclr:sub:n\endcsname{18}
\expandafter\def\csname R@rho:red:radius_simclr:sub:p\endcsname{0.748}
\expandafter\def\csname R@rho:red:radius_simclr:supcon\endcsname{\ensuremath{-}0.94}
\expandafter\def\csname R@rho:red:radius_simclr:supcon:n\endcsname{18}
\expandafter\def\csname R@rho:red:radius_simclr:supcon:p\endcsname{$<$0.001}
\expandafter\def\csname R@rho:red:radius_simclr:supcon_lp5\endcsname{\ensuremath{-}0.96}
\expandafter\def\csname R@rho:red:radius_simclr:supcon_lp5:n\endcsname{18}
\expandafter\def\csname R@rho:red:radius_simclr:supcon_lp5:p\endcsname{$<$0.001}
\expandafter\def\csname R@rho:red:radius_supervised:sub\endcsname{+0.02}
\expandafter\def\csname R@rho:red:radius_supervised:sub:n\endcsname{18}
\expandafter\def\csname R@rho:red:radius_supervised:sub:p\endcsname{0.945}
\expandafter\def\csname R@rho:red:radius_supervised:supcon\endcsname{\ensuremath{-}0.83}
\expandafter\def\csname R@rho:red:radius_supervised:supcon:n\endcsname{18}
\expandafter\def\csname R@rho:red:radius_supervised:supcon:p\endcsname{$<$0.001}
\expandafter\def\csname R@rho:red:radius_supervised:supcon_lp5\endcsname{\ensuremath{-}0.80}
\expandafter\def\csname R@rho:red:radius_supervised:supcon_lp5:n\endcsname{18}
\expandafter\def\csname R@rho:red:radius_supervised:supcon_lp5:p\endcsname{$<$0.001}
\expandafter\def\csname R@rho:red:spread_simclr:sub\endcsname{\ensuremath{-}0.15}
\expandafter\def\csname R@rho:red:spread_simclr:sub:n\endcsname{18}
\expandafter\def\csname R@rho:red:spread_simclr:sub:p\endcsname{0.565}
\expandafter\def\csname R@rho:red:spread_simclr:supcon\endcsname{+0.89}
\expandafter\def\csname R@rho:red:spread_simclr:supcon:n\endcsname{18}
\expandafter\def\csname R@rho:red:spread_simclr:supcon:p\endcsname{$<$0.001}
\expandafter\def\csname R@rho:red:spread_simclr:supcon_lp5\endcsname{+0.93}
\expandafter\def\csname R@rho:red:spread_simclr:supcon_lp5:n\endcsname{18}
\expandafter\def\csname R@rho:red:spread_simclr:supcon_lp5:p\endcsname{$<$0.001}
\expandafter\def\csname R@s3:hold_supcon_f0.1_e100:ftd\endcsname{82.6}
\expandafter\def\csname R@s3:hold_supcon_f0.1_e100:fto\endcsname{86.8}
\expandafter\def\csname R@s3:hold_supcon_f0.1_e100:ftt\endcsname{87.0}
\expandafter\def\csname R@s3:hold_supcon_f0.1_e100:lp50\endcsname{82.6}
\expandafter\def\csname R@s3:hold_supcon_f0.1_e100:lp5ho\endcsname{78.0}
\expandafter\def\csname R@s3:hold_supcon_f0.1_e200:ftd\endcsname{82.6}
\expandafter\def\csname R@s3:hold_supcon_f0.1_e200:ftt\endcsname{87.1}
\expandafter\def\csname R@s3:hold_supcon_f0.1_e200:lp50\endcsname{82.7}
\expandafter\def\csname R@s3:hold_supcon_f0.1_e200:lp5ho\endcsname{79.3}
\expandafter\def\csname R@s3:hold_union_f0.1_e100:ftd\endcsname{82.9}
\expandafter\def\csname R@s3:hold_union_f0.1_e100:fto\endcsname{86.2}
\expandafter\def\csname R@s3:hold_union_f0.1_e100:ftt\endcsname{86.2}
\expandafter\def\csname R@s3:hold_union_f0.1_e100:lp50\endcsname{84.5}
\expandafter\def\csname R@s3:hold_union_f0.1_e100:lp5ho\endcsname{79.9}
\expandafter\def\csname R@s3:hold_union_f0.1_e200:ftd\endcsname{84.7}
\expandafter\def\csname R@s3:hold_union_f0.1_e200:ftt\endcsname{85.6}
\expandafter\def\csname R@s3:hold_union_f0.1_e200:lp50\endcsname{85.7}
\expandafter\def\csname R@s3:hold_union_f0.1_e200:lp5ho\endcsname{82.0}
\expandafter\def\csname R@s3:simclr_all_e100:ft\endcsname{85.9}
\expandafter\def\csname R@s3:simclr_all_e100:fto\endcsname{87.3}
\expandafter\def\csname R@s3:simclr_all_e100:fts\endcsname{87.5}
\expandafter\def\csname R@s3:simclr_all_e100:lp5\endcsname{81.4}
\expandafter\def\csname R@s3:simclr_all_e100:lp50\endcsname{83.8}
\expandafter\def\csname R@s3:simclr_all_e200:ft\endcsname{88.6}
\expandafter\def\csname R@s3:simclr_all_e200:ftd\endcsname{88.8}
\expandafter\def\csname R@s3:simclr_all_e200:fto\endcsname{89.7}
\expandafter\def\csname R@s3:simclr_all_e200:fts\endcsname{89.4}
\expandafter\def\csname R@s3:simclr_all_e200:lp5\endcsname{85.8}
\expandafter\def\csname R@s3:simclr_all_e200:lp50\endcsname{87.8}
\expandafter\def\csname R@s3:supcon_lab_f0.1_e100:ft\endcsname{82.3}
\expandafter\def\csname R@s3:supcon_lab_f0.1_e100:fto\endcsname{86.7}
\expandafter\def\csname R@s3:supcon_lab_f0.1_e100:ftx\endcsname{86.0}
\expandafter\def\csname R@s3:supcon_lab_f0.1_e100:lp5\endcsname{81.2}
\expandafter\def\csname R@s3:supcon_lab_f0.1_e100:lp50\endcsname{83.9}
\expandafter\def\csname R@s3:supcon_lab_f0.1_e200:ft\endcsname{82.2}
\expandafter\def\csname R@s3:supcon_lab_f0.1_e200:ftd\endcsname{82.3}
\expandafter\def\csname R@s3:supcon_lab_f0.1_e200:fto\endcsname{87.1}
\expandafter\def\csname R@s3:supcon_lab_f0.1_e200:ftx\endcsname{82.6}
\expandafter\def\csname R@s3:supcon_lab_f0.1_e200:lp5\endcsname{81.6}
\expandafter\def\csname R@s3:supcon_lab_f0.1_e200:lp50\endcsname{84.0}
\expandafter\def\csname R@s3:union_f0.1_e100:ft\endcsname{81.9}
\expandafter\def\csname R@s3:union_f0.1_e100:fto\endcsname{86.6}
\expandafter\def\csname R@s3:union_f0.1_e100:ftx\endcsname{85.8}
\expandafter\def\csname R@s3:union_f0.1_e100:lp5\endcsname{81.1}
\expandafter\def\csname R@s3:union_f0.1_e100:lp50\endcsname{85.6}
\expandafter\def\csname R@s3:union_f0.1_e200:ft\endcsname{81.7}
\expandafter\def\csname R@s3:union_f0.1_e200:ftd\endcsname{82.5}
\expandafter\def\csname R@s3:union_f0.1_e200:fto\endcsname{86.5}
\expandafter\def\csname R@s3:union_f0.1_e200:ftx\endcsname{82.1}
\expandafter\def\csname R@s3:union_f0.1_e200:lp5\endcsname{81.1}
\expandafter\def\csname R@s3:union_f0.1_e200:lp50\endcsname{86.3}
\expandafter\def\csname R@simclr_all_e1000:cdnv_lab\endcsname{2.65}
\expandafter\def\csname R@simclr_all_e1000:cdnv_lab:n\endcsname{3}
\expandafter\def\csname R@simclr_all_e1000:cdnv_lab:pm\endcsname{2.65\,$\pm$\,0.06}
\expandafter\def\csname R@simclr_all_e1000:cdnv_rest\endcsname{2.62}
\expandafter\def\csname R@simclr_all_e1000:cdnv_rest:n\endcsname{3}
\expandafter\def\csname R@simclr_all_e1000:cdnv_rest:pm\endcsname{2.62\,$\pm$\,0.03}
\expandafter\def\csname R@simclr_all_e1000:cdnv_test\endcsname{2.69}
\expandafter\def\csname R@simclr_all_e1000:cdnv_test:n\endcsname{3}
\expandafter\def\csname R@simclr_all_e1000:cdnv_test:pm\endcsname{2.69\,$\pm$\,0.04}
\expandafter\def\csname R@simclr_all_e1000:cka_hist\endcsname{0.13}
\expandafter\def\csname R@simclr_all_e1000:cka_hist:n\endcsname{3}
\expandafter\def\csname R@simclr_all_e1000:cka_hist:pm\endcsname{0.13\,$\pm$\,0.00}
\expandafter\def\csname R@simclr_all_e1000:cka_label\endcsname{0.47}
\expandafter\def\csname R@simclr_all_e1000:cka_label:n\endcsname{3}
\expandafter\def\csname R@simclr_all_e1000:cka_label:pm\endcsname{0.47\,$\pm$\,0.00}
\expandafter\def\csname R@simclr_all_e1000:ft\endcsname{90.5}
\expandafter\def\csname R@simclr_all_e1000:ft:n\endcsname{3}
\expandafter\def\csname R@simclr_all_e1000:ft:pm\endcsname{90.5\,$\pm$\,0.7}
\expandafter\def\csname R@simclr_all_e1000:knn\endcsname{90.3}
\expandafter\def\csname R@simclr_all_e1000:knn:n\endcsname{3}
\expandafter\def\csname R@simclr_all_e1000:knn:pm\endcsname{90.3\,$\pm$\,0.2}
\expandafter\def\csname R@simclr_all_e1000:linear_acc_gray\endcsname{89.3}
\expandafter\def\csname R@simclr_all_e1000:linear_acc_gray:n\endcsname{3}
\expandafter\def\csname R@simclr_all_e1000:linear_acc_gray:pm\endcsname{89.3\,$\pm$\,0.2}
\expandafter\def\csname R@simclr_all_e1000:lp5\endcsname{89.7}
\expandafter\def\csname R@simclr_all_e1000:lp50\endcsname{90.6}
\expandafter\def\csname R@simclr_all_e1000:lp50:n\endcsname{3}
\expandafter\def\csname R@simclr_all_e1000:lp50:pm\endcsname{90.6\,$\pm$\,0.1}
\expandafter\def\csname R@simclr_all_e1000:lp5:n\endcsname{3}
\expandafter\def\csname R@simclr_all_e1000:lp5:pm\endcsname{89.7\,$\pm$\,0.1}
\expandafter\def\csname R@simclr_all_e1000:lp5_train\endcsname{94.4}
\expandafter\def\csname R@simclr_all_e1000:lp5_train:n\endcsname{3}
\expandafter\def\csname R@simclr_all_e1000:lp5_train:pm\endcsname{94.4\,$\pm$\,1.7}
\expandafter\def\csname R@simclr_all_e1000:seen_cdnv\endcsname{2.63}
\expandafter\def\csname R@simclr_all_e1000:seen_cdnv:n\endcsname{3}
\expandafter\def\csname R@simclr_all_e1000:seen_cdnv:pm\endcsname{2.63\,$\pm$\,0.03}
\expandafter\def\csname R@simclr_all_e1000:test_cdnv\endcsname{2.69}
\expandafter\def\csname R@simclr_all_e1000:test_cdnv:n\endcsname{3}
\expandafter\def\csname R@simclr_all_e1000:test_cdnv:pm\endcsname{2.69\,$\pm$\,0.04}
\expandafter\def\csname R@simclr_all_e1000:time\endcsname{250}
\expandafter\def\csname R@simclr_all_e100:cdnv_lab\endcsname{1.21}
\expandafter\def\csname R@simclr_all_e100:cdnv_lab:n\endcsname{5}
\expandafter\def\csname R@simclr_all_e100:cdnv_lab:pm\endcsname{1.21\,$\pm$\,0.02}
\expandafter\def\csname R@simclr_all_e100:cdnv_rest\endcsname{1.21}
\expandafter\def\csname R@simclr_all_e100:cdnv_rest:n\endcsname{5}
\expandafter\def\csname R@simclr_all_e100:cdnv_rest:pm\endcsname{1.21\,$\pm$\,0.01}
\expandafter\def\csname R@simclr_all_e100:cdnv_test\endcsname{1.23}
\expandafter\def\csname R@simclr_all_e100:cdnv_test:n\endcsname{5}
\expandafter\def\csname R@simclr_all_e100:cdnv_test:pm\endcsname{1.23\,$\pm$\,0.01}
\expandafter\def\csname R@simclr_all_e100:cka_hist\endcsname{0.22}
\expandafter\def\csname R@simclr_all_e100:cka_hist:n\endcsname{5}
\expandafter\def\csname R@simclr_all_e100:cka_hist:pm\endcsname{0.22\,$\pm$\,0.00}
\expandafter\def\csname R@simclr_all_e100:cka_label\endcsname{0.47}
\expandafter\def\csname R@simclr_all_e100:cka_label:n\endcsname{5}
\expandafter\def\csname R@simclr_all_e100:cka_label:pm\endcsname{0.47\,$\pm$\,0.00}
\expandafter\def\csname R@simclr_all_e100:ft\endcsname{85.7}
\expandafter\def\csname R@simclr_all_e100:ft:n\endcsname{5}
\expandafter\def\csname R@simclr_all_e100:ft:pm\endcsname{85.7\,$\pm$\,0.3}
\expandafter\def\csname R@simclr_all_e100:fto\endcsname{87.4}
\expandafter\def\csname R@simclr_all_e100:fto0\endcsname{87.8}
\expandafter\def\csname R@simclr_all_e100:fto0:n\endcsname{1}
\expandafter\def\csname R@simclr_all_e100:fto0:pm\endcsname{87.8}
\expandafter\def\csname R@simclr_all_e100:fto:n\endcsname{4}
\expandafter\def\csname R@simclr_all_e100:fto:pm\endcsname{87.4\,$\pm$\,0.4}
\expandafter\def\csname R@simclr_all_e100:fts\endcsname{87.5}
\expandafter\def\csname R@simclr_all_e100:fts:n\endcsname{5}
\expandafter\def\csname R@simclr_all_e100:fts:pm\endcsname{87.5\,$\pm$\,0.1}
\expandafter\def\csname R@simclr_all_e100:ftt\endcsname{87.5}
\expandafter\def\csname R@simclr_all_e100:ftt:n\endcsname{5}
\expandafter\def\csname R@simclr_all_e100:ftt:pm\endcsname{87.5\,$\pm$\,0.1}
\expandafter\def\csname R@simclr_all_e100:knn\endcsname{79.8}
\expandafter\def\csname R@simclr_all_e100:knn:n\endcsname{5}
\expandafter\def\csname R@simclr_all_e100:knn:pm\endcsname{79.8\,$\pm$\,0.2}
\expandafter\def\csname R@simclr_all_e100:linear_acc_gray\endcsname{82.6}
\expandafter\def\csname R@simclr_all_e100:linear_acc_gray:n\endcsname{5}
\expandafter\def\csname R@simclr_all_e100:linear_acc_gray:pm\endcsname{82.6\,$\pm$\,0.2}
\expandafter\def\csname R@simclr_all_e100:lp5\endcsname{81.3}
\expandafter\def\csname R@simclr_all_e100:lp50\endcsname{83.7}
\expandafter\def\csname R@simclr_all_e100:lp50:n\endcsname{5}
\expandafter\def\csname R@simclr_all_e100:lp50:pm\endcsname{83.7\,$\pm$\,0.2}
\expandafter\def\csname R@simclr_all_e100:lp5:n\endcsname{5}
\expandafter\def\csname R@simclr_all_e100:lp5:pm\endcsname{81.3\,$\pm$\,0.2}
\expandafter\def\csname R@simclr_all_e100:lp5_train\endcsname{88.0}
\expandafter\def\csname R@simclr_all_e100:lp5_train:n\endcsname{5}
\expandafter\def\csname R@simclr_all_e100:lp5_train:pm\endcsname{88.0\,$\pm$\,3.1}
\expandafter\def\csname R@simclr_all_e100:lp5ho\endcsname{81.4}
\expandafter\def\csname R@simclr_all_e100:lp5ho:n\endcsname{3}
\expandafter\def\csname R@simclr_all_e100:lp5ho:pm\endcsname{81.4\,$\pm$\,0.1}
\expandafter\def\csname R@simclr_all_e100:seen_cdnv\endcsname{1.21}
\expandafter\def\csname R@simclr_all_e100:seen_cdnv:n\endcsname{5}
\expandafter\def\csname R@simclr_all_e100:seen_cdnv:pm\endcsname{1.21\,$\pm$\,0.01}
\expandafter\def\csname R@simclr_all_e100:test_cdnv\endcsname{1.23}
\expandafter\def\csname R@simclr_all_e100:test_cdnv:n\endcsname{5}
\expandafter\def\csname R@simclr_all_e100:test_cdnv:pm\endcsname{1.23\,$\pm$\,0.01}
\expandafter\def\csname R@simclr_all_e100:time\endcsname{12}
\expandafter\def\csname R@simclr_all_e10:cdnv_lab\endcsname{2.01}
\expandafter\def\csname R@simclr_all_e10:cdnv_lab:n\endcsname{3}
\expandafter\def\csname R@simclr_all_e10:cdnv_lab:pm\endcsname{2.01\,$\pm$\,0.03}
\expandafter\def\csname R@simclr_all_e10:cdnv_rest\endcsname{2.04}
\expandafter\def\csname R@simclr_all_e10:cdnv_rest:n\endcsname{3}
\expandafter\def\csname R@simclr_all_e10:cdnv_rest:pm\endcsname{2.04\,$\pm$\,0.05}
\expandafter\def\csname R@simclr_all_e10:cdnv_test\endcsname{2.00}
\expandafter\def\csname R@simclr_all_e10:cdnv_test:n\endcsname{3}
\expandafter\def\csname R@simclr_all_e10:cdnv_test:pm\endcsname{2.00\,$\pm$\,0.05}
\expandafter\def\csname R@simclr_all_e10:cka_hist\endcsname{0.27}
\expandafter\def\csname R@simclr_all_e10:cka_hist:n\endcsname{3}
\expandafter\def\csname R@simclr_all_e10:cka_hist:pm\endcsname{0.27\,$\pm$\,0.00}
\expandafter\def\csname R@simclr_all_e10:cka_label\endcsname{0.26}
\expandafter\def\csname R@simclr_all_e10:cka_label:n\endcsname{3}
\expandafter\def\csname R@simclr_all_e10:cka_label:pm\endcsname{0.26\,$\pm$\,0.00}
\expandafter\def\csname R@simclr_all_e10:knn\endcsname{58.0}
\expandafter\def\csname R@simclr_all_e10:knn:n\endcsname{3}
\expandafter\def\csname R@simclr_all_e10:knn:pm\endcsname{58.0\,$\pm$\,0.5}
\expandafter\def\csname R@simclr_all_e10:linear_acc_gray\endcsname{65.8}
\expandafter\def\csname R@simclr_all_e10:linear_acc_gray:n\endcsname{3}
\expandafter\def\csname R@simclr_all_e10:linear_acc_gray:pm\endcsname{65.8\,$\pm$\,0.6}
\expandafter\def\csname R@simclr_all_e10:lp5\endcsname{62.8}
\expandafter\def\csname R@simclr_all_e10:lp50\endcsname{67.1}
\expandafter\def\csname R@simclr_all_e10:lp50:n\endcsname{3}
\expandafter\def\csname R@simclr_all_e10:lp50:pm\endcsname{67.1\,$\pm$\,0.3}
\expandafter\def\csname R@simclr_all_e10:lp5:n\endcsname{3}
\expandafter\def\csname R@simclr_all_e10:lp5:pm\endcsname{62.8\,$\pm$\,0.4}
\expandafter\def\csname R@simclr_all_e10:lp5_train\endcsname{71.5}
\expandafter\def\csname R@simclr_all_e10:lp5_train:n\endcsname{3}
\expandafter\def\csname R@simclr_all_e10:lp5_train:pm\endcsname{71.5\,$\pm$\,0.4}
\expandafter\def\csname R@simclr_all_e10:seen_cdnv\endcsname{2.04}
\expandafter\def\csname R@simclr_all_e10:seen_cdnv:n\endcsname{3}
\expandafter\def\csname R@simclr_all_e10:seen_cdnv:pm\endcsname{2.04\,$\pm$\,0.05}
\expandafter\def\csname R@simclr_all_e10:test_cdnv\endcsname{2.00}
\expandafter\def\csname R@simclr_all_e10:test_cdnv:n\endcsname{3}
\expandafter\def\csname R@simclr_all_e10:test_cdnv:pm\endcsname{2.00\,$\pm$\,0.05}
\expandafter\def\csname R@simclr_all_e10:time\endcsname{2}
\expandafter\def\csname R@simclr_all_e200:cdnv_lab\endcsname{1.58}
\expandafter\def\csname R@simclr_all_e200:cdnv_lab:n\endcsname{5}
\expandafter\def\csname R@simclr_all_e200:cdnv_lab:pm\endcsname{1.58\,$\pm$\,0.02}
\expandafter\def\csname R@simclr_all_e200:cdnv_ratio\endcsname{1.0}
\expandafter\def\csname R@simclr_all_e200:cdnv_rest\endcsname{1.57}
\expandafter\def\csname R@simclr_all_e200:cdnv_rest:n\endcsname{5}
\expandafter\def\csname R@simclr_all_e200:cdnv_rest:pm\endcsname{1.57\,$\pm$\,0.01}
\expandafter\def\csname R@simclr_all_e200:cdnv_test\endcsname{1.61}
\expandafter\def\csname R@simclr_all_e200:cdnv_test:n\endcsname{5}
\expandafter\def\csname R@simclr_all_e200:cdnv_test:pm\endcsname{1.61\,$\pm$\,0.01}
\expandafter\def\csname R@simclr_all_e200:cka_hist\endcsname{0.19}
\expandafter\def\csname R@simclr_all_e200:cka_hist:n\endcsname{5}
\expandafter\def\csname R@simclr_all_e200:cka_hist:pm\endcsname{0.19\,$\pm$\,0.00}
\expandafter\def\csname R@simclr_all_e200:cka_label\endcsname{0.51}
\expandafter\def\csname R@simclr_all_e200:cka_label:n\endcsname{5}
\expandafter\def\csname R@simclr_all_e200:cka_label:pm\endcsname{0.51\,$\pm$\,0.00}
\expandafter\def\csname R@simclr_all_e200:dist\endcsname{90.0}
\expandafter\def\csname R@simclr_all_e200:dist:n\endcsname{3}
\expandafter\def\csname R@simclr_all_e200:dist:pm\endcsname{90.0\,$\pm$\,0.2}
\expandafter\def\csname R@simclr_all_e200:fm\endcsname{94.3}
\expandafter\def\csname R@simclr_all_e200:fm:n\endcsname{3}
\expandafter\def\csname R@simclr_all_e200:fm:pm\endcsname{94.3\,$\pm$\,0.1}
\expandafter\def\csname R@simclr_all_e200:ft\endcsname{88.3}
\expandafter\def\csname R@simclr_all_e200:ft:n\endcsname{5}
\expandafter\def\csname R@simclr_all_e200:ft:pm\endcsname{88.3\,$\pm$\,0.5}
\expandafter\def\csname R@simclr_all_e200:ftd\endcsname{88.8}
\expandafter\def\csname R@simclr_all_e200:ftd:n\endcsname{3}
\expandafter\def\csname R@simclr_all_e200:ftd:pm\endcsname{88.8\,$\pm$\,0.4}
\expandafter\def\csname R@simclr_all_e200:fto\endcsname{89.7}
\expandafter\def\csname R@simclr_all_e200:fto0\endcsname{89.8}
\expandafter\def\csname R@simclr_all_e200:fto0:n\endcsname{1}
\expandafter\def\csname R@simclr_all_e200:fto0:pm\endcsname{89.8}
\expandafter\def\csname R@simclr_all_e200:fto:n\endcsname{2}
\expandafter\def\csname R@simclr_all_e200:fto:pm\endcsname{89.7\,$\pm$\,0.2}
\expandafter\def\csname R@simclr_all_e200:fts\endcsname{89.4}
\expandafter\def\csname R@simclr_all_e200:fts:n\endcsname{3}
\expandafter\def\csname R@simclr_all_e200:fts:pm\endcsname{89.4\,$\pm$\,0.1}
\expandafter\def\csname R@simclr_all_e200:ftt\endcsname{89.4}
\expandafter\def\csname R@simclr_all_e200:ftt:n\endcsname{3}
\expandafter\def\csname R@simclr_all_e200:ftt:pm\endcsname{89.4\,$\pm$\,0.1}
\expandafter\def\csname R@simclr_all_e200:knn\endcsname{85.7}
\expandafter\def\csname R@simclr_all_e200:knn:n\endcsname{5}
\expandafter\def\csname R@simclr_all_e200:knn:pm\endcsname{85.7\,$\pm$\,0.3}
\expandafter\def\csname R@simclr_all_e200:linear_acc_gray\endcsname{86.5}
\expandafter\def\csname R@simclr_all_e200:linear_acc_gray:n\endcsname{5}
\expandafter\def\csname R@simclr_all_e200:linear_acc_gray:pm\endcsname{86.5\,$\pm$\,0.1}
\expandafter\def\csname R@simclr_all_e200:lp5\endcsname{85.8}
\expandafter\def\csname R@simclr_all_e200:lp50\endcsname{87.8}
\expandafter\def\csname R@simclr_all_e200:lp50:n\endcsname{5}
\expandafter\def\csname R@simclr_all_e200:lp50:pm\endcsname{87.8\,$\pm$\,0.2}
\expandafter\def\csname R@simclr_all_e200:lp5:n\endcsname{5}
\expandafter\def\csname R@simclr_all_e200:lp5:pm\endcsname{85.8\,$\pm$\,0.2}
\expandafter\def\csname R@simclr_all_e200:lp5_train\endcsname{90.7}
\expandafter\def\csname R@simclr_all_e200:lp5_train:n\endcsname{5}
\expandafter\def\csname R@simclr_all_e200:lp5_train:pm\endcsname{90.7\,$\pm$\,2.3}
\expandafter\def\csname R@simclr_all_e200:lp5ho\endcsname{85.9}
\expandafter\def\csname R@simclr_all_e200:lp5ho:n\endcsname{3}
\expandafter\def\csname R@simclr_all_e200:lp5ho:pm\endcsname{85.9\,$\pm$\,0.3}
\expandafter\def\csname R@simclr_all_e200:seen_cdnv\endcsname{1.57}
\expandafter\def\csname R@simclr_all_e200:seen_cdnv:n\endcsname{5}
\expandafter\def\csname R@simclr_all_e200:seen_cdnv:pm\endcsname{1.57\,$\pm$\,0.01}
\expandafter\def\csname R@simclr_all_e200:test_cdnv\endcsname{1.61}
\expandafter\def\csname R@simclr_all_e200:test_cdnv:n\endcsname{5}
\expandafter\def\csname R@simclr_all_e200:test_cdnv:pm\endcsname{1.61\,$\pm$\,0.01}
\expandafter\def\csname R@simclr_all_e200:time\endcsname{24}
\expandafter\def\csname R@simclr_all_e25:cdnv_lab\endcsname{1.42}
\expandafter\def\csname R@simclr_all_e25:cdnv_lab:n\endcsname{3}
\expandafter\def\csname R@simclr_all_e25:cdnv_lab:pm\endcsname{1.42\,$\pm$\,0.01}
\expandafter\def\csname R@simclr_all_e25:cdnv_rest\endcsname{1.42}
\expandafter\def\csname R@simclr_all_e25:cdnv_rest:n\endcsname{3}
\expandafter\def\csname R@simclr_all_e25:cdnv_rest:pm\endcsname{1.42\,$\pm$\,0.03}
\expandafter\def\csname R@simclr_all_e25:cdnv_test\endcsname{1.41}
\expandafter\def\csname R@simclr_all_e25:cdnv_test:n\endcsname{3}
\expandafter\def\csname R@simclr_all_e25:cdnv_test:pm\endcsname{1.41\,$\pm$\,0.02}
\expandafter\def\csname R@simclr_all_e25:cka_hist\endcsname{0.26}
\expandafter\def\csname R@simclr_all_e25:cka_hist:n\endcsname{3}
\expandafter\def\csname R@simclr_all_e25:cka_hist:pm\endcsname{0.26\,$\pm$\,0.00}
\expandafter\def\csname R@simclr_all_e25:cka_label\endcsname{0.35}
\expandafter\def\csname R@simclr_all_e25:cka_label:n\endcsname{3}
\expandafter\def\csname R@simclr_all_e25:cka_label:pm\endcsname{0.35\,$\pm$\,0.00}
\expandafter\def\csname R@simclr_all_e25:ft\endcsname{79.6}
\expandafter\def\csname R@simclr_all_e25:ft:n\endcsname{1}
\expandafter\def\csname R@simclr_all_e25:ft:pm\endcsname{79.6}
\expandafter\def\csname R@simclr_all_e25:knn\endcsname{68.3}
\expandafter\def\csname R@simclr_all_e25:knn:n\endcsname{3}
\expandafter\def\csname R@simclr_all_e25:knn:pm\endcsname{68.3\,$\pm$\,0.3}
\expandafter\def\csname R@simclr_all_e25:linear_acc_gray\endcsname{73.9}
\expandafter\def\csname R@simclr_all_e25:linear_acc_gray:n\endcsname{3}
\expandafter\def\csname R@simclr_all_e25:linear_acc_gray:pm\endcsname{73.9\,$\pm$\,0.1}
\expandafter\def\csname R@simclr_all_e25:lp5\endcsname{71.4}
\expandafter\def\csname R@simclr_all_e25:lp50\endcsname{75.0}
\expandafter\def\csname R@simclr_all_e25:lp50:n\endcsname{3}
\expandafter\def\csname R@simclr_all_e25:lp50:pm\endcsname{75.0\,$\pm$\,0.1}
\expandafter\def\csname R@simclr_all_e25:lp5:n\endcsname{3}
\expandafter\def\csname R@simclr_all_e25:lp5:pm\endcsname{71.4\,$\pm$\,0.2}
\expandafter\def\csname R@simclr_all_e25:lp5_train\endcsname{77.7}
\expandafter\def\csname R@simclr_all_e25:lp5_train:n\endcsname{3}
\expandafter\def\csname R@simclr_all_e25:lp5_train:pm\endcsname{77.7\,$\pm$\,0.3}
\expandafter\def\csname R@simclr_all_e25:seen_cdnv\endcsname{1.42}
\expandafter\def\csname R@simclr_all_e25:seen_cdnv:n\endcsname{3}
\expandafter\def\csname R@simclr_all_e25:seen_cdnv:pm\endcsname{1.42\,$\pm$\,0.02}
\expandafter\def\csname R@simclr_all_e25:test_cdnv\endcsname{1.41}
\expandafter\def\csname R@simclr_all_e25:test_cdnv:n\endcsname{3}
\expandafter\def\csname R@simclr_all_e25:test_cdnv:pm\endcsname{1.41\,$\pm$\,0.02}
\expandafter\def\csname R@simclr_all_e25:time\endcsname{3}
\expandafter\def\csname R@simclr_all_e400:cdnv_lab\endcsname{2.11}
\expandafter\def\csname R@simclr_all_e400:cdnv_lab:n\endcsname{3}
\expandafter\def\csname R@simclr_all_e400:cdnv_lab:pm\endcsname{2.11\,$\pm$\,0.02}
\expandafter\def\csname R@simclr_all_e400:cdnv_rest\endcsname{2.09}
\expandafter\def\csname R@simclr_all_e400:cdnv_rest:n\endcsname{3}
\expandafter\def\csname R@simclr_all_e400:cdnv_rest:pm\endcsname{2.09\,$\pm$\,0.03}
\expandafter\def\csname R@simclr_all_e400:cdnv_test\endcsname{2.16}
\expandafter\def\csname R@simclr_all_e400:cdnv_test:n\endcsname{3}
\expandafter\def\csname R@simclr_all_e400:cdnv_test:pm\endcsname{2.16\,$\pm$\,0.03}
\expandafter\def\csname R@simclr_all_e400:cka_hist\endcsname{0.16}
\expandafter\def\csname R@simclr_all_e400:cka_hist:n\endcsname{3}
\expandafter\def\csname R@simclr_all_e400:cka_hist:pm\endcsname{0.16\,$\pm$\,0.00}
\expandafter\def\csname R@simclr_all_e400:cka_label\endcsname{0.50}
\expandafter\def\csname R@simclr_all_e400:cka_label:n\endcsname{3}
\expandafter\def\csname R@simclr_all_e400:cka_label:pm\endcsname{0.50\,$\pm$\,0.01}
\expandafter\def\csname R@simclr_all_e400:ft\endcsname{90.3}
\expandafter\def\csname R@simclr_all_e400:ft:n\endcsname{3}
\expandafter\def\csname R@simclr_all_e400:ft:pm\endcsname{90.3\,$\pm$\,0.4}
\expandafter\def\csname R@simclr_all_e400:knn\endcsname{88.8}
\expandafter\def\csname R@simclr_all_e400:knn:n\endcsname{3}
\expandafter\def\csname R@simclr_all_e400:knn:pm\endcsname{88.8\,$\pm$\,0.1}
\expandafter\def\csname R@simclr_all_e400:linear_acc_gray\endcsname{88.6}
\expandafter\def\csname R@simclr_all_e400:linear_acc_gray:n\endcsname{3}
\expandafter\def\csname R@simclr_all_e400:linear_acc_gray:pm\endcsname{88.6\,$\pm$\,0.3}
\expandafter\def\csname R@simclr_all_e400:lp5\endcsname{88.4}
\expandafter\def\csname R@simclr_all_e400:lp50\endcsname{89.9}
\expandafter\def\csname R@simclr_all_e400:lp50:n\endcsname{3}
\expandafter\def\csname R@simclr_all_e400:lp50:pm\endcsname{89.9\,$\pm$\,0.3}
\expandafter\def\csname R@simclr_all_e400:lp5:n\endcsname{3}
\expandafter\def\csname R@simclr_all_e400:lp5:pm\endcsname{88.4\,$\pm$\,0.1}
\expandafter\def\csname R@simclr_all_e400:lp5_train\endcsname{93.0}
\expandafter\def\csname R@simclr_all_e400:lp5_train:n\endcsname{3}
\expandafter\def\csname R@simclr_all_e400:lp5_train:pm\endcsname{93.0\,$\pm$\,2.3}
\expandafter\def\csname R@simclr_all_e400:seen_cdnv\endcsname{2.10}
\expandafter\def\csname R@simclr_all_e400:seen_cdnv:n\endcsname{3}
\expandafter\def\csname R@simclr_all_e400:seen_cdnv:pm\endcsname{2.10\,$\pm$\,0.03}
\expandafter\def\csname R@simclr_all_e400:test_cdnv\endcsname{2.16}
\expandafter\def\csname R@simclr_all_e400:test_cdnv:n\endcsname{3}
\expandafter\def\csname R@simclr_all_e400:test_cdnv:pm\endcsname{2.16\,$\pm$\,0.03}
\expandafter\def\csname R@simclr_all_e400:time\endcsname{101}
\expandafter\def\csname R@simclr_all_e50:cdnv_lab\endcsname{1.26}
\expandafter\def\csname R@simclr_all_e50:cdnv_lab:n\endcsname{3}
\expandafter\def\csname R@simclr_all_e50:cdnv_lab:pm\endcsname{1.26\,$\pm$\,0.01}
\expandafter\def\csname R@simclr_all_e50:cdnv_rest\endcsname{1.25}
\expandafter\def\csname R@simclr_all_e50:cdnv_rest:n\endcsname{3}
\expandafter\def\csname R@simclr_all_e50:cdnv_rest:pm\endcsname{1.25\,$\pm$\,0.01}
\expandafter\def\csname R@simclr_all_e50:cdnv_test\endcsname{1.25}
\expandafter\def\csname R@simclr_all_e50:cdnv_test:n\endcsname{3}
\expandafter\def\csname R@simclr_all_e50:cdnv_test:pm\endcsname{1.25\,$\pm$\,0.01}
\expandafter\def\csname R@simclr_all_e50:cka_hist\endcsname{0.25}
\expandafter\def\csname R@simclr_all_e50:cka_hist:n\endcsname{3}
\expandafter\def\csname R@simclr_all_e50:cka_hist:pm\endcsname{0.25\,$\pm$\,0.00}
\expandafter\def\csname R@simclr_all_e50:cka_label\endcsname{0.41}
\expandafter\def\csname R@simclr_all_e50:cka_label:n\endcsname{3}
\expandafter\def\csname R@simclr_all_e50:cka_label:pm\endcsname{0.41\,$\pm$\,0.00}
\expandafter\def\csname R@simclr_all_e50:knn\endcsname{73.8}
\expandafter\def\csname R@simclr_all_e50:knn:n\endcsname{3}
\expandafter\def\csname R@simclr_all_e50:knn:pm\endcsname{73.8\,$\pm$\,0.2}
\expandafter\def\csname R@simclr_all_e50:linear_acc_gray\endcsname{78.3}
\expandafter\def\csname R@simclr_all_e50:linear_acc_gray:n\endcsname{3}
\expandafter\def\csname R@simclr_all_e50:linear_acc_gray:pm\endcsname{78.3\,$\pm$\,0.3}
\expandafter\def\csname R@simclr_all_e50:lp5\endcsname{76.4}
\expandafter\def\csname R@simclr_all_e50:lp50\endcsname{79.6}
\expandafter\def\csname R@simclr_all_e50:lp50:n\endcsname{3}
\expandafter\def\csname R@simclr_all_e50:lp50:pm\endcsname{79.6\,$\pm$\,0.5}
\expandafter\def\csname R@simclr_all_e50:lp5:n\endcsname{3}
\expandafter\def\csname R@simclr_all_e50:lp5:pm\endcsname{76.4\,$\pm$\,0.1}
\expandafter\def\csname R@simclr_all_e50:lp5_train\endcsname{81.9}
\expandafter\def\csname R@simclr_all_e50:lp5_train:n\endcsname{3}
\expandafter\def\csname R@simclr_all_e50:lp5_train:pm\endcsname{81.9\,$\pm$\,0.5}
\expandafter\def\csname R@simclr_all_e50:seen_cdnv\endcsname{1.25}
\expandafter\def\csname R@simclr_all_e50:seen_cdnv:n\endcsname{3}
\expandafter\def\csname R@simclr_all_e50:seen_cdnv:pm\endcsname{1.25\,$\pm$\,0.01}
\expandafter\def\csname R@simclr_all_e50:test_cdnv\endcsname{1.25}
\expandafter\def\csname R@simclr_all_e50:test_cdnv:n\endcsname{3}
\expandafter\def\csname R@simclr_all_e50:test_cdnv:pm\endcsname{1.25\,$\pm$\,0.01}
\expandafter\def\csname R@simclr_all_e50:time\endcsname{6}
\expandafter\def\csname R@simclr_all_t0.1_e100:cdnv_lab\endcsname{2.36}
\expandafter\def\csname R@simclr_all_t0.1_e100:cdnv_lab:n\endcsname{1}
\expandafter\def\csname R@simclr_all_t0.1_e100:cdnv_lab:pm\endcsname{2.36}
\expandafter\def\csname R@simclr_all_t0.1_e100:cdnv_rest\endcsname{2.39}
\expandafter\def\csname R@simclr_all_t0.1_e100:cdnv_rest:n\endcsname{1}
\expandafter\def\csname R@simclr_all_t0.1_e100:cdnv_rest:pm\endcsname{2.39}
\expandafter\def\csname R@simclr_all_t0.1_e100:cdnv_test\endcsname{2.36}
\expandafter\def\csname R@simclr_all_t0.1_e100:cdnv_test:n\endcsname{1}
\expandafter\def\csname R@simclr_all_t0.1_e100:cdnv_test:pm\endcsname{2.36}
\expandafter\def\csname R@simclr_all_t0.1_e100:cka_hist\endcsname{0.25}
\expandafter\def\csname R@simclr_all_t0.1_e100:cka_hist:n\endcsname{1}
\expandafter\def\csname R@simclr_all_t0.1_e100:cka_hist:pm\endcsname{0.25}
\expandafter\def\csname R@simclr_all_t0.1_e100:cka_label\endcsname{0.38}
\expandafter\def\csname R@simclr_all_t0.1_e100:cka_label:n\endcsname{1}
\expandafter\def\csname R@simclr_all_t0.1_e100:cka_label:pm\endcsname{0.38}
\expandafter\def\csname R@simclr_all_t0.1_e100:knn\endcsname{78.7}
\expandafter\def\csname R@simclr_all_t0.1_e100:knn:n\endcsname{1}
\expandafter\def\csname R@simclr_all_t0.1_e100:knn:pm\endcsname{78.7}
\expandafter\def\csname R@simclr_all_t0.1_e100:linear_acc_gray\endcsname{81.7}
\expandafter\def\csname R@simclr_all_t0.1_e100:linear_acc_gray:n\endcsname{1}
\expandafter\def\csname R@simclr_all_t0.1_e100:linear_acc_gray:pm\endcsname{81.7}
\expandafter\def\csname R@simclr_all_t0.1_e100:lp5\endcsname{79.7}
\expandafter\def\csname R@simclr_all_t0.1_e100:lp50\endcsname{82.8}
\expandafter\def\csname R@simclr_all_t0.1_e100:lp50:n\endcsname{1}
\expandafter\def\csname R@simclr_all_t0.1_e100:lp50:pm\endcsname{82.8}
\expandafter\def\csname R@simclr_all_t0.1_e100:lp5:n\endcsname{1}
\expandafter\def\csname R@simclr_all_t0.1_e100:lp5:pm\endcsname{79.7}
\expandafter\def\csname R@simclr_all_t0.1_e100:lp5_train\endcsname{89.2}
\expandafter\def\csname R@simclr_all_t0.1_e100:lp5_train:n\endcsname{1}
\expandafter\def\csname R@simclr_all_t0.1_e100:lp5_train:pm\endcsname{89.2}
\expandafter\def\csname R@simclr_all_t0.1_e100:seen_cdnv\endcsname{2.39}
\expandafter\def\csname R@simclr_all_t0.1_e100:seen_cdnv:n\endcsname{1}
\expandafter\def\csname R@simclr_all_t0.1_e100:seen_cdnv:pm\endcsname{2.39}
\expandafter\def\csname R@simclr_all_t0.1_e100:test_cdnv\endcsname{2.36}
\expandafter\def\csname R@simclr_all_t0.1_e100:test_cdnv:n\endcsname{1}
\expandafter\def\csname R@simclr_all_t0.1_e100:test_cdnv:pm\endcsname{2.36}
\expandafter\def\csname R@simclr_all_t0.1_e100:time\endcsname{26}
\expandafter\def\csname R@simclr_exp2_e100:cdnv_lab\endcsname{6.94}
\expandafter\def\csname R@simclr_exp2_e100:cdnv_lab:n\endcsname{1}
\expandafter\def\csname R@simclr_exp2_e100:cdnv_lab:pm\endcsname{6.94}
\expandafter\def\csname R@simclr_exp2_e100:cdnv_rest\endcsname{7.43}
\expandafter\def\csname R@simclr_exp2_e100:cdnv_rest:n\endcsname{1}
\expandafter\def\csname R@simclr_exp2_e100:cdnv_rest:pm\endcsname{7.43}
\expandafter\def\csname R@simclr_exp2_e100:cdnv_test\endcsname{7.24}
\expandafter\def\csname R@simclr_exp2_e100:cdnv_test:n\endcsname{1}
\expandafter\def\csname R@simclr_exp2_e100:cdnv_test:pm\endcsname{7.24}
\expandafter\def\csname R@simclr_exp2_e100:cka_hist\endcsname{0.57}
\expandafter\def\csname R@simclr_exp2_e100:cka_hist:n\endcsname{1}
\expandafter\def\csname R@simclr_exp2_e100:cka_hist:pm\endcsname{0.57}
\expandafter\def\csname R@simclr_exp2_e100:cka_label\endcsname{0.16}
\expandafter\def\csname R@simclr_exp2_e100:cka_label:n\endcsname{1}
\expandafter\def\csname R@simclr_exp2_e100:cka_label:pm\endcsname{0.16}
\expandafter\def\csname R@simclr_exp2_e100:knn\endcsname{49.1}
\expandafter\def\csname R@simclr_exp2_e100:knn:n\endcsname{1}
\expandafter\def\csname R@simclr_exp2_e100:knn:pm\endcsname{49.1}
\expandafter\def\csname R@simclr_exp2_e100:linear_acc_gray\endcsname{24.5}
\expandafter\def\csname R@simclr_exp2_e100:linear_acc_gray:n\endcsname{1}
\expandafter\def\csname R@simclr_exp2_e100:linear_acc_gray:pm\endcsname{24.5}
\expandafter\def\csname R@simclr_exp2_e100:lp5\endcsname{54.9}
\expandafter\def\csname R@simclr_exp2_e100:lp50\endcsname{60.9}
\expandafter\def\csname R@simclr_exp2_e100:lp50:n\endcsname{1}
\expandafter\def\csname R@simclr_exp2_e100:lp50:pm\endcsname{60.9}
\expandafter\def\csname R@simclr_exp2_e100:lp5:n\endcsname{1}
\expandafter\def\csname R@simclr_exp2_e100:lp5:pm\endcsname{54.9}
\expandafter\def\csname R@simclr_exp2_e100:lp5_train\endcsname{66.9}
\expandafter\def\csname R@simclr_exp2_e100:lp5_train:n\endcsname{1}
\expandafter\def\csname R@simclr_exp2_e100:lp5_train:pm\endcsname{66.9}
\expandafter\def\csname R@simclr_exp2_e100:seen_cdnv\endcsname{7.41}
\expandafter\def\csname R@simclr_exp2_e100:seen_cdnv:n\endcsname{1}
\expandafter\def\csname R@simclr_exp2_e100:seen_cdnv:pm\endcsname{7.41}
\expandafter\def\csname R@simclr_exp2_e100:test_cdnv\endcsname{7.24}
\expandafter\def\csname R@simclr_exp2_e100:test_cdnv:n\endcsname{1}
\expandafter\def\csname R@simclr_exp2_e100:test_cdnv:pm\endcsname{7.24}
\expandafter\def\csname R@simclr_exp2_e100:time\endcsname{13}
\expandafter\def\csname R@simclr_exp5_e100:cdnv_lab\endcsname{2.70}
\expandafter\def\csname R@simclr_exp5_e100:cdnv_lab:n\endcsname{1}
\expandafter\def\csname R@simclr_exp5_e100:cdnv_lab:pm\endcsname{2.70}
\expandafter\def\csname R@simclr_exp5_e100:cdnv_rest\endcsname{2.77}
\expandafter\def\csname R@simclr_exp5_e100:cdnv_rest:n\endcsname{1}
\expandafter\def\csname R@simclr_exp5_e100:cdnv_rest:pm\endcsname{2.77}
\expandafter\def\csname R@simclr_exp5_e100:cdnv_test\endcsname{2.78}
\expandafter\def\csname R@simclr_exp5_e100:cdnv_test:n\endcsname{1}
\expandafter\def\csname R@simclr_exp5_e100:cdnv_test:pm\endcsname{2.78}
\expandafter\def\csname R@simclr_exp5_e100:cka_hist\endcsname{0.47}
\expandafter\def\csname R@simclr_exp5_e100:cka_hist:n\endcsname{1}
\expandafter\def\csname R@simclr_exp5_e100:cka_hist:pm\endcsname{0.47}
\expandafter\def\csname R@simclr_exp5_e100:cka_label\endcsname{0.28}
\expandafter\def\csname R@simclr_exp5_e100:cka_label:n\endcsname{1}
\expandafter\def\csname R@simclr_exp5_e100:cka_label:pm\endcsname{0.28}
\expandafter\def\csname R@simclr_exp5_e100:knn\endcsname{66.3}
\expandafter\def\csname R@simclr_exp5_e100:knn:n\endcsname{1}
\expandafter\def\csname R@simclr_exp5_e100:knn:pm\endcsname{66.3}
\expandafter\def\csname R@simclr_exp5_e100:linear_acc_gray\endcsname{38.2}
\expandafter\def\csname R@simclr_exp5_e100:linear_acc_gray:n\endcsname{1}
\expandafter\def\csname R@simclr_exp5_e100:linear_acc_gray:pm\endcsname{38.2}
\expandafter\def\csname R@simclr_exp5_e100:lp5\endcsname{72.0}
\expandafter\def\csname R@simclr_exp5_e100:lp50\endcsname{75.9}
\expandafter\def\csname R@simclr_exp5_e100:lp50:n\endcsname{1}
\expandafter\def\csname R@simclr_exp5_e100:lp50:pm\endcsname{75.9}
\expandafter\def\csname R@simclr_exp5_e100:lp5:n\endcsname{1}
\expandafter\def\csname R@simclr_exp5_e100:lp5:pm\endcsname{72.0}
\expandafter\def\csname R@simclr_exp5_e100:lp5_train\endcsname{79.3}
\expandafter\def\csname R@simclr_exp5_e100:lp5_train:n\endcsname{1}
\expandafter\def\csname R@simclr_exp5_e100:lp5_train:pm\endcsname{79.3}
\expandafter\def\csname R@simclr_exp5_e100:seen_cdnv\endcsname{2.77}
\expandafter\def\csname R@simclr_exp5_e100:seen_cdnv:n\endcsname{1}
\expandafter\def\csname R@simclr_exp5_e100:seen_cdnv:pm\endcsname{2.77}
\expandafter\def\csname R@simclr_exp5_e100:test_cdnv\endcsname{2.78}
\expandafter\def\csname R@simclr_exp5_e100:test_cdnv:n\endcsname{1}
\expandafter\def\csname R@simclr_exp5_e100:test_cdnv:pm\endcsname{2.78}
\expandafter\def\csname R@simclr_exp5_e100:time\endcsname{14}
\expandafter\def\csname R@simclr_exp6_e100:cdnv_lab\endcsname{2.22}
\expandafter\def\csname R@simclr_exp6_e100:cdnv_lab:n\endcsname{3}
\expandafter\def\csname R@simclr_exp6_e100:cdnv_lab:pm\endcsname{2.22\,$\pm$\,0.02}
\expandafter\def\csname R@simclr_exp6_e100:cdnv_rest\endcsname{2.22}
\expandafter\def\csname R@simclr_exp6_e100:cdnv_rest:n\endcsname{3}
\expandafter\def\csname R@simclr_exp6_e100:cdnv_rest:pm\endcsname{2.22\,$\pm$\,0.01}
\expandafter\def\csname R@simclr_exp6_e100:cdnv_test\endcsname{2.23}
\expandafter\def\csname R@simclr_exp6_e100:cdnv_test:n\endcsname{3}
\expandafter\def\csname R@simclr_exp6_e100:cdnv_test:pm\endcsname{2.23\,$\pm$\,0.01}
\expandafter\def\csname R@simclr_exp6_e100:cka_hist\endcsname{0.31}
\expandafter\def\csname R@simclr_exp6_e100:cka_hist:n\endcsname{3}
\expandafter\def\csname R@simclr_exp6_e100:cka_hist:pm\endcsname{0.31\,$\pm$\,0.00}
\expandafter\def\csname R@simclr_exp6_e100:cka_label\endcsname{0.34}
\expandafter\def\csname R@simclr_exp6_e100:cka_label:n\endcsname{3}
\expandafter\def\csname R@simclr_exp6_e100:cka_label:pm\endcsname{0.34\,$\pm$\,0.00}
\expandafter\def\csname R@simclr_exp6_e100:knn\endcsname{70.3}
\expandafter\def\csname R@simclr_exp6_e100:knn:n\endcsname{3}
\expandafter\def\csname R@simclr_exp6_e100:knn:pm\endcsname{70.3\,$\pm$\,0.2}
\expandafter\def\csname R@simclr_exp6_e100:linear_acc_gray\endcsname{75.8}
\expandafter\def\csname R@simclr_exp6_e100:linear_acc_gray:n\endcsname{3}
\expandafter\def\csname R@simclr_exp6_e100:linear_acc_gray:pm\endcsname{75.8\,$\pm$\,0.2}
\expandafter\def\csname R@simclr_exp6_e100:lp5\endcsname{73.6}
\expandafter\def\csname R@simclr_exp6_e100:lp50\endcsname{77.3}
\expandafter\def\csname R@simclr_exp6_e100:lp50:n\endcsname{3}
\expandafter\def\csname R@simclr_exp6_e100:lp50:pm\endcsname{77.3\,$\pm$\,0.4}
\expandafter\def\csname R@simclr_exp6_e100:lp5:n\endcsname{3}
\expandafter\def\csname R@simclr_exp6_e100:lp5:pm\endcsname{73.6\,$\pm$\,0.7}
\expandafter\def\csname R@simclr_exp6_e100:lp5_train\endcsname{83.8}
\expandafter\def\csname R@simclr_exp6_e100:lp5_train:n\endcsname{3}
\expandafter\def\csname R@simclr_exp6_e100:lp5_train:pm\endcsname{83.8\,$\pm$\,5.0}
\expandafter\def\csname R@simclr_exp6_e100:seen_cdnv\endcsname{2.22}
\expandafter\def\csname R@simclr_exp6_e100:seen_cdnv:n\endcsname{3}
\expandafter\def\csname R@simclr_exp6_e100:seen_cdnv:pm\endcsname{2.22\,$\pm$\,0.01}
\expandafter\def\csname R@simclr_exp6_e100:test_cdnv\endcsname{2.23}
\expandafter\def\csname R@simclr_exp6_e100:test_cdnv:n\endcsname{3}
\expandafter\def\csname R@simclr_exp6_e100:test_cdnv:pm\endcsname{2.23\,$\pm$\,0.01}
\expandafter\def\csname R@simclr_exp6_e100:time\endcsname{13}
\expandafter\def\csname R@simclr_sub_cluster10_f0.1_e100:cdnv_lab\endcsname{3.01}
\expandafter\def\csname R@simclr_sub_cluster10_f0.1_e100:cdnv_lab:n\endcsname{1}
\expandafter\def\csname R@simclr_sub_cluster10_f0.1_e100:cdnv_lab:pm\endcsname{3.01}
\expandafter\def\csname R@simclr_sub_cluster10_f0.1_e100:cdnv_rest\endcsname{2.97}
\expandafter\def\csname R@simclr_sub_cluster10_f0.1_e100:cdnv_rest:n\endcsname{1}
\expandafter\def\csname R@simclr_sub_cluster10_f0.1_e100:cdnv_rest:pm\endcsname{2.97}
\expandafter\def\csname R@simclr_sub_cluster10_f0.1_e100:cdnv_test\endcsname{2.86}
\expandafter\def\csname R@simclr_sub_cluster10_f0.1_e100:cdnv_test:n\endcsname{1}
\expandafter\def\csname R@simclr_sub_cluster10_f0.1_e100:cdnv_test:pm\endcsname{2.86}
\expandafter\def\csname R@simclr_sub_cluster10_f0.1_e100:cka_hist\endcsname{0.11}
\expandafter\def\csname R@simclr_sub_cluster10_f0.1_e100:cka_hist:n\endcsname{1}
\expandafter\def\csname R@simclr_sub_cluster10_f0.1_e100:cka_hist:pm\endcsname{0.11}
\expandafter\def\csname R@simclr_sub_cluster10_f0.1_e100:cka_label\endcsname{0.31}
\expandafter\def\csname R@simclr_sub_cluster10_f0.1_e100:cka_label:n\endcsname{1}
\expandafter\def\csname R@simclr_sub_cluster10_f0.1_e100:cka_label:pm\endcsname{0.31}
\expandafter\def\csname R@simclr_sub_cluster10_f0.1_e100:heldout_cdnv\endcsname{2.89}
\expandafter\def\csname R@simclr_sub_cluster10_f0.1_e100:heldout_cdnv:n\endcsname{1}
\expandafter\def\csname R@simclr_sub_cluster10_f0.1_e100:heldout_cdnv:pm\endcsname{2.89}
\expandafter\def\csname R@simclr_sub_cluster10_f0.1_e100:knn\endcsname{74.0}
\expandafter\def\csname R@simclr_sub_cluster10_f0.1_e100:knn:n\endcsname{1}
\expandafter\def\csname R@simclr_sub_cluster10_f0.1_e100:knn:pm\endcsname{74.0}
\expandafter\def\csname R@simclr_sub_cluster10_f0.1_e100:linear_acc_gray\endcsname{75.6}
\expandafter\def\csname R@simclr_sub_cluster10_f0.1_e100:linear_acc_gray:n\endcsname{1}
\expandafter\def\csname R@simclr_sub_cluster10_f0.1_e100:linear_acc_gray:pm\endcsname{75.6}
\expandafter\def\csname R@simclr_sub_cluster10_f0.1_e100:lp5\endcsname{69.4}
\expandafter\def\csname R@simclr_sub_cluster10_f0.1_e100:lp50\endcsname{76.9}
\expandafter\def\csname R@simclr_sub_cluster10_f0.1_e100:lp50:n\endcsname{1}
\expandafter\def\csname R@simclr_sub_cluster10_f0.1_e100:lp50:pm\endcsname{76.9}
\expandafter\def\csname R@simclr_sub_cluster10_f0.1_e100:lp5:n\endcsname{1}
\expandafter\def\csname R@simclr_sub_cluster10_f0.1_e100:lp5:pm\endcsname{69.4}
\expandafter\def\csname R@simclr_sub_cluster10_f0.1_e100:lp5_train\endcsname{85.1}
\expandafter\def\csname R@simclr_sub_cluster10_f0.1_e100:lp5_train:n\endcsname{1}
\expandafter\def\csname R@simclr_sub_cluster10_f0.1_e100:lp5_train:pm\endcsname{85.1}
\expandafter\def\csname R@simclr_sub_cluster10_f0.1_e100:seen_cdnv\endcsname{2.24}
\expandafter\def\csname R@simclr_sub_cluster10_f0.1_e100:seen_cdnv:n\endcsname{1}
\expandafter\def\csname R@simclr_sub_cluster10_f0.1_e100:seen_cdnv:pm\endcsname{2.24}
\expandafter\def\csname R@simclr_sub_cluster10_f0.1_e100:test_cdnv\endcsname{2.86}
\expandafter\def\csname R@simclr_sub_cluster10_f0.1_e100:test_cdnv:n\endcsname{1}
\expandafter\def\csname R@simclr_sub_cluster10_f0.1_e100:test_cdnv:pm\endcsname{2.86}
\expandafter\def\csname R@simclr_sub_cluster10_f0.1_e100:time\endcsname{22}
\expandafter\def\csname R@simclr_sub_cluster50_f0.1_e100:cdnv_lab\endcsname{3.12}
\expandafter\def\csname R@simclr_sub_cluster50_f0.1_e100:cdnv_lab:n\endcsname{3}
\expandafter\def\csname R@simclr_sub_cluster50_f0.1_e100:cdnv_lab:pm\endcsname{3.12\,$\pm$\,0.07}
\expandafter\def\csname R@simclr_sub_cluster50_f0.1_e100:cdnv_rest\endcsname{3.08}
\expandafter\def\csname R@simclr_sub_cluster50_f0.1_e100:cdnv_rest:n\endcsname{3}
\expandafter\def\csname R@simclr_sub_cluster50_f0.1_e100:cdnv_rest:pm\endcsname{3.08\,$\pm$\,0.08}
\expandafter\def\csname R@simclr_sub_cluster50_f0.1_e100:cdnv_test\endcsname{2.96}
\expandafter\def\csname R@simclr_sub_cluster50_f0.1_e100:cdnv_test:n\endcsname{3}
\expandafter\def\csname R@simclr_sub_cluster50_f0.1_e100:cdnv_test:pm\endcsname{2.96\,$\pm$\,0.11}
\expandafter\def\csname R@simclr_sub_cluster50_f0.1_e100:cka_hist\endcsname{0.12}
\expandafter\def\csname R@simclr_sub_cluster50_f0.1_e100:cka_hist:n\endcsname{3}
\expandafter\def\csname R@simclr_sub_cluster50_f0.1_e100:cka_hist:pm\endcsname{0.12\,$\pm$\,0.01}
\expandafter\def\csname R@simclr_sub_cluster50_f0.1_e100:cka_label\endcsname{0.32}
\expandafter\def\csname R@simclr_sub_cluster50_f0.1_e100:cka_label:n\endcsname{3}
\expandafter\def\csname R@simclr_sub_cluster50_f0.1_e100:cka_label:pm\endcsname{0.32\,$\pm$\,0.00}
\expandafter\def\csname R@simclr_sub_cluster50_f0.1_e100:heldout_cdnv\endcsname{3.05}
\expandafter\def\csname R@simclr_sub_cluster50_f0.1_e100:heldout_cdnv:n\endcsname{3}
\expandafter\def\csname R@simclr_sub_cluster50_f0.1_e100:heldout_cdnv:pm\endcsname{3.05\,$\pm$\,0.09}
\expandafter\def\csname R@simclr_sub_cluster50_f0.1_e100:knn\endcsname{72.6}
\expandafter\def\csname R@simclr_sub_cluster50_f0.1_e100:knn:n\endcsname{3}
\expandafter\def\csname R@simclr_sub_cluster50_f0.1_e100:knn:pm\endcsname{72.6\,$\pm$\,0.8}
\expandafter\def\csname R@simclr_sub_cluster50_f0.1_e100:linear_acc_gray\endcsname{75.9}
\expandafter\def\csname R@simclr_sub_cluster50_f0.1_e100:linear_acc_gray:n\endcsname{3}
\expandafter\def\csname R@simclr_sub_cluster50_f0.1_e100:linear_acc_gray:pm\endcsname{75.9\,$\pm$\,0.4}
\expandafter\def\csname R@simclr_sub_cluster50_f0.1_e100:lp5\endcsname{65.8}
\expandafter\def\csname R@simclr_sub_cluster50_f0.1_e100:lp50\endcsname{77.4}
\expandafter\def\csname R@simclr_sub_cluster50_f0.1_e100:lp50:n\endcsname{3}
\expandafter\def\csname R@simclr_sub_cluster50_f0.1_e100:lp50:pm\endcsname{77.4\,$\pm$\,0.4}
\expandafter\def\csname R@simclr_sub_cluster50_f0.1_e100:lp5:n\endcsname{3}
\expandafter\def\csname R@simclr_sub_cluster50_f0.1_e100:lp5:pm\endcsname{65.8\,$\pm$\,0.9}
\expandafter\def\csname R@simclr_sub_cluster50_f0.1_e100:lp5_train\endcsname{83.8}
\expandafter\def\csname R@simclr_sub_cluster50_f0.1_e100:lp5_train:n\endcsname{3}
\expandafter\def\csname R@simclr_sub_cluster50_f0.1_e100:lp5_train:pm\endcsname{83.8\,$\pm$\,0.7}
\expandafter\def\csname R@simclr_sub_cluster50_f0.1_e100:seen_cdnv\endcsname{1.77}
\expandafter\def\csname R@simclr_sub_cluster50_f0.1_e100:seen_cdnv:n\endcsname{3}
\expandafter\def\csname R@simclr_sub_cluster50_f0.1_e100:seen_cdnv:pm\endcsname{1.77\,$\pm$\,0.06}
\expandafter\def\csname R@simclr_sub_cluster50_f0.1_e100:test_cdnv\endcsname{2.96}
\expandafter\def\csname R@simclr_sub_cluster50_f0.1_e100:test_cdnv:n\endcsname{3}
\expandafter\def\csname R@simclr_sub_cluster50_f0.1_e100:test_cdnv:pm\endcsname{2.96\,$\pm$\,0.11}
\expandafter\def\csname R@simclr_sub_cluster50_f0.1_e100:time\endcsname{12}
\expandafter\def\csname R@simclr_sub_f0.01_e100:cdnv_lab\endcsname{13.37}
\expandafter\def\csname R@simclr_sub_f0.01_e100:cdnv_lab:n\endcsname{1}
\expandafter\def\csname R@simclr_sub_f0.01_e100:cdnv_lab:pm\endcsname{13.37}
\expandafter\def\csname R@simclr_sub_f0.01_e100:cdnv_rest\endcsname{8.61}
\expandafter\def\csname R@simclr_sub_f0.01_e100:cdnv_rest:n\endcsname{1}
\expandafter\def\csname R@simclr_sub_f0.01_e100:cdnv_rest:pm\endcsname{8.61}
\expandafter\def\csname R@simclr_sub_f0.01_e100:cdnv_test\endcsname{8.21}
\expandafter\def\csname R@simclr_sub_f0.01_e100:cdnv_test:n\endcsname{1}
\expandafter\def\csname R@simclr_sub_f0.01_e100:cdnv_test:pm\endcsname{8.21}
\expandafter\def\csname R@simclr_sub_f0.01_e100:cka_hist\endcsname{0.15}
\expandafter\def\csname R@simclr_sub_f0.01_e100:cka_hist:n\endcsname{1}
\expandafter\def\csname R@simclr_sub_f0.01_e100:cka_hist:pm\endcsname{0.15}
\expandafter\def\csname R@simclr_sub_f0.01_e100:cka_label\endcsname{0.17}
\expandafter\def\csname R@simclr_sub_f0.01_e100:cka_label:n\endcsname{1}
\expandafter\def\csname R@simclr_sub_f0.01_e100:cka_label:pm\endcsname{0.17}
\expandafter\def\csname R@simclr_sub_f0.01_e100:heldout_cdnv\endcsname{8.62}
\expandafter\def\csname R@simclr_sub_f0.01_e100:heldout_cdnv:n\endcsname{1}
\expandafter\def\csname R@simclr_sub_f0.01_e100:heldout_cdnv:pm\endcsname{8.62}
\expandafter\def\csname R@simclr_sub_f0.01_e100:knn\endcsname{53.0}
\expandafter\def\csname R@simclr_sub_f0.01_e100:knn:n\endcsname{1}
\expandafter\def\csname R@simclr_sub_f0.01_e100:knn:pm\endcsname{53.0}
\expandafter\def\csname R@simclr_sub_f0.01_e100:linear_acc_gray\endcsname{57.3}
\expandafter\def\csname R@simclr_sub_f0.01_e100:linear_acc_gray:n\endcsname{1}
\expandafter\def\csname R@simclr_sub_f0.01_e100:linear_acc_gray:pm\endcsname{57.3}
\expandafter\def\csname R@simclr_sub_f0.01_e100:lp5\endcsname{37.3}
\expandafter\def\csname R@simclr_sub_f0.01_e100:lp50\endcsname{60.6}
\expandafter\def\csname R@simclr_sub_f0.01_e100:lp50:n\endcsname{1}
\expandafter\def\csname R@simclr_sub_f0.01_e100:lp50:pm\endcsname{60.6}
\expandafter\def\csname R@simclr_sub_f0.01_e100:lp5:n\endcsname{1}
\expandafter\def\csname R@simclr_sub_f0.01_e100:lp5:pm\endcsname{37.3}
\expandafter\def\csname R@simclr_sub_f0.01_e100:lp5_train\endcsname{62.2}
\expandafter\def\csname R@simclr_sub_f0.01_e100:lp5_train:n\endcsname{1}
\expandafter\def\csname R@simclr_sub_f0.01_e100:lp5_train:pm\endcsname{62.2}
\expandafter\def\csname R@simclr_sub_f0.01_e100:seen_cdnv\endcsname{6.82}
\expandafter\def\csname R@simclr_sub_f0.01_e100:seen_cdnv:n\endcsname{1}
\expandafter\def\csname R@simclr_sub_f0.01_e100:seen_cdnv:pm\endcsname{6.82}
\expandafter\def\csname R@simclr_sub_f0.01_e100:test_cdnv\endcsname{8.21}
\expandafter\def\csname R@simclr_sub_f0.01_e100:test_cdnv:n\endcsname{1}
\expandafter\def\csname R@simclr_sub_f0.01_e100:test_cdnv:pm\endcsname{8.21}
\expandafter\def\csname R@simclr_sub_f0.01_e100:time\endcsname{12}
\expandafter\def\csname R@simclr_sub_f0.05_e100:cdnv_lab\endcsname{4.65}
\expandafter\def\csname R@simclr_sub_f0.05_e100:cdnv_lab:n\endcsname{1}
\expandafter\def\csname R@simclr_sub_f0.05_e100:cdnv_lab:pm\endcsname{4.65}
\expandafter\def\csname R@simclr_sub_f0.05_e100:cdnv_rest\endcsname{3.90}
\expandafter\def\csname R@simclr_sub_f0.05_e100:cdnv_rest:n\endcsname{1}
\expandafter\def\csname R@simclr_sub_f0.05_e100:cdnv_rest:pm\endcsname{3.90}
\expandafter\def\csname R@simclr_sub_f0.05_e100:cdnv_test\endcsname{3.81}
\expandafter\def\csname R@simclr_sub_f0.05_e100:cdnv_test:n\endcsname{1}
\expandafter\def\csname R@simclr_sub_f0.05_e100:cdnv_test:pm\endcsname{3.81}
\expandafter\def\csname R@simclr_sub_f0.05_e100:cka_hist\endcsname{0.12}
\expandafter\def\csname R@simclr_sub_f0.05_e100:cka_hist:n\endcsname{1}
\expandafter\def\csname R@simclr_sub_f0.05_e100:cka_hist:pm\endcsname{0.12}
\expandafter\def\csname R@simclr_sub_f0.05_e100:cka_label\endcsname{0.28}
\expandafter\def\csname R@simclr_sub_f0.05_e100:cka_label:n\endcsname{1}
\expandafter\def\csname R@simclr_sub_f0.05_e100:cka_label:pm\endcsname{0.28}
\expandafter\def\csname R@simclr_sub_f0.05_e100:heldout_cdnv\endcsname{3.89}
\expandafter\def\csname R@simclr_sub_f0.05_e100:heldout_cdnv:n\endcsname{1}
\expandafter\def\csname R@simclr_sub_f0.05_e100:heldout_cdnv:pm\endcsname{3.89}
\expandafter\def\csname R@simclr_sub_f0.05_e100:knn\endcsname{68.3}
\expandafter\def\csname R@simclr_sub_f0.05_e100:knn:n\endcsname{1}
\expandafter\def\csname R@simclr_sub_f0.05_e100:knn:pm\endcsname{68.3}
\expandafter\def\csname R@simclr_sub_f0.05_e100:linear_acc_gray\endcsname{70.1}
\expandafter\def\csname R@simclr_sub_f0.05_e100:linear_acc_gray:n\endcsname{1}
\expandafter\def\csname R@simclr_sub_f0.05_e100:linear_acc_gray:pm\endcsname{70.1}
\expandafter\def\csname R@simclr_sub_f0.05_e100:lp5\endcsname{62.7}
\expandafter\def\csname R@simclr_sub_f0.05_e100:lp50\endcsname{71.5}
\expandafter\def\csname R@simclr_sub_f0.05_e100:lp50:n\endcsname{1}
\expandafter\def\csname R@simclr_sub_f0.05_e100:lp50:pm\endcsname{71.5}
\expandafter\def\csname R@simclr_sub_f0.05_e100:lp5:n\endcsname{1}
\expandafter\def\csname R@simclr_sub_f0.05_e100:lp5:pm\endcsname{62.7}
\expandafter\def\csname R@simclr_sub_f0.05_e100:lp5_train\endcsname{74.0}
\expandafter\def\csname R@simclr_sub_f0.05_e100:lp5_train:n\endcsname{1}
\expandafter\def\csname R@simclr_sub_f0.05_e100:lp5_train:pm\endcsname{74.0}
\expandafter\def\csname R@simclr_sub_f0.05_e100:seen_cdnv\endcsname{4.08}
\expandafter\def\csname R@simclr_sub_f0.05_e100:seen_cdnv:n\endcsname{1}
\expandafter\def\csname R@simclr_sub_f0.05_e100:seen_cdnv:pm\endcsname{4.08}
\expandafter\def\csname R@simclr_sub_f0.05_e100:test_cdnv\endcsname{3.81}
\expandafter\def\csname R@simclr_sub_f0.05_e100:test_cdnv:n\endcsname{1}
\expandafter\def\csname R@simclr_sub_f0.05_e100:test_cdnv:pm\endcsname{3.81}
\expandafter\def\csname R@simclr_sub_f0.05_e100:time\endcsname{12}
\expandafter\def\csname R@simclr_sub_f0.1_e1000:cdnv_lab\endcsname{9.32}
\expandafter\def\csname R@simclr_sub_f0.1_e1000:cdnv_lab:n\endcsname{3}
\expandafter\def\csname R@simclr_sub_f0.1_e1000:cdnv_lab:pm\endcsname{9.32\,$\pm$\,0.19}
\expandafter\def\csname R@simclr_sub_f0.1_e1000:cdnv_rest\endcsname{8.11}
\expandafter\def\csname R@simclr_sub_f0.1_e1000:cdnv_rest:n\endcsname{3}
\expandafter\def\csname R@simclr_sub_f0.1_e1000:cdnv_rest:pm\endcsname{8.11\,$\pm$\,0.22}
\expandafter\def\csname R@simclr_sub_f0.1_e1000:cdnv_test\endcsname{8.01}
\expandafter\def\csname R@simclr_sub_f0.1_e1000:cdnv_test:n\endcsname{3}
\expandafter\def\csname R@simclr_sub_f0.1_e1000:cdnv_test:pm\endcsname{8.01\,$\pm$\,0.15}
\expandafter\def\csname R@simclr_sub_f0.1_e1000:cka_hist\endcsname{0.07}
\expandafter\def\csname R@simclr_sub_f0.1_e1000:cka_hist:n\endcsname{3}
\expandafter\def\csname R@simclr_sub_f0.1_e1000:cka_hist:pm\endcsname{0.07\,$\pm$\,0.00}
\expandafter\def\csname R@simclr_sub_f0.1_e1000:cka_label\endcsname{0.19}
\expandafter\def\csname R@simclr_sub_f0.1_e1000:cka_label:n\endcsname{3}
\expandafter\def\csname R@simclr_sub_f0.1_e1000:cka_label:pm\endcsname{0.19\,$\pm$\,0.00}
\expandafter\def\csname R@simclr_sub_f0.1_e1000:ft\endcsname{80.5}
\expandafter\def\csname R@simclr_sub_f0.1_e1000:ft:n\endcsname{3}
\expandafter\def\csname R@simclr_sub_f0.1_e1000:ft:pm\endcsname{80.5\,$\pm$\,0.5}
\expandafter\def\csname R@simclr_sub_f0.1_e1000:heldout_cdnv\endcsname{8.12}
\expandafter\def\csname R@simclr_sub_f0.1_e1000:heldout_cdnv:n\endcsname{3}
\expandafter\def\csname R@simclr_sub_f0.1_e1000:heldout_cdnv:pm\endcsname{8.12\,$\pm$\,0.22}
\expandafter\def\csname R@simclr_sub_f0.1_e1000:knn\endcsname{66.1}
\expandafter\def\csname R@simclr_sub_f0.1_e1000:knn:n\endcsname{3}
\expandafter\def\csname R@simclr_sub_f0.1_e1000:knn:pm\endcsname{66.1\,$\pm$\,0.6}
\expandafter\def\csname R@simclr_sub_f0.1_e1000:linear_acc_gray\endcsname{69.9}
\expandafter\def\csname R@simclr_sub_f0.1_e1000:linear_acc_gray:n\endcsname{3}
\expandafter\def\csname R@simclr_sub_f0.1_e1000:linear_acc_gray:pm\endcsname{69.9\,$\pm$\,0.2}
\expandafter\def\csname R@simclr_sub_f0.1_e1000:lp5\endcsname{63.9}
\expandafter\def\csname R@simclr_sub_f0.1_e1000:lp50\endcsname{71.3}
\expandafter\def\csname R@simclr_sub_f0.1_e1000:lp50:n\endcsname{3}
\expandafter\def\csname R@simclr_sub_f0.1_e1000:lp50:pm\endcsname{71.3\,$\pm$\,0.3}
\expandafter\def\csname R@simclr_sub_f0.1_e1000:lp5:n\endcsname{3}
\expandafter\def\csname R@simclr_sub_f0.1_e1000:lp5:pm\endcsname{63.9\,$\pm$\,1.8}
\expandafter\def\csname R@simclr_sub_f0.1_e1000:lp5_train\endcsname{76.2}
\expandafter\def\csname R@simclr_sub_f0.1_e1000:lp5_train:n\endcsname{3}
\expandafter\def\csname R@simclr_sub_f0.1_e1000:lp5_train:pm\endcsname{76.2\,$\pm$\,0.5}
\expandafter\def\csname R@simclr_sub_f0.1_e1000:seen_cdnv\endcsname{9.32}
\expandafter\def\csname R@simclr_sub_f0.1_e1000:seen_cdnv:n\endcsname{3}
\expandafter\def\csname R@simclr_sub_f0.1_e1000:seen_cdnv:pm\endcsname{9.32\,$\pm$\,0.19}
\expandafter\def\csname R@simclr_sub_f0.1_e1000:test_cdnv\endcsname{8.02}
\expandafter\def\csname R@simclr_sub_f0.1_e1000:test_cdnv:n\endcsname{3}
\expandafter\def\csname R@simclr_sub_f0.1_e1000:test_cdnv:pm\endcsname{8.02\,$\pm$\,0.15}
\expandafter\def\csname R@simclr_sub_f0.1_e1000:time\endcsname{250}
\expandafter\def\csname R@simclr_sub_f0.1_e100:cdnv_lab\endcsname{2.38}
\expandafter\def\csname R@simclr_sub_f0.1_e100:cdnv_lab:n\endcsname{5}
\expandafter\def\csname R@simclr_sub_f0.1_e100:cdnv_lab:pm\endcsname{2.38\,$\pm$\,0.03}
\expandafter\def\csname R@simclr_sub_f0.1_e100:cdnv_rest\endcsname{2.46}
\expandafter\def\csname R@simclr_sub_f0.1_e100:cdnv_rest:n\endcsname{5}
\expandafter\def\csname R@simclr_sub_f0.1_e100:cdnv_rest:pm\endcsname{2.46\,$\pm$\,0.07}
\expandafter\def\csname R@simclr_sub_f0.1_e100:cdnv_test\endcsname{2.46}
\expandafter\def\csname R@simclr_sub_f0.1_e100:cdnv_test:n\endcsname{5}
\expandafter\def\csname R@simclr_sub_f0.1_e100:cdnv_test:pm\endcsname{2.46\,$\pm$\,0.08}
\expandafter\def\csname R@simclr_sub_f0.1_e100:cka_hist\endcsname{0.13}
\expandafter\def\csname R@simclr_sub_f0.1_e100:cka_hist:n\endcsname{5}
\expandafter\def\csname R@simclr_sub_f0.1_e100:cka_hist:pm\endcsname{0.13\,$\pm$\,0.01}
\expandafter\def\csname R@simclr_sub_f0.1_e100:cka_label\endcsname{0.35}
\expandafter\def\csname R@simclr_sub_f0.1_e100:cka_label:n\endcsname{5}
\expandafter\def\csname R@simclr_sub_f0.1_e100:cka_label:pm\endcsname{0.35\,$\pm$\,0.01}
\expandafter\def\csname R@simclr_sub_f0.1_e100:ft\endcsname{80.9}
\expandafter\def\csname R@simclr_sub_f0.1_e100:ft:n\endcsname{5}
\expandafter\def\csname R@simclr_sub_f0.1_e100:ft:pm\endcsname{80.9\,$\pm$\,0.3}
\expandafter\def\csname R@simclr_sub_f0.1_e100:heldout_cdnv\endcsname{2.46}
\expandafter\def\csname R@simclr_sub_f0.1_e100:heldout_cdnv:n\endcsname{5}
\expandafter\def\csname R@simclr_sub_f0.1_e100:heldout_cdnv:pm\endcsname{2.46\,$\pm$\,0.07}
\expandafter\def\csname R@simclr_sub_f0.1_e100:knn\endcsname{74.0}
\expandafter\def\csname R@simclr_sub_f0.1_e100:knn:n\endcsname{5}
\expandafter\def\csname R@simclr_sub_f0.1_e100:knn:pm\endcsname{74.0\,$\pm$\,0.3}
\expandafter\def\csname R@simclr_sub_f0.1_e100:linear_acc_gray\endcsname{76.0}
\expandafter\def\csname R@simclr_sub_f0.1_e100:linear_acc_gray:n\endcsname{5}
\expandafter\def\csname R@simclr_sub_f0.1_e100:linear_acc_gray:pm\endcsname{76.0\,$\pm$\,0.2}
\expandafter\def\csname R@simclr_sub_f0.1_e100:lp5\endcsname{72.2}
\expandafter\def\csname R@simclr_sub_f0.1_e100:lp50\endcsname{77.1}
\expandafter\def\csname R@simclr_sub_f0.1_e100:lp50:n\endcsname{5}
\expandafter\def\csname R@simclr_sub_f0.1_e100:lp50:pm\endcsname{77.1\,$\pm$\,0.4}
\expandafter\def\csname R@simclr_sub_f0.1_e100:lp5:n\endcsname{5}
\expandafter\def\csname R@simclr_sub_f0.1_e100:lp5:pm\endcsname{72.2\,$\pm$\,0.5}
\expandafter\def\csname R@simclr_sub_f0.1_e100:lp5_train\endcsname{79.8}
\expandafter\def\csname R@simclr_sub_f0.1_e100:lp5_train:n\endcsname{5}
\expandafter\def\csname R@simclr_sub_f0.1_e100:lp5_train:pm\endcsname{79.8\,$\pm$\,0.7}
\expandafter\def\csname R@simclr_sub_f0.1_e100:seen_cdnv\endcsname{2.38}
\expandafter\def\csname R@simclr_sub_f0.1_e100:seen_cdnv:n\endcsname{5}
\expandafter\def\csname R@simclr_sub_f0.1_e100:seen_cdnv:pm\endcsname{2.38\,$\pm$\,0.03}
\expandafter\def\csname R@simclr_sub_f0.1_e100:test_cdnv\endcsname{2.46}
\expandafter\def\csname R@simclr_sub_f0.1_e100:test_cdnv:n\endcsname{5}
\expandafter\def\csname R@simclr_sub_f0.1_e100:test_cdnv:pm\endcsname{2.46\,$\pm$\,0.08}
\expandafter\def\csname R@simclr_sub_f0.1_e100:time\endcsname{12}
\expandafter\def\csname R@simclr_sub_f0.1_e200:cdnv_lab\endcsname{6.17}
\expandafter\def\csname R@simclr_sub_f0.1_e200:cdnv_lab:n\endcsname{5}
\expandafter\def\csname R@simclr_sub_f0.1_e200:cdnv_lab:pm\endcsname{6.17\,$\pm$\,0.16}
\expandafter\def\csname R@simclr_sub_f0.1_e200:cdnv_ratio\endcsname{0.9}
\expandafter\def\csname R@simclr_sub_f0.1_e200:cdnv_rest\endcsname{5.92}
\expandafter\def\csname R@simclr_sub_f0.1_e200:cdnv_rest:n\endcsname{5}
\expandafter\def\csname R@simclr_sub_f0.1_e200:cdnv_rest:pm\endcsname{5.92\,$\pm$\,0.19}
\expandafter\def\csname R@simclr_sub_f0.1_e200:cdnv_test\endcsname{5.85}
\expandafter\def\csname R@simclr_sub_f0.1_e200:cdnv_test:n\endcsname{5}
\expandafter\def\csname R@simclr_sub_f0.1_e200:cdnv_test:pm\endcsname{5.85\,$\pm$\,0.19}
\expandafter\def\csname R@simclr_sub_f0.1_e200:cka_hist\endcsname{0.10}
\expandafter\def\csname R@simclr_sub_f0.1_e200:cka_hist:n\endcsname{5}
\expandafter\def\csname R@simclr_sub_f0.1_e200:cka_hist:pm\endcsname{0.10\,$\pm$\,0.00}
\expandafter\def\csname R@simclr_sub_f0.1_e200:cka_label\endcsname{0.26}
\expandafter\def\csname R@simclr_sub_f0.1_e200:cka_label:n\endcsname{5}
\expandafter\def\csname R@simclr_sub_f0.1_e200:cka_label:pm\endcsname{0.26\,$\pm$\,0.01}
\expandafter\def\csname R@simclr_sub_f0.1_e200:ft\endcsname{79.3}
\expandafter\def\csname R@simclr_sub_f0.1_e200:ft:n\endcsname{5}
\expandafter\def\csname R@simclr_sub_f0.1_e200:ft:pm\endcsname{79.3\,$\pm$\,0.3}
\expandafter\def\csname R@simclr_sub_f0.1_e200:heldout_cdnv\endcsname{5.92}
\expandafter\def\csname R@simclr_sub_f0.1_e200:heldout_cdnv:n\endcsname{5}
\expandafter\def\csname R@simclr_sub_f0.1_e200:heldout_cdnv:pm\endcsname{5.92\,$\pm$\,0.19}
\expandafter\def\csname R@simclr_sub_f0.1_e200:knn\endcsname{71.2}
\expandafter\def\csname R@simclr_sub_f0.1_e200:knn:n\endcsname{5}
\expandafter\def\csname R@simclr_sub_f0.1_e200:knn:pm\endcsname{71.2\,$\pm$\,0.3}
\expandafter\def\csname R@simclr_sub_f0.1_e200:linear_acc_gray\endcsname{72.6}
\expandafter\def\csname R@simclr_sub_f0.1_e200:linear_acc_gray:n\endcsname{5}
\expandafter\def\csname R@simclr_sub_f0.1_e200:linear_acc_gray:pm\endcsname{72.6\,$\pm$\,0.5}
\expandafter\def\csname R@simclr_sub_f0.1_e200:lp5\endcsname{69.2}
\expandafter\def\csname R@simclr_sub_f0.1_e200:lp50\endcsname{73.7}
\expandafter\def\csname R@simclr_sub_f0.1_e200:lp50:n\endcsname{5}
\expandafter\def\csname R@simclr_sub_f0.1_e200:lp50:pm\endcsname{73.7\,$\pm$\,0.2}
\expandafter\def\csname R@simclr_sub_f0.1_e200:lp5:n\endcsname{5}
\expandafter\def\csname R@simclr_sub_f0.1_e200:lp5:pm\endcsname{69.2\,$\pm$\,0.9}
\expandafter\def\csname R@simclr_sub_f0.1_e200:lp5_train\endcsname{81.1}
\expandafter\def\csname R@simclr_sub_f0.1_e200:lp5_train:n\endcsname{5}
\expandafter\def\csname R@simclr_sub_f0.1_e200:lp5_train:pm\endcsname{81.1\,$\pm$\,0.6}
\expandafter\def\csname R@simclr_sub_f0.1_e200:seen_cdnv\endcsname{6.17}
\expandafter\def\csname R@simclr_sub_f0.1_e200:seen_cdnv:n\endcsname{5}
\expandafter\def\csname R@simclr_sub_f0.1_e200:seen_cdnv:pm\endcsname{6.17\,$\pm$\,0.16}
\expandafter\def\csname R@simclr_sub_f0.1_e200:test_cdnv\endcsname{5.85}
\expandafter\def\csname R@simclr_sub_f0.1_e200:test_cdnv:n\endcsname{5}
\expandafter\def\csname R@simclr_sub_f0.1_e200:test_cdnv:pm\endcsname{5.85\,$\pm$\,0.19}
\expandafter\def\csname R@simclr_sub_f0.1_e200:time\endcsname{24}
\expandafter\def\csname R@simclr_sub_f0.1_e400:cdnv_lab\endcsname{8.76}
\expandafter\def\csname R@simclr_sub_f0.1_e400:cdnv_lab:n\endcsname{3}
\expandafter\def\csname R@simclr_sub_f0.1_e400:cdnv_lab:pm\endcsname{8.76\,$\pm$\,0.21}
\expandafter\def\csname R@simclr_sub_f0.1_e400:cdnv_rest\endcsname{7.85}
\expandafter\def\csname R@simclr_sub_f0.1_e400:cdnv_rest:n\endcsname{3}
\expandafter\def\csname R@simclr_sub_f0.1_e400:cdnv_rest:pm\endcsname{7.85\,$\pm$\,0.13}
\expandafter\def\csname R@simclr_sub_f0.1_e400:cdnv_test\endcsname{7.75}
\expandafter\def\csname R@simclr_sub_f0.1_e400:cdnv_test:n\endcsname{3}
\expandafter\def\csname R@simclr_sub_f0.1_e400:cdnv_test:pm\endcsname{7.75\,$\pm$\,0.19}
\expandafter\def\csname R@simclr_sub_f0.1_e400:cka_hist\endcsname{0.09}
\expandafter\def\csname R@simclr_sub_f0.1_e400:cka_hist:n\endcsname{3}
\expandafter\def\csname R@simclr_sub_f0.1_e400:cka_hist:pm\endcsname{0.09\,$\pm$\,0.01}
\expandafter\def\csname R@simclr_sub_f0.1_e400:cka_label\endcsname{0.22}
\expandafter\def\csname R@simclr_sub_f0.1_e400:cka_label:n\endcsname{3}
\expandafter\def\csname R@simclr_sub_f0.1_e400:cka_label:pm\endcsname{0.22\,$\pm$\,0.01}
\expandafter\def\csname R@simclr_sub_f0.1_e400:ft\endcsname{79.7}
\expandafter\def\csname R@simclr_sub_f0.1_e400:ft:n\endcsname{3}
\expandafter\def\csname R@simclr_sub_f0.1_e400:ft:pm\endcsname{79.7\,$\pm$\,0.4}
\expandafter\def\csname R@simclr_sub_f0.1_e400:heldout_cdnv\endcsname{7.85}
\expandafter\def\csname R@simclr_sub_f0.1_e400:heldout_cdnv:n\endcsname{3}
\expandafter\def\csname R@simclr_sub_f0.1_e400:heldout_cdnv:pm\endcsname{7.85\,$\pm$\,0.13}
\expandafter\def\csname R@simclr_sub_f0.1_e400:knn\endcsname{67.9}
\expandafter\def\csname R@simclr_sub_f0.1_e400:knn:n\endcsname{3}
\expandafter\def\csname R@simclr_sub_f0.1_e400:knn:pm\endcsname{67.9\,$\pm$\,0.3}
\expandafter\def\csname R@simclr_sub_f0.1_e400:linear_acc_gray\endcsname{71.2}
\expandafter\def\csname R@simclr_sub_f0.1_e400:linear_acc_gray:n\endcsname{3}
\expandafter\def\csname R@simclr_sub_f0.1_e400:linear_acc_gray:pm\endcsname{71.2\,$\pm$\,0.1}
\expandafter\def\csname R@simclr_sub_f0.1_e400:lp5\endcsname{65.8}
\expandafter\def\csname R@simclr_sub_f0.1_e400:lp50\endcsname{72.5}
\expandafter\def\csname R@simclr_sub_f0.1_e400:lp50:n\endcsname{3}
\expandafter\def\csname R@simclr_sub_f0.1_e400:lp50:pm\endcsname{72.5\,$\pm$\,0.1}
\expandafter\def\csname R@simclr_sub_f0.1_e400:lp5:n\endcsname{3}
\expandafter\def\csname R@simclr_sub_f0.1_e400:lp5:pm\endcsname{65.8\,$\pm$\,0.2}
\expandafter\def\csname R@simclr_sub_f0.1_e400:lp5_train\endcsname{78.6}
\expandafter\def\csname R@simclr_sub_f0.1_e400:lp5_train:n\endcsname{3}
\expandafter\def\csname R@simclr_sub_f0.1_e400:lp5_train:pm\endcsname{78.6\,$\pm$\,0.6}
\expandafter\def\csname R@simclr_sub_f0.1_e400:seen_cdnv\endcsname{8.76}
\expandafter\def\csname R@simclr_sub_f0.1_e400:seen_cdnv:n\endcsname{3}
\expandafter\def\csname R@simclr_sub_f0.1_e400:seen_cdnv:pm\endcsname{8.76\,$\pm$\,0.21}
\expandafter\def\csname R@simclr_sub_f0.1_e400:test_cdnv\endcsname{7.76}
\expandafter\def\csname R@simclr_sub_f0.1_e400:test_cdnv:n\endcsname{3}
\expandafter\def\csname R@simclr_sub_f0.1_e400:test_cdnv:pm\endcsname{7.76\,$\pm$\,0.19}
\expandafter\def\csname R@simclr_sub_f0.1_e400:time\endcsname{48}
\expandafter\def\csname R@simclr_sub_f0.2_e100:cdnv_lab\endcsname{1.65}
\expandafter\def\csname R@simclr_sub_f0.2_e100:cdnv_lab:n\endcsname{1}
\expandafter\def\csname R@simclr_sub_f0.2_e100:cdnv_lab:pm\endcsname{1.65}
\expandafter\def\csname R@simclr_sub_f0.2_e100:cdnv_rest\endcsname{1.70}
\expandafter\def\csname R@simclr_sub_f0.2_e100:cdnv_rest:n\endcsname{1}
\expandafter\def\csname R@simclr_sub_f0.2_e100:cdnv_rest:pm\endcsname{1.70}
\expandafter\def\csname R@simclr_sub_f0.2_e100:cdnv_test\endcsname{1.71}
\expandafter\def\csname R@simclr_sub_f0.2_e100:cdnv_test:n\endcsname{1}
\expandafter\def\csname R@simclr_sub_f0.2_e100:cdnv_test:pm\endcsname{1.71}
\expandafter\def\csname R@simclr_sub_f0.2_e100:cka_hist\endcsname{0.16}
\expandafter\def\csname R@simclr_sub_f0.2_e100:cka_hist:n\endcsname{1}
\expandafter\def\csname R@simclr_sub_f0.2_e100:cka_hist:pm\endcsname{0.16}
\expandafter\def\csname R@simclr_sub_f0.2_e100:cka_label\endcsname{0.42}
\expandafter\def\csname R@simclr_sub_f0.2_e100:cka_label:n\endcsname{1}
\expandafter\def\csname R@simclr_sub_f0.2_e100:cka_label:pm\endcsname{0.42}
\expandafter\def\csname R@simclr_sub_f0.2_e100:heldout_cdnv\endcsname{1.69}
\expandafter\def\csname R@simclr_sub_f0.2_e100:heldout_cdnv:n\endcsname{1}
\expandafter\def\csname R@simclr_sub_f0.2_e100:heldout_cdnv:pm\endcsname{1.69}
\expandafter\def\csname R@simclr_sub_f0.2_e100:knn\endcsname{78.6}
\expandafter\def\csname R@simclr_sub_f0.2_e100:knn:n\endcsname{1}
\expandafter\def\csname R@simclr_sub_f0.2_e100:knn:pm\endcsname{78.6}
\expandafter\def\csname R@simclr_sub_f0.2_e100:linear_acc_gray\endcsname{80.7}
\expandafter\def\csname R@simclr_sub_f0.2_e100:linear_acc_gray:n\endcsname{1}
\expandafter\def\csname R@simclr_sub_f0.2_e100:linear_acc_gray:pm\endcsname{80.7}
\expandafter\def\csname R@simclr_sub_f0.2_e100:lp5\endcsname{79.9}
\expandafter\def\csname R@simclr_sub_f0.2_e100:lp50\endcsname{81.7}
\expandafter\def\csname R@simclr_sub_f0.2_e100:lp50:n\endcsname{1}
\expandafter\def\csname R@simclr_sub_f0.2_e100:lp50:pm\endcsname{81.7}
\expandafter\def\csname R@simclr_sub_f0.2_e100:lp5:n\endcsname{1}
\expandafter\def\csname R@simclr_sub_f0.2_e100:lp5:pm\endcsname{79.9}
\expandafter\def\csname R@simclr_sub_f0.2_e100:lp5_train\endcsname{88.0}
\expandafter\def\csname R@simclr_sub_f0.2_e100:lp5_train:n\endcsname{1}
\expandafter\def\csname R@simclr_sub_f0.2_e100:lp5_train:pm\endcsname{88.0}
\expandafter\def\csname R@simclr_sub_f0.2_e100:seen_cdnv\endcsname{1.67}
\expandafter\def\csname R@simclr_sub_f0.2_e100:seen_cdnv:n\endcsname{1}
\expandafter\def\csname R@simclr_sub_f0.2_e100:seen_cdnv:pm\endcsname{1.67}
\expandafter\def\csname R@simclr_sub_f0.2_e100:test_cdnv\endcsname{1.71}
\expandafter\def\csname R@simclr_sub_f0.2_e100:test_cdnv:n\endcsname{1}
\expandafter\def\csname R@simclr_sub_f0.2_e100:test_cdnv:pm\endcsname{1.71}
\expandafter\def\csname R@simclr_sub_f0.2_e100:time\endcsname{12}
\expandafter\def\csname R@simclr_sub_kcenter_f0.1_e100:cdnv_lab\endcsname{7.42}
\expandafter\def\csname R@simclr_sub_kcenter_f0.1_e100:cdnv_lab:n\endcsname{3}
\expandafter\def\csname R@simclr_sub_kcenter_f0.1_e100:cdnv_lab:pm\endcsname{7.42\,$\pm$\,0.21}
\expandafter\def\csname R@simclr_sub_kcenter_f0.1_e100:cdnv_rest\endcsname{7.57}
\expandafter\def\csname R@simclr_sub_kcenter_f0.1_e100:cdnv_rest:n\endcsname{3}
\expandafter\def\csname R@simclr_sub_kcenter_f0.1_e100:cdnv_rest:pm\endcsname{7.57\,$\pm$\,0.05}
\expandafter\def\csname R@simclr_sub_kcenter_f0.1_e100:cdnv_test\endcsname{6.72}
\expandafter\def\csname R@simclr_sub_kcenter_f0.1_e100:cdnv_test:n\endcsname{3}
\expandafter\def\csname R@simclr_sub_kcenter_f0.1_e100:cdnv_test:pm\endcsname{6.72\,$\pm$\,0.11}
\expandafter\def\csname R@simclr_sub_kcenter_f0.1_e100:cka_hist\endcsname{0.17}
\expandafter\def\csname R@simclr_sub_kcenter_f0.1_e100:cka_hist:n\endcsname{3}
\expandafter\def\csname R@simclr_sub_kcenter_f0.1_e100:cka_hist:pm\endcsname{0.17\,$\pm$\,0.00}
\expandafter\def\csname R@simclr_sub_kcenter_f0.1_e100:cka_label\endcsname{0.21}
\expandafter\def\csname R@simclr_sub_kcenter_f0.1_e100:cka_label:n\endcsname{3}
\expandafter\def\csname R@simclr_sub_kcenter_f0.1_e100:cka_label:pm\endcsname{0.21\,$\pm$\,0.00}
\expandafter\def\csname R@simclr_sub_kcenter_f0.1_e100:heldout_cdnv\endcsname{6.01}
\expandafter\def\csname R@simclr_sub_kcenter_f0.1_e100:heldout_cdnv:n\endcsname{3}
\expandafter\def\csname R@simclr_sub_kcenter_f0.1_e100:heldout_cdnv:pm\endcsname{6.01\,$\pm$\,0.07}
\expandafter\def\csname R@simclr_sub_kcenter_f0.1_e100:knn\endcsname{62.9}
\expandafter\def\csname R@simclr_sub_kcenter_f0.1_e100:knn:n\endcsname{3}
\expandafter\def\csname R@simclr_sub_kcenter_f0.1_e100:knn:pm\endcsname{62.9\,$\pm$\,0.5}
\expandafter\def\csname R@simclr_sub_kcenter_f0.1_e100:linear_acc_gray\endcsname{66.3}
\expandafter\def\csname R@simclr_sub_kcenter_f0.1_e100:linear_acc_gray:n\endcsname{3}
\expandafter\def\csname R@simclr_sub_kcenter_f0.1_e100:linear_acc_gray:pm\endcsname{66.3\,$\pm$\,0.4}
\expandafter\def\csname R@simclr_sub_kcenter_f0.1_e100:lp5\endcsname{52.2}
\expandafter\def\csname R@simclr_sub_kcenter_f0.1_e100:lp50\endcsname{67.7}
\expandafter\def\csname R@simclr_sub_kcenter_f0.1_e100:lp50:n\endcsname{3}
\expandafter\def\csname R@simclr_sub_kcenter_f0.1_e100:lp50:pm\endcsname{67.7\,$\pm$\,0.5}
\expandafter\def\csname R@simclr_sub_kcenter_f0.1_e100:lp5:n\endcsname{3}
\expandafter\def\csname R@simclr_sub_kcenter_f0.1_e100:lp5:pm\endcsname{52.2\,$\pm$\,3.1}
\expandafter\def\csname R@simclr_sub_kcenter_f0.1_e100:lp5_train\endcsname{70.6}
\expandafter\def\csname R@simclr_sub_kcenter_f0.1_e100:lp5_train:n\endcsname{3}
\expandafter\def\csname R@simclr_sub_kcenter_f0.1_e100:lp5_train:pm\endcsname{70.6\,$\pm$\,0.4}
\expandafter\def\csname R@simclr_sub_kcenter_f0.1_e100:seen_cdnv\endcsname{27.53}
\expandafter\def\csname R@simclr_sub_kcenter_f0.1_e100:seen_cdnv:n\endcsname{3}
\expandafter\def\csname R@simclr_sub_kcenter_f0.1_e100:seen_cdnv:pm\endcsname{27.53\,$\pm$\,1.26}
\expandafter\def\csname R@simclr_sub_kcenter_f0.1_e100:test_cdnv\endcsname{6.72}
\expandafter\def\csname R@simclr_sub_kcenter_f0.1_e100:test_cdnv:n\endcsname{3}
\expandafter\def\csname R@simclr_sub_kcenter_f0.1_e100:test_cdnv:pm\endcsname{6.72\,$\pm$\,0.11}
\expandafter\def\csname R@simclr_sub_kcenter_f0.1_e100:time\endcsname{12}
\expandafter\def\csname R@simclr_sub_mixcluster5025_f0.1_e100:cdnv_lab\endcsname{2.59}
\expandafter\def\csname R@simclr_sub_mixcluster5025_f0.1_e100:cdnv_lab:n\endcsname{3}
\expandafter\def\csname R@simclr_sub_mixcluster5025_f0.1_e100:cdnv_lab:pm\endcsname{2.59\,$\pm$\,0.13}
\expandafter\def\csname R@simclr_sub_mixcluster5025_f0.1_e100:cdnv_rest\endcsname{2.58}
\expandafter\def\csname R@simclr_sub_mixcluster5025_f0.1_e100:cdnv_rest:n\endcsname{3}
\expandafter\def\csname R@simclr_sub_mixcluster5025_f0.1_e100:cdnv_rest:pm\endcsname{2.58\,$\pm$\,0.14}
\expandafter\def\csname R@simclr_sub_mixcluster5025_f0.1_e100:cdnv_test\endcsname{2.52}
\expandafter\def\csname R@simclr_sub_mixcluster5025_f0.1_e100:cdnv_test:n\endcsname{3}
\expandafter\def\csname R@simclr_sub_mixcluster5025_f0.1_e100:cdnv_test:pm\endcsname{2.52\,$\pm$\,0.09}
\expandafter\def\csname R@simclr_sub_mixcluster5025_f0.1_e100:cka_hist\endcsname{0.13}
\expandafter\def\csname R@simclr_sub_mixcluster5025_f0.1_e100:cka_hist:n\endcsname{3}
\expandafter\def\csname R@simclr_sub_mixcluster5025_f0.1_e100:cka_hist:pm\endcsname{0.13\,$\pm$\,0.01}
\expandafter\def\csname R@simclr_sub_mixcluster5025_f0.1_e100:cka_label\endcsname{0.35}
\expandafter\def\csname R@simclr_sub_mixcluster5025_f0.1_e100:cka_label:n\endcsname{3}
\expandafter\def\csname R@simclr_sub_mixcluster5025_f0.1_e100:cka_label:pm\endcsname{0.35\,$\pm$\,0.01}
\expandafter\def\csname R@simclr_sub_mixcluster5025_f0.1_e100:heldout_cdnv\endcsname{2.53}
\expandafter\def\csname R@simclr_sub_mixcluster5025_f0.1_e100:heldout_cdnv:n\endcsname{3}
\expandafter\def\csname R@simclr_sub_mixcluster5025_f0.1_e100:heldout_cdnv:pm\endcsname{2.53\,$\pm$\,0.11}
\expandafter\def\csname R@simclr_sub_mixcluster5025_f0.1_e100:knn\endcsname{73.8}
\expandafter\def\csname R@simclr_sub_mixcluster5025_f0.1_e100:knn:n\endcsname{3}
\expandafter\def\csname R@simclr_sub_mixcluster5025_f0.1_e100:knn:pm\endcsname{73.8\,$\pm$\,0.6}
\expandafter\def\csname R@simclr_sub_mixcluster5025_f0.1_e100:linear_acc_gray\endcsname{75.6}
\expandafter\def\csname R@simclr_sub_mixcluster5025_f0.1_e100:linear_acc_gray:n\endcsname{3}
\expandafter\def\csname R@simclr_sub_mixcluster5025_f0.1_e100:linear_acc_gray:pm\endcsname{75.6\,$\pm$\,0.6}
\expandafter\def\csname R@simclr_sub_mixcluster5025_f0.1_e100:lp5\endcsname{71.5}
\expandafter\def\csname R@simclr_sub_mixcluster5025_f0.1_e100:lp50\endcsname{76.9}
\expandafter\def\csname R@simclr_sub_mixcluster5025_f0.1_e100:lp50:n\endcsname{3}
\expandafter\def\csname R@simclr_sub_mixcluster5025_f0.1_e100:lp50:pm\endcsname{76.9\,$\pm$\,0.5}
\expandafter\def\csname R@simclr_sub_mixcluster5025_f0.1_e100:lp5:n\endcsname{3}
\expandafter\def\csname R@simclr_sub_mixcluster5025_f0.1_e100:lp5:pm\endcsname{71.5\,$\pm$\,1.3}
\expandafter\def\csname R@simclr_sub_mixcluster5025_f0.1_e100:lp5_train\endcsname{79.6}
\expandafter\def\csname R@simclr_sub_mixcluster5025_f0.1_e100:lp5_train:n\endcsname{3}
\expandafter\def\csname R@simclr_sub_mixcluster5025_f0.1_e100:lp5_train:pm\endcsname{79.6\,$\pm$\,4.2}
\expandafter\def\csname R@simclr_sub_mixcluster5025_f0.1_e100:seen_cdnv\endcsname{2.17}
\expandafter\def\csname R@simclr_sub_mixcluster5025_f0.1_e100:seen_cdnv:n\endcsname{3}
\expandafter\def\csname R@simclr_sub_mixcluster5025_f0.1_e100:seen_cdnv:pm\endcsname{2.17\,$\pm$\,0.14}
\expandafter\def\csname R@simclr_sub_mixcluster5025_f0.1_e100:test_cdnv\endcsname{2.52}
\expandafter\def\csname R@simclr_sub_mixcluster5025_f0.1_e100:test_cdnv:n\endcsname{3}
\expandafter\def\csname R@simclr_sub_mixcluster5025_f0.1_e100:test_cdnv:pm\endcsname{2.52\,$\pm$\,0.09}
\expandafter\def\csname R@simclr_sub_mixcluster5025_f0.1_e100:time\endcsname{25}
\expandafter\def\csname R@simclr_sub_mixcluster5050_f0.1_e100:cdnv_lab\endcsname{2.74}
\expandafter\def\csname R@simclr_sub_mixcluster5050_f0.1_e100:cdnv_lab:n\endcsname{3}
\expandafter\def\csname R@simclr_sub_mixcluster5050_f0.1_e100:cdnv_lab:pm\endcsname{2.74\,$\pm$\,0.12}
\expandafter\def\csname R@simclr_sub_mixcluster5050_f0.1_e100:cdnv_rest\endcsname{2.72}
\expandafter\def\csname R@simclr_sub_mixcluster5050_f0.1_e100:cdnv_rest:n\endcsname{3}
\expandafter\def\csname R@simclr_sub_mixcluster5050_f0.1_e100:cdnv_rest:pm\endcsname{2.72\,$\pm$\,0.14}
\expandafter\def\csname R@simclr_sub_mixcluster5050_f0.1_e100:cdnv_test\endcsname{2.62}
\expandafter\def\csname R@simclr_sub_mixcluster5050_f0.1_e100:cdnv_test:n\endcsname{3}
\expandafter\def\csname R@simclr_sub_mixcluster5050_f0.1_e100:cdnv_test:pm\endcsname{2.62\,$\pm$\,0.13}
\expandafter\def\csname R@simclr_sub_mixcluster5050_f0.1_e100:cka_hist\endcsname{0.13}
\expandafter\def\csname R@simclr_sub_mixcluster5050_f0.1_e100:cka_hist:n\endcsname{3}
\expandafter\def\csname R@simclr_sub_mixcluster5050_f0.1_e100:cka_hist:pm\endcsname{0.13\,$\pm$\,0.00}
\expandafter\def\csname R@simclr_sub_mixcluster5050_f0.1_e100:cka_label\endcsname{0.33}
\expandafter\def\csname R@simclr_sub_mixcluster5050_f0.1_e100:cka_label:n\endcsname{3}
\expandafter\def\csname R@simclr_sub_mixcluster5050_f0.1_e100:cka_label:pm\endcsname{0.33\,$\pm$\,0.01}
\expandafter\def\csname R@simclr_sub_mixcluster5050_f0.1_e100:heldout_cdnv\endcsname{2.66}
\expandafter\def\csname R@simclr_sub_mixcluster5050_f0.1_e100:heldout_cdnv:n\endcsname{3}
\expandafter\def\csname R@simclr_sub_mixcluster5050_f0.1_e100:heldout_cdnv:pm\endcsname{2.66\,$\pm$\,0.11}
\expandafter\def\csname R@simclr_sub_mixcluster5050_f0.1_e100:knn\endcsname{73.7}
\expandafter\def\csname R@simclr_sub_mixcluster5050_f0.1_e100:knn:n\endcsname{3}
\expandafter\def\csname R@simclr_sub_mixcluster5050_f0.1_e100:knn:pm\endcsname{73.7\,$\pm$\,0.6}
\expandafter\def\csname R@simclr_sub_mixcluster5050_f0.1_e100:linear_acc_gray\endcsname{75.7}
\expandafter\def\csname R@simclr_sub_mixcluster5050_f0.1_e100:linear_acc_gray:n\endcsname{3}
\expandafter\def\csname R@simclr_sub_mixcluster5050_f0.1_e100:linear_acc_gray:pm\endcsname{75.7\,$\pm$\,0.5}
\expandafter\def\csname R@simclr_sub_mixcluster5050_f0.1_e100:lp5\endcsname{71.0}
\expandafter\def\csname R@simclr_sub_mixcluster5050_f0.1_e100:lp50\endcsname{77.0}
\expandafter\def\csname R@simclr_sub_mixcluster5050_f0.1_e100:lp50:n\endcsname{3}
\expandafter\def\csname R@simclr_sub_mixcluster5050_f0.1_e100:lp50:pm\endcsname{77.0\,$\pm$\,0.5}
\expandafter\def\csname R@simclr_sub_mixcluster5050_f0.1_e100:lp5:n\endcsname{3}
\expandafter\def\csname R@simclr_sub_mixcluster5050_f0.1_e100:lp5:pm\endcsname{71.0\,$\pm$\,0.4}
\expandafter\def\csname R@simclr_sub_mixcluster5050_f0.1_e100:lp5_train\endcsname{81.8}
\expandafter\def\csname R@simclr_sub_mixcluster5050_f0.1_e100:lp5_train:n\endcsname{3}
\expandafter\def\csname R@simclr_sub_mixcluster5050_f0.1_e100:lp5_train:pm\endcsname{81.8\,$\pm$\,4.2}
\expandafter\def\csname R@simclr_sub_mixcluster5050_f0.1_e100:seen_cdnv\endcsname{2.03}
\expandafter\def\csname R@simclr_sub_mixcluster5050_f0.1_e100:seen_cdnv:n\endcsname{3}
\expandafter\def\csname R@simclr_sub_mixcluster5050_f0.1_e100:seen_cdnv:pm\endcsname{2.03\,$\pm$\,0.12}
\expandafter\def\csname R@simclr_sub_mixcluster5050_f0.1_e100:test_cdnv\endcsname{2.62}
\expandafter\def\csname R@simclr_sub_mixcluster5050_f0.1_e100:test_cdnv:n\endcsname{3}
\expandafter\def\csname R@simclr_sub_mixcluster5050_f0.1_e100:test_cdnv:pm\endcsname{2.62\,$\pm$\,0.13}
\expandafter\def\csname R@simclr_sub_mixcluster5050_f0.1_e100:time\endcsname{25}
\expandafter\def\csname R@simclr_sub_mixcluster5075_f0.1_e100:cdnv_lab\endcsname{2.87}
\expandafter\def\csname R@simclr_sub_mixcluster5075_f0.1_e100:cdnv_lab:n\endcsname{3}
\expandafter\def\csname R@simclr_sub_mixcluster5075_f0.1_e100:cdnv_lab:pm\endcsname{2.87\,$\pm$\,0.19}
\expandafter\def\csname R@simclr_sub_mixcluster5075_f0.1_e100:cdnv_rest\endcsname{2.82}
\expandafter\def\csname R@simclr_sub_mixcluster5075_f0.1_e100:cdnv_rest:n\endcsname{3}
\expandafter\def\csname R@simclr_sub_mixcluster5075_f0.1_e100:cdnv_rest:pm\endcsname{2.82\,$\pm$\,0.18}
\expandafter\def\csname R@simclr_sub_mixcluster5075_f0.1_e100:cdnv_test\endcsname{2.71}
\expandafter\def\csname R@simclr_sub_mixcluster5075_f0.1_e100:cdnv_test:n\endcsname{3}
\expandafter\def\csname R@simclr_sub_mixcluster5075_f0.1_e100:cdnv_test:pm\endcsname{2.71\,$\pm$\,0.18}
\expandafter\def\csname R@simclr_sub_mixcluster5075_f0.1_e100:cka_hist\endcsname{0.12}
\expandafter\def\csname R@simclr_sub_mixcluster5075_f0.1_e100:cka_hist:n\endcsname{3}
\expandafter\def\csname R@simclr_sub_mixcluster5075_f0.1_e100:cka_hist:pm\endcsname{0.12\,$\pm$\,0.01}
\expandafter\def\csname R@simclr_sub_mixcluster5075_f0.1_e100:cka_label\endcsname{0.33}
\expandafter\def\csname R@simclr_sub_mixcluster5075_f0.1_e100:cka_label:n\endcsname{3}
\expandafter\def\csname R@simclr_sub_mixcluster5075_f0.1_e100:cka_label:pm\endcsname{0.33\,$\pm$\,0.01}
\expandafter\def\csname R@simclr_sub_mixcluster5075_f0.1_e100:heldout_cdnv\endcsname{2.76}
\expandafter\def\csname R@simclr_sub_mixcluster5075_f0.1_e100:heldout_cdnv:n\endcsname{3}
\expandafter\def\csname R@simclr_sub_mixcluster5075_f0.1_e100:heldout_cdnv:pm\endcsname{2.76\,$\pm$\,0.16}
\expandafter\def\csname R@simclr_sub_mixcluster5075_f0.1_e100:knn\endcsname{73.1}
\expandafter\def\csname R@simclr_sub_mixcluster5075_f0.1_e100:knn:n\endcsname{3}
\expandafter\def\csname R@simclr_sub_mixcluster5075_f0.1_e100:knn:pm\endcsname{73.1\,$\pm$\,0.5}
\expandafter\def\csname R@simclr_sub_mixcluster5075_f0.1_e100:linear_acc_gray\endcsname{75.7}
\expandafter\def\csname R@simclr_sub_mixcluster5075_f0.1_e100:linear_acc_gray:n\endcsname{3}
\expandafter\def\csname R@simclr_sub_mixcluster5075_f0.1_e100:linear_acc_gray:pm\endcsname{75.7\,$\pm$\,0.2}
\expandafter\def\csname R@simclr_sub_mixcluster5075_f0.1_e100:lp5\endcsname{69.3}
\expandafter\def\csname R@simclr_sub_mixcluster5075_f0.1_e100:lp50\endcsname{77.0}
\expandafter\def\csname R@simclr_sub_mixcluster5075_f0.1_e100:lp50:n\endcsname{3}
\expandafter\def\csname R@simclr_sub_mixcluster5075_f0.1_e100:lp50:pm\endcsname{77.0\,$\pm$\,0.4}
\expandafter\def\csname R@simclr_sub_mixcluster5075_f0.1_e100:lp5:n\endcsname{3}
\expandafter\def\csname R@simclr_sub_mixcluster5075_f0.1_e100:lp5:pm\endcsname{69.3\,$\pm$\,0.7}
\expandafter\def\csname R@simclr_sub_mixcluster5075_f0.1_e100:lp5_train\endcsname{81.3}
\expandafter\def\csname R@simclr_sub_mixcluster5075_f0.1_e100:lp5_train:n\endcsname{3}
\expandafter\def\csname R@simclr_sub_mixcluster5075_f0.1_e100:lp5_train:pm\endcsname{81.3\,$\pm$\,3.7}
\expandafter\def\csname R@simclr_sub_mixcluster5075_f0.1_e100:seen_cdnv\endcsname{1.90}
\expandafter\def\csname R@simclr_sub_mixcluster5075_f0.1_e100:seen_cdnv:n\endcsname{3}
\expandafter\def\csname R@simclr_sub_mixcluster5075_f0.1_e100:seen_cdnv:pm\endcsname{1.90\,$\pm$\,0.13}
\expandafter\def\csname R@simclr_sub_mixcluster5075_f0.1_e100:test_cdnv\endcsname{2.71}
\expandafter\def\csname R@simclr_sub_mixcluster5075_f0.1_e100:test_cdnv:n\endcsname{3}
\expandafter\def\csname R@simclr_sub_mixcluster5075_f0.1_e100:test_cdnv:pm\endcsname{2.71\,$\pm$\,0.18}
\expandafter\def\csname R@simclr_sub_mixcluster5075_f0.1_e100:time\endcsname{25}
\expandafter\def\csname R@simclr_sub_mixkcenter25_f0.1_e100:cdnv_lab\endcsname{2.84}
\expandafter\def\csname R@simclr_sub_mixkcenter25_f0.1_e100:cdnv_lab:n\endcsname{3}
\expandafter\def\csname R@simclr_sub_mixkcenter25_f0.1_e100:cdnv_lab:pm\endcsname{2.84\,$\pm$\,0.07}
\expandafter\def\csname R@simclr_sub_mixkcenter25_f0.1_e100:cdnv_rest\endcsname{2.86}
\expandafter\def\csname R@simclr_sub_mixkcenter25_f0.1_e100:cdnv_rest:n\endcsname{3}
\expandafter\def\csname R@simclr_sub_mixkcenter25_f0.1_e100:cdnv_rest:pm\endcsname{2.86\,$\pm$\,0.08}
\expandafter\def\csname R@simclr_sub_mixkcenter25_f0.1_e100:cdnv_test\endcsname{2.76}
\expandafter\def\csname R@simclr_sub_mixkcenter25_f0.1_e100:cdnv_test:n\endcsname{3}
\expandafter\def\csname R@simclr_sub_mixkcenter25_f0.1_e100:cdnv_test:pm\endcsname{2.76\,$\pm$\,0.10}
\expandafter\def\csname R@simclr_sub_mixkcenter25_f0.1_e100:cka_hist\endcsname{0.13}
\expandafter\def\csname R@simclr_sub_mixkcenter25_f0.1_e100:cka_hist:n\endcsname{3}
\expandafter\def\csname R@simclr_sub_mixkcenter25_f0.1_e100:cka_hist:pm\endcsname{0.13\,$\pm$\,0.01}
\expandafter\def\csname R@simclr_sub_mixkcenter25_f0.1_e100:cka_label\endcsname{0.32}
\expandafter\def\csname R@simclr_sub_mixkcenter25_f0.1_e100:cka_label:n\endcsname{3}
\expandafter\def\csname R@simclr_sub_mixkcenter25_f0.1_e100:cka_label:pm\endcsname{0.32\,$\pm$\,0.02}
\expandafter\def\csname R@simclr_sub_mixkcenter25_f0.1_e100:heldout_cdnv\endcsname{2.66}
\expandafter\def\csname R@simclr_sub_mixkcenter25_f0.1_e100:heldout_cdnv:n\endcsname{3}
\expandafter\def\csname R@simclr_sub_mixkcenter25_f0.1_e100:heldout_cdnv:pm\endcsname{2.66\,$\pm$\,0.07}
\expandafter\def\csname R@simclr_sub_mixkcenter25_f0.1_e100:knn\endcsname{71.7}
\expandafter\def\csname R@simclr_sub_mixkcenter25_f0.1_e100:knn:n\endcsname{3}
\expandafter\def\csname R@simclr_sub_mixkcenter25_f0.1_e100:knn:pm\endcsname{71.7\,$\pm$\,0.5}
\expandafter\def\csname R@simclr_sub_mixkcenter25_f0.1_e100:linear_acc_gray\endcsname{73.8}
\expandafter\def\csname R@simclr_sub_mixkcenter25_f0.1_e100:linear_acc_gray:n\endcsname{3}
\expandafter\def\csname R@simclr_sub_mixkcenter25_f0.1_e100:linear_acc_gray:pm\endcsname{73.8\,$\pm$\,0.3}
\expandafter\def\csname R@simclr_sub_mixkcenter25_f0.1_e100:lp5\endcsname{70.6}
\expandafter\def\csname R@simclr_sub_mixkcenter25_f0.1_e100:lp50\endcsname{75.1}
\expandafter\def\csname R@simclr_sub_mixkcenter25_f0.1_e100:lp50:n\endcsname{3}
\expandafter\def\csname R@simclr_sub_mixkcenter25_f0.1_e100:lp50:pm\endcsname{75.1\,$\pm$\,0.5}
\expandafter\def\csname R@simclr_sub_mixkcenter25_f0.1_e100:lp5:n\endcsname{3}
\expandafter\def\csname R@simclr_sub_mixkcenter25_f0.1_e100:lp5:pm\endcsname{70.6\,$\pm$\,0.5}
\expandafter\def\csname R@simclr_sub_mixkcenter25_f0.1_e100:lp5_train\endcsname{83.8}
\expandafter\def\csname R@simclr_sub_mixkcenter25_f0.1_e100:lp5_train:n\endcsname{3}
\expandafter\def\csname R@simclr_sub_mixkcenter25_f0.1_e100:lp5_train:pm\endcsname{83.8\,$\pm$\,0.3}
\expandafter\def\csname R@simclr_sub_mixkcenter25_f0.1_e100:seen_cdnv\endcsname{3.80}
\expandafter\def\csname R@simclr_sub_mixkcenter25_f0.1_e100:seen_cdnv:n\endcsname{3}
\expandafter\def\csname R@simclr_sub_mixkcenter25_f0.1_e100:seen_cdnv:pm\endcsname{3.80\,$\pm$\,0.10}
\expandafter\def\csname R@simclr_sub_mixkcenter25_f0.1_e100:test_cdnv\endcsname{2.76}
\expandafter\def\csname R@simclr_sub_mixkcenter25_f0.1_e100:test_cdnv:n\endcsname{3}
\expandafter\def\csname R@simclr_sub_mixkcenter25_f0.1_e100:test_cdnv:pm\endcsname{2.76\,$\pm$\,0.10}
\expandafter\def\csname R@simclr_sub_mixkcenter25_f0.1_e100:time\endcsname{25}
\expandafter\def\csname R@simclr_sub_mixkcenter50_f0.1_e100:cdnv_lab\endcsname{3.59}
\expandafter\def\csname R@simclr_sub_mixkcenter50_f0.1_e100:cdnv_lab:n\endcsname{3}
\expandafter\def\csname R@simclr_sub_mixkcenter50_f0.1_e100:cdnv_lab:pm\endcsname{3.59\,$\pm$\,0.15}
\expandafter\def\csname R@simclr_sub_mixkcenter50_f0.1_e100:cdnv_rest\endcsname{3.61}
\expandafter\def\csname R@simclr_sub_mixkcenter50_f0.1_e100:cdnv_rest:n\endcsname{3}
\expandafter\def\csname R@simclr_sub_mixkcenter50_f0.1_e100:cdnv_rest:pm\endcsname{3.61\,$\pm$\,0.15}
\expandafter\def\csname R@simclr_sub_mixkcenter50_f0.1_e100:cdnv_test\endcsname{3.42}
\expandafter\def\csname R@simclr_sub_mixkcenter50_f0.1_e100:cdnv_test:n\endcsname{3}
\expandafter\def\csname R@simclr_sub_mixkcenter50_f0.1_e100:cdnv_test:pm\endcsname{3.42\,$\pm$\,0.11}
\expandafter\def\csname R@simclr_sub_mixkcenter50_f0.1_e100:cka_hist\endcsname{0.14}
\expandafter\def\csname R@simclr_sub_mixkcenter50_f0.1_e100:cka_hist:n\endcsname{3}
\expandafter\def\csname R@simclr_sub_mixkcenter50_f0.1_e100:cka_hist:pm\endcsname{0.14\,$\pm$\,0.01}
\expandafter\def\csname R@simclr_sub_mixkcenter50_f0.1_e100:cka_label\endcsname{0.28}
\expandafter\def\csname R@simclr_sub_mixkcenter50_f0.1_e100:cka_label:n\endcsname{3}
\expandafter\def\csname R@simclr_sub_mixkcenter50_f0.1_e100:cka_label:pm\endcsname{0.28\,$\pm$\,0.00}
\expandafter\def\csname R@simclr_sub_mixkcenter50_f0.1_e100:heldout_cdnv\endcsname{3.18}
\expandafter\def\csname R@simclr_sub_mixkcenter50_f0.1_e100:heldout_cdnv:n\endcsname{3}
\expandafter\def\csname R@simclr_sub_mixkcenter50_f0.1_e100:heldout_cdnv:pm\endcsname{3.18\,$\pm$\,0.13}
\expandafter\def\csname R@simclr_sub_mixkcenter50_f0.1_e100:knn\endcsname{68.4}
\expandafter\def\csname R@simclr_sub_mixkcenter50_f0.1_e100:knn:n\endcsname{3}
\expandafter\def\csname R@simclr_sub_mixkcenter50_f0.1_e100:knn:pm\endcsname{68.4\,$\pm$\,0.5}
\expandafter\def\csname R@simclr_sub_mixkcenter50_f0.1_e100:linear_acc_gray\endcsname{71.2}
\expandafter\def\csname R@simclr_sub_mixkcenter50_f0.1_e100:linear_acc_gray:n\endcsname{3}
\expandafter\def\csname R@simclr_sub_mixkcenter50_f0.1_e100:linear_acc_gray:pm\endcsname{71.2\,$\pm$\,0.4}
\expandafter\def\csname R@simclr_sub_mixkcenter50_f0.1_e100:lp5\endcsname{66.5}
\expandafter\def\csname R@simclr_sub_mixkcenter50_f0.1_e100:lp50\endcsname{72.2}
\expandafter\def\csname R@simclr_sub_mixkcenter50_f0.1_e100:lp50:n\endcsname{3}
\expandafter\def\csname R@simclr_sub_mixkcenter50_f0.1_e100:lp50:pm\endcsname{72.2\,$\pm$\,0.3}
\expandafter\def\csname R@simclr_sub_mixkcenter50_f0.1_e100:lp5:n\endcsname{3}
\expandafter\def\csname R@simclr_sub_mixkcenter50_f0.1_e100:lp5:pm\endcsname{66.5\,$\pm$\,1.5}
\expandafter\def\csname R@simclr_sub_mixkcenter50_f0.1_e100:lp5_train\endcsname{74.1}
\expandafter\def\csname R@simclr_sub_mixkcenter50_f0.1_e100:lp5_train:n\endcsname{3}
\expandafter\def\csname R@simclr_sub_mixkcenter50_f0.1_e100:lp5_train:pm\endcsname{74.1\,$\pm$\,0.5}
\expandafter\def\csname R@simclr_sub_mixkcenter50_f0.1_e100:seen_cdnv\endcsname{7.16}
\expandafter\def\csname R@simclr_sub_mixkcenter50_f0.1_e100:seen_cdnv:n\endcsname{3}
\expandafter\def\csname R@simclr_sub_mixkcenter50_f0.1_e100:seen_cdnv:pm\endcsname{7.16\,$\pm$\,0.25}
\expandafter\def\csname R@simclr_sub_mixkcenter50_f0.1_e100:test_cdnv\endcsname{3.42}
\expandafter\def\csname R@simclr_sub_mixkcenter50_f0.1_e100:test_cdnv:n\endcsname{3}
\expandafter\def\csname R@simclr_sub_mixkcenter50_f0.1_e100:test_cdnv:pm\endcsname{3.42\,$\pm$\,0.11}
\expandafter\def\csname R@simclr_sub_mixkcenter50_f0.1_e100:time\endcsname{25}
\expandafter\def\csname R@simclr_sub_mixkcenter75_f0.1_e100:cdnv_lab\endcsname{4.52}
\expandafter\def\csname R@simclr_sub_mixkcenter75_f0.1_e100:cdnv_lab:n\endcsname{3}
\expandafter\def\csname R@simclr_sub_mixkcenter75_f0.1_e100:cdnv_lab:pm\endcsname{4.52\,$\pm$\,0.13}
\expandafter\def\csname R@simclr_sub_mixkcenter75_f0.1_e100:cdnv_rest\endcsname{4.59}
\expandafter\def\csname R@simclr_sub_mixkcenter75_f0.1_e100:cdnv_rest:n\endcsname{3}
\expandafter\def\csname R@simclr_sub_mixkcenter75_f0.1_e100:cdnv_rest:pm\endcsname{4.59\,$\pm$\,0.14}
\expandafter\def\csname R@simclr_sub_mixkcenter75_f0.1_e100:cdnv_test\endcsname{4.20}
\expandafter\def\csname R@simclr_sub_mixkcenter75_f0.1_e100:cdnv_test:n\endcsname{3}
\expandafter\def\csname R@simclr_sub_mixkcenter75_f0.1_e100:cdnv_test:pm\endcsname{4.20\,$\pm$\,0.16}
\expandafter\def\csname R@simclr_sub_mixkcenter75_f0.1_e100:cka_hist\endcsname{0.16}
\expandafter\def\csname R@simclr_sub_mixkcenter75_f0.1_e100:cka_hist:n\endcsname{3}
\expandafter\def\csname R@simclr_sub_mixkcenter75_f0.1_e100:cka_hist:pm\endcsname{0.16\,$\pm$\,0.01}
\expandafter\def\csname R@simclr_sub_mixkcenter75_f0.1_e100:cka_label\endcsname{0.27}
\expandafter\def\csname R@simclr_sub_mixkcenter75_f0.1_e100:cka_label:n\endcsname{3}
\expandafter\def\csname R@simclr_sub_mixkcenter75_f0.1_e100:cka_label:pm\endcsname{0.27\,$\pm$\,0.01}
\expandafter\def\csname R@simclr_sub_mixkcenter75_f0.1_e100:heldout_cdnv\endcsname{3.82}
\expandafter\def\csname R@simclr_sub_mixkcenter75_f0.1_e100:heldout_cdnv:n\endcsname{3}
\expandafter\def\csname R@simclr_sub_mixkcenter75_f0.1_e100:heldout_cdnv:pm\endcsname{3.82\,$\pm$\,0.11}
\expandafter\def\csname R@simclr_sub_mixkcenter75_f0.1_e100:knn\endcsname{65.7}
\expandafter\def\csname R@simclr_sub_mixkcenter75_f0.1_e100:knn:n\endcsname{3}
\expandafter\def\csname R@simclr_sub_mixkcenter75_f0.1_e100:knn:pm\endcsname{65.7\,$\pm$\,0.1}
\expandafter\def\csname R@simclr_sub_mixkcenter75_f0.1_e100:linear_acc_gray\endcsname{68.8}
\expandafter\def\csname R@simclr_sub_mixkcenter75_f0.1_e100:linear_acc_gray:n\endcsname{3}
\expandafter\def\csname R@simclr_sub_mixkcenter75_f0.1_e100:linear_acc_gray:pm\endcsname{68.8\,$\pm$\,0.5}
\expandafter\def\csname R@simclr_sub_mixkcenter75_f0.1_e100:lp5\endcsname{63.0}
\expandafter\def\csname R@simclr_sub_mixkcenter75_f0.1_e100:lp50\endcsname{70.0}
\expandafter\def\csname R@simclr_sub_mixkcenter75_f0.1_e100:lp50:n\endcsname{3}
\expandafter\def\csname R@simclr_sub_mixkcenter75_f0.1_e100:lp50:pm\endcsname{70.0\,$\pm$\,0.5}
\expandafter\def\csname R@simclr_sub_mixkcenter75_f0.1_e100:lp5:n\endcsname{3}
\expandafter\def\csname R@simclr_sub_mixkcenter75_f0.1_e100:lp5:pm\endcsname{63.0\,$\pm$\,0.9}
\expandafter\def\csname R@simclr_sub_mixkcenter75_f0.1_e100:lp5_train\endcsname{72.3}
\expandafter\def\csname R@simclr_sub_mixkcenter75_f0.1_e100:lp5_train:n\endcsname{3}
\expandafter\def\csname R@simclr_sub_mixkcenter75_f0.1_e100:lp5_train:pm\endcsname{72.3\,$\pm$\,0.6}
\expandafter\def\csname R@simclr_sub_mixkcenter75_f0.1_e100:seen_cdnv\endcsname{14.02}
\expandafter\def\csname R@simclr_sub_mixkcenter75_f0.1_e100:seen_cdnv:n\endcsname{3}
\expandafter\def\csname R@simclr_sub_mixkcenter75_f0.1_e100:seen_cdnv:pm\endcsname{14.02\,$\pm$\,0.68}
\expandafter\def\csname R@simclr_sub_mixkcenter75_f0.1_e100:test_cdnv\endcsname{4.20}
\expandafter\def\csname R@simclr_sub_mixkcenter75_f0.1_e100:test_cdnv:n\endcsname{3}
\expandafter\def\csname R@simclr_sub_mixkcenter75_f0.1_e100:test_cdnv:pm\endcsname{4.20\,$\pm$\,0.16}
\expandafter\def\csname R@simclr_sub_mixkcenter75_f0.1_e100:time\endcsname{25}
\expandafter\def\csname R@simsiam_all_e100:cdnv_lab\endcsname{1.94}
\expandafter\def\csname R@simsiam_all_e100:cdnv_lab:n\endcsname{1}
\expandafter\def\csname R@simsiam_all_e100:cdnv_lab:pm\endcsname{1.94}
\expandafter\def\csname R@simsiam_all_e100:cdnv_rest\endcsname{1.96}
\expandafter\def\csname R@simsiam_all_e100:cdnv_rest:n\endcsname{1}
\expandafter\def\csname R@simsiam_all_e100:cdnv_rest:pm\endcsname{1.96}
\expandafter\def\csname R@simsiam_all_e100:cdnv_test\endcsname{1.98}
\expandafter\def\csname R@simsiam_all_e100:cdnv_test:n\endcsname{1}
\expandafter\def\csname R@simsiam_all_e100:cdnv_test:pm\endcsname{1.98}
\expandafter\def\csname R@simsiam_all_e100:cka_hist\endcsname{0.17}
\expandafter\def\csname R@simsiam_all_e100:cka_hist:n\endcsname{1}
\expandafter\def\csname R@simsiam_all_e100:cka_hist:pm\endcsname{0.17}
\expandafter\def\csname R@simsiam_all_e100:cka_label\endcsname{0.24}
\expandafter\def\csname R@simsiam_all_e100:cka_label:n\endcsname{1}
\expandafter\def\csname R@simsiam_all_e100:cka_label:pm\endcsname{0.24}
\expandafter\def\csname R@simsiam_all_e100:ft\endcsname{82.5}
\expandafter\def\csname R@simsiam_all_e100:ft:n\endcsname{1}
\expandafter\def\csname R@simsiam_all_e100:ft:pm\endcsname{82.5}
\expandafter\def\csname R@simsiam_all_e100:knn\endcsname{71.1}
\expandafter\def\csname R@simsiam_all_e100:knn:n\endcsname{1}
\expandafter\def\csname R@simsiam_all_e100:knn:pm\endcsname{71.1}
\expandafter\def\csname R@simsiam_all_e100:linear_acc_gray\endcsname{75.5}
\expandafter\def\csname R@simsiam_all_e100:linear_acc_gray:n\endcsname{1}
\expandafter\def\csname R@simsiam_all_e100:linear_acc_gray:pm\endcsname{75.5}
\expandafter\def\csname R@simsiam_all_e100:lp5\endcsname{73.2}
\expandafter\def\csname R@simsiam_all_e100:lp50\endcsname{76.9}
\expandafter\def\csname R@simsiam_all_e100:lp50:n\endcsname{1}
\expandafter\def\csname R@simsiam_all_e100:lp50:pm\endcsname{76.9}
\expandafter\def\csname R@simsiam_all_e100:lp5:n\endcsname{1}
\expandafter\def\csname R@simsiam_all_e100:lp5:pm\endcsname{73.2}
\expandafter\def\csname R@simsiam_all_e100:lp5_train\endcsname{79.8}
\expandafter\def\csname R@simsiam_all_e100:lp5_train:n\endcsname{1}
\expandafter\def\csname R@simsiam_all_e100:lp5_train:pm\endcsname{79.8}
\expandafter\def\csname R@simsiam_all_e100:seen_cdnv\endcsname{1.96}
\expandafter\def\csname R@simsiam_all_e100:seen_cdnv:n\endcsname{1}
\expandafter\def\csname R@simsiam_all_e100:seen_cdnv:pm\endcsname{1.96}
\expandafter\def\csname R@simsiam_all_e100:test_cdnv\endcsname{1.98}
\expandafter\def\csname R@simsiam_all_e100:test_cdnv:n\endcsname{1}
\expandafter\def\csname R@simsiam_all_e100:test_cdnv:pm\endcsname{1.98}
\expandafter\def\csname R@simsiam_all_e100:time\endcsname{15}
\expandafter\def\csname R@stats:ntests\endcsname{85}
\expandafter\def\csname R@stl_ce_e100:cdnv_lab\endcsname{0.011}
\expandafter\def\csname R@stl_ce_e100:cdnv_lab:n\endcsname{3}
\expandafter\def\csname R@stl_ce_e100:cdnv_lab:pm\endcsname{0.011\,$\pm$\,0.009}
\expandafter\def\csname R@stl_ce_e100:cdnv_test\endcsname{0.28}
\expandafter\def\csname R@stl_ce_e100:cdnv_test:n\endcsname{3}
\expandafter\def\csname R@stl_ce_e100:cdnv_test:pm\endcsname{0.28\,$\pm$\,0.03}
\expandafter\def\csname R@stl_ce_e100:cka_hist\endcsname{0.21}
\expandafter\def\csname R@stl_ce_e100:cka_hist:n\endcsname{3}
\expandafter\def\csname R@stl_ce_e100:cka_hist:pm\endcsname{0.21\,$\pm$\,0.00}
\expandafter\def\csname R@stl_ce_e100:cka_label\endcsname{0.63}
\expandafter\def\csname R@stl_ce_e100:cka_label:n\endcsname{3}
\expandafter\def\csname R@stl_ce_e100:cka_label:pm\endcsname{0.63\,$\pm$\,0.02}
\expandafter\def\csname R@stl_ce_e100:clf\endcsname{75.9}
\expandafter\def\csname R@stl_ce_e100:clf:n\endcsname{3}
\expandafter\def\csname R@stl_ce_e100:clf:pm\endcsname{75.9\,$\pm$\,1.2}
\expandafter\def\csname R@stl_ce_e100:knn\endcsname{76.0}
\expandafter\def\csname R@stl_ce_e100:knn:n\endcsname{3}
\expandafter\def\csname R@stl_ce_e100:knn:pm\endcsname{76.0\,$\pm$\,1.2}
\expandafter\def\csname R@stl_ce_e100:linear_acc_gray\endcsname{69.4}
\expandafter\def\csname R@stl_ce_e100:linear_acc_gray:n\endcsname{3}
\expandafter\def\csname R@stl_ce_e100:linear_acc_gray:pm\endcsname{69.4\,$\pm$\,0.7}
\expandafter\def\csname R@stl_ce_e100:lp5\endcsname{76.0}
\expandafter\def\csname R@stl_ce_e100:lp5:n\endcsname{3}
\expandafter\def\csname R@stl_ce_e100:lp5:pm\endcsname{76.0\,$\pm$\,1.1}
\expandafter\def\csname R@stl_ce_e100:seen_cdnv\endcsname{0.011}
\expandafter\def\csname R@stl_ce_e100:seen_cdnv:n\endcsname{3}
\expandafter\def\csname R@stl_ce_e100:seen_cdnv:pm\endcsname{0.011\,$\pm$\,0.009}
\expandafter\def\csname R@stl_ce_e100:test_cdnv\endcsname{0.28}
\expandafter\def\csname R@stl_ce_e100:test_cdnv:n\endcsname{3}
\expandafter\def\csname R@stl_ce_e100:test_cdnv:pm\endcsname{0.28\,$\pm$\,0.03}
\expandafter\def\csname R@stl_ce_e100:time\endcsname{51}
\expandafter\def\csname R@stl_fixmatch:cdnv_lab\endcsname{0.040}
\expandafter\def\csname R@stl_fixmatch:cdnv_lab:n\endcsname{3}
\expandafter\def\csname R@stl_fixmatch:cdnv_lab:pm\endcsname{0.040\,$\pm$\,0.000}
\expandafter\def\csname R@stl_fixmatch:cdnv_test\endcsname{0.12}
\expandafter\def\csname R@stl_fixmatch:cdnv_test:n\endcsname{3}
\expandafter\def\csname R@stl_fixmatch:cdnv_test:pm\endcsname{0.12\,$\pm$\,0.00}
\expandafter\def\csname R@stl_fixmatch:cka_hist\endcsname{0.20}
\expandafter\def\csname R@stl_fixmatch:cka_hist:n\endcsname{3}
\expandafter\def\csname R@stl_fixmatch:cka_hist:pm\endcsname{0.20\,$\pm$\,0.00}
\expandafter\def\csname R@stl_fixmatch:cka_label\endcsname{0.79}
\expandafter\def\csname R@stl_fixmatch:cka_label:n\endcsname{3}
\expandafter\def\csname R@stl_fixmatch:cka_label:pm\endcsname{0.79\,$\pm$\,0.00}
\expandafter\def\csname R@stl_fixmatch:clf\endcsname{91.9}
\expandafter\def\csname R@stl_fixmatch:clf:n\endcsname{3}
\expandafter\def\csname R@stl_fixmatch:clf:pm\endcsname{91.9\,$\pm$\,0.1}
\expandafter\def\csname R@stl_fixmatch:knn\endcsname{91.9}
\expandafter\def\csname R@stl_fixmatch:knn:n\endcsname{3}
\expandafter\def\csname R@stl_fixmatch:knn:pm\endcsname{91.9\,$\pm$\,0.1}
\expandafter\def\csname R@stl_fixmatch:linear_acc_gray\endcsname{90.0}
\expandafter\def\csname R@stl_fixmatch:linear_acc_gray:n\endcsname{3}
\expandafter\def\csname R@stl_fixmatch:linear_acc_gray:pm\endcsname{90.0\,$\pm$\,0.2}
\expandafter\def\csname R@stl_fixmatch:lp5\endcsname{91.8}
\expandafter\def\csname R@stl_fixmatch:lp5:n\endcsname{3}
\expandafter\def\csname R@stl_fixmatch:lp5:pm\endcsname{91.8\,$\pm$\,0.1}
\expandafter\def\csname R@stl_fixmatch:seen_cdnv\endcsname{0.040}
\expandafter\def\csname R@stl_fixmatch:seen_cdnv:n\endcsname{3}
\expandafter\def\csname R@stl_fixmatch:seen_cdnv:pm\endcsname{0.040\,$\pm$\,0.000}
\expandafter\def\csname R@stl_fixmatch:test_cdnv\endcsname{0.12}
\expandafter\def\csname R@stl_fixmatch:test_cdnv:n\endcsname{3}
\expandafter\def\csname R@stl_fixmatch:test_cdnv:pm\endcsname{0.12\,$\pm$\,0.00}
\expandafter\def\csname R@stl_fixmatch:time\endcsname{77}
\expandafter\def\csname R@stl_fixmatch_from_simclr_all_e200:cdnv_lab\endcsname{0.024}
\expandafter\def\csname R@stl_fixmatch_from_simclr_all_e200:cdnv_lab:n\endcsname{3}
\expandafter\def\csname R@stl_fixmatch_from_simclr_all_e200:cdnv_lab:pm\endcsname{0.024\,$\pm$\,0.000}
\expandafter\def\csname R@stl_fixmatch_from_simclr_all_e200:cdnv_test\endcsname{0.08}
\expandafter\def\csname R@stl_fixmatch_from_simclr_all_e200:cdnv_test:n\endcsname{3}
\expandafter\def\csname R@stl_fixmatch_from_simclr_all_e200:cdnv_test:pm\endcsname{0.08\,$\pm$\,0.00}
\expandafter\def\csname R@stl_fixmatch_from_simclr_all_e200:cka_hist\endcsname{0.18}
\expandafter\def\csname R@stl_fixmatch_from_simclr_all_e200:cka_hist:n\endcsname{3}
\expandafter\def\csname R@stl_fixmatch_from_simclr_all_e200:cka_hist:pm\endcsname{0.18\,$\pm$\,0.00}
\expandafter\def\csname R@stl_fixmatch_from_simclr_all_e200:cka_label\endcsname{0.85}
\expandafter\def\csname R@stl_fixmatch_from_simclr_all_e200:cka_label:n\endcsname{3}
\expandafter\def\csname R@stl_fixmatch_from_simclr_all_e200:cka_label:pm\endcsname{0.85\,$\pm$\,0.00}
\expandafter\def\csname R@stl_fixmatch_from_simclr_all_e200:clf\endcsname{94.4}
\expandafter\def\csname R@stl_fixmatch_from_simclr_all_e200:clf:n\endcsname{3}
\expandafter\def\csname R@stl_fixmatch_from_simclr_all_e200:clf:pm\endcsname{94.4\,$\pm$\,0.1}
\expandafter\def\csname R@stl_fixmatch_from_simclr_all_e200:knn\endcsname{94.5}
\expandafter\def\csname R@stl_fixmatch_from_simclr_all_e200:knn:n\endcsname{3}
\expandafter\def\csname R@stl_fixmatch_from_simclr_all_e200:knn:pm\endcsname{94.5\,$\pm$\,0.2}
\expandafter\def\csname R@stl_fixmatch_from_simclr_all_e200:linear_acc_gray\endcsname{93.4}
\expandafter\def\csname R@stl_fixmatch_from_simclr_all_e200:linear_acc_gray:n\endcsname{3}
\expandafter\def\csname R@stl_fixmatch_from_simclr_all_e200:linear_acc_gray:pm\endcsname{93.4\,$\pm$\,0.1}
\expandafter\def\csname R@stl_fixmatch_from_simclr_all_e200:lp5\endcsname{94.4}
\expandafter\def\csname R@stl_fixmatch_from_simclr_all_e200:lp5:n\endcsname{3}
\expandafter\def\csname R@stl_fixmatch_from_simclr_all_e200:lp5:pm\endcsname{94.4\,$\pm$\,0.1}
\expandafter\def\csname R@stl_fixmatch_from_simclr_all_e200:seen_cdnv\endcsname{0.024}
\expandafter\def\csname R@stl_fixmatch_from_simclr_all_e200:seen_cdnv:n\endcsname{3}
\expandafter\def\csname R@stl_fixmatch_from_simclr_all_e200:seen_cdnv:pm\endcsname{0.024\,$\pm$\,0.000}
\expandafter\def\csname R@stl_fixmatch_from_simclr_all_e200:test_cdnv\endcsname{0.08}
\expandafter\def\csname R@stl_fixmatch_from_simclr_all_e200:test_cdnv:n\endcsname{3}
\expandafter\def\csname R@stl_fixmatch_from_simclr_all_e200:test_cdnv:pm\endcsname{0.08\,$\pm$\,0.00}
\expandafter\def\csname R@stl_fixmatch_from_simclr_all_e200:time\endcsname{77}
\expandafter\def\csname R@stl_fixmatch_from_supcon_lab_e200:cdnv_lab\endcsname{0.028}
\expandafter\def\csname R@stl_fixmatch_from_supcon_lab_e200:cdnv_lab:n\endcsname{3}
\expandafter\def\csname R@stl_fixmatch_from_supcon_lab_e200:cdnv_lab:pm\endcsname{0.028\,$\pm$\,0.000}
\expandafter\def\csname R@stl_fixmatch_from_supcon_lab_e200:cdnv_test\endcsname{0.09}
\expandafter\def\csname R@stl_fixmatch_from_supcon_lab_e200:cdnv_test:n\endcsname{3}
\expandafter\def\csname R@stl_fixmatch_from_supcon_lab_e200:cdnv_test:pm\endcsname{0.09\,$\pm$\,0.00}
\expandafter\def\csname R@stl_fixmatch_from_supcon_lab_e200:cka_hist\endcsname{0.18}
\expandafter\def\csname R@stl_fixmatch_from_supcon_lab_e200:cka_hist:n\endcsname{3}
\expandafter\def\csname R@stl_fixmatch_from_supcon_lab_e200:cka_hist:pm\endcsname{0.18\,$\pm$\,0.00}
\expandafter\def\csname R@stl_fixmatch_from_supcon_lab_e200:cka_label\endcsname{0.83}
\expandafter\def\csname R@stl_fixmatch_from_supcon_lab_e200:cka_label:n\endcsname{3}
\expandafter\def\csname R@stl_fixmatch_from_supcon_lab_e200:cka_label:pm\endcsname{0.83\,$\pm$\,0.00}
\expandafter\def\csname R@stl_fixmatch_from_supcon_lab_e200:clf\endcsname{93.9}
\expandafter\def\csname R@stl_fixmatch_from_supcon_lab_e200:clf:n\endcsname{3}
\expandafter\def\csname R@stl_fixmatch_from_supcon_lab_e200:clf:pm\endcsname{93.9\,$\pm$\,0.1}
\expandafter\def\csname R@stl_fixmatch_from_supcon_lab_e200:knn\endcsname{93.9}
\expandafter\def\csname R@stl_fixmatch_from_supcon_lab_e200:knn:n\endcsname{3}
\expandafter\def\csname R@stl_fixmatch_from_supcon_lab_e200:knn:pm\endcsname{93.9\,$\pm$\,0.1}
\expandafter\def\csname R@stl_fixmatch_from_supcon_lab_e200:linear_acc_gray\endcsname{92.9}
\expandafter\def\csname R@stl_fixmatch_from_supcon_lab_e200:linear_acc_gray:n\endcsname{3}
\expandafter\def\csname R@stl_fixmatch_from_supcon_lab_e200:linear_acc_gray:pm\endcsname{92.9\,$\pm$\,0.1}
\expandafter\def\csname R@stl_fixmatch_from_supcon_lab_e200:lp5\endcsname{93.8}
\expandafter\def\csname R@stl_fixmatch_from_supcon_lab_e200:lp5:n\endcsname{3}
\expandafter\def\csname R@stl_fixmatch_from_supcon_lab_e200:lp5:pm\endcsname{93.8\,$\pm$\,0.1}
\expandafter\def\csname R@stl_fixmatch_from_supcon_lab_e200:seen_cdnv\endcsname{0.028}
\expandafter\def\csname R@stl_fixmatch_from_supcon_lab_e200:seen_cdnv:n\endcsname{3}
\expandafter\def\csname R@stl_fixmatch_from_supcon_lab_e200:seen_cdnv:pm\endcsname{0.028\,$\pm$\,0.000}
\expandafter\def\csname R@stl_fixmatch_from_supcon_lab_e200:test_cdnv\endcsname{0.09}
\expandafter\def\csname R@stl_fixmatch_from_supcon_lab_e200:test_cdnv:n\endcsname{3}
\expandafter\def\csname R@stl_fixmatch_from_supcon_lab_e200:test_cdnv:pm\endcsname{0.09\,$\pm$\,0.00}
\expandafter\def\csname R@stl_fixmatch_from_supcon_lab_e200:time\endcsname{77}
\expandafter\def\csname R@stl_fixmatch_from_union_e200:cdnv_lab\endcsname{0.028}
\expandafter\def\csname R@stl_fixmatch_from_union_e200:cdnv_lab:n\endcsname{3}
\expandafter\def\csname R@stl_fixmatch_from_union_e200:cdnv_lab:pm\endcsname{0.028\,$\pm$\,0.000}
\expandafter\def\csname R@stl_fixmatch_from_union_e200:cdnv_test\endcsname{0.09}
\expandafter\def\csname R@stl_fixmatch_from_union_e200:cdnv_test:n\endcsname{3}
\expandafter\def\csname R@stl_fixmatch_from_union_e200:cdnv_test:pm\endcsname{0.09\,$\pm$\,0.00}
\expandafter\def\csname R@stl_fixmatch_from_union_e200:cka_hist\endcsname{0.18}
\expandafter\def\csname R@stl_fixmatch_from_union_e200:cka_hist:n\endcsname{3}
\expandafter\def\csname R@stl_fixmatch_from_union_e200:cka_hist:pm\endcsname{0.18\,$\pm$\,0.00}
\expandafter\def\csname R@stl_fixmatch_from_union_e200:cka_label\endcsname{0.83}
\expandafter\def\csname R@stl_fixmatch_from_union_e200:cka_label:n\endcsname{3}
\expandafter\def\csname R@stl_fixmatch_from_union_e200:cka_label:pm\endcsname{0.83\,$\pm$\,0.00}
\expandafter\def\csname R@stl_fixmatch_from_union_e200:clf\endcsname{93.7}
\expandafter\def\csname R@stl_fixmatch_from_union_e200:clf:n\endcsname{3}
\expandafter\def\csname R@stl_fixmatch_from_union_e200:clf:pm\endcsname{93.7\,$\pm$\,0.2}
\expandafter\def\csname R@stl_fixmatch_from_union_e200:knn\endcsname{93.7}
\expandafter\def\csname R@stl_fixmatch_from_union_e200:knn:n\endcsname{3}
\expandafter\def\csname R@stl_fixmatch_from_union_e200:knn:pm\endcsname{93.7\,$\pm$\,0.2}
\expandafter\def\csname R@stl_fixmatch_from_union_e200:linear_acc_gray\endcsname{93.1}
\expandafter\def\csname R@stl_fixmatch_from_union_e200:linear_acc_gray:n\endcsname{3}
\expandafter\def\csname R@stl_fixmatch_from_union_e200:linear_acc_gray:pm\endcsname{93.1\,$\pm$\,0.2}
\expandafter\def\csname R@stl_fixmatch_from_union_e200:lp5\endcsname{93.7}
\expandafter\def\csname R@stl_fixmatch_from_union_e200:lp5:n\endcsname{3}
\expandafter\def\csname R@stl_fixmatch_from_union_e200:lp5:pm\endcsname{93.7\,$\pm$\,0.2}
\expandafter\def\csname R@stl_fixmatch_from_union_e200:seen_cdnv\endcsname{0.028}
\expandafter\def\csname R@stl_fixmatch_from_union_e200:seen_cdnv:n\endcsname{3}
\expandafter\def\csname R@stl_fixmatch_from_union_e200:seen_cdnv:pm\endcsname{0.028\,$\pm$\,0.000}
\expandafter\def\csname R@stl_fixmatch_from_union_e200:test_cdnv\endcsname{0.09}
\expandafter\def\csname R@stl_fixmatch_from_union_e200:test_cdnv:n\endcsname{3}
\expandafter\def\csname R@stl_fixmatch_from_union_e200:test_cdnv:pm\endcsname{0.09\,$\pm$\,0.00}
\expandafter\def\csname R@stl_fixmatch_from_union_e200:time\endcsname{77}
\expandafter\def\csname R@stl_simclr_all_e100:cdnv_lab\endcsname{1.56}
\expandafter\def\csname R@stl_simclr_all_e100:cdnv_lab:n\endcsname{3}
\expandafter\def\csname R@stl_simclr_all_e100:cdnv_lab:pm\endcsname{1.56\,$\pm$\,0.02}
\expandafter\def\csname R@stl_simclr_all_e100:cdnv_test\endcsname{1.59}
\expandafter\def\csname R@stl_simclr_all_e100:cdnv_test:n\endcsname{3}
\expandafter\def\csname R@stl_simclr_all_e100:cdnv_test:pm\endcsname{1.59\,$\pm$\,0.02}
\expandafter\def\csname R@stl_simclr_all_e100:cka_hist\endcsname{0.20}
\expandafter\def\csname R@stl_simclr_all_e100:cka_hist:n\endcsname{3}
\expandafter\def\csname R@stl_simclr_all_e100:cka_hist:pm\endcsname{0.20\,$\pm$\,0.00}
\expandafter\def\csname R@stl_simclr_all_e100:cka_label\endcsname{0.50}
\expandafter\def\csname R@stl_simclr_all_e100:cka_label:n\endcsname{3}
\expandafter\def\csname R@stl_simclr_all_e100:cka_label:pm\endcsname{0.50\,$\pm$\,0.00}
\expandafter\def\csname R@stl_simclr_all_e100:ft\endcsname{89.4}
\expandafter\def\csname R@stl_simclr_all_e100:ft:n\endcsname{3}
\expandafter\def\csname R@stl_simclr_all_e100:ft:pm\endcsname{89.4\,$\pm$\,0.4}
\expandafter\def\csname R@stl_simclr_all_e100:knn\endcsname{80.9}
\expandafter\def\csname R@stl_simclr_all_e100:knn:n\endcsname{3}
\expandafter\def\csname R@stl_simclr_all_e100:knn:pm\endcsname{80.9\,$\pm$\,0.2}
\expandafter\def\csname R@stl_simclr_all_e100:linear_acc_gray\endcsname{84.1}
\expandafter\def\csname R@stl_simclr_all_e100:linear_acc_gray:n\endcsname{3}
\expandafter\def\csname R@stl_simclr_all_e100:linear_acc_gray:pm\endcsname{84.1\,$\pm$\,0.7}
\expandafter\def\csname R@stl_simclr_all_e100:lp5\endcsname{84.4}
\expandafter\def\csname R@stl_simclr_all_e100:lp5:n\endcsname{3}
\expandafter\def\csname R@stl_simclr_all_e100:lp5:pm\endcsname{84.4\,$\pm$\,0.7}
\expandafter\def\csname R@stl_simclr_all_e100:seen_cdnv\endcsname{1.56}
\expandafter\def\csname R@stl_simclr_all_e100:seen_cdnv:n\endcsname{3}
\expandafter\def\csname R@stl_simclr_all_e100:seen_cdnv:pm\endcsname{1.56\,$\pm$\,0.02}
\expandafter\def\csname R@stl_simclr_all_e100:test_cdnv\endcsname{1.59}
\expandafter\def\csname R@stl_simclr_all_e100:test_cdnv:n\endcsname{3}
\expandafter\def\csname R@stl_simclr_all_e100:test_cdnv:pm\endcsname{1.59\,$\pm$\,0.02}
\expandafter\def\csname R@stl_simclr_all_e100:time\endcsname{72}
\expandafter\def\csname R@stl_simclr_all_e200:cdnv_lab\endcsname{1.76}
\expandafter\def\csname R@stl_simclr_all_e200:cdnv_lab:n\endcsname{3}
\expandafter\def\csname R@stl_simclr_all_e200:cdnv_lab:pm\endcsname{1.76\,$\pm$\,0.01}
\expandafter\def\csname R@stl_simclr_all_e200:cdnv_test\endcsname{1.79}
\expandafter\def\csname R@stl_simclr_all_e200:cdnv_test:n\endcsname{3}
\expandafter\def\csname R@stl_simclr_all_e200:cdnv_test:pm\endcsname{1.79\,$\pm$\,0.01}
\expandafter\def\csname R@stl_simclr_all_e200:cka_hist\endcsname{0.17}
\expandafter\def\csname R@stl_simclr_all_e200:cka_hist:n\endcsname{3}
\expandafter\def\csname R@stl_simclr_all_e200:cka_hist:pm\endcsname{0.17\,$\pm$\,0.00}
\expandafter\def\csname R@stl_simclr_all_e200:cka_label\endcsname{0.51}
\expandafter\def\csname R@stl_simclr_all_e200:cka_label:n\endcsname{3}
\expandafter\def\csname R@stl_simclr_all_e200:cka_label:pm\endcsname{0.51\,$\pm$\,0.01}
\expandafter\def\csname R@stl_simclr_all_e200:fm\endcsname{94.4}
\expandafter\def\csname R@stl_simclr_all_e200:fm:n\endcsname{3}
\expandafter\def\csname R@stl_simclr_all_e200:fm:pm\endcsname{94.4\,$\pm$\,0.1}
\expandafter\def\csname R@stl_simclr_all_e200:ft\endcsname{90.8}
\expandafter\def\csname R@stl_simclr_all_e200:ft:n\endcsname{3}
\expandafter\def\csname R@stl_simclr_all_e200:ft:pm\endcsname{90.8\,$\pm$\,0.2}
\expandafter\def\csname R@stl_simclr_all_e200:fto\endcsname{91.9}
\expandafter\def\csname R@stl_simclr_all_e200:fto0\endcsname{92.0}
\expandafter\def\csname R@stl_simclr_all_e200:fto0:n\endcsname{1}
\expandafter\def\csname R@stl_simclr_all_e200:fto0:pm\endcsname{92.0}
\expandafter\def\csname R@stl_simclr_all_e200:fto:n\endcsname{2}
\expandafter\def\csname R@stl_simclr_all_e200:fto:pm\endcsname{91.9\,$\pm$\,0.2}
\expandafter\def\csname R@stl_simclr_all_e200:knn\endcsname{84.7}
\expandafter\def\csname R@stl_simclr_all_e200:knn:n\endcsname{3}
\expandafter\def\csname R@stl_simclr_all_e200:knn:pm\endcsname{84.7\,$\pm$\,0.2}
\expandafter\def\csname R@stl_simclr_all_e200:linear_acc_gray\endcsname{86.6}
\expandafter\def\csname R@stl_simclr_all_e200:linear_acc_gray:n\endcsname{3}
\expandafter\def\csname R@stl_simclr_all_e200:linear_acc_gray:pm\endcsname{86.6\,$\pm$\,1.0}
\expandafter\def\csname R@stl_simclr_all_e200:lp5\endcsname{86.9}
\expandafter\def\csname R@stl_simclr_all_e200:lp5:n\endcsname{3}
\expandafter\def\csname R@stl_simclr_all_e200:lp5:pm\endcsname{86.9\,$\pm$\,1.1}
\expandafter\def\csname R@stl_simclr_all_e200:seen_cdnv\endcsname{1.76}
\expandafter\def\csname R@stl_simclr_all_e200:seen_cdnv:n\endcsname{3}
\expandafter\def\csname R@stl_simclr_all_e200:seen_cdnv:pm\endcsname{1.76\,$\pm$\,0.01}
\expandafter\def\csname R@stl_simclr_all_e200:test_cdnv\endcsname{1.79}
\expandafter\def\csname R@stl_simclr_all_e200:test_cdnv:n\endcsname{3}
\expandafter\def\csname R@stl_simclr_all_e200:test_cdnv:pm\endcsname{1.79\,$\pm$\,0.01}
\expandafter\def\csname R@stl_simclr_all_e200:time\endcsname{144}
\expandafter\def\csname R@stl_simclr_sub_e100:cdnv_lab\endcsname{6.35}
\expandafter\def\csname R@stl_simclr_sub_e100:cdnv_lab:n\endcsname{3}
\expandafter\def\csname R@stl_simclr_sub_e100:cdnv_lab:pm\endcsname{6.35\,$\pm$\,0.12}
\expandafter\def\csname R@stl_simclr_sub_e100:cdnv_test\endcsname{6.18}
\expandafter\def\csname R@stl_simclr_sub_e100:cdnv_test:n\endcsname{3}
\expandafter\def\csname R@stl_simclr_sub_e100:cdnv_test:pm\endcsname{6.18\,$\pm$\,0.08}
\expandafter\def\csname R@stl_simclr_sub_e100:cka_hist\endcsname{0.10}
\expandafter\def\csname R@stl_simclr_sub_e100:cka_hist:n\endcsname{3}
\expandafter\def\csname R@stl_simclr_sub_e100:cka_hist:pm\endcsname{0.10\,$\pm$\,0.00}
\expandafter\def\csname R@stl_simclr_sub_e100:cka_label\endcsname{0.26}
\expandafter\def\csname R@stl_simclr_sub_e100:cka_label:n\endcsname{3}
\expandafter\def\csname R@stl_simclr_sub_e100:cka_label:pm\endcsname{0.26\,$\pm$\,0.00}
\expandafter\def\csname R@stl_simclr_sub_e100:ft\endcsname{82.3}
\expandafter\def\csname R@stl_simclr_sub_e100:ft:n\endcsname{3}
\expandafter\def\csname R@stl_simclr_sub_e100:ft:pm\endcsname{82.3\,$\pm$\,0.4}
\expandafter\def\csname R@stl_simclr_sub_e100:knn\endcsname{70.1}
\expandafter\def\csname R@stl_simclr_sub_e100:knn:n\endcsname{3}
\expandafter\def\csname R@stl_simclr_sub_e100:knn:pm\endcsname{70.1\,$\pm$\,1.5}
\expandafter\def\csname R@stl_simclr_sub_e100:linear_acc_gray\endcsname{70.3}
\expandafter\def\csname R@stl_simclr_sub_e100:linear_acc_gray:n\endcsname{3}
\expandafter\def\csname R@stl_simclr_sub_e100:linear_acc_gray:pm\endcsname{70.3\,$\pm$\,0.5}
\expandafter\def\csname R@stl_simclr_sub_e100:lp5\endcsname{70.9}
\expandafter\def\csname R@stl_simclr_sub_e100:lp5:n\endcsname{3}
\expandafter\def\csname R@stl_simclr_sub_e100:lp5:pm\endcsname{70.9\,$\pm$\,0.4}
\expandafter\def\csname R@stl_simclr_sub_e100:seen_cdnv\endcsname{6.35}
\expandafter\def\csname R@stl_simclr_sub_e100:seen_cdnv:n\endcsname{3}
\expandafter\def\csname R@stl_simclr_sub_e100:seen_cdnv:pm\endcsname{6.35\,$\pm$\,0.12}
\expandafter\def\csname R@stl_simclr_sub_e100:test_cdnv\endcsname{6.18}
\expandafter\def\csname R@stl_simclr_sub_e100:test_cdnv:n\endcsname{3}
\expandafter\def\csname R@stl_simclr_sub_e100:test_cdnv:pm\endcsname{6.18\,$\pm$\,0.08}
\expandafter\def\csname R@stl_simclr_sub_e100:time\endcsname{160}
\expandafter\def\csname R@stl_simclr_sub_e200:cdnv_lab\endcsname{8.01}
\expandafter\def\csname R@stl_simclr_sub_e200:cdnv_lab:n\endcsname{3}
\expandafter\def\csname R@stl_simclr_sub_e200:cdnv_lab:pm\endcsname{8.01\,$\pm$\,0.28}
\expandafter\def\csname R@stl_simclr_sub_e200:cdnv_test\endcsname{7.52}
\expandafter\def\csname R@stl_simclr_sub_e200:cdnv_test:n\endcsname{3}
\expandafter\def\csname R@stl_simclr_sub_e200:cdnv_test:pm\endcsname{7.52\,$\pm$\,0.41}
\expandafter\def\csname R@stl_simclr_sub_e200:cka_hist\endcsname{0.07}
\expandafter\def\csname R@stl_simclr_sub_e200:cka_hist:n\endcsname{3}
\expandafter\def\csname R@stl_simclr_sub_e200:cka_hist:pm\endcsname{0.07\,$\pm$\,0.00}
\expandafter\def\csname R@stl_simclr_sub_e200:cka_label\endcsname{0.20}
\expandafter\def\csname R@stl_simclr_sub_e200:cka_label:n\endcsname{3}
\expandafter\def\csname R@stl_simclr_sub_e200:cka_label:pm\endcsname{0.20\,$\pm$\,0.01}
\expandafter\def\csname R@stl_simclr_sub_e200:ft\endcsname{82.6}
\expandafter\def\csname R@stl_simclr_sub_e200:ft:n\endcsname{3}
\expandafter\def\csname R@stl_simclr_sub_e200:ft:pm\endcsname{82.6\,$\pm$\,0.3}
\expandafter\def\csname R@stl_simclr_sub_e200:knn\endcsname{67.6}
\expandafter\def\csname R@stl_simclr_sub_e200:knn:n\endcsname{3}
\expandafter\def\csname R@stl_simclr_sub_e200:knn:pm\endcsname{67.6\,$\pm$\,0.6}
\expandafter\def\csname R@stl_simclr_sub_e200:linear_acc_gray\endcsname{68.8}
\expandafter\def\csname R@stl_simclr_sub_e200:linear_acc_gray:n\endcsname{3}
\expandafter\def\csname R@stl_simclr_sub_e200:linear_acc_gray:pm\endcsname{68.8\,$\pm$\,0.3}
\expandafter\def\csname R@stl_simclr_sub_e200:lp5\endcsname{69.3}
\expandafter\def\csname R@stl_simclr_sub_e200:lp5:n\endcsname{3}
\expandafter\def\csname R@stl_simclr_sub_e200:lp5:pm\endcsname{69.3\,$\pm$\,0.4}
\expandafter\def\csname R@stl_simclr_sub_e200:seen_cdnv\endcsname{8.01}
\expandafter\def\csname R@stl_simclr_sub_e200:seen_cdnv:n\endcsname{3}
\expandafter\def\csname R@stl_simclr_sub_e200:seen_cdnv:pm\endcsname{8.01\,$\pm$\,0.28}
\expandafter\def\csname R@stl_simclr_sub_e200:test_cdnv\endcsname{7.52}
\expandafter\def\csname R@stl_simclr_sub_e200:test_cdnv:n\endcsname{3}
\expandafter\def\csname R@stl_simclr_sub_e200:test_cdnv:pm\endcsname{7.52\,$\pm$\,0.41}
\expandafter\def\csname R@stl_simclr_sub_e200:time\endcsname{144}
\expandafter\def\csname R@stl_supcon_lab_e100:cdnv_lab\endcsname{0.30}
\expandafter\def\csname R@stl_supcon_lab_e100:cdnv_lab:n\endcsname{3}
\expandafter\def\csname R@stl_supcon_lab_e100:cdnv_lab:pm\endcsname{0.30\,$\pm$\,0.01}
\expandafter\def\csname R@stl_supcon_lab_e100:cdnv_test\endcsname{0.73}
\expandafter\def\csname R@stl_supcon_lab_e100:cdnv_test:n\endcsname{3}
\expandafter\def\csname R@stl_supcon_lab_e100:cdnv_test:pm\endcsname{0.73\,$\pm$\,0.03}
\expandafter\def\csname R@stl_supcon_lab_e100:cka_hist\endcsname{0.20}
\expandafter\def\csname R@stl_supcon_lab_e100:cka_hist:n\endcsname{3}
\expandafter\def\csname R@stl_supcon_lab_e100:cka_hist:pm\endcsname{0.20\,$\pm$\,0.00}
\expandafter\def\csname R@stl_supcon_lab_e100:cka_label\endcsname{0.63}
\expandafter\def\csname R@stl_supcon_lab_e100:cka_label:n\endcsname{3}
\expandafter\def\csname R@stl_supcon_lab_e100:cka_label:pm\endcsname{0.63\,$\pm$\,0.00}
\expandafter\def\csname R@stl_supcon_lab_e100:ft\endcsname{84.1}
\expandafter\def\csname R@stl_supcon_lab_e100:ft:n\endcsname{3}
\expandafter\def\csname R@stl_supcon_lab_e100:ft:pm\endcsname{84.1\,$\pm$\,0.3}
\expandafter\def\csname R@stl_supcon_lab_e100:knn\endcsname{83.7}
\expandafter\def\csname R@stl_supcon_lab_e100:knn:n\endcsname{3}
\expandafter\def\csname R@stl_supcon_lab_e100:knn:pm\endcsname{83.7\,$\pm$\,0.1}
\expandafter\def\csname R@stl_supcon_lab_e100:linear_acc_gray\endcsname{83.1}
\expandafter\def\csname R@stl_supcon_lab_e100:linear_acc_gray:n\endcsname{3}
\expandafter\def\csname R@stl_supcon_lab_e100:linear_acc_gray:pm\endcsname{83.1\,$\pm$\,0.1}
\expandafter\def\csname R@stl_supcon_lab_e100:lp5\endcsname{83.8}
\expandafter\def\csname R@stl_supcon_lab_e100:lp5:n\endcsname{3}
\expandafter\def\csname R@stl_supcon_lab_e100:lp5:pm\endcsname{83.8\,$\pm$\,0.2}
\expandafter\def\csname R@stl_supcon_lab_e100:seen_cdnv\endcsname{0.30}
\expandafter\def\csname R@stl_supcon_lab_e100:seen_cdnv:n\endcsname{3}
\expandafter\def\csname R@stl_supcon_lab_e100:seen_cdnv:pm\endcsname{0.30\,$\pm$\,0.01}
\expandafter\def\csname R@stl_supcon_lab_e100:test_cdnv\endcsname{0.73}
\expandafter\def\csname R@stl_supcon_lab_e100:test_cdnv:n\endcsname{3}
\expandafter\def\csname R@stl_supcon_lab_e100:test_cdnv:pm\endcsname{0.73\,$\pm$\,0.03}
\expandafter\def\csname R@stl_supcon_lab_e100:time\endcsname{160}
\expandafter\def\csname R@stl_supcon_lab_e200:cdnv_lab\endcsname{0.38}
\expandafter\def\csname R@stl_supcon_lab_e200:cdnv_lab:n\endcsname{3}
\expandafter\def\csname R@stl_supcon_lab_e200:cdnv_lab:pm\endcsname{0.38\,$\pm$\,0.00}
\expandafter\def\csname R@stl_supcon_lab_e200:cdnv_test\endcsname{0.86}
\expandafter\def\csname R@stl_supcon_lab_e200:cdnv_test:n\endcsname{3}
\expandafter\def\csname R@stl_supcon_lab_e200:cdnv_test:pm\endcsname{0.86\,$\pm$\,0.01}
\expandafter\def\csname R@stl_supcon_lab_e200:cka_hist\endcsname{0.20}
\expandafter\def\csname R@stl_supcon_lab_e200:cka_hist:n\endcsname{3}
\expandafter\def\csname R@stl_supcon_lab_e200:cka_hist:pm\endcsname{0.20\,$\pm$\,0.00}
\expandafter\def\csname R@stl_supcon_lab_e200:cka_label\endcsname{0.62}
\expandafter\def\csname R@stl_supcon_lab_e200:cka_label:n\endcsname{3}
\expandafter\def\csname R@stl_supcon_lab_e200:cka_label:pm\endcsname{0.62\,$\pm$\,0.00}
\expandafter\def\csname R@stl_supcon_lab_e200:fm\endcsname{93.9}
\expandafter\def\csname R@stl_supcon_lab_e200:fm:n\endcsname{3}
\expandafter\def\csname R@stl_supcon_lab_e200:fm:pm\endcsname{93.9\,$\pm$\,0.1}
\expandafter\def\csname R@stl_supcon_lab_e200:ft\endcsname{84.5}
\expandafter\def\csname R@stl_supcon_lab_e200:ft:n\endcsname{3}
\expandafter\def\csname R@stl_supcon_lab_e200:ft:pm\endcsname{84.5\,$\pm$\,0.4}
\expandafter\def\csname R@stl_supcon_lab_e200:fto\endcsname{88.7}
\expandafter\def\csname R@stl_supcon_lab_e200:fto0\endcsname{88.5}
\expandafter\def\csname R@stl_supcon_lab_e200:fto0:n\endcsname{1}
\expandafter\def\csname R@stl_supcon_lab_e200:fto0:pm\endcsname{88.5}
\expandafter\def\csname R@stl_supcon_lab_e200:fto:n\endcsname{2}
\expandafter\def\csname R@stl_supcon_lab_e200:fto:pm\endcsname{88.7\,$\pm$\,0.3}
\expandafter\def\csname R@stl_supcon_lab_e200:knn\endcsname{84.0}
\expandafter\def\csname R@stl_supcon_lab_e200:knn:n\endcsname{3}
\expandafter\def\csname R@stl_supcon_lab_e200:knn:pm\endcsname{84.0\,$\pm$\,0.5}
\expandafter\def\csname R@stl_supcon_lab_e200:linear_acc_gray\endcsname{83.3}
\expandafter\def\csname R@stl_supcon_lab_e200:linear_acc_gray:n\endcsname{3}
\expandafter\def\csname R@stl_supcon_lab_e200:linear_acc_gray:pm\endcsname{83.3\,$\pm$\,0.2}
\expandafter\def\csname R@stl_supcon_lab_e200:lp5\endcsname{83.9}
\expandafter\def\csname R@stl_supcon_lab_e200:lp5:n\endcsname{3}
\expandafter\def\csname R@stl_supcon_lab_e200:lp5:pm\endcsname{83.9\,$\pm$\,0.6}
\expandafter\def\csname R@stl_supcon_lab_e200:seen_cdnv\endcsname{0.38}
\expandafter\def\csname R@stl_supcon_lab_e200:seen_cdnv:n\endcsname{3}
\expandafter\def\csname R@stl_supcon_lab_e200:seen_cdnv:pm\endcsname{0.38\,$\pm$\,0.00}
\expandafter\def\csname R@stl_supcon_lab_e200:test_cdnv\endcsname{0.86}
\expandafter\def\csname R@stl_supcon_lab_e200:test_cdnv:n\endcsname{3}
\expandafter\def\csname R@stl_supcon_lab_e200:test_cdnv:pm\endcsname{0.86\,$\pm$\,0.01}
\expandafter\def\csname R@stl_supcon_lab_e200:time\endcsname{144}
\expandafter\def\csname R@stl_union_e100:cdnv_lab\endcsname{0.52}
\expandafter\def\csname R@stl_union_e100:cdnv_lab:n\endcsname{3}
\expandafter\def\csname R@stl_union_e100:cdnv_lab:pm\endcsname{0.52\,$\pm$\,0.01}
\expandafter\def\csname R@stl_union_e100:cdnv_test\endcsname{1.64}
\expandafter\def\csname R@stl_union_e100:cdnv_test:n\endcsname{3}
\expandafter\def\csname R@stl_union_e100:cdnv_test:pm\endcsname{1.64\,$\pm$\,0.02}
\expandafter\def\csname R@stl_union_e100:cka_hist\endcsname{0.23}
\expandafter\def\csname R@stl_union_e100:cka_hist:n\endcsname{3}
\expandafter\def\csname R@stl_union_e100:cka_hist:pm\endcsname{0.23\,$\pm$\,0.01}
\expandafter\def\csname R@stl_union_e100:cka_label\endcsname{0.46}
\expandafter\def\csname R@stl_union_e100:cka_label:n\endcsname{3}
\expandafter\def\csname R@stl_union_e100:cka_label:pm\endcsname{0.46\,$\pm$\,0.01}
\expandafter\def\csname R@stl_union_e100:ft\endcsname{83.5}
\expandafter\def\csname R@stl_union_e100:ft:n\endcsname{3}
\expandafter\def\csname R@stl_union_e100:ft:pm\endcsname{83.5\,$\pm$\,0.4}
\expandafter\def\csname R@stl_union_e100:knn\endcsname{83.8}
\expandafter\def\csname R@stl_union_e100:knn:n\endcsname{3}
\expandafter\def\csname R@stl_union_e100:knn:pm\endcsname{83.8\,$\pm$\,0.3}
\expandafter\def\csname R@stl_union_e100:linear_acc_gray\endcsname{83.4}
\expandafter\def\csname R@stl_union_e100:linear_acc_gray:n\endcsname{3}
\expandafter\def\csname R@stl_union_e100:linear_acc_gray:pm\endcsname{83.4\,$\pm$\,0.4}
\expandafter\def\csname R@stl_union_e100:lp5\endcsname{83.7}
\expandafter\def\csname R@stl_union_e100:lp5:n\endcsname{3}
\expandafter\def\csname R@stl_union_e100:lp5:pm\endcsname{83.7\,$\pm$\,0.4}
\expandafter\def\csname R@stl_union_e100:seen_cdnv\endcsname{0.52}
\expandafter\def\csname R@stl_union_e100:seen_cdnv:n\endcsname{3}
\expandafter\def\csname R@stl_union_e100:seen_cdnv:pm\endcsname{0.52\,$\pm$\,0.01}
\expandafter\def\csname R@stl_union_e100:test_cdnv\endcsname{1.64}
\expandafter\def\csname R@stl_union_e100:test_cdnv:n\endcsname{3}
\expandafter\def\csname R@stl_union_e100:test_cdnv:pm\endcsname{1.64\,$\pm$\,0.02}
\expandafter\def\csname R@stl_union_e100:time\endcsname{160}
\expandafter\def\csname R@stl_union_e200:cdnv_lab\endcsname{0.50}
\expandafter\def\csname R@stl_union_e200:cdnv_lab:n\endcsname{3}
\expandafter\def\csname R@stl_union_e200:cdnv_lab:pm\endcsname{0.50\,$\pm$\,0.01}
\expandafter\def\csname R@stl_union_e200:cdnv_test\endcsname{1.64}
\expandafter\def\csname R@stl_union_e200:cdnv_test:n\endcsname{3}
\expandafter\def\csname R@stl_union_e200:cdnv_test:pm\endcsname{1.64\,$\pm$\,0.02}
\expandafter\def\csname R@stl_union_e200:cka_hist\endcsname{0.22}
\expandafter\def\csname R@stl_union_e200:cka_hist:n\endcsname{3}
\expandafter\def\csname R@stl_union_e200:cka_hist:pm\endcsname{0.22\,$\pm$\,0.00}
\expandafter\def\csname R@stl_union_e200:cka_label\endcsname{0.48}
\expandafter\def\csname R@stl_union_e200:cka_label:n\endcsname{3}
\expandafter\def\csname R@stl_union_e200:cka_label:pm\endcsname{0.48\,$\pm$\,0.01}
\expandafter\def\csname R@stl_union_e200:fm\endcsname{93.7}
\expandafter\def\csname R@stl_union_e200:fm:n\endcsname{3}
\expandafter\def\csname R@stl_union_e200:fm:pm\endcsname{93.7\,$\pm$\,0.2}
\expandafter\def\csname R@stl_union_e200:ft\endcsname{84.2}
\expandafter\def\csname R@stl_union_e200:ft:n\endcsname{3}
\expandafter\def\csname R@stl_union_e200:ft:pm\endcsname{84.2\,$\pm$\,0.4}
\expandafter\def\csname R@stl_union_e200:fto\endcsname{88.7}
\expandafter\def\csname R@stl_union_e200:fto0\endcsname{88.7}
\expandafter\def\csname R@stl_union_e200:fto0:n\endcsname{1}
\expandafter\def\csname R@stl_union_e200:fto0:pm\endcsname{88.7}
\expandafter\def\csname R@stl_union_e200:fto:n\endcsname{2}
\expandafter\def\csname R@stl_union_e200:fto:pm\endcsname{88.7\,$\pm$\,0.3}
\expandafter\def\csname R@stl_union_e200:knn\endcsname{84.0}
\expandafter\def\csname R@stl_union_e200:knn:n\endcsname{3}
\expandafter\def\csname R@stl_union_e200:knn:pm\endcsname{84.0\,$\pm$\,0.4}
\expandafter\def\csname R@stl_union_e200:linear_acc_gray\endcsname{83.9}
\expandafter\def\csname R@stl_union_e200:linear_acc_gray:n\endcsname{3}
\expandafter\def\csname R@stl_union_e200:linear_acc_gray:pm\endcsname{83.9\,$\pm$\,0.6}
\expandafter\def\csname R@stl_union_e200:lp5\endcsname{84.3}
\expandafter\def\csname R@stl_union_e200:lp5:n\endcsname{3}
\expandafter\def\csname R@stl_union_e200:lp5:pm\endcsname{84.3\,$\pm$\,0.6}
\expandafter\def\csname R@stl_union_e200:seen_cdnv\endcsname{0.50}
\expandafter\def\csname R@stl_union_e200:seen_cdnv:n\endcsname{3}
\expandafter\def\csname R@stl_union_e200:seen_cdnv:pm\endcsname{0.50\,$\pm$\,0.01}
\expandafter\def\csname R@stl_union_e200:test_cdnv\endcsname{1.64}
\expandafter\def\csname R@stl_union_e200:test_cdnv:n\endcsname{3}
\expandafter\def\csname R@stl_union_e200:test_cdnv:pm\endcsname{1.64\,$\pm$\,0.02}
\expandafter\def\csname R@stl_union_e200:time\endcsname{144}
\expandafter\def\csname R@subbest:lp50\endcsname{77.1}
\expandafter\def\csname R@subbest:steps\endcsname{9,700}
\expandafter\def\csname R@supcon_lab_cluster10_f0.1_e100:cdnv_lab\endcsname{0.48}
\expandafter\def\csname R@supcon_lab_cluster10_f0.1_e100:cdnv_lab:n\endcsname{1}
\expandafter\def\csname R@supcon_lab_cluster10_f0.1_e100:cdnv_lab:pm\endcsname{0.48}
\expandafter\def\csname R@supcon_lab_cluster10_f0.1_e100:cdnv_rest\endcsname{0.53}
\expandafter\def\csname R@supcon_lab_cluster10_f0.1_e100:cdnv_rest:n\endcsname{1}
\expandafter\def\csname R@supcon_lab_cluster10_f0.1_e100:cdnv_rest:pm\endcsname{0.53}
\expandafter\def\csname R@supcon_lab_cluster10_f0.1_e100:cdnv_test\endcsname{0.58}
\expandafter\def\csname R@supcon_lab_cluster10_f0.1_e100:cdnv_test:n\endcsname{1}
\expandafter\def\csname R@supcon_lab_cluster10_f0.1_e100:cdnv_test:pm\endcsname{0.58}
\expandafter\def\csname R@supcon_lab_cluster10_f0.1_e100:cka_hist\endcsname{0.16}
\expandafter\def\csname R@supcon_lab_cluster10_f0.1_e100:cka_hist:n\endcsname{1}
\expandafter\def\csname R@supcon_lab_cluster10_f0.1_e100:cka_hist:pm\endcsname{0.16}
\expandafter\def\csname R@supcon_lab_cluster10_f0.1_e100:cka_label\endcsname{0.58}
\expandafter\def\csname R@supcon_lab_cluster10_f0.1_e100:cka_label:n\endcsname{1}
\expandafter\def\csname R@supcon_lab_cluster10_f0.1_e100:cka_label:pm\endcsname{0.58}
\expandafter\def\csname R@supcon_lab_cluster10_f0.1_e100:heldout_cdnv\endcsname{0.60}
\expandafter\def\csname R@supcon_lab_cluster10_f0.1_e100:heldout_cdnv:n\endcsname{1}
\expandafter\def\csname R@supcon_lab_cluster10_f0.1_e100:heldout_cdnv:pm\endcsname{0.60}
\expandafter\def\csname R@supcon_lab_cluster10_f0.1_e100:knn\endcsname{79.7}
\expandafter\def\csname R@supcon_lab_cluster10_f0.1_e100:knn:n\endcsname{1}
\expandafter\def\csname R@supcon_lab_cluster10_f0.1_e100:knn:pm\endcsname{79.7}
\expandafter\def\csname R@supcon_lab_cluster10_f0.1_e100:linear_acc_gray\endcsname{79.9}
\expandafter\def\csname R@supcon_lab_cluster10_f0.1_e100:linear_acc_gray:n\endcsname{1}
\expandafter\def\csname R@supcon_lab_cluster10_f0.1_e100:linear_acc_gray:pm\endcsname{79.9}
\expandafter\def\csname R@supcon_lab_cluster10_f0.1_e100:lp5\endcsname{78.3}
\expandafter\def\csname R@supcon_lab_cluster10_f0.1_e100:lp50\endcsname{82.1}
\expandafter\def\csname R@supcon_lab_cluster10_f0.1_e100:lp50:n\endcsname{1}
\expandafter\def\csname R@supcon_lab_cluster10_f0.1_e100:lp50:pm\endcsname{82.1}
\expandafter\def\csname R@supcon_lab_cluster10_f0.1_e100:lp5:n\endcsname{1}
\expandafter\def\csname R@supcon_lab_cluster10_f0.1_e100:lp5:pm\endcsname{78.3}
\expandafter\def\csname R@supcon_lab_cluster10_f0.1_e100:lp5_train\endcsname{85.1}
\expandafter\def\csname R@supcon_lab_cluster10_f0.1_e100:lp5_train:n\endcsname{1}
\expandafter\def\csname R@supcon_lab_cluster10_f0.1_e100:lp5_train:pm\endcsname{85.1}
\expandafter\def\csname R@supcon_lab_cluster10_f0.1_e100:seen_cdnv\endcsname{0.15}
\expandafter\def\csname R@supcon_lab_cluster10_f0.1_e100:seen_cdnv:n\endcsname{1}
\expandafter\def\csname R@supcon_lab_cluster10_f0.1_e100:seen_cdnv:pm\endcsname{0.15}
\expandafter\def\csname R@supcon_lab_cluster10_f0.1_e100:test_cdnv\endcsname{0.58}
\expandafter\def\csname R@supcon_lab_cluster10_f0.1_e100:test_cdnv:n\endcsname{1}
\expandafter\def\csname R@supcon_lab_cluster10_f0.1_e100:test_cdnv:pm\endcsname{0.58}
\expandafter\def\csname R@supcon_lab_cluster10_f0.1_e100:time\endcsname{12}
\expandafter\def\csname R@supcon_lab_cluster50_f0.1_e100:cdnv_lab\endcsname{0.63}
\expandafter\def\csname R@supcon_lab_cluster50_f0.1_e100:cdnv_lab:n\endcsname{3}
\expandafter\def\csname R@supcon_lab_cluster50_f0.1_e100:cdnv_lab:pm\endcsname{0.63\,$\pm$\,0.06}
\expandafter\def\csname R@supcon_lab_cluster50_f0.1_e100:cdnv_rest\endcsname{0.64}
\expandafter\def\csname R@supcon_lab_cluster50_f0.1_e100:cdnv_rest:n\endcsname{3}
\expandafter\def\csname R@supcon_lab_cluster50_f0.1_e100:cdnv_rest:pm\endcsname{0.64\,$\pm$\,0.04}
\expandafter\def\csname R@supcon_lab_cluster50_f0.1_e100:cdnv_test\endcsname{0.69}
\expandafter\def\csname R@supcon_lab_cluster50_f0.1_e100:cdnv_test:n\endcsname{3}
\expandafter\def\csname R@supcon_lab_cluster50_f0.1_e100:cdnv_test:pm\endcsname{0.69\,$\pm$\,0.05}
\expandafter\def\csname R@supcon_lab_cluster50_f0.1_e100:cka_hist\endcsname{0.15}
\expandafter\def\csname R@supcon_lab_cluster50_f0.1_e100:cka_hist:n\endcsname{3}
\expandafter\def\csname R@supcon_lab_cluster50_f0.1_e100:cka_hist:pm\endcsname{0.15\,$\pm$\,0.01}
\expandafter\def\csname R@supcon_lab_cluster50_f0.1_e100:cka_label\endcsname{0.54}
\expandafter\def\csname R@supcon_lab_cluster50_f0.1_e100:cka_label:n\endcsname{3}
\expandafter\def\csname R@supcon_lab_cluster50_f0.1_e100:cka_label:pm\endcsname{0.54\,$\pm$\,0.01}
\expandafter\def\csname R@supcon_lab_cluster50_f0.1_e100:ft\endcsname{83.3}
\expandafter\def\csname R@supcon_lab_cluster50_f0.1_e100:ft:n\endcsname{1}
\expandafter\def\csname R@supcon_lab_cluster50_f0.1_e100:ft:pm\endcsname{83.3}
\expandafter\def\csname R@supcon_lab_cluster50_f0.1_e100:heldout_cdnv\endcsname{0.75}
\expandafter\def\csname R@supcon_lab_cluster50_f0.1_e100:heldout_cdnv:n\endcsname{3}
\expandafter\def\csname R@supcon_lab_cluster50_f0.1_e100:heldout_cdnv:pm\endcsname{0.75\,$\pm$\,0.05}
\expandafter\def\csname R@supcon_lab_cluster50_f0.1_e100:knn\endcsname{77.1}
\expandafter\def\csname R@supcon_lab_cluster50_f0.1_e100:knn:n\endcsname{3}
\expandafter\def\csname R@supcon_lab_cluster50_f0.1_e100:knn:pm\endcsname{77.1\,$\pm$\,0.3}
\expandafter\def\csname R@supcon_lab_cluster50_f0.1_e100:linear_acc_gray\endcsname{78.7}
\expandafter\def\csname R@supcon_lab_cluster50_f0.1_e100:linear_acc_gray:n\endcsname{3}
\expandafter\def\csname R@supcon_lab_cluster50_f0.1_e100:linear_acc_gray:pm\endcsname{78.7\,$\pm$\,0.2}
\expandafter\def\csname R@supcon_lab_cluster50_f0.1_e100:lp5\endcsname{73.7}
\expandafter\def\csname R@supcon_lab_cluster50_f0.1_e100:lp50\endcsname{80.9}
\expandafter\def\csname R@supcon_lab_cluster50_f0.1_e100:lp50:n\endcsname{3}
\expandafter\def\csname R@supcon_lab_cluster50_f0.1_e100:lp50:pm\endcsname{80.9\,$\pm$\,0.3}
\expandafter\def\csname R@supcon_lab_cluster50_f0.1_e100:lp5:n\endcsname{3}
\expandafter\def\csname R@supcon_lab_cluster50_f0.1_e100:lp5:pm\endcsname{73.7\,$\pm$\,0.7}
\expandafter\def\csname R@supcon_lab_cluster50_f0.1_e100:lp5_train\endcsname{83.0}
\expandafter\def\csname R@supcon_lab_cluster50_f0.1_e100:lp5_train:n\endcsname{3}
\expandafter\def\csname R@supcon_lab_cluster50_f0.1_e100:lp5_train:pm\endcsname{83.0\,$\pm$\,2.9}
\expandafter\def\csname R@supcon_lab_cluster50_f0.1_e100:seen_cdnv\endcsname{0.16}
\expandafter\def\csname R@supcon_lab_cluster50_f0.1_e100:seen_cdnv:n\endcsname{3}
\expandafter\def\csname R@supcon_lab_cluster50_f0.1_e100:seen_cdnv:pm\endcsname{0.16\,$\pm$\,0.02}
\expandafter\def\csname R@supcon_lab_cluster50_f0.1_e100:test_cdnv\endcsname{0.69}
\expandafter\def\csname R@supcon_lab_cluster50_f0.1_e100:test_cdnv:n\endcsname{3}
\expandafter\def\csname R@supcon_lab_cluster50_f0.1_e100:test_cdnv:pm\endcsname{0.69\,$\pm$\,0.05}
\expandafter\def\csname R@supcon_lab_cluster50_f0.1_e100:time\endcsname{12}
\expandafter\def\csname R@supcon_lab_f0.01_e100:cdnv_lab\endcsname{1.08}
\expandafter\def\csname R@supcon_lab_f0.01_e100:cdnv_lab:n\endcsname{1}
\expandafter\def\csname R@supcon_lab_f0.01_e100:cdnv_lab:pm\endcsname{1.08}
\expandafter\def\csname R@supcon_lab_f0.01_e100:cdnv_rest\endcsname{1.45}
\expandafter\def\csname R@supcon_lab_f0.01_e100:cdnv_rest:n\endcsname{1}
\expandafter\def\csname R@supcon_lab_f0.01_e100:cdnv_rest:pm\endcsname{1.45}
\expandafter\def\csname R@supcon_lab_f0.01_e100:cdnv_test\endcsname{1.46}
\expandafter\def\csname R@supcon_lab_f0.01_e100:cdnv_test:n\endcsname{1}
\expandafter\def\csname R@supcon_lab_f0.01_e100:cdnv_test:pm\endcsname{1.46}
\expandafter\def\csname R@supcon_lab_f0.01_e100:cka_hist\endcsname{0.19}
\expandafter\def\csname R@supcon_lab_f0.01_e100:cka_hist:n\endcsname{1}
\expandafter\def\csname R@supcon_lab_f0.01_e100:cka_hist:pm\endcsname{0.19}
\expandafter\def\csname R@supcon_lab_f0.01_e100:cka_label\endcsname{0.38}
\expandafter\def\csname R@supcon_lab_f0.01_e100:cka_label:n\endcsname{1}
\expandafter\def\csname R@supcon_lab_f0.01_e100:cka_label:pm\endcsname{0.38}
\expandafter\def\csname R@supcon_lab_f0.01_e100:ft\endcsname{54.5}
\expandafter\def\csname R@supcon_lab_f0.01_e100:ft:n\endcsname{1}
\expandafter\def\csname R@supcon_lab_f0.01_e100:ft:pm\endcsname{54.5}
\expandafter\def\csname R@supcon_lab_f0.01_e100:heldout_cdnv\endcsname{1.46}
\expandafter\def\csname R@supcon_lab_f0.01_e100:heldout_cdnv:n\endcsname{1}
\expandafter\def\csname R@supcon_lab_f0.01_e100:heldout_cdnv:pm\endcsname{1.46}
\expandafter\def\csname R@supcon_lab_f0.01_e100:knn\endcsname{61.4}
\expandafter\def\csname R@supcon_lab_f0.01_e100:knn:n\endcsname{1}
\expandafter\def\csname R@supcon_lab_f0.01_e100:knn:pm\endcsname{61.4}
\expandafter\def\csname R@supcon_lab_f0.01_e100:linear_acc_gray\endcsname{66.4}
\expandafter\def\csname R@supcon_lab_f0.01_e100:linear_acc_gray:n\endcsname{1}
\expandafter\def\csname R@supcon_lab_f0.01_e100:linear_acc_gray:pm\endcsname{66.4}
\expandafter\def\csname R@supcon_lab_f0.01_e100:lp5\endcsname{56.2}
\expandafter\def\csname R@supcon_lab_f0.01_e100:lp50\endcsname{69.3}
\expandafter\def\csname R@supcon_lab_f0.01_e100:lp50:n\endcsname{1}
\expandafter\def\csname R@supcon_lab_f0.01_e100:lp50:pm\endcsname{69.3}
\expandafter\def\csname R@supcon_lab_f0.01_e100:lp5:n\endcsname{1}
\expandafter\def\csname R@supcon_lab_f0.01_e100:lp5:pm\endcsname{56.2}
\expandafter\def\csname R@supcon_lab_f0.01_e100:lp5_train\endcsname{69.5}
\expandafter\def\csname R@supcon_lab_f0.01_e100:lp5_train:n\endcsname{1}
\expandafter\def\csname R@supcon_lab_f0.01_e100:lp5_train:pm\endcsname{69.5}
\expandafter\def\csname R@supcon_lab_f0.01_e100:seen_cdnv\endcsname{0.10}
\expandafter\def\csname R@supcon_lab_f0.01_e100:seen_cdnv:n\endcsname{1}
\expandafter\def\csname R@supcon_lab_f0.01_e100:seen_cdnv:pm\endcsname{0.10}
\expandafter\def\csname R@supcon_lab_f0.01_e100:test_cdnv\endcsname{1.46}
\expandafter\def\csname R@supcon_lab_f0.01_e100:test_cdnv:n\endcsname{1}
\expandafter\def\csname R@supcon_lab_f0.01_e100:test_cdnv:pm\endcsname{1.46}
\expandafter\def\csname R@supcon_lab_f0.01_e100:time\endcsname{14}
\expandafter\def\csname R@supcon_lab_f0.01_e25:cdnv_lab\endcsname{1.13}
\expandafter\def\csname R@supcon_lab_f0.01_e25:cdnv_lab:n\endcsname{1}
\expandafter\def\csname R@supcon_lab_f0.01_e25:cdnv_lab:pm\endcsname{1.13}
\expandafter\def\csname R@supcon_lab_f0.01_e25:cdnv_rest\endcsname{1.55}
\expandafter\def\csname R@supcon_lab_f0.01_e25:cdnv_rest:n\endcsname{1}
\expandafter\def\csname R@supcon_lab_f0.01_e25:cdnv_rest:pm\endcsname{1.55}
\expandafter\def\csname R@supcon_lab_f0.01_e25:cdnv_test\endcsname{1.59}
\expandafter\def\csname R@supcon_lab_f0.01_e25:cdnv_test:n\endcsname{1}
\expandafter\def\csname R@supcon_lab_f0.01_e25:cdnv_test:pm\endcsname{1.59}
\expandafter\def\csname R@supcon_lab_f0.01_e25:cka_hist\endcsname{0.22}
\expandafter\def\csname R@supcon_lab_f0.01_e25:cka_hist:n\endcsname{1}
\expandafter\def\csname R@supcon_lab_f0.01_e25:cka_hist:pm\endcsname{0.22}
\expandafter\def\csname R@supcon_lab_f0.01_e25:cka_label\endcsname{0.37}
\expandafter\def\csname R@supcon_lab_f0.01_e25:cka_label:n\endcsname{1}
\expandafter\def\csname R@supcon_lab_f0.01_e25:cka_label:pm\endcsname{0.37}
\expandafter\def\csname R@supcon_lab_f0.01_e25:ft\endcsname{55.8}
\expandafter\def\csname R@supcon_lab_f0.01_e25:ft:n\endcsname{1}
\expandafter\def\csname R@supcon_lab_f0.01_e25:ft:pm\endcsname{55.8}
\expandafter\def\csname R@supcon_lab_f0.01_e25:heldout_cdnv\endcsname{1.55}
\expandafter\def\csname R@supcon_lab_f0.01_e25:heldout_cdnv:n\endcsname{1}
\expandafter\def\csname R@supcon_lab_f0.01_e25:heldout_cdnv:pm\endcsname{1.55}
\expandafter\def\csname R@supcon_lab_f0.01_e25:knn\endcsname{62.4}
\expandafter\def\csname R@supcon_lab_f0.01_e25:knn:n\endcsname{1}
\expandafter\def\csname R@supcon_lab_f0.01_e25:knn:pm\endcsname{62.4}
\expandafter\def\csname R@supcon_lab_f0.01_e25:linear_acc_gray\endcsname{66.1}
\expandafter\def\csname R@supcon_lab_f0.01_e25:linear_acc_gray:n\endcsname{1}
\expandafter\def\csname R@supcon_lab_f0.01_e25:linear_acc_gray:pm\endcsname{66.1}
\expandafter\def\csname R@supcon_lab_f0.01_e25:lp5\endcsname{55.9}
\expandafter\def\csname R@supcon_lab_f0.01_e25:lp50\endcsname{69.5}
\expandafter\def\csname R@supcon_lab_f0.01_e25:lp50:n\endcsname{1}
\expandafter\def\csname R@supcon_lab_f0.01_e25:lp50:pm\endcsname{69.5}
\expandafter\def\csname R@supcon_lab_f0.01_e25:lp5:n\endcsname{1}
\expandafter\def\csname R@supcon_lab_f0.01_e25:lp5:pm\endcsname{55.9}
\expandafter\def\csname R@supcon_lab_f0.01_e25:lp5_train\endcsname{79.1}
\expandafter\def\csname R@supcon_lab_f0.01_e25:lp5_train:n\endcsname{1}
\expandafter\def\csname R@supcon_lab_f0.01_e25:lp5_train:pm\endcsname{79.1}
\expandafter\def\csname R@supcon_lab_f0.01_e25:seen_cdnv\endcsname{0.14}
\expandafter\def\csname R@supcon_lab_f0.01_e25:seen_cdnv:n\endcsname{1}
\expandafter\def\csname R@supcon_lab_f0.01_e25:seen_cdnv:pm\endcsname{0.14}
\expandafter\def\csname R@supcon_lab_f0.01_e25:test_cdnv\endcsname{1.59}
\expandafter\def\csname R@supcon_lab_f0.01_e25:test_cdnv:n\endcsname{1}
\expandafter\def\csname R@supcon_lab_f0.01_e25:test_cdnv:pm\endcsname{1.59}
\expandafter\def\csname R@supcon_lab_f0.01_e25:time\endcsname{7}
\expandafter\def\csname R@supcon_lab_f0.01_e400:cdnv_lab\endcsname{1.38}
\expandafter\def\csname R@supcon_lab_f0.01_e400:cdnv_lab:n\endcsname{1}
\expandafter\def\csname R@supcon_lab_f0.01_e400:cdnv_lab:pm\endcsname{1.38}
\expandafter\def\csname R@supcon_lab_f0.01_e400:cdnv_rest\endcsname{1.96}
\expandafter\def\csname R@supcon_lab_f0.01_e400:cdnv_rest:n\endcsname{1}
\expandafter\def\csname R@supcon_lab_f0.01_e400:cdnv_rest:pm\endcsname{1.96}
\expandafter\def\csname R@supcon_lab_f0.01_e400:cdnv_test\endcsname{1.95}
\expandafter\def\csname R@supcon_lab_f0.01_e400:cdnv_test:n\endcsname{1}
\expandafter\def\csname R@supcon_lab_f0.01_e400:cdnv_test:pm\endcsname{1.95}
\expandafter\def\csname R@supcon_lab_f0.01_e400:cka_hist\endcsname{0.19}
\expandafter\def\csname R@supcon_lab_f0.01_e400:cka_hist:n\endcsname{1}
\expandafter\def\csname R@supcon_lab_f0.01_e400:cka_hist:pm\endcsname{0.19}
\expandafter\def\csname R@supcon_lab_f0.01_e400:cka_label\endcsname{0.38}
\expandafter\def\csname R@supcon_lab_f0.01_e400:cka_label:n\endcsname{1}
\expandafter\def\csname R@supcon_lab_f0.01_e400:cka_label:pm\endcsname{0.38}
\expandafter\def\csname R@supcon_lab_f0.01_e400:ft\endcsname{54.2}
\expandafter\def\csname R@supcon_lab_f0.01_e400:ft:n\endcsname{1}
\expandafter\def\csname R@supcon_lab_f0.01_e400:ft:pm\endcsname{54.2}
\expandafter\def\csname R@supcon_lab_f0.01_e400:heldout_cdnv\endcsname{1.96}
\expandafter\def\csname R@supcon_lab_f0.01_e400:heldout_cdnv:n\endcsname{1}
\expandafter\def\csname R@supcon_lab_f0.01_e400:heldout_cdnv:pm\endcsname{1.96}
\expandafter\def\csname R@supcon_lab_f0.01_e400:knn\endcsname{62.0}
\expandafter\def\csname R@supcon_lab_f0.01_e400:knn:n\endcsname{1}
\expandafter\def\csname R@supcon_lab_f0.01_e400:knn:pm\endcsname{62.0}
\expandafter\def\csname R@supcon_lab_f0.01_e400:linear_acc_gray\endcsname{67.8}
\expandafter\def\csname R@supcon_lab_f0.01_e400:linear_acc_gray:n\endcsname{1}
\expandafter\def\csname R@supcon_lab_f0.01_e400:linear_acc_gray:pm\endcsname{67.8}
\expandafter\def\csname R@supcon_lab_f0.01_e400:lp5\endcsname{56.4}
\expandafter\def\csname R@supcon_lab_f0.01_e400:lp50\endcsname{70.2}
\expandafter\def\csname R@supcon_lab_f0.01_e400:lp50:n\endcsname{1}
\expandafter\def\csname R@supcon_lab_f0.01_e400:lp50:pm\endcsname{70.2}
\expandafter\def\csname R@supcon_lab_f0.01_e400:lp5:n\endcsname{1}
\expandafter\def\csname R@supcon_lab_f0.01_e400:lp5:pm\endcsname{56.4}
\expandafter\def\csname R@supcon_lab_f0.01_e400:lp5_train\endcsname{83.1}
\expandafter\def\csname R@supcon_lab_f0.01_e400:lp5_train:n\endcsname{1}
\expandafter\def\csname R@supcon_lab_f0.01_e400:lp5_train:pm\endcsname{83.1}
\expandafter\def\csname R@supcon_lab_f0.01_e400:seen_cdnv\endcsname{0.15}
\expandafter\def\csname R@supcon_lab_f0.01_e400:seen_cdnv:n\endcsname{1}
\expandafter\def\csname R@supcon_lab_f0.01_e400:seen_cdnv:pm\endcsname{0.15}
\expandafter\def\csname R@supcon_lab_f0.01_e400:test_cdnv\endcsname{1.95}
\expandafter\def\csname R@supcon_lab_f0.01_e400:test_cdnv:n\endcsname{1}
\expandafter\def\csname R@supcon_lab_f0.01_e400:test_cdnv:pm\endcsname{1.95}
\expandafter\def\csname R@supcon_lab_f0.01_e400:time\endcsname{101}
\expandafter\def\csname R@supcon_lab_f0.05_e100:cdnv_lab\endcsname{0.35}
\expandafter\def\csname R@supcon_lab_f0.05_e100:cdnv_lab:n\endcsname{1}
\expandafter\def\csname R@supcon_lab_f0.05_e100:cdnv_lab:pm\endcsname{0.35}
\expandafter\def\csname R@supcon_lab_f0.05_e100:cdnv_rest\endcsname{0.69}
\expandafter\def\csname R@supcon_lab_f0.05_e100:cdnv_rest:n\endcsname{1}
\expandafter\def\csname R@supcon_lab_f0.05_e100:cdnv_rest:pm\endcsname{0.69}
\expandafter\def\csname R@supcon_lab_f0.05_e100:cdnv_test\endcsname{0.69}
\expandafter\def\csname R@supcon_lab_f0.05_e100:cdnv_test:n\endcsname{1}
\expandafter\def\csname R@supcon_lab_f0.05_e100:cdnv_test:pm\endcsname{0.69}
\expandafter\def\csname R@supcon_lab_f0.05_e100:cka_hist\endcsname{0.17}
\expandafter\def\csname R@supcon_lab_f0.05_e100:cka_hist:n\endcsname{1}
\expandafter\def\csname R@supcon_lab_f0.05_e100:cka_hist:pm\endcsname{0.17}
\expandafter\def\csname R@supcon_lab_f0.05_e100:cka_label\endcsname{0.55}
\expandafter\def\csname R@supcon_lab_f0.05_e100:cka_label:n\endcsname{1}
\expandafter\def\csname R@supcon_lab_f0.05_e100:cka_label:pm\endcsname{0.55}
\expandafter\def\csname R@supcon_lab_f0.05_e100:ft\endcsname{76.7}
\expandafter\def\csname R@supcon_lab_f0.05_e100:ft:n\endcsname{1}
\expandafter\def\csname R@supcon_lab_f0.05_e100:ft:pm\endcsname{76.7}
\expandafter\def\csname R@supcon_lab_f0.05_e100:heldout_cdnv\endcsname{0.69}
\expandafter\def\csname R@supcon_lab_f0.05_e100:heldout_cdnv:n\endcsname{1}
\expandafter\def\csname R@supcon_lab_f0.05_e100:heldout_cdnv:pm\endcsname{0.69}
\expandafter\def\csname R@supcon_lab_f0.05_e100:knn\endcsname{77.4}
\expandafter\def\csname R@supcon_lab_f0.05_e100:knn:n\endcsname{1}
\expandafter\def\csname R@supcon_lab_f0.05_e100:knn:pm\endcsname{77.4}
\expandafter\def\csname R@supcon_lab_f0.05_e100:linear_acc_gray\endcsname{77.6}
\expandafter\def\csname R@supcon_lab_f0.05_e100:linear_acc_gray:n\endcsname{1}
\expandafter\def\csname R@supcon_lab_f0.05_e100:linear_acc_gray:pm\endcsname{77.6}
\expandafter\def\csname R@supcon_lab_f0.05_e100:lp5\endcsname{75.7}
\expandafter\def\csname R@supcon_lab_f0.05_e100:lp50\endcsname{80.0}
\expandafter\def\csname R@supcon_lab_f0.05_e100:lp50:n\endcsname{1}
\expandafter\def\csname R@supcon_lab_f0.05_e100:lp50:pm\endcsname{80.0}
\expandafter\def\csname R@supcon_lab_f0.05_e100:lp5:n\endcsname{1}
\expandafter\def\csname R@supcon_lab_f0.05_e100:lp5:pm\endcsname{75.7}
\expandafter\def\csname R@supcon_lab_f0.05_e100:lp5_train\endcsname{93.8}
\expandafter\def\csname R@supcon_lab_f0.05_e100:lp5_train:n\endcsname{1}
\expandafter\def\csname R@supcon_lab_f0.05_e100:lp5_train:pm\endcsname{93.8}
\expandafter\def\csname R@supcon_lab_f0.05_e100:seen_cdnv\endcsname{0.16}
\expandafter\def\csname R@supcon_lab_f0.05_e100:seen_cdnv:n\endcsname{1}
\expandafter\def\csname R@supcon_lab_f0.05_e100:seen_cdnv:pm\endcsname{0.16}
\expandafter\def\csname R@supcon_lab_f0.05_e100:test_cdnv\endcsname{0.69}
\expandafter\def\csname R@supcon_lab_f0.05_e100:test_cdnv:n\endcsname{1}
\expandafter\def\csname R@supcon_lab_f0.05_e100:test_cdnv:pm\endcsname{0.69}
\expandafter\def\csname R@supcon_lab_f0.05_e100:time\endcsname{12}
\expandafter\def\csname R@supcon_lab_f0.05_e25:cdnv_lab\endcsname{0.35}
\expandafter\def\csname R@supcon_lab_f0.05_e25:cdnv_lab:n\endcsname{1}
\expandafter\def\csname R@supcon_lab_f0.05_e25:cdnv_lab:pm\endcsname{0.35}
\expandafter\def\csname R@supcon_lab_f0.05_e25:cdnv_rest\endcsname{0.64}
\expandafter\def\csname R@supcon_lab_f0.05_e25:cdnv_rest:n\endcsname{1}
\expandafter\def\csname R@supcon_lab_f0.05_e25:cdnv_rest:pm\endcsname{0.64}
\expandafter\def\csname R@supcon_lab_f0.05_e25:cdnv_test\endcsname{0.65}
\expandafter\def\csname R@supcon_lab_f0.05_e25:cdnv_test:n\endcsname{1}
\expandafter\def\csname R@supcon_lab_f0.05_e25:cdnv_test:pm\endcsname{0.65}
\expandafter\def\csname R@supcon_lab_f0.05_e25:cka_hist\endcsname{0.19}
\expandafter\def\csname R@supcon_lab_f0.05_e25:cka_hist:n\endcsname{1}
\expandafter\def\csname R@supcon_lab_f0.05_e25:cka_hist:pm\endcsname{0.19}
\expandafter\def\csname R@supcon_lab_f0.05_e25:cka_label\endcsname{0.53}
\expandafter\def\csname R@supcon_lab_f0.05_e25:cka_label:n\endcsname{1}
\expandafter\def\csname R@supcon_lab_f0.05_e25:cka_label:pm\endcsname{0.53}
\expandafter\def\csname R@supcon_lab_f0.05_e25:ft\endcsname{76.2}
\expandafter\def\csname R@supcon_lab_f0.05_e25:ft:n\endcsname{1}
\expandafter\def\csname R@supcon_lab_f0.05_e25:ft:pm\endcsname{76.2}
\expandafter\def\csname R@supcon_lab_f0.05_e25:heldout_cdnv\endcsname{0.64}
\expandafter\def\csname R@supcon_lab_f0.05_e25:heldout_cdnv:n\endcsname{1}
\expandafter\def\csname R@supcon_lab_f0.05_e25:heldout_cdnv:pm\endcsname{0.64}
\expandafter\def\csname R@supcon_lab_f0.05_e25:knn\endcsname{76.5}
\expandafter\def\csname R@supcon_lab_f0.05_e25:knn:n\endcsname{1}
\expandafter\def\csname R@supcon_lab_f0.05_e25:knn:pm\endcsname{76.5}
\expandafter\def\csname R@supcon_lab_f0.05_e25:linear_acc_gray\endcsname{77.3}
\expandafter\def\csname R@supcon_lab_f0.05_e25:linear_acc_gray:n\endcsname{1}
\expandafter\def\csname R@supcon_lab_f0.05_e25:linear_acc_gray:pm\endcsname{77.3}
\expandafter\def\csname R@supcon_lab_f0.05_e25:lp5\endcsname{75.3}
\expandafter\def\csname R@supcon_lab_f0.05_e25:lp50\endcsname{80.0}
\expandafter\def\csname R@supcon_lab_f0.05_e25:lp50:n\endcsname{1}
\expandafter\def\csname R@supcon_lab_f0.05_e25:lp50:pm\endcsname{80.0}
\expandafter\def\csname R@supcon_lab_f0.05_e25:lp5:n\endcsname{1}
\expandafter\def\csname R@supcon_lab_f0.05_e25:lp5:pm\endcsname{75.3}
\expandafter\def\csname R@supcon_lab_f0.05_e25:lp5_train\endcsname{92.9}
\expandafter\def\csname R@supcon_lab_f0.05_e25:lp5_train:n\endcsname{1}
\expandafter\def\csname R@supcon_lab_f0.05_e25:lp5_train:pm\endcsname{92.9}
\expandafter\def\csname R@supcon_lab_f0.05_e25:seen_cdnv\endcsname{0.19}
\expandafter\def\csname R@supcon_lab_f0.05_e25:seen_cdnv:n\endcsname{1}
\expandafter\def\csname R@supcon_lab_f0.05_e25:seen_cdnv:pm\endcsname{0.19}
\expandafter\def\csname R@supcon_lab_f0.05_e25:test_cdnv\endcsname{0.65}
\expandafter\def\csname R@supcon_lab_f0.05_e25:test_cdnv:n\endcsname{1}
\expandafter\def\csname R@supcon_lab_f0.05_e25:test_cdnv:pm\endcsname{0.65}
\expandafter\def\csname R@supcon_lab_f0.05_e25:time\endcsname{7}
\expandafter\def\csname R@supcon_lab_f0.05_e400:cdnv_lab\endcsname{0.55}
\expandafter\def\csname R@supcon_lab_f0.05_e400:cdnv_lab:n\endcsname{1}
\expandafter\def\csname R@supcon_lab_f0.05_e400:cdnv_lab:pm\endcsname{0.55}
\expandafter\def\csname R@supcon_lab_f0.05_e400:cdnv_rest\endcsname{1.07}
\expandafter\def\csname R@supcon_lab_f0.05_e400:cdnv_rest:n\endcsname{1}
\expandafter\def\csname R@supcon_lab_f0.05_e400:cdnv_rest:pm\endcsname{1.07}
\expandafter\def\csname R@supcon_lab_f0.05_e400:cdnv_test\endcsname{1.08}
\expandafter\def\csname R@supcon_lab_f0.05_e400:cdnv_test:n\endcsname{1}
\expandafter\def\csname R@supcon_lab_f0.05_e400:cdnv_test:pm\endcsname{1.08}
\expandafter\def\csname R@supcon_lab_f0.05_e400:cka_hist\endcsname{0.17}
\expandafter\def\csname R@supcon_lab_f0.05_e400:cka_hist:n\endcsname{1}
\expandafter\def\csname R@supcon_lab_f0.05_e400:cka_hist:pm\endcsname{0.17}
\expandafter\def\csname R@supcon_lab_f0.05_e400:cka_label\endcsname{0.54}
\expandafter\def\csname R@supcon_lab_f0.05_e400:cka_label:n\endcsname{1}
\expandafter\def\csname R@supcon_lab_f0.05_e400:cka_label:pm\endcsname{0.54}
\expandafter\def\csname R@supcon_lab_f0.05_e400:ft\endcsname{75.5}
\expandafter\def\csname R@supcon_lab_f0.05_e400:ft:n\endcsname{1}
\expandafter\def\csname R@supcon_lab_f0.05_e400:ft:pm\endcsname{75.5}
\expandafter\def\csname R@supcon_lab_f0.05_e400:heldout_cdnv\endcsname{1.07}
\expandafter\def\csname R@supcon_lab_f0.05_e400:heldout_cdnv:n\endcsname{1}
\expandafter\def\csname R@supcon_lab_f0.05_e400:heldout_cdnv:pm\endcsname{1.07}
\expandafter\def\csname R@supcon_lab_f0.05_e400:knn\endcsname{77.2}
\expandafter\def\csname R@supcon_lab_f0.05_e400:knn:n\endcsname{1}
\expandafter\def\csname R@supcon_lab_f0.05_e400:knn:pm\endcsname{77.2}
\expandafter\def\csname R@supcon_lab_f0.05_e400:linear_acc_gray\endcsname{78.4}
\expandafter\def\csname R@supcon_lab_f0.05_e400:linear_acc_gray:n\endcsname{1}
\expandafter\def\csname R@supcon_lab_f0.05_e400:linear_acc_gray:pm\endcsname{78.4}
\expandafter\def\csname R@supcon_lab_f0.05_e400:lp5\endcsname{75.2}
\expandafter\def\csname R@supcon_lab_f0.05_e400:lp50\endcsname{80.1}
\expandafter\def\csname R@supcon_lab_f0.05_e400:lp50:n\endcsname{1}
\expandafter\def\csname R@supcon_lab_f0.05_e400:lp50:pm\endcsname{80.1}
\expandafter\def\csname R@supcon_lab_f0.05_e400:lp5:n\endcsname{1}
\expandafter\def\csname R@supcon_lab_f0.05_e400:lp5:pm\endcsname{75.2}
\expandafter\def\csname R@supcon_lab_f0.05_e400:lp5_train\endcsname{95.4}
\expandafter\def\csname R@supcon_lab_f0.05_e400:lp5_train:n\endcsname{1}
\expandafter\def\csname R@supcon_lab_f0.05_e400:lp5_train:pm\endcsname{95.4}
\expandafter\def\csname R@supcon_lab_f0.05_e400:seen_cdnv\endcsname{0.28}
\expandafter\def\csname R@supcon_lab_f0.05_e400:seen_cdnv:n\endcsname{1}
\expandafter\def\csname R@supcon_lab_f0.05_e400:seen_cdnv:pm\endcsname{0.28}
\expandafter\def\csname R@supcon_lab_f0.05_e400:test_cdnv\endcsname{1.08}
\expandafter\def\csname R@supcon_lab_f0.05_e400:test_cdnv:n\endcsname{1}
\expandafter\def\csname R@supcon_lab_f0.05_e400:test_cdnv:pm\endcsname{1.08}
\expandafter\def\csname R@supcon_lab_f0.05_e400:time\endcsname{101}
\expandafter\def\csname R@supcon_lab_f0.1_e1000:cdnv_lab\endcsname{0.42}
\expandafter\def\csname R@supcon_lab_f0.1_e1000:cdnv_lab:n\endcsname{3}
\expandafter\def\csname R@supcon_lab_f0.1_e1000:cdnv_lab:pm\endcsname{0.42\,$\pm$\,0.02}
\expandafter\def\csname R@supcon_lab_f0.1_e1000:cdnv_rest\endcsname{1.00}
\expandafter\def\csname R@supcon_lab_f0.1_e1000:cdnv_rest:n\endcsname{3}
\expandafter\def\csname R@supcon_lab_f0.1_e1000:cdnv_rest:pm\endcsname{1.00\,$\pm$\,0.04}
\expandafter\def\csname R@supcon_lab_f0.1_e1000:cdnv_test\endcsname{1.02}
\expandafter\def\csname R@supcon_lab_f0.1_e1000:cdnv_test:n\endcsname{3}
\expandafter\def\csname R@supcon_lab_f0.1_e1000:cdnv_test:pm\endcsname{1.02\,$\pm$\,0.04}
\expandafter\def\csname R@supcon_lab_f0.1_e1000:cka_hist\endcsname{0.16}
\expandafter\def\csname R@supcon_lab_f0.1_e1000:cka_hist:n\endcsname{3}
\expandafter\def\csname R@supcon_lab_f0.1_e1000:cka_hist:pm\endcsname{0.16\,$\pm$\,0.00}
\expandafter\def\csname R@supcon_lab_f0.1_e1000:cka_label\endcsname{0.58}
\expandafter\def\csname R@supcon_lab_f0.1_e1000:cka_label:n\endcsname{3}
\expandafter\def\csname R@supcon_lab_f0.1_e1000:cka_label:pm\endcsname{0.58\,$\pm$\,0.00}
\expandafter\def\csname R@supcon_lab_f0.1_e1000:ft\endcsname{82.2}
\expandafter\def\csname R@supcon_lab_f0.1_e1000:ft:n\endcsname{3}
\expandafter\def\csname R@supcon_lab_f0.1_e1000:ft:pm\endcsname{82.2\,$\pm$\,0.2}
\expandafter\def\csname R@supcon_lab_f0.1_e1000:heldout_cdnv\endcsname{1.00}
\expandafter\def\csname R@supcon_lab_f0.1_e1000:heldout_cdnv:n\endcsname{3}
\expandafter\def\csname R@supcon_lab_f0.1_e1000:heldout_cdnv:pm\endcsname{1.00\,$\pm$\,0.04}
\expandafter\def\csname R@supcon_lab_f0.1_e1000:knn\endcsname{82.0}
\expandafter\def\csname R@supcon_lab_f0.1_e1000:knn:n\endcsname{3}
\expandafter\def\csname R@supcon_lab_f0.1_e1000:knn:pm\endcsname{82.0\,$\pm$\,0.3}
\expandafter\def\csname R@supcon_lab_f0.1_e1000:linear_acc_gray\endcsname{81.9}
\expandafter\def\csname R@supcon_lab_f0.1_e1000:linear_acc_gray:n\endcsname{3}
\expandafter\def\csname R@supcon_lab_f0.1_e1000:linear_acc_gray:pm\endcsname{81.9\,$\pm$\,0.3}
\expandafter\def\csname R@supcon_lab_f0.1_e1000:lp5\endcsname{80.9}
\expandafter\def\csname R@supcon_lab_f0.1_e1000:lp50\endcsname{83.9}
\expandafter\def\csname R@supcon_lab_f0.1_e1000:lp50:n\endcsname{3}
\expandafter\def\csname R@supcon_lab_f0.1_e1000:lp50:pm\endcsname{83.9\,$\pm$\,0.2}
\expandafter\def\csname R@supcon_lab_f0.1_e1000:lp5:n\endcsname{3}
\expandafter\def\csname R@supcon_lab_f0.1_e1000:lp5:pm\endcsname{80.9\,$\pm$\,0.3}
\expandafter\def\csname R@supcon_lab_f0.1_e1000:lp5_train\endcsname{100.0}
\expandafter\def\csname R@supcon_lab_f0.1_e1000:lp5_train:n\endcsname{3}
\expandafter\def\csname R@supcon_lab_f0.1_e1000:lp5_train:pm\endcsname{100.0\,$\pm$\,0.0}
\expandafter\def\csname R@supcon_lab_f0.1_e1000:seen_cdnv\endcsname{0.42}
\expandafter\def\csname R@supcon_lab_f0.1_e1000:seen_cdnv:n\endcsname{3}
\expandafter\def\csname R@supcon_lab_f0.1_e1000:seen_cdnv:pm\endcsname{0.42\,$\pm$\,0.02}
\expandafter\def\csname R@supcon_lab_f0.1_e1000:test_cdnv\endcsname{1.02}
\expandafter\def\csname R@supcon_lab_f0.1_e1000:test_cdnv:n\endcsname{3}
\expandafter\def\csname R@supcon_lab_f0.1_e1000:test_cdnv:pm\endcsname{1.02\,$\pm$\,0.04}
\expandafter\def\csname R@supcon_lab_f0.1_e1000:time\endcsname{250}
\expandafter\def\csname R@supcon_lab_f0.1_e100:cdnv_lab\endcsname{0.17}
\expandafter\def\csname R@supcon_lab_f0.1_e100:cdnv_lab:n\endcsname{5}
\expandafter\def\csname R@supcon_lab_f0.1_e100:cdnv_lab:pm\endcsname{0.17\,$\pm$\,0.00}
\expandafter\def\csname R@supcon_lab_f0.1_e100:cdnv_rest\endcsname{0.52}
\expandafter\def\csname R@supcon_lab_f0.1_e100:cdnv_rest:n\endcsname{5}
\expandafter\def\csname R@supcon_lab_f0.1_e100:cdnv_rest:pm\endcsname{0.52\,$\pm$\,0.01}
\expandafter\def\csname R@supcon_lab_f0.1_e100:cdnv_test\endcsname{0.52}
\expandafter\def\csname R@supcon_lab_f0.1_e100:cdnv_test:n\endcsname{5}
\expandafter\def\csname R@supcon_lab_f0.1_e100:cdnv_test:pm\endcsname{0.52\,$\pm$\,0.01}
\expandafter\def\csname R@supcon_lab_f0.1_e100:cka_hist\endcsname{0.15}
\expandafter\def\csname R@supcon_lab_f0.1_e100:cka_hist:n\endcsname{5}
\expandafter\def\csname R@supcon_lab_f0.1_e100:cka_hist:pm\endcsname{0.15\,$\pm$\,0.00}
\expandafter\def\csname R@supcon_lab_f0.1_e100:cka_label\endcsname{0.60}
\expandafter\def\csname R@supcon_lab_f0.1_e100:cka_label:n\endcsname{5}
\expandafter\def\csname R@supcon_lab_f0.1_e100:cka_label:pm\endcsname{0.60\,$\pm$\,0.00}
\expandafter\def\csname R@supcon_lab_f0.1_e100:ft\endcsname{82.4}
\expandafter\def\csname R@supcon_lab_f0.1_e100:ft:n\endcsname{5}
\expandafter\def\csname R@supcon_lab_f0.1_e100:ft:pm\endcsname{82.4\,$\pm$\,0.2}
\expandafter\def\csname R@supcon_lab_f0.1_e100:fto\endcsname{86.8}
\expandafter\def\csname R@supcon_lab_f0.1_e100:fto0\endcsname{87.1}
\expandafter\def\csname R@supcon_lab_f0.1_e100:fto0:n\endcsname{1}
\expandafter\def\csname R@supcon_lab_f0.1_e100:fto0:pm\endcsname{87.1}
\expandafter\def\csname R@supcon_lab_f0.1_e100:fto:n\endcsname{4}
\expandafter\def\csname R@supcon_lab_f0.1_e100:fto:pm\endcsname{86.8\,$\pm$\,0.2}
\expandafter\def\csname R@supcon_lab_f0.1_e100:fts\endcsname{86.0}
\expandafter\def\csname R@supcon_lab_f0.1_e100:fts:n\endcsname{5}
\expandafter\def\csname R@supcon_lab_f0.1_e100:fts:pm\endcsname{86.0\,$\pm$\,0.3}
\expandafter\def\csname R@supcon_lab_f0.1_e100:ftx\endcsname{86.0}
\expandafter\def\csname R@supcon_lab_f0.1_e100:ftx:n\endcsname{5}
\expandafter\def\csname R@supcon_lab_f0.1_e100:ftx:pm\endcsname{86.0\,$\pm$\,0.3}
\expandafter\def\csname R@supcon_lab_f0.1_e100:heldout_cdnv\endcsname{0.52}
\expandafter\def\csname R@supcon_lab_f0.1_e100:heldout_cdnv:n\endcsname{5}
\expandafter\def\csname R@supcon_lab_f0.1_e100:heldout_cdnv:pm\endcsname{0.52\,$\pm$\,0.01}
\expandafter\def\csname R@supcon_lab_f0.1_e100:knn\endcsname{82.2}
\expandafter\def\csname R@supcon_lab_f0.1_e100:knn:n\endcsname{5}
\expandafter\def\csname R@supcon_lab_f0.1_e100:knn:pm\endcsname{82.2\,$\pm$\,0.4}
\expandafter\def\csname R@supcon_lab_f0.1_e100:linear_acc_gray\endcsname{81.4}
\expandafter\def\csname R@supcon_lab_f0.1_e100:linear_acc_gray:n\endcsname{5}
\expandafter\def\csname R@supcon_lab_f0.1_e100:linear_acc_gray:pm\endcsname{81.4\,$\pm$\,0.1}
\expandafter\def\csname R@supcon_lab_f0.1_e100:lp5\endcsname{81.5}
\expandafter\def\csname R@supcon_lab_f0.1_e100:lp50\endcsname{84.1}
\expandafter\def\csname R@supcon_lab_f0.1_e100:lp50:n\endcsname{5}
\expandafter\def\csname R@supcon_lab_f0.1_e100:lp50:pm\endcsname{84.1\,$\pm$\,0.3}
\expandafter\def\csname R@supcon_lab_f0.1_e100:lp5:n\endcsname{5}
\expandafter\def\csname R@supcon_lab_f0.1_e100:lp5:pm\endcsname{81.5\,$\pm$\,0.5}
\expandafter\def\csname R@supcon_lab_f0.1_e100:lp5_train\endcsname{100.0}
\expandafter\def\csname R@supcon_lab_f0.1_e100:lp5_train:n\endcsname{5}
\expandafter\def\csname R@supcon_lab_f0.1_e100:lp5_train:pm\endcsname{100.0\,$\pm$\,0.0}
\expandafter\def\csname R@supcon_lab_f0.1_e100:lp5ho\endcsname{81.2}
\expandafter\def\csname R@supcon_lab_f0.1_e100:lp5ho:n\endcsname{3}
\expandafter\def\csname R@supcon_lab_f0.1_e100:lp5ho:pm\endcsname{81.2\,$\pm$\,0.3}
\expandafter\def\csname R@supcon_lab_f0.1_e100:seen_cdnv\endcsname{0.17}
\expandafter\def\csname R@supcon_lab_f0.1_e100:seen_cdnv:n\endcsname{5}
\expandafter\def\csname R@supcon_lab_f0.1_e100:seen_cdnv:pm\endcsname{0.17\,$\pm$\,0.00}
\expandafter\def\csname R@supcon_lab_f0.1_e100:test_cdnv\endcsname{0.52}
\expandafter\def\csname R@supcon_lab_f0.1_e100:test_cdnv:n\endcsname{5}
\expandafter\def\csname R@supcon_lab_f0.1_e100:test_cdnv:pm\endcsname{0.52\,$\pm$\,0.01}
\expandafter\def\csname R@supcon_lab_f0.1_e100:time\endcsname{12}
\expandafter\def\csname R@supcon_lab_f0.1_e10:cdnv_lab\endcsname{0.43}
\expandafter\def\csname R@supcon_lab_f0.1_e10:cdnv_lab:n\endcsname{3}
\expandafter\def\csname R@supcon_lab_f0.1_e10:cdnv_lab:pm\endcsname{0.43\,$\pm$\,0.02}
\expandafter\def\csname R@supcon_lab_f0.1_e10:cdnv_rest\endcsname{0.69}
\expandafter\def\csname R@supcon_lab_f0.1_e10:cdnv_rest:n\endcsname{3}
\expandafter\def\csname R@supcon_lab_f0.1_e10:cdnv_rest:pm\endcsname{0.69\,$\pm$\,0.03}
\expandafter\def\csname R@supcon_lab_f0.1_e10:cdnv_test\endcsname{0.70}
\expandafter\def\csname R@supcon_lab_f0.1_e10:cdnv_test:n\endcsname{3}
\expandafter\def\csname R@supcon_lab_f0.1_e10:cdnv_test:pm\endcsname{0.70\,$\pm$\,0.02}
\expandafter\def\csname R@supcon_lab_f0.1_e10:cka_hist\endcsname{0.22}
\expandafter\def\csname R@supcon_lab_f0.1_e10:cka_hist:n\endcsname{3}
\expandafter\def\csname R@supcon_lab_f0.1_e10:cka_hist:pm\endcsname{0.22\,$\pm$\,0.00}
\expandafter\def\csname R@supcon_lab_f0.1_e10:cka_label\endcsname{0.52}
\expandafter\def\csname R@supcon_lab_f0.1_e10:cka_label:n\endcsname{3}
\expandafter\def\csname R@supcon_lab_f0.1_e10:cka_label:pm\endcsname{0.52\,$\pm$\,0.01}
\expandafter\def\csname R@supcon_lab_f0.1_e10:heldout_cdnv\endcsname{0.69}
\expandafter\def\csname R@supcon_lab_f0.1_e10:heldout_cdnv:n\endcsname{3}
\expandafter\def\csname R@supcon_lab_f0.1_e10:heldout_cdnv:pm\endcsname{0.69\,$\pm$\,0.03}
\expandafter\def\csname R@supcon_lab_f0.1_e10:knn\endcsname{78.7}
\expandafter\def\csname R@supcon_lab_f0.1_e10:knn:n\endcsname{3}
\expandafter\def\csname R@supcon_lab_f0.1_e10:knn:pm\endcsname{78.7\,$\pm$\,0.3}
\expandafter\def\csname R@supcon_lab_f0.1_e10:linear_acc_gray\endcsname{77.4}
\expandafter\def\csname R@supcon_lab_f0.1_e10:linear_acc_gray:n\endcsname{3}
\expandafter\def\csname R@supcon_lab_f0.1_e10:linear_acc_gray:pm\endcsname{77.4\,$\pm$\,0.4}
\expandafter\def\csname R@supcon_lab_f0.1_e10:lp5\endcsname{77.8}
\expandafter\def\csname R@supcon_lab_f0.1_e10:lp50\endcsname{80.5}
\expandafter\def\csname R@supcon_lab_f0.1_e10:lp50:n\endcsname{3}
\expandafter\def\csname R@supcon_lab_f0.1_e10:lp50:pm\endcsname{80.5\,$\pm$\,0.4}
\expandafter\def\csname R@supcon_lab_f0.1_e10:lp5:n\endcsname{3}
\expandafter\def\csname R@supcon_lab_f0.1_e10:lp5:pm\endcsname{77.8\,$\pm$\,0.4}
\expandafter\def\csname R@supcon_lab_f0.1_e10:lp5_train\endcsname{97.0}
\expandafter\def\csname R@supcon_lab_f0.1_e10:lp5_train:n\endcsname{3}
\expandafter\def\csname R@supcon_lab_f0.1_e10:lp5_train:pm\endcsname{97.0\,$\pm$\,0.1}
\expandafter\def\csname R@supcon_lab_f0.1_e10:seen_cdnv\endcsname{0.43}
\expandafter\def\csname R@supcon_lab_f0.1_e10:seen_cdnv:n\endcsname{3}
\expandafter\def\csname R@supcon_lab_f0.1_e10:seen_cdnv:pm\endcsname{0.43\,$\pm$\,0.02}
\expandafter\def\csname R@supcon_lab_f0.1_e10:test_cdnv\endcsname{0.70}
\expandafter\def\csname R@supcon_lab_f0.1_e10:test_cdnv:n\endcsname{3}
\expandafter\def\csname R@supcon_lab_f0.1_e10:test_cdnv:pm\endcsname{0.70\,$\pm$\,0.02}
\expandafter\def\csname R@supcon_lab_f0.1_e10:time\endcsname{2}
\expandafter\def\csname R@supcon_lab_f0.1_e200:cdnv_lab\endcsname{0.23}
\expandafter\def\csname R@supcon_lab_f0.1_e200:cdnv_lab:n\endcsname{5}
\expandafter\def\csname R@supcon_lab_f0.1_e200:cdnv_lab:pm\endcsname{0.23\,$\pm$\,0.01}
\expandafter\def\csname R@supcon_lab_f0.1_e200:cdnv_ratio\endcsname{2.9}
\expandafter\def\csname R@supcon_lab_f0.1_e200:cdnv_rest\endcsname{0.67}
\expandafter\def\csname R@supcon_lab_f0.1_e200:cdnv_rest:n\endcsname{5}
\expandafter\def\csname R@supcon_lab_f0.1_e200:cdnv_rest:pm\endcsname{0.67\,$\pm$\,0.02}
\expandafter\def\csname R@supcon_lab_f0.1_e200:cdnv_test\endcsname{0.68}
\expandafter\def\csname R@supcon_lab_f0.1_e200:cdnv_test:n\endcsname{5}
\expandafter\def\csname R@supcon_lab_f0.1_e200:cdnv_test:pm\endcsname{0.68\,$\pm$\,0.02}
\expandafter\def\csname R@supcon_lab_f0.1_e200:cka_hist\endcsname{0.16}
\expandafter\def\csname R@supcon_lab_f0.1_e200:cka_hist:n\endcsname{5}
\expandafter\def\csname R@supcon_lab_f0.1_e200:cka_hist:pm\endcsname{0.16\,$\pm$\,0.00}
\expandafter\def\csname R@supcon_lab_f0.1_e200:cka_label\endcsname{0.61}
\expandafter\def\csname R@supcon_lab_f0.1_e200:cka_label:n\endcsname{5}
\expandafter\def\csname R@supcon_lab_f0.1_e200:cka_label:pm\endcsname{0.61\,$\pm$\,0.00}
\expandafter\def\csname R@supcon_lab_f0.1_e200:fm\endcsname{93.9}
\expandafter\def\csname R@supcon_lab_f0.1_e200:fm:n\endcsname{3}
\expandafter\def\csname R@supcon_lab_f0.1_e200:fm:pm\endcsname{93.9\,$\pm$\,0.2}
\expandafter\def\csname R@supcon_lab_f0.1_e200:ft\endcsname{82.5}
\expandafter\def\csname R@supcon_lab_f0.1_e200:ft:n\endcsname{5}
\expandafter\def\csname R@supcon_lab_f0.1_e200:ft:pm\endcsname{82.5\,$\pm$\,0.4}
\expandafter\def\csname R@supcon_lab_f0.1_e200:ftd\endcsname{82.3}
\expandafter\def\csname R@supcon_lab_f0.1_e200:ftd:n\endcsname{3}
\expandafter\def\csname R@supcon_lab_f0.1_e200:ftd:pm\endcsname{82.3\,$\pm$\,0.2}
\expandafter\def\csname R@supcon_lab_f0.1_e200:fto\endcsname{87.1}
\expandafter\def\csname R@supcon_lab_f0.1_e200:fto0\endcsname{87.3}
\expandafter\def\csname R@supcon_lab_f0.1_e200:fto0:n\endcsname{1}
\expandafter\def\csname R@supcon_lab_f0.1_e200:fto0:pm\endcsname{87.3}
\expandafter\def\csname R@supcon_lab_f0.1_e200:fto:n\endcsname{2}
\expandafter\def\csname R@supcon_lab_f0.1_e200:fto:pm\endcsname{87.1\,$\pm$\,0.4}
\expandafter\def\csname R@supcon_lab_f0.1_e200:fts\endcsname{82.6}
\expandafter\def\csname R@supcon_lab_f0.1_e200:fts:n\endcsname{3}
\expandafter\def\csname R@supcon_lab_f0.1_e200:fts:pm\endcsname{82.6\,$\pm$\,0.1}
\expandafter\def\csname R@supcon_lab_f0.1_e200:ftt\endcsname{81.3}
\expandafter\def\csname R@supcon_lab_f0.1_e200:ftt:n\endcsname{3}
\expandafter\def\csname R@supcon_lab_f0.1_e200:ftt:pm\endcsname{81.3\,$\pm$\,0.3}
\expandafter\def\csname R@supcon_lab_f0.1_e200:ftx\endcsname{82.6}
\expandafter\def\csname R@supcon_lab_f0.1_e200:ftx:n\endcsname{3}
\expandafter\def\csname R@supcon_lab_f0.1_e200:ftx:pm\endcsname{82.6\,$\pm$\,0.1}
\expandafter\def\csname R@supcon_lab_f0.1_e200:heldout_cdnv\endcsname{0.67}
\expandafter\def\csname R@supcon_lab_f0.1_e200:heldout_cdnv:n\endcsname{5}
\expandafter\def\csname R@supcon_lab_f0.1_e200:heldout_cdnv:pm\endcsname{0.67\,$\pm$\,0.02}
\expandafter\def\csname R@supcon_lab_f0.1_e200:knn\endcsname{82.4}
\expandafter\def\csname R@supcon_lab_f0.1_e200:knn:n\endcsname{5}
\expandafter\def\csname R@supcon_lab_f0.1_e200:knn:pm\endcsname{82.4\,$\pm$\,0.1}
\expandafter\def\csname R@supcon_lab_f0.1_e200:linear_acc_gray\endcsname{81.6}
\expandafter\def\csname R@supcon_lab_f0.1_e200:linear_acc_gray:n\endcsname{5}
\expandafter\def\csname R@supcon_lab_f0.1_e200:linear_acc_gray:pm\endcsname{81.6\,$\pm$\,0.2}
\expandafter\def\csname R@supcon_lab_f0.1_e200:lp5\endcsname{81.5}
\expandafter\def\csname R@supcon_lab_f0.1_e200:lp50\endcsname{83.9}
\expandafter\def\csname R@supcon_lab_f0.1_e200:lp50:n\endcsname{5}
\expandafter\def\csname R@supcon_lab_f0.1_e200:lp50:pm\endcsname{83.9\,$\pm$\,0.3}
\expandafter\def\csname R@supcon_lab_f0.1_e200:lp5:n\endcsname{5}
\expandafter\def\csname R@supcon_lab_f0.1_e200:lp5:pm\endcsname{81.5\,$\pm$\,0.3}
\expandafter\def\csname R@supcon_lab_f0.1_e200:lp5_train\endcsname{100.0}
\expandafter\def\csname R@supcon_lab_f0.1_e200:lp5_train:n\endcsname{5}
\expandafter\def\csname R@supcon_lab_f0.1_e200:lp5_train:pm\endcsname{100.0\,$\pm$\,0.0}
\expandafter\def\csname R@supcon_lab_f0.1_e200:lp5ho\endcsname{81.6}
\expandafter\def\csname R@supcon_lab_f0.1_e200:lp5ho:n\endcsname{3}
\expandafter\def\csname R@supcon_lab_f0.1_e200:lp5ho:pm\endcsname{81.6\,$\pm$\,0.2}
\expandafter\def\csname R@supcon_lab_f0.1_e200:seen_cdnv\endcsname{0.23}
\expandafter\def\csname R@supcon_lab_f0.1_e200:seen_cdnv:n\endcsname{5}
\expandafter\def\csname R@supcon_lab_f0.1_e200:seen_cdnv:pm\endcsname{0.23\,$\pm$\,0.01}
\expandafter\def\csname R@supcon_lab_f0.1_e200:test_cdnv\endcsname{0.68}
\expandafter\def\csname R@supcon_lab_f0.1_e200:test_cdnv:n\endcsname{5}
\expandafter\def\csname R@supcon_lab_f0.1_e200:test_cdnv:pm\endcsname{0.68\,$\pm$\,0.02}
\expandafter\def\csname R@supcon_lab_f0.1_e200:time\endcsname{24}
\expandafter\def\csname R@supcon_lab_f0.1_e25:cdnv_lab\endcsname{0.20}
\expandafter\def\csname R@supcon_lab_f0.1_e25:cdnv_lab:n\endcsname{3}
\expandafter\def\csname R@supcon_lab_f0.1_e25:cdnv_lab:pm\endcsname{0.20\,$\pm$\,0.00}
\expandafter\def\csname R@supcon_lab_f0.1_e25:cdnv_rest\endcsname{0.49}
\expandafter\def\csname R@supcon_lab_f0.1_e25:cdnv_rest:n\endcsname{3}
\expandafter\def\csname R@supcon_lab_f0.1_e25:cdnv_rest:pm\endcsname{0.49\,$\pm$\,0.00}
\expandafter\def\csname R@supcon_lab_f0.1_e25:cdnv_test\endcsname{0.50}
\expandafter\def\csname R@supcon_lab_f0.1_e25:cdnv_test:n\endcsname{3}
\expandafter\def\csname R@supcon_lab_f0.1_e25:cdnv_test:pm\endcsname{0.50\,$\pm$\,0.00}
\expandafter\def\csname R@supcon_lab_f0.1_e25:cka_hist\endcsname{0.18}
\expandafter\def\csname R@supcon_lab_f0.1_e25:cka_hist:n\endcsname{3}
\expandafter\def\csname R@supcon_lab_f0.1_e25:cka_hist:pm\endcsname{0.18\,$\pm$\,0.00}
\expandafter\def\csname R@supcon_lab_f0.1_e25:cka_label\endcsname{0.58}
\expandafter\def\csname R@supcon_lab_f0.1_e25:cka_label:n\endcsname{3}
\expandafter\def\csname R@supcon_lab_f0.1_e25:cka_label:pm\endcsname{0.58\,$\pm$\,0.00}
\expandafter\def\csname R@supcon_lab_f0.1_e25:ft\endcsname{82.8}
\expandafter\def\csname R@supcon_lab_f0.1_e25:ft:n\endcsname{1}
\expandafter\def\csname R@supcon_lab_f0.1_e25:ft:pm\endcsname{82.8}
\expandafter\def\csname R@supcon_lab_f0.1_e25:heldout_cdnv\endcsname{0.49}
\expandafter\def\csname R@supcon_lab_f0.1_e25:heldout_cdnv:n\endcsname{3}
\expandafter\def\csname R@supcon_lab_f0.1_e25:heldout_cdnv:pm\endcsname{0.49\,$\pm$\,0.00}
\expandafter\def\csname R@supcon_lab_f0.1_e25:knn\endcsname{81.8}
\expandafter\def\csname R@supcon_lab_f0.1_e25:knn:n\endcsname{3}
\expandafter\def\csname R@supcon_lab_f0.1_e25:knn:pm\endcsname{81.8\,$\pm$\,0.3}
\expandafter\def\csname R@supcon_lab_f0.1_e25:linear_acc_gray\endcsname{80.8}
\expandafter\def\csname R@supcon_lab_f0.1_e25:linear_acc_gray:n\endcsname{3}
\expandafter\def\csname R@supcon_lab_f0.1_e25:linear_acc_gray:pm\endcsname{80.8\,$\pm$\,0.1}
\expandafter\def\csname R@supcon_lab_f0.1_e25:lp5\endcsname{81.0}
\expandafter\def\csname R@supcon_lab_f0.1_e25:lp50\endcsname{83.3}
\expandafter\def\csname R@supcon_lab_f0.1_e25:lp50:n\endcsname{3}
\expandafter\def\csname R@supcon_lab_f0.1_e25:lp50:pm\endcsname{83.3\,$\pm$\,0.4}
\expandafter\def\csname R@supcon_lab_f0.1_e25:lp5:n\endcsname{3}
\expandafter\def\csname R@supcon_lab_f0.1_e25:lp5:pm\endcsname{81.0\,$\pm$\,0.3}
\expandafter\def\csname R@supcon_lab_f0.1_e25:lp5_train\endcsname{100.0}
\expandafter\def\csname R@supcon_lab_f0.1_e25:lp5_train:n\endcsname{3}
\expandafter\def\csname R@supcon_lab_f0.1_e25:lp5_train:pm\endcsname{100.0\,$\pm$\,0.0}
\expandafter\def\csname R@supcon_lab_f0.1_e25:seen_cdnv\endcsname{0.20}
\expandafter\def\csname R@supcon_lab_f0.1_e25:seen_cdnv:n\endcsname{3}
\expandafter\def\csname R@supcon_lab_f0.1_e25:seen_cdnv:pm\endcsname{0.20\,$\pm$\,0.00}
\expandafter\def\csname R@supcon_lab_f0.1_e25:test_cdnv\endcsname{0.50}
\expandafter\def\csname R@supcon_lab_f0.1_e25:test_cdnv:n\endcsname{3}
\expandafter\def\csname R@supcon_lab_f0.1_e25:test_cdnv:pm\endcsname{0.50\,$\pm$\,0.00}
\expandafter\def\csname R@supcon_lab_f0.1_e25:time\endcsname{3}
\expandafter\def\csname R@supcon_lab_f0.1_e400:bestknn\endcsname{82.4}
\expandafter\def\csname R@supcon_lab_f0.1_e400:cdnv_lab\endcsname{0.30}
\expandafter\def\csname R@supcon_lab_f0.1_e400:cdnv_lab:n\endcsname{3}
\expandafter\def\csname R@supcon_lab_f0.1_e400:cdnv_lab:pm\endcsname{0.30\,$\pm$\,0.00}
\expandafter\def\csname R@supcon_lab_f0.1_e400:cdnv_rest\endcsname{0.81}
\expandafter\def\csname R@supcon_lab_f0.1_e400:cdnv_rest:n\endcsname{3}
\expandafter\def\csname R@supcon_lab_f0.1_e400:cdnv_rest:pm\endcsname{0.81\,$\pm$\,0.00}
\expandafter\def\csname R@supcon_lab_f0.1_e400:cdnv_test\endcsname{0.82}
\expandafter\def\csname R@supcon_lab_f0.1_e400:cdnv_test:n\endcsname{3}
\expandafter\def\csname R@supcon_lab_f0.1_e400:cdnv_test:pm\endcsname{0.82\,$\pm$\,0.01}
\expandafter\def\csname R@supcon_lab_f0.1_e400:cka_hist\endcsname{0.16}
\expandafter\def\csname R@supcon_lab_f0.1_e400:cka_hist:n\endcsname{3}
\expandafter\def\csname R@supcon_lab_f0.1_e400:cka_hist:pm\endcsname{0.16\,$\pm$\,0.00}
\expandafter\def\csname R@supcon_lab_f0.1_e400:cka_label\endcsname{0.60}
\expandafter\def\csname R@supcon_lab_f0.1_e400:cka_label:n\endcsname{3}
\expandafter\def\csname R@supcon_lab_f0.1_e400:cka_label:pm\endcsname{0.60\,$\pm$\,0.00}
\expandafter\def\csname R@supcon_lab_f0.1_e400:ft\endcsname{82.4}
\expandafter\def\csname R@supcon_lab_f0.1_e400:ft:n\endcsname{3}
\expandafter\def\csname R@supcon_lab_f0.1_e400:ft:pm\endcsname{82.4\,$\pm$\,0.8}
\expandafter\def\csname R@supcon_lab_f0.1_e400:heldout_cdnv\endcsname{0.81}
\expandafter\def\csname R@supcon_lab_f0.1_e400:heldout_cdnv:n\endcsname{3}
\expandafter\def\csname R@supcon_lab_f0.1_e400:heldout_cdnv:pm\endcsname{0.81\,$\pm$\,0.00}
\expandafter\def\csname R@supcon_lab_f0.1_e400:knn\endcsname{82.4}
\expandafter\def\csname R@supcon_lab_f0.1_e400:knn:n\endcsname{3}
\expandafter\def\csname R@supcon_lab_f0.1_e400:knn:pm\endcsname{82.4\,$\pm$\,0.2}
\expandafter\def\csname R@supcon_lab_f0.1_e400:linear_acc_gray\endcsname{82.1}
\expandafter\def\csname R@supcon_lab_f0.1_e400:linear_acc_gray:n\endcsname{3}
\expandafter\def\csname R@supcon_lab_f0.1_e400:linear_acc_gray:pm\endcsname{82.1\,$\pm$\,0.3}
\expandafter\def\csname R@supcon_lab_f0.1_e400:lp5\endcsname{81.5}
\expandafter\def\csname R@supcon_lab_f0.1_e400:lp50\endcsname{84.0}
\expandafter\def\csname R@supcon_lab_f0.1_e400:lp50:n\endcsname{3}
\expandafter\def\csname R@supcon_lab_f0.1_e400:lp50:pm\endcsname{84.0\,$\pm$\,0.2}
\expandafter\def\csname R@supcon_lab_f0.1_e400:lp5:n\endcsname{3}
\expandafter\def\csname R@supcon_lab_f0.1_e400:lp5:pm\endcsname{81.5\,$\pm$\,0.4}
\expandafter\def\csname R@supcon_lab_f0.1_e400:lp5_train\endcsname{100.0}
\expandafter\def\csname R@supcon_lab_f0.1_e400:lp5_train:n\endcsname{3}
\expandafter\def\csname R@supcon_lab_f0.1_e400:lp5_train:pm\endcsname{100.0\,$\pm$\,0.0}
\expandafter\def\csname R@supcon_lab_f0.1_e400:seen_cdnv\endcsname{0.30}
\expandafter\def\csname R@supcon_lab_f0.1_e400:seen_cdnv:n\endcsname{3}
\expandafter\def\csname R@supcon_lab_f0.1_e400:seen_cdnv:pm\endcsname{0.30\,$\pm$\,0.00}
\expandafter\def\csname R@supcon_lab_f0.1_e400:test_cdnv\endcsname{0.82}
\expandafter\def\csname R@supcon_lab_f0.1_e400:test_cdnv:n\endcsname{3}
\expandafter\def\csname R@supcon_lab_f0.1_e400:test_cdnv:pm\endcsname{0.82\,$\pm$\,0.01}
\expandafter\def\csname R@supcon_lab_f0.1_e400:time\endcsname{101}
\expandafter\def\csname R@supcon_lab_f0.1_e50:cdnv_lab\endcsname{0.17}
\expandafter\def\csname R@supcon_lab_f0.1_e50:cdnv_lab:n\endcsname{3}
\expandafter\def\csname R@supcon_lab_f0.1_e50:cdnv_lab:pm\endcsname{0.17\,$\pm$\,0.00}
\expandafter\def\csname R@supcon_lab_f0.1_e50:cdnv_rest\endcsname{0.48}
\expandafter\def\csname R@supcon_lab_f0.1_e50:cdnv_rest:n\endcsname{3}
\expandafter\def\csname R@supcon_lab_f0.1_e50:cdnv_rest:pm\endcsname{0.48\,$\pm$\,0.01}
\expandafter\def\csname R@supcon_lab_f0.1_e50:cdnv_test\endcsname{0.49}
\expandafter\def\csname R@supcon_lab_f0.1_e50:cdnv_test:n\endcsname{3}
\expandafter\def\csname R@supcon_lab_f0.1_e50:cdnv_test:pm\endcsname{0.49\,$\pm$\,0.01}
\expandafter\def\csname R@supcon_lab_f0.1_e50:cka_hist\endcsname{0.16}
\expandafter\def\csname R@supcon_lab_f0.1_e50:cka_hist:n\endcsname{3}
\expandafter\def\csname R@supcon_lab_f0.1_e50:cka_hist:pm\endcsname{0.16\,$\pm$\,0.00}
\expandafter\def\csname R@supcon_lab_f0.1_e50:cka_label\endcsname{0.58}
\expandafter\def\csname R@supcon_lab_f0.1_e50:cka_label:n\endcsname{3}
\expandafter\def\csname R@supcon_lab_f0.1_e50:cka_label:pm\endcsname{0.58\,$\pm$\,0.01}
\expandafter\def\csname R@supcon_lab_f0.1_e50:heldout_cdnv\endcsname{0.48}
\expandafter\def\csname R@supcon_lab_f0.1_e50:heldout_cdnv:n\endcsname{3}
\expandafter\def\csname R@supcon_lab_f0.1_e50:heldout_cdnv:pm\endcsname{0.48\,$\pm$\,0.01}
\expandafter\def\csname R@supcon_lab_f0.1_e50:knn\endcsname{82.1}
\expandafter\def\csname R@supcon_lab_f0.1_e50:knn:n\endcsname{3}
\expandafter\def\csname R@supcon_lab_f0.1_e50:knn:pm\endcsname{82.1\,$\pm$\,0.5}
\expandafter\def\csname R@supcon_lab_f0.1_e50:linear_acc_gray\endcsname{81.4}
\expandafter\def\csname R@supcon_lab_f0.1_e50:linear_acc_gray:n\endcsname{3}
\expandafter\def\csname R@supcon_lab_f0.1_e50:linear_acc_gray:pm\endcsname{81.4\,$\pm$\,0.4}
\expandafter\def\csname R@supcon_lab_f0.1_e50:lp5\endcsname{81.2}
\expandafter\def\csname R@supcon_lab_f0.1_e50:lp50\endcsname{83.8}
\expandafter\def\csname R@supcon_lab_f0.1_e50:lp50:n\endcsname{3}
\expandafter\def\csname R@supcon_lab_f0.1_e50:lp50:pm\endcsname{83.8\,$\pm$\,0.6}
\expandafter\def\csname R@supcon_lab_f0.1_e50:lp5:n\endcsname{3}
\expandafter\def\csname R@supcon_lab_f0.1_e50:lp5:pm\endcsname{81.2\,$\pm$\,0.4}
\expandafter\def\csname R@supcon_lab_f0.1_e50:lp5_train\endcsname{100.0}
\expandafter\def\csname R@supcon_lab_f0.1_e50:lp5_train:n\endcsname{3}
\expandafter\def\csname R@supcon_lab_f0.1_e50:lp5_train:pm\endcsname{100.0\,$\pm$\,0.0}
\expandafter\def\csname R@supcon_lab_f0.1_e50:seen_cdnv\endcsname{0.17}
\expandafter\def\csname R@supcon_lab_f0.1_e50:seen_cdnv:n\endcsname{3}
\expandafter\def\csname R@supcon_lab_f0.1_e50:seen_cdnv:pm\endcsname{0.17\,$\pm$\,0.00}
\expandafter\def\csname R@supcon_lab_f0.1_e50:test_cdnv\endcsname{0.49}
\expandafter\def\csname R@supcon_lab_f0.1_e50:test_cdnv:n\endcsname{3}
\expandafter\def\csname R@supcon_lab_f0.1_e50:test_cdnv:pm\endcsname{0.49\,$\pm$\,0.01}
\expandafter\def\csname R@supcon_lab_f0.1_e50:time\endcsname{6}
\expandafter\def\csname R@supcon_lab_f0.1_exp6_e100:cdnv_lab\endcsname{0.18}
\expandafter\def\csname R@supcon_lab_f0.1_exp6_e100:cdnv_lab:n\endcsname{3}
\expandafter\def\csname R@supcon_lab_f0.1_exp6_e100:cdnv_lab:pm\endcsname{0.18\,$\pm$\,0.01}
\expandafter\def\csname R@supcon_lab_f0.1_exp6_e100:cdnv_rest\endcsname{0.55}
\expandafter\def\csname R@supcon_lab_f0.1_exp6_e100:cdnv_rest:n\endcsname{3}
\expandafter\def\csname R@supcon_lab_f0.1_exp6_e100:cdnv_rest:pm\endcsname{0.55\,$\pm$\,0.02}
\expandafter\def\csname R@supcon_lab_f0.1_exp6_e100:cdnv_test\endcsname{0.56}
\expandafter\def\csname R@supcon_lab_f0.1_exp6_e100:cdnv_test:n\endcsname{3}
\expandafter\def\csname R@supcon_lab_f0.1_exp6_e100:cdnv_test:pm\endcsname{0.56\,$\pm$\,0.02}
\expandafter\def\csname R@supcon_lab_f0.1_exp6_e100:cka_hist\endcsname{0.17}
\expandafter\def\csname R@supcon_lab_f0.1_exp6_e100:cka_hist:n\endcsname{3}
\expandafter\def\csname R@supcon_lab_f0.1_exp6_e100:cka_hist:pm\endcsname{0.17\,$\pm$\,0.00}
\expandafter\def\csname R@supcon_lab_f0.1_exp6_e100:cka_label\endcsname{0.59}
\expandafter\def\csname R@supcon_lab_f0.1_exp6_e100:cka_label:n\endcsname{3}
\expandafter\def\csname R@supcon_lab_f0.1_exp6_e100:cka_label:pm\endcsname{0.59\,$\pm$\,0.01}
\expandafter\def\csname R@supcon_lab_f0.1_exp6_e100:heldout_cdnv\endcsname{0.55}
\expandafter\def\csname R@supcon_lab_f0.1_exp6_e100:heldout_cdnv:n\endcsname{3}
\expandafter\def\csname R@supcon_lab_f0.1_exp6_e100:heldout_cdnv:pm\endcsname{0.55\,$\pm$\,0.02}
\expandafter\def\csname R@supcon_lab_f0.1_exp6_e100:knn\endcsname{81.0}
\expandafter\def\csname R@supcon_lab_f0.1_exp6_e100:knn:n\endcsname{3}
\expandafter\def\csname R@supcon_lab_f0.1_exp6_e100:knn:pm\endcsname{81.0\,$\pm$\,0.7}
\expandafter\def\csname R@supcon_lab_f0.1_exp6_e100:linear_acc_gray\endcsname{79.7}
\expandafter\def\csname R@supcon_lab_f0.1_exp6_e100:linear_acc_gray:n\endcsname{3}
\expandafter\def\csname R@supcon_lab_f0.1_exp6_e100:linear_acc_gray:pm\endcsname{79.7\,$\pm$\,0.4}
\expandafter\def\csname R@supcon_lab_f0.1_exp6_e100:lp5\endcsname{80.0}
\expandafter\def\csname R@supcon_lab_f0.1_exp6_e100:lp50\endcsname{82.7}
\expandafter\def\csname R@supcon_lab_f0.1_exp6_e100:lp50:n\endcsname{3}
\expandafter\def\csname R@supcon_lab_f0.1_exp6_e100:lp50:pm\endcsname{82.7\,$\pm$\,0.4}
\expandafter\def\csname R@supcon_lab_f0.1_exp6_e100:lp5:n\endcsname{3}
\expandafter\def\csname R@supcon_lab_f0.1_exp6_e100:lp5:pm\endcsname{80.0\,$\pm$\,0.3}
\expandafter\def\csname R@supcon_lab_f0.1_exp6_e100:lp5_train\endcsname{100.0}
\expandafter\def\csname R@supcon_lab_f0.1_exp6_e100:lp5_train:n\endcsname{3}
\expandafter\def\csname R@supcon_lab_f0.1_exp6_e100:lp5_train:pm\endcsname{100.0\,$\pm$\,0.0}
\expandafter\def\csname R@supcon_lab_f0.1_exp6_e100:seen_cdnv\endcsname{0.18}
\expandafter\def\csname R@supcon_lab_f0.1_exp6_e100:seen_cdnv:n\endcsname{3}
\expandafter\def\csname R@supcon_lab_f0.1_exp6_e100:seen_cdnv:pm\endcsname{0.18\,$\pm$\,0.01}
\expandafter\def\csname R@supcon_lab_f0.1_exp6_e100:test_cdnv\endcsname{0.56}
\expandafter\def\csname R@supcon_lab_f0.1_exp6_e100:test_cdnv:n\endcsname{3}
\expandafter\def\csname R@supcon_lab_f0.1_exp6_e100:test_cdnv:pm\endcsname{0.56\,$\pm$\,0.02}
\expandafter\def\csname R@supcon_lab_f0.1_exp6_e100:time\endcsname{13}
\expandafter\def\csname R@supcon_lab_f0.1_steps900:cdnv_lab\endcsname{0.46}
\expandafter\def\csname R@supcon_lab_f0.1_steps900:cdnv_lab:n\endcsname{3}
\expandafter\def\csname R@supcon_lab_f0.1_steps900:cdnv_lab:pm\endcsname{0.46\,$\pm$\,0.05}
\expandafter\def\csname R@supcon_lab_f0.1_steps900:cdnv_rest\endcsname{0.72}
\expandafter\def\csname R@supcon_lab_f0.1_steps900:cdnv_rest:n\endcsname{3}
\expandafter\def\csname R@supcon_lab_f0.1_steps900:cdnv_rest:pm\endcsname{0.72\,$\pm$\,0.04}
\expandafter\def\csname R@supcon_lab_f0.1_steps900:cdnv_test\endcsname{0.72}
\expandafter\def\csname R@supcon_lab_f0.1_steps900:cdnv_test:n\endcsname{3}
\expandafter\def\csname R@supcon_lab_f0.1_steps900:cdnv_test:pm\endcsname{0.72\,$\pm$\,0.03}
\expandafter\def\csname R@supcon_lab_f0.1_steps900:cka_hist\endcsname{0.23}
\expandafter\def\csname R@supcon_lab_f0.1_steps900:cka_hist:n\endcsname{3}
\expandafter\def\csname R@supcon_lab_f0.1_steps900:cka_hist:pm\endcsname{0.23\,$\pm$\,0.01}
\expandafter\def\csname R@supcon_lab_f0.1_steps900:cka_label\endcsname{0.51}
\expandafter\def\csname R@supcon_lab_f0.1_steps900:cka_label:n\endcsname{3}
\expandafter\def\csname R@supcon_lab_f0.1_steps900:cka_label:pm\endcsname{0.51\,$\pm$\,0.00}
\expandafter\def\csname R@supcon_lab_f0.1_steps900:heldout_cdnv\endcsname{0.72}
\expandafter\def\csname R@supcon_lab_f0.1_steps900:heldout_cdnv:n\endcsname{3}
\expandafter\def\csname R@supcon_lab_f0.1_steps900:heldout_cdnv:pm\endcsname{0.72\,$\pm$\,0.04}
\expandafter\def\csname R@supcon_lab_f0.1_steps900:knn\endcsname{77.8}
\expandafter\def\csname R@supcon_lab_f0.1_steps900:knn:n\endcsname{3}
\expandafter\def\csname R@supcon_lab_f0.1_steps900:knn:pm\endcsname{77.8\,$\pm$\,0.3}
\expandafter\def\csname R@supcon_lab_f0.1_steps900:linear_acc_gray\endcsname{76.9}
\expandafter\def\csname R@supcon_lab_f0.1_steps900:linear_acc_gray:n\endcsname{3}
\expandafter\def\csname R@supcon_lab_f0.1_steps900:linear_acc_gray:pm\endcsname{76.9\,$\pm$\,0.7}
\expandafter\def\csname R@supcon_lab_f0.1_steps900:lp5\endcsname{77.2}
\expandafter\def\csname R@supcon_lab_f0.1_steps900:lp50\endcsname{79.7}
\expandafter\def\csname R@supcon_lab_f0.1_steps900:lp50:n\endcsname{3}
\expandafter\def\csname R@supcon_lab_f0.1_steps900:lp50:pm\endcsname{79.7\,$\pm$\,0.8}
\expandafter\def\csname R@supcon_lab_f0.1_steps900:lp5:n\endcsname{3}
\expandafter\def\csname R@supcon_lab_f0.1_steps900:lp5:pm\endcsname{77.2\,$\pm$\,0.6}
\expandafter\def\csname R@supcon_lab_f0.1_steps900:lp5_train\endcsname{95.3}
\expandafter\def\csname R@supcon_lab_f0.1_steps900:lp5_train:n\endcsname{3}
\expandafter\def\csname R@supcon_lab_f0.1_steps900:lp5_train:pm\endcsname{95.3\,$\pm$\,1.3}
\expandafter\def\csname R@supcon_lab_f0.1_steps900:seen_cdnv\endcsname{0.46}
\expandafter\def\csname R@supcon_lab_f0.1_steps900:seen_cdnv:n\endcsname{3}
\expandafter\def\csname R@supcon_lab_f0.1_steps900:seen_cdnv:pm\endcsname{0.46\,$\pm$\,0.05}
\expandafter\def\csname R@supcon_lab_f0.1_steps900:test_cdnv\endcsname{0.72}
\expandafter\def\csname R@supcon_lab_f0.1_steps900:test_cdnv:n\endcsname{3}
\expandafter\def\csname R@supcon_lab_f0.1_steps900:test_cdnv:pm\endcsname{0.72\,$\pm$\,0.03}
\expandafter\def\csname R@supcon_lab_f0.1_steps900:time\endcsname{2}
\expandafter\def\csname R@supcon_lab_f0.1_strongaug_e400:bestknn\endcsname{82.4}
\expandafter\def\csname R@supcon_lab_f0.1_strongaug_e400:cdnv_lab\endcsname{0.39}
\expandafter\def\csname R@supcon_lab_f0.1_strongaug_e400:cdnv_lab:n\endcsname{1}
\expandafter\def\csname R@supcon_lab_f0.1_strongaug_e400:cdnv_lab:pm\endcsname{0.39}
\expandafter\def\csname R@supcon_lab_f0.1_strongaug_e400:cdnv_rest\endcsname{0.98}
\expandafter\def\csname R@supcon_lab_f0.1_strongaug_e400:cdnv_rest:n\endcsname{1}
\expandafter\def\csname R@supcon_lab_f0.1_strongaug_e400:cdnv_rest:pm\endcsname{0.98}
\expandafter\def\csname R@supcon_lab_f0.1_strongaug_e400:cdnv_test\endcsname{1.00}
\expandafter\def\csname R@supcon_lab_f0.1_strongaug_e400:cdnv_test:n\endcsname{1}
\expandafter\def\csname R@supcon_lab_f0.1_strongaug_e400:cdnv_test:pm\endcsname{1.00}
\expandafter\def\csname R@supcon_lab_f0.1_strongaug_e400:cka_hist\endcsname{0.15}
\expandafter\def\csname R@supcon_lab_f0.1_strongaug_e400:cka_hist:n\endcsname{1}
\expandafter\def\csname R@supcon_lab_f0.1_strongaug_e400:cka_hist:pm\endcsname{0.15}
\expandafter\def\csname R@supcon_lab_f0.1_strongaug_e400:cka_label\endcsname{0.58}
\expandafter\def\csname R@supcon_lab_f0.1_strongaug_e400:cka_label:n\endcsname{1}
\expandafter\def\csname R@supcon_lab_f0.1_strongaug_e400:cka_label:pm\endcsname{0.58}
\expandafter\def\csname R@supcon_lab_f0.1_strongaug_e400:heldout_cdnv\endcsname{0.98}
\expandafter\def\csname R@supcon_lab_f0.1_strongaug_e400:heldout_cdnv:n\endcsname{1}
\expandafter\def\csname R@supcon_lab_f0.1_strongaug_e400:heldout_cdnv:pm\endcsname{0.98}
\expandafter\def\csname R@supcon_lab_f0.1_strongaug_e400:knn\endcsname{82.4}
\expandafter\def\csname R@supcon_lab_f0.1_strongaug_e400:knn:n\endcsname{1}
\expandafter\def\csname R@supcon_lab_f0.1_strongaug_e400:knn:pm\endcsname{82.4}
\expandafter\def\csname R@supcon_lab_f0.1_strongaug_e400:linear_acc_gray\endcsname{81.9}
\expandafter\def\csname R@supcon_lab_f0.1_strongaug_e400:linear_acc_gray:n\endcsname{1}
\expandafter\def\csname R@supcon_lab_f0.1_strongaug_e400:linear_acc_gray:pm\endcsname{81.9}
\expandafter\def\csname R@supcon_lab_f0.1_strongaug_e400:lp5\endcsname{81.1}
\expandafter\def\csname R@supcon_lab_f0.1_strongaug_e400:lp50\endcsname{83.8}
\expandafter\def\csname R@supcon_lab_f0.1_strongaug_e400:lp50:n\endcsname{1}
\expandafter\def\csname R@supcon_lab_f0.1_strongaug_e400:lp50:pm\endcsname{83.8}
\expandafter\def\csname R@supcon_lab_f0.1_strongaug_e400:lp5:n\endcsname{1}
\expandafter\def\csname R@supcon_lab_f0.1_strongaug_e400:lp5:pm\endcsname{81.1}
\expandafter\def\csname R@supcon_lab_f0.1_strongaug_e400:lp5_train\endcsname{100.0}
\expandafter\def\csname R@supcon_lab_f0.1_strongaug_e400:lp5_train:n\endcsname{1}
\expandafter\def\csname R@supcon_lab_f0.1_strongaug_e400:lp5_train:pm\endcsname{100.0}
\expandafter\def\csname R@supcon_lab_f0.1_strongaug_e400:seen_cdnv\endcsname{0.39}
\expandafter\def\csname R@supcon_lab_f0.1_strongaug_e400:seen_cdnv:n\endcsname{1}
\expandafter\def\csname R@supcon_lab_f0.1_strongaug_e400:seen_cdnv:pm\endcsname{0.39}
\expandafter\def\csname R@supcon_lab_f0.1_strongaug_e400:test_cdnv\endcsname{1.00}
\expandafter\def\csname R@supcon_lab_f0.1_strongaug_e400:test_cdnv:n\endcsname{1}
\expandafter\def\csname R@supcon_lab_f0.1_strongaug_e400:test_cdnv:pm\endcsname{1.00}
\expandafter\def\csname R@supcon_lab_f0.1_strongaug_e400:time\endcsname{104}
\expandafter\def\csname R@supcon_lab_f0.1_t0.5_e100:cdnv_lab\endcsname{0.22}
\expandafter\def\csname R@supcon_lab_f0.1_t0.5_e100:cdnv_lab:n\endcsname{1}
\expandafter\def\csname R@supcon_lab_f0.1_t0.5_e100:cdnv_lab:pm\endcsname{0.22}
\expandafter\def\csname R@supcon_lab_f0.1_t0.5_e100:cdnv_rest\endcsname{0.50}
\expandafter\def\csname R@supcon_lab_f0.1_t0.5_e100:cdnv_rest:n\endcsname{1}
\expandafter\def\csname R@supcon_lab_f0.1_t0.5_e100:cdnv_rest:pm\endcsname{0.50}
\expandafter\def\csname R@supcon_lab_f0.1_t0.5_e100:cdnv_test\endcsname{0.52}
\expandafter\def\csname R@supcon_lab_f0.1_t0.5_e100:cdnv_test:n\endcsname{1}
\expandafter\def\csname R@supcon_lab_f0.1_t0.5_e100:cdnv_test:pm\endcsname{0.52}
\expandafter\def\csname R@supcon_lab_f0.1_t0.5_e100:cka_hist\endcsname{0.15}
\expandafter\def\csname R@supcon_lab_f0.1_t0.5_e100:cka_hist:n\endcsname{1}
\expandafter\def\csname R@supcon_lab_f0.1_t0.5_e100:cka_hist:pm\endcsname{0.15}
\expandafter\def\csname R@supcon_lab_f0.1_t0.5_e100:cka_label\endcsname{0.60}
\expandafter\def\csname R@supcon_lab_f0.1_t0.5_e100:cka_label:n\endcsname{1}
\expandafter\def\csname R@supcon_lab_f0.1_t0.5_e100:cka_label:pm\endcsname{0.60}
\expandafter\def\csname R@supcon_lab_f0.1_t0.5_e100:heldout_cdnv\endcsname{0.50}
\expandafter\def\csname R@supcon_lab_f0.1_t0.5_e100:heldout_cdnv:n\endcsname{1}
\expandafter\def\csname R@supcon_lab_f0.1_t0.5_e100:heldout_cdnv:pm\endcsname{0.50}
\expandafter\def\csname R@supcon_lab_f0.1_t0.5_e100:knn\endcsname{81.1}
\expandafter\def\csname R@supcon_lab_f0.1_t0.5_e100:knn:n\endcsname{1}
\expandafter\def\csname R@supcon_lab_f0.1_t0.5_e100:knn:pm\endcsname{81.1}
\expandafter\def\csname R@supcon_lab_f0.1_t0.5_e100:linear_acc_gray\endcsname{80.2}
\expandafter\def\csname R@supcon_lab_f0.1_t0.5_e100:linear_acc_gray:n\endcsname{1}
\expandafter\def\csname R@supcon_lab_f0.1_t0.5_e100:linear_acc_gray:pm\endcsname{80.2}
\expandafter\def\csname R@supcon_lab_f0.1_t0.5_e100:lp5\endcsname{80.7}
\expandafter\def\csname R@supcon_lab_f0.1_t0.5_e100:lp50\endcsname{82.6}
\expandafter\def\csname R@supcon_lab_f0.1_t0.5_e100:lp50:n\endcsname{1}
\expandafter\def\csname R@supcon_lab_f0.1_t0.5_e100:lp50:pm\endcsname{82.6}
\expandafter\def\csname R@supcon_lab_f0.1_t0.5_e100:lp5:n\endcsname{1}
\expandafter\def\csname R@supcon_lab_f0.1_t0.5_e100:lp5:pm\endcsname{80.7}
\expandafter\def\csname R@supcon_lab_f0.1_t0.5_e100:lp5_train\endcsname{97.4}
\expandafter\def\csname R@supcon_lab_f0.1_t0.5_e100:lp5_train:n\endcsname{1}
\expandafter\def\csname R@supcon_lab_f0.1_t0.5_e100:lp5_train:pm\endcsname{97.4}
\expandafter\def\csname R@supcon_lab_f0.1_t0.5_e100:seen_cdnv\endcsname{0.22}
\expandafter\def\csname R@supcon_lab_f0.1_t0.5_e100:seen_cdnv:n\endcsname{1}
\expandafter\def\csname R@supcon_lab_f0.1_t0.5_e100:seen_cdnv:pm\endcsname{0.22}
\expandafter\def\csname R@supcon_lab_f0.1_t0.5_e100:test_cdnv\endcsname{0.52}
\expandafter\def\csname R@supcon_lab_f0.1_t0.5_e100:test_cdnv:n\endcsname{1}
\expandafter\def\csname R@supcon_lab_f0.1_t0.5_e100:test_cdnv:pm\endcsname{0.52}
\expandafter\def\csname R@supcon_lab_f0.1_t0.5_e100:time\endcsname{27}
\expandafter\def\csname R@supcon_lab_f0.1_wd0.0005_e400:bestknn\endcsname{82.2}
\expandafter\def\csname R@supcon_lab_f0.1_wd0.0005_e400:cdnv_lab\endcsname{0.30}
\expandafter\def\csname R@supcon_lab_f0.1_wd0.0005_e400:cdnv_lab:n\endcsname{1}
\expandafter\def\csname R@supcon_lab_f0.1_wd0.0005_e400:cdnv_lab:pm\endcsname{0.30}
\expandafter\def\csname R@supcon_lab_f0.1_wd0.0005_e400:cdnv_rest\endcsname{0.78}
\expandafter\def\csname R@supcon_lab_f0.1_wd0.0005_e400:cdnv_rest:n\endcsname{1}
\expandafter\def\csname R@supcon_lab_f0.1_wd0.0005_e400:cdnv_rest:pm\endcsname{0.78}
\expandafter\def\csname R@supcon_lab_f0.1_wd0.0005_e400:cdnv_test\endcsname{0.81}
\expandafter\def\csname R@supcon_lab_f0.1_wd0.0005_e400:cdnv_test:n\endcsname{1}
\expandafter\def\csname R@supcon_lab_f0.1_wd0.0005_e400:cdnv_test:pm\endcsname{0.81}
\expandafter\def\csname R@supcon_lab_f0.1_wd0.0005_e400:cka_hist\endcsname{0.14}
\expandafter\def\csname R@supcon_lab_f0.1_wd0.0005_e400:cka_hist:n\endcsname{1}
\expandafter\def\csname R@supcon_lab_f0.1_wd0.0005_e400:cka_hist:pm\endcsname{0.14}
\expandafter\def\csname R@supcon_lab_f0.1_wd0.0005_e400:cka_label\endcsname{0.60}
\expandafter\def\csname R@supcon_lab_f0.1_wd0.0005_e400:cka_label:n\endcsname{1}
\expandafter\def\csname R@supcon_lab_f0.1_wd0.0005_e400:cka_label:pm\endcsname{0.60}
\expandafter\def\csname R@supcon_lab_f0.1_wd0.0005_e400:heldout_cdnv\endcsname{0.78}
\expandafter\def\csname R@supcon_lab_f0.1_wd0.0005_e400:heldout_cdnv:n\endcsname{1}
\expandafter\def\csname R@supcon_lab_f0.1_wd0.0005_e400:heldout_cdnv:pm\endcsname{0.78}
\expandafter\def\csname R@supcon_lab_f0.1_wd0.0005_e400:knn\endcsname{82.1}
\expandafter\def\csname R@supcon_lab_f0.1_wd0.0005_e400:knn:n\endcsname{1}
\expandafter\def\csname R@supcon_lab_f0.1_wd0.0005_e400:knn:pm\endcsname{82.1}
\expandafter\def\csname R@supcon_lab_f0.1_wd0.0005_e400:linear_acc_gray\endcsname{81.9}
\expandafter\def\csname R@supcon_lab_f0.1_wd0.0005_e400:linear_acc_gray:n\endcsname{1}
\expandafter\def\csname R@supcon_lab_f0.1_wd0.0005_e400:linear_acc_gray:pm\endcsname{81.9}
\expandafter\def\csname R@supcon_lab_f0.1_wd0.0005_e400:lp5\endcsname{81.8}
\expandafter\def\csname R@supcon_lab_f0.1_wd0.0005_e400:lp50\endcsname{84.2}
\expandafter\def\csname R@supcon_lab_f0.1_wd0.0005_e400:lp50:n\endcsname{1}
\expandafter\def\csname R@supcon_lab_f0.1_wd0.0005_e400:lp50:pm\endcsname{84.2}
\expandafter\def\csname R@supcon_lab_f0.1_wd0.0005_e400:lp5:n\endcsname{1}
\expandafter\def\csname R@supcon_lab_f0.1_wd0.0005_e400:lp5:pm\endcsname{81.8}
\expandafter\def\csname R@supcon_lab_f0.1_wd0.0005_e400:lp5_train\endcsname{100.0}
\expandafter\def\csname R@supcon_lab_f0.1_wd0.0005_e400:lp5_train:n\endcsname{1}
\expandafter\def\csname R@supcon_lab_f0.1_wd0.0005_e400:lp5_train:pm\endcsname{100.0}
\expandafter\def\csname R@supcon_lab_f0.1_wd0.0005_e400:seen_cdnv\endcsname{0.30}
\expandafter\def\csname R@supcon_lab_f0.1_wd0.0005_e400:seen_cdnv:n\endcsname{1}
\expandafter\def\csname R@supcon_lab_f0.1_wd0.0005_e400:seen_cdnv:pm\endcsname{0.30}
\expandafter\def\csname R@supcon_lab_f0.1_wd0.0005_e400:test_cdnv\endcsname{0.81}
\expandafter\def\csname R@supcon_lab_f0.1_wd0.0005_e400:test_cdnv:n\endcsname{1}
\expandafter\def\csname R@supcon_lab_f0.1_wd0.0005_e400:test_cdnv:pm\endcsname{0.81}
\expandafter\def\csname R@supcon_lab_f0.1_wd0.0005_e400:time\endcsname{103}
\expandafter\def\csname R@supcon_lab_f0.1_wd0.0005_strongaug_e400:bestknn\endcsname{81.9}
\expandafter\def\csname R@supcon_lab_f0.1_wd0.0005_strongaug_e400:cdnv_lab\endcsname{0.36}
\expandafter\def\csname R@supcon_lab_f0.1_wd0.0005_strongaug_e400:cdnv_lab:n\endcsname{1}
\expandafter\def\csname R@supcon_lab_f0.1_wd0.0005_strongaug_e400:cdnv_lab:pm\endcsname{0.36}
\expandafter\def\csname R@supcon_lab_f0.1_wd0.0005_strongaug_e400:cdnv_rest\endcsname{0.91}
\expandafter\def\csname R@supcon_lab_f0.1_wd0.0005_strongaug_e400:cdnv_rest:n\endcsname{1}
\expandafter\def\csname R@supcon_lab_f0.1_wd0.0005_strongaug_e400:cdnv_rest:pm\endcsname{0.91}
\expandafter\def\csname R@supcon_lab_f0.1_wd0.0005_strongaug_e400:cdnv_test\endcsname{0.93}
\expandafter\def\csname R@supcon_lab_f0.1_wd0.0005_strongaug_e400:cdnv_test:n\endcsname{1}
\expandafter\def\csname R@supcon_lab_f0.1_wd0.0005_strongaug_e400:cdnv_test:pm\endcsname{0.93}
\expandafter\def\csname R@supcon_lab_f0.1_wd0.0005_strongaug_e400:cka_hist\endcsname{0.15}
\expandafter\def\csname R@supcon_lab_f0.1_wd0.0005_strongaug_e400:cka_hist:n\endcsname{1}
\expandafter\def\csname R@supcon_lab_f0.1_wd0.0005_strongaug_e400:cka_hist:pm\endcsname{0.15}
\expandafter\def\csname R@supcon_lab_f0.1_wd0.0005_strongaug_e400:cka_label\endcsname{0.59}
\expandafter\def\csname R@supcon_lab_f0.1_wd0.0005_strongaug_e400:cka_label:n\endcsname{1}
\expandafter\def\csname R@supcon_lab_f0.1_wd0.0005_strongaug_e400:cka_label:pm\endcsname{0.59}
\expandafter\def\csname R@supcon_lab_f0.1_wd0.0005_strongaug_e400:heldout_cdnv\endcsname{0.91}
\expandafter\def\csname R@supcon_lab_f0.1_wd0.0005_strongaug_e400:heldout_cdnv:n\endcsname{1}
\expandafter\def\csname R@supcon_lab_f0.1_wd0.0005_strongaug_e400:heldout_cdnv:pm\endcsname{0.91}
\expandafter\def\csname R@supcon_lab_f0.1_wd0.0005_strongaug_e400:knn\endcsname{81.9}
\expandafter\def\csname R@supcon_lab_f0.1_wd0.0005_strongaug_e400:knn:n\endcsname{1}
\expandafter\def\csname R@supcon_lab_f0.1_wd0.0005_strongaug_e400:knn:pm\endcsname{81.9}
\expandafter\def\csname R@supcon_lab_f0.1_wd0.0005_strongaug_e400:linear_acc_gray\endcsname{81.9}
\expandafter\def\csname R@supcon_lab_f0.1_wd0.0005_strongaug_e400:linear_acc_gray:n\endcsname{1}
\expandafter\def\csname R@supcon_lab_f0.1_wd0.0005_strongaug_e400:linear_acc_gray:pm\endcsname{81.9}
\expandafter\def\csname R@supcon_lab_f0.1_wd0.0005_strongaug_e400:lp5\endcsname{80.7}
\expandafter\def\csname R@supcon_lab_f0.1_wd0.0005_strongaug_e400:lp50\endcsname{83.4}
\expandafter\def\csname R@supcon_lab_f0.1_wd0.0005_strongaug_e400:lp50:n\endcsname{1}
\expandafter\def\csname R@supcon_lab_f0.1_wd0.0005_strongaug_e400:lp50:pm\endcsname{83.4}
\expandafter\def\csname R@supcon_lab_f0.1_wd0.0005_strongaug_e400:lp5:n\endcsname{1}
\expandafter\def\csname R@supcon_lab_f0.1_wd0.0005_strongaug_e400:lp5:pm\endcsname{80.7}
\expandafter\def\csname R@supcon_lab_f0.1_wd0.0005_strongaug_e400:lp5_train\endcsname{100.0}
\expandafter\def\csname R@supcon_lab_f0.1_wd0.0005_strongaug_e400:lp5_train:n\endcsname{1}
\expandafter\def\csname R@supcon_lab_f0.1_wd0.0005_strongaug_e400:lp5_train:pm\endcsname{100.0}
\expandafter\def\csname R@supcon_lab_f0.1_wd0.0005_strongaug_e400:seen_cdnv\endcsname{0.36}
\expandafter\def\csname R@supcon_lab_f0.1_wd0.0005_strongaug_e400:seen_cdnv:n\endcsname{1}
\expandafter\def\csname R@supcon_lab_f0.1_wd0.0005_strongaug_e400:seen_cdnv:pm\endcsname{0.36}
\expandafter\def\csname R@supcon_lab_f0.1_wd0.0005_strongaug_e400:test_cdnv\endcsname{0.93}
\expandafter\def\csname R@supcon_lab_f0.1_wd0.0005_strongaug_e400:test_cdnv:n\endcsname{1}
\expandafter\def\csname R@supcon_lab_f0.1_wd0.0005_strongaug_e400:test_cdnv:pm\endcsname{0.93}
\expandafter\def\csname R@supcon_lab_f0.1_wd0.0005_strongaug_e400:time\endcsname{104}
\expandafter\def\csname R@supcon_lab_f0.1_wd0.001_e400:bestknn\endcsname{82.9}
\expandafter\def\csname R@supcon_lab_f0.1_wd0.001_e400:cdnv_lab\endcsname{0.26}
\expandafter\def\csname R@supcon_lab_f0.1_wd0.001_e400:cdnv_lab:n\endcsname{1}
\expandafter\def\csname R@supcon_lab_f0.1_wd0.001_e400:cdnv_lab:pm\endcsname{0.26}
\expandafter\def\csname R@supcon_lab_f0.1_wd0.001_e400:cdnv_rest\endcsname{0.71}
\expandafter\def\csname R@supcon_lab_f0.1_wd0.001_e400:cdnv_rest:n\endcsname{1}
\expandafter\def\csname R@supcon_lab_f0.1_wd0.001_e400:cdnv_rest:pm\endcsname{0.71}
\expandafter\def\csname R@supcon_lab_f0.1_wd0.001_e400:cdnv_test\endcsname{0.72}
\expandafter\def\csname R@supcon_lab_f0.1_wd0.001_e400:cdnv_test:n\endcsname{1}
\expandafter\def\csname R@supcon_lab_f0.1_wd0.001_e400:cdnv_test:pm\endcsname{0.72}
\expandafter\def\csname R@supcon_lab_f0.1_wd0.001_e400:cka_hist\endcsname{0.15}
\expandafter\def\csname R@supcon_lab_f0.1_wd0.001_e400:cka_hist:n\endcsname{1}
\expandafter\def\csname R@supcon_lab_f0.1_wd0.001_e400:cka_hist:pm\endcsname{0.15}
\expandafter\def\csname R@supcon_lab_f0.1_wd0.001_e400:cka_label\endcsname{0.61}
\expandafter\def\csname R@supcon_lab_f0.1_wd0.001_e400:cka_label:n\endcsname{1}
\expandafter\def\csname R@supcon_lab_f0.1_wd0.001_e400:cka_label:pm\endcsname{0.61}
\expandafter\def\csname R@supcon_lab_f0.1_wd0.001_e400:heldout_cdnv\endcsname{0.71}
\expandafter\def\csname R@supcon_lab_f0.1_wd0.001_e400:heldout_cdnv:n\endcsname{1}
\expandafter\def\csname R@supcon_lab_f0.1_wd0.001_e400:heldout_cdnv:pm\endcsname{0.71}
\expandafter\def\csname R@supcon_lab_f0.1_wd0.001_e400:knn\endcsname{82.8}
\expandafter\def\csname R@supcon_lab_f0.1_wd0.001_e400:knn:n\endcsname{1}
\expandafter\def\csname R@supcon_lab_f0.1_wd0.001_e400:knn:pm\endcsname{82.8}
\expandafter\def\csname R@supcon_lab_f0.1_wd0.001_e400:linear_acc_gray\endcsname{82.1}
\expandafter\def\csname R@supcon_lab_f0.1_wd0.001_e400:linear_acc_gray:n\endcsname{1}
\expandafter\def\csname R@supcon_lab_f0.1_wd0.001_e400:linear_acc_gray:pm\endcsname{82.1}
\expandafter\def\csname R@supcon_lab_f0.1_wd0.001_e400:lp5\endcsname{82.2}
\expandafter\def\csname R@supcon_lab_f0.1_wd0.001_e400:lp50\endcsname{84.4}
\expandafter\def\csname R@supcon_lab_f0.1_wd0.001_e400:lp50:n\endcsname{1}
\expandafter\def\csname R@supcon_lab_f0.1_wd0.001_e400:lp50:pm\endcsname{84.4}
\expandafter\def\csname R@supcon_lab_f0.1_wd0.001_e400:lp5:n\endcsname{1}
\expandafter\def\csname R@supcon_lab_f0.1_wd0.001_e400:lp5:pm\endcsname{82.2}
\expandafter\def\csname R@supcon_lab_f0.1_wd0.001_e400:lp5_train\endcsname{100.0}
\expandafter\def\csname R@supcon_lab_f0.1_wd0.001_e400:lp5_train:n\endcsname{1}
\expandafter\def\csname R@supcon_lab_f0.1_wd0.001_e400:lp5_train:pm\endcsname{100.0}
\expandafter\def\csname R@supcon_lab_f0.1_wd0.001_e400:seen_cdnv\endcsname{0.26}
\expandafter\def\csname R@supcon_lab_f0.1_wd0.001_e400:seen_cdnv:n\endcsname{1}
\expandafter\def\csname R@supcon_lab_f0.1_wd0.001_e400:seen_cdnv:pm\endcsname{0.26}
\expandafter\def\csname R@supcon_lab_f0.1_wd0.001_e400:test_cdnv\endcsname{0.72}
\expandafter\def\csname R@supcon_lab_f0.1_wd0.001_e400:test_cdnv:n\endcsname{1}
\expandafter\def\csname R@supcon_lab_f0.1_wd0.001_e400:test_cdnv:pm\endcsname{0.72}
\expandafter\def\csname R@supcon_lab_f0.1_wd0.001_e400:time\endcsname{103}
\expandafter\def\csname R@supcon_lab_f0.2_e100:cdnv_lab\endcsname{0.18}
\expandafter\def\csname R@supcon_lab_f0.2_e100:cdnv_lab:n\endcsname{1}
\expandafter\def\csname R@supcon_lab_f0.2_e100:cdnv_lab:pm\endcsname{0.18}
\expandafter\def\csname R@supcon_lab_f0.2_e100:cdnv_rest\endcsname{0.37}
\expandafter\def\csname R@supcon_lab_f0.2_e100:cdnv_rest:n\endcsname{1}
\expandafter\def\csname R@supcon_lab_f0.2_e100:cdnv_rest:pm\endcsname{0.37}
\expandafter\def\csname R@supcon_lab_f0.2_e100:cdnv_test\endcsname{0.41}
\expandafter\def\csname R@supcon_lab_f0.2_e100:cdnv_test:n\endcsname{1}
\expandafter\def\csname R@supcon_lab_f0.2_e100:cdnv_test:pm\endcsname{0.41}
\expandafter\def\csname R@supcon_lab_f0.2_e100:cka_hist\endcsname{0.15}
\expandafter\def\csname R@supcon_lab_f0.2_e100:cka_hist:n\endcsname{1}
\expandafter\def\csname R@supcon_lab_f0.2_e100:cka_hist:pm\endcsname{0.15}
\expandafter\def\csname R@supcon_lab_f0.2_e100:cka_label\endcsname{0.66}
\expandafter\def\csname R@supcon_lab_f0.2_e100:cka_label:n\endcsname{1}
\expandafter\def\csname R@supcon_lab_f0.2_e100:cka_label:pm\endcsname{0.66}
\expandafter\def\csname R@supcon_lab_f0.2_e100:ft\endcsname{87.9}
\expandafter\def\csname R@supcon_lab_f0.2_e100:ft:n\endcsname{1}
\expandafter\def\csname R@supcon_lab_f0.2_e100:ft:pm\endcsname{87.9}
\expandafter\def\csname R@supcon_lab_f0.2_e100:heldout_cdnv\endcsname{0.40}
\expandafter\def\csname R@supcon_lab_f0.2_e100:heldout_cdnv:n\endcsname{1}
\expandafter\def\csname R@supcon_lab_f0.2_e100:heldout_cdnv:pm\endcsname{0.40}
\expandafter\def\csname R@supcon_lab_f0.2_e100:knn\endcsname{86.9}
\expandafter\def\csname R@supcon_lab_f0.2_e100:knn:n\endcsname{1}
\expandafter\def\csname R@supcon_lab_f0.2_e100:knn:pm\endcsname{86.9}
\expandafter\def\csname R@supcon_lab_f0.2_e100:linear_acc_gray\endcsname{85.2}
\expandafter\def\csname R@supcon_lab_f0.2_e100:linear_acc_gray:n\endcsname{1}
\expandafter\def\csname R@supcon_lab_f0.2_e100:linear_acc_gray:pm\endcsname{85.2}
\expandafter\def\csname R@supcon_lab_f0.2_e100:lp5\endcsname{86.5}
\expandafter\def\csname R@supcon_lab_f0.2_e100:lp50\endcsname{87.6}
\expandafter\def\csname R@supcon_lab_f0.2_e100:lp50:n\endcsname{1}
\expandafter\def\csname R@supcon_lab_f0.2_e100:lp50:pm\endcsname{87.6}
\expandafter\def\csname R@supcon_lab_f0.2_e100:lp5:n\endcsname{1}
\expandafter\def\csname R@supcon_lab_f0.2_e100:lp5:pm\endcsname{86.5}
\expandafter\def\csname R@supcon_lab_f0.2_e100:lp5_train\endcsname{100.0}
\expandafter\def\csname R@supcon_lab_f0.2_e100:lp5_train:n\endcsname{1}
\expandafter\def\csname R@supcon_lab_f0.2_e100:lp5_train:pm\endcsname{100.0}
\expandafter\def\csname R@supcon_lab_f0.2_e100:seen_cdnv\endcsname{0.18}
\expandafter\def\csname R@supcon_lab_f0.2_e100:seen_cdnv:n\endcsname{1}
\expandafter\def\csname R@supcon_lab_f0.2_e100:seen_cdnv:pm\endcsname{0.18}
\expandafter\def\csname R@supcon_lab_f0.2_e100:test_cdnv\endcsname{0.41}
\expandafter\def\csname R@supcon_lab_f0.2_e100:test_cdnv:n\endcsname{1}
\expandafter\def\csname R@supcon_lab_f0.2_e100:test_cdnv:pm\endcsname{0.41}
\expandafter\def\csname R@supcon_lab_f0.2_e100:time\endcsname{12}
\expandafter\def\csname R@supcon_lab_f0.2_e25:cdnv_lab\endcsname{0.23}
\expandafter\def\csname R@supcon_lab_f0.2_e25:cdnv_lab:n\endcsname{1}
\expandafter\def\csname R@supcon_lab_f0.2_e25:cdnv_lab:pm\endcsname{0.23}
\expandafter\def\csname R@supcon_lab_f0.2_e25:cdnv_rest\endcsname{0.38}
\expandafter\def\csname R@supcon_lab_f0.2_e25:cdnv_rest:n\endcsname{1}
\expandafter\def\csname R@supcon_lab_f0.2_e25:cdnv_rest:pm\endcsname{0.38}
\expandafter\def\csname R@supcon_lab_f0.2_e25:cdnv_test\endcsname{0.41}
\expandafter\def\csname R@supcon_lab_f0.2_e25:cdnv_test:n\endcsname{1}
\expandafter\def\csname R@supcon_lab_f0.2_e25:cdnv_test:pm\endcsname{0.41}
\expandafter\def\csname R@supcon_lab_f0.2_e25:cka_hist\endcsname{0.18}
\expandafter\def\csname R@supcon_lab_f0.2_e25:cka_hist:n\endcsname{1}
\expandafter\def\csname R@supcon_lab_f0.2_e25:cka_hist:pm\endcsname{0.18}
\expandafter\def\csname R@supcon_lab_f0.2_e25:cka_label\endcsname{0.61}
\expandafter\def\csname R@supcon_lab_f0.2_e25:cka_label:n\endcsname{1}
\expandafter\def\csname R@supcon_lab_f0.2_e25:cka_label:pm\endcsname{0.61}
\expandafter\def\csname R@supcon_lab_f0.2_e25:ft\endcsname{86.8}
\expandafter\def\csname R@supcon_lab_f0.2_e25:ft:n\endcsname{1}
\expandafter\def\csname R@supcon_lab_f0.2_e25:ft:pm\endcsname{86.8}
\expandafter\def\csname R@supcon_lab_f0.2_e25:heldout_cdnv\endcsname{0.40}
\expandafter\def\csname R@supcon_lab_f0.2_e25:heldout_cdnv:n\endcsname{1}
\expandafter\def\csname R@supcon_lab_f0.2_e25:heldout_cdnv:pm\endcsname{0.40}
\expandafter\def\csname R@supcon_lab_f0.2_e25:knn\endcsname{85.8}
\expandafter\def\csname R@supcon_lab_f0.2_e25:knn:n\endcsname{1}
\expandafter\def\csname R@supcon_lab_f0.2_e25:knn:pm\endcsname{85.8}
\expandafter\def\csname R@supcon_lab_f0.2_e25:linear_acc_gray\endcsname{83.7}
\expandafter\def\csname R@supcon_lab_f0.2_e25:linear_acc_gray:n\endcsname{1}
\expandafter\def\csname R@supcon_lab_f0.2_e25:linear_acc_gray:pm\endcsname{83.7}
\expandafter\def\csname R@supcon_lab_f0.2_e25:lp5\endcsname{85.8}
\expandafter\def\csname R@supcon_lab_f0.2_e25:lp50\endcsname{86.5}
\expandafter\def\csname R@supcon_lab_f0.2_e25:lp50:n\endcsname{1}
\expandafter\def\csname R@supcon_lab_f0.2_e25:lp50:pm\endcsname{86.5}
\expandafter\def\csname R@supcon_lab_f0.2_e25:lp5:n\endcsname{1}
\expandafter\def\csname R@supcon_lab_f0.2_e25:lp5:pm\endcsname{85.8}
\expandafter\def\csname R@supcon_lab_f0.2_e25:lp5_train\endcsname{100.0}
\expandafter\def\csname R@supcon_lab_f0.2_e25:lp5_train:n\endcsname{1}
\expandafter\def\csname R@supcon_lab_f0.2_e25:lp5_train:pm\endcsname{100.0}
\expandafter\def\csname R@supcon_lab_f0.2_e25:seen_cdnv\endcsname{0.23}
\expandafter\def\csname R@supcon_lab_f0.2_e25:seen_cdnv:n\endcsname{1}
\expandafter\def\csname R@supcon_lab_f0.2_e25:seen_cdnv:pm\endcsname{0.23}
\expandafter\def\csname R@supcon_lab_f0.2_e25:test_cdnv\endcsname{0.41}
\expandafter\def\csname R@supcon_lab_f0.2_e25:test_cdnv:n\endcsname{1}
\expandafter\def\csname R@supcon_lab_f0.2_e25:test_cdnv:pm\endcsname{0.41}
\expandafter\def\csname R@supcon_lab_f0.2_e25:time\endcsname{6}
\expandafter\def\csname R@supcon_lab_f0.2_e400:cdnv_lab\endcsname{0.33}
\expandafter\def\csname R@supcon_lab_f0.2_e400:cdnv_lab:n\endcsname{1}
\expandafter\def\csname R@supcon_lab_f0.2_e400:cdnv_lab:pm\endcsname{0.33}
\expandafter\def\csname R@supcon_lab_f0.2_e400:cdnv_rest\endcsname{0.60}
\expandafter\def\csname R@supcon_lab_f0.2_e400:cdnv_rest:n\endcsname{1}
\expandafter\def\csname R@supcon_lab_f0.2_e400:cdnv_rest:pm\endcsname{0.60}
\expandafter\def\csname R@supcon_lab_f0.2_e400:cdnv_test\endcsname{0.66}
\expandafter\def\csname R@supcon_lab_f0.2_e400:cdnv_test:n\endcsname{1}
\expandafter\def\csname R@supcon_lab_f0.2_e400:cdnv_test:pm\endcsname{0.66}
\expandafter\def\csname R@supcon_lab_f0.2_e400:cka_hist\endcsname{0.15}
\expandafter\def\csname R@supcon_lab_f0.2_e400:cka_hist:n\endcsname{1}
\expandafter\def\csname R@supcon_lab_f0.2_e400:cka_hist:pm\endcsname{0.15}
\expandafter\def\csname R@supcon_lab_f0.2_e400:cka_label\endcsname{0.66}
\expandafter\def\csname R@supcon_lab_f0.2_e400:cka_label:n\endcsname{1}
\expandafter\def\csname R@supcon_lab_f0.2_e400:cka_label:pm\endcsname{0.66}
\expandafter\def\csname R@supcon_lab_f0.2_e400:ft\endcsname{87.9}
\expandafter\def\csname R@supcon_lab_f0.2_e400:ft:n\endcsname{1}
\expandafter\def\csname R@supcon_lab_f0.2_e400:ft:pm\endcsname{87.9}
\expandafter\def\csname R@supcon_lab_f0.2_e400:heldout_cdnv\endcsname{0.64}
\expandafter\def\csname R@supcon_lab_f0.2_e400:heldout_cdnv:n\endcsname{1}
\expandafter\def\csname R@supcon_lab_f0.2_e400:heldout_cdnv:pm\endcsname{0.64}
\expandafter\def\csname R@supcon_lab_f0.2_e400:knn\endcsname{87.3}
\expandafter\def\csname R@supcon_lab_f0.2_e400:knn:n\endcsname{1}
\expandafter\def\csname R@supcon_lab_f0.2_e400:knn:pm\endcsname{87.3}
\expandafter\def\csname R@supcon_lab_f0.2_e400:linear_acc_gray\endcsname{86.2}
\expandafter\def\csname R@supcon_lab_f0.2_e400:linear_acc_gray:n\endcsname{1}
\expandafter\def\csname R@supcon_lab_f0.2_e400:linear_acc_gray:pm\endcsname{86.2}
\expandafter\def\csname R@supcon_lab_f0.2_e400:lp5\endcsname{86.8}
\expandafter\def\csname R@supcon_lab_f0.2_e400:lp50\endcsname{88.0}
\expandafter\def\csname R@supcon_lab_f0.2_e400:lp50:n\endcsname{1}
\expandafter\def\csname R@supcon_lab_f0.2_e400:lp50:pm\endcsname{88.0}
\expandafter\def\csname R@supcon_lab_f0.2_e400:lp5:n\endcsname{1}
\expandafter\def\csname R@supcon_lab_f0.2_e400:lp5:pm\endcsname{86.8}
\expandafter\def\csname R@supcon_lab_f0.2_e400:lp5_train\endcsname{100.0}
\expandafter\def\csname R@supcon_lab_f0.2_e400:lp5_train:n\endcsname{1}
\expandafter\def\csname R@supcon_lab_f0.2_e400:lp5_train:pm\endcsname{100.0}
\expandafter\def\csname R@supcon_lab_f0.2_e400:seen_cdnv\endcsname{0.33}
\expandafter\def\csname R@supcon_lab_f0.2_e400:seen_cdnv:n\endcsname{1}
\expandafter\def\csname R@supcon_lab_f0.2_e400:seen_cdnv:pm\endcsname{0.33}
\expandafter\def\csname R@supcon_lab_f0.2_e400:test_cdnv\endcsname{0.66}
\expandafter\def\csname R@supcon_lab_f0.2_e400:test_cdnv:n\endcsname{1}
\expandafter\def\csname R@supcon_lab_f0.2_e400:test_cdnv:pm\endcsname{0.66}
\expandafter\def\csname R@supcon_lab_f0.2_e400:time\endcsname{101}
\expandafter\def\csname R@supcon_lab_f0.5_e100:cdnv_lab\endcsname{0.19}
\expandafter\def\csname R@supcon_lab_f0.5_e100:cdnv_lab:n\endcsname{1}
\expandafter\def\csname R@supcon_lab_f0.5_e100:cdnv_lab:pm\endcsname{0.19}
\expandafter\def\csname R@supcon_lab_f0.5_e100:cdnv_rest\endcsname{0.26}
\expandafter\def\csname R@supcon_lab_f0.5_e100:cdnv_rest:n\endcsname{1}
\expandafter\def\csname R@supcon_lab_f0.5_e100:cdnv_rest:pm\endcsname{0.26}
\expandafter\def\csname R@supcon_lab_f0.5_e100:cdnv_test\endcsname{0.33}
\expandafter\def\csname R@supcon_lab_f0.5_e100:cdnv_test:n\endcsname{1}
\expandafter\def\csname R@supcon_lab_f0.5_e100:cdnv_test:pm\endcsname{0.33}
\expandafter\def\csname R@supcon_lab_f0.5_e100:cka_hist\endcsname{0.14}
\expandafter\def\csname R@supcon_lab_f0.5_e100:cka_hist:n\endcsname{1}
\expandafter\def\csname R@supcon_lab_f0.5_e100:cka_hist:pm\endcsname{0.14}
\expandafter\def\csname R@supcon_lab_f0.5_e100:cka_label\endcsname{0.72}
\expandafter\def\csname R@supcon_lab_f0.5_e100:cka_label:n\endcsname{1}
\expandafter\def\csname R@supcon_lab_f0.5_e100:cka_label:pm\endcsname{0.72}
\expandafter\def\csname R@supcon_lab_f0.5_e100:ft\endcsname{92.7}
\expandafter\def\csname R@supcon_lab_f0.5_e100:ft:n\endcsname{1}
\expandafter\def\csname R@supcon_lab_f0.5_e100:ft:pm\endcsname{92.7}
\expandafter\def\csname R@supcon_lab_f0.5_e100:heldout_cdnv\endcsname{0.32}
\expandafter\def\csname R@supcon_lab_f0.5_e100:heldout_cdnv:n\endcsname{1}
\expandafter\def\csname R@supcon_lab_f0.5_e100:heldout_cdnv:pm\endcsname{0.32}
\expandafter\def\csname R@supcon_lab_f0.5_e100:knn\endcsname{91.2}
\expandafter\def\csname R@supcon_lab_f0.5_e100:knn:n\endcsname{1}
\expandafter\def\csname R@supcon_lab_f0.5_e100:knn:pm\endcsname{91.2}
\expandafter\def\csname R@supcon_lab_f0.5_e100:linear_acc_gray\endcsname{89.4}
\expandafter\def\csname R@supcon_lab_f0.5_e100:linear_acc_gray:n\endcsname{1}
\expandafter\def\csname R@supcon_lab_f0.5_e100:linear_acc_gray:pm\endcsname{89.4}
\expandafter\def\csname R@supcon_lab_f0.5_e100:lp5\endcsname{91.2}
\expandafter\def\csname R@supcon_lab_f0.5_e100:lp50\endcsname{91.4}
\expandafter\def\csname R@supcon_lab_f0.5_e100:lp50:n\endcsname{1}
\expandafter\def\csname R@supcon_lab_f0.5_e100:lp50:pm\endcsname{91.4}
\expandafter\def\csname R@supcon_lab_f0.5_e100:lp5:n\endcsname{1}
\expandafter\def\csname R@supcon_lab_f0.5_e100:lp5:pm\endcsname{91.2}
\expandafter\def\csname R@supcon_lab_f0.5_e100:lp5_train\endcsname{100.0}
\expandafter\def\csname R@supcon_lab_f0.5_e100:lp5_train:n\endcsname{1}
\expandafter\def\csname R@supcon_lab_f0.5_e100:lp5_train:pm\endcsname{100.0}
\expandafter\def\csname R@supcon_lab_f0.5_e100:seen_cdnv\endcsname{0.19}
\expandafter\def\csname R@supcon_lab_f0.5_e100:seen_cdnv:n\endcsname{1}
\expandafter\def\csname R@supcon_lab_f0.5_e100:seen_cdnv:pm\endcsname{0.19}
\expandafter\def\csname R@supcon_lab_f0.5_e100:test_cdnv\endcsname{0.33}
\expandafter\def\csname R@supcon_lab_f0.5_e100:test_cdnv:n\endcsname{1}
\expandafter\def\csname R@supcon_lab_f0.5_e100:test_cdnv:pm\endcsname{0.33}
\expandafter\def\csname R@supcon_lab_f0.5_e100:time\endcsname{26}
\expandafter\def\csname R@supcon_lab_f0.5_e25:cdnv_lab\endcsname{0.27}
\expandafter\def\csname R@supcon_lab_f0.5_e25:cdnv_lab:n\endcsname{1}
\expandafter\def\csname R@supcon_lab_f0.5_e25:cdnv_lab:pm\endcsname{0.27}
\expandafter\def\csname R@supcon_lab_f0.5_e25:cdnv_rest\endcsname{0.30}
\expandafter\def\csname R@supcon_lab_f0.5_e25:cdnv_rest:n\endcsname{1}
\expandafter\def\csname R@supcon_lab_f0.5_e25:cdnv_rest:pm\endcsname{0.30}
\expandafter\def\csname R@supcon_lab_f0.5_e25:cdnv_test\endcsname{0.35}
\expandafter\def\csname R@supcon_lab_f0.5_e25:cdnv_test:n\endcsname{1}
\expandafter\def\csname R@supcon_lab_f0.5_e25:cdnv_test:pm\endcsname{0.35}
\expandafter\def\csname R@supcon_lab_f0.5_e25:cka_hist\endcsname{0.18}
\expandafter\def\csname R@supcon_lab_f0.5_e25:cka_hist:n\endcsname{1}
\expandafter\def\csname R@supcon_lab_f0.5_e25:cka_hist:pm\endcsname{0.18}
\expandafter\def\csname R@supcon_lab_f0.5_e25:cka_label\endcsname{0.65}
\expandafter\def\csname R@supcon_lab_f0.5_e25:cka_label:n\endcsname{1}
\expandafter\def\csname R@supcon_lab_f0.5_e25:cka_label:pm\endcsname{0.65}
\expandafter\def\csname R@supcon_lab_f0.5_e25:ft\endcsname{90.9}
\expandafter\def\csname R@supcon_lab_f0.5_e25:ft:n\endcsname{1}
\expandafter\def\csname R@supcon_lab_f0.5_e25:ft:pm\endcsname{90.9}
\expandafter\def\csname R@supcon_lab_f0.5_e25:heldout_cdnv\endcsname{0.34}
\expandafter\def\csname R@supcon_lab_f0.5_e25:heldout_cdnv:n\endcsname{1}
\expandafter\def\csname R@supcon_lab_f0.5_e25:heldout_cdnv:pm\endcsname{0.34}
\expandafter\def\csname R@supcon_lab_f0.5_e25:knn\endcsname{88.9}
\expandafter\def\csname R@supcon_lab_f0.5_e25:knn:n\endcsname{1}
\expandafter\def\csname R@supcon_lab_f0.5_e25:knn:pm\endcsname{88.9}
\expandafter\def\csname R@supcon_lab_f0.5_e25:linear_acc_gray\endcsname{86.1}
\expandafter\def\csname R@supcon_lab_f0.5_e25:linear_acc_gray:n\endcsname{1}
\expandafter\def\csname R@supcon_lab_f0.5_e25:linear_acc_gray:pm\endcsname{86.1}
\expandafter\def\csname R@supcon_lab_f0.5_e25:lp5\endcsname{88.9}
\expandafter\def\csname R@supcon_lab_f0.5_e25:lp50\endcsname{89.4}
\expandafter\def\csname R@supcon_lab_f0.5_e25:lp50:n\endcsname{1}
\expandafter\def\csname R@supcon_lab_f0.5_e25:lp50:pm\endcsname{89.4}
\expandafter\def\csname R@supcon_lab_f0.5_e25:lp5:n\endcsname{1}
\expandafter\def\csname R@supcon_lab_f0.5_e25:lp5:pm\endcsname{88.9}
\expandafter\def\csname R@supcon_lab_f0.5_e25:lp5_train\endcsname{96.9}
\expandafter\def\csname R@supcon_lab_f0.5_e25:lp5_train:n\endcsname{1}
\expandafter\def\csname R@supcon_lab_f0.5_e25:lp5_train:pm\endcsname{96.9}
\expandafter\def\csname R@supcon_lab_f0.5_e25:seen_cdnv\endcsname{0.26}
\expandafter\def\csname R@supcon_lab_f0.5_e25:seen_cdnv:n\endcsname{1}
\expandafter\def\csname R@supcon_lab_f0.5_e25:seen_cdnv:pm\endcsname{0.26}
\expandafter\def\csname R@supcon_lab_f0.5_e25:test_cdnv\endcsname{0.35}
\expandafter\def\csname R@supcon_lab_f0.5_e25:test_cdnv:n\endcsname{1}
\expandafter\def\csname R@supcon_lab_f0.5_e25:test_cdnv:pm\endcsname{0.35}
\expandafter\def\csname R@supcon_lab_f0.5_e25:time\endcsname{7}
\expandafter\def\csname R@supcon_lab_f0.5_e400:cdnv_lab\endcsname{0.37}
\expandafter\def\csname R@supcon_lab_f0.5_e400:cdnv_lab:n\endcsname{1}
\expandafter\def\csname R@supcon_lab_f0.5_e400:cdnv_lab:pm\endcsname{0.37}
\expandafter\def\csname R@supcon_lab_f0.5_e400:cdnv_rest\endcsname{0.46}
\expandafter\def\csname R@supcon_lab_f0.5_e400:cdnv_rest:n\endcsname{1}
\expandafter\def\csname R@supcon_lab_f0.5_e400:cdnv_rest:pm\endcsname{0.46}
\expandafter\def\csname R@supcon_lab_f0.5_e400:cdnv_test\endcsname{0.56}
\expandafter\def\csname R@supcon_lab_f0.5_e400:cdnv_test:n\endcsname{1}
\expandafter\def\csname R@supcon_lab_f0.5_e400:cdnv_test:pm\endcsname{0.56}
\expandafter\def\csname R@supcon_lab_f0.5_e400:cka_hist\endcsname{0.14}
\expandafter\def\csname R@supcon_lab_f0.5_e400:cka_hist:n\endcsname{1}
\expandafter\def\csname R@supcon_lab_f0.5_e400:cka_hist:pm\endcsname{0.14}
\expandafter\def\csname R@supcon_lab_f0.5_e400:cka_label\endcsname{0.72}
\expandafter\def\csname R@supcon_lab_f0.5_e400:cka_label:n\endcsname{1}
\expandafter\def\csname R@supcon_lab_f0.5_e400:cka_label:pm\endcsname{0.72}
\expandafter\def\csname R@supcon_lab_f0.5_e400:ft\endcsname{93.1}
\expandafter\def\csname R@supcon_lab_f0.5_e400:ft:n\endcsname{1}
\expandafter\def\csname R@supcon_lab_f0.5_e400:ft:pm\endcsname{93.1}
\expandafter\def\csname R@supcon_lab_f0.5_e400:heldout_cdnv\endcsname{0.54}
\expandafter\def\csname R@supcon_lab_f0.5_e400:heldout_cdnv:n\endcsname{1}
\expandafter\def\csname R@supcon_lab_f0.5_e400:heldout_cdnv:pm\endcsname{0.54}
\expandafter\def\csname R@supcon_lab_f0.5_e400:knn\endcsname{92.1}
\expandafter\def\csname R@supcon_lab_f0.5_e400:knn:n\endcsname{1}
\expandafter\def\csname R@supcon_lab_f0.5_e400:knn:pm\endcsname{92.1}
\expandafter\def\csname R@supcon_lab_f0.5_e400:linear_acc_gray\endcsname{90.1}
\expandafter\def\csname R@supcon_lab_f0.5_e400:linear_acc_gray:n\endcsname{1}
\expandafter\def\csname R@supcon_lab_f0.5_e400:linear_acc_gray:pm\endcsname{90.1}
\expandafter\def\csname R@supcon_lab_f0.5_e400:lp5\endcsname{91.9}
\expandafter\def\csname R@supcon_lab_f0.5_e400:lp50\endcsname{92.2}
\expandafter\def\csname R@supcon_lab_f0.5_e400:lp50:n\endcsname{1}
\expandafter\def\csname R@supcon_lab_f0.5_e400:lp50:pm\endcsname{92.2}
\expandafter\def\csname R@supcon_lab_f0.5_e400:lp5:n\endcsname{1}
\expandafter\def\csname R@supcon_lab_f0.5_e400:lp5:pm\endcsname{91.9}
\expandafter\def\csname R@supcon_lab_f0.5_e400:lp5_train\endcsname{100.0}
\expandafter\def\csname R@supcon_lab_f0.5_e400:lp5_train:n\endcsname{1}
\expandafter\def\csname R@supcon_lab_f0.5_e400:lp5_train:pm\endcsname{100.0}
\expandafter\def\csname R@supcon_lab_f0.5_e400:seen_cdnv\endcsname{0.37}
\expandafter\def\csname R@supcon_lab_f0.5_e400:seen_cdnv:n\endcsname{1}
\expandafter\def\csname R@supcon_lab_f0.5_e400:seen_cdnv:pm\endcsname{0.37}
\expandafter\def\csname R@supcon_lab_f0.5_e400:test_cdnv\endcsname{0.56}
\expandafter\def\csname R@supcon_lab_f0.5_e400:test_cdnv:n\endcsname{1}
\expandafter\def\csname R@supcon_lab_f0.5_e400:test_cdnv:pm\endcsname{0.56}
\expandafter\def\csname R@supcon_lab_f0.5_e400:time\endcsname{101}
\expandafter\def\csname R@supcon_lab_f1.0_e100:cdnv_lab\endcsname{0.19}
\expandafter\def\csname R@supcon_lab_f1.0_e100:cdnv_lab:n\endcsname{1}
\expandafter\def\csname R@supcon_lab_f1.0_e100:cdnv_lab:pm\endcsname{0.19}
\expandafter\def\csname R@supcon_lab_f1.0_e100:cdnv_rest\endcsname{0.19}
\expandafter\def\csname R@supcon_lab_f1.0_e100:cdnv_rest:n\endcsname{1}
\expandafter\def\csname R@supcon_lab_f1.0_e100:cdnv_rest:pm\endcsname{0.19}
\expandafter\def\csname R@supcon_lab_f1.0_e100:cdnv_test\endcsname{0.27}
\expandafter\def\csname R@supcon_lab_f1.0_e100:cdnv_test:n\endcsname{1}
\expandafter\def\csname R@supcon_lab_f1.0_e100:cdnv_test:pm\endcsname{0.27}
\expandafter\def\csname R@supcon_lab_f1.0_e100:cka_hist\endcsname{0.14}
\expandafter\def\csname R@supcon_lab_f1.0_e100:cka_hist:n\endcsname{1}
\expandafter\def\csname R@supcon_lab_f1.0_e100:cka_hist:pm\endcsname{0.14}
\expandafter\def\csname R@supcon_lab_f1.0_e100:cka_label\endcsname{0.75}
\expandafter\def\csname R@supcon_lab_f1.0_e100:cka_label:n\endcsname{1}
\expandafter\def\csname R@supcon_lab_f1.0_e100:cka_label:pm\endcsname{0.75}
\expandafter\def\csname R@supcon_lab_f1.0_e100:knn\endcsname{93.6}
\expandafter\def\csname R@supcon_lab_f1.0_e100:knn:n\endcsname{1}
\expandafter\def\csname R@supcon_lab_f1.0_e100:knn:pm\endcsname{93.6}
\expandafter\def\csname R@supcon_lab_f1.0_e100:linear_acc_gray\endcsname{91.2}
\expandafter\def\csname R@supcon_lab_f1.0_e100:linear_acc_gray:n\endcsname{1}
\expandafter\def\csname R@supcon_lab_f1.0_e100:linear_acc_gray:pm\endcsname{91.2}
\expandafter\def\csname R@supcon_lab_f1.0_e100:lp5\endcsname{93.6}
\expandafter\def\csname R@supcon_lab_f1.0_e100:lp50\endcsname{93.5}
\expandafter\def\csname R@supcon_lab_f1.0_e100:lp50:n\endcsname{1}
\expandafter\def\csname R@supcon_lab_f1.0_e100:lp50:pm\endcsname{93.5}
\expandafter\def\csname R@supcon_lab_f1.0_e100:lp5:n\endcsname{1}
\expandafter\def\csname R@supcon_lab_f1.0_e100:lp5:pm\endcsname{93.6}
\expandafter\def\csname R@supcon_lab_f1.0_e100:lp5_train\endcsname{100.0}
\expandafter\def\csname R@supcon_lab_f1.0_e100:lp5_train:n\endcsname{1}
\expandafter\def\csname R@supcon_lab_f1.0_e100:lp5_train:pm\endcsname{100.0}
\expandafter\def\csname R@supcon_lab_f1.0_e100:seen_cdnv\endcsname{0.19}
\expandafter\def\csname R@supcon_lab_f1.0_e100:seen_cdnv:n\endcsname{1}
\expandafter\def\csname R@supcon_lab_f1.0_e100:seen_cdnv:pm\endcsname{0.19}
\expandafter\def\csname R@supcon_lab_f1.0_e100:test_cdnv\endcsname{0.27}
\expandafter\def\csname R@supcon_lab_f1.0_e100:test_cdnv:n\endcsname{1}
\expandafter\def\csname R@supcon_lab_f1.0_e100:test_cdnv:pm\endcsname{0.27}
\expandafter\def\csname R@supcon_lab_f1.0_e100:time\endcsname{26}
\expandafter\def\csname R@supcon_lab_f1.0_e25:cdnv_lab\endcsname{0.28}
\expandafter\def\csname R@supcon_lab_f1.0_e25:cdnv_lab:n\endcsname{1}
\expandafter\def\csname R@supcon_lab_f1.0_e25:cdnv_lab:pm\endcsname{0.28}
\expandafter\def\csname R@supcon_lab_f1.0_e25:cdnv_rest\endcsname{0.28}
\expandafter\def\csname R@supcon_lab_f1.0_e25:cdnv_rest:n\endcsname{1}
\expandafter\def\csname R@supcon_lab_f1.0_e25:cdnv_rest:pm\endcsname{0.28}
\expandafter\def\csname R@supcon_lab_f1.0_e25:cdnv_test\endcsname{0.33}
\expandafter\def\csname R@supcon_lab_f1.0_e25:cdnv_test:n\endcsname{1}
\expandafter\def\csname R@supcon_lab_f1.0_e25:cdnv_test:pm\endcsname{0.33}
\expandafter\def\csname R@supcon_lab_f1.0_e25:cka_hist\endcsname{0.18}
\expandafter\def\csname R@supcon_lab_f1.0_e25:cka_hist:n\endcsname{1}
\expandafter\def\csname R@supcon_lab_f1.0_e25:cka_hist:pm\endcsname{0.18}
\expandafter\def\csname R@supcon_lab_f1.0_e25:cka_label\endcsname{0.66}
\expandafter\def\csname R@supcon_lab_f1.0_e25:cka_label:n\endcsname{1}
\expandafter\def\csname R@supcon_lab_f1.0_e25:cka_label:pm\endcsname{0.66}
\expandafter\def\csname R@supcon_lab_f1.0_e25:knn\endcsname{89.5}
\expandafter\def\csname R@supcon_lab_f1.0_e25:knn:n\endcsname{1}
\expandafter\def\csname R@supcon_lab_f1.0_e25:knn:pm\endcsname{89.5}
\expandafter\def\csname R@supcon_lab_f1.0_e25:linear_acc_gray\endcsname{86.9}
\expandafter\def\csname R@supcon_lab_f1.0_e25:linear_acc_gray:n\endcsname{1}
\expandafter\def\csname R@supcon_lab_f1.0_e25:linear_acc_gray:pm\endcsname{86.9}
\expandafter\def\csname R@supcon_lab_f1.0_e25:lp5\endcsname{89.8}
\expandafter\def\csname R@supcon_lab_f1.0_e25:lp50\endcsname{89.9}
\expandafter\def\csname R@supcon_lab_f1.0_e25:lp50:n\endcsname{1}
\expandafter\def\csname R@supcon_lab_f1.0_e25:lp50:pm\endcsname{89.9}
\expandafter\def\csname R@supcon_lab_f1.0_e25:lp5:n\endcsname{1}
\expandafter\def\csname R@supcon_lab_f1.0_e25:lp5:pm\endcsname{89.8}
\expandafter\def\csname R@supcon_lab_f1.0_e25:lp5_train\endcsname{94.4}
\expandafter\def\csname R@supcon_lab_f1.0_e25:lp5_train:n\endcsname{1}
\expandafter\def\csname R@supcon_lab_f1.0_e25:lp5_train:pm\endcsname{94.4}
\expandafter\def\csname R@supcon_lab_f1.0_e25:seen_cdnv\endcsname{0.28}
\expandafter\def\csname R@supcon_lab_f1.0_e25:seen_cdnv:n\endcsname{1}
\expandafter\def\csname R@supcon_lab_f1.0_e25:seen_cdnv:pm\endcsname{0.28}
\expandafter\def\csname R@supcon_lab_f1.0_e25:test_cdnv\endcsname{0.33}
\expandafter\def\csname R@supcon_lab_f1.0_e25:test_cdnv:n\endcsname{1}
\expandafter\def\csname R@supcon_lab_f1.0_e25:test_cdnv:pm\endcsname{0.33}
\expandafter\def\csname R@supcon_lab_f1.0_e25:time\endcsname{7}
\expandafter\def\csname R@supcon_lab_f1.0_e400:cdnv_lab\endcsname{0.34}
\expandafter\def\csname R@supcon_lab_f1.0_e400:cdnv_lab:n\endcsname{1}
\expandafter\def\csname R@supcon_lab_f1.0_e400:cdnv_lab:pm\endcsname{0.34}
\expandafter\def\csname R@supcon_lab_f1.0_e400:cdnv_rest\endcsname{0.34}
\expandafter\def\csname R@supcon_lab_f1.0_e400:cdnv_rest:n\endcsname{1}
\expandafter\def\csname R@supcon_lab_f1.0_e400:cdnv_rest:pm\endcsname{0.34}
\expandafter\def\csname R@supcon_lab_f1.0_e400:cdnv_test\endcsname{0.46}
\expandafter\def\csname R@supcon_lab_f1.0_e400:cdnv_test:n\endcsname{1}
\expandafter\def\csname R@supcon_lab_f1.0_e400:cdnv_test:pm\endcsname{0.46}
\expandafter\def\csname R@supcon_lab_f1.0_e400:cka_hist\endcsname{0.14}
\expandafter\def\csname R@supcon_lab_f1.0_e400:cka_hist:n\endcsname{1}
\expandafter\def\csname R@supcon_lab_f1.0_e400:cka_hist:pm\endcsname{0.14}
\expandafter\def\csname R@supcon_lab_f1.0_e400:cka_label\endcsname{0.76}
\expandafter\def\csname R@supcon_lab_f1.0_e400:cka_label:n\endcsname{1}
\expandafter\def\csname R@supcon_lab_f1.0_e400:cka_label:pm\endcsname{0.76}
\expandafter\def\csname R@supcon_lab_f1.0_e400:knn\endcsname{94.3}
\expandafter\def\csname R@supcon_lab_f1.0_e400:knn:n\endcsname{1}
\expandafter\def\csname R@supcon_lab_f1.0_e400:knn:pm\endcsname{94.3}
\expandafter\def\csname R@supcon_lab_f1.0_e400:linear_acc_gray\endcsname{92.5}
\expandafter\def\csname R@supcon_lab_f1.0_e400:linear_acc_gray:n\endcsname{1}
\expandafter\def\csname R@supcon_lab_f1.0_e400:linear_acc_gray:pm\endcsname{92.5}
\expandafter\def\csname R@supcon_lab_f1.0_e400:lp5\endcsname{94.3}
\expandafter\def\csname R@supcon_lab_f1.0_e400:lp50\endcsname{94.5}
\expandafter\def\csname R@supcon_lab_f1.0_e400:lp50:n\endcsname{1}
\expandafter\def\csname R@supcon_lab_f1.0_e400:lp50:pm\endcsname{94.5}
\expandafter\def\csname R@supcon_lab_f1.0_e400:lp5:n\endcsname{1}
\expandafter\def\csname R@supcon_lab_f1.0_e400:lp5:pm\endcsname{94.3}
\expandafter\def\csname R@supcon_lab_f1.0_e400:lp5_train\endcsname{100.0}
\expandafter\def\csname R@supcon_lab_f1.0_e400:lp5_train:n\endcsname{1}
\expandafter\def\csname R@supcon_lab_f1.0_e400:lp5_train:pm\endcsname{100.0}
\expandafter\def\csname R@supcon_lab_f1.0_e400:seen_cdnv\endcsname{0.34}
\expandafter\def\csname R@supcon_lab_f1.0_e400:seen_cdnv:n\endcsname{1}
\expandafter\def\csname R@supcon_lab_f1.0_e400:seen_cdnv:pm\endcsname{0.34}
\expandafter\def\csname R@supcon_lab_f1.0_e400:test_cdnv\endcsname{0.46}
\expandafter\def\csname R@supcon_lab_f1.0_e400:test_cdnv:n\endcsname{1}
\expandafter\def\csname R@supcon_lab_f1.0_e400:test_cdnv:pm\endcsname{0.46}
\expandafter\def\csname R@supcon_lab_f1.0_e400:time\endcsname{101}
\expandafter\def\csname R@supcon_lab_kcenter_f0.1_e100:cdnv_lab\endcsname{0.69}
\expandafter\def\csname R@supcon_lab_kcenter_f0.1_e100:cdnv_lab:n\endcsname{3}
\expandafter\def\csname R@supcon_lab_kcenter_f0.1_e100:cdnv_lab:pm\endcsname{0.69\,$\pm$\,0.05}
\expandafter\def\csname R@supcon_lab_kcenter_f0.1_e100:cdnv_rest\endcsname{0.69}
\expandafter\def\csname R@supcon_lab_kcenter_f0.1_e100:cdnv_rest:n\endcsname{3}
\expandafter\def\csname R@supcon_lab_kcenter_f0.1_e100:cdnv_rest:pm\endcsname{0.69\,$\pm$\,0.04}
\expandafter\def\csname R@supcon_lab_kcenter_f0.1_e100:cdnv_test\endcsname{0.87}
\expandafter\def\csname R@supcon_lab_kcenter_f0.1_e100:cdnv_test:n\endcsname{3}
\expandafter\def\csname R@supcon_lab_kcenter_f0.1_e100:cdnv_test:pm\endcsname{0.87\,$\pm$\,0.06}
\expandafter\def\csname R@supcon_lab_kcenter_f0.1_e100:cka_hist\endcsname{0.14}
\expandafter\def\csname R@supcon_lab_kcenter_f0.1_e100:cka_hist:n\endcsname{3}
\expandafter\def\csname R@supcon_lab_kcenter_f0.1_e100:cka_hist:pm\endcsname{0.14\,$\pm$\,0.00}
\expandafter\def\csname R@supcon_lab_kcenter_f0.1_e100:cka_label\endcsname{0.49}
\expandafter\def\csname R@supcon_lab_kcenter_f0.1_e100:cka_label:n\endcsname{3}
\expandafter\def\csname R@supcon_lab_kcenter_f0.1_e100:cka_label:pm\endcsname{0.49\,$\pm$\,0.01}
\expandafter\def\csname R@supcon_lab_kcenter_f0.1_e100:ft\endcsname{85.7}
\expandafter\def\csname R@supcon_lab_kcenter_f0.1_e100:ft:n\endcsname{1}
\expandafter\def\csname R@supcon_lab_kcenter_f0.1_e100:ft:pm\endcsname{85.7}
\expandafter\def\csname R@supcon_lab_kcenter_f0.1_e100:heldout_cdnv\endcsname{0.76}
\expandafter\def\csname R@supcon_lab_kcenter_f0.1_e100:heldout_cdnv:n\endcsname{3}
\expandafter\def\csname R@supcon_lab_kcenter_f0.1_e100:heldout_cdnv:pm\endcsname{0.76\,$\pm$\,0.05}
\expandafter\def\csname R@supcon_lab_kcenter_f0.1_e100:knn\endcsname{79.7}
\expandafter\def\csname R@supcon_lab_kcenter_f0.1_e100:knn:n\endcsname{3}
\expandafter\def\csname R@supcon_lab_kcenter_f0.1_e100:knn:pm\endcsname{79.7\,$\pm$\,0.5}
\expandafter\def\csname R@supcon_lab_kcenter_f0.1_e100:linear_acc_gray\endcsname{79.3}
\expandafter\def\csname R@supcon_lab_kcenter_f0.1_e100:linear_acc_gray:n\endcsname{3}
\expandafter\def\csname R@supcon_lab_kcenter_f0.1_e100:linear_acc_gray:pm\endcsname{79.3\,$\pm$\,0.3}
\expandafter\def\csname R@supcon_lab_kcenter_f0.1_e100:lp5\endcsname{76.3}
\expandafter\def\csname R@supcon_lab_kcenter_f0.1_e100:lp50\endcsname{83.0}
\expandafter\def\csname R@supcon_lab_kcenter_f0.1_e100:lp50:n\endcsname{3}
\expandafter\def\csname R@supcon_lab_kcenter_f0.1_e100:lp50:pm\endcsname{83.0\,$\pm$\,0.4}
\expandafter\def\csname R@supcon_lab_kcenter_f0.1_e100:lp5:n\endcsname{3}
\expandafter\def\csname R@supcon_lab_kcenter_f0.1_e100:lp5:pm\endcsname{76.3\,$\pm$\,0.6}
\expandafter\def\csname R@supcon_lab_kcenter_f0.1_e100:lp5_train\endcsname{91.3}
\expandafter\def\csname R@supcon_lab_kcenter_f0.1_e100:lp5_train:n\endcsname{3}
\expandafter\def\csname R@supcon_lab_kcenter_f0.1_e100:lp5_train:pm\endcsname{91.3\,$\pm$\,3.3}
\expandafter\def\csname R@supcon_lab_kcenter_f0.1_e100:seen_cdnv\endcsname{0.29}
\expandafter\def\csname R@supcon_lab_kcenter_f0.1_e100:seen_cdnv:n\endcsname{3}
\expandafter\def\csname R@supcon_lab_kcenter_f0.1_e100:seen_cdnv:pm\endcsname{0.29\,$\pm$\,0.02}
\expandafter\def\csname R@supcon_lab_kcenter_f0.1_e100:test_cdnv\endcsname{0.87}
\expandafter\def\csname R@supcon_lab_kcenter_f0.1_e100:test_cdnv:n\endcsname{3}
\expandafter\def\csname R@supcon_lab_kcenter_f0.1_e100:test_cdnv:pm\endcsname{0.87\,$\pm$\,0.06}
\expandafter\def\csname R@supcon_lab_kcenter_f0.1_e100:time\endcsname{12}
\expandafter\def\csname R@supcon_lab_mixcluster5025_f0.1_e100:cdnv_lab\endcsname{0.50}
\expandafter\def\csname R@supcon_lab_mixcluster5025_f0.1_e100:cdnv_lab:n\endcsname{3}
\expandafter\def\csname R@supcon_lab_mixcluster5025_f0.1_e100:cdnv_lab:pm\endcsname{0.50\,$\pm$\,0.02}
\expandafter\def\csname R@supcon_lab_mixcluster5025_f0.1_e100:cdnv_rest\endcsname{0.49}
\expandafter\def\csname R@supcon_lab_mixcluster5025_f0.1_e100:cdnv_rest:n\endcsname{3}
\expandafter\def\csname R@supcon_lab_mixcluster5025_f0.1_e100:cdnv_rest:pm\endcsname{0.49\,$\pm$\,0.02}
\expandafter\def\csname R@supcon_lab_mixcluster5025_f0.1_e100:cdnv_test\endcsname{0.56}
\expandafter\def\csname R@supcon_lab_mixcluster5025_f0.1_e100:cdnv_test:n\endcsname{3}
\expandafter\def\csname R@supcon_lab_mixcluster5025_f0.1_e100:cdnv_test:pm\endcsname{0.56\,$\pm$\,0.01}
\expandafter\def\csname R@supcon_lab_mixcluster5025_f0.1_e100:cka_hist\endcsname{0.15}
\expandafter\def\csname R@supcon_lab_mixcluster5025_f0.1_e100:cka_hist:n\endcsname{3}
\expandafter\def\csname R@supcon_lab_mixcluster5025_f0.1_e100:cka_hist:pm\endcsname{0.15\,$\pm$\,0.01}
\expandafter\def\csname R@supcon_lab_mixcluster5025_f0.1_e100:cka_label\endcsname{0.59}
\expandafter\def\csname R@supcon_lab_mixcluster5025_f0.1_e100:cka_label:n\endcsname{3}
\expandafter\def\csname R@supcon_lab_mixcluster5025_f0.1_e100:cka_label:pm\endcsname{0.59\,$\pm$\,0.00}
\expandafter\def\csname R@supcon_lab_mixcluster5025_f0.1_e100:heldout_cdnv\endcsname{0.55}
\expandafter\def\csname R@supcon_lab_mixcluster5025_f0.1_e100:heldout_cdnv:n\endcsname{3}
\expandafter\def\csname R@supcon_lab_mixcluster5025_f0.1_e100:heldout_cdnv:pm\endcsname{0.55\,$\pm$\,0.02}
\expandafter\def\csname R@supcon_lab_mixcluster5025_f0.1_e100:knn\endcsname{81.1}
\expandafter\def\csname R@supcon_lab_mixcluster5025_f0.1_e100:knn:n\endcsname{3}
\expandafter\def\csname R@supcon_lab_mixcluster5025_f0.1_e100:knn:pm\endcsname{81.1\,$\pm$\,0.5}
\expandafter\def\csname R@supcon_lab_mixcluster5025_f0.1_e100:linear_acc_gray\endcsname{80.6}
\expandafter\def\csname R@supcon_lab_mixcluster5025_f0.1_e100:linear_acc_gray:n\endcsname{3}
\expandafter\def\csname R@supcon_lab_mixcluster5025_f0.1_e100:linear_acc_gray:pm\endcsname{80.6\,$\pm$\,0.5}
\expandafter\def\csname R@supcon_lab_mixcluster5025_f0.1_e100:lp5\endcsname{80.1}
\expandafter\def\csname R@supcon_lab_mixcluster5025_f0.1_e100:lp50\endcsname{82.8}
\expandafter\def\csname R@supcon_lab_mixcluster5025_f0.1_e100:lp50:n\endcsname{3}
\expandafter\def\csname R@supcon_lab_mixcluster5025_f0.1_e100:lp50:pm\endcsname{82.8\,$\pm$\,0.2}
\expandafter\def\csname R@supcon_lab_mixcluster5025_f0.1_e100:lp5:n\endcsname{3}
\expandafter\def\csname R@supcon_lab_mixcluster5025_f0.1_e100:lp5:pm\endcsname{80.1\,$\pm$\,0.5}
\expandafter\def\csname R@supcon_lab_mixcluster5025_f0.1_e100:lp5_train\endcsname{88.2}
\expandafter\def\csname R@supcon_lab_mixcluster5025_f0.1_e100:lp5_train:n\endcsname{3}
\expandafter\def\csname R@supcon_lab_mixcluster5025_f0.1_e100:lp5_train:pm\endcsname{88.2\,$\pm$\,3.1}
\expandafter\def\csname R@supcon_lab_mixcluster5025_f0.1_e100:seen_cdnv\endcsname{0.17}
\expandafter\def\csname R@supcon_lab_mixcluster5025_f0.1_e100:seen_cdnv:n\endcsname{3}
\expandafter\def\csname R@supcon_lab_mixcluster5025_f0.1_e100:seen_cdnv:pm\endcsname{0.17\,$\pm$\,0.01}
\expandafter\def\csname R@supcon_lab_mixcluster5025_f0.1_e100:test_cdnv\endcsname{0.56}
\expandafter\def\csname R@supcon_lab_mixcluster5025_f0.1_e100:test_cdnv:n\endcsname{3}
\expandafter\def\csname R@supcon_lab_mixcluster5025_f0.1_e100:test_cdnv:pm\endcsname{0.56\,$\pm$\,0.01}
\expandafter\def\csname R@supcon_lab_mixcluster5025_f0.1_e100:time\endcsname{25}
\expandafter\def\csname R@supcon_lab_mixcluster5050_f0.1_e100:cdnv_lab\endcsname{0.52}
\expandafter\def\csname R@supcon_lab_mixcluster5050_f0.1_e100:cdnv_lab:n\endcsname{3}
\expandafter\def\csname R@supcon_lab_mixcluster5050_f0.1_e100:cdnv_lab:pm\endcsname{0.52\,$\pm$\,0.02}
\expandafter\def\csname R@supcon_lab_mixcluster5050_f0.1_e100:cdnv_rest\endcsname{0.53}
\expandafter\def\csname R@supcon_lab_mixcluster5050_f0.1_e100:cdnv_rest:n\endcsname{3}
\expandafter\def\csname R@supcon_lab_mixcluster5050_f0.1_e100:cdnv_rest:pm\endcsname{0.53\,$\pm$\,0.03}
\expandafter\def\csname R@supcon_lab_mixcluster5050_f0.1_e100:cdnv_test\endcsname{0.58}
\expandafter\def\csname R@supcon_lab_mixcluster5050_f0.1_e100:cdnv_test:n\endcsname{3}
\expandafter\def\csname R@supcon_lab_mixcluster5050_f0.1_e100:cdnv_test:pm\endcsname{0.58\,$\pm$\,0.03}
\expandafter\def\csname R@supcon_lab_mixcluster5050_f0.1_e100:cka_hist\endcsname{0.16}
\expandafter\def\csname R@supcon_lab_mixcluster5050_f0.1_e100:cka_hist:n\endcsname{3}
\expandafter\def\csname R@supcon_lab_mixcluster5050_f0.1_e100:cka_hist:pm\endcsname{0.16\,$\pm$\,0.01}
\expandafter\def\csname R@supcon_lab_mixcluster5050_f0.1_e100:cka_label\endcsname{0.58}
\expandafter\def\csname R@supcon_lab_mixcluster5050_f0.1_e100:cka_label:n\endcsname{3}
\expandafter\def\csname R@supcon_lab_mixcluster5050_f0.1_e100:cka_label:pm\endcsname{0.58\,$\pm$\,0.00}
\expandafter\def\csname R@supcon_lab_mixcluster5050_f0.1_e100:heldout_cdnv\endcsname{0.59}
\expandafter\def\csname R@supcon_lab_mixcluster5050_f0.1_e100:heldout_cdnv:n\endcsname{3}
\expandafter\def\csname R@supcon_lab_mixcluster5050_f0.1_e100:heldout_cdnv:pm\endcsname{0.59\,$\pm$\,0.03}
\expandafter\def\csname R@supcon_lab_mixcluster5050_f0.1_e100:knn\endcsname{80.1}
\expandafter\def\csname R@supcon_lab_mixcluster5050_f0.1_e100:knn:n\endcsname{3}
\expandafter\def\csname R@supcon_lab_mixcluster5050_f0.1_e100:knn:pm\endcsname{80.1\,$\pm$\,0.2}
\expandafter\def\csname R@supcon_lab_mixcluster5050_f0.1_e100:linear_acc_gray\endcsname{80.2}
\expandafter\def\csname R@supcon_lab_mixcluster5050_f0.1_e100:linear_acc_gray:n\endcsname{3}
\expandafter\def\csname R@supcon_lab_mixcluster5050_f0.1_e100:linear_acc_gray:pm\endcsname{80.2\,$\pm$\,0.3}
\expandafter\def\csname R@supcon_lab_mixcluster5050_f0.1_e100:lp5\endcsname{78.8}
\expandafter\def\csname R@supcon_lab_mixcluster5050_f0.1_e100:lp50\endcsname{82.6}
\expandafter\def\csname R@supcon_lab_mixcluster5050_f0.1_e100:lp50:n\endcsname{3}
\expandafter\def\csname R@supcon_lab_mixcluster5050_f0.1_e100:lp50:pm\endcsname{82.6\,$\pm$\,0.0}
\expandafter\def\csname R@supcon_lab_mixcluster5050_f0.1_e100:lp5:n\endcsname{3}
\expandafter\def\csname R@supcon_lab_mixcluster5050_f0.1_e100:lp5:pm\endcsname{78.8\,$\pm$\,0.1}
\expandafter\def\csname R@supcon_lab_mixcluster5050_f0.1_e100:lp5_train\endcsname{91.2}
\expandafter\def\csname R@supcon_lab_mixcluster5050_f0.1_e100:lp5_train:n\endcsname{3}
\expandafter\def\csname R@supcon_lab_mixcluster5050_f0.1_e100:lp5_train:pm\endcsname{91.2\,$\pm$\,4.3}
\expandafter\def\csname R@supcon_lab_mixcluster5050_f0.1_e100:seen_cdnv\endcsname{0.16}
\expandafter\def\csname R@supcon_lab_mixcluster5050_f0.1_e100:seen_cdnv:n\endcsname{3}
\expandafter\def\csname R@supcon_lab_mixcluster5050_f0.1_e100:seen_cdnv:pm\endcsname{0.16\,$\pm$\,0.01}
\expandafter\def\csname R@supcon_lab_mixcluster5050_f0.1_e100:test_cdnv\endcsname{0.58}
\expandafter\def\csname R@supcon_lab_mixcluster5050_f0.1_e100:test_cdnv:n\endcsname{3}
\expandafter\def\csname R@supcon_lab_mixcluster5050_f0.1_e100:test_cdnv:pm\endcsname{0.58\,$\pm$\,0.03}
\expandafter\def\csname R@supcon_lab_mixcluster5050_f0.1_e100:time\endcsname{25}
\expandafter\def\csname R@supcon_lab_mixcluster5075_f0.1_e100:cdnv_lab\endcsname{0.55}
\expandafter\def\csname R@supcon_lab_mixcluster5075_f0.1_e100:cdnv_lab:n\endcsname{3}
\expandafter\def\csname R@supcon_lab_mixcluster5075_f0.1_e100:cdnv_lab:pm\endcsname{0.55\,$\pm$\,0.05}
\expandafter\def\csname R@supcon_lab_mixcluster5075_f0.1_e100:cdnv_rest\endcsname{0.56}
\expandafter\def\csname R@supcon_lab_mixcluster5075_f0.1_e100:cdnv_rest:n\endcsname{3}
\expandafter\def\csname R@supcon_lab_mixcluster5075_f0.1_e100:cdnv_rest:pm\endcsname{0.56\,$\pm$\,0.04}
\expandafter\def\csname R@supcon_lab_mixcluster5075_f0.1_e100:cdnv_test\endcsname{0.62}
\expandafter\def\csname R@supcon_lab_mixcluster5075_f0.1_e100:cdnv_test:n\endcsname{3}
\expandafter\def\csname R@supcon_lab_mixcluster5075_f0.1_e100:cdnv_test:pm\endcsname{0.62\,$\pm$\,0.05}
\expandafter\def\csname R@supcon_lab_mixcluster5075_f0.1_e100:cka_hist\endcsname{0.16}
\expandafter\def\csname R@supcon_lab_mixcluster5075_f0.1_e100:cka_hist:n\endcsname{3}
\expandafter\def\csname R@supcon_lab_mixcluster5075_f0.1_e100:cka_hist:pm\endcsname{0.16\,$\pm$\,0.00}
\expandafter\def\csname R@supcon_lab_mixcluster5075_f0.1_e100:cka_label\endcsname{0.56}
\expandafter\def\csname R@supcon_lab_mixcluster5075_f0.1_e100:cka_label:n\endcsname{3}
\expandafter\def\csname R@supcon_lab_mixcluster5075_f0.1_e100:cka_label:pm\endcsname{0.56\,$\pm$\,0.01}
\expandafter\def\csname R@supcon_lab_mixcluster5075_f0.1_e100:heldout_cdnv\endcsname{0.64}
\expandafter\def\csname R@supcon_lab_mixcluster5075_f0.1_e100:heldout_cdnv:n\endcsname{3}
\expandafter\def\csname R@supcon_lab_mixcluster5075_f0.1_e100:heldout_cdnv:pm\endcsname{0.64\,$\pm$\,0.05}
\expandafter\def\csname R@supcon_lab_mixcluster5075_f0.1_e100:knn\endcsname{79.2}
\expandafter\def\csname R@supcon_lab_mixcluster5075_f0.1_e100:knn:n\endcsname{3}
\expandafter\def\csname R@supcon_lab_mixcluster5075_f0.1_e100:knn:pm\endcsname{79.2\,$\pm$\,0.2}
\expandafter\def\csname R@supcon_lab_mixcluster5075_f0.1_e100:linear_acc_gray\endcsname{79.8}
\expandafter\def\csname R@supcon_lab_mixcluster5075_f0.1_e100:linear_acc_gray:n\endcsname{3}
\expandafter\def\csname R@supcon_lab_mixcluster5075_f0.1_e100:linear_acc_gray:pm\endcsname{79.8\,$\pm$\,0.3}
\expandafter\def\csname R@supcon_lab_mixcluster5075_f0.1_e100:lp5\endcsname{77.4}
\expandafter\def\csname R@supcon_lab_mixcluster5075_f0.1_e100:lp50\endcsname{81.9}
\expandafter\def\csname R@supcon_lab_mixcluster5075_f0.1_e100:lp50:n\endcsname{3}
\expandafter\def\csname R@supcon_lab_mixcluster5075_f0.1_e100:lp50:pm\endcsname{81.9\,$\pm$\,0.2}
\expandafter\def\csname R@supcon_lab_mixcluster5075_f0.1_e100:lp5:n\endcsname{3}
\expandafter\def\csname R@supcon_lab_mixcluster5075_f0.1_e100:lp5:pm\endcsname{77.4\,$\pm$\,0.6}
\expandafter\def\csname R@supcon_lab_mixcluster5075_f0.1_e100:lp5_train\endcsname{85.0}
\expandafter\def\csname R@supcon_lab_mixcluster5075_f0.1_e100:lp5_train:n\endcsname{3}
\expandafter\def\csname R@supcon_lab_mixcluster5075_f0.1_e100:lp5_train:pm\endcsname{85.0\,$\pm$\,2.7}
\expandafter\def\csname R@supcon_lab_mixcluster5075_f0.1_e100:seen_cdnv\endcsname{0.16}
\expandafter\def\csname R@supcon_lab_mixcluster5075_f0.1_e100:seen_cdnv:n\endcsname{3}
\expandafter\def\csname R@supcon_lab_mixcluster5075_f0.1_e100:seen_cdnv:pm\endcsname{0.16\,$\pm$\,0.02}
\expandafter\def\csname R@supcon_lab_mixcluster5075_f0.1_e100:test_cdnv\endcsname{0.62}
\expandafter\def\csname R@supcon_lab_mixcluster5075_f0.1_e100:test_cdnv:n\endcsname{3}
\expandafter\def\csname R@supcon_lab_mixcluster5075_f0.1_e100:test_cdnv:pm\endcsname{0.62\,$\pm$\,0.05}
\expandafter\def\csname R@supcon_lab_mixcluster5075_f0.1_e100:time\endcsname{25}
\expandafter\def\csname R@supcon_lab_mixkcenter25_f0.1_e100:cdnv_lab\endcsname{0.56}
\expandafter\def\csname R@supcon_lab_mixkcenter25_f0.1_e100:cdnv_lab:n\endcsname{3}
\expandafter\def\csname R@supcon_lab_mixkcenter25_f0.1_e100:cdnv_lab:pm\endcsname{0.56\,$\pm$\,0.00}
\expandafter\def\csname R@supcon_lab_mixkcenter25_f0.1_e100:cdnv_rest\endcsname{0.56}
\expandafter\def\csname R@supcon_lab_mixkcenter25_f0.1_e100:cdnv_rest:n\endcsname{3}
\expandafter\def\csname R@supcon_lab_mixkcenter25_f0.1_e100:cdnv_rest:pm\endcsname{0.56\,$\pm$\,0.00}
\expandafter\def\csname R@supcon_lab_mixkcenter25_f0.1_e100:cdnv_test\endcsname{0.64}
\expandafter\def\csname R@supcon_lab_mixkcenter25_f0.1_e100:cdnv_test:n\endcsname{3}
\expandafter\def\csname R@supcon_lab_mixkcenter25_f0.1_e100:cdnv_test:pm\endcsname{0.64\,$\pm$\,0.01}
\expandafter\def\csname R@supcon_lab_mixkcenter25_f0.1_e100:cka_hist\endcsname{0.16}
\expandafter\def\csname R@supcon_lab_mixkcenter25_f0.1_e100:cka_hist:n\endcsname{3}
\expandafter\def\csname R@supcon_lab_mixkcenter25_f0.1_e100:cka_hist:pm\endcsname{0.16\,$\pm$\,0.01}
\expandafter\def\csname R@supcon_lab_mixkcenter25_f0.1_e100:cka_label\endcsname{0.59}
\expandafter\def\csname R@supcon_lab_mixkcenter25_f0.1_e100:cka_label:n\endcsname{3}
\expandafter\def\csname R@supcon_lab_mixkcenter25_f0.1_e100:cka_label:pm\endcsname{0.59\,$\pm$\,0.01}
\expandafter\def\csname R@supcon_lab_mixkcenter25_f0.1_e100:heldout_cdnv\endcsname{0.61}
\expandafter\def\csname R@supcon_lab_mixkcenter25_f0.1_e100:heldout_cdnv:n\endcsname{3}
\expandafter\def\csname R@supcon_lab_mixkcenter25_f0.1_e100:heldout_cdnv:pm\endcsname{0.61\,$\pm$\,0.00}
\expandafter\def\csname R@supcon_lab_mixkcenter25_f0.1_e100:knn\endcsname{82.1}
\expandafter\def\csname R@supcon_lab_mixkcenter25_f0.1_e100:knn:n\endcsname{3}
\expandafter\def\csname R@supcon_lab_mixkcenter25_f0.1_e100:knn:pm\endcsname{82.1\,$\pm$\,0.2}
\expandafter\def\csname R@supcon_lab_mixkcenter25_f0.1_e100:linear_acc_gray\endcsname{81.1}
\expandafter\def\csname R@supcon_lab_mixkcenter25_f0.1_e100:linear_acc_gray:n\endcsname{3}
\expandafter\def\csname R@supcon_lab_mixkcenter25_f0.1_e100:linear_acc_gray:pm\endcsname{81.1\,$\pm$\,0.2}
\expandafter\def\csname R@supcon_lab_mixkcenter25_f0.1_e100:lp5\endcsname{81.1}
\expandafter\def\csname R@supcon_lab_mixkcenter25_f0.1_e100:lp50\endcsname{83.7}
\expandafter\def\csname R@supcon_lab_mixkcenter25_f0.1_e100:lp50:n\endcsname{3}
\expandafter\def\csname R@supcon_lab_mixkcenter25_f0.1_e100:lp50:pm\endcsname{83.7\,$\pm$\,0.2}
\expandafter\def\csname R@supcon_lab_mixkcenter25_f0.1_e100:lp5:n\endcsname{3}
\expandafter\def\csname R@supcon_lab_mixkcenter25_f0.1_e100:lp5:pm\endcsname{81.1\,$\pm$\,0.4}
\expandafter\def\csname R@supcon_lab_mixkcenter25_f0.1_e100:lp5_train\endcsname{86.9}
\expandafter\def\csname R@supcon_lab_mixkcenter25_f0.1_e100:lp5_train:n\endcsname{3}
\expandafter\def\csname R@supcon_lab_mixkcenter25_f0.1_e100:lp5_train:pm\endcsname{86.9\,$\pm$\,0.4}
\expandafter\def\csname R@supcon_lab_mixkcenter25_f0.1_e100:seen_cdnv\endcsname{0.25}
\expandafter\def\csname R@supcon_lab_mixkcenter25_f0.1_e100:seen_cdnv:n\endcsname{3}
\expandafter\def\csname R@supcon_lab_mixkcenter25_f0.1_e100:seen_cdnv:pm\endcsname{0.25\,$\pm$\,0.00}
\expandafter\def\csname R@supcon_lab_mixkcenter25_f0.1_e100:test_cdnv\endcsname{0.64}
\expandafter\def\csname R@supcon_lab_mixkcenter25_f0.1_e100:test_cdnv:n\endcsname{3}
\expandafter\def\csname R@supcon_lab_mixkcenter25_f0.1_e100:test_cdnv:pm\endcsname{0.64\,$\pm$\,0.01}
\expandafter\def\csname R@supcon_lab_mixkcenter25_f0.1_e100:time\endcsname{25}
\expandafter\def\csname R@supcon_lab_mixkcenter50_f0.1_e100:cdnv_lab\endcsname{0.59}
\expandafter\def\csname R@supcon_lab_mixkcenter50_f0.1_e100:cdnv_lab:n\endcsname{3}
\expandafter\def\csname R@supcon_lab_mixkcenter50_f0.1_e100:cdnv_lab:pm\endcsname{0.59\,$\pm$\,0.04}
\expandafter\def\csname R@supcon_lab_mixkcenter50_f0.1_e100:cdnv_rest\endcsname{0.59}
\expandafter\def\csname R@supcon_lab_mixkcenter50_f0.1_e100:cdnv_rest:n\endcsname{3}
\expandafter\def\csname R@supcon_lab_mixkcenter50_f0.1_e100:cdnv_rest:pm\endcsname{0.59\,$\pm$\,0.04}
\expandafter\def\csname R@supcon_lab_mixkcenter50_f0.1_e100:cdnv_test\endcsname{0.70}
\expandafter\def\csname R@supcon_lab_mixkcenter50_f0.1_e100:cdnv_test:n\endcsname{3}
\expandafter\def\csname R@supcon_lab_mixkcenter50_f0.1_e100:cdnv_test:pm\endcsname{0.70\,$\pm$\,0.04}
\expandafter\def\csname R@supcon_lab_mixkcenter50_f0.1_e100:cka_hist\endcsname{0.16}
\expandafter\def\csname R@supcon_lab_mixkcenter50_f0.1_e100:cka_hist:n\endcsname{3}
\expandafter\def\csname R@supcon_lab_mixkcenter50_f0.1_e100:cka_hist:pm\endcsname{0.16\,$\pm$\,0.01}
\expandafter\def\csname R@supcon_lab_mixkcenter50_f0.1_e100:cka_label\endcsname{0.58}
\expandafter\def\csname R@supcon_lab_mixkcenter50_f0.1_e100:cka_label:n\endcsname{3}
\expandafter\def\csname R@supcon_lab_mixkcenter50_f0.1_e100:cka_label:pm\endcsname{0.58\,$\pm$\,0.00}
\expandafter\def\csname R@supcon_lab_mixkcenter50_f0.1_e100:heldout_cdnv\endcsname{0.64}
\expandafter\def\csname R@supcon_lab_mixkcenter50_f0.1_e100:heldout_cdnv:n\endcsname{3}
\expandafter\def\csname R@supcon_lab_mixkcenter50_f0.1_e100:heldout_cdnv:pm\endcsname{0.64\,$\pm$\,0.04}
\expandafter\def\csname R@supcon_lab_mixkcenter50_f0.1_e100:knn\endcsname{81.7}
\expandafter\def\csname R@supcon_lab_mixkcenter50_f0.1_e100:knn:n\endcsname{3}
\expandafter\def\csname R@supcon_lab_mixkcenter50_f0.1_e100:knn:pm\endcsname{81.7\,$\pm$\,0.4}
\expandafter\def\csname R@supcon_lab_mixkcenter50_f0.1_e100:linear_acc_gray\endcsname{81.0}
\expandafter\def\csname R@supcon_lab_mixkcenter50_f0.1_e100:linear_acc_gray:n\endcsname{3}
\expandafter\def\csname R@supcon_lab_mixkcenter50_f0.1_e100:linear_acc_gray:pm\endcsname{81.0\,$\pm$\,0.6}
\expandafter\def\csname R@supcon_lab_mixkcenter50_f0.1_e100:lp5\endcsname{80.1}
\expandafter\def\csname R@supcon_lab_mixkcenter50_f0.1_e100:lp50\endcsname{83.7}
\expandafter\def\csname R@supcon_lab_mixkcenter50_f0.1_e100:lp50:n\endcsname{3}
\expandafter\def\csname R@supcon_lab_mixkcenter50_f0.1_e100:lp50:pm\endcsname{83.7\,$\pm$\,0.4}
\expandafter\def\csname R@supcon_lab_mixkcenter50_f0.1_e100:lp5:n\endcsname{3}
\expandafter\def\csname R@supcon_lab_mixkcenter50_f0.1_e100:lp5:pm\endcsname{80.1\,$\pm$\,0.3}
\expandafter\def\csname R@supcon_lab_mixkcenter50_f0.1_e100:lp5_train\endcsname{89.3}
\expandafter\def\csname R@supcon_lab_mixkcenter50_f0.1_e100:lp5_train:n\endcsname{3}
\expandafter\def\csname R@supcon_lab_mixkcenter50_f0.1_e100:lp5_train:pm\endcsname{89.3\,$\pm$\,3.0}
\expandafter\def\csname R@supcon_lab_mixkcenter50_f0.1_e100:seen_cdnv\endcsname{0.27}
\expandafter\def\csname R@supcon_lab_mixkcenter50_f0.1_e100:seen_cdnv:n\endcsname{3}
\expandafter\def\csname R@supcon_lab_mixkcenter50_f0.1_e100:seen_cdnv:pm\endcsname{0.27\,$\pm$\,0.03}
\expandafter\def\csname R@supcon_lab_mixkcenter50_f0.1_e100:test_cdnv\endcsname{0.70}
\expandafter\def\csname R@supcon_lab_mixkcenter50_f0.1_e100:test_cdnv:n\endcsname{3}
\expandafter\def\csname R@supcon_lab_mixkcenter50_f0.1_e100:test_cdnv:pm\endcsname{0.70\,$\pm$\,0.04}
\expandafter\def\csname R@supcon_lab_mixkcenter50_f0.1_e100:time\endcsname{25}
\expandafter\def\csname R@supcon_lab_mixkcenter75_f0.1_e100:cdnv_lab\endcsname{0.62}
\expandafter\def\csname R@supcon_lab_mixkcenter75_f0.1_e100:cdnv_lab:n\endcsname{3}
\expandafter\def\csname R@supcon_lab_mixkcenter75_f0.1_e100:cdnv_lab:pm\endcsname{0.62\,$\pm$\,0.02}
\expandafter\def\csname R@supcon_lab_mixkcenter75_f0.1_e100:cdnv_rest\endcsname{0.62}
\expandafter\def\csname R@supcon_lab_mixkcenter75_f0.1_e100:cdnv_rest:n\endcsname{3}
\expandafter\def\csname R@supcon_lab_mixkcenter75_f0.1_e100:cdnv_rest:pm\endcsname{0.62\,$\pm$\,0.02}
\expandafter\def\csname R@supcon_lab_mixkcenter75_f0.1_e100:cdnv_test\endcsname{0.75}
\expandafter\def\csname R@supcon_lab_mixkcenter75_f0.1_e100:cdnv_test:n\endcsname{3}
\expandafter\def\csname R@supcon_lab_mixkcenter75_f0.1_e100:cdnv_test:pm\endcsname{0.75\,$\pm$\,0.03}
\expandafter\def\csname R@supcon_lab_mixkcenter75_f0.1_e100:cka_hist\endcsname{0.15}
\expandafter\def\csname R@supcon_lab_mixkcenter75_f0.1_e100:cka_hist:n\endcsname{3}
\expandafter\def\csname R@supcon_lab_mixkcenter75_f0.1_e100:cka_hist:pm\endcsname{0.15\,$\pm$\,0.00}
\expandafter\def\csname R@supcon_lab_mixkcenter75_f0.1_e100:cka_label\endcsname{0.55}
\expandafter\def\csname R@supcon_lab_mixkcenter75_f0.1_e100:cka_label:n\endcsname{3}
\expandafter\def\csname R@supcon_lab_mixkcenter75_f0.1_e100:cka_label:pm\endcsname{0.55\,$\pm$\,0.01}
\expandafter\def\csname R@supcon_lab_mixkcenter75_f0.1_e100:heldout_cdnv\endcsname{0.67}
\expandafter\def\csname R@supcon_lab_mixkcenter75_f0.1_e100:heldout_cdnv:n\endcsname{3}
\expandafter\def\csname R@supcon_lab_mixkcenter75_f0.1_e100:heldout_cdnv:pm\endcsname{0.67\,$\pm$\,0.02}
\expandafter\def\csname R@supcon_lab_mixkcenter75_f0.1_e100:knn\endcsname{81.3}
\expandafter\def\csname R@supcon_lab_mixkcenter75_f0.1_e100:knn:n\endcsname{3}
\expandafter\def\csname R@supcon_lab_mixkcenter75_f0.1_e100:knn:pm\endcsname{81.3\,$\pm$\,0.2}
\expandafter\def\csname R@supcon_lab_mixkcenter75_f0.1_e100:linear_acc_gray\endcsname{80.3}
\expandafter\def\csname R@supcon_lab_mixkcenter75_f0.1_e100:linear_acc_gray:n\endcsname{3}
\expandafter\def\csname R@supcon_lab_mixkcenter75_f0.1_e100:linear_acc_gray:pm\endcsname{80.3\,$\pm$\,0.6}
\expandafter\def\csname R@supcon_lab_mixkcenter75_f0.1_e100:lp5\endcsname{79.2}
\expandafter\def\csname R@supcon_lab_mixkcenter75_f0.1_e100:lp50\endcsname{83.3}
\expandafter\def\csname R@supcon_lab_mixkcenter75_f0.1_e100:lp50:n\endcsname{3}
\expandafter\def\csname R@supcon_lab_mixkcenter75_f0.1_e100:lp50:pm\endcsname{83.3\,$\pm$\,0.4}
\expandafter\def\csname R@supcon_lab_mixkcenter75_f0.1_e100:lp5:n\endcsname{3}
\expandafter\def\csname R@supcon_lab_mixkcenter75_f0.1_e100:lp5:pm\endcsname{79.2\,$\pm$\,0.3}
\expandafter\def\csname R@supcon_lab_mixkcenter75_f0.1_e100:lp5_train\endcsname{89.5}
\expandafter\def\csname R@supcon_lab_mixkcenter75_f0.1_e100:lp5_train:n\endcsname{3}
\expandafter\def\csname R@supcon_lab_mixkcenter75_f0.1_e100:lp5_train:pm\endcsname{89.5\,$\pm$\,3.3}
\expandafter\def\csname R@supcon_lab_mixkcenter75_f0.1_e100:seen_cdnv\endcsname{0.28}
\expandafter\def\csname R@supcon_lab_mixkcenter75_f0.1_e100:seen_cdnv:n\endcsname{3}
\expandafter\def\csname R@supcon_lab_mixkcenter75_f0.1_e100:seen_cdnv:pm\endcsname{0.28\,$\pm$\,0.01}
\expandafter\def\csname R@supcon_lab_mixkcenter75_f0.1_e100:test_cdnv\endcsname{0.75}
\expandafter\def\csname R@supcon_lab_mixkcenter75_f0.1_e100:test_cdnv:n\endcsname{3}
\expandafter\def\csname R@supcon_lab_mixkcenter75_f0.1_e100:test_cdnv:pm\endcsname{0.75\,$\pm$\,0.03}
\expandafter\def\csname R@supcon_lab_mixkcenter75_f0.1_e100:time\endcsname{25}
\expandafter\def\csname R@tin_simclr_all_e100:cdnv_lab\endcsname{1.95}
\expandafter\def\csname R@tin_simclr_all_e100:cdnv_lab:n\endcsname{3}
\expandafter\def\csname R@tin_simclr_all_e100:cdnv_lab:pm\endcsname{1.95\,$\pm$\,0.03}
\expandafter\def\csname R@tin_simclr_all_e100:cdnv_rest\endcsname{2.16}
\expandafter\def\csname R@tin_simclr_all_e100:cdnv_rest:n\endcsname{3}
\expandafter\def\csname R@tin_simclr_all_e100:cdnv_rest:pm\endcsname{2.16\,$\pm$\,0.01}
\expandafter\def\csname R@tin_simclr_all_e100:cdnv_test\endcsname{1.93}
\expandafter\def\csname R@tin_simclr_all_e100:cdnv_test:n\endcsname{3}
\expandafter\def\csname R@tin_simclr_all_e100:cdnv_test:pm\endcsname{1.93\,$\pm$\,0.01}
\expandafter\def\csname R@tin_simclr_all_e100:cka_hist\endcsname{0.15}
\expandafter\def\csname R@tin_simclr_all_e100:cka_hist:n\endcsname{3}
\expandafter\def\csname R@tin_simclr_all_e100:cka_hist:pm\endcsname{0.15\,$\pm$\,0.00}
\expandafter\def\csname R@tin_simclr_all_e100:cka_label\endcsname{0.11}
\expandafter\def\csname R@tin_simclr_all_e100:cka_label:n\endcsname{3}
\expandafter\def\csname R@tin_simclr_all_e100:cka_label:pm\endcsname{0.11\,$\pm$\,0.00}
\expandafter\def\csname R@tin_simclr_all_e100:ft\endcsname{35.3}
\expandafter\def\csname R@tin_simclr_all_e100:ft:n\endcsname{3}
\expandafter\def\csname R@tin_simclr_all_e100:ft:pm\endcsname{35.3\,$\pm$\,0.3}
\expandafter\def\csname R@tin_simclr_all_e100:knn\endcsname{28.1}
\expandafter\def\csname R@tin_simclr_all_e100:knn:n\endcsname{3}
\expandafter\def\csname R@tin_simclr_all_e100:knn:pm\endcsname{28.1\,$\pm$\,0.1}
\expandafter\def\csname R@tin_simclr_all_e100:linear_acc_gray\endcsname{36.2}
\expandafter\def\csname R@tin_simclr_all_e100:linear_acc_gray:n\endcsname{3}
\expandafter\def\csname R@tin_simclr_all_e100:linear_acc_gray:pm\endcsname{36.2\,$\pm$\,0.5}
\expandafter\def\csname R@tin_simclr_all_e100:lp5\endcsname{28.5}
\expandafter\def\csname R@tin_simclr_all_e100:lp50\endcsname{37.8}
\expandafter\def\csname R@tin_simclr_all_e100:lp50:n\endcsname{3}
\expandafter\def\csname R@tin_simclr_all_e100:lp50:pm\endcsname{37.8\,$\pm$\,0.4}
\expandafter\def\csname R@tin_simclr_all_e100:lp5:n\endcsname{3}
\expandafter\def\csname R@tin_simclr_all_e100:lp5:pm\endcsname{28.5\,$\pm$\,0.3}
\expandafter\def\csname R@tin_simclr_all_e100:lp5_train\endcsname{48.5}
\expandafter\def\csname R@tin_simclr_all_e100:lp5_train:n\endcsname{3}
\expandafter\def\csname R@tin_simclr_all_e100:lp5_train:pm\endcsname{48.5\,$\pm$\,0.2}
\expandafter\def\csname R@tin_simclr_all_e100:seen_cdnv\endcsname{2.16}
\expandafter\def\csname R@tin_simclr_all_e100:seen_cdnv:n\endcsname{3}
\expandafter\def\csname R@tin_simclr_all_e100:seen_cdnv:pm\endcsname{2.16\,$\pm$\,0.01}
\expandafter\def\csname R@tin_simclr_all_e100:test_cdnv\endcsname{1.93}
\expandafter\def\csname R@tin_simclr_all_e100:test_cdnv:n\endcsname{3}
\expandafter\def\csname R@tin_simclr_all_e100:test_cdnv:pm\endcsname{1.93\,$\pm$\,0.01}
\expandafter\def\csname R@tin_simclr_all_e100:time\endcsname{70}
\expandafter\def\csname R@tin_simclr_all_e200:cdnv_lab\endcsname{1.96}
\expandafter\def\csname R@tin_simclr_all_e200:cdnv_lab:n\endcsname{3}
\expandafter\def\csname R@tin_simclr_all_e200:cdnv_lab:pm\endcsname{1.96\,$\pm$\,0.02}
\expandafter\def\csname R@tin_simclr_all_e200:cdnv_rest\endcsname{2.18}
\expandafter\def\csname R@tin_simclr_all_e200:cdnv_rest:n\endcsname{3}
\expandafter\def\csname R@tin_simclr_all_e200:cdnv_rest:pm\endcsname{2.18\,$\pm$\,0.00}
\expandafter\def\csname R@tin_simclr_all_e200:cdnv_test\endcsname{1.99}
\expandafter\def\csname R@tin_simclr_all_e200:cdnv_test:n\endcsname{3}
\expandafter\def\csname R@tin_simclr_all_e200:cdnv_test:pm\endcsname{1.99\,$\pm$\,0.01}
\expandafter\def\csname R@tin_simclr_all_e200:cka_hist\endcsname{0.15}
\expandafter\def\csname R@tin_simclr_all_e200:cka_hist:n\endcsname{3}
\expandafter\def\csname R@tin_simclr_all_e200:cka_hist:pm\endcsname{0.15\,$\pm$\,0.00}
\expandafter\def\csname R@tin_simclr_all_e200:cka_label\endcsname{0.14}
\expandafter\def\csname R@tin_simclr_all_e200:cka_label:n\endcsname{3}
\expandafter\def\csname R@tin_simclr_all_e200:cka_label:pm\endcsname{0.14\,$\pm$\,0.00}
\expandafter\def\csname R@tin_simclr_all_e200:ft\endcsname{37.3}
\expandafter\def\csname R@tin_simclr_all_e200:ft:n\endcsname{3}
\expandafter\def\csname R@tin_simclr_all_e200:ft:pm\endcsname{37.3\,$\pm$\,0.2}
\expandafter\def\csname R@tin_simclr_all_e200:knn\endcsname{33.7}
\expandafter\def\csname R@tin_simclr_all_e200:knn:n\endcsname{3}
\expandafter\def\csname R@tin_simclr_all_e200:knn:pm\endcsname{33.7\,$\pm$\,0.1}
\expandafter\def\csname R@tin_simclr_all_e200:linear_acc_gray\endcsname{40.2}
\expandafter\def\csname R@tin_simclr_all_e200:linear_acc_gray:n\endcsname{3}
\expandafter\def\csname R@tin_simclr_all_e200:linear_acc_gray:pm\endcsname{40.2\,$\pm$\,0.0}
\expandafter\def\csname R@tin_simclr_all_e200:lp5\endcsname{33.2}
\expandafter\def\csname R@tin_simclr_all_e200:lp50\endcsname{42.1}
\expandafter\def\csname R@tin_simclr_all_e200:lp50:n\endcsname{3}
\expandafter\def\csname R@tin_simclr_all_e200:lp50:pm\endcsname{42.1\,$\pm$\,0.2}
\expandafter\def\csname R@tin_simclr_all_e200:lp5:n\endcsname{3}
\expandafter\def\csname R@tin_simclr_all_e200:lp5:pm\endcsname{33.2\,$\pm$\,0.4}
\expandafter\def\csname R@tin_simclr_all_e200:lp5_train\endcsname{58.1}
\expandafter\def\csname R@tin_simclr_all_e200:lp5_train:n\endcsname{3}
\expandafter\def\csname R@tin_simclr_all_e200:lp5_train:pm\endcsname{58.1\,$\pm$\,0.6}
\expandafter\def\csname R@tin_simclr_all_e200:seen_cdnv\endcsname{2.19}
\expandafter\def\csname R@tin_simclr_all_e200:seen_cdnv:n\endcsname{3}
\expandafter\def\csname R@tin_simclr_all_e200:seen_cdnv:pm\endcsname{2.19\,$\pm$\,0.00}
\expandafter\def\csname R@tin_simclr_all_e200:test_cdnv\endcsname{1.99}
\expandafter\def\csname R@tin_simclr_all_e200:test_cdnv:n\endcsname{3}
\expandafter\def\csname R@tin_simclr_all_e200:test_cdnv:pm\endcsname{1.99\,$\pm$\,0.01}
\expandafter\def\csname R@tin_simclr_all_e200:time\endcsname{138}
\expandafter\def\csname R@tin_simclr_sub_f0.1_e100:cdnv_lab\endcsname{4.91}
\expandafter\def\csname R@tin_simclr_sub_f0.1_e100:cdnv_lab:n\endcsname{3}
\expandafter\def\csname R@tin_simclr_sub_f0.1_e100:cdnv_lab:pm\endcsname{4.91\,$\pm$\,0.09}
\expandafter\def\csname R@tin_simclr_sub_f0.1_e100:cdnv_rest\endcsname{7.35}
\expandafter\def\csname R@tin_simclr_sub_f0.1_e100:cdnv_rest:n\endcsname{3}
\expandafter\def\csname R@tin_simclr_sub_f0.1_e100:cdnv_rest:pm\endcsname{7.35\,$\pm$\,0.03}
\expandafter\def\csname R@tin_simclr_sub_f0.1_e100:cdnv_test\endcsname{5.46}
\expandafter\def\csname R@tin_simclr_sub_f0.1_e100:cdnv_test:n\endcsname{3}
\expandafter\def\csname R@tin_simclr_sub_f0.1_e100:cdnv_test:pm\endcsname{5.46\,$\pm$\,0.06}
\expandafter\def\csname R@tin_simclr_sub_f0.1_e100:cka_hist\endcsname{0.08}
\expandafter\def\csname R@tin_simclr_sub_f0.1_e100:cka_hist:n\endcsname{3}
\expandafter\def\csname R@tin_simclr_sub_f0.1_e100:cka_hist:pm\endcsname{0.08\,$\pm$\,0.00}
\expandafter\def\csname R@tin_simclr_sub_f0.1_e100:cka_label\endcsname{0.10}
\expandafter\def\csname R@tin_simclr_sub_f0.1_e100:cka_label:n\endcsname{3}
\expandafter\def\csname R@tin_simclr_sub_f0.1_e100:cka_label:pm\endcsname{0.10\,$\pm$\,0.00}
\expandafter\def\csname R@tin_simclr_sub_f0.1_e100:ft\endcsname{26.7}
\expandafter\def\csname R@tin_simclr_sub_f0.1_e100:ft:n\endcsname{3}
\expandafter\def\csname R@tin_simclr_sub_f0.1_e100:ft:pm\endcsname{26.7\,$\pm$\,1.3}
\expandafter\def\csname R@tin_simclr_sub_f0.1_e100:heldout_cdnv\endcsname{7.35}
\expandafter\def\csname R@tin_simclr_sub_f0.1_e100:heldout_cdnv:n\endcsname{3}
\expandafter\def\csname R@tin_simclr_sub_f0.1_e100:heldout_cdnv:pm\endcsname{7.35\,$\pm$\,0.03}
\expandafter\def\csname R@tin_simclr_sub_f0.1_e100:knn\endcsname{20.3}
\expandafter\def\csname R@tin_simclr_sub_f0.1_e100:knn:n\endcsname{3}
\expandafter\def\csname R@tin_simclr_sub_f0.1_e100:knn:pm\endcsname{20.3\,$\pm$\,0.2}
\expandafter\def\csname R@tin_simclr_sub_f0.1_e100:linear_acc_gray\endcsname{23.6}
\expandafter\def\csname R@tin_simclr_sub_f0.1_e100:linear_acc_gray:n\endcsname{3}
\expandafter\def\csname R@tin_simclr_sub_f0.1_e100:linear_acc_gray:pm\endcsname{23.6\,$\pm$\,0.4}
\expandafter\def\csname R@tin_simclr_sub_f0.1_e100:lp5\endcsname{16.8}
\expandafter\def\csname R@tin_simclr_sub_f0.1_e100:lp50\endcsname{24.4}
\expandafter\def\csname R@tin_simclr_sub_f0.1_e100:lp50:n\endcsname{3}
\expandafter\def\csname R@tin_simclr_sub_f0.1_e100:lp50:pm\endcsname{24.4\,$\pm$\,0.2}
\expandafter\def\csname R@tin_simclr_sub_f0.1_e100:lp5:n\endcsname{3}
\expandafter\def\csname R@tin_simclr_sub_f0.1_e100:lp5:pm\endcsname{16.8\,$\pm$\,0.4}
\expandafter\def\csname R@tin_simclr_sub_f0.1_e100:lp5_train\endcsname{48.0}
\expandafter\def\csname R@tin_simclr_sub_f0.1_e100:lp5_train:n\endcsname{3}
\expandafter\def\csname R@tin_simclr_sub_f0.1_e100:lp5_train:pm\endcsname{48.0\,$\pm$\,24.0}
\expandafter\def\csname R@tin_simclr_sub_f0.1_e100:seen_cdnv\endcsname{4.91}
\expandafter\def\csname R@tin_simclr_sub_f0.1_e100:seen_cdnv:n\endcsname{3}
\expandafter\def\csname R@tin_simclr_sub_f0.1_e100:seen_cdnv:pm\endcsname{4.91\,$\pm$\,0.09}
\expandafter\def\csname R@tin_simclr_sub_f0.1_e100:test_cdnv\endcsname{5.46}
\expandafter\def\csname R@tin_simclr_sub_f0.1_e100:test_cdnv:n\endcsname{3}
\expandafter\def\csname R@tin_simclr_sub_f0.1_e100:test_cdnv:pm\endcsname{5.46\,$\pm$\,0.06}
\expandafter\def\csname R@tin_simclr_sub_f0.1_e100:time\endcsname{70}
\expandafter\def\csname R@tin_simclr_sub_f0.1_e200:cdnv_lab\endcsname{6.59}
\expandafter\def\csname R@tin_simclr_sub_f0.1_e200:cdnv_lab:n\endcsname{3}
\expandafter\def\csname R@tin_simclr_sub_f0.1_e200:cdnv_lab:pm\endcsname{6.59\,$\pm$\,0.10}
\expandafter\def\csname R@tin_simclr_sub_f0.1_e200:cdnv_rest\endcsname{10.39}
\expandafter\def\csname R@tin_simclr_sub_f0.1_e200:cdnv_rest:n\endcsname{3}
\expandafter\def\csname R@tin_simclr_sub_f0.1_e200:cdnv_rest:pm\endcsname{10.39\,$\pm$\,0.25}
\expandafter\def\csname R@tin_simclr_sub_f0.1_e200:cdnv_test\endcsname{6.92}
\expandafter\def\csname R@tin_simclr_sub_f0.1_e200:cdnv_test:n\endcsname{3}
\expandafter\def\csname R@tin_simclr_sub_f0.1_e200:cdnv_test:pm\endcsname{6.92\,$\pm$\,0.10}
\expandafter\def\csname R@tin_simclr_sub_f0.1_e200:cka_hist\endcsname{0.06}
\expandafter\def\csname R@tin_simclr_sub_f0.1_e200:cka_hist:n\endcsname{3}
\expandafter\def\csname R@tin_simclr_sub_f0.1_e200:cka_hist:pm\endcsname{0.06\,$\pm$\,0.00}
\expandafter\def\csname R@tin_simclr_sub_f0.1_e200:cka_label\endcsname{0.09}
\expandafter\def\csname R@tin_simclr_sub_f0.1_e200:cka_label:n\endcsname{3}
\expandafter\def\csname R@tin_simclr_sub_f0.1_e200:cka_label:pm\endcsname{0.09\,$\pm$\,0.00}
\expandafter\def\csname R@tin_simclr_sub_f0.1_e200:ft\endcsname{26.2}
\expandafter\def\csname R@tin_simclr_sub_f0.1_e200:ft:n\endcsname{3}
\expandafter\def\csname R@tin_simclr_sub_f0.1_e200:ft:pm\endcsname{26.2\,$\pm$\,0.5}
\expandafter\def\csname R@tin_simclr_sub_f0.1_e200:heldout_cdnv\endcsname{10.39}
\expandafter\def\csname R@tin_simclr_sub_f0.1_e200:heldout_cdnv:n\endcsname{3}
\expandafter\def\csname R@tin_simclr_sub_f0.1_e200:heldout_cdnv:pm\endcsname{10.39\,$\pm$\,0.25}
\expandafter\def\csname R@tin_simclr_sub_f0.1_e200:knn\endcsname{16.6}
\expandafter\def\csname R@tin_simclr_sub_f0.1_e200:knn:n\endcsname{3}
\expandafter\def\csname R@tin_simclr_sub_f0.1_e200:knn:pm\endcsname{16.6\,$\pm$\,0.1}
\expandafter\def\csname R@tin_simclr_sub_f0.1_e200:linear_acc_gray\endcsname{21.1}
\expandafter\def\csname R@tin_simclr_sub_f0.1_e200:linear_acc_gray:n\endcsname{3}
\expandafter\def\csname R@tin_simclr_sub_f0.1_e200:linear_acc_gray:pm\endcsname{21.1\,$\pm$\,0.1}
\expandafter\def\csname R@tin_simclr_sub_f0.1_e200:lp5\endcsname{14.2}
\expandafter\def\csname R@tin_simclr_sub_f0.1_e200:lp50\endcsname{21.8}
\expandafter\def\csname R@tin_simclr_sub_f0.1_e200:lp50:n\endcsname{3}
\expandafter\def\csname R@tin_simclr_sub_f0.1_e200:lp50:pm\endcsname{21.8\,$\pm$\,0.1}
\expandafter\def\csname R@tin_simclr_sub_f0.1_e200:lp5:n\endcsname{3}
\expandafter\def\csname R@tin_simclr_sub_f0.1_e200:lp5:pm\endcsname{14.2\,$\pm$\,0.2}
\expandafter\def\csname R@tin_simclr_sub_f0.1_e200:lp5_train\endcsname{31.9}
\expandafter\def\csname R@tin_simclr_sub_f0.1_e200:lp5_train:n\endcsname{3}
\expandafter\def\csname R@tin_simclr_sub_f0.1_e200:lp5_train:pm\endcsname{31.9\,$\pm$\,0.4}
\expandafter\def\csname R@tin_simclr_sub_f0.1_e200:seen_cdnv\endcsname{6.59}
\expandafter\def\csname R@tin_simclr_sub_f0.1_e200:seen_cdnv:n\endcsname{3}
\expandafter\def\csname R@tin_simclr_sub_f0.1_e200:seen_cdnv:pm\endcsname{6.59\,$\pm$\,0.10}
\expandafter\def\csname R@tin_simclr_sub_f0.1_e200:test_cdnv\endcsname{6.92}
\expandafter\def\csname R@tin_simclr_sub_f0.1_e200:test_cdnv:n\endcsname{3}
\expandafter\def\csname R@tin_simclr_sub_f0.1_e200:test_cdnv:pm\endcsname{6.92\,$\pm$\,0.10}
\expandafter\def\csname R@tin_simclr_sub_f0.1_e200:time\endcsname{138}
\expandafter\def\csname R@tin_supcon_lab_f0.1_e100:cdnv_lab\endcsname{1.67}
\expandafter\def\csname R@tin_supcon_lab_f0.1_e100:cdnv_lab:n\endcsname{3}
\expandafter\def\csname R@tin_supcon_lab_f0.1_e100:cdnv_lab:pm\endcsname{1.67\,$\pm$\,0.08}
\expandafter\def\csname R@tin_supcon_lab_f0.1_e100:cdnv_rest\endcsname{6.30}
\expandafter\def\csname R@tin_supcon_lab_f0.1_e100:cdnv_rest:n\endcsname{3}
\expandafter\def\csname R@tin_supcon_lab_f0.1_e100:cdnv_rest:pm\endcsname{6.30\,$\pm$\,0.13}
\expandafter\def\csname R@tin_supcon_lab_f0.1_e100:cdnv_test\endcsname{4.91}
\expandafter\def\csname R@tin_supcon_lab_f0.1_e100:cdnv_test:n\endcsname{3}
\expandafter\def\csname R@tin_supcon_lab_f0.1_e100:cdnv_test:pm\endcsname{4.91\,$\pm$\,0.08}
\expandafter\def\csname R@tin_supcon_lab_f0.1_e100:cka_hist\endcsname{0.11}
\expandafter\def\csname R@tin_supcon_lab_f0.1_e100:cka_hist:n\endcsname{3}
\expandafter\def\csname R@tin_supcon_lab_f0.1_e100:cka_hist:pm\endcsname{0.11\,$\pm$\,0.00}
\expandafter\def\csname R@tin_supcon_lab_f0.1_e100:cka_label\endcsname{0.10}
\expandafter\def\csname R@tin_supcon_lab_f0.1_e100:cka_label:n\endcsname{3}
\expandafter\def\csname R@tin_supcon_lab_f0.1_e100:cka_label:pm\endcsname{0.10\,$\pm$\,0.00}
\expandafter\def\csname R@tin_supcon_lab_f0.1_e100:ft\endcsname{28.6}
\expandafter\def\csname R@tin_supcon_lab_f0.1_e100:ft:n\endcsname{3}
\expandafter\def\csname R@tin_supcon_lab_f0.1_e100:ft:pm\endcsname{28.6\,$\pm$\,1.0}
\expandafter\def\csname R@tin_supcon_lab_f0.1_e100:heldout_cdnv\endcsname{6.30}
\expandafter\def\csname R@tin_supcon_lab_f0.1_e100:heldout_cdnv:n\endcsname{3}
\expandafter\def\csname R@tin_supcon_lab_f0.1_e100:heldout_cdnv:pm\endcsname{6.30\,$\pm$\,0.13}
\expandafter\def\csname R@tin_supcon_lab_f0.1_e100:knn\endcsname{33.2}
\expandafter\def\csname R@tin_supcon_lab_f0.1_e100:knn:n\endcsname{3}
\expandafter\def\csname R@tin_supcon_lab_f0.1_e100:knn:pm\endcsname{33.2\,$\pm$\,0.4}
\expandafter\def\csname R@tin_supcon_lab_f0.1_e100:linear_acc_gray\endcsname{33.0}
\expandafter\def\csname R@tin_supcon_lab_f0.1_e100:linear_acc_gray:n\endcsname{3}
\expandafter\def\csname R@tin_supcon_lab_f0.1_e100:linear_acc_gray:pm\endcsname{33.0\,$\pm$\,0.2}
\expandafter\def\csname R@tin_supcon_lab_f0.1_e100:lp5\endcsname{26.6}
\expandafter\def\csname R@tin_supcon_lab_f0.1_e100:lp50\endcsname{35.6}
\expandafter\def\csname R@tin_supcon_lab_f0.1_e100:lp50:n\endcsname{3}
\expandafter\def\csname R@tin_supcon_lab_f0.1_e100:lp50:pm\endcsname{35.6\,$\pm$\,0.2}
\expandafter\def\csname R@tin_supcon_lab_f0.1_e100:lp5:n\endcsname{3}
\expandafter\def\csname R@tin_supcon_lab_f0.1_e100:lp5:pm\endcsname{26.6\,$\pm$\,0.2}
\expandafter\def\csname R@tin_supcon_lab_f0.1_e100:lp5_train\endcsname{100.0}
\expandafter\def\csname R@tin_supcon_lab_f0.1_e100:lp5_train:n\endcsname{3}
\expandafter\def\csname R@tin_supcon_lab_f0.1_e100:lp5_train:pm\endcsname{100.0\,$\pm$\,0.0}
\expandafter\def\csname R@tin_supcon_lab_f0.1_e100:seen_cdnv\endcsname{1.67}
\expandafter\def\csname R@tin_supcon_lab_f0.1_e100:seen_cdnv:n\endcsname{3}
\expandafter\def\csname R@tin_supcon_lab_f0.1_e100:seen_cdnv:pm\endcsname{1.67\,$\pm$\,0.08}
\expandafter\def\csname R@tin_supcon_lab_f0.1_e100:test_cdnv\endcsname{4.91}
\expandafter\def\csname R@tin_supcon_lab_f0.1_e100:test_cdnv:n\endcsname{3}
\expandafter\def\csname R@tin_supcon_lab_f0.1_e100:test_cdnv:pm\endcsname{4.91\,$\pm$\,0.08}
\expandafter\def\csname R@tin_supcon_lab_f0.1_e100:time\endcsname{70}
\expandafter\def\csname R@tin_supcon_lab_f0.1_e200:cdnv_lab\endcsname{1.69}
\expandafter\def\csname R@tin_supcon_lab_f0.1_e200:cdnv_lab:n\endcsname{3}
\expandafter\def\csname R@tin_supcon_lab_f0.1_e200:cdnv_lab:pm\endcsname{1.69\,$\pm$\,0.06}
\expandafter\def\csname R@tin_supcon_lab_f0.1_e200:cdnv_rest\endcsname{6.95}
\expandafter\def\csname R@tin_supcon_lab_f0.1_e200:cdnv_rest:n\endcsname{3}
\expandafter\def\csname R@tin_supcon_lab_f0.1_e200:cdnv_rest:pm\endcsname{6.95\,$\pm$\,0.09}
\expandafter\def\csname R@tin_supcon_lab_f0.1_e200:cdnv_test\endcsname{5.25}
\expandafter\def\csname R@tin_supcon_lab_f0.1_e200:cdnv_test:n\endcsname{3}
\expandafter\def\csname R@tin_supcon_lab_f0.1_e200:cdnv_test:pm\endcsname{5.25\,$\pm$\,0.04}
\expandafter\def\csname R@tin_supcon_lab_f0.1_e200:cka_hist\endcsname{0.10}
\expandafter\def\csname R@tin_supcon_lab_f0.1_e200:cka_hist:n\endcsname{3}
\expandafter\def\csname R@tin_supcon_lab_f0.1_e200:cka_hist:pm\endcsname{0.10\,$\pm$\,0.01}
\expandafter\def\csname R@tin_supcon_lab_f0.1_e200:cka_label\endcsname{0.10}
\expandafter\def\csname R@tin_supcon_lab_f0.1_e200:cka_label:n\endcsname{3}
\expandafter\def\csname R@tin_supcon_lab_f0.1_e200:cka_label:pm\endcsname{0.10\,$\pm$\,0.00}
\expandafter\def\csname R@tin_supcon_lab_f0.1_e200:ft\endcsname{28.4}
\expandafter\def\csname R@tin_supcon_lab_f0.1_e200:ft:n\endcsname{3}
\expandafter\def\csname R@tin_supcon_lab_f0.1_e200:ft:pm\endcsname{28.4\,$\pm$\,0.1}
\expandafter\def\csname R@tin_supcon_lab_f0.1_e200:heldout_cdnv\endcsname{6.95}
\expandafter\def\csname R@tin_supcon_lab_f0.1_e200:heldout_cdnv:n\endcsname{3}
\expandafter\def\csname R@tin_supcon_lab_f0.1_e200:heldout_cdnv:pm\endcsname{6.95\,$\pm$\,0.09}
\expandafter\def\csname R@tin_supcon_lab_f0.1_e200:knn\endcsname{32.8}
\expandafter\def\csname R@tin_supcon_lab_f0.1_e200:knn:n\endcsname{3}
\expandafter\def\csname R@tin_supcon_lab_f0.1_e200:knn:pm\endcsname{32.8\,$\pm$\,0.5}
\expandafter\def\csname R@tin_supcon_lab_f0.1_e200:linear_acc_gray\endcsname{33.2}
\expandafter\def\csname R@tin_supcon_lab_f0.1_e200:linear_acc_gray:n\endcsname{3}
\expandafter\def\csname R@tin_supcon_lab_f0.1_e200:linear_acc_gray:pm\endcsname{33.2\,$\pm$\,0.4}
\expandafter\def\csname R@tin_supcon_lab_f0.1_e200:lp5\endcsname{26.4}
\expandafter\def\csname R@tin_supcon_lab_f0.1_e200:lp50\endcsname{35.3}
\expandafter\def\csname R@tin_supcon_lab_f0.1_e200:lp50:n\endcsname{3}
\expandafter\def\csname R@tin_supcon_lab_f0.1_e200:lp50:pm\endcsname{35.3\,$\pm$\,0.2}
\expandafter\def\csname R@tin_supcon_lab_f0.1_e200:lp5:n\endcsname{3}
\expandafter\def\csname R@tin_supcon_lab_f0.1_e200:lp5:pm\endcsname{26.4\,$\pm$\,0.4}
\expandafter\def\csname R@tin_supcon_lab_f0.1_e200:lp5_train\endcsname{100.0}
\expandafter\def\csname R@tin_supcon_lab_f0.1_e200:lp5_train:n\endcsname{3}
\expandafter\def\csname R@tin_supcon_lab_f0.1_e200:lp5_train:pm\endcsname{100.0\,$\pm$\,0.0}
\expandafter\def\csname R@tin_supcon_lab_f0.1_e200:seen_cdnv\endcsname{1.69}
\expandafter\def\csname R@tin_supcon_lab_f0.1_e200:seen_cdnv:n\endcsname{3}
\expandafter\def\csname R@tin_supcon_lab_f0.1_e200:seen_cdnv:pm\endcsname{1.69\,$\pm$\,0.06}
\expandafter\def\csname R@tin_supcon_lab_f0.1_e200:test_cdnv\endcsname{5.25}
\expandafter\def\csname R@tin_supcon_lab_f0.1_e200:test_cdnv:n\endcsname{3}
\expandafter\def\csname R@tin_supcon_lab_f0.1_e200:test_cdnv:pm\endcsname{5.25\,$\pm$\,0.04}
\expandafter\def\csname R@tin_supcon_lab_f0.1_e200:time\endcsname{138}
\expandafter\def\csname R@tin_union_f0.1_e100:cdnv_lab\endcsname{0.98}
\expandafter\def\csname R@tin_union_f0.1_e100:cdnv_lab:n\endcsname{3}
\expandafter\def\csname R@tin_union_f0.1_e100:cdnv_lab:pm\endcsname{0.98\,$\pm$\,0.02}
\expandafter\def\csname R@tin_union_f0.1_e100:cdnv_rest\endcsname{3.35}
\expandafter\def\csname R@tin_union_f0.1_e100:cdnv_rest:n\endcsname{3}
\expandafter\def\csname R@tin_union_f0.1_e100:cdnv_rest:pm\endcsname{3.35\,$\pm$\,0.03}
\expandafter\def\csname R@tin_union_f0.1_e100:cdnv_test\endcsname{2.87}
\expandafter\def\csname R@tin_union_f0.1_e100:cdnv_test:n\endcsname{3}
\expandafter\def\csname R@tin_union_f0.1_e100:cdnv_test:pm\endcsname{2.87\,$\pm$\,0.03}
\expandafter\def\csname R@tin_union_f0.1_e100:cka_hist\endcsname{0.14}
\expandafter\def\csname R@tin_union_f0.1_e100:cka_hist:n\endcsname{3}
\expandafter\def\csname R@tin_union_f0.1_e100:cka_hist:pm\endcsname{0.14\,$\pm$\,0.00}
\expandafter\def\csname R@tin_union_f0.1_e100:cka_label\endcsname{0.13}
\expandafter\def\csname R@tin_union_f0.1_e100:cka_label:n\endcsname{3}
\expandafter\def\csname R@tin_union_f0.1_e100:cka_label:pm\endcsname{0.13\,$\pm$\,0.00}
\expandafter\def\csname R@tin_union_f0.1_e100:ft\endcsname{33.6}
\expandafter\def\csname R@tin_union_f0.1_e100:ft:n\endcsname{3}
\expandafter\def\csname R@tin_union_f0.1_e100:ft:pm\endcsname{33.6\,$\pm$\,0.4}
\expandafter\def\csname R@tin_union_f0.1_e100:knn\endcsname{35.4}
\expandafter\def\csname R@tin_union_f0.1_e100:knn:n\endcsname{3}
\expandafter\def\csname R@tin_union_f0.1_e100:knn:pm\endcsname{35.4\,$\pm$\,0.4}
\expandafter\def\csname R@tin_union_f0.1_e100:linear_acc_gray\endcsname{37.6}
\expandafter\def\csname R@tin_union_f0.1_e100:linear_acc_gray:n\endcsname{3}
\expandafter\def\csname R@tin_union_f0.1_e100:linear_acc_gray:pm\endcsname{37.6\,$\pm$\,0.4}
\expandafter\def\csname R@tin_union_f0.1_e100:lp5\endcsname{28.9}
\expandafter\def\csname R@tin_union_f0.1_e100:lp50\endcsname{40.2}
\expandafter\def\csname R@tin_union_f0.1_e100:lp50:n\endcsname{3}
\expandafter\def\csname R@tin_union_f0.1_e100:lp50:pm\endcsname{40.2\,$\pm$\,0.2}
\expandafter\def\csname R@tin_union_f0.1_e100:lp5:n\endcsname{3}
\expandafter\def\csname R@tin_union_f0.1_e100:lp5:pm\endcsname{28.9\,$\pm$\,0.3}
\expandafter\def\csname R@tin_union_f0.1_e100:lp5_train\endcsname{98.7}
\expandafter\def\csname R@tin_union_f0.1_e100:lp5_train:n\endcsname{3}
\expandafter\def\csname R@tin_union_f0.1_e100:lp5_train:pm\endcsname{98.7\,$\pm$\,1.1}
\expandafter\def\csname R@tin_union_f0.1_e100:seen_cdnv\endcsname{3.00}
\expandafter\def\csname R@tin_union_f0.1_e100:seen_cdnv:n\endcsname{3}
\expandafter\def\csname R@tin_union_f0.1_e100:seen_cdnv:pm\endcsname{3.00\,$\pm$\,0.03}
\expandafter\def\csname R@tin_union_f0.1_e100:test_cdnv\endcsname{2.87}
\expandafter\def\csname R@tin_union_f0.1_e100:test_cdnv:n\endcsname{3}
\expandafter\def\csname R@tin_union_f0.1_e100:test_cdnv:pm\endcsname{2.87\,$\pm$\,0.03}
\expandafter\def\csname R@tin_union_f0.1_e100:time\endcsname{70}
\expandafter\def\csname R@tin_union_f0.1_e200:cdnv_lab\endcsname{0.58}
\expandafter\def\csname R@tin_union_f0.1_e200:cdnv_lab:n\endcsname{3}
\expandafter\def\csname R@tin_union_f0.1_e200:cdnv_lab:pm\endcsname{0.58\,$\pm$\,0.02}
\expandafter\def\csname R@tin_union_f0.1_e200:cdnv_rest\endcsname{3.02}
\expandafter\def\csname R@tin_union_f0.1_e200:cdnv_rest:n\endcsname{3}
\expandafter\def\csname R@tin_union_f0.1_e200:cdnv_rest:pm\endcsname{3.02\,$\pm$\,0.02}
\expandafter\def\csname R@tin_union_f0.1_e200:cdnv_test\endcsname{2.61}
\expandafter\def\csname R@tin_union_f0.1_e200:cdnv_test:n\endcsname{3}
\expandafter\def\csname R@tin_union_f0.1_e200:cdnv_test:pm\endcsname{2.61\,$\pm$\,0.03}
\expandafter\def\csname R@tin_union_f0.1_e200:cka_hist\endcsname{0.14}
\expandafter\def\csname R@tin_union_f0.1_e200:cka_hist:n\endcsname{3}
\expandafter\def\csname R@tin_union_f0.1_e200:cka_hist:pm\endcsname{0.14\,$\pm$\,0.00}
\expandafter\def\csname R@tin_union_f0.1_e200:cka_label\endcsname{0.11}
\expandafter\def\csname R@tin_union_f0.1_e200:cka_label:n\endcsname{3}
\expandafter\def\csname R@tin_union_f0.1_e200:cka_label:pm\endcsname{0.11\,$\pm$\,0.00}
\expandafter\def\csname R@tin_union_f0.1_e200:ft\endcsname{30.3}
\expandafter\def\csname R@tin_union_f0.1_e200:ft:n\endcsname{3}
\expandafter\def\csname R@tin_union_f0.1_e200:ft:pm\endcsname{30.3\,$\pm$\,0.9}
\expandafter\def\csname R@tin_union_f0.1_e200:knn\endcsname{33.9}
\expandafter\def\csname R@tin_union_f0.1_e200:knn:n\endcsname{3}
\expandafter\def\csname R@tin_union_f0.1_e200:knn:pm\endcsname{33.9\,$\pm$\,0.1}
\expandafter\def\csname R@tin_union_f0.1_e200:linear_acc_gray\endcsname{37.4}
\expandafter\def\csname R@tin_union_f0.1_e200:linear_acc_gray:n\endcsname{3}
\expandafter\def\csname R@tin_union_f0.1_e200:linear_acc_gray:pm\endcsname{37.4\,$\pm$\,0.4}
\expandafter\def\csname R@tin_union_f0.1_e200:lp5\endcsname{21.5}
\expandafter\def\csname R@tin_union_f0.1_e200:lp50\endcsname{39.5}
\expandafter\def\csname R@tin_union_f0.1_e200:lp50:n\endcsname{3}
\expandafter\def\csname R@tin_union_f0.1_e200:lp50:pm\endcsname{39.5\,$\pm$\,0.2}
\expandafter\def\csname R@tin_union_f0.1_e200:lp5:n\endcsname{3}
\expandafter\def\csname R@tin_union_f0.1_e200:lp5:pm\endcsname{21.5\,$\pm$\,1.0}
\expandafter\def\csname R@tin_union_f0.1_e200:lp5_train\endcsname{100.0}
\expandafter\def\csname R@tin_union_f0.1_e200:lp5_train:n\endcsname{3}
\expandafter\def\csname R@tin_union_f0.1_e200:lp5_train:pm\endcsname{100.0\,$\pm$\,0.0}
\expandafter\def\csname R@tin_union_f0.1_e200:seen_cdnv\endcsname{2.81}
\expandafter\def\csname R@tin_union_f0.1_e200:seen_cdnv:n\endcsname{3}
\expandafter\def\csname R@tin_union_f0.1_e200:seen_cdnv:pm\endcsname{2.81\,$\pm$\,0.02}
\expandafter\def\csname R@tin_union_f0.1_e200:test_cdnv\endcsname{2.61}
\expandafter\def\csname R@tin_union_f0.1_e200:test_cdnv:n\endcsname{3}
\expandafter\def\csname R@tin_union_f0.1_e200:test_cdnv:pm\endcsname{2.61\,$\pm$\,0.03}
\expandafter\def\csname R@tin_union_f0.1_e200:time\endcsname{138}
\expandafter\def\csname R@twostage_simclr100_supcon100:cdnv_lab\endcsname{0.23}
\expandafter\def\csname R@twostage_simclr100_supcon100:cdnv_lab:n\endcsname{3}
\expandafter\def\csname R@twostage_simclr100_supcon100:cdnv_lab:pm\endcsname{0.23\,$\pm$\,0.01}
\expandafter\def\csname R@twostage_simclr100_supcon100:cdnv_rest\endcsname{0.57}
\expandafter\def\csname R@twostage_simclr100_supcon100:cdnv_rest:n\endcsname{3}
\expandafter\def\csname R@twostage_simclr100_supcon100:cdnv_rest:pm\endcsname{0.57\,$\pm$\,0.02}
\expandafter\def\csname R@twostage_simclr100_supcon100:cdnv_test\endcsname{0.59}
\expandafter\def\csname R@twostage_simclr100_supcon100:cdnv_test:n\endcsname{3}
\expandafter\def\csname R@twostage_simclr100_supcon100:cdnv_test:pm\endcsname{0.59\,$\pm$\,0.02}
\expandafter\def\csname R@twostage_simclr100_supcon100:cka_hist\endcsname{0.15}
\expandafter\def\csname R@twostage_simclr100_supcon100:cka_hist:n\endcsname{3}
\expandafter\def\csname R@twostage_simclr100_supcon100:cka_hist:pm\endcsname{0.15\,$\pm$\,0.00}
\expandafter\def\csname R@twostage_simclr100_supcon100:cka_label\endcsname{0.59}
\expandafter\def\csname R@twostage_simclr100_supcon100:cka_label:n\endcsname{3}
\expandafter\def\csname R@twostage_simclr100_supcon100:cka_label:pm\endcsname{0.59\,$\pm$\,0.01}
\expandafter\def\csname R@twostage_simclr100_supcon100:ft\endcsname{84.7}
\expandafter\def\csname R@twostage_simclr100_supcon100:ft:n\endcsname{3}
\expandafter\def\csname R@twostage_simclr100_supcon100:ft:pm\endcsname{84.7\,$\pm$\,0.2}
\expandafter\def\csname R@twostage_simclr100_supcon100:heldout_cdnv\endcsname{0.57}
\expandafter\def\csname R@twostage_simclr100_supcon100:heldout_cdnv:n\endcsname{3}
\expandafter\def\csname R@twostage_simclr100_supcon100:heldout_cdnv:pm\endcsname{0.57\,$\pm$\,0.02}
\expandafter\def\csname R@twostage_simclr100_supcon100:knn\endcsname{83.8}
\expandafter\def\csname R@twostage_simclr100_supcon100:knn:n\endcsname{3}
\expandafter\def\csname R@twostage_simclr100_supcon100:knn:pm\endcsname{83.8\,$\pm$\,0.3}
\expandafter\def\csname R@twostage_simclr100_supcon100:linear_acc_gray\endcsname{83.6}
\expandafter\def\csname R@twostage_simclr100_supcon100:linear_acc_gray:n\endcsname{3}
\expandafter\def\csname R@twostage_simclr100_supcon100:linear_acc_gray:pm\endcsname{83.6\,$\pm$\,0.5}
\expandafter\def\csname R@twostage_simclr100_supcon100:lp5\endcsname{82.9}
\expandafter\def\csname R@twostage_simclr100_supcon100:lp50\endcsname{85.2}
\expandafter\def\csname R@twostage_simclr100_supcon100:lp50:n\endcsname{3}
\expandafter\def\csname R@twostage_simclr100_supcon100:lp50:pm\endcsname{85.2\,$\pm$\,0.3}
\expandafter\def\csname R@twostage_simclr100_supcon100:lp5:n\endcsname{3}
\expandafter\def\csname R@twostage_simclr100_supcon100:lp5:pm\endcsname{82.9\,$\pm$\,0.4}
\expandafter\def\csname R@twostage_simclr100_supcon100:lp5_train\endcsname{100.0}
\expandafter\def\csname R@twostage_simclr100_supcon100:lp5_train:n\endcsname{3}
\expandafter\def\csname R@twostage_simclr100_supcon100:lp5_train:pm\endcsname{100.0\,$\pm$\,0.0}
\expandafter\def\csname R@twostage_simclr100_supcon100:seen_cdnv\endcsname{0.23}
\expandafter\def\csname R@twostage_simclr100_supcon100:seen_cdnv:n\endcsname{3}
\expandafter\def\csname R@twostage_simclr100_supcon100:seen_cdnv:pm\endcsname{0.23\,$\pm$\,0.01}
\expandafter\def\csname R@twostage_simclr100_supcon100:test_cdnv\endcsname{0.59}
\expandafter\def\csname R@twostage_simclr100_supcon100:test_cdnv:n\endcsname{3}
\expandafter\def\csname R@twostage_simclr100_supcon100:test_cdnv:pm\endcsname{0.59\,$\pm$\,0.02}
\expandafter\def\csname R@twostage_simclr100_supcon100:time\endcsname{12}
\expandafter\def\csname R@twostage_simclr100_supcon25:cdnv_lab\endcsname{0.24}
\expandafter\def\csname R@twostage_simclr100_supcon25:cdnv_lab:n\endcsname{3}
\expandafter\def\csname R@twostage_simclr100_supcon25:cdnv_lab:pm\endcsname{0.24\,$\pm$\,0.01}
\expandafter\def\csname R@twostage_simclr100_supcon25:cdnv_rest\endcsname{0.52}
\expandafter\def\csname R@twostage_simclr100_supcon25:cdnv_rest:n\endcsname{3}
\expandafter\def\csname R@twostage_simclr100_supcon25:cdnv_rest:pm\endcsname{0.52\,$\pm$\,0.01}
\expandafter\def\csname R@twostage_simclr100_supcon25:cdnv_test\endcsname{0.53}
\expandafter\def\csname R@twostage_simclr100_supcon25:cdnv_test:n\endcsname{3}
\expandafter\def\csname R@twostage_simclr100_supcon25:cdnv_test:pm\endcsname{0.53\,$\pm$\,0.00}
\expandafter\def\csname R@twostage_simclr100_supcon25:cka_hist\endcsname{0.16}
\expandafter\def\csname R@twostage_simclr100_supcon25:cka_hist:n\endcsname{3}
\expandafter\def\csname R@twostage_simclr100_supcon25:cka_hist:pm\endcsname{0.16\,$\pm$\,0.01}
\expandafter\def\csname R@twostage_simclr100_supcon25:cka_label\endcsname{0.60}
\expandafter\def\csname R@twostage_simclr100_supcon25:cka_label:n\endcsname{3}
\expandafter\def\csname R@twostage_simclr100_supcon25:cka_label:pm\endcsname{0.60\,$\pm$\,0.00}
\expandafter\def\csname R@twostage_simclr100_supcon25:ft\endcsname{85.8}
\expandafter\def\csname R@twostage_simclr100_supcon25:ft:n\endcsname{3}
\expandafter\def\csname R@twostage_simclr100_supcon25:ft:pm\endcsname{85.8\,$\pm$\,0.2}
\expandafter\def\csname R@twostage_simclr100_supcon25:heldout_cdnv\endcsname{0.52}
\expandafter\def\csname R@twostage_simclr100_supcon25:heldout_cdnv:n\endcsname{3}
\expandafter\def\csname R@twostage_simclr100_supcon25:heldout_cdnv:pm\endcsname{0.52\,$\pm$\,0.01}
\expandafter\def\csname R@twostage_simclr100_supcon25:knn\endcsname{85.2}
\expandafter\def\csname R@twostage_simclr100_supcon25:knn:n\endcsname{3}
\expandafter\def\csname R@twostage_simclr100_supcon25:knn:pm\endcsname{85.2\,$\pm$\,0.2}
\expandafter\def\csname R@twostage_simclr100_supcon25:linear_acc_gray\endcsname{84.4}
\expandafter\def\csname R@twostage_simclr100_supcon25:linear_acc_gray:n\endcsname{3}
\expandafter\def\csname R@twostage_simclr100_supcon25:linear_acc_gray:pm\endcsname{84.4\,$\pm$\,0.4}
\expandafter\def\csname R@twostage_simclr100_supcon25:lp5\endcsname{84.3}
\expandafter\def\csname R@twostage_simclr100_supcon25:lp50\endcsname{86.1}
\expandafter\def\csname R@twostage_simclr100_supcon25:lp50:n\endcsname{3}
\expandafter\def\csname R@twostage_simclr100_supcon25:lp50:pm\endcsname{86.1\,$\pm$\,0.2}
\expandafter\def\csname R@twostage_simclr100_supcon25:lp5:n\endcsname{3}
\expandafter\def\csname R@twostage_simclr100_supcon25:lp5:pm\endcsname{84.3\,$\pm$\,0.1}
\expandafter\def\csname R@twostage_simclr100_supcon25:lp5_train\endcsname{100.0}
\expandafter\def\csname R@twostage_simclr100_supcon25:lp5_train:n\endcsname{3}
\expandafter\def\csname R@twostage_simclr100_supcon25:lp5_train:pm\endcsname{100.0\,$\pm$\,0.0}
\expandafter\def\csname R@twostage_simclr100_supcon25:seen_cdnv\endcsname{0.24}
\expandafter\def\csname R@twostage_simclr100_supcon25:seen_cdnv:n\endcsname{3}
\expandafter\def\csname R@twostage_simclr100_supcon25:seen_cdnv:pm\endcsname{0.24\,$\pm$\,0.01}
\expandafter\def\csname R@twostage_simclr100_supcon25:test_cdnv\endcsname{0.53}
\expandafter\def\csname R@twostage_simclr100_supcon25:test_cdnv:n\endcsname{3}
\expandafter\def\csname R@twostage_simclr100_supcon25:test_cdnv:pm\endcsname{0.53\,$\pm$\,0.00}
\expandafter\def\csname R@twostage_simclr100_supcon25:time\endcsname{3}
\expandafter\def\csname R@twostage_simclr100_supcon25_lr0.005:cdnv_lab\endcsname{0.33}
\expandafter\def\csname R@twostage_simclr100_supcon25_lr0.005:cdnv_lab:n\endcsname{1}
\expandafter\def\csname R@twostage_simclr100_supcon25_lr0.005:cdnv_lab:pm\endcsname{0.33}
\expandafter\def\csname R@twostage_simclr100_supcon25_lr0.005:cdnv_rest\endcsname{0.55}
\expandafter\def\csname R@twostage_simclr100_supcon25_lr0.005:cdnv_rest:n\endcsname{1}
\expandafter\def\csname R@twostage_simclr100_supcon25_lr0.005:cdnv_rest:pm\endcsname{0.55}
\expandafter\def\csname R@twostage_simclr100_supcon25_lr0.005:cdnv_test\endcsname{0.57}
\expandafter\def\csname R@twostage_simclr100_supcon25_lr0.005:cdnv_test:n\endcsname{1}
\expandafter\def\csname R@twostage_simclr100_supcon25_lr0.005:cdnv_test:pm\endcsname{0.57}
\expandafter\def\csname R@twostage_simclr100_supcon25_lr0.005:cka_hist\endcsname{0.15}
\expandafter\def\csname R@twostage_simclr100_supcon25_lr0.005:cka_hist:n\endcsname{1}
\expandafter\def\csname R@twostage_simclr100_supcon25_lr0.005:cka_hist:pm\endcsname{0.15}
\expandafter\def\csname R@twostage_simclr100_supcon25_lr0.005:cka_label\endcsname{0.55}
\expandafter\def\csname R@twostage_simclr100_supcon25_lr0.005:cka_label:n\endcsname{1}
\expandafter\def\csname R@twostage_simclr100_supcon25_lr0.005:cka_label:pm\endcsname{0.55}
\expandafter\def\csname R@twostage_simclr100_supcon25_lr0.005:heldout_cdnv\endcsname{0.55}
\expandafter\def\csname R@twostage_simclr100_supcon25_lr0.005:heldout_cdnv:n\endcsname{1}
\expandafter\def\csname R@twostage_simclr100_supcon25_lr0.005:heldout_cdnv:pm\endcsname{0.55}
\expandafter\def\csname R@twostage_simclr100_supcon25_lr0.005:knn\endcsname{85.7}
\expandafter\def\csname R@twostage_simclr100_supcon25_lr0.005:knn:n\endcsname{1}
\expandafter\def\csname R@twostage_simclr100_supcon25_lr0.005:knn:pm\endcsname{85.7}
\expandafter\def\csname R@twostage_simclr100_supcon25_lr0.005:linear_acc_gray\endcsname{84.8}
\expandafter\def\csname R@twostage_simclr100_supcon25_lr0.005:linear_acc_gray:n\endcsname{1}
\expandafter\def\csname R@twostage_simclr100_supcon25_lr0.005:linear_acc_gray:pm\endcsname{84.8}
\expandafter\def\csname R@twostage_simclr100_supcon25_lr0.005:lp5\endcsname{84.7}
\expandafter\def\csname R@twostage_simclr100_supcon25_lr0.005:lp50\endcsname{86.4}
\expandafter\def\csname R@twostage_simclr100_supcon25_lr0.005:lp50:n\endcsname{1}
\expandafter\def\csname R@twostage_simclr100_supcon25_lr0.005:lp50:pm\endcsname{86.4}
\expandafter\def\csname R@twostage_simclr100_supcon25_lr0.005:lp5:n\endcsname{1}
\expandafter\def\csname R@twostage_simclr100_supcon25_lr0.005:lp5:pm\endcsname{84.7}
\expandafter\def\csname R@twostage_simclr100_supcon25_lr0.005:lp5_train\endcsname{100.0}
\expandafter\def\csname R@twostage_simclr100_supcon25_lr0.005:lp5_train:n\endcsname{1}
\expandafter\def\csname R@twostage_simclr100_supcon25_lr0.005:lp5_train:pm\endcsname{100.0}
\expandafter\def\csname R@twostage_simclr100_supcon25_lr0.005:seen_cdnv\endcsname{0.33}
\expandafter\def\csname R@twostage_simclr100_supcon25_lr0.005:seen_cdnv:n\endcsname{1}
\expandafter\def\csname R@twostage_simclr100_supcon25_lr0.005:seen_cdnv:pm\endcsname{0.33}
\expandafter\def\csname R@twostage_simclr100_supcon25_lr0.005:test_cdnv\endcsname{0.57}
\expandafter\def\csname R@twostage_simclr100_supcon25_lr0.005:test_cdnv:n\endcsname{1}
\expandafter\def\csname R@twostage_simclr100_supcon25_lr0.005:test_cdnv:pm\endcsname{0.57}
\expandafter\def\csname R@twostage_simclr100_supcon25_lr0.005:time\endcsname{3}
\expandafter\def\csname R@twostage_simclr100_supcon25_lr0.25:cdnv_lab\endcsname{0.14}
\expandafter\def\csname R@twostage_simclr100_supcon25_lr0.25:cdnv_lab:n\endcsname{1}
\expandafter\def\csname R@twostage_simclr100_supcon25_lr0.25:cdnv_lab:pm\endcsname{0.14}
\expandafter\def\csname R@twostage_simclr100_supcon25_lr0.25:cdnv_rest\endcsname{0.39}
\expandafter\def\csname R@twostage_simclr100_supcon25_lr0.25:cdnv_rest:n\endcsname{1}
\expandafter\def\csname R@twostage_simclr100_supcon25_lr0.25:cdnv_rest:pm\endcsname{0.39}
\expandafter\def\csname R@twostage_simclr100_supcon25_lr0.25:cdnv_test\endcsname{0.41}
\expandafter\def\csname R@twostage_simclr100_supcon25_lr0.25:cdnv_test:n\endcsname{1}
\expandafter\def\csname R@twostage_simclr100_supcon25_lr0.25:cdnv_test:pm\endcsname{0.41}
\expandafter\def\csname R@twostage_simclr100_supcon25_lr0.25:cka_hist\endcsname{0.16}
\expandafter\def\csname R@twostage_simclr100_supcon25_lr0.25:cka_hist:n\endcsname{1}
\expandafter\def\csname R@twostage_simclr100_supcon25_lr0.25:cka_hist:pm\endcsname{0.16}
\expandafter\def\csname R@twostage_simclr100_supcon25_lr0.25:cka_label\endcsname{0.64}
\expandafter\def\csname R@twostage_simclr100_supcon25_lr0.25:cka_label:n\endcsname{1}
\expandafter\def\csname R@twostage_simclr100_supcon25_lr0.25:cka_label:pm\endcsname{0.64}
\expandafter\def\csname R@twostage_simclr100_supcon25_lr0.25:heldout_cdnv\endcsname{0.39}
\expandafter\def\csname R@twostage_simclr100_supcon25_lr0.25:heldout_cdnv:n\endcsname{1}
\expandafter\def\csname R@twostage_simclr100_supcon25_lr0.25:heldout_cdnv:pm\endcsname{0.39}
\expandafter\def\csname R@twostage_simclr100_supcon25_lr0.25:knn\endcsname{84.0}
\expandafter\def\csname R@twostage_simclr100_supcon25_lr0.25:knn:n\endcsname{1}
\expandafter\def\csname R@twostage_simclr100_supcon25_lr0.25:knn:pm\endcsname{84.0}
\expandafter\def\csname R@twostage_simclr100_supcon25_lr0.25:linear_acc_gray\endcsname{83.6}
\expandafter\def\csname R@twostage_simclr100_supcon25_lr0.25:linear_acc_gray:n\endcsname{1}
\expandafter\def\csname R@twostage_simclr100_supcon25_lr0.25:linear_acc_gray:pm\endcsname{83.6}
\expandafter\def\csname R@twostage_simclr100_supcon25_lr0.25:lp5\endcsname{83.5}
\expandafter\def\csname R@twostage_simclr100_supcon25_lr0.25:lp50\endcsname{85.3}
\expandafter\def\csname R@twostage_simclr100_supcon25_lr0.25:lp50:n\endcsname{1}
\expandafter\def\csname R@twostage_simclr100_supcon25_lr0.25:lp50:pm\endcsname{85.3}
\expandafter\def\csname R@twostage_simclr100_supcon25_lr0.25:lp5:n\endcsname{1}
\expandafter\def\csname R@twostage_simclr100_supcon25_lr0.25:lp5:pm\endcsname{83.5}
\expandafter\def\csname R@twostage_simclr100_supcon25_lr0.25:lp5_train\endcsname{100.0}
\expandafter\def\csname R@twostage_simclr100_supcon25_lr0.25:lp5_train:n\endcsname{1}
\expandafter\def\csname R@twostage_simclr100_supcon25_lr0.25:lp5_train:pm\endcsname{100.0}
\expandafter\def\csname R@twostage_simclr100_supcon25_lr0.25:seen_cdnv\endcsname{0.14}
\expandafter\def\csname R@twostage_simclr100_supcon25_lr0.25:seen_cdnv:n\endcsname{1}
\expandafter\def\csname R@twostage_simclr100_supcon25_lr0.25:seen_cdnv:pm\endcsname{0.14}
\expandafter\def\csname R@twostage_simclr100_supcon25_lr0.25:test_cdnv\endcsname{0.41}
\expandafter\def\csname R@twostage_simclr100_supcon25_lr0.25:test_cdnv:n\endcsname{1}
\expandafter\def\csname R@twostage_simclr100_supcon25_lr0.25:test_cdnv:pm\endcsname{0.41}
\expandafter\def\csname R@twostage_simclr100_supcon25_lr0.25:time\endcsname{3}
\expandafter\def\csname R@twostage_simclr100_supcon5:cdnv_lab\endcsname{0.26}
\expandafter\def\csname R@twostage_simclr100_supcon5:cdnv_lab:n\endcsname{3}
\expandafter\def\csname R@twostage_simclr100_supcon5:cdnv_lab:pm\endcsname{0.26\,$\pm$\,0.01}
\expandafter\def\csname R@twostage_simclr100_supcon5:cdnv_rest\endcsname{0.44}
\expandafter\def\csname R@twostage_simclr100_supcon5:cdnv_rest:n\endcsname{3}
\expandafter\def\csname R@twostage_simclr100_supcon5:cdnv_rest:pm\endcsname{0.44\,$\pm$\,0.01}
\expandafter\def\csname R@twostage_simclr100_supcon5:cdnv_test\endcsname{0.45}
\expandafter\def\csname R@twostage_simclr100_supcon5:cdnv_test:n\endcsname{3}
\expandafter\def\csname R@twostage_simclr100_supcon5:cdnv_test:pm\endcsname{0.45\,$\pm$\,0.01}
\expandafter\def\csname R@twostage_simclr100_supcon5:cka_hist\endcsname{0.16}
\expandafter\def\csname R@twostage_simclr100_supcon5:cka_hist:n\endcsname{3}
\expandafter\def\csname R@twostage_simclr100_supcon5:cka_hist:pm\endcsname{0.16\,$\pm$\,0.00}
\expandafter\def\csname R@twostage_simclr100_supcon5:cka_label\endcsname{0.59}
\expandafter\def\csname R@twostage_simclr100_supcon5:cka_label:n\endcsname{3}
\expandafter\def\csname R@twostage_simclr100_supcon5:cka_label:pm\endcsname{0.59\,$\pm$\,0.01}
\expandafter\def\csname R@twostage_simclr100_supcon5:ft\endcsname{86.2}
\expandafter\def\csname R@twostage_simclr100_supcon5:ft:n\endcsname{3}
\expandafter\def\csname R@twostage_simclr100_supcon5:ft:pm\endcsname{86.2\,$\pm$\,0.4}
\expandafter\def\csname R@twostage_simclr100_supcon5:heldout_cdnv\endcsname{0.44}
\expandafter\def\csname R@twostage_simclr100_supcon5:heldout_cdnv:n\endcsname{3}
\expandafter\def\csname R@twostage_simclr100_supcon5:heldout_cdnv:pm\endcsname{0.44\,$\pm$\,0.01}
\expandafter\def\csname R@twostage_simclr100_supcon5:knn\endcsname{85.9}
\expandafter\def\csname R@twostage_simclr100_supcon5:knn:n\endcsname{3}
\expandafter\def\csname R@twostage_simclr100_supcon5:knn:pm\endcsname{85.9\,$\pm$\,0.2}
\expandafter\def\csname R@twostage_simclr100_supcon5:linear_acc_gray\endcsname{84.9}
\expandafter\def\csname R@twostage_simclr100_supcon5:linear_acc_gray:n\endcsname{3}
\expandafter\def\csname R@twostage_simclr100_supcon5:linear_acc_gray:pm\endcsname{84.9\,$\pm$\,0.1}
\expandafter\def\csname R@twostage_simclr100_supcon5:lp5\endcsname{84.8}
\expandafter\def\csname R@twostage_simclr100_supcon5:lp50\endcsname{86.8}
\expandafter\def\csname R@twostage_simclr100_supcon5:lp50:n\endcsname{3}
\expandafter\def\csname R@twostage_simclr100_supcon5:lp50:pm\endcsname{86.8\,$\pm$\,0.0}
\expandafter\def\csname R@twostage_simclr100_supcon5:lp5:n\endcsname{3}
\expandafter\def\csname R@twostage_simclr100_supcon5:lp5:pm\endcsname{84.8\,$\pm$\,0.4}
\expandafter\def\csname R@twostage_simclr100_supcon5:lp5_train\endcsname{99.8}
\expandafter\def\csname R@twostage_simclr100_supcon5:lp5_train:n\endcsname{3}
\expandafter\def\csname R@twostage_simclr100_supcon5:lp5_train:pm\endcsname{99.8\,$\pm$\,0.3}
\expandafter\def\csname R@twostage_simclr100_supcon5:seen_cdnv\endcsname{0.26}
\expandafter\def\csname R@twostage_simclr100_supcon5:seen_cdnv:n\endcsname{3}
\expandafter\def\csname R@twostage_simclr100_supcon5:seen_cdnv:pm\endcsname{0.26\,$\pm$\,0.01}
\expandafter\def\csname R@twostage_simclr100_supcon5:test_cdnv\endcsname{0.45}
\expandafter\def\csname R@twostage_simclr100_supcon5:test_cdnv:n\endcsname{3}
\expandafter\def\csname R@twostage_simclr100_supcon5:test_cdnv:pm\endcsname{0.45\,$\pm$\,0.01}
\expandafter\def\csname R@twostage_simclr100_supcon5:time\endcsname{1}
\expandafter\def\csname R@twostage_simclr200_supcon25:cdnv_lab\endcsname{0.33}
\expandafter\def\csname R@twostage_simclr200_supcon25:cdnv_lab:n\endcsname{3}
\expandafter\def\csname R@twostage_simclr200_supcon25:cdnv_lab:pm\endcsname{0.33\,$\pm$\,0.01}
\expandafter\def\csname R@twostage_simclr200_supcon25:cdnv_rest\endcsname{0.61}
\expandafter\def\csname R@twostage_simclr200_supcon25:cdnv_rest:n\endcsname{3}
\expandafter\def\csname R@twostage_simclr200_supcon25:cdnv_rest:pm\endcsname{0.61\,$\pm$\,0.02}
\expandafter\def\csname R@twostage_simclr200_supcon25:cdnv_test\endcsname{0.63}
\expandafter\def\csname R@twostage_simclr200_supcon25:cdnv_test:n\endcsname{3}
\expandafter\def\csname R@twostage_simclr200_supcon25:cdnv_test:pm\endcsname{0.63\,$\pm$\,0.01}
\expandafter\def\csname R@twostage_simclr200_supcon25:cka_hist\endcsname{0.17}
\expandafter\def\csname R@twostage_simclr200_supcon25:cka_hist:n\endcsname{3}
\expandafter\def\csname R@twostage_simclr200_supcon25:cka_hist:pm\endcsname{0.17\,$\pm$\,0.00}
\expandafter\def\csname R@twostage_simclr200_supcon25:cka_label\endcsname{0.65}
\expandafter\def\csname R@twostage_simclr200_supcon25:cka_label:n\endcsname{3}
\expandafter\def\csname R@twostage_simclr200_supcon25:cka_label:pm\endcsname{0.65\,$\pm$\,0.00}
\expandafter\def\csname R@twostage_simclr200_supcon25:fm\endcsname{94.4}
\expandafter\def\csname R@twostage_simclr200_supcon25:fm:n\endcsname{3}
\expandafter\def\csname R@twostage_simclr200_supcon25:fm:pm\endcsname{94.4\,$\pm$\,0.2}
\expandafter\def\csname R@twostage_simclr200_supcon25:ft\endcsname{87.4}
\expandafter\def\csname R@twostage_simclr200_supcon25:ft:n\endcsname{3}
\expandafter\def\csname R@twostage_simclr200_supcon25:ft:pm\endcsname{87.4\,$\pm$\,0.2}
\expandafter\def\csname R@twostage_simclr200_supcon25:heldout_cdnv\endcsname{0.61}
\expandafter\def\csname R@twostage_simclr200_supcon25:heldout_cdnv:n\endcsname{3}
\expandafter\def\csname R@twostage_simclr200_supcon25:heldout_cdnv:pm\endcsname{0.61\,$\pm$\,0.02}
\expandafter\def\csname R@twostage_simclr200_supcon25:knn\endcsname{87.0}
\expandafter\def\csname R@twostage_simclr200_supcon25:knn:n\endcsname{3}
\expandafter\def\csname R@twostage_simclr200_supcon25:knn:pm\endcsname{87.0\,$\pm$\,0.4}
\expandafter\def\csname R@twostage_simclr200_supcon25:linear_acc_gray\endcsname{86.1}
\expandafter\def\csname R@twostage_simclr200_supcon25:linear_acc_gray:n\endcsname{3}
\expandafter\def\csname R@twostage_simclr200_supcon25:linear_acc_gray:pm\endcsname{86.1\,$\pm$\,0.2}
\expandafter\def\csname R@twostage_simclr200_supcon25:lp5\endcsname{86.4}
\expandafter\def\csname R@twostage_simclr200_supcon25:lp50\endcsname{87.9}
\expandafter\def\csname R@twostage_simclr200_supcon25:lp50:n\endcsname{3}
\expandafter\def\csname R@twostage_simclr200_supcon25:lp50:pm\endcsname{87.9\,$\pm$\,0.1}
\expandafter\def\csname R@twostage_simclr200_supcon25:lp5:n\endcsname{3}
\expandafter\def\csname R@twostage_simclr200_supcon25:lp5:pm\endcsname{86.4\,$\pm$\,0.2}
\expandafter\def\csname R@twostage_simclr200_supcon25:lp5_train\endcsname{100.0}
\expandafter\def\csname R@twostage_simclr200_supcon25:lp5_train:n\endcsname{3}
\expandafter\def\csname R@twostage_simclr200_supcon25:lp5_train:pm\endcsname{100.0\,$\pm$\,0.0}
\expandafter\def\csname R@twostage_simclr200_supcon25:seen_cdnv\endcsname{0.33}
\expandafter\def\csname R@twostage_simclr200_supcon25:seen_cdnv:n\endcsname{3}
\expandafter\def\csname R@twostage_simclr200_supcon25:seen_cdnv:pm\endcsname{0.33\,$\pm$\,0.01}
\expandafter\def\csname R@twostage_simclr200_supcon25:test_cdnv\endcsname{0.63}
\expandafter\def\csname R@twostage_simclr200_supcon25:test_cdnv:n\endcsname{3}
\expandafter\def\csname R@twostage_simclr200_supcon25:test_cdnv:pm\endcsname{0.63\,$\pm$\,0.01}
\expandafter\def\csname R@twostage_simclr200_supcon25:time\endcsname{3}
\expandafter\def\csname R@twostage_simclr200_supcon5:cdnv_lab\endcsname{0.21}
\expandafter\def\csname R@twostage_simclr200_supcon5:cdnv_lab:n\endcsname{3}
\expandafter\def\csname R@twostage_simclr200_supcon5:cdnv_lab:pm\endcsname{0.21\,$\pm$\,0.01}
\expandafter\def\csname R@twostage_simclr200_supcon5:cdnv_ratio\endcsname{1.9}
\expandafter\def\csname R@twostage_simclr200_supcon5:cdnv_rest\endcsname{0.37}
\expandafter\def\csname R@twostage_simclr200_supcon5:cdnv_rest:n\endcsname{3}
\expandafter\def\csname R@twostage_simclr200_supcon5:cdnv_rest:pm\endcsname{0.37\,$\pm$\,0.01}
\expandafter\def\csname R@twostage_simclr200_supcon5:cdnv_test\endcsname{0.39}
\expandafter\def\csname R@twostage_simclr200_supcon5:cdnv_test:n\endcsname{3}
\expandafter\def\csname R@twostage_simclr200_supcon5:cdnv_test:pm\endcsname{0.39\,$\pm$\,0.01}
\expandafter\def\csname R@twostage_simclr200_supcon5:cka_hist\endcsname{0.18}
\expandafter\def\csname R@twostage_simclr200_supcon5:cka_hist:n\endcsname{3}
\expandafter\def\csname R@twostage_simclr200_supcon5:cka_hist:pm\endcsname{0.18\,$\pm$\,0.01}
\expandafter\def\csname R@twostage_simclr200_supcon5:cka_label\endcsname{0.70}
\expandafter\def\csname R@twostage_simclr200_supcon5:cka_label:n\endcsname{3}
\expandafter\def\csname R@twostage_simclr200_supcon5:cka_label:pm\endcsname{0.70\,$\pm$\,0.01}
\expandafter\def\csname R@twostage_simclr200_supcon5:ft\endcsname{88.0}
\expandafter\def\csname R@twostage_simclr200_supcon5:ft:n\endcsname{3}
\expandafter\def\csname R@twostage_simclr200_supcon5:ft:pm\endcsname{88.0\,$\pm$\,0.2}
\expandafter\def\csname R@twostage_simclr200_supcon5:fto\endcsname{89.7}
\expandafter\def\csname R@twostage_simclr200_supcon5:fto0\endcsname{89.6}
\expandafter\def\csname R@twostage_simclr200_supcon5:fto0:n\endcsname{1}
\expandafter\def\csname R@twostage_simclr200_supcon5:fto0:pm\endcsname{89.6}
\expandafter\def\csname R@twostage_simclr200_supcon5:fto:n\endcsname{2}
\expandafter\def\csname R@twostage_simclr200_supcon5:fto:pm\endcsname{89.7\,$\pm$\,0.1}
\expandafter\def\csname R@twostage_simclr200_supcon5:fts\endcsname{89.0}
\expandafter\def\csname R@twostage_simclr200_supcon5:fts:n\endcsname{3}
\expandafter\def\csname R@twostage_simclr200_supcon5:fts:pm\endcsname{89.0\,$\pm$\,0.3}
\expandafter\def\csname R@twostage_simclr200_supcon5:ftx\endcsname{89.0}
\expandafter\def\csname R@twostage_simclr200_supcon5:ftx:n\endcsname{3}
\expandafter\def\csname R@twostage_simclr200_supcon5:ftx:pm\endcsname{89.0\,$\pm$\,0.3}
\expandafter\def\csname R@twostage_simclr200_supcon5:heldout_cdnv\endcsname{0.37}
\expandafter\def\csname R@twostage_simclr200_supcon5:heldout_cdnv:n\endcsname{3}
\expandafter\def\csname R@twostage_simclr200_supcon5:heldout_cdnv:pm\endcsname{0.37\,$\pm$\,0.01}
\expandafter\def\csname R@twostage_simclr200_supcon5:knn\endcsname{88.2}
\expandafter\def\csname R@twostage_simclr200_supcon5:knn:n\endcsname{3}
\expandafter\def\csname R@twostage_simclr200_supcon5:knn:pm\endcsname{88.2\,$\pm$\,0.0}
\expandafter\def\csname R@twostage_simclr200_supcon5:linear_acc_gray\endcsname{87.1}
\expandafter\def\csname R@twostage_simclr200_supcon5:linear_acc_gray:n\endcsname{3}
\expandafter\def\csname R@twostage_simclr200_supcon5:linear_acc_gray:pm\endcsname{87.1\,$\pm$\,0.3}
\expandafter\def\csname R@twostage_simclr200_supcon5:lp5\endcsname{87.7}
\expandafter\def\csname R@twostage_simclr200_supcon5:lp50\endcsname{89.0}
\expandafter\def\csname R@twostage_simclr200_supcon5:lp50:n\endcsname{3}
\expandafter\def\csname R@twostage_simclr200_supcon5:lp50:pm\endcsname{89.0\,$\pm$\,0.2}
\expandafter\def\csname R@twostage_simclr200_supcon5:lp5:n\endcsname{3}
\expandafter\def\csname R@twostage_simclr200_supcon5:lp5:pm\endcsname{87.7\,$\pm$\,0.3}
\expandafter\def\csname R@twostage_simclr200_supcon5:lp5_train\endcsname{100.0}
\expandafter\def\csname R@twostage_simclr200_supcon5:lp5_train:n\endcsname{3}
\expandafter\def\csname R@twostage_simclr200_supcon5:lp5_train:pm\endcsname{100.0\,$\pm$\,0.0}
\expandafter\def\csname R@twostage_simclr200_supcon5:seen_cdnv\endcsname{0.21}
\expandafter\def\csname R@twostage_simclr200_supcon5:seen_cdnv:n\endcsname{3}
\expandafter\def\csname R@twostage_simclr200_supcon5:seen_cdnv:pm\endcsname{0.21\,$\pm$\,0.01}
\expandafter\def\csname R@twostage_simclr200_supcon5:test_cdnv\endcsname{0.39}
\expandafter\def\csname R@twostage_simclr200_supcon5:test_cdnv:n\endcsname{3}
\expandafter\def\csname R@twostage_simclr200_supcon5:test_cdnv:pm\endcsname{0.39\,$\pm$\,0.01}
\expandafter\def\csname R@twostage_simclr200_supcon5:time\endcsname{1}
\expandafter\def\csname R@twostage_simclr200_supcon5_lr0.005:cdnv_lab\endcsname{0.33}
\expandafter\def\csname R@twostage_simclr200_supcon5_lr0.005:cdnv_lab:n\endcsname{3}
\expandafter\def\csname R@twostage_simclr200_supcon5_lr0.005:cdnv_lab:pm\endcsname{0.33\,$\pm$\,0.01}
\expandafter\def\csname R@twostage_simclr200_supcon5_lr0.005:cdnv_rest\endcsname{0.47}
\expandafter\def\csname R@twostage_simclr200_supcon5_lr0.005:cdnv_rest:n\endcsname{3}
\expandafter\def\csname R@twostage_simclr200_supcon5_lr0.005:cdnv_rest:pm\endcsname{0.47\,$\pm$\,0.02}
\expandafter\def\csname R@twostage_simclr200_supcon5_lr0.005:cdnv_test\endcsname{0.49}
\expandafter\def\csname R@twostage_simclr200_supcon5_lr0.005:cdnv_test:n\endcsname{3}
\expandafter\def\csname R@twostage_simclr200_supcon5_lr0.005:cdnv_test:pm\endcsname{0.49\,$\pm$\,0.01}
\expandafter\def\csname R@twostage_simclr200_supcon5_lr0.005:cka_hist\endcsname{0.19}
\expandafter\def\csname R@twostage_simclr200_supcon5_lr0.005:cka_hist:n\endcsname{3}
\expandafter\def\csname R@twostage_simclr200_supcon5_lr0.005:cka_hist:pm\endcsname{0.19\,$\pm$\,0.01}
\expandafter\def\csname R@twostage_simclr200_supcon5_lr0.005:cka_label\endcsname{0.66}
\expandafter\def\csname R@twostage_simclr200_supcon5_lr0.005:cka_label:n\endcsname{3}
\expandafter\def\csname R@twostage_simclr200_supcon5_lr0.005:cka_label:pm\endcsname{0.66\,$\pm$\,0.01}
\expandafter\def\csname R@twostage_simclr200_supcon5_lr0.005:ft\endcsname{88.5}
\expandafter\def\csname R@twostage_simclr200_supcon5_lr0.005:ft:n\endcsname{3}
\expandafter\def\csname R@twostage_simclr200_supcon5_lr0.005:ft:pm\endcsname{88.5\,$\pm$\,0.1}
\expandafter\def\csname R@twostage_simclr200_supcon5_lr0.005:heldout_cdnv\endcsname{0.47}
\expandafter\def\csname R@twostage_simclr200_supcon5_lr0.005:heldout_cdnv:n\endcsname{3}
\expandafter\def\csname R@twostage_simclr200_supcon5_lr0.005:heldout_cdnv:pm\endcsname{0.47\,$\pm$\,0.01}
\expandafter\def\csname R@twostage_simclr200_supcon5_lr0.005:knn\endcsname{88.4}
\expandafter\def\csname R@twostage_simclr200_supcon5_lr0.005:knn:n\endcsname{3}
\expandafter\def\csname R@twostage_simclr200_supcon5_lr0.005:knn:pm\endcsname{88.4\,$\pm$\,0.2}
\expandafter\def\csname R@twostage_simclr200_supcon5_lr0.005:linear_acc_gray\endcsname{87.5}
\expandafter\def\csname R@twostage_simclr200_supcon5_lr0.005:linear_acc_gray:n\endcsname{3}
\expandafter\def\csname R@twostage_simclr200_supcon5_lr0.005:linear_acc_gray:pm\endcsname{87.5\,$\pm$\,0.1}
\expandafter\def\csname R@twostage_simclr200_supcon5_lr0.005:lp5\endcsname{87.8}
\expandafter\def\csname R@twostage_simclr200_supcon5_lr0.005:lp50\endcsname{89.0}
\expandafter\def\csname R@twostage_simclr200_supcon5_lr0.005:lp50:n\endcsname{3}
\expandafter\def\csname R@twostage_simclr200_supcon5_lr0.005:lp50:pm\endcsname{89.0\,$\pm$\,0.2}
\expandafter\def\csname R@twostage_simclr200_supcon5_lr0.005:lp5:n\endcsname{3}
\expandafter\def\csname R@twostage_simclr200_supcon5_lr0.005:lp5:pm\endcsname{87.8\,$\pm$\,0.1}
\expandafter\def\csname R@twostage_simclr200_supcon5_lr0.005:lp5_train\endcsname{99.7}
\expandafter\def\csname R@twostage_simclr200_supcon5_lr0.005:lp5_train:n\endcsname{3}
\expandafter\def\csname R@twostage_simclr200_supcon5_lr0.005:lp5_train:pm\endcsname{99.7\,$\pm$\,0.1}
\expandafter\def\csname R@twostage_simclr200_supcon5_lr0.005:seen_cdnv\endcsname{0.33}
\expandafter\def\csname R@twostage_simclr200_supcon5_lr0.005:seen_cdnv:n\endcsname{3}
\expandafter\def\csname R@twostage_simclr200_supcon5_lr0.005:seen_cdnv:pm\endcsname{0.33\,$\pm$\,0.01}
\expandafter\def\csname R@twostage_simclr200_supcon5_lr0.005:test_cdnv\endcsname{0.49}
\expandafter\def\csname R@twostage_simclr200_supcon5_lr0.005:test_cdnv:n\endcsname{3}
\expandafter\def\csname R@twostage_simclr200_supcon5_lr0.005:test_cdnv:pm\endcsname{0.49\,$\pm$\,0.01}
\expandafter\def\csname R@twostage_simclr200_supcon5_lr0.005:time\endcsname{6}
\expandafter\def\csname R@union_f0.01_e100:cdnv_lab\endcsname{1.43}
\expandafter\def\csname R@union_f0.01_e100:cdnv_lab:n\endcsname{1}
\expandafter\def\csname R@union_f0.01_e100:cdnv_lab:pm\endcsname{1.43}
\expandafter\def\csname R@union_f0.01_e100:cdnv_rest\endcsname{1.26}
\expandafter\def\csname R@union_f0.01_e100:cdnv_rest:n\endcsname{1}
\expandafter\def\csname R@union_f0.01_e100:cdnv_rest:pm\endcsname{1.26}
\expandafter\def\csname R@union_f0.01_e100:cdnv_test\endcsname{1.28}
\expandafter\def\csname R@union_f0.01_e100:cdnv_test:n\endcsname{1}
\expandafter\def\csname R@union_f0.01_e100:cdnv_test:pm\endcsname{1.28}
\expandafter\def\csname R@union_f0.01_e100:cka_hist\endcsname{0.21}
\expandafter\def\csname R@union_f0.01_e100:cka_hist:n\endcsname{1}
\expandafter\def\csname R@union_f0.01_e100:cka_hist:pm\endcsname{0.21}
\expandafter\def\csname R@union_f0.01_e100:cka_label\endcsname{0.45}
\expandafter\def\csname R@union_f0.01_e100:cka_label:n\endcsname{1}
\expandafter\def\csname R@union_f0.01_e100:cka_label:pm\endcsname{0.45}
\expandafter\def\csname R@union_f0.01_e100:ft\endcsname{65.4}
\expandafter\def\csname R@union_f0.01_e100:ft:n\endcsname{1}
\expandafter\def\csname R@union_f0.01_e100:ft:pm\endcsname{65.4}
\expandafter\def\csname R@union_f0.01_e100:knn\endcsname{78.0}
\expandafter\def\csname R@union_f0.01_e100:knn:n\endcsname{1}
\expandafter\def\csname R@union_f0.01_e100:knn:pm\endcsname{78.0}
\expandafter\def\csname R@union_f0.01_e100:linear_acc_gray\endcsname{80.4}
\expandafter\def\csname R@union_f0.01_e100:linear_acc_gray:n\endcsname{1}
\expandafter\def\csname R@union_f0.01_e100:linear_acc_gray:pm\endcsname{80.4}
\expandafter\def\csname R@union_f0.01_e100:lp5\endcsname{57.5}
\expandafter\def\csname R@union_f0.01_e100:lp50\endcsname{81.7}
\expandafter\def\csname R@union_f0.01_e100:lp50:n\endcsname{1}
\expandafter\def\csname R@union_f0.01_e100:lp50:pm\endcsname{81.7}
\expandafter\def\csname R@union_f0.01_e100:lp5:n\endcsname{1}
\expandafter\def\csname R@union_f0.01_e100:lp5:pm\endcsname{57.5}
\expandafter\def\csname R@union_f0.01_e100:lp5_train\endcsname{83.6}
\expandafter\def\csname R@union_f0.01_e100:lp5_train:n\endcsname{1}
\expandafter\def\csname R@union_f0.01_e100:lp5_train:pm\endcsname{83.6}
\expandafter\def\csname R@union_f0.01_e100:seen_cdnv\endcsname{1.29}
\expandafter\def\csname R@union_f0.01_e100:seen_cdnv:n\endcsname{1}
\expandafter\def\csname R@union_f0.01_e100:seen_cdnv:pm\endcsname{1.29}
\expandafter\def\csname R@union_f0.01_e100:test_cdnv\endcsname{1.28}
\expandafter\def\csname R@union_f0.01_e100:test_cdnv:n\endcsname{1}
\expandafter\def\csname R@union_f0.01_e100:test_cdnv:pm\endcsname{1.28}
\expandafter\def\csname R@union_f0.01_e100:time\endcsname{12}
\expandafter\def\csname R@union_f0.01_e25:cdnv_lab\endcsname{1.54}
\expandafter\def\csname R@union_f0.01_e25:cdnv_lab:n\endcsname{1}
\expandafter\def\csname R@union_f0.01_e25:cdnv_lab:pm\endcsname{1.54}
\expandafter\def\csname R@union_f0.01_e25:cdnv_rest\endcsname{1.63}
\expandafter\def\csname R@union_f0.01_e25:cdnv_rest:n\endcsname{1}
\expandafter\def\csname R@union_f0.01_e25:cdnv_rest:pm\endcsname{1.63}
\expandafter\def\csname R@union_f0.01_e25:cdnv_test\endcsname{1.64}
\expandafter\def\csname R@union_f0.01_e25:cdnv_test:n\endcsname{1}
\expandafter\def\csname R@union_f0.01_e25:cdnv_test:pm\endcsname{1.64}
\expandafter\def\csname R@union_f0.01_e25:cka_hist\endcsname{0.26}
\expandafter\def\csname R@union_f0.01_e25:cka_hist:n\endcsname{1}
\expandafter\def\csname R@union_f0.01_e25:cka_hist:pm\endcsname{0.26}
\expandafter\def\csname R@union_f0.01_e25:cka_label\endcsname{0.36}
\expandafter\def\csname R@union_f0.01_e25:cka_label:n\endcsname{1}
\expandafter\def\csname R@union_f0.01_e25:cka_label:pm\endcsname{0.36}
\expandafter\def\csname R@union_f0.01_e25:ft\endcsname{59.3}
\expandafter\def\csname R@union_f0.01_e25:ft:n\endcsname{1}
\expandafter\def\csname R@union_f0.01_e25:ft:pm\endcsname{59.3}
\expandafter\def\csname R@union_f0.01_e25:knn\endcsname{70.6}
\expandafter\def\csname R@union_f0.01_e25:knn:n\endcsname{1}
\expandafter\def\csname R@union_f0.01_e25:knn:pm\endcsname{70.6}
\expandafter\def\csname R@union_f0.01_e25:linear_acc_gray\endcsname{74.2}
\expandafter\def\csname R@union_f0.01_e25:linear_acc_gray:n\endcsname{1}
\expandafter\def\csname R@union_f0.01_e25:linear_acc_gray:pm\endcsname{74.2}
\expandafter\def\csname R@union_f0.01_e25:lp5\endcsname{62.3}
\expandafter\def\csname R@union_f0.01_e25:lp50\endcsname{76.3}
\expandafter\def\csname R@union_f0.01_e25:lp50:n\endcsname{1}
\expandafter\def\csname R@union_f0.01_e25:lp50:pm\endcsname{76.3}
\expandafter\def\csname R@union_f0.01_e25:lp5:n\endcsname{1}
\expandafter\def\csname R@union_f0.01_e25:lp5:pm\endcsname{62.3}
\expandafter\def\csname R@union_f0.01_e25:lp5_train\endcsname{77.4}
\expandafter\def\csname R@union_f0.01_e25:lp5_train:n\endcsname{1}
\expandafter\def\csname R@union_f0.01_e25:lp5_train:pm\endcsname{77.4}
\expandafter\def\csname R@union_f0.01_e25:seen_cdnv\endcsname{1.63}
\expandafter\def\csname R@union_f0.01_e25:seen_cdnv:n\endcsname{1}
\expandafter\def\csname R@union_f0.01_e25:seen_cdnv:pm\endcsname{1.63}
\expandafter\def\csname R@union_f0.01_e25:test_cdnv\endcsname{1.64}
\expandafter\def\csname R@union_f0.01_e25:test_cdnv:n\endcsname{1}
\expandafter\def\csname R@union_f0.01_e25:test_cdnv:pm\endcsname{1.64}
\expandafter\def\csname R@union_f0.01_e25:time\endcsname{7}
\expandafter\def\csname R@union_f0.01_e400:cdnv_lab\endcsname{1.91}
\expandafter\def\csname R@union_f0.01_e400:cdnv_lab:n\endcsname{1}
\expandafter\def\csname R@union_f0.01_e400:cdnv_lab:pm\endcsname{1.91}
\expandafter\def\csname R@union_f0.01_e400:cdnv_rest\endcsname{1.55}
\expandafter\def\csname R@union_f0.01_e400:cdnv_rest:n\endcsname{1}
\expandafter\def\csname R@union_f0.01_e400:cdnv_rest:pm\endcsname{1.55}
\expandafter\def\csname R@union_f0.01_e400:cdnv_test\endcsname{1.61}
\expandafter\def\csname R@union_f0.01_e400:cdnv_test:n\endcsname{1}
\expandafter\def\csname R@union_f0.01_e400:cdnv_test:pm\endcsname{1.61}
\expandafter\def\csname R@union_f0.01_e400:cka_hist\endcsname{0.19}
\expandafter\def\csname R@union_f0.01_e400:cka_hist:n\endcsname{1}
\expandafter\def\csname R@union_f0.01_e400:cka_hist:pm\endcsname{0.19}
\expandafter\def\csname R@union_f0.01_e400:cka_label\endcsname{0.50}
\expandafter\def\csname R@union_f0.01_e400:cka_label:n\endcsname{1}
\expandafter\def\csname R@union_f0.01_e400:cka_label:pm\endcsname{0.50}
\expandafter\def\csname R@union_f0.01_e400:ft\endcsname{59.7}
\expandafter\def\csname R@union_f0.01_e400:ft:n\endcsname{1}
\expandafter\def\csname R@union_f0.01_e400:ft:pm\endcsname{59.7}
\expandafter\def\csname R@union_f0.01_e400:ftf\endcsname{59.7}
\expandafter\def\csname R@union_f0.01_e400:knn\endcsname{84.5}
\expandafter\def\csname R@union_f0.01_e400:knn:n\endcsname{1}
\expandafter\def\csname R@union_f0.01_e400:knn:pm\endcsname{84.5}
\expandafter\def\csname R@union_f0.01_e400:linear_acc_gray\endcsname{85.0}
\expandafter\def\csname R@union_f0.01_e400:linear_acc_gray:n\endcsname{1}
\expandafter\def\csname R@union_f0.01_e400:linear_acc_gray:pm\endcsname{85.0}
\expandafter\def\csname R@union_f0.01_e400:lp5\endcsname{48.1}
\expandafter\def\csname R@union_f0.01_e400:lp50\endcsname{86.3}
\expandafter\def\csname R@union_f0.01_e400:lp50:n\endcsname{1}
\expandafter\def\csname R@union_f0.01_e400:lp50:pm\endcsname{86.3}
\expandafter\def\csname R@union_f0.01_e400:lp5:n\endcsname{1}
\expandafter\def\csname R@union_f0.01_e400:lp5:pm\endcsname{48.1}
\expandafter\def\csname R@union_f0.01_e400:lp5_train\endcsname{89.0}
\expandafter\def\csname R@union_f0.01_e400:lp5_train:n\endcsname{1}
\expandafter\def\csname R@union_f0.01_e400:lp5_train:pm\endcsname{89.0}
\expandafter\def\csname R@union_f0.01_e400:lpall\endcsname{86.3}
\expandafter\def\csname R@union_f0.01_e400:lpf\endcsname{48.1}
\expandafter\def\csname R@union_f0.01_e400:seen_cdnv\endcsname{1.60}
\expandafter\def\csname R@union_f0.01_e400:seen_cdnv:n\endcsname{1}
\expandafter\def\csname R@union_f0.01_e400:seen_cdnv:pm\endcsname{1.60}
\expandafter\def\csname R@union_f0.01_e400:test_cdnv\endcsname{1.61}
\expandafter\def\csname R@union_f0.01_e400:test_cdnv:n\endcsname{1}
\expandafter\def\csname R@union_f0.01_e400:test_cdnv:pm\endcsname{1.61}
\expandafter\def\csname R@union_f0.01_e400:time\endcsname{101}
\expandafter\def\csname R@union_f0.01_sh0.03_e400:cka_hist\endcsname{0.17}
\expandafter\def\csname R@union_f0.01_sh0.03_e400:cka_hist:n\endcsname{1}
\expandafter\def\csname R@union_f0.01_sh0.03_e400:cka_hist:pm\endcsname{0.17}
\expandafter\def\csname R@union_f0.01_sh0.03_e400:cka_label\endcsname{0.49}
\expandafter\def\csname R@union_f0.01_sh0.03_e400:cka_label:n\endcsname{1}
\expandafter\def\csname R@union_f0.01_sh0.03_e400:cka_label:pm\endcsname{0.49}
\expandafter\def\csname R@union_f0.01_sh0.03_e400:ft\endcsname{73.8}
\expandafter\def\csname R@union_f0.01_sh0.03_e400:ft:n\endcsname{1}
\expandafter\def\csname R@union_f0.01_sh0.03_e400:ft:pm\endcsname{73.8}
\expandafter\def\csname R@union_f0.01_sh0.03_e400:ftf\endcsname{73.8}
\expandafter\def\csname R@union_f0.01_sh0.03_e400:knn\endcsname{87.3}
\expandafter\def\csname R@union_f0.01_sh0.03_e400:knn:n\endcsname{1}
\expandafter\def\csname R@union_f0.01_sh0.03_e400:knn:pm\endcsname{87.3}
\expandafter\def\csname R@union_f0.01_sh0.03_e400:linear_acc_gray\endcsname{87.2}
\expandafter\def\csname R@union_f0.01_sh0.03_e400:linear_acc_gray:n\endcsname{1}
\expandafter\def\csname R@union_f0.01_sh0.03_e400:linear_acc_gray:pm\endcsname{87.2}
\expandafter\def\csname R@union_f0.01_sh0.03_e400:lp5\endcsname{63.2}
\expandafter\def\csname R@union_f0.01_sh0.03_e400:lp50\endcsname{88.5}
\expandafter\def\csname R@union_f0.01_sh0.03_e400:lp50:n\endcsname{1}
\expandafter\def\csname R@union_f0.01_sh0.03_e400:lp50:pm\endcsname{88.5}
\expandafter\def\csname R@union_f0.01_sh0.03_e400:lp5:n\endcsname{1}
\expandafter\def\csname R@union_f0.01_sh0.03_e400:lp5:pm\endcsname{63.2}
\expandafter\def\csname R@union_f0.01_sh0.03_e400:lpall\endcsname{88.5}
\expandafter\def\csname R@union_f0.01_sh0.03_e400:lpf\endcsname{63.2}
\expandafter\def\csname R@union_f0.01_sh0.03_e400:seen_cdnv\endcsname{2.01}
\expandafter\def\csname R@union_f0.01_sh0.03_e400:seen_cdnv:n\endcsname{1}
\expandafter\def\csname R@union_f0.01_sh0.03_e400:seen_cdnv:pm\endcsname{2.01}
\expandafter\def\csname R@union_f0.01_sh0.03_e400:test_cdnv\endcsname{2.04}
\expandafter\def\csname R@union_f0.01_sh0.03_e400:test_cdnv:n\endcsname{1}
\expandafter\def\csname R@union_f0.01_sh0.03_e400:test_cdnv:pm\endcsname{2.04}
\expandafter\def\csname R@union_f0.01_sh0.03_e400:time\endcsname{266}
\expandafter\def\csname R@union_f0.05_e100:cdnv_lab\endcsname{1.04}
\expandafter\def\csname R@union_f0.05_e100:cdnv_lab:n\endcsname{1}
\expandafter\def\csname R@union_f0.05_e100:cdnv_lab:pm\endcsname{1.04}
\expandafter\def\csname R@union_f0.05_e100:cdnv_rest\endcsname{1.53}
\expandafter\def\csname R@union_f0.05_e100:cdnv_rest:n\endcsname{1}
\expandafter\def\csname R@union_f0.05_e100:cdnv_rest:pm\endcsname{1.53}
\expandafter\def\csname R@union_f0.05_e100:cdnv_test\endcsname{1.54}
\expandafter\def\csname R@union_f0.05_e100:cdnv_test:n\endcsname{1}
\expandafter\def\csname R@union_f0.05_e100:cdnv_test:pm\endcsname{1.54}
\expandafter\def\csname R@union_f0.05_e100:cka_hist\endcsname{0.20}
\expandafter\def\csname R@union_f0.05_e100:cka_hist:n\endcsname{1}
\expandafter\def\csname R@union_f0.05_e100:cka_hist:pm\endcsname{0.20}
\expandafter\def\csname R@union_f0.05_e100:cka_label\endcsname{0.45}
\expandafter\def\csname R@union_f0.05_e100:cka_label:n\endcsname{1}
\expandafter\def\csname R@union_f0.05_e100:cka_label:pm\endcsname{0.45}
\expandafter\def\csname R@union_f0.05_e100:ft\endcsname{76.4}
\expandafter\def\csname R@union_f0.05_e100:ft:n\endcsname{1}
\expandafter\def\csname R@union_f0.05_e100:ft:pm\endcsname{76.4}
\expandafter\def\csname R@union_f0.05_e100:knn\endcsname{80.6}
\expandafter\def\csname R@union_f0.05_e100:knn:n\endcsname{1}
\expandafter\def\csname R@union_f0.05_e100:knn:pm\endcsname{80.6}
\expandafter\def\csname R@union_f0.05_e100:linear_acc_gray\endcsname{82.3}
\expandafter\def\csname R@union_f0.05_e100:linear_acc_gray:n\endcsname{1}
\expandafter\def\csname R@union_f0.05_e100:linear_acc_gray:pm\endcsname{82.3}
\expandafter\def\csname R@union_f0.05_e100:lp5\endcsname{76.5}
\expandafter\def\csname R@union_f0.05_e100:lp50\endcsname{83.8}
\expandafter\def\csname R@union_f0.05_e100:lp50:n\endcsname{1}
\expandafter\def\csname R@union_f0.05_e100:lp50:pm\endcsname{83.8}
\expandafter\def\csname R@union_f0.05_e100:lp5:n\endcsname{1}
\expandafter\def\csname R@union_f0.05_e100:lp5:pm\endcsname{76.5}
\expandafter\def\csname R@union_f0.05_e100:lp5_train\endcsname{96.6}
\expandafter\def\csname R@union_f0.05_e100:lp5_train:n\endcsname{1}
\expandafter\def\csname R@union_f0.05_e100:lp5_train:pm\endcsname{96.6}
\expandafter\def\csname R@union_f0.05_e100:seen_cdnv\endcsname{1.54}
\expandafter\def\csname R@union_f0.05_e100:seen_cdnv:n\endcsname{1}
\expandafter\def\csname R@union_f0.05_e100:seen_cdnv:pm\endcsname{1.54}
\expandafter\def\csname R@union_f0.05_e100:test_cdnv\endcsname{1.54}
\expandafter\def\csname R@union_f0.05_e100:test_cdnv:n\endcsname{1}
\expandafter\def\csname R@union_f0.05_e100:test_cdnv:pm\endcsname{1.54}
\expandafter\def\csname R@union_f0.05_e100:time\endcsname{12}
\expandafter\def\csname R@union_f0.05_e25:cdnv_lab\endcsname{1.07}
\expandafter\def\csname R@union_f0.05_e25:cdnv_lab:n\endcsname{1}
\expandafter\def\csname R@union_f0.05_e25:cdnv_lab:pm\endcsname{1.07}
\expandafter\def\csname R@union_f0.05_e25:cdnv_rest\endcsname{1.62}
\expandafter\def\csname R@union_f0.05_e25:cdnv_rest:n\endcsname{1}
\expandafter\def\csname R@union_f0.05_e25:cdnv_rest:pm\endcsname{1.62}
\expandafter\def\csname R@union_f0.05_e25:cdnv_test\endcsname{1.60}
\expandafter\def\csname R@union_f0.05_e25:cdnv_test:n\endcsname{1}
\expandafter\def\csname R@union_f0.05_e25:cdnv_test:pm\endcsname{1.60}
\expandafter\def\csname R@union_f0.05_e25:cka_hist\endcsname{0.24}
\expandafter\def\csname R@union_f0.05_e25:cka_hist:n\endcsname{1}
\expandafter\def\csname R@union_f0.05_e25:cka_hist:pm\endcsname{0.24}
\expandafter\def\csname R@union_f0.05_e25:cka_label\endcsname{0.43}
\expandafter\def\csname R@union_f0.05_e25:cka_label:n\endcsname{1}
\expandafter\def\csname R@union_f0.05_e25:cka_label:pm\endcsname{0.43}
\expandafter\def\csname R@union_f0.05_e25:ft\endcsname{77.2}
\expandafter\def\csname R@union_f0.05_e25:ft:n\endcsname{1}
\expandafter\def\csname R@union_f0.05_e25:ft:pm\endcsname{77.2}
\expandafter\def\csname R@union_f0.05_e25:knn\endcsname{78.2}
\expandafter\def\csname R@union_f0.05_e25:knn:n\endcsname{1}
\expandafter\def\csname R@union_f0.05_e25:knn:pm\endcsname{78.2}
\expandafter\def\csname R@union_f0.05_e25:linear_acc_gray\endcsname{79.1}
\expandafter\def\csname R@union_f0.05_e25:linear_acc_gray:n\endcsname{1}
\expandafter\def\csname R@union_f0.05_e25:linear_acc_gray:pm\endcsname{79.1}
\expandafter\def\csname R@union_f0.05_e25:lp5\endcsname{76.7}
\expandafter\def\csname R@union_f0.05_e25:lp50\endcsname{80.8}
\expandafter\def\csname R@union_f0.05_e25:lp50:n\endcsname{1}
\expandafter\def\csname R@union_f0.05_e25:lp50:pm\endcsname{80.8}
\expandafter\def\csname R@union_f0.05_e25:lp5:n\endcsname{1}
\expandafter\def\csname R@union_f0.05_e25:lp5:pm\endcsname{76.7}
\expandafter\def\csname R@union_f0.05_e25:lp5_train\endcsname{91.0}
\expandafter\def\csname R@union_f0.05_e25:lp5_train:n\endcsname{1}
\expandafter\def\csname R@union_f0.05_e25:lp5_train:pm\endcsname{91.0}
\expandafter\def\csname R@union_f0.05_e25:seen_cdnv\endcsname{1.55}
\expandafter\def\csname R@union_f0.05_e25:seen_cdnv:n\endcsname{1}
\expandafter\def\csname R@union_f0.05_e25:seen_cdnv:pm\endcsname{1.55}
\expandafter\def\csname R@union_f0.05_e25:test_cdnv\endcsname{1.60}
\expandafter\def\csname R@union_f0.05_e25:test_cdnv:n\endcsname{1}
\expandafter\def\csname R@union_f0.05_e25:test_cdnv:pm\endcsname{1.60}
\expandafter\def\csname R@union_f0.05_e25:time\endcsname{7}
\expandafter\def\csname R@union_f0.05_e400:cdnv_lab\endcsname{1.22}
\expandafter\def\csname R@union_f0.05_e400:cdnv_lab:n\endcsname{1}
\expandafter\def\csname R@union_f0.05_e400:cdnv_lab:pm\endcsname{1.22}
\expandafter\def\csname R@union_f0.05_e400:cdnv_rest\endcsname{1.52}
\expandafter\def\csname R@union_f0.05_e400:cdnv_rest:n\endcsname{1}
\expandafter\def\csname R@union_f0.05_e400:cdnv_rest:pm\endcsname{1.52}
\expandafter\def\csname R@union_f0.05_e400:cdnv_test\endcsname{1.60}
\expandafter\def\csname R@union_f0.05_e400:cdnv_test:n\endcsname{1}
\expandafter\def\csname R@union_f0.05_e400:cdnv_test:pm\endcsname{1.60}
\expandafter\def\csname R@union_f0.05_e400:cka_hist\endcsname{0.17}
\expandafter\def\csname R@union_f0.05_e400:cka_hist:n\endcsname{1}
\expandafter\def\csname R@union_f0.05_e400:cka_hist:pm\endcsname{0.17}
\expandafter\def\csname R@union_f0.05_e400:cka_label\endcsname{0.47}
\expandafter\def\csname R@union_f0.05_e400:cka_label:n\endcsname{1}
\expandafter\def\csname R@union_f0.05_e400:cka_label:pm\endcsname{0.47}
\expandafter\def\csname R@union_f0.05_e400:ft\endcsname{76.9}
\expandafter\def\csname R@union_f0.05_e400:ft:n\endcsname{1}
\expandafter\def\csname R@union_f0.05_e400:ft:pm\endcsname{76.9}
\expandafter\def\csname R@union_f0.05_e400:knn\endcsname{84.1}
\expandafter\def\csname R@union_f0.05_e400:knn:n\endcsname{1}
\expandafter\def\csname R@union_f0.05_e400:knn:pm\endcsname{84.1}
\expandafter\def\csname R@union_f0.05_e400:linear_acc_gray\endcsname{84.8}
\expandafter\def\csname R@union_f0.05_e400:linear_acc_gray:n\endcsname{1}
\expandafter\def\csname R@union_f0.05_e400:linear_acc_gray:pm\endcsname{84.8}
\expandafter\def\csname R@union_f0.05_e400:lp5\endcsname{75.9}
\expandafter\def\csname R@union_f0.05_e400:lp50\endcsname{86.0}
\expandafter\def\csname R@union_f0.05_e400:lp50:n\endcsname{1}
\expandafter\def\csname R@union_f0.05_e400:lp50:pm\endcsname{86.0}
\expandafter\def\csname R@union_f0.05_e400:lp5:n\endcsname{1}
\expandafter\def\csname R@union_f0.05_e400:lp5:pm\endcsname{75.9}
\expandafter\def\csname R@union_f0.05_e400:lp5_train\endcsname{97.8}
\expandafter\def\csname R@union_f0.05_e400:lp5_train:n\endcsname{1}
\expandafter\def\csname R@union_f0.05_e400:lp5_train:pm\endcsname{97.8}
\expandafter\def\csname R@union_f0.05_e400:seen_cdnv\endcsname{1.61}
\expandafter\def\csname R@union_f0.05_e400:seen_cdnv:n\endcsname{1}
\expandafter\def\csname R@union_f0.05_e400:seen_cdnv:pm\endcsname{1.61}
\expandafter\def\csname R@union_f0.05_e400:test_cdnv\endcsname{1.60}
\expandafter\def\csname R@union_f0.05_e400:test_cdnv:n\endcsname{1}
\expandafter\def\csname R@union_f0.05_e400:test_cdnv:pm\endcsname{1.60}
\expandafter\def\csname R@union_f0.05_e400:time\endcsname{101}
\expandafter\def\csname R@union_f0.1_e1000:cdnv_lab\endcsname{0.47}
\expandafter\def\csname R@union_f0.1_e1000:cdnv_lab:n\endcsname{3}
\expandafter\def\csname R@union_f0.1_e1000:cdnv_lab:pm\endcsname{0.47\,$\pm$\,0.01}
\expandafter\def\csname R@union_f0.1_e1000:cdnv_rest\endcsname{1.42}
\expandafter\def\csname R@union_f0.1_e1000:cdnv_rest:n\endcsname{3}
\expandafter\def\csname R@union_f0.1_e1000:cdnv_rest:pm\endcsname{1.42\,$\pm$\,0.02}
\expandafter\def\csname R@union_f0.1_e1000:cdnv_test\endcsname{1.58}
\expandafter\def\csname R@union_f0.1_e1000:cdnv_test:n\endcsname{3}
\expandafter\def\csname R@union_f0.1_e1000:cdnv_test:pm\endcsname{1.58\,$\pm$\,0.02}
\expandafter\def\csname R@union_f0.1_e1000:cka_hist\endcsname{0.15}
\expandafter\def\csname R@union_f0.1_e1000:cka_hist:n\endcsname{3}
\expandafter\def\csname R@union_f0.1_e1000:cka_hist:pm\endcsname{0.15\,$\pm$\,0.01}
\expandafter\def\csname R@union_f0.1_e1000:cka_label\endcsname{0.50}
\expandafter\def\csname R@union_f0.1_e1000:cka_label:n\endcsname{3}
\expandafter\def\csname R@union_f0.1_e1000:cka_label:pm\endcsname{0.50\,$\pm$\,0.00}
\expandafter\def\csname R@union_f0.1_e1000:ft\endcsname{82.5}
\expandafter\def\csname R@union_f0.1_e1000:ft:n\endcsname{3}
\expandafter\def\csname R@union_f0.1_e1000:ft:pm\endcsname{82.5\,$\pm$\,0.4}
\expandafter\def\csname R@union_f0.1_e1000:knn\endcsname{86.7}
\expandafter\def\csname R@union_f0.1_e1000:knn:n\endcsname{3}
\expandafter\def\csname R@union_f0.1_e1000:knn:pm\endcsname{86.7\,$\pm$\,0.2}
\expandafter\def\csname R@union_f0.1_e1000:linear_acc_gray\endcsname{86.8}
\expandafter\def\csname R@union_f0.1_e1000:linear_acc_gray:n\endcsname{3}
\expandafter\def\csname R@union_f0.1_e1000:linear_acc_gray:pm\endcsname{86.8\,$\pm$\,0.3}
\expandafter\def\csname R@union_f0.1_e1000:lp5\endcsname{81.2}
\expandafter\def\csname R@union_f0.1_e1000:lp50\endcsname{87.9}
\expandafter\def\csname R@union_f0.1_e1000:lp50:n\endcsname{3}
\expandafter\def\csname R@union_f0.1_e1000:lp50:pm\endcsname{87.9\,$\pm$\,0.2}
\expandafter\def\csname R@union_f0.1_e1000:lp5:n\endcsname{3}
\expandafter\def\csname R@union_f0.1_e1000:lp5:pm\endcsname{81.2\,$\pm$\,0.2}
\expandafter\def\csname R@union_f0.1_e1000:lp5_train\endcsname{100.0}
\expandafter\def\csname R@union_f0.1_e1000:lp5_train:n\endcsname{3}
\expandafter\def\csname R@union_f0.1_e1000:lp5_train:pm\endcsname{100.0\,$\pm$\,0.0}
\expandafter\def\csname R@union_f0.1_e1000:seen_cdnv\endcsname{1.57}
\expandafter\def\csname R@union_f0.1_e1000:seen_cdnv:n\endcsname{3}
\expandafter\def\csname R@union_f0.1_e1000:seen_cdnv:pm\endcsname{1.57\,$\pm$\,0.02}
\expandafter\def\csname R@union_f0.1_e1000:test_cdnv\endcsname{1.58}
\expandafter\def\csname R@union_f0.1_e1000:test_cdnv:n\endcsname{3}
\expandafter\def\csname R@union_f0.1_e1000:test_cdnv:pm\endcsname{1.58\,$\pm$\,0.02}
\expandafter\def\csname R@union_f0.1_e1000:time\endcsname{250}
\expandafter\def\csname R@union_f0.1_e100:cdnv_lab\endcsname{0.55}
\expandafter\def\csname R@union_f0.1_e100:cdnv_lab:n\endcsname{5}
\expandafter\def\csname R@union_f0.1_e100:cdnv_lab:pm\endcsname{0.55\,$\pm$\,0.02}
\expandafter\def\csname R@union_f0.1_e100:cdnv_rest\endcsname{1.64}
\expandafter\def\csname R@union_f0.1_e100:cdnv_rest:n\endcsname{5}
\expandafter\def\csname R@union_f0.1_e100:cdnv_rest:pm\endcsname{1.64\,$\pm$\,0.01}
\expandafter\def\csname R@union_f0.1_e100:cdnv_test\endcsname{1.61}
\expandafter\def\csname R@union_f0.1_e100:cdnv_test:n\endcsname{5}
\expandafter\def\csname R@union_f0.1_e100:cdnv_test:pm\endcsname{1.61\,$\pm$\,0.01}
\expandafter\def\csname R@union_f0.1_e100:cka_hist\endcsname{0.20}
\expandafter\def\csname R@union_f0.1_e100:cka_hist:n\endcsname{5}
\expandafter\def\csname R@union_f0.1_e100:cka_hist:pm\endcsname{0.20\,$\pm$\,0.01}
\expandafter\def\csname R@union_f0.1_e100:cka_label\endcsname{0.47}
\expandafter\def\csname R@union_f0.1_e100:cka_label:n\endcsname{5}
\expandafter\def\csname R@union_f0.1_e100:cka_label:pm\endcsname{0.47\,$\pm$\,0.00}
\expandafter\def\csname R@union_f0.1_e100:ft\endcsname{81.9}
\expandafter\def\csname R@union_f0.1_e100:ft:n\endcsname{5}
\expandafter\def\csname R@union_f0.1_e100:ft:pm\endcsname{81.9\,$\pm$\,0.3}
\expandafter\def\csname R@union_f0.1_e100:fto\endcsname{86.6}
\expandafter\def\csname R@union_f0.1_e100:fto0\endcsname{86.7}
\expandafter\def\csname R@union_f0.1_e100:fto0:n\endcsname{1}
\expandafter\def\csname R@union_f0.1_e100:fto0:pm\endcsname{86.7}
\expandafter\def\csname R@union_f0.1_e100:fto:n\endcsname{4}
\expandafter\def\csname R@union_f0.1_e100:fto:pm\endcsname{86.6\,$\pm$\,0.2}
\expandafter\def\csname R@union_f0.1_e100:fts\endcsname{85.7}
\expandafter\def\csname R@union_f0.1_e100:fts:n\endcsname{5}
\expandafter\def\csname R@union_f0.1_e100:fts:pm\endcsname{85.7\,$\pm$\,0.2}
\expandafter\def\csname R@union_f0.1_e100:ftx\endcsname{85.7}
\expandafter\def\csname R@union_f0.1_e100:ftx:n\endcsname{5}
\expandafter\def\csname R@union_f0.1_e100:ftx:pm\endcsname{85.7\,$\pm$\,0.2}
\expandafter\def\csname R@union_f0.1_e100:knn\endcsname{83.2}
\expandafter\def\csname R@union_f0.1_e100:knn:n\endcsname{5}
\expandafter\def\csname R@union_f0.1_e100:knn:pm\endcsname{83.2\,$\pm$\,0.3}
\expandafter\def\csname R@union_f0.1_e100:linear_acc_gray\endcsname{84.0}
\expandafter\def\csname R@union_f0.1_e100:linear_acc_gray:n\endcsname{5}
\expandafter\def\csname R@union_f0.1_e100:linear_acc_gray:pm\endcsname{84.0\,$\pm$\,0.2}
\expandafter\def\csname R@union_f0.1_e100:lp5\endcsname{80.9}
\expandafter\def\csname R@union_f0.1_e100:lp50\endcsname{85.6}
\expandafter\def\csname R@union_f0.1_e100:lp50:n\endcsname{5}
\expandafter\def\csname R@union_f0.1_e100:lp50:pm\endcsname{85.6\,$\pm$\,0.1}
\expandafter\def\csname R@union_f0.1_e100:lp5:n\endcsname{5}
\expandafter\def\csname R@union_f0.1_e100:lp5:pm\endcsname{80.9\,$\pm$\,0.5}
\expandafter\def\csname R@union_f0.1_e100:lp5_train\endcsname{100.0}
\expandafter\def\csname R@union_f0.1_e100:lp5_train:n\endcsname{5}
\expandafter\def\csname R@union_f0.1_e100:lp5_train:pm\endcsname{100.0\,$\pm$\,0.0}
\expandafter\def\csname R@union_f0.1_e100:lp5ho\endcsname{81.1}
\expandafter\def\csname R@union_f0.1_e100:lp5ho:n\endcsname{3}
\expandafter\def\csname R@union_f0.1_e100:lp5ho:pm\endcsname{81.1\,$\pm$\,0.5}
\expandafter\def\csname R@union_f0.1_e100:seen_cdnv\endcsname{1.54}
\expandafter\def\csname R@union_f0.1_e100:seen_cdnv:n\endcsname{5}
\expandafter\def\csname R@union_f0.1_e100:seen_cdnv:pm\endcsname{1.54\,$\pm$\,0.01}
\expandafter\def\csname R@union_f0.1_e100:test_cdnv\endcsname{1.61}
\expandafter\def\csname R@union_f0.1_e100:test_cdnv:n\endcsname{5}
\expandafter\def\csname R@union_f0.1_e100:test_cdnv:pm\endcsname{1.61\,$\pm$\,0.01}
\expandafter\def\csname R@union_f0.1_e100:time\endcsname{12}
\expandafter\def\csname R@union_f0.1_e10:cdnv_lab\endcsname{1.24}
\expandafter\def\csname R@union_f0.1_e10:cdnv_lab:n\endcsname{3}
\expandafter\def\csname R@union_f0.1_e10:cdnv_lab:pm\endcsname{1.24\,$\pm$\,0.03}
\expandafter\def\csname R@union_f0.1_e10:cdnv_rest\endcsname{1.47}
\expandafter\def\csname R@union_f0.1_e10:cdnv_rest:n\endcsname{3}
\expandafter\def\csname R@union_f0.1_e10:cdnv_rest:pm\endcsname{1.47\,$\pm$\,0.05}
\expandafter\def\csname R@union_f0.1_e10:cdnv_test\endcsname{1.46}
\expandafter\def\csname R@union_f0.1_e10:cdnv_test:n\endcsname{3}
\expandafter\def\csname R@union_f0.1_e10:cdnv_test:pm\endcsname{1.46\,$\pm$\,0.05}
\expandafter\def\csname R@union_f0.1_e10:cka_hist\endcsname{0.28}
\expandafter\def\csname R@union_f0.1_e10:cka_hist:n\endcsname{3}
\expandafter\def\csname R@union_f0.1_e10:cka_hist:pm\endcsname{0.28\,$\pm$\,0.01}
\expandafter\def\csname R@union_f0.1_e10:cka_label\endcsname{0.40}
\expandafter\def\csname R@union_f0.1_e10:cka_label:n\endcsname{3}
\expandafter\def\csname R@union_f0.1_e10:cka_label:pm\endcsname{0.40\,$\pm$\,0.01}
\expandafter\def\csname R@union_f0.1_e10:knn\endcsname{73.0}
\expandafter\def\csname R@union_f0.1_e10:knn:n\endcsname{3}
\expandafter\def\csname R@union_f0.1_e10:knn:pm\endcsname{73.0\,$\pm$\,0.7}
\expandafter\def\csname R@union_f0.1_e10:linear_acc_gray\endcsname{74.2}
\expandafter\def\csname R@union_f0.1_e10:linear_acc_gray:n\endcsname{3}
\expandafter\def\csname R@union_f0.1_e10:linear_acc_gray:pm\endcsname{74.2\,$\pm$\,0.6}
\expandafter\def\csname R@union_f0.1_e10:lp5\endcsname{73.7}
\expandafter\def\csname R@union_f0.1_e10:lp50\endcsname{77.0}
\expandafter\def\csname R@union_f0.1_e10:lp50:n\endcsname{3}
\expandafter\def\csname R@union_f0.1_e10:lp50:pm\endcsname{77.0\,$\pm$\,0.5}
\expandafter\def\csname R@union_f0.1_e10:lp5:n\endcsname{3}
\expandafter\def\csname R@union_f0.1_e10:lp5:pm\endcsname{73.7\,$\pm$\,0.4}
\expandafter\def\csname R@union_f0.1_e10:lp5_train\endcsname{84.6}
\expandafter\def\csname R@union_f0.1_e10:lp5_train:n\endcsname{3}
\expandafter\def\csname R@union_f0.1_e10:lp5_train:pm\endcsname{84.6\,$\pm$\,2.8}
\expandafter\def\csname R@union_f0.1_e10:seen_cdnv\endcsname{1.45}
\expandafter\def\csname R@union_f0.1_e10:seen_cdnv:n\endcsname{3}
\expandafter\def\csname R@union_f0.1_e10:seen_cdnv:pm\endcsname{1.45\,$\pm$\,0.05}
\expandafter\def\csname R@union_f0.1_e10:test_cdnv\endcsname{1.46}
\expandafter\def\csname R@union_f0.1_e10:test_cdnv:n\endcsname{3}
\expandafter\def\csname R@union_f0.1_e10:test_cdnv:pm\endcsname{1.46\,$\pm$\,0.05}
\expandafter\def\csname R@union_f0.1_e10:time\endcsname{2}
\expandafter\def\csname R@union_f0.1_e200:cdnv_lab\endcsname{0.51}
\expandafter\def\csname R@union_f0.1_e200:cdnv_lab:n\endcsname{5}
\expandafter\def\csname R@union_f0.1_e200:cdnv_lab:pm\endcsname{0.51\,$\pm$\,0.03}
\expandafter\def\csname R@union_f0.1_e200:cdnv_ratio\endcsname{3.2}
\expandafter\def\csname R@union_f0.1_e200:cdnv_rest\endcsname{1.62}
\expandafter\def\csname R@union_f0.1_e200:cdnv_rest:n\endcsname{5}
\expandafter\def\csname R@union_f0.1_e200:cdnv_rest:pm\endcsname{1.62\,$\pm$\,0.03}
\expandafter\def\csname R@union_f0.1_e200:cdnv_test\endcsname{1.64}
\expandafter\def\csname R@union_f0.1_e200:cdnv_test:n\endcsname{5}
\expandafter\def\csname R@union_f0.1_e200:cdnv_test:pm\endcsname{1.64\,$\pm$\,0.03}
\expandafter\def\csname R@union_f0.1_e200:cka_hist\endcsname{0.19}
\expandafter\def\csname R@union_f0.1_e200:cka_hist:n\endcsname{5}
\expandafter\def\csname R@union_f0.1_e200:cka_hist:pm\endcsname{0.19\,$\pm$\,0.00}
\expandafter\def\csname R@union_f0.1_e200:cka_label\endcsname{0.48}
\expandafter\def\csname R@union_f0.1_e200:cka_label:n\endcsname{5}
\expandafter\def\csname R@union_f0.1_e200:cka_label:pm\endcsname{0.48\,$\pm$\,0.01}
\expandafter\def\csname R@union_f0.1_e200:fm\endcsname{93.5}
\expandafter\def\csname R@union_f0.1_e200:fm:n\endcsname{3}
\expandafter\def\csname R@union_f0.1_e200:fm:pm\endcsname{93.5\,$\pm$\,0.1}
\expandafter\def\csname R@union_f0.1_e200:ft\endcsname{81.6}
\expandafter\def\csname R@union_f0.1_e200:ft:n\endcsname{5}
\expandafter\def\csname R@union_f0.1_e200:ft:pm\endcsname{81.6\,$\pm$\,0.2}
\expandafter\def\csname R@union_f0.1_e200:ftd\endcsname{82.5}
\expandafter\def\csname R@union_f0.1_e200:ftd:n\endcsname{3}
\expandafter\def\csname R@union_f0.1_e200:ftd:pm\endcsname{82.5\,$\pm$\,0.5}
\expandafter\def\csname R@union_f0.1_e200:fto\endcsname{86.5}
\expandafter\def\csname R@union_f0.1_e200:fto0\endcsname{87.3}
\expandafter\def\csname R@union_f0.1_e200:fto0:n\endcsname{1}
\expandafter\def\csname R@union_f0.1_e200:fto0:pm\endcsname{87.3}
\expandafter\def\csname R@union_f0.1_e200:fto:n\endcsname{2}
\expandafter\def\csname R@union_f0.1_e200:fto:pm\endcsname{86.5\,$\pm$\,0.3}
\expandafter\def\csname R@union_f0.1_e200:fts\endcsname{82.1}
\expandafter\def\csname R@union_f0.1_e200:fts:n\endcsname{3}
\expandafter\def\csname R@union_f0.1_e200:fts:pm\endcsname{82.1\,$\pm$\,0.2}
\expandafter\def\csname R@union_f0.1_e200:ftt\endcsname{82.1}
\expandafter\def\csname R@union_f0.1_e200:ftt:n\endcsname{3}
\expandafter\def\csname R@union_f0.1_e200:ftt:pm\endcsname{82.1\,$\pm$\,0.1}
\expandafter\def\csname R@union_f0.1_e200:ftx\endcsname{82.1}
\expandafter\def\csname R@union_f0.1_e200:ftx:n\endcsname{3}
\expandafter\def\csname R@union_f0.1_e200:ftx:pm\endcsname{82.1\,$\pm$\,0.2}
\expandafter\def\csname R@union_f0.1_e200:knn\endcsname{84.3}
\expandafter\def\csname R@union_f0.1_e200:knn:n\endcsname{5}
\expandafter\def\csname R@union_f0.1_e200:knn:pm\endcsname{84.3\,$\pm$\,0.3}
\expandafter\def\csname R@union_f0.1_e200:linear_acc_gray\endcsname{84.8}
\expandafter\def\csname R@union_f0.1_e200:linear_acc_gray:n\endcsname{5}
\expandafter\def\csname R@union_f0.1_e200:linear_acc_gray:pm\endcsname{84.8\,$\pm$\,0.4}
\expandafter\def\csname R@union_f0.1_e200:lp5\endcsname{80.7}
\expandafter\def\csname R@union_f0.1_e200:lp50\endcsname{86.2}
\expandafter\def\csname R@union_f0.1_e200:lp50:n\endcsname{5}
\expandafter\def\csname R@union_f0.1_e200:lp50:pm\endcsname{86.2\,$\pm$\,0.4}
\expandafter\def\csname R@union_f0.1_e200:lp5:n\endcsname{5}
\expandafter\def\csname R@union_f0.1_e200:lp5:pm\endcsname{80.7\,$\pm$\,0.6}
\expandafter\def\csname R@union_f0.1_e200:lp5_train\endcsname{100.0}
\expandafter\def\csname R@union_f0.1_e200:lp5_train:n\endcsname{5}
\expandafter\def\csname R@union_f0.1_e200:lp5_train:pm\endcsname{100.0\,$\pm$\,0.0}
\expandafter\def\csname R@union_f0.1_e200:lp5ho\endcsname{81.1}
\expandafter\def\csname R@union_f0.1_e200:lp5ho:n\endcsname{3}
\expandafter\def\csname R@union_f0.1_e200:lp5ho:pm\endcsname{81.1\,$\pm$\,0.3}
\expandafter\def\csname R@union_f0.1_e200:seen_cdnv\endcsname{1.61}
\expandafter\def\csname R@union_f0.1_e200:seen_cdnv:n\endcsname{5}
\expandafter\def\csname R@union_f0.1_e200:seen_cdnv:pm\endcsname{1.61\,$\pm$\,0.03}
\expandafter\def\csname R@union_f0.1_e200:test_cdnv\endcsname{1.64}
\expandafter\def\csname R@union_f0.1_e200:test_cdnv:n\endcsname{5}
\expandafter\def\csname R@union_f0.1_e200:test_cdnv:pm\endcsname{1.64\,$\pm$\,0.03}
\expandafter\def\csname R@union_f0.1_e200:time\endcsname{24}
\expandafter\def\csname R@union_f0.1_e25:cdnv_lab\endcsname{0.80}
\expandafter\def\csname R@union_f0.1_e25:cdnv_lab:n\endcsname{3}
\expandafter\def\csname R@union_f0.1_e25:cdnv_lab:pm\endcsname{0.80\,$\pm$\,0.02}
\expandafter\def\csname R@union_f0.1_e25:cdnv_rest\endcsname{1.23}
\expandafter\def\csname R@union_f0.1_e25:cdnv_rest:n\endcsname{3}
\expandafter\def\csname R@union_f0.1_e25:cdnv_rest:pm\endcsname{1.23\,$\pm$\,0.03}
\expandafter\def\csname R@union_f0.1_e25:cdnv_test\endcsname{1.24}
\expandafter\def\csname R@union_f0.1_e25:cdnv_test:n\endcsname{3}
\expandafter\def\csname R@union_f0.1_e25:cdnv_test:pm\endcsname{1.24\,$\pm$\,0.03}
\expandafter\def\csname R@union_f0.1_e25:cka_hist\endcsname{0.23}
\expandafter\def\csname R@union_f0.1_e25:cka_hist:n\endcsname{3}
\expandafter\def\csname R@union_f0.1_e25:cka_hist:pm\endcsname{0.23\,$\pm$\,0.01}
\expandafter\def\csname R@union_f0.1_e25:cka_label\endcsname{0.47}
\expandafter\def\csname R@union_f0.1_e25:cka_label:n\endcsname{3}
\expandafter\def\csname R@union_f0.1_e25:cka_label:pm\endcsname{0.47\,$\pm$\,0.01}
\expandafter\def\csname R@union_f0.1_e25:ft\endcsname{81.9}
\expandafter\def\csname R@union_f0.1_e25:ft:n\endcsname{1}
\expandafter\def\csname R@union_f0.1_e25:ft:pm\endcsname{81.9}
\expandafter\def\csname R@union_f0.1_e25:knn\endcsname{81.3}
\expandafter\def\csname R@union_f0.1_e25:knn:n\endcsname{3}
\expandafter\def\csname R@union_f0.1_e25:knn:pm\endcsname{81.3\,$\pm$\,0.3}
\expandafter\def\csname R@union_f0.1_e25:linear_acc_gray\endcsname{81.4}
\expandafter\def\csname R@union_f0.1_e25:linear_acc_gray:n\endcsname{3}
\expandafter\def\csname R@union_f0.1_e25:linear_acc_gray:pm\endcsname{81.4\,$\pm$\,0.2}
\expandafter\def\csname R@union_f0.1_e25:lp5\endcsname{80.7}
\expandafter\def\csname R@union_f0.1_e25:lp50\endcsname{83.5}
\expandafter\def\csname R@union_f0.1_e25:lp50:n\endcsname{3}
\expandafter\def\csname R@union_f0.1_e25:lp50:pm\endcsname{83.5\,$\pm$\,0.4}
\expandafter\def\csname R@union_f0.1_e25:lp5:n\endcsname{3}
\expandafter\def\csname R@union_f0.1_e25:lp5:pm\endcsname{80.7\,$\pm$\,0.3}
\expandafter\def\csname R@union_f0.1_e25:lp5_train\endcsname{98.8}
\expandafter\def\csname R@union_f0.1_e25:lp5_train:n\endcsname{3}
\expandafter\def\csname R@union_f0.1_e25:lp5_train:pm\endcsname{98.8\,$\pm$\,0.1}
\expandafter\def\csname R@union_f0.1_e25:seen_cdnv\endcsname{1.18}
\expandafter\def\csname R@union_f0.1_e25:seen_cdnv:n\endcsname{3}
\expandafter\def\csname R@union_f0.1_e25:seen_cdnv:pm\endcsname{1.18\,$\pm$\,0.02}
\expandafter\def\csname R@union_f0.1_e25:test_cdnv\endcsname{1.24}
\expandafter\def\csname R@union_f0.1_e25:test_cdnv:n\endcsname{3}
\expandafter\def\csname R@union_f0.1_e25:test_cdnv:pm\endcsname{1.24\,$\pm$\,0.03}
\expandafter\def\csname R@union_f0.1_e25:time\endcsname{3}
\expandafter\def\csname R@union_f0.1_e400:cdnv_lab\endcsname{0.48}
\expandafter\def\csname R@union_f0.1_e400:cdnv_lab:n\endcsname{3}
\expandafter\def\csname R@union_f0.1_e400:cdnv_lab:pm\endcsname{0.48\,$\pm$\,0.01}
\expandafter\def\csname R@union_f0.1_e400:cdnv_rest\endcsname{1.61}
\expandafter\def\csname R@union_f0.1_e400:cdnv_rest:n\endcsname{3}
\expandafter\def\csname R@union_f0.1_e400:cdnv_rest:pm\endcsname{1.61\,$\pm$\,0.08}
\expandafter\def\csname R@union_f0.1_e400:cdnv_test\endcsname{1.68}
\expandafter\def\csname R@union_f0.1_e400:cdnv_test:n\endcsname{3}
\expandafter\def\csname R@union_f0.1_e400:cdnv_test:pm\endcsname{1.68\,$\pm$\,0.08}
\expandafter\def\csname R@union_f0.1_e400:cka_hist\endcsname{0.17}
\expandafter\def\csname R@union_f0.1_e400:cka_hist:n\endcsname{3}
\expandafter\def\csname R@union_f0.1_e400:cka_hist:pm\endcsname{0.17\,$\pm$\,0.00}
\expandafter\def\csname R@union_f0.1_e400:cka_label\endcsname{0.48}
\expandafter\def\csname R@union_f0.1_e400:cka_label:n\endcsname{3}
\expandafter\def\csname R@union_f0.1_e400:cka_label:pm\endcsname{0.48\,$\pm$\,0.02}
\expandafter\def\csname R@union_f0.1_e400:ft\endcsname{81.5}
\expandafter\def\csname R@union_f0.1_e400:ft:n\endcsname{3}
\expandafter\def\csname R@union_f0.1_e400:ft:pm\endcsname{81.5\,$\pm$\,0.5}
\expandafter\def\csname R@union_f0.1_e400:knn\endcsname{85.3}
\expandafter\def\csname R@union_f0.1_e400:knn:n\endcsname{3}
\expandafter\def\csname R@union_f0.1_e400:knn:pm\endcsname{85.3\,$\pm$\,0.3}
\expandafter\def\csname R@union_f0.1_e400:linear_acc_gray\endcsname{85.6}
\expandafter\def\csname R@union_f0.1_e400:linear_acc_gray:n\endcsname{3}
\expandafter\def\csname R@union_f0.1_e400:linear_acc_gray:pm\endcsname{85.6\,$\pm$\,0.1}
\expandafter\def\csname R@union_f0.1_e400:lp5\endcsname{81.0}
\expandafter\def\csname R@union_f0.1_e400:lp50\endcsname{87.0}
\expandafter\def\csname R@union_f0.1_e400:lp50:n\endcsname{3}
\expandafter\def\csname R@union_f0.1_e400:lp50:pm\endcsname{87.0\,$\pm$\,0.2}
\expandafter\def\csname R@union_f0.1_e400:lp5:n\endcsname{3}
\expandafter\def\csname R@union_f0.1_e400:lp5:pm\endcsname{81.0\,$\pm$\,0.4}
\expandafter\def\csname R@union_f0.1_e400:lp5_train\endcsname{100.0}
\expandafter\def\csname R@union_f0.1_e400:lp5_train:n\endcsname{3}
\expandafter\def\csname R@union_f0.1_e400:lp5_train:pm\endcsname{100.0\,$\pm$\,0.0}
\expandafter\def\csname R@union_f0.1_e400:seen_cdnv\endcsname{1.66}
\expandafter\def\csname R@union_f0.1_e400:seen_cdnv:n\endcsname{3}
\expandafter\def\csname R@union_f0.1_e400:seen_cdnv:pm\endcsname{1.66\,$\pm$\,0.08}
\expandafter\def\csname R@union_f0.1_e400:test_cdnv\endcsname{1.68}
\expandafter\def\csname R@union_f0.1_e400:test_cdnv:n\endcsname{3}
\expandafter\def\csname R@union_f0.1_e400:test_cdnv:pm\endcsname{1.68\,$\pm$\,0.08}
\expandafter\def\csname R@union_f0.1_e400:time\endcsname{101}
\expandafter\def\csname R@union_f0.1_e50:cdnv_lab\endcsname{0.71}
\expandafter\def\csname R@union_f0.1_e50:cdnv_lab:n\endcsname{3}
\expandafter\def\csname R@union_f0.1_e50:cdnv_lab:pm\endcsname{0.71\,$\pm$\,0.00}
\expandafter\def\csname R@union_f0.1_e50:cdnv_rest\endcsname{1.48}
\expandafter\def\csname R@union_f0.1_e50:cdnv_rest:n\endcsname{3}
\expandafter\def\csname R@union_f0.1_e50:cdnv_rest:pm\endcsname{1.48\,$\pm$\,0.02}
\expandafter\def\csname R@union_f0.1_e50:cdnv_test\endcsname{1.47}
\expandafter\def\csname R@union_f0.1_e50:cdnv_test:n\endcsname{3}
\expandafter\def\csname R@union_f0.1_e50:cdnv_test:pm\endcsname{1.47\,$\pm$\,0.02}
\expandafter\def\csname R@union_f0.1_e50:cka_hist\endcsname{0.20}
\expandafter\def\csname R@union_f0.1_e50:cka_hist:n\endcsname{3}
\expandafter\def\csname R@union_f0.1_e50:cka_hist:pm\endcsname{0.20\,$\pm$\,0.01}
\expandafter\def\csname R@union_f0.1_e50:cka_label\endcsname{0.47}
\expandafter\def\csname R@union_f0.1_e50:cka_label:n\endcsname{3}
\expandafter\def\csname R@union_f0.1_e50:cka_label:pm\endcsname{0.47\,$\pm$\,0.00}
\expandafter\def\csname R@union_f0.1_e50:knn\endcsname{83.0}
\expandafter\def\csname R@union_f0.1_e50:knn:n\endcsname{3}
\expandafter\def\csname R@union_f0.1_e50:knn:pm\endcsname{83.0\,$\pm$\,0.4}
\expandafter\def\csname R@union_f0.1_e50:linear_acc_gray\endcsname{83.3}
\expandafter\def\csname R@union_f0.1_e50:linear_acc_gray:n\endcsname{3}
\expandafter\def\csname R@union_f0.1_e50:linear_acc_gray:pm\endcsname{83.3\,$\pm$\,0.3}
\expandafter\def\csname R@union_f0.1_e50:lp5\endcsname{82.0}
\expandafter\def\csname R@union_f0.1_e50:lp50\endcsname{85.0}
\expandafter\def\csname R@union_f0.1_e50:lp50:n\endcsname{3}
\expandafter\def\csname R@union_f0.1_e50:lp50:pm\endcsname{85.0\,$\pm$\,0.5}
\expandafter\def\csname R@union_f0.1_e50:lp5:n\endcsname{3}
\expandafter\def\csname R@union_f0.1_e50:lp5:pm\endcsname{82.0\,$\pm$\,0.2}
\expandafter\def\csname R@union_f0.1_e50:lp5_train\endcsname{100.0}
\expandafter\def\csname R@union_f0.1_e50:lp5_train:n\endcsname{3}
\expandafter\def\csname R@union_f0.1_e50:lp5_train:pm\endcsname{100.0\,$\pm$\,0.0}
\expandafter\def\csname R@union_f0.1_e50:seen_cdnv\endcsname{1.38}
\expandafter\def\csname R@union_f0.1_e50:seen_cdnv:n\endcsname{3}
\expandafter\def\csname R@union_f0.1_e50:seen_cdnv:pm\endcsname{1.38\,$\pm$\,0.02}
\expandafter\def\csname R@union_f0.1_e50:test_cdnv\endcsname{1.47}
\expandafter\def\csname R@union_f0.1_e50:test_cdnv:n\endcsname{3}
\expandafter\def\csname R@union_f0.1_e50:test_cdnv:pm\endcsname{1.47\,$\pm$\,0.02}
\expandafter\def\csname R@union_f0.1_e50:time\endcsname{6}
\expandafter\def\csname R@union_f0.1_exp6_e100:cdnv_lab\endcsname{0.80}
\expandafter\def\csname R@union_f0.1_exp6_e100:cdnv_lab:n\endcsname{3}
\expandafter\def\csname R@union_f0.1_exp6_e100:cdnv_lab:pm\endcsname{0.80\,$\pm$\,0.01}
\expandafter\def\csname R@union_f0.1_exp6_e100:cdnv_rest\endcsname{2.53}
\expandafter\def\csname R@union_f0.1_exp6_e100:cdnv_rest:n\endcsname{3}
\expandafter\def\csname R@union_f0.1_exp6_e100:cdnv_rest:pm\endcsname{2.53\,$\pm$\,0.04}
\expandafter\def\csname R@union_f0.1_exp6_e100:cdnv_test\endcsname{2.48}
\expandafter\def\csname R@union_f0.1_exp6_e100:cdnv_test:n\endcsname{3}
\expandafter\def\csname R@union_f0.1_exp6_e100:cdnv_test:pm\endcsname{2.48\,$\pm$\,0.04}
\expandafter\def\csname R@union_f0.1_exp6_e100:cka_hist\endcsname{0.29}
\expandafter\def\csname R@union_f0.1_exp6_e100:cka_hist:n\endcsname{3}
\expandafter\def\csname R@union_f0.1_exp6_e100:cka_hist:pm\endcsname{0.29\,$\pm$\,0.01}
\expandafter\def\csname R@union_f0.1_exp6_e100:cka_label\endcsname{0.37}
\expandafter\def\csname R@union_f0.1_exp6_e100:cka_label:n\endcsname{3}
\expandafter\def\csname R@union_f0.1_exp6_e100:cka_label:pm\endcsname{0.37\,$\pm$\,0.00}
\expandafter\def\csname R@union_f0.1_exp6_e100:knn\endcsname{77.0}
\expandafter\def\csname R@union_f0.1_exp6_e100:knn:n\endcsname{3}
\expandafter\def\csname R@union_f0.1_exp6_e100:knn:pm\endcsname{77.0\,$\pm$\,0.6}
\expandafter\def\csname R@union_f0.1_exp6_e100:linear_acc_gray\endcsname{78.8}
\expandafter\def\csname R@union_f0.1_exp6_e100:linear_acc_gray:n\endcsname{3}
\expandafter\def\csname R@union_f0.1_exp6_e100:linear_acc_gray:pm\endcsname{78.8\,$\pm$\,0.3}
\expandafter\def\csname R@union_f0.1_exp6_e100:lp5\endcsname{74.7}
\expandafter\def\csname R@union_f0.1_exp6_e100:lp50\endcsname{81.0}
\expandafter\def\csname R@union_f0.1_exp6_e100:lp50:n\endcsname{3}
\expandafter\def\csname R@union_f0.1_exp6_e100:lp50:pm\endcsname{81.0\,$\pm$\,0.3}
\expandafter\def\csname R@union_f0.1_exp6_e100:lp5:n\endcsname{3}
\expandafter\def\csname R@union_f0.1_exp6_e100:lp5:pm\endcsname{74.7\,$\pm$\,0.5}
\expandafter\def\csname R@union_f0.1_exp6_e100:lp5_train\endcsname{100.0}
\expandafter\def\csname R@union_f0.1_exp6_e100:lp5_train:n\endcsname{3}
\expandafter\def\csname R@union_f0.1_exp6_e100:lp5_train:pm\endcsname{100.0\,$\pm$\,0.0}
\expandafter\def\csname R@union_f0.1_exp6_e100:seen_cdnv\endcsname{2.35}
\expandafter\def\csname R@union_f0.1_exp6_e100:seen_cdnv:n\endcsname{3}
\expandafter\def\csname R@union_f0.1_exp6_e100:seen_cdnv:pm\endcsname{2.35\,$\pm$\,0.03}
\expandafter\def\csname R@union_f0.1_exp6_e100:test_cdnv\endcsname{2.49}
\expandafter\def\csname R@union_f0.1_exp6_e100:test_cdnv:n\endcsname{3}
\expandafter\def\csname R@union_f0.1_exp6_e100:test_cdnv:pm\endcsname{2.49\,$\pm$\,0.04}
\expandafter\def\csname R@union_f0.1_exp6_e100:time\endcsname{22}
\expandafter\def\csname R@union_f0.2_e100:cdnv_lab\endcsname{0.82}
\expandafter\def\csname R@union_f0.2_e100:cdnv_lab:n\endcsname{1}
\expandafter\def\csname R@union_f0.2_e100:cdnv_lab:pm\endcsname{0.82}
\expandafter\def\csname R@union_f0.2_e100:cdnv_rest\endcsname{1.56}
\expandafter\def\csname R@union_f0.2_e100:cdnv_rest:n\endcsname{1}
\expandafter\def\csname R@union_f0.2_e100:cdnv_rest:pm\endcsname{1.56}
\expandafter\def\csname R@union_f0.2_e100:cdnv_test\endcsname{1.60}
\expandafter\def\csname R@union_f0.2_e100:cdnv_test:n\endcsname{1}
\expandafter\def\csname R@union_f0.2_e100:cdnv_test:pm\endcsname{1.60}
\expandafter\def\csname R@union_f0.2_e100:cka_hist\endcsname{0.18}
\expandafter\def\csname R@union_f0.2_e100:cka_hist:n\endcsname{1}
\expandafter\def\csname R@union_f0.2_e100:cka_hist:pm\endcsname{0.18}
\expandafter\def\csname R@union_f0.2_e100:cka_label\endcsname{0.51}
\expandafter\def\csname R@union_f0.2_e100:cka_label:n\endcsname{1}
\expandafter\def\csname R@union_f0.2_e100:cka_label:pm\endcsname{0.51}
\expandafter\def\csname R@union_f0.2_e100:ft\endcsname{87.2}
\expandafter\def\csname R@union_f0.2_e100:ft:n\endcsname{1}
\expandafter\def\csname R@union_f0.2_e100:ft:pm\endcsname{87.2}
\expandafter\def\csname R@union_f0.2_e100:knn\endcsname{86.5}
\expandafter\def\csname R@union_f0.2_e100:knn:n\endcsname{1}
\expandafter\def\csname R@union_f0.2_e100:knn:pm\endcsname{86.5}
\expandafter\def\csname R@union_f0.2_e100:linear_acc_gray\endcsname{86.3}
\expandafter\def\csname R@union_f0.2_e100:linear_acc_gray:n\endcsname{1}
\expandafter\def\csname R@union_f0.2_e100:linear_acc_gray:pm\endcsname{86.3}
\expandafter\def\csname R@union_f0.2_e100:lp5\endcsname{86.2}
\expandafter\def\csname R@union_f0.2_e100:lp50\endcsname{87.9}
\expandafter\def\csname R@union_f0.2_e100:lp50:n\endcsname{1}
\expandafter\def\csname R@union_f0.2_e100:lp50:pm\endcsname{87.9}
\expandafter\def\csname R@union_f0.2_e100:lp5:n\endcsname{1}
\expandafter\def\csname R@union_f0.2_e100:lp5:pm\endcsname{86.2}
\expandafter\def\csname R@union_f0.2_e100:lp5_train\endcsname{100.0}
\expandafter\def\csname R@union_f0.2_e100:lp5_train:n\endcsname{1}
\expandafter\def\csname R@union_f0.2_e100:lp5_train:pm\endcsname{100.0}
\expandafter\def\csname R@union_f0.2_e100:seen_cdnv\endcsname{1.47}
\expandafter\def\csname R@union_f0.2_e100:seen_cdnv:n\endcsname{1}
\expandafter\def\csname R@union_f0.2_e100:seen_cdnv:pm\endcsname{1.47}
\expandafter\def\csname R@union_f0.2_e100:test_cdnv\endcsname{1.60}
\expandafter\def\csname R@union_f0.2_e100:test_cdnv:n\endcsname{1}
\expandafter\def\csname R@union_f0.2_e100:test_cdnv:pm\endcsname{1.60}
\expandafter\def\csname R@union_f0.2_e100:time\endcsname{12}
\expandafter\def\csname R@union_f0.2_e25:cdnv_lab\endcsname{0.87}
\expandafter\def\csname R@union_f0.2_e25:cdnv_lab:n\endcsname{1}
\expandafter\def\csname R@union_f0.2_e25:cdnv_lab:pm\endcsname{0.87}
\expandafter\def\csname R@union_f0.2_e25:cdnv_rest\endcsname{1.02}
\expandafter\def\csname R@union_f0.2_e25:cdnv_rest:n\endcsname{1}
\expandafter\def\csname R@union_f0.2_e25:cdnv_rest:pm\endcsname{1.02}
\expandafter\def\csname R@union_f0.2_e25:cdnv_test\endcsname{1.05}
\expandafter\def\csname R@union_f0.2_e25:cdnv_test:n\endcsname{1}
\expandafter\def\csname R@union_f0.2_e25:cdnv_test:pm\endcsname{1.05}
\expandafter\def\csname R@union_f0.2_e25:cka_hist\endcsname{0.23}
\expandafter\def\csname R@union_f0.2_e25:cka_hist:n\endcsname{1}
\expandafter\def\csname R@union_f0.2_e25:cka_hist:pm\endcsname{0.23}
\expandafter\def\csname R@union_f0.2_e25:cka_label\endcsname{0.49}
\expandafter\def\csname R@union_f0.2_e25:cka_label:n\endcsname{1}
\expandafter\def\csname R@union_f0.2_e25:cka_label:pm\endcsname{0.49}
\expandafter\def\csname R@union_f0.2_e25:ft\endcsname{85.2}
\expandafter\def\csname R@union_f0.2_e25:ft:n\endcsname{1}
\expandafter\def\csname R@union_f0.2_e25:ft:pm\endcsname{85.2}
\expandafter\def\csname R@union_f0.2_e25:knn\endcsname{82.7}
\expandafter\def\csname R@union_f0.2_e25:knn:n\endcsname{1}
\expandafter\def\csname R@union_f0.2_e25:knn:pm\endcsname{82.7}
\expandafter\def\csname R@union_f0.2_e25:linear_acc_gray\endcsname{82.9}
\expandafter\def\csname R@union_f0.2_e25:linear_acc_gray:n\endcsname{1}
\expandafter\def\csname R@union_f0.2_e25:linear_acc_gray:pm\endcsname{82.9}
\expandafter\def\csname R@union_f0.2_e25:lp5\endcsname{83.6}
\expandafter\def\csname R@union_f0.2_e25:lp50\endcsname{84.8}
\expandafter\def\csname R@union_f0.2_e25:lp50:n\endcsname{1}
\expandafter\def\csname R@union_f0.2_e25:lp50:pm\endcsname{84.8}
\expandafter\def\csname R@union_f0.2_e25:lp5:n\endcsname{1}
\expandafter\def\csname R@union_f0.2_e25:lp5:pm\endcsname{83.6}
\expandafter\def\csname R@union_f0.2_e25:lp5_train\endcsname{95.5}
\expandafter\def\csname R@union_f0.2_e25:lp5_train:n\endcsname{1}
\expandafter\def\csname R@union_f0.2_e25:lp5_train:pm\endcsname{95.5}
\expandafter\def\csname R@union_f0.2_e25:seen_cdnv\endcsname{1.01}
\expandafter\def\csname R@union_f0.2_e25:seen_cdnv:n\endcsname{1}
\expandafter\def\csname R@union_f0.2_e25:seen_cdnv:pm\endcsname{1.01}
\expandafter\def\csname R@union_f0.2_e25:test_cdnv\endcsname{1.05}
\expandafter\def\csname R@union_f0.2_e25:test_cdnv:n\endcsname{1}
\expandafter\def\csname R@union_f0.2_e25:test_cdnv:pm\endcsname{1.05}
\expandafter\def\csname R@union_f0.2_e25:time\endcsname{7}
\expandafter\def\csname R@union_f0.2_e400:cdnv_lab\endcsname{0.76}
\expandafter\def\csname R@union_f0.2_e400:cdnv_lab:n\endcsname{1}
\expandafter\def\csname R@union_f0.2_e400:cdnv_lab:pm\endcsname{0.76}
\expandafter\def\csname R@union_f0.2_e400:cdnv_rest\endcsname{1.73}
\expandafter\def\csname R@union_f0.2_e400:cdnv_rest:n\endcsname{1}
\expandafter\def\csname R@union_f0.2_e400:cdnv_rest:pm\endcsname{1.73}
\expandafter\def\csname R@union_f0.2_e400:cdnv_test\endcsname{1.78}
\expandafter\def\csname R@union_f0.2_e400:cdnv_test:n\endcsname{1}
\expandafter\def\csname R@union_f0.2_e400:cdnv_test:pm\endcsname{1.78}
\expandafter\def\csname R@union_f0.2_e400:cka_hist\endcsname{0.17}
\expandafter\def\csname R@union_f0.2_e400:cka_hist:n\endcsname{1}
\expandafter\def\csname R@union_f0.2_e400:cka_hist:pm\endcsname{0.17}
\expandafter\def\csname R@union_f0.2_e400:cka_label\endcsname{0.51}
\expandafter\def\csname R@union_f0.2_e400:cka_label:n\endcsname{1}
\expandafter\def\csname R@union_f0.2_e400:cka_label:pm\endcsname{0.51}
\expandafter\def\csname R@union_f0.2_e400:ft\endcsname{86.5}
\expandafter\def\csname R@union_f0.2_e400:ft:n\endcsname{1}
\expandafter\def\csname R@union_f0.2_e400:ft:pm\endcsname{86.5}
\expandafter\def\csname R@union_f0.2_e400:knn\endcsname{87.3}
\expandafter\def\csname R@union_f0.2_e400:knn:n\endcsname{1}
\expandafter\def\csname R@union_f0.2_e400:knn:pm\endcsname{87.3}
\expandafter\def\csname R@union_f0.2_e400:linear_acc_gray\endcsname{87.6}
\expandafter\def\csname R@union_f0.2_e400:linear_acc_gray:n\endcsname{1}
\expandafter\def\csname R@union_f0.2_e400:linear_acc_gray:pm\endcsname{87.6}
\expandafter\def\csname R@union_f0.2_e400:lp5\endcsname{85.9}
\expandafter\def\csname R@union_f0.2_e400:lp50\endcsname{88.7}
\expandafter\def\csname R@union_f0.2_e400:lp50:n\endcsname{1}
\expandafter\def\csname R@union_f0.2_e400:lp50:pm\endcsname{88.7}
\expandafter\def\csname R@union_f0.2_e400:lp5:n\endcsname{1}
\expandafter\def\csname R@union_f0.2_e400:lp5:pm\endcsname{85.9}
\expandafter\def\csname R@union_f0.2_e400:lp5_train\endcsname{100.0}
\expandafter\def\csname R@union_f0.2_e400:lp5_train:n\endcsname{1}
\expandafter\def\csname R@union_f0.2_e400:lp5_train:pm\endcsname{100.0}
\expandafter\def\csname R@union_f0.2_e400:seen_cdnv\endcsname{1.69}
\expandafter\def\csname R@union_f0.2_e400:seen_cdnv:n\endcsname{1}
\expandafter\def\csname R@union_f0.2_e400:seen_cdnv:pm\endcsname{1.69}
\expandafter\def\csname R@union_f0.2_e400:test_cdnv\endcsname{1.78}
\expandafter\def\csname R@union_f0.2_e400:test_cdnv:n\endcsname{1}
\expandafter\def\csname R@union_f0.2_e400:test_cdnv:pm\endcsname{1.78}
\expandafter\def\csname R@union_f0.2_e400:time\endcsname{101}
\expandafter\def\csname R@union_f0.5_e100:cdnv_lab\endcsname{0.99}
\expandafter\def\csname R@union_f0.5_e100:cdnv_lab:n\endcsname{1}
\expandafter\def\csname R@union_f0.5_e100:cdnv_lab:pm\endcsname{0.99}
\expandafter\def\csname R@union_f0.5_e100:cdnv_rest\endcsname{1.17}
\expandafter\def\csname R@union_f0.5_e100:cdnv_rest:n\endcsname{1}
\expandafter\def\csname R@union_f0.5_e100:cdnv_rest:pm\endcsname{1.17}
\expandafter\def\csname R@union_f0.5_e100:cdnv_test\endcsname{1.30}
\expandafter\def\csname R@union_f0.5_e100:cdnv_test:n\endcsname{1}
\expandafter\def\csname R@union_f0.5_e100:cdnv_test:pm\endcsname{1.30}
\expandafter\def\csname R@union_f0.5_e100:cka_hist\endcsname{0.17}
\expandafter\def\csname R@union_f0.5_e100:cka_hist:n\endcsname{1}
\expandafter\def\csname R@union_f0.5_e100:cka_hist:pm\endcsname{0.17}
\expandafter\def\csname R@union_f0.5_e100:cka_label\endcsname{0.57}
\expandafter\def\csname R@union_f0.5_e100:cka_label:n\endcsname{1}
\expandafter\def\csname R@union_f0.5_e100:cka_label:pm\endcsname{0.57}
\expandafter\def\csname R@union_f0.5_e100:ft\endcsname{92.1}
\expandafter\def\csname R@union_f0.5_e100:ft:n\endcsname{1}
\expandafter\def\csname R@union_f0.5_e100:ft:pm\endcsname{92.1}
\expandafter\def\csname R@union_f0.5_e100:knn\endcsname{90.2}
\expandafter\def\csname R@union_f0.5_e100:knn:n\endcsname{1}
\expandafter\def\csname R@union_f0.5_e100:knn:pm\endcsname{90.2}
\expandafter\def\csname R@union_f0.5_e100:linear_acc_gray\endcsname{89.0}
\expandafter\def\csname R@union_f0.5_e100:linear_acc_gray:n\endcsname{1}
\expandafter\def\csname R@union_f0.5_e100:linear_acc_gray:pm\endcsname{89.0}
\expandafter\def\csname R@union_f0.5_e100:lp5\endcsname{90.4}
\expandafter\def\csname R@union_f0.5_e100:lp50\endcsname{90.9}
\expandafter\def\csname R@union_f0.5_e100:lp50:n\endcsname{1}
\expandafter\def\csname R@union_f0.5_e100:lp50:pm\endcsname{90.9}
\expandafter\def\csname R@union_f0.5_e100:lp5:n\endcsname{1}
\expandafter\def\csname R@union_f0.5_e100:lp5:pm\endcsname{90.4}
\expandafter\def\csname R@union_f0.5_e100:lp5_train\endcsname{100.0}
\expandafter\def\csname R@union_f0.5_e100:lp5_train:n\endcsname{1}
\expandafter\def\csname R@union_f0.5_e100:lp5_train:pm\endcsname{100.0}
\expandafter\def\csname R@union_f0.5_e100:seen_cdnv\endcsname{1.15}
\expandafter\def\csname R@union_f0.5_e100:seen_cdnv:n\endcsname{1}
\expandafter\def\csname R@union_f0.5_e100:seen_cdnv:pm\endcsname{1.15}
\expandafter\def\csname R@union_f0.5_e100:test_cdnv\endcsname{1.30}
\expandafter\def\csname R@union_f0.5_e100:test_cdnv:n\endcsname{1}
\expandafter\def\csname R@union_f0.5_e100:test_cdnv:pm\endcsname{1.30}
\expandafter\def\csname R@union_f0.5_e100:time\endcsname{22}
\expandafter\def\csname R@union_f0.5_e25:cdnv_lab\endcsname{0.91}
\expandafter\def\csname R@union_f0.5_e25:cdnv_lab:n\endcsname{1}
\expandafter\def\csname R@union_f0.5_e25:cdnv_lab:pm\endcsname{0.91}
\expandafter\def\csname R@union_f0.5_e25:cdnv_rest\endcsname{0.94}
\expandafter\def\csname R@union_f0.5_e25:cdnv_rest:n\endcsname{1}
\expandafter\def\csname R@union_f0.5_e25:cdnv_rest:pm\endcsname{0.94}
\expandafter\def\csname R@union_f0.5_e25:cdnv_test\endcsname{0.99}
\expandafter\def\csname R@union_f0.5_e25:cdnv_test:n\endcsname{1}
\expandafter\def\csname R@union_f0.5_e25:cdnv_test:pm\endcsname{0.99}
\expandafter\def\csname R@union_f0.5_e25:cka_hist\endcsname{0.25}
\expandafter\def\csname R@union_f0.5_e25:cka_hist:n\endcsname{1}
\expandafter\def\csname R@union_f0.5_e25:cka_hist:pm\endcsname{0.25}
\expandafter\def\csname R@union_f0.5_e25:cka_label\endcsname{0.49}
\expandafter\def\csname R@union_f0.5_e25:cka_label:n\endcsname{1}
\expandafter\def\csname R@union_f0.5_e25:cka_label:pm\endcsname{0.49}
\expandafter\def\csname R@union_f0.5_e25:ft\endcsname{89.5}
\expandafter\def\csname R@union_f0.5_e25:ft:n\endcsname{1}
\expandafter\def\csname R@union_f0.5_e25:ft:pm\endcsname{89.5}
\expandafter\def\csname R@union_f0.5_e25:knn\endcsname{82.9}
\expandafter\def\csname R@union_f0.5_e25:knn:n\endcsname{1}
\expandafter\def\csname R@union_f0.5_e25:knn:pm\endcsname{82.9}
\expandafter\def\csname R@union_f0.5_e25:linear_acc_gray\endcsname{82.8}
\expandafter\def\csname R@union_f0.5_e25:linear_acc_gray:n\endcsname{1}
\expandafter\def\csname R@union_f0.5_e25:linear_acc_gray:pm\endcsname{82.8}
\expandafter\def\csname R@union_f0.5_e25:lp5\endcsname{84.1}
\expandafter\def\csname R@union_f0.5_e25:lp50\endcsname{84.8}
\expandafter\def\csname R@union_f0.5_e25:lp50:n\endcsname{1}
\expandafter\def\csname R@union_f0.5_e25:lp50:pm\endcsname{84.8}
\expandafter\def\csname R@union_f0.5_e25:lp5:n\endcsname{1}
\expandafter\def\csname R@union_f0.5_e25:lp5:pm\endcsname{84.1}
\expandafter\def\csname R@union_f0.5_e25:lp5_train\endcsname{91.8}
\expandafter\def\csname R@union_f0.5_e25:lp5_train:n\endcsname{1}
\expandafter\def\csname R@union_f0.5_e25:lp5_train:pm\endcsname{91.8}
\expandafter\def\csname R@union_f0.5_e25:seen_cdnv\endcsname{0.94}
\expandafter\def\csname R@union_f0.5_e25:seen_cdnv:n\endcsname{1}
\expandafter\def\csname R@union_f0.5_e25:seen_cdnv:pm\endcsname{0.94}
\expandafter\def\csname R@union_f0.5_e25:test_cdnv\endcsname{0.99}
\expandafter\def\csname R@union_f0.5_e25:test_cdnv:n\endcsname{1}
\expandafter\def\csname R@union_f0.5_e25:test_cdnv:pm\endcsname{0.99}
\expandafter\def\csname R@union_f0.5_e25:time\endcsname{7}
\expandafter\def\csname R@union_f0.5_e400:cdnv_lab\endcsname{1.16}
\expandafter\def\csname R@union_f0.5_e400:cdnv_lab:n\endcsname{1}
\expandafter\def\csname R@union_f0.5_e400:cdnv_lab:pm\endcsname{1.16}
\expandafter\def\csname R@union_f0.5_e400:cdnv_rest\endcsname{1.75}
\expandafter\def\csname R@union_f0.5_e400:cdnv_rest:n\endcsname{1}
\expandafter\def\csname R@union_f0.5_e400:cdnv_rest:pm\endcsname{1.75}
\expandafter\def\csname R@union_f0.5_e400:cdnv_test\endcsname{1.83}
\expandafter\def\csname R@union_f0.5_e400:cdnv_test:n\endcsname{1}
\expandafter\def\csname R@union_f0.5_e400:cdnv_test:pm\endcsname{1.83}
\expandafter\def\csname R@union_f0.5_e400:cka_hist\endcsname{0.16}
\expandafter\def\csname R@union_f0.5_e400:cka_hist:n\endcsname{1}
\expandafter\def\csname R@union_f0.5_e400:cka_hist:pm\endcsname{0.16}
\expandafter\def\csname R@union_f0.5_e400:cka_label\endcsname{0.57}
\expandafter\def\csname R@union_f0.5_e400:cka_label:n\endcsname{1}
\expandafter\def\csname R@union_f0.5_e400:cka_label:pm\endcsname{0.57}
\expandafter\def\csname R@union_f0.5_e400:ft\endcsname{92.2}
\expandafter\def\csname R@union_f0.5_e400:ft:n\endcsname{1}
\expandafter\def\csname R@union_f0.5_e400:ft:pm\endcsname{92.2}
\expandafter\def\csname R@union_f0.5_e400:knn\endcsname{90.4}
\expandafter\def\csname R@union_f0.5_e400:knn:n\endcsname{1}
\expandafter\def\csname R@union_f0.5_e400:knn:pm\endcsname{90.4}
\expandafter\def\csname R@union_f0.5_e400:linear_acc_gray\endcsname{89.4}
\expandafter\def\csname R@union_f0.5_e400:linear_acc_gray:n\endcsname{1}
\expandafter\def\csname R@union_f0.5_e400:linear_acc_gray:pm\endcsname{89.4}
\expandafter\def\csname R@union_f0.5_e400:lp5\endcsname{90.2}
\expandafter\def\csname R@union_f0.5_e400:lp50\endcsname{91.2}
\expandafter\def\csname R@union_f0.5_e400:lp50:n\endcsname{1}
\expandafter\def\csname R@union_f0.5_e400:lp50:pm\endcsname{91.2}
\expandafter\def\csname R@union_f0.5_e400:lp5:n\endcsname{1}
\expandafter\def\csname R@union_f0.5_e400:lp5:pm\endcsname{90.2}
\expandafter\def\csname R@union_f0.5_e400:lp5_train\endcsname{100.0}
\expandafter\def\csname R@union_f0.5_e400:lp5_train:n\endcsname{1}
\expandafter\def\csname R@union_f0.5_e400:lp5_train:pm\endcsname{100.0}
\expandafter\def\csname R@union_f0.5_e400:seen_cdnv\endcsname{1.71}
\expandafter\def\csname R@union_f0.5_e400:seen_cdnv:n\endcsname{1}
\expandafter\def\csname R@union_f0.5_e400:seen_cdnv:pm\endcsname{1.71}
\expandafter\def\csname R@union_f0.5_e400:test_cdnv\endcsname{1.83}
\expandafter\def\csname R@union_f0.5_e400:test_cdnv:n\endcsname{1}
\expandafter\def\csname R@union_f0.5_e400:test_cdnv:pm\endcsname{1.83}
\expandafter\def\csname R@union_f0.5_e400:time\endcsname{48}
\expandafter\def\csname R@union_unif_f0.1_e400:cdnv_lab\endcsname{0.44}
\expandafter\def\csname R@union_unif_f0.1_e400:cdnv_lab:n\endcsname{1}
\expandafter\def\csname R@union_unif_f0.1_e400:cdnv_lab:pm\endcsname{0.44}
\expandafter\def\csname R@union_unif_f0.1_e400:cdnv_rest\endcsname{1.83}
\expandafter\def\csname R@union_unif_f0.1_e400:cdnv_rest:n\endcsname{1}
\expandafter\def\csname R@union_unif_f0.1_e400:cdnv_rest:pm\endcsname{1.83}
\expandafter\def\csname R@union_unif_f0.1_e400:cdnv_test\endcsname{1.87}
\expandafter\def\csname R@union_unif_f0.1_e400:cdnv_test:n\endcsname{1}
\expandafter\def\csname R@union_unif_f0.1_e400:cdnv_test:pm\endcsname{1.87}
\expandafter\def\csname R@union_unif_f0.1_e400:cka_hist\endcsname{0.18}
\expandafter\def\csname R@union_unif_f0.1_e400:cka_hist:n\endcsname{1}
\expandafter\def\csname R@union_unif_f0.1_e400:cka_hist:pm\endcsname{0.18}
\expandafter\def\csname R@union_unif_f0.1_e400:cka_label\endcsname{0.49}
\expandafter\def\csname R@union_unif_f0.1_e400:cka_label:n\endcsname{1}
\expandafter\def\csname R@union_unif_f0.1_e400:cka_label:pm\endcsname{0.49}
\expandafter\def\csname R@union_unif_f0.1_e400:knn\endcsname{85.9}
\expandafter\def\csname R@union_unif_f0.1_e400:knn:n\endcsname{1}
\expandafter\def\csname R@union_unif_f0.1_e400:knn:pm\endcsname{85.9}
\expandafter\def\csname R@union_unif_f0.1_e400:linear_acc_gray\endcsname{86.4}
\expandafter\def\csname R@union_unif_f0.1_e400:linear_acc_gray:n\endcsname{1}
\expandafter\def\csname R@union_unif_f0.1_e400:linear_acc_gray:pm\endcsname{86.4}
\expandafter\def\csname R@union_unif_f0.1_e400:lp5\endcsname{83.7}
\expandafter\def\csname R@union_unif_f0.1_e400:lp50\endcsname{88.1}
\expandafter\def\csname R@union_unif_f0.1_e400:lp50:n\endcsname{1}
\expandafter\def\csname R@union_unif_f0.1_e400:lp50:pm\endcsname{88.1}
\expandafter\def\csname R@union_unif_f0.1_e400:lp5:n\endcsname{1}
\expandafter\def\csname R@union_unif_f0.1_e400:lp5:pm\endcsname{83.7}
\expandafter\def\csname R@union_unif_f0.1_e400:lp5_train\endcsname{100.0}
\expandafter\def\csname R@union_unif_f0.1_e400:lp5_train:n\endcsname{1}
\expandafter\def\csname R@union_unif_f0.1_e400:lp5_train:pm\endcsname{100.0}
\expandafter\def\csname R@union_unif_f0.1_e400:seen_cdnv\endcsname{1.86}
\expandafter\def\csname R@union_unif_f0.1_e400:seen_cdnv:n\endcsname{1}
\expandafter\def\csname R@union_unif_f0.1_e400:seen_cdnv:pm\endcsname{1.86}
\expandafter\def\csname R@union_unif_f0.1_e400:test_cdnv\endcsname{1.87}
\expandafter\def\csname R@union_unif_f0.1_e400:test_cdnv:n\endcsname{1}
\expandafter\def\csname R@union_unif_f0.1_e400:test_cdnv:pm\endcsname{1.87}
\expandafter\def\csname R@union_unif_f0.1_e400:time\endcsname{101}
\expandafter\def\csname R@unionunif_f0.1_e100:cdnv_lab\endcsname{0.64}
\expandafter\def\csname R@unionunif_f0.1_e100:cdnv_lab:n\endcsname{3}
\expandafter\def\csname R@unionunif_f0.1_e100:cdnv_lab:pm\endcsname{0.64\,$\pm$\,0.03}
\expandafter\def\csname R@unionunif_f0.1_e100:cdnv_rest\endcsname{1.65}
\expandafter\def\csname R@unionunif_f0.1_e100:cdnv_rest:n\endcsname{3}
\expandafter\def\csname R@unionunif_f0.1_e100:cdnv_rest:pm\endcsname{1.65\,$\pm$\,0.04}
\expandafter\def\csname R@unionunif_f0.1_e100:cdnv_test\endcsname{1.61}
\expandafter\def\csname R@unionunif_f0.1_e100:cdnv_test:n\endcsname{3}
\expandafter\def\csname R@unionunif_f0.1_e100:cdnv_test:pm\endcsname{1.61\,$\pm$\,0.04}
\expandafter\def\csname R@unionunif_f0.1_e100:cka_hist\endcsname{0.18}
\expandafter\def\csname R@unionunif_f0.1_e100:cka_hist:n\endcsname{3}
\expandafter\def\csname R@unionunif_f0.1_e100:cka_hist:pm\endcsname{0.18\,$\pm$\,0.00}
\expandafter\def\csname R@unionunif_f0.1_e100:cka_label\endcsname{0.43}
\expandafter\def\csname R@unionunif_f0.1_e100:cka_label:n\endcsname{3}
\expandafter\def\csname R@unionunif_f0.1_e100:cka_label:pm\endcsname{0.43\,$\pm$\,0.01}
\expandafter\def\csname R@unionunif_f0.1_e100:ft\endcsname{83.6}
\expandafter\def\csname R@unionunif_f0.1_e100:ft:n\endcsname{3}
\expandafter\def\csname R@unionunif_f0.1_e100:ft:pm\endcsname{83.6\,$\pm$\,0.2}
\expandafter\def\csname R@unionunif_f0.1_e100:knn\endcsname{83.7}
\expandafter\def\csname R@unionunif_f0.1_e100:knn:n\endcsname{3}
\expandafter\def\csname R@unionunif_f0.1_e100:knn:pm\endcsname{83.7\,$\pm$\,0.3}
\expandafter\def\csname R@unionunif_f0.1_e100:linear_acc_gray\endcsname{84.7}
\expandafter\def\csname R@unionunif_f0.1_e100:linear_acc_gray:n\endcsname{3}
\expandafter\def\csname R@unionunif_f0.1_e100:linear_acc_gray:pm\endcsname{84.7\,$\pm$\,0.1}
\expandafter\def\csname R@unionunif_f0.1_e100:lp5\endcsname{82.6}
\expandafter\def\csname R@unionunif_f0.1_e100:lp50\endcsname{86.1}
\expandafter\def\csname R@unionunif_f0.1_e100:lp50:n\endcsname{3}
\expandafter\def\csname R@unionunif_f0.1_e100:lp50:pm\endcsname{86.1\,$\pm$\,0.1}
\expandafter\def\csname R@unionunif_f0.1_e100:lp5:n\endcsname{3}
\expandafter\def\csname R@unionunif_f0.1_e100:lp5:pm\endcsname{82.6\,$\pm$\,0.3}
\expandafter\def\csname R@unionunif_f0.1_e100:lp5_train\endcsname{100.0}
\expandafter\def\csname R@unionunif_f0.1_e100:lp5_train:n\endcsname{3}
\expandafter\def\csname R@unionunif_f0.1_e100:lp5_train:pm\endcsname{100.0\,$\pm$\,0.0}
\expandafter\def\csname R@unionunif_f0.1_e100:seen_cdnv\endcsname{1.53}
\expandafter\def\csname R@unionunif_f0.1_e100:seen_cdnv:n\endcsname{3}
\expandafter\def\csname R@unionunif_f0.1_e100:seen_cdnv:pm\endcsname{1.53\,$\pm$\,0.04}
\expandafter\def\csname R@unionunif_f0.1_e100:test_cdnv\endcsname{1.61}
\expandafter\def\csname R@unionunif_f0.1_e100:test_cdnv:n\endcsname{3}
\expandafter\def\csname R@unionunif_f0.1_e100:test_cdnv:pm\endcsname{1.61\,$\pm$\,0.04}
\expandafter\def\csname R@unionunif_f0.1_e100:time\endcsname{17}
\expandafter\def\csname R@unionunif_f0.1_e200:cdnv_lab\endcsname{0.46}
\expandafter\def\csname R@unionunif_f0.1_e200:cdnv_lab:n\endcsname{3}
\expandafter\def\csname R@unionunif_f0.1_e200:cdnv_lab:pm\endcsname{0.46\,$\pm$\,0.01}
\expandafter\def\csname R@unionunif_f0.1_e200:cdnv_rest\endcsname{1.70}
\expandafter\def\csname R@unionunif_f0.1_e200:cdnv_rest:n\endcsname{3}
\expandafter\def\csname R@unionunif_f0.1_e200:cdnv_rest:pm\endcsname{1.70\,$\pm$\,0.01}
\expandafter\def\csname R@unionunif_f0.1_e200:cdnv_test\endcsname{1.68}
\expandafter\def\csname R@unionunif_f0.1_e200:cdnv_test:n\endcsname{3}
\expandafter\def\csname R@unionunif_f0.1_e200:cdnv_test:pm\endcsname{1.68\,$\pm$\,0.02}
\expandafter\def\csname R@unionunif_f0.1_e200:cka_hist\endcsname{0.20}
\expandafter\def\csname R@unionunif_f0.1_e200:cka_hist:n\endcsname{3}
\expandafter\def\csname R@unionunif_f0.1_e200:cka_hist:pm\endcsname{0.20\,$\pm$\,0.00}
\expandafter\def\csname R@unionunif_f0.1_e200:cka_label\endcsname{0.49}
\expandafter\def\csname R@unionunif_f0.1_e200:cka_label:n\endcsname{3}
\expandafter\def\csname R@unionunif_f0.1_e200:cka_label:pm\endcsname{0.49\,$\pm$\,0.00}
\expandafter\def\csname R@unionunif_f0.1_e200:ft\endcsname{83.5}
\expandafter\def\csname R@unionunif_f0.1_e200:ft:n\endcsname{3}
\expandafter\def\csname R@unionunif_f0.1_e200:ft:pm\endcsname{83.5\,$\pm$\,0.3}
\expandafter\def\csname R@unionunif_f0.1_e200:knn\endcsname{85.1}
\expandafter\def\csname R@unionunif_f0.1_e200:knn:n\endcsname{3}
\expandafter\def\csname R@unionunif_f0.1_e200:knn:pm\endcsname{85.1\,$\pm$\,0.1}
\expandafter\def\csname R@unionunif_f0.1_e200:linear_acc_gray\endcsname{85.8}
\expandafter\def\csname R@unionunif_f0.1_e200:linear_acc_gray:n\endcsname{3}
\expandafter\def\csname R@unionunif_f0.1_e200:linear_acc_gray:pm\endcsname{85.8\,$\pm$\,0.3}
\expandafter\def\csname R@unionunif_f0.1_e200:lp5\endcsname{82.4}
\expandafter\def\csname R@unionunif_f0.1_e200:lp50\endcsname{87.1}
\expandafter\def\csname R@unionunif_f0.1_e200:lp50:n\endcsname{3}
\expandafter\def\csname R@unionunif_f0.1_e200:lp50:pm\endcsname{87.1\,$\pm$\,0.2}
\expandafter\def\csname R@unionunif_f0.1_e200:lp5:n\endcsname{3}
\expandafter\def\csname R@unionunif_f0.1_e200:lp5:pm\endcsname{82.4\,$\pm$\,0.7}
\expandafter\def\csname R@unionunif_f0.1_e200:lp5_train\endcsname{100.0}
\expandafter\def\csname R@unionunif_f0.1_e200:lp5_train:n\endcsname{3}
\expandafter\def\csname R@unionunif_f0.1_e200:lp5_train:pm\endcsname{100.0\,$\pm$\,0.0}
\expandafter\def\csname R@unionunif_f0.1_e200:seen_cdnv\endcsname{1.65}
\expandafter\def\csname R@unionunif_f0.1_e200:seen_cdnv:n\endcsname{3}
\expandafter\def\csname R@unionunif_f0.1_e200:seen_cdnv:pm\endcsname{1.65\,$\pm$\,0.02}
\expandafter\def\csname R@unionunif_f0.1_e200:test_cdnv\endcsname{1.68}
\expandafter\def\csname R@unionunif_f0.1_e200:test_cdnv:n\endcsname{3}
\expandafter\def\csname R@unionunif_f0.1_e200:test_cdnv:pm\endcsname{1.68\,$\pm$\,0.02}
\expandafter\def\csname R@unionunif_f0.1_e200:time\endcsname{24}
\expandafter\def\csname R@val_simclr_all:cdnv_lab\endcsname{1.64}
\expandafter\def\csname R@val_simclr_all:cdnv_lab:n\endcsname{1}
\expandafter\def\csname R@val_simclr_all:cdnv_lab:pm\endcsname{1.64}
\expandafter\def\csname R@val_simclr_all:cdnv_rest\endcsname{1.62}
\expandafter\def\csname R@val_simclr_all:cdnv_rest:n\endcsname{1}
\expandafter\def\csname R@val_simclr_all:cdnv_rest:pm\endcsname{1.62}
\expandafter\def\csname R@val_simclr_all:cdnv_test\endcsname{1.66}
\expandafter\def\csname R@val_simclr_all:cdnv_test:n\endcsname{1}
\expandafter\def\csname R@val_simclr_all:cdnv_test:pm\endcsname{1.66}
\expandafter\def\csname R@val_simclr_all:cka_hist\endcsname{0.18}
\expandafter\def\csname R@val_simclr_all:cka_hist:n\endcsname{1}
\expandafter\def\csname R@val_simclr_all:cka_hist:pm\endcsname{0.18}
\expandafter\def\csname R@val_simclr_all:cka_label\endcsname{0.50}
\expandafter\def\csname R@val_simclr_all:cka_label:n\endcsname{1}
\expandafter\def\csname R@val_simclr_all:cka_label:pm\endcsname{0.50}
\expandafter\def\csname R@val_simclr_all:knn\endcsname{85.6}
\expandafter\def\csname R@val_simclr_all:knn:n\endcsname{1}
\expandafter\def\csname R@val_simclr_all:knn:pm\endcsname{85.6}
\expandafter\def\csname R@val_simclr_all:linear_acc_gray\endcsname{86.9}
\expandafter\def\csname R@val_simclr_all:linear_acc_gray:n\endcsname{1}
\expandafter\def\csname R@val_simclr_all:linear_acc_gray:pm\endcsname{86.9}
\expandafter\def\csname R@val_simclr_all:lp5\endcsname{85.7}
\expandafter\def\csname R@val_simclr_all:lp50\endcsname{87.6}
\expandafter\def\csname R@val_simclr_all:lp50:n\endcsname{1}
\expandafter\def\csname R@val_simclr_all:lp50:pm\endcsname{87.6}
\expandafter\def\csname R@val_simclr_all:lp5:n\endcsname{1}
\expandafter\def\csname R@val_simclr_all:lp5:pm\endcsname{85.7}
\expandafter\def\csname R@val_simclr_all:lp5_train\endcsname{92.5}
\expandafter\def\csname R@val_simclr_all:lp5_train:n\endcsname{1}
\expandafter\def\csname R@val_simclr_all:lp5_train:pm\endcsname{92.5}
\expandafter\def\csname R@val_simclr_all:seen_cdnv\endcsname{1.62}
\expandafter\def\csname R@val_simclr_all:seen_cdnv:n\endcsname{1}
\expandafter\def\csname R@val_simclr_all:seen_cdnv:pm\endcsname{1.62}
\expandafter\def\csname R@val_simclr_all:test_cdnv\endcsname{1.65}
\expandafter\def\csname R@val_simclr_all:test_cdnv:n\endcsname{1}
\expandafter\def\csname R@val_simclr_all:test_cdnv:pm\endcsname{1.65}
\expandafter\def\csname R@val_simclr_all:time\endcsname{241}
\expandafter\def\csname R@val_twostage_st2425_lr0.005:cdnv_lab\endcsname{0.51}
\expandafter\def\csname R@val_twostage_st2425_lr0.005:cdnv_lab:n\endcsname{1}
\expandafter\def\csname R@val_twostage_st2425_lr0.005:cdnv_lab:pm\endcsname{0.51}
\expandafter\def\csname R@val_twostage_st2425_lr0.005:cdnv_rest\endcsname{0.52}
\expandafter\def\csname R@val_twostage_st2425_lr0.005:cdnv_rest:n\endcsname{1}
\expandafter\def\csname R@val_twostage_st2425_lr0.005:cdnv_rest:pm\endcsname{0.52}
\expandafter\def\csname R@val_twostage_st2425_lr0.005:cdnv_test\endcsname{0.57}
\expandafter\def\csname R@val_twostage_st2425_lr0.005:cdnv_test:n\endcsname{1}
\expandafter\def\csname R@val_twostage_st2425_lr0.005:cdnv_test:pm\endcsname{0.57}
\expandafter\def\csname R@val_twostage_st2425_lr0.005:cka_hist\endcsname{0.17}
\expandafter\def\csname R@val_twostage_st2425_lr0.005:cka_hist:n\endcsname{1}
\expandafter\def\csname R@val_twostage_st2425_lr0.005:cka_hist:pm\endcsname{0.17}
\expandafter\def\csname R@val_twostage_st2425_lr0.005:cka_label\endcsname{0.64}
\expandafter\def\csname R@val_twostage_st2425_lr0.005:cka_label:n\endcsname{1}
\expandafter\def\csname R@val_twostage_st2425_lr0.005:cka_label:pm\endcsname{0.64}
\expandafter\def\csname R@val_twostage_st2425_lr0.005:heldout_cdnv\endcsname{0.54}
\expandafter\def\csname R@val_twostage_st2425_lr0.005:heldout_cdnv:n\endcsname{1}
\expandafter\def\csname R@val_twostage_st2425_lr0.005:heldout_cdnv:pm\endcsname{0.54}
\expandafter\def\csname R@val_twostage_st2425_lr0.005:knn\endcsname{86.8}
\expandafter\def\csname R@val_twostage_st2425_lr0.005:knn:n\endcsname{1}
\expandafter\def\csname R@val_twostage_st2425_lr0.005:knn:pm\endcsname{86.8}
\expandafter\def\csname R@val_twostage_st2425_lr0.005:linear_acc_gray\endcsname{86.7}
\expandafter\def\csname R@val_twostage_st2425_lr0.005:linear_acc_gray:n\endcsname{1}
\expandafter\def\csname R@val_twostage_st2425_lr0.005:linear_acc_gray:pm\endcsname{86.7}
\expandafter\def\csname R@val_twostage_st2425_lr0.005:lp5\endcsname{86.4}
\expandafter\def\csname R@val_twostage_st2425_lr0.005:lp50\endcsname{87.9}
\expandafter\def\csname R@val_twostage_st2425_lr0.005:lp50:n\endcsname{1}
\expandafter\def\csname R@val_twostage_st2425_lr0.005:lp50:pm\endcsname{87.9}
\expandafter\def\csname R@val_twostage_st2425_lr0.005:lp5:n\endcsname{1}
\expandafter\def\csname R@val_twostage_st2425_lr0.005:lp5:pm\endcsname{86.4}
\expandafter\def\csname R@val_twostage_st2425_lr0.005:lp5_train\endcsname{94.4}
\expandafter\def\csname R@val_twostage_st2425_lr0.005:lp5_train:n\endcsname{1}
\expandafter\def\csname R@val_twostage_st2425_lr0.005:lp5_train:pm\endcsname{94.4}
\expandafter\def\csname R@val_twostage_st2425_lr0.005:seen_cdnv\endcsname{0.31}
\expandafter\def\csname R@val_twostage_st2425_lr0.005:seen_cdnv:n\endcsname{1}
\expandafter\def\csname R@val_twostage_st2425_lr0.005:seen_cdnv:pm\endcsname{0.31}
\expandafter\def\csname R@val_twostage_st2425_lr0.005:test_cdnv\endcsname{0.57}
\expandafter\def\csname R@val_twostage_st2425_lr0.005:test_cdnv:n\endcsname{1}
\expandafter\def\csname R@val_twostage_st2425_lr0.005:test_cdnv:pm\endcsname{0.57}
\expandafter\def\csname R@val_twostage_st2425_lr0.005:time\endcsname{29}
\expandafter\def\csname R@val_twostage_st2425_lr0.02:cdnv_lab\endcsname{0.60}
\expandafter\def\csname R@val_twostage_st2425_lr0.02:cdnv_lab:n\endcsname{1}
\expandafter\def\csname R@val_twostage_st2425_lr0.02:cdnv_lab:pm\endcsname{0.60}
\expandafter\def\csname R@val_twostage_st2425_lr0.02:cdnv_rest\endcsname{0.61}
\expandafter\def\csname R@val_twostage_st2425_lr0.02:cdnv_rest:n\endcsname{1}
\expandafter\def\csname R@val_twostage_st2425_lr0.02:cdnv_rest:pm\endcsname{0.61}
\expandafter\def\csname R@val_twostage_st2425_lr0.02:cdnv_test\endcsname{0.67}
\expandafter\def\csname R@val_twostage_st2425_lr0.02:cdnv_test:n\endcsname{1}
\expandafter\def\csname R@val_twostage_st2425_lr0.02:cdnv_test:pm\endcsname{0.67}
\expandafter\def\csname R@val_twostage_st2425_lr0.02:cka_hist\endcsname{0.17}
\expandafter\def\csname R@val_twostage_st2425_lr0.02:cka_hist:n\endcsname{1}
\expandafter\def\csname R@val_twostage_st2425_lr0.02:cka_hist:pm\endcsname{0.17}
\expandafter\def\csname R@val_twostage_st2425_lr0.02:cka_label\endcsname{0.65}
\expandafter\def\csname R@val_twostage_st2425_lr0.02:cka_label:n\endcsname{1}
\expandafter\def\csname R@val_twostage_st2425_lr0.02:cka_label:pm\endcsname{0.65}
\expandafter\def\csname R@val_twostage_st2425_lr0.02:heldout_cdnv\endcsname{0.64}
\expandafter\def\csname R@val_twostage_st2425_lr0.02:heldout_cdnv:n\endcsname{1}
\expandafter\def\csname R@val_twostage_st2425_lr0.02:heldout_cdnv:pm\endcsname{0.64}
\expandafter\def\csname R@val_twostage_st2425_lr0.02:knn\endcsname{86.1}
\expandafter\def\csname R@val_twostage_st2425_lr0.02:knn:n\endcsname{1}
\expandafter\def\csname R@val_twostage_st2425_lr0.02:knn:pm\endcsname{86.1}
\expandafter\def\csname R@val_twostage_st2425_lr0.02:linear_acc_gray\endcsname{85.6}
\expandafter\def\csname R@val_twostage_st2425_lr0.02:linear_acc_gray:n\endcsname{1}
\expandafter\def\csname R@val_twostage_st2425_lr0.02:linear_acc_gray:pm\endcsname{85.6}
\expandafter\def\csname R@val_twostage_st2425_lr0.02:lp5\endcsname{85.5}
\expandafter\def\csname R@val_twostage_st2425_lr0.02:lp50\endcsname{87.5}
\expandafter\def\csname R@val_twostage_st2425_lr0.02:lp50:n\endcsname{1}
\expandafter\def\csname R@val_twostage_st2425_lr0.02:lp50:pm\endcsname{87.5}
\expandafter\def\csname R@val_twostage_st2425_lr0.02:lp5:n\endcsname{1}
\expandafter\def\csname R@val_twostage_st2425_lr0.02:lp5:pm\endcsname{85.5}
\expandafter\def\csname R@val_twostage_st2425_lr0.02:lp5_train\endcsname{90.8}
\expandafter\def\csname R@val_twostage_st2425_lr0.02:lp5_train:n\endcsname{1}
\expandafter\def\csname R@val_twostage_st2425_lr0.02:lp5_train:pm\endcsname{90.8}
\expandafter\def\csname R@val_twostage_st2425_lr0.02:seen_cdnv\endcsname{0.34}
\expandafter\def\csname R@val_twostage_st2425_lr0.02:seen_cdnv:n\endcsname{1}
\expandafter\def\csname R@val_twostage_st2425_lr0.02:seen_cdnv:pm\endcsname{0.34}
\expandafter\def\csname R@val_twostage_st2425_lr0.02:test_cdnv\endcsname{0.67}
\expandafter\def\csname R@val_twostage_st2425_lr0.02:test_cdnv:n\endcsname{1}
\expandafter\def\csname R@val_twostage_st2425_lr0.02:test_cdnv:pm\endcsname{0.67}
\expandafter\def\csname R@val_twostage_st2425_lr0.02:time\endcsname{31}
\expandafter\def\csname R@val_twostage_st2425_lr0.25:cdnv_lab\endcsname{0.48}
\expandafter\def\csname R@val_twostage_st2425_lr0.25:cdnv_lab:n\endcsname{1}
\expandafter\def\csname R@val_twostage_st2425_lr0.25:cdnv_lab:pm\endcsname{0.48}
\expandafter\def\csname R@val_twostage_st2425_lr0.25:cdnv_rest\endcsname{0.48}
\expandafter\def\csname R@val_twostage_st2425_lr0.25:cdnv_rest:n\endcsname{1}
\expandafter\def\csname R@val_twostage_st2425_lr0.25:cdnv_rest:pm\endcsname{0.48}
\expandafter\def\csname R@val_twostage_st2425_lr0.25:cdnv_test\endcsname{0.53}
\expandafter\def\csname R@val_twostage_st2425_lr0.25:cdnv_test:n\endcsname{1}
\expandafter\def\csname R@val_twostage_st2425_lr0.25:cdnv_test:pm\endcsname{0.53}
\expandafter\def\csname R@val_twostage_st2425_lr0.25:cka_hist\endcsname{0.17}
\expandafter\def\csname R@val_twostage_st2425_lr0.25:cka_hist:n\endcsname{1}
\expandafter\def\csname R@val_twostage_st2425_lr0.25:cka_hist:pm\endcsname{0.17}
\expandafter\def\csname R@val_twostage_st2425_lr0.25:cka_label\endcsname{0.65}
\expandafter\def\csname R@val_twostage_st2425_lr0.25:cka_label:n\endcsname{1}
\expandafter\def\csname R@val_twostage_st2425_lr0.25:cka_label:pm\endcsname{0.65}
\expandafter\def\csname R@val_twostage_st2425_lr0.25:heldout_cdnv\endcsname{0.52}
\expandafter\def\csname R@val_twostage_st2425_lr0.25:heldout_cdnv:n\endcsname{1}
\expandafter\def\csname R@val_twostage_st2425_lr0.25:heldout_cdnv:pm\endcsname{0.52}
\expandafter\def\csname R@val_twostage_st2425_lr0.25:knn\endcsname{85.2}
\expandafter\def\csname R@val_twostage_st2425_lr0.25:knn:n\endcsname{1}
\expandafter\def\csname R@val_twostage_st2425_lr0.25:knn:pm\endcsname{85.2}
\expandafter\def\csname R@val_twostage_st2425_lr0.25:linear_acc_gray\endcsname{84.5}
\expandafter\def\csname R@val_twostage_st2425_lr0.25:linear_acc_gray:n\endcsname{1}
\expandafter\def\csname R@val_twostage_st2425_lr0.25:linear_acc_gray:pm\endcsname{84.5}
\expandafter\def\csname R@val_twostage_st2425_lr0.25:lp5\endcsname{84.4}
\expandafter\def\csname R@val_twostage_st2425_lr0.25:lp50\endcsname{86.7}
\expandafter\def\csname R@val_twostage_st2425_lr0.25:lp50:n\endcsname{1}
\expandafter\def\csname R@val_twostage_st2425_lr0.25:lp50:pm\endcsname{86.7}
\expandafter\def\csname R@val_twostage_st2425_lr0.25:lp5:n\endcsname{1}
\expandafter\def\csname R@val_twostage_st2425_lr0.25:lp5:pm\endcsname{84.4}
\expandafter\def\csname R@val_twostage_st2425_lr0.25:lp5_train\endcsname{88.4}
\expandafter\def\csname R@val_twostage_st2425_lr0.25:lp5_train:n\endcsname{1}
\expandafter\def\csname R@val_twostage_st2425_lr0.25:lp5_train:pm\endcsname{88.4}
\expandafter\def\csname R@val_twostage_st2425_lr0.25:seen_cdnv\endcsname{0.22}
\expandafter\def\csname R@val_twostage_st2425_lr0.25:seen_cdnv:n\endcsname{1}
\expandafter\def\csname R@val_twostage_st2425_lr0.25:seen_cdnv:pm\endcsname{0.22}
\expandafter\def\csname R@val_twostage_st2425_lr0.25:test_cdnv\endcsname{0.52}
\expandafter\def\csname R@val_twostage_st2425_lr0.25:test_cdnv:n\endcsname{1}
\expandafter\def\csname R@val_twostage_st2425_lr0.25:test_cdnv:pm\endcsname{0.52}
\expandafter\def\csname R@val_twostage_st2425_lr0.25:time\endcsname{29}
\expandafter\def\csname R@val_twostage_st485_lr0.005:cdnv_lab\endcsname{0.49}
\expandafter\def\csname R@val_twostage_st485_lr0.005:cdnv_lab:n\endcsname{1}
\expandafter\def\csname R@val_twostage_st485_lr0.005:cdnv_lab:pm\endcsname{0.49}
\expandafter\def\csname R@val_twostage_st485_lr0.005:cdnv_rest\endcsname{0.49}
\expandafter\def\csname R@val_twostage_st485_lr0.005:cdnv_rest:n\endcsname{1}
\expandafter\def\csname R@val_twostage_st485_lr0.005:cdnv_rest:pm\endcsname{0.49}
\expandafter\def\csname R@val_twostage_st485_lr0.005:cdnv_test\endcsname{0.52}
\expandafter\def\csname R@val_twostage_st485_lr0.005:cdnv_test:n\endcsname{1}
\expandafter\def\csname R@val_twostage_st485_lr0.005:cdnv_test:pm\endcsname{0.52}
\expandafter\def\csname R@val_twostage_st485_lr0.005:cka_hist\endcsname{0.18}
\expandafter\def\csname R@val_twostage_st485_lr0.005:cka_hist:n\endcsname{1}
\expandafter\def\csname R@val_twostage_st485_lr0.005:cka_hist:pm\endcsname{0.18}
\expandafter\def\csname R@val_twostage_st485_lr0.005:cka_label\endcsname{0.66}
\expandafter\def\csname R@val_twostage_st485_lr0.005:cka_label:n\endcsname{1}
\expandafter\def\csname R@val_twostage_st485_lr0.005:cka_label:pm\endcsname{0.66}
\expandafter\def\csname R@val_twostage_st485_lr0.005:heldout_cdnv\endcsname{0.50}
\expandafter\def\csname R@val_twostage_st485_lr0.005:heldout_cdnv:n\endcsname{1}
\expandafter\def\csname R@val_twostage_st485_lr0.005:heldout_cdnv:pm\endcsname{0.50}
\expandafter\def\csname R@val_twostage_st485_lr0.005:knn\endcsname{88.1}
\expandafter\def\csname R@val_twostage_st485_lr0.005:knn:n\endcsname{1}
\expandafter\def\csname R@val_twostage_st485_lr0.005:knn:pm\endcsname{88.1}
\expandafter\def\csname R@val_twostage_st485_lr0.005:linear_acc_gray\endcsname{87.5}
\expandafter\def\csname R@val_twostage_st485_lr0.005:linear_acc_gray:n\endcsname{1}
\expandafter\def\csname R@val_twostage_st485_lr0.005:linear_acc_gray:pm\endcsname{87.5}
\expandafter\def\csname R@val_twostage_st485_lr0.005:lp5\endcsname{87.2}
\expandafter\def\csname R@val_twostage_st485_lr0.005:lp50\endcsname{88.7}
\expandafter\def\csname R@val_twostage_st485_lr0.005:lp50:n\endcsname{1}
\expandafter\def\csname R@val_twostage_st485_lr0.005:lp50:pm\endcsname{88.7}
\expandafter\def\csname R@val_twostage_st485_lr0.005:lp5:n\endcsname{1}
\expandafter\def\csname R@val_twostage_st485_lr0.005:lp5:pm\endcsname{87.2}
\expandafter\def\csname R@val_twostage_st485_lr0.005:lp5_train\endcsname{91.6}
\expandafter\def\csname R@val_twostage_st485_lr0.005:lp5_train:n\endcsname{1}
\expandafter\def\csname R@val_twostage_st485_lr0.005:lp5_train:pm\endcsname{91.6}
\expandafter\def\csname R@val_twostage_st485_lr0.005:seen_cdnv\endcsname{0.34}
\expandafter\def\csname R@val_twostage_st485_lr0.005:seen_cdnv:n\endcsname{1}
\expandafter\def\csname R@val_twostage_st485_lr0.005:seen_cdnv:pm\endcsname{0.34}
\expandafter\def\csname R@val_twostage_st485_lr0.005:test_cdnv\endcsname{0.53}
\expandafter\def\csname R@val_twostage_st485_lr0.005:test_cdnv:n\endcsname{1}
\expandafter\def\csname R@val_twostage_st485_lr0.005:test_cdnv:pm\endcsname{0.53}
\expandafter\def\csname R@val_twostage_st485_lr0.005:time\endcsname{8}
\expandafter\def\csname R@val_twostage_st485_lr0.02:cdnv_lab\endcsname{0.39}
\expandafter\def\csname R@val_twostage_st485_lr0.02:cdnv_lab:n\endcsname{1}
\expandafter\def\csname R@val_twostage_st485_lr0.02:cdnv_lab:pm\endcsname{0.39}
\expandafter\def\csname R@val_twostage_st485_lr0.02:cdnv_rest\endcsname{0.39}
\expandafter\def\csname R@val_twostage_st485_lr0.02:cdnv_rest:n\endcsname{1}
\expandafter\def\csname R@val_twostage_st485_lr0.02:cdnv_rest:pm\endcsname{0.39}
\expandafter\def\csname R@val_twostage_st485_lr0.02:cdnv_test\endcsname{0.43}
\expandafter\def\csname R@val_twostage_st485_lr0.02:cdnv_test:n\endcsname{1}
\expandafter\def\csname R@val_twostage_st485_lr0.02:cdnv_test:pm\endcsname{0.43}
\expandafter\def\csname R@val_twostage_st485_lr0.02:cka_hist\endcsname{0.18}
\expandafter\def\csname R@val_twostage_st485_lr0.02:cka_hist:n\endcsname{1}
\expandafter\def\csname R@val_twostage_st485_lr0.02:cka_hist:pm\endcsname{0.18}
\expandafter\def\csname R@val_twostage_st485_lr0.02:cka_label\endcsname{0.69}
\expandafter\def\csname R@val_twostage_st485_lr0.02:cka_label:n\endcsname{1}
\expandafter\def\csname R@val_twostage_st485_lr0.02:cka_label:pm\endcsname{0.69}
\expandafter\def\csname R@val_twostage_st485_lr0.02:heldout_cdnv\endcsname{0.41}
\expandafter\def\csname R@val_twostage_st485_lr0.02:heldout_cdnv:n\endcsname{1}
\expandafter\def\csname R@val_twostage_st485_lr0.02:heldout_cdnv:pm\endcsname{0.41}
\expandafter\def\csname R@val_twostage_st485_lr0.02:knn\endcsname{87.2}
\expandafter\def\csname R@val_twostage_st485_lr0.02:knn:n\endcsname{1}
\expandafter\def\csname R@val_twostage_st485_lr0.02:knn:pm\endcsname{87.2}
\expandafter\def\csname R@val_twostage_st485_lr0.02:linear_acc_gray\endcsname{86.9}
\expandafter\def\csname R@val_twostage_st485_lr0.02:linear_acc_gray:n\endcsname{1}
\expandafter\def\csname R@val_twostage_st485_lr0.02:linear_acc_gray:pm\endcsname{86.9}
\expandafter\def\csname R@val_twostage_st485_lr0.02:lp5\endcsname{87.0}
\expandafter\def\csname R@val_twostage_st485_lr0.02:lp50\endcsname{88.4}
\expandafter\def\csname R@val_twostage_st485_lr0.02:lp50:n\endcsname{1}
\expandafter\def\csname R@val_twostage_st485_lr0.02:lp50:pm\endcsname{88.4}
\expandafter\def\csname R@val_twostage_st485_lr0.02:lp5:n\endcsname{1}
\expandafter\def\csname R@val_twostage_st485_lr0.02:lp5:pm\endcsname{87.0}
\expandafter\def\csname R@val_twostage_st485_lr0.02:lp5_train\endcsname{91.5}
\expandafter\def\csname R@val_twostage_st485_lr0.02:lp5_train:n\endcsname{1}
\expandafter\def\csname R@val_twostage_st485_lr0.02:lp5_train:pm\endcsname{91.5}
\expandafter\def\csname R@val_twostage_st485_lr0.02:seen_cdnv\endcsname{0.22}
\expandafter\def\csname R@val_twostage_st485_lr0.02:seen_cdnv:n\endcsname{1}
\expandafter\def\csname R@val_twostage_st485_lr0.02:seen_cdnv:pm\endcsname{0.22}
\expandafter\def\csname R@val_twostage_st485_lr0.02:test_cdnv\endcsname{0.44}
\expandafter\def\csname R@val_twostage_st485_lr0.02:test_cdnv:n\endcsname{1}
\expandafter\def\csname R@val_twostage_st485_lr0.02:test_cdnv:pm\endcsname{0.44}
\expandafter\def\csname R@val_twostage_st485_lr0.02:time\endcsname{7}
\expandafter\def\csname R@val_twostage_st485_lr0.25:cdnv_lab\endcsname{0.25}
\expandafter\def\csname R@val_twostage_st485_lr0.25:cdnv_lab:n\endcsname{1}
\expandafter\def\csname R@val_twostage_st485_lr0.25:cdnv_lab:pm\endcsname{0.25}
\expandafter\def\csname R@val_twostage_st485_lr0.25:cdnv_rest\endcsname{0.25}
\expandafter\def\csname R@val_twostage_st485_lr0.25:cdnv_rest:n\endcsname{1}
\expandafter\def\csname R@val_twostage_st485_lr0.25:cdnv_rest:pm\endcsname{0.25}
\expandafter\def\csname R@val_twostage_st485_lr0.25:cdnv_test\endcsname{0.28}
\expandafter\def\csname R@val_twostage_st485_lr0.25:cdnv_test:n\endcsname{1}
\expandafter\def\csname R@val_twostage_st485_lr0.25:cdnv_test:pm\endcsname{0.28}
\expandafter\def\csname R@val_twostage_st485_lr0.25:cka_hist\endcsname{0.17}
\expandafter\def\csname R@val_twostage_st485_lr0.25:cka_hist:n\endcsname{1}
\expandafter\def\csname R@val_twostage_st485_lr0.25:cka_hist:pm\endcsname{0.17}
\expandafter\def\csname R@val_twostage_st485_lr0.25:cka_label\endcsname{0.67}
\expandafter\def\csname R@val_twostage_st485_lr0.25:cka_label:n\endcsname{1}
\expandafter\def\csname R@val_twostage_st485_lr0.25:cka_label:pm\endcsname{0.67}
\expandafter\def\csname R@val_twostage_st485_lr0.25:heldout_cdnv\endcsname{0.27}
\expandafter\def\csname R@val_twostage_st485_lr0.25:heldout_cdnv:n\endcsname{1}
\expandafter\def\csname R@val_twostage_st485_lr0.25:heldout_cdnv:pm\endcsname{0.27}
\expandafter\def\csname R@val_twostage_st485_lr0.25:knn\endcsname{84.9}
\expandafter\def\csname R@val_twostage_st485_lr0.25:knn:n\endcsname{1}
\expandafter\def\csname R@val_twostage_st485_lr0.25:knn:pm\endcsname{84.9}
\expandafter\def\csname R@val_twostage_st485_lr0.25:linear_acc_gray\endcsname{84.0}
\expandafter\def\csname R@val_twostage_st485_lr0.25:linear_acc_gray:n\endcsname{1}
\expandafter\def\csname R@val_twostage_st485_lr0.25:linear_acc_gray:pm\endcsname{84.0}
\expandafter\def\csname R@val_twostage_st485_lr0.25:lp5\endcsname{84.1}
\expandafter\def\csname R@val_twostage_st485_lr0.25:lp50\endcsname{86.3}
\expandafter\def\csname R@val_twostage_st485_lr0.25:lp50:n\endcsname{1}
\expandafter\def\csname R@val_twostage_st485_lr0.25:lp50:pm\endcsname{86.3}
\expandafter\def\csname R@val_twostage_st485_lr0.25:lp5:n\endcsname{1}
\expandafter\def\csname R@val_twostage_st485_lr0.25:lp5:pm\endcsname{84.1}
\expandafter\def\csname R@val_twostage_st485_lr0.25:lp5_train\endcsname{87.9}
\expandafter\def\csname R@val_twostage_st485_lr0.25:lp5_train:n\endcsname{1}
\expandafter\def\csname R@val_twostage_st485_lr0.25:lp5_train:pm\endcsname{87.9}
\expandafter\def\csname R@val_twostage_st485_lr0.25:seen_cdnv\endcsname{0.10}
\expandafter\def\csname R@val_twostage_st485_lr0.25:seen_cdnv:n\endcsname{1}
\expandafter\def\csname R@val_twostage_st485_lr0.25:seen_cdnv:pm\endcsname{0.10}
\expandafter\def\csname R@val_twostage_st485_lr0.25:test_cdnv\endcsname{0.28}
\expandafter\def\csname R@val_twostage_st485_lr0.25:test_cdnv:n\endcsname{1}
\expandafter\def\csname R@val_twostage_st485_lr0.25:test_cdnv:pm\endcsname{0.28}
\expandafter\def\csname R@val_twostage_st485_lr0.25:time\endcsname{7}
\expandafter\def\csname R@val_twostage_st9700_lr0.005:cdnv_lab\endcsname{0.64}
\expandafter\def\csname R@val_twostage_st9700_lr0.005:cdnv_lab:n\endcsname{1}
\expandafter\def\csname R@val_twostage_st9700_lr0.005:cdnv_lab:pm\endcsname{0.64}
\expandafter\def\csname R@val_twostage_st9700_lr0.005:cdnv_rest\endcsname{0.64}
\expandafter\def\csname R@val_twostage_st9700_lr0.005:cdnv_rest:n\endcsname{1}
\expandafter\def\csname R@val_twostage_st9700_lr0.005:cdnv_rest:pm\endcsname{0.64}
\expandafter\def\csname R@val_twostage_st9700_lr0.005:cdnv_test\endcsname{0.71}
\expandafter\def\csname R@val_twostage_st9700_lr0.005:cdnv_test:n\endcsname{1}
\expandafter\def\csname R@val_twostage_st9700_lr0.005:cdnv_test:pm\endcsname{0.71}
\expandafter\def\csname R@val_twostage_st9700_lr0.005:cka_hist\endcsname{0.15}
\expandafter\def\csname R@val_twostage_st9700_lr0.005:cka_hist:n\endcsname{1}
\expandafter\def\csname R@val_twostage_st9700_lr0.005:cka_hist:pm\endcsname{0.15}
\expandafter\def\csname R@val_twostage_st9700_lr0.005:cka_label\endcsname{0.59}
\expandafter\def\csname R@val_twostage_st9700_lr0.005:cka_label:n\endcsname{1}
\expandafter\def\csname R@val_twostage_st9700_lr0.005:cka_label:pm\endcsname{0.59}
\expandafter\def\csname R@val_twostage_st9700_lr0.005:heldout_cdnv\endcsname{0.68}
\expandafter\def\csname R@val_twostage_st9700_lr0.005:heldout_cdnv:n\endcsname{1}
\expandafter\def\csname R@val_twostage_st9700_lr0.005:heldout_cdnv:pm\endcsname{0.68}
\expandafter\def\csname R@val_twostage_st9700_lr0.005:knn\endcsname{85.6}
\expandafter\def\csname R@val_twostage_st9700_lr0.005:knn:n\endcsname{1}
\expandafter\def\csname R@val_twostage_st9700_lr0.005:knn:pm\endcsname{85.6}
\expandafter\def\csname R@val_twostage_st9700_lr0.005:linear_acc_gray\endcsname{85.2}
\expandafter\def\csname R@val_twostage_st9700_lr0.005:linear_acc_gray:n\endcsname{1}
\expandafter\def\csname R@val_twostage_st9700_lr0.005:linear_acc_gray:pm\endcsname{85.2}
\expandafter\def\csname R@val_twostage_st9700_lr0.005:lp5\endcsname{84.9}
\expandafter\def\csname R@val_twostage_st9700_lr0.005:lp50\endcsname{86.6}
\expandafter\def\csname R@val_twostage_st9700_lr0.005:lp50:n\endcsname{1}
\expandafter\def\csname R@val_twostage_st9700_lr0.005:lp50:pm\endcsname{86.6}
\expandafter\def\csname R@val_twostage_st9700_lr0.005:lp5:n\endcsname{1}
\expandafter\def\csname R@val_twostage_st9700_lr0.005:lp5:pm\endcsname{84.9}
\expandafter\def\csname R@val_twostage_st9700_lr0.005:lp5_train\endcsname{90.0}
\expandafter\def\csname R@val_twostage_st9700_lr0.005:lp5_train:n\endcsname{1}
\expandafter\def\csname R@val_twostage_st9700_lr0.005:lp5_train:pm\endcsname{90.0}
\expandafter\def\csname R@val_twostage_st9700_lr0.005:seen_cdnv\endcsname{0.35}
\expandafter\def\csname R@val_twostage_st9700_lr0.005:seen_cdnv:n\endcsname{1}
\expandafter\def\csname R@val_twostage_st9700_lr0.005:seen_cdnv:pm\endcsname{0.35}
\expandafter\def\csname R@val_twostage_st9700_lr0.005:test_cdnv\endcsname{0.71}
\expandafter\def\csname R@val_twostage_st9700_lr0.005:test_cdnv:n\endcsname{1}
\expandafter\def\csname R@val_twostage_st9700_lr0.005:test_cdnv:pm\endcsname{0.71}
\expandafter\def\csname R@val_twostage_st9700_lr0.005:time\endcsname{73}
\expandafter\def\csname R@val_twostage_st9700_lr0.02:cdnv_lab\endcsname{0.77}
\expandafter\def\csname R@val_twostage_st9700_lr0.02:cdnv_lab:n\endcsname{1}
\expandafter\def\csname R@val_twostage_st9700_lr0.02:cdnv_lab:pm\endcsname{0.77}
\expandafter\def\csname R@val_twostage_st9700_lr0.02:cdnv_rest\endcsname{0.77}
\expandafter\def\csname R@val_twostage_st9700_lr0.02:cdnv_rest:n\endcsname{1}
\expandafter\def\csname R@val_twostage_st9700_lr0.02:cdnv_rest:pm\endcsname{0.77}
\expandafter\def\csname R@val_twostage_st9700_lr0.02:cdnv_test\endcsname{0.84}
\expandafter\def\csname R@val_twostage_st9700_lr0.02:cdnv_test:n\endcsname{1}
\expandafter\def\csname R@val_twostage_st9700_lr0.02:cdnv_test:pm\endcsname{0.84}
\expandafter\def\csname R@val_twostage_st9700_lr0.02:cka_hist\endcsname{0.16}
\expandafter\def\csname R@val_twostage_st9700_lr0.02:cka_hist:n\endcsname{1}
\expandafter\def\csname R@val_twostage_st9700_lr0.02:cka_hist:pm\endcsname{0.16}
\expandafter\def\csname R@val_twostage_st9700_lr0.02:cka_label\endcsname{0.62}
\expandafter\def\csname R@val_twostage_st9700_lr0.02:cka_label:n\endcsname{1}
\expandafter\def\csname R@val_twostage_st9700_lr0.02:cka_label:pm\endcsname{0.62}
\expandafter\def\csname R@val_twostage_st9700_lr0.02:heldout_cdnv\endcsname{0.82}
\expandafter\def\csname R@val_twostage_st9700_lr0.02:heldout_cdnv:n\endcsname{1}
\expandafter\def\csname R@val_twostage_st9700_lr0.02:heldout_cdnv:pm\endcsname{0.82}
\expandafter\def\csname R@val_twostage_st9700_lr0.02:knn\endcsname{85.2}
\expandafter\def\csname R@val_twostage_st9700_lr0.02:knn:n\endcsname{1}
\expandafter\def\csname R@val_twostage_st9700_lr0.02:knn:pm\endcsname{85.2}
\expandafter\def\csname R@val_twostage_st9700_lr0.02:linear_acc_gray\endcsname{85.6}
\expandafter\def\csname R@val_twostage_st9700_lr0.02:linear_acc_gray:n\endcsname{1}
\expandafter\def\csname R@val_twostage_st9700_lr0.02:linear_acc_gray:pm\endcsname{85.6}
\expandafter\def\csname R@val_twostage_st9700_lr0.02:lp5\endcsname{84.7}
\expandafter\def\csname R@val_twostage_st9700_lr0.02:lp50\endcsname{86.4}
\expandafter\def\csname R@val_twostage_st9700_lr0.02:lp50:n\endcsname{1}
\expandafter\def\csname R@val_twostage_st9700_lr0.02:lp50:pm\endcsname{86.4}
\expandafter\def\csname R@val_twostage_st9700_lr0.02:lp5:n\endcsname{1}
\expandafter\def\csname R@val_twostage_st9700_lr0.02:lp5:pm\endcsname{84.7}
\expandafter\def\csname R@val_twostage_st9700_lr0.02:lp5_train\endcsname{89.6}
\expandafter\def\csname R@val_twostage_st9700_lr0.02:lp5_train:n\endcsname{1}
\expandafter\def\csname R@val_twostage_st9700_lr0.02:lp5_train:pm\endcsname{89.6}
\expandafter\def\csname R@val_twostage_st9700_lr0.02:seen_cdnv\endcsname{0.41}
\expandafter\def\csname R@val_twostage_st9700_lr0.02:seen_cdnv:n\endcsname{1}
\expandafter\def\csname R@val_twostage_st9700_lr0.02:seen_cdnv:pm\endcsname{0.41}
\expandafter\def\csname R@val_twostage_st9700_lr0.02:test_cdnv\endcsname{0.84}
\expandafter\def\csname R@val_twostage_st9700_lr0.02:test_cdnv:n\endcsname{1}
\expandafter\def\csname R@val_twostage_st9700_lr0.02:test_cdnv:pm\endcsname{0.84}
\expandafter\def\csname R@val_twostage_st9700_lr0.02:time\endcsname{83}
\expandafter\def\csname R@val_twostage_st9700_lr0.25:cdnv_lab\endcsname{0.71}
\expandafter\def\csname R@val_twostage_st9700_lr0.25:cdnv_lab:n\endcsname{1}
\expandafter\def\csname R@val_twostage_st9700_lr0.25:cdnv_lab:pm\endcsname{0.71}
\expandafter\def\csname R@val_twostage_st9700_lr0.25:cdnv_rest\endcsname{0.71}
\expandafter\def\csname R@val_twostage_st9700_lr0.25:cdnv_rest:n\endcsname{1}
\expandafter\def\csname R@val_twostage_st9700_lr0.25:cdnv_rest:pm\endcsname{0.71}
\expandafter\def\csname R@val_twostage_st9700_lr0.25:cdnv_test\endcsname{0.77}
\expandafter\def\csname R@val_twostage_st9700_lr0.25:cdnv_test:n\endcsname{1}
\expandafter\def\csname R@val_twostage_st9700_lr0.25:cdnv_test:pm\endcsname{0.77}
\expandafter\def\csname R@val_twostage_st9700_lr0.25:cka_hist\endcsname{0.16}
\expandafter\def\csname R@val_twostage_st9700_lr0.25:cka_hist:n\endcsname{1}
\expandafter\def\csname R@val_twostage_st9700_lr0.25:cka_hist:pm\endcsname{0.16}
\expandafter\def\csname R@val_twostage_st9700_lr0.25:cka_label\endcsname{0.61}
\expandafter\def\csname R@val_twostage_st9700_lr0.25:cka_label:n\endcsname{1}
\expandafter\def\csname R@val_twostage_st9700_lr0.25:cka_label:pm\endcsname{0.61}
\expandafter\def\csname R@val_twostage_st9700_lr0.25:heldout_cdnv\endcsname{0.76}
\expandafter\def\csname R@val_twostage_st9700_lr0.25:heldout_cdnv:n\endcsname{1}
\expandafter\def\csname R@val_twostage_st9700_lr0.25:heldout_cdnv:pm\endcsname{0.76}
\expandafter\def\csname R@val_twostage_st9700_lr0.25:knn\endcsname{84.0}
\expandafter\def\csname R@val_twostage_st9700_lr0.25:knn:n\endcsname{1}
\expandafter\def\csname R@val_twostage_st9700_lr0.25:knn:pm\endcsname{84.0}
\expandafter\def\csname R@val_twostage_st9700_lr0.25:linear_acc_gray\endcsname{83.4}
\expandafter\def\csname R@val_twostage_st9700_lr0.25:linear_acc_gray:n\endcsname{1}
\expandafter\def\csname R@val_twostage_st9700_lr0.25:linear_acc_gray:pm\endcsname{83.4}
\expandafter\def\csname R@val_twostage_st9700_lr0.25:lp5\endcsname{82.9}
\expandafter\def\csname R@val_twostage_st9700_lr0.25:lp50\endcsname{85.2}
\expandafter\def\csname R@val_twostage_st9700_lr0.25:lp50:n\endcsname{1}
\expandafter\def\csname R@val_twostage_st9700_lr0.25:lp50:pm\endcsname{85.2}
\expandafter\def\csname R@val_twostage_st9700_lr0.25:lp5:n\endcsname{1}
\expandafter\def\csname R@val_twostage_st9700_lr0.25:lp5:pm\endcsname{82.9}
\expandafter\def\csname R@val_twostage_st9700_lr0.25:lp5_train\endcsname{88.1}
\expandafter\def\csname R@val_twostage_st9700_lr0.25:lp5_train:n\endcsname{1}
\expandafter\def\csname R@val_twostage_st9700_lr0.25:lp5_train:pm\endcsname{88.1}
\expandafter\def\csname R@val_twostage_st9700_lr0.25:seen_cdnv\endcsname{0.33}
\expandafter\def\csname R@val_twostage_st9700_lr0.25:seen_cdnv:n\endcsname{1}
\expandafter\def\csname R@val_twostage_st9700_lr0.25:seen_cdnv:pm\endcsname{0.33}
\expandafter\def\csname R@val_twostage_st9700_lr0.25:test_cdnv\endcsname{0.77}
\expandafter\def\csname R@val_twostage_st9700_lr0.25:test_cdnv:n\endcsname{1}
\expandafter\def\csname R@val_twostage_st9700_lr0.25:test_cdnv:pm\endcsname{0.77}
\expandafter\def\csname R@val_twostage_st9700_lr0.25:time\endcsname{83}
\expandafter\def\csname R@valstage:base:lp\endcsname{85.7}
\expandafter\def\csname R@valstage:best:lp\endcsname{87.2}
\expandafter\def\csname R@valstage:best:lr\endcsname{0.005}
\expandafter\def\csname R@valstage:best:steps\endcsname{485}
\expandafter\def\csname R@valstage:st2425:lr0.005:lp\endcsname{86.4}
\expandafter\def\csname R@valstage:st2425:lr0.02:lp\endcsname{85.5}
\expandafter\def\csname R@valstage:st2425:lr0.25:lp\endcsname{84.4}
\expandafter\def\csname R@valstage:st485:lr0.005:lp\endcsname{87.2}
\expandafter\def\csname R@valstage:st485:lr0.02:lp\endcsname{87.0}
\expandafter\def\csname R@valstage:st485:lr0.25:lp\endcsname{84.1}
\expandafter\def\csname R@valstage:st9700:lr0.005:lp\endcsname{84.9}
\expandafter\def\csname R@valstage:st9700:lr0.02:lp\endcsname{84.7}
\expandafter\def\csname R@valstage:st9700:lr0.25:lp\endcsname{82.9}

%% file: frontmatter.tex
\begin{frontmatter}
\title{\papertitle}

\ifanon
\author{Anonymous authors}
\else
\author[1]{Mahmoud~Alyosify\orcid{0009-0005-1336-2726}\corref{cor1}}
\ead{mahmoud.alyosify@queensu.ca}
\author[1]{Mirna~Imbabi\orcid{0009-0000-6699-3170}}
\ead{mirna.imbabi@queensu.ca}
\author[1]{Natalie~Nashed\orcid{0009-0007-5657-7449}}
\ead{25jphr@queensu.ca}
\author[1]{Hazem~M.~Abbas\orcid{0000-0001-9128-3111}}
\ead{hazem.abbas@queensu.ca}
\cortext[cor1]{Corresponding author.}
\affiliation[1]{organization={School of Computing, Queen's University}, city={Kingston}, state={ON}, postcode={K7L 3N6}, country={Canada}}
\fi

\begin{abstract}
\input{abstract.tex}
\end{abstract}

\begin{keyword}
contrastive learning \sep supervised contrastive learning \sep self-supervised learning \sep
semi-supervised learning \sep evaluation protocol \sep compute-matched comparison
\end{keyword}
\end{frontmatter}

%% file: abstract.tex
Supervised contrastive learning uses labels during pretraining, but labels are often scarce and unlabeled
images plentiful. Should the few labels go inside the contrastive loss, or wait until after label-free
pretraining? Two confounds hide the answer: unequal compute, and evaluations that use labels
the practitioner does not have. We remove both with a compute-matched $2\times2$ design: SimCLR and supervised
contrastive learning (SupCon), each trained on the labeled subset or on all images for the same number of
gradient steps, on CIFAR-10, CIFAR-100, STL-10 and Tiny-ImageNet. First, labels inside
the loss buy speed, not a better end point: with 10\% of the CIFAR-10 labels, SupCon leads SimCLR by
\R{d:simclr-supcon:lp50:e10}\pt after 970 steps and trails it by \R{long:d:simclr-supcon}\pt after
\R{long:steps} steps. Second, the protocol changes the comparison: after 9,700 steps the all-label linear probe puts a
semi-supervised SupCon \R{cmp:simclr-union:lp50:e100:diff}\pt ahead of SimCLR, but fine-tuning on the 5,000
labels puts it behind under every recipe, including the best of an equal search for all encoders. Holding out
1,000 labels to choose the recipe brings SupCon level with SimCLR, not ahead; with longer training SimCLR leads
under every probe and recipe. Third, label-using encoders make classes several times tighter on their labeled
images than on any other images. Given enough pretraining, scarce labels are better kept out of the contrastive
loss and spent afterwards, best of all in semi-supervised training. Budgets should be counted in steps, and
encoders evaluated with the available labels.

%% file: body.tex
\input{sec_intro.tex}
\input{sec_related.tex}
\input{sec_setup.tex}
\input{sec_results.tex}
\input{sec_protocol.tex}
\input{sec_where.tex}
\input{sec_analysis.tex}
\input{sec_discussion.tex}
\input{statements.tex}

\bibliographystyle{elsarticle-harv}
\bibliography{references}

\appendix
\input{appendix.tex}

%% file: sec_intro.tex
\section{Introduction}
\label{sec:intro}

Contrastive pretraining learns an image encoder by pulling together two augmented views of the same image
and pushing apart views of different images \citep{chen2020simclr,he2020moco}. It needs no labels. When
labels are available, supervised contrastive learning (\supcon; \citealp{khosla2020supcon}) uses them to
define more positives: all images of a class are pulled together. With all labels, \supcon is better than
both \simclr and cross-entropy training \citep{khosla2020supcon}.

Most practical problems do not have all labels. They have a small labeled set and a much larger unlabeled
one, and this raises a plain question: \emph{where should the few labels go?} They can go \emph{inside} the
contrastive loss, either by running \supcon on the labeled subset or by mixing labeled and unlabeled images
in one objective \citep{assran2020suncet,inoue2020semi}. Or they can be kept until \emph{after} a
label-free pretraining stage and then used for fine-tuning, as in SimCLR~v2 \citep{chen2020simclrv2}, or
for semi-supervised training \citep{sohn2020fixmatch}.

Prior work gives parts of the answer (\cref{sec:related}), but a controlled comparison has to deal with two
confounds.

\begin{itemize}[leftmargin=1.4em]
\item \textbf{Compute.} A method that trains on the labeled subset and a method that trains on all images do
very different amounts of work if their budgets are counted in passes over their own data: one ``epoch''
over 5,000 images is a tenth of the gradient steps of one epoch over 50,000. Careful studies equalise
iterations \citep{newell2020useful,liu2022self}, but the budget unit is often left unclear: in a small audit
of published comparisons of this kind we could not recover the budget of one arm in 5 of 16 papers, and one
compared arms at equal epochs over pools of different size (\ref{app:audit}).
\item \textbf{Evaluation.} The standard test of a pretrained encoder is a linear probe trained on
\emph{all} training labels \citep{chen2020simclr}. In the label-scarce setting those labels do not exist.
The probe then measures what the features would be worth to someone with an oracle, not what the
practitioner with 5,000 labels can obtain \citep{oliver2018realistic}.
\end{itemize}

This paper removes both confounds. All contrastive methods are written as one loss
(\cref{sec:setup}), and two properties are varied independently in a $2\times2$ design: whether the loss
uses the labels, and whether the pretraining pool is the labeled subset or all images. Every method
receives the same number of gradient steps, from 970 to 97,000, and every encoder is evaluated both with the
all-label probe, which we call the \emph{oracle-label probe}, and with protocols that respect the label
budget. The main experiments use CIFAR-10 with 10\% of the labels (5,000 images), a ResNet-18 and five
seeds; we repeat them on CIFAR-100, on STL-10 with its 100,000 unlabeled images, on Tiny-ImageNet with 200
classes, and with a ResNet-50.

\paragraph{Contributions}
\begin{enumerate}[leftmargin=1.6em]
\item \textbf{A compute-matched $2\times2$ comparison} that separates the use of labels from the choice of
images. It shows that labels inside the loss mainly buy speed. \supcon on the labeled subset is
\R{d:simclr-supcon:lp50:e10}\pt ahead of \simclr after 970 steps, statistically equivalent to it after 9,700
steps, and \R{long:d:simclr-supcon}\pt behind after \R{long:steps} steps
(\cref{sec:results}).
\item \textbf{Evidence that the evaluation protocol and the use of the labels change the comparison.} At 9,700
steps the oracle-label probe puts a semi-supervised \supcon that trains on all images (\union)
\R{cmp:simclr-union:lp50:e100:diff}\pt ahead of \simclr. A practitioner who put all 5,000 labels into pretraining
cannot select a fine-tuning recipe for it, and fine-tuning then puts it \R{cmp:simclr-union:ft:e100:diff}\pt
behind with the default recipe and \R{cmp:simclr-union:fts:e100:diff}\pt behind with the recipe selected for
\simclr. With every encoder searched on the same grid of 120 recipes, \simclr is ahead of \union even with the best
recipe of the grid (by \R{cmp:simclr-union:fto:e100:diff}\pt), and a practitioner who held out 1,000 labels to choose
the recipe obtains \supcon level with \simclr (\R{cmp:simclr-holdsupcon:ftt:e100:diff}\pt behind, within a
$\pm1$-point equivalence margin) and \union \R{cmp:simclr-holdunion:ftt:e100:diff}\pt behind (\cref{sec:protocol}).
At 19,400 steps \simclr leads under every probe and
fine-tuning recipe, including selection on held-out labels (by \R{cmp:simclr-holdsupcon:ftt:diff} and
\R{cmp:simclr-holdunion:ftt:diff}\pt). Semi-supervised fine-tuning shrinks all differences to less than one point.
\item \textbf{A seen/unseen diagnostic.} Comparing the tightness of classes on the labeled images, on the
other training images and on test images shows where the label information ends up. Encoders that use
labels make the labeled images several times tighter than any other images; for \union, the images it trains
on without labels are no tighter than test images (\cref{sec:analysis}).
\end{enumerate}

\paragraph{What the results mean in practice}
Within contrastive pretraining, and in the setting we tested (balanced data, in-distribution or mildly
out-of-distribution unlabeled images, small ResNets), scarce labels should not be spent in a \supcon-style
loss unless pretraining is short: with enough pretraining, pretraining without labels on all images and using the
labels afterwards is better, whether
``afterwards'' means fine-tuning, a short \supcon stage (which helps a frozen encoder with a linear head, not
fine-tuning), or semi-supervised training. The last option is
the strongest overall: FixMatch and MixMatch \citep{sohn2020fixmatch,berthelot2019mixmatch} beat every
pretrain-then-fine-tune pipeline in our comparison, and at equal total compute FixMatch from scratch matches
FixMatch started from a contrastive encoder (\cref{sec:where}). We say so plainly,
because the question of this paper is where labels belong, not which contrastive method wins.

%% file: sec_related.tex
\section{Related work}
\label{sec:related}

\paragraph{Contrastive learning with and without labels}
\simclr \citep{chen2020simclr} contrasts two views of an image against the other images of a large batch;
MoCo replaces the large batch by a queue of past embeddings \citep{he2020moco,chen2020mocov2}; BYOL and
SimSiam remove the negatives \citep{grill2020byol,chen2021simsiam}. \supcon \citep{khosla2020supcon} treats all
images of a class as positives and, with all labels and a ResNet-50, reports 96.0\% on CIFAR-10 against
93.6\% for \simclr and 95.0\% for cross-entropy. That comparison uses every label; this paper asks what
happens when only a small fraction is available.

\paragraph{Labels inside the loss}
SuNCEt \citep{assran2020suncet} adds a supervised contrastive term on the labeled images to \simclr and
shows that, with 10\% of the ImageNet labels, it matches the semi-supervised accuracy of \simclr with less
than half of the pretraining compute. \citet{inoue2020semi} write supervised and unsupervised contrastive
learning as one generalised loss, and \citet{islam2021broad} study joint \simclr and \supcon objectives with
all labels. PAWS \citep{assran2021paws} and S$^4$L \citep{zhai2019s4l} combine self-supervised and supervised
signals in other ways. A second family starts from pseudo-labeling and adds a contrastive regulariser:
CoMatch \citep{li2021comatch}, SimMatch \citep{zheng2022simmatch}, class-aware contrastive semi-supervised
learning \citep{yang2022classaware} and the clustering-based method of \citet{fini2023semi} all combine labels
and instance-level learning successfully, and USB \citep{wang2022usb} standardises their evaluation. Our
\union arm is the simplest member of the first family; we use it as a controlled probe, not as a
competitor to these methods.

\paragraph{Labels after pretraining}
SimCLR~v2 \citep{chen2020simclrv2} pretrains without labels, fine-tunes on the few labels and then distils
the fine-tuned network on unlabeled data; CPC~v2 \citep{henaff2020data} showed earlier that self-supervised
features allow training with far fewer labels. \citet{zoph2020rethinking} compare pretraining with
self-training across label fractions, and \citet{newell2020useful} measure how the benefit of
self-supervised pretraining shrinks as labels grow. These works establish that the pretrain-then-use-labels
recipe is strong. They do not compare it, at matched compute, with putting the same labels inside the
contrastive loss.

\paragraph{Class collapse and transfer}
At the end of supervised training the features of a class collapse to their mean
\citep{papyan2020neural}; \citet{galanti2022role} measure this with the class-distance normalised variance
(CDNV), and \citet{hui2022limitations} show that collapse on training data need not carry over to test data.
For \supcon, \citet{graf2021dissecting} analyse the collapsed optimum, \citet{chen2022perfectly} show that
class collapse hurts transfer and robustness and counter it with a class-conditional instance term, and
\citet{xue2023which} explain collapse through the simplicity bias of gradient descent.
\citet{kornblith2021better} find that losses with tighter class separation give features that transfer worse,
and \citet{zhao2021what} that the within-class invariance of supervised pretraining discards information
that transfer needs. Our diagnostic applies these ideas to the label-scarce case, where the question is
whether tightness on the \emph{labeled} images reaches the \emph{unlabeled} ones.

\paragraph{Coverage and selection of small sets}
Core-set selection picks points that cover the data \citep{sener2018coreset}. For small budgets, typical
examples beat atypical ones \citep{hacohen2022active}, coverage of the embedding space is the right
selection objective \citep{yehuda2022active}, and data pruning should keep easy examples when data are
scarce \citep{sorscher2022beyond,zheng2023coverage}. We do not propose a selection method; we use pools of
controlled coverage to test whether these findings also explain how a labeled pool limits \supcon.

\paragraph{Budgets and evaluation}
\citet{li2020budgeted} argue for comparing methods at a fixed iteration budget, and
\citet{dehghani2022efficiency} show that a single cost indicator can mislead.
\citet{oliver2018realistic} criticise semi-supervised evaluations that tune on validation sets larger than
the labeled set, and \citet{newell2020useful} note that linear evaluation does not predict fine-tuning
performance. \citet{kumar2022lpft} show that fine-tuning can distort pretrained features and propose to
start from a linear probe. For reference, the solo-learn library reports CIFAR-10 linear accuracies between
88.7\% and 92.9\% for eleven self-supervised methods trained much longer than our reference budget
\citep[Table~1]{dacosta2022sololearn}.

\paragraph{What is new here}
\Cref{tab:novelty} places each of our findings next to the closest earlier evidence. The individual
phenomena have precedents. What was missing is (i) a comparison in which labels and images are varied
separately at equal compute, (ii) a demonstration that the choice between the all-label probe and a
label-budget protocol changes the answer, and (iii) a measurement of tightness on labeled, unlabeled and
unseen images for label-scarce pretraining.

\begin{table}[t]
\centering
\small
\caption{Our findings next to the closest prior evidence.}
\label{tab:novelty}
\begin{adjustbox}{max width=\linewidth}
\begin{tabular}{p{0.24\linewidth} p{0.34\linewidth} p{0.38\linewidth}}
\toprule
finding & closest prior evidence & what this paper adds \\
\midrule
Labels in the contrastive loss speed up pretraining &
SuNCEt reaches the accuracy of \simclr with less than half the compute at 10\% ImageNet labels
\citep{assran2020suncet} &
The speed-up is isolated from the choice of images in a $2\times2$ design at equal steps, and followed to
long budgets, where it turns into a deficit \\
\addlinespace
Labels are best used after label-free pretraining &
SimCLR~v2 \citep{chen2020simclrv2}; pretraining versus self-training \citep{zoph2020rethinking} &
A direct, compute-matched comparison with the same labels inside a \supcon loss, including two-stage and
semi-supervised alternatives \\
\addlinespace
The evaluation protocol can change conclusions &
Unrealistic validation sets in semi-supervised learning \citep{oliver2018realistic}; linear evaluation does
not predict fine-tuning \citep{newell2020useful} &
How much the protocol and the split of the labels change the comparison of the same encoders: default, selectable and oracle fine-tuning recipes, and labels held out for selection at two budgets \\
\addlinespace
Tight classes on training data need not generalise &
Collapse on train but not on test \citep{hui2022limitations}; class collapse in \supcon hurts transfer
\citep{chen2022perfectly,kornblith2021better,xue2023which} &
A three-way split (labeled, unlabeled, test) for label-scarce pretraining, with a cross-entropy control \\
\addlinespace
Coverage matters for small pools &
Low-budget active learning and data pruning
\citep{hacohen2022active,yehuda2022active,sorscher2022beyond} &
An intervention on the labeled pool of \supcon at fixed size; coverage explains part of the effect \\
\bottomrule
\end{tabular}
\end{adjustbox}
\end{table}

%% file: sec_setup.tex
\section{Setup}
\label{sec:setup}

\subsection{One loss for all contrastive methods}
A batch holds $B$ images. Each is augmented twice, which gives $2B$ views with $\ell_2$-normalised
projections $z_1,\dots,z_{2B}$. Let $n(i)$ be the image from which view $i$ was made. Every image $n$
carries a \emph{group} $g_n$, and two different views are positives when their images are in the same
group:
\begin{equation}
\label{eq:loss}
\begin{aligned}
\mathcal{L} &\;=\; \frac{1}{2B}\sum_{i=1}^{2B} \frac{-1}{|P(i)|}\sum_{p\in P(i)}
\log\frac{\exp(z_i^\top z_p/\tau_i)}{\sum_{a\neq i}\exp(z_i^\top z_a/\tau_i)},\\
P(i) &\;=\; \{\,p\neq i : g_{n(p)} = g_{n(i)}\,\}.
\end{aligned}
\end{equation}
The temperature $\tau_i\in\{\tau_\ell,\tau_u\}$ depends on the anchor: $\tau_\ell$ if image $n(i)$ is used
with its label and $\tau_u$ otherwise. Three choices of groups give the three methods.
\begin{itemize}[leftmargin=1.4em]
\item \textbf{\simclr} \citep{chen2020simclr}: no label is used and every image is its own group
($g_n=n$). $P(i)$ is the other view of the same image, and \cref{eq:loss} is the NT-Xent loss with
temperature $\tau_u$.
\item \textbf{\supcon} \citep{khosla2020supcon}: every image in the batch is labeled and its group is its
class ($g_n=y_n$). \Cref{eq:loss} is the $\mathcal{L}^{\mathrm{sup}}_{\mathrm{out}}$ loss of
\citet{khosla2020supcon} with temperature $\tau_\ell$.
\item \textbf{\union} (\supcon with unlabeled images): labeled images use their class and unlabeled images
are their own group. An unlabeled image is still contrasted against every other view in the batch, so it
supplies negatives and its own instance-level positive; it never claims a class.
\end{itemize}
We use $\tau_\ell=0.1$ and $\tau_u=0.5$, the standard CIFAR values of \supcon and \simclr
\citep{khosla2020supcon}. Because the temperature depends on the anchor, the loss of \union is not symmetric
in a labeled--unlabeled pair: the pair is weighted with $\tau_\ell$ when the labeled view is the anchor and
with $\tau_u$ when the unlabeled one is. \union is close to SuNCEt \citep{assran2020suncet} and to the
generalised loss of \citet{inoue2020semi}. Its temperatures and the share of labeled images per batch (25\%)
were chosen on a validation split of the training set before any test number was computed
(\ref{app:pilot}); on the test set, the second-best variant of that comparison (uniform batches) fine-tunes
better, without changing any conclusion (\ref{app:pilot}). Temperature is thus a second difference between the label-free and the label-using
rows of our design; \cref{sec:plateau} shows that swapping the temperatures does not change the picture.
Our implementation of \cref{eq:loss} agrees with the official \supcon code to $10^{-6}$ (\ref{app:impl}).

\subsection{The \texorpdfstring{$2\times2$}{2x2} design}
With a labeled fraction $f$ (10\% unless stated), the label-scarce setting couples two things: the
\emph{labels} that the loss may use and the \emph{images} in the pretraining pool. \Cref{tab:design} varies
them independently. Comparing the rows gives the effect of the labels at a fixed pool. Comparing the columns
gives the effect of the unlabeled images at a fixed use of labels. The labeled subsets are class-balanced
and nested across fractions for a given seed.

\begin{table}[t]
\centering
\small
\caption{The $2\times2$ design. Each cell is one pretraining method; all four receive the same number of
gradient steps.}
\label{tab:design}
\begin{tabular}{lcc}
\toprule
 & pool = the labeled images only & pool = all images \\
\midrule
labels not used in the loss & \simclrsub & \simclr \\
labels used in the loss & \supcon & \union \\
\bottomrule
\end{tabular}
\end{table}

\subsection{Compute accounting}
\label{sec:compute}
\paragraph{The unit of compute}
We measure compute in \emph{augmented views processed}, that is, images passed forward and backward through the
encoder. A contrastive step processes 1,024 views (two of each of 512 images), so the reference budget of
9,700 steps is 9.9 million views, and ``the same compute'' means the same number of views unless
\cref{tab:compute} says otherwise. Four exceptions are flagged there: BYOL processes the same views but needs
twice the forward passes (its target network), MixMatch is matched on views but needs 1.67 times the forward
passes (its label guessing), cross-entropy training is matched on steps and therefore processes half the
views (one view per image), and fine-tuning and self-distillation come on top of the pretraining budget.

\paragraph{Steps, not epochs}
Every contrastive run performs $T=E\cdot\lfloor N/B\rfloor$ gradient steps with batch size $B=512$, where $N$
is the size of the \emph{full} training set, whatever the size of the method's own pool. On CIFAR
($N=50{,}000$) this is $97E$ steps of 1,024 augmented views. We report $E$ from 10 to 1,000, that is, 970 to
97,000 steps, and always state budgets in steps. A method whose pool has 5,000 images simply cycles through
it ten times as often.

The distinction matters. If each method were instead given ``100 epochs'' over its own pool, \supcon on
5,000 images would run $100\cdot\lfloor 5{,}000/512\rfloor = 900$ steps against 9,700 for \simclr on all
images, and the effect of supervision would be mixed with an eleven-fold difference in compute. In our
experiments this alone moves \supcon by \R{d:steps900}\pt (\R{supcon_lab_f0.1_steps900:lp50} at 900 steps
against \R{supcon_lab_f0.1_e100:lp50} at 9,700). We do not claim that the confusion is widespread: in the
audit of \ref{app:audit}, 7 of 16 applicable papers matched or accounted for the difference, one compared
arms at equal epochs over pools of different size, and 5 did not state the budget of one arm in a way a
reader can check. Stating budgets in steps or in images processed removes the ambiguity.

\paragraph{Cost per step}
\Cref{tab:compute} lists, for every method, the number of augmented views, forward passes and backward
passes per step, the number of steps at the reference budget, the totals, and the wall-clock time on one
NVIDIA A40. The three contrastive methods have identical cost. The semi-supervised baselines are given the
same number of views as a 9,700-step contrastive run unless stated; their per-step composition differs, so
we report it explicitly.

\begin{table}[t]
\centering
\small
\caption{Compute accounting on CIFAR-10 with a ResNet-18. The unit of compute is the number of augmented
views processed; the reference is the contrastive budget labeled 9,700 steps in the text (9.9 million views).
FixMatch processes 64 labeled, 448 weakly and 448 strongly augmented unlabeled views per step. The last
column says on what each method is matched to the reference, and flags the exceptions: $^a$the target network
of BYOL adds a forward pass per view; $^b$cross-entropy sees each image once per step; $^c$MixMatch guesses
labels with an extra forward pass over two augmentations of the unlabeled images; $^d$the teacher labels each
view with a forward pass, and the 9,700 steps add half the views of the reference budget. Minutes are
wall-clock training time on one NVIDIA A40 with no other job on the GPU.}
\label{tab:compute}
\begin{adjustbox}{max width=\linewidth}
\input{generated/tab_compute.tex}
\end{adjustbox}
\end{table}

\subsection{Evaluation protocols}
\label{sec:protocols}
The encoder is frozen (except in fine-tuning) and its average-pooled features are used in four ways. We
name the protocols once and use the names throughout.
\begin{itemize}[leftmargin=1.4em]
\item \textbf{\lpall, the oracle-label probe.} A linear classifier trained on the features of all
50,000 training images with all their labels \citep{chen2020simclr}. It is the standard measure of
representation quality, but it uses ten times more labels than the setting provides. We also report a
weighted $k$NN classifier with the same 50,000 labels \citep{wu2018instance}, which we call $k$NN-50k.
\item \textbf{\lpfive.} The same linear probe trained only on the 5,000 labeled images, the ones the
label-using methods saw during pretraining.
\item \textbf{\ftfive.} Fine-tuning of the whole network on the 5,000 labeled images. The default recipe
starts from the \lpfive solution \citep{kumar2022lpft} and trains for 60 passes over the labeled images
with learning rate 0.01. \Cref{sec:protocol} replaces it by a recipe selected on a split of the 5,000
labels.
\item \textbf{FixMatch-init.} FixMatch \citep{sohn2020fixmatch} started from the pretrained encoder, using
the 5,000 labels and all images without labels.
\end{itemize}
\lpfive, \ftfive and FixMatch-init respect the label budget, and we refer to them together as
\emph{label-budget protocols}. For other fractions we write LP-all and LP-$f$. On STL-10 only 5,000 training
labels exist, so there is no oracle-label probe and every protocol is a label-budget protocol. We consider
the pair (oracle-label probe, label-budget protocol) to be part of the method of this paper: the first says
what an encoder has learned, the second what a practitioner can extract from it, and \cref{sec:protocol}
shows that the two can disagree about which encoder is better.

The linear probes are $\ell_2$-regularised multinomial logistic regressions on standardised features, fitted
with L-BFGS; the regularisation strength is selected on a stratified 20\% of the labels available to the
probe. Design decisions were taken on a validation split of the training set (\ref{app:pilot}), with one
exception: the length and learning rate of the \simclr{}$\to$\supcon stage of \cref{sec:where} were chosen by
comparing test accuracies, and \cref{sec:where} also reports the choice made on the validation split.

\subsection{Data, models and training}
\paragraph{Datasets}
CIFAR-10 and CIFAR-100 \citep{krizhevsky2009cifar} have 50,000 training and 10,000 test images of 32 px; we
use $f=10\%$ (5,000 labels) unless stated and fractions from 1\% to 100\% in \cref{sec:fractions}. STL-10
\citep{coates2011analysis} has 5,000 labeled training images, 8,000 test images and 100,000 unlabeled images
at 96 px. Its unlabeled set comes from a broader distribution than the ten classes, so it tests the
``all images'' column with data that are not curated to match the labels. Tiny-ImageNet \citep{le2015tiny} has
100,000 training images of 200 classes at 64 px; its 10,000 validation images serve as the test set, and
$f=10\%$ gives 50 labeled images per class, as on CIFAR-100.

\paragraph{Models and optimisation}
The encoder is a ResNet-18 \citep{he2016resnet} with a $3\times3$ stride-1 first convolution and no max-pooling
for 32-px images; for STL-10 and Tiny-ImageNet the max-pooling layer is kept. A ResNet-50 is used in \cref{sec:datasets}. The
projection head is linear--batch-norm--ReLU--linear with 128 outputs. We train with SGD (momentum 0.9,
weight decay $10^{-4}$, learning rate 0.25 for batch 512, 5\% linear warm-up, cosine decay), the recipe of the
official \supcon code, in mixed precision with the loss computed in float32. The augmentation is the CIFAR
recipe of \citet{chen2020simclr}: random resized crop (scale 0.2--1), horizontal flip, colour jitter of
strength 0.5 applied with probability 0.8, and random grayscale with probability 0.2. Baselines (BYOL,
SimSiam, cross-entropy, FixMatch, MixMatch) and all remaining hyper-parameters are described in
\ref{app:hparams}.

\subsection{Statistics}
\label{sec:stats}
The main configurations are run with five seeds at 9,700 and 19,400 steps and with three seeds elsewhere;
the seed sets the labeled subset, the initialisation and the augmentation stream. We report the mean and
the standard deviation over seeds. Differences between two configurations are tested with a
\emph{hierarchical bootstrap} \citep{efron1993bootstrap}. One replicate first resamples the seeds with
replacement (jointly for the two configurations when they share seeds, because runs with the same seed share
the labeled subset) and then resamples the test images with replacement, using the same resampled images
for both configurations. We draw 100,000 replicates of the difference in mean accuracy and report its
percentile 95\% interval and a two-sided $p$-value. The \R{stats:ntests} planned comparisons of
\cref{tab:stats} form one family, and their $p$-values are adjusted with the Holm--Bonferroni procedure
\citep{holm1979simple}. A statement that two methods perform the same is backed by an equivalence test: two
one-sided tests \citep{schuirmann1987comparison} on the bootstrap distribution with a margin of $\pm1$ point.
With three to five seeds the between-seed variance is estimated coarsely, so we treat intervals as
approximate and do not interpret differences below about one point. Results from a single seed are marked
as such.

%% file: generated/tab_compute.tex
\begin{tabular}{lcccrcccl}
\toprule
 & \multicolumn{3}{c}{per step} & & \multicolumn{3}{c}{whole run} & \\
\cmidrule(lr){2-4}\cmidrule(lr){6-8}
method & augmented views & forward passes & backward passes & steps & views ($10^6$) & forward passes ($10^6$) & minutes & matched to the reference on \\
\midrule
\simclr, \supcon, \union & 1,024 & 1,024 & 1,024 & 9,700 & 9.9 & 9.9 & 12 & reference \\
BYOL & 1,024 & 2,048 & 1,024 & 9,700 & 9.9 & 19.9 & 22 & views; 2$\times$ forward passes$^a$ \\
SimSiam & 1,024 & 1,024 & 1,024 & 9,700 & 9.9 & 9.9 & 15 & views \\
cross-entropy & 512 & 512 & 512 & 9,700 & 5.0 & 5.0 & 6 & steps; 0.5$\times$ views$^b$ \\
FixMatch & 64 + 448 + 448 & 960 & 960 & 10,347 & 9.9 & 9.9 & 24 & views \\
MixMatch & 64 + 2$\times$64 & 320 & 192 & 51,733 & 9.9 & 16.6 & 37 & views; 1.67$\times$ forward passes$^c$ \\
fine-tuning on the 5k (FT-5k) & 128 & 128 & 128 & 2,344 & 0.3 & 0.3 & 1 & added after pretraining \\
self-distillation (after FT-5k) & 512 & 1,024 & 512 & 9,700 & 5.0 & 9.9 & 19 & added after FT-5k$^d$ \\
\bottomrule
\end{tabular}

%% file: sec_results.tex
\section{Results I: the compute-matched comparison}
\label{sec:results}

\subsection{CIFAR-10 with 10\% labels}
\label{sec:main}

\begin{figure}[t]
\centering
\includegraphics[width=\linewidth]{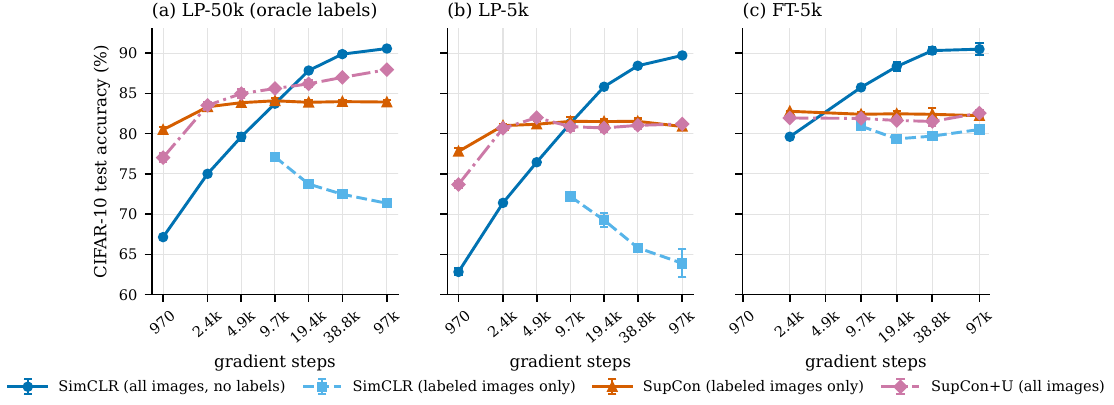}
\caption{CIFAR-10, 10\% labels, ResNet-18: test accuracy against the number of gradient steps for the four
arms of the $2\times2$ design. Mean and standard deviation over seeds (five at 9,700 and 19,400 steps,
three elsewhere). (a) With the oracle-label probe, \supcon is far ahead early, level with \simclr at 9,700
steps and behind afterwards. (b) With \lpfive, the three are within about a point at 9,700 steps and \simclr is
ahead of both label-using methods from 19,400 steps on. (c) After fine-tuning with the default recipe,
\simclr is ahead from 9,700 steps on (at 9,700 steps, with the best recipe of the grid, \simclr is 0.6 points ahead of \supcon, not significant, and 0.9 ahead of \union; with a recipe chosen on held-out labels \supcon is level and \union 1.3 points behind; \cref{sec:protocol}). Fine-tuning was run from 9,700 steps on.}
\label{fig:budget}
\end{figure}

\Cref{fig:budget} follows the four arms of the design from 970 to 97,000 steps under three protocols, and
\cref{tab:main} gives the numbers at four budgets. We first read the results with the oracle-label probe,
because it is the protocol used in most of the literature, and come back to the others in
\cref{sec:protocol}.

\begin{table}[t]
\centering
\small
\caption{CIFAR-10, 10\% labels, ResNet-18. Test accuracy (\%), mean $\pm$ standard deviation over seeds;
best mean per budget and column in bold. \lpall and $k$NN-50k use all 50,000 labels; \lpfive and \ftfive use
only the 5,000 labels of the budget. All budgets are listed in \cref{tab:budgets}; tests are in
\cref{tab:stats}.}
\label{tab:main}
\input{generated/tab_main.tex}
\end{table}

\paragraph{Labels buy speed}
After 970 steps \supcon reaches \R{supcon_lab_f0.1_e10:lp50:pm}\% and \simclr \R{simclr_all_e10:lp50:pm}\%, a
gap of \R{d:simclr-supcon:lp50:e10}\pt in favour of the method that uses labels. The gap shrinks to
\R{d:simclr-supcon:lp50:e25}\pt at 2,425 steps and \R{d:simclr-supcon:lp50:e50}\pt at 4,850. At 9,700 steps the
two are level: the difference is \R{cmp:simclr-supcon:lp50:e100:sdiff}\pt (95\% interval
\R{cmp:simclr-supcon:lp50:e100:ci}), and the equivalence test accepts a margin of $\pm1$ point
(\R{cmp:simclr-supcon:lp50:e100:tost:expr}). This agrees with SuNCEt \citep{assran2020suncet}: labels in the
loss reach a given accuracy with much less compute.

\paragraph{The lead does not last}
\supcon stops improving early. A likely reason, consistent with the class tightness measured in
\cref{sec:geometry} but not proven by it, is that once its 5,000 images are separated by class the loss has
little left to learn from them. It is at \R{supcon_lab_f0.1_e25:lp50}\% after 2,425 steps, \R{supcon_lab_f0.1_e200:lp50}\% after 19,400 and
\R{supcon_lab_f0.1_e400:lp50}\% after 38,800. \simclr keeps climbing: \R{simclr_all_e100:lp50}\% at 9,700 steps,
\R{simclr_all_e200:lp50}\% at 19,400 and \R{simclr_all_e400:lp50}\% at 38,800. It is ahead by
\R{cmp:simclr-supcon:lp50:e200:diff}\pt at 19,400 steps (\R{cmp:simclr-supcon:lp50:e200:ci},
\R{cmp:simclr-supcon:lp50:e200:p:expr} after correction) and by \R{cmp:simclr-supcon:lp50:e400:diff}\pt at
38,800 (\R{cmp:simclr-supcon:lp50:e400:ci}). The crossover is therefore not an artefact of a short budget: it
widens as training gets longer. At 97,000 steps \supcon is still at \R{supcon_lab_f0.1_e1000:lp50}\% and
\simclr reaches \R{simclr_all_e1000:lp50}\%, a lead of \R{cmp:simclr-supcon:lp50:e1000:diff}\pt
(\R{cmp:simclr-supcon:lp50:e1000:ci}); after fine-tuning on the 5,000 labels the lead is
\R{cmp:simclr-supcon:ft:e1000:diff}\pt (\R{simclr_all_e1000:ft}\% against \R{supcon_lab_f0.1_e1000:ft}\%,
\R{cmp:simclr-supcon:ft:e1000:ci}). \union, which also sees all images, keeps improving too (\R{union_f0.1_e400:lp50}\% at 38,800
steps and \R{union_f0.1_e1000:lp50}\% at 97,000), likely because three quarters of each of its batches are unlabeled
images trained by instance discrimination; it stays \R{d:simclr-union:lp50:e1000}\pt behind \simclr.

\paragraph{Reading the $2\times2$}
The two columns of the design answer what the unlabeled images are worth. Without labels the answer is
``a lot, and more with time'': \simclr on all images beats \simclr on the labeled subset by
\R{cmp:simclr-sub:lp50:e100:diff}\pt at 9,700 steps and by \R{cmp:simclr-sub:lp50:e200:diff}\pt at 19,400,
because \simclrsub gets \emph{worse} with more steps (\R{simclr_sub_f0.1_e100:lp50}\% $\to$
\R{simclr_sub_f0.1_e200:lp50}\% $\to$ \R{simclr_sub_f0.1_e1000:lp50}\% at 97,000 steps). With 5,000 images, each one returns in every tenth batch, and instance
discrimination can then be solved with features that identify individual images rather than features shared
within a class: more steps lower the loss on the pool without improving the representation. Part of the
growing value of the unlabeled images is therefore the decline of the baseline. Measured against the best
\simclrsub budget we ran (\R{subbest:lp50}\% at \R{subbest:steps} steps), the gain of \simclr is
\R{d:simclr-subbest:lp50:e200}\pt at 19,400 steps and \R{d:simclr-subbest:lp50:e1000}\pt at 97,000, instead of
\R{cmp:simclr-sub:lp50:e200:diff} and \R{cmp:simclr-sub:lp50:e1000:diff}\pt against \simclrsub at the same budget:
the unlabeled images are worth more with longer training either way, but less than the same-budget
comparison suggests. With labels the unlabeled
images help less: \union beats \supcon by \R{cmp:union-supcon:lp50:e100:diff}\pt and
\R{cmp:union-supcon:lp50:e200:diff}\pt.

The two rows answer what the labels are worth. On the small pool they are worth a great deal: \supcon beats
\simclrsub by \R{cmp:supcon-sub:lp50:e100:diff}\pt at 9,700 steps. On the full pool the answer depends on the
budget: \union is \R{d:simclr-union:lp50:e100}\pt ahead of \simclr at 9,700 steps and
\R{d:simclr-union:lp50:e200}\pt behind at 19,400. So under the oracle-label probe, adding labels to a
contrastive loss that already sees all images helps for short budgets only, and adding unlabeled images to
\supcon always helps a little. \Cref{sec:protocol} shows that the second statement does not survive a change
of protocol.

\subsection{Is the plateau of \supcon a tuning failure?}
\label{sec:plateau}
A plateau after a few thousand steps on 5,000 images could simply mean that \supcon is under-regularised:
9,700 steps are almost a thousand passes over the labeled images. We tested four explanations.

\emph{Temperature.} The rows of the design differ in temperature. Swapping them does not help either
method: \simclr with $\tau=0.1$ reaches \R{simclr_all_t0.1_e100:lp50}\% (default
\R{simclr_all_e100:lp50}\%) and \supcon with $\tau=0.5$ reaches \R{supcon_lab_f0.1_t0.5_e100:lp50}\% (default
\R{supcon_lab_f0.1_e100:lp50}\%) at 9,700 steps (one seed each). A low temperature makes \simclr
concentrate on its most similar negatives, which are often images of the same class, and push them apart;
a high temperature weakens the class-level attraction that \supcon gets from its labels.

\emph{Weight decay and augmentation.} At 38,800 steps we raised the weight decay of \supcon from
$10^{-4}$ to $5\times10^{-4}$ and $10^{-3}$, strengthened the augmentation (crop scale 0.08--1 and
full-strength colour jitter), and combined both (\cref{tab:reg}, one seed per variant). All variants land at
\R{reg:range}\%, against \R{supcon_lab_f0.1_e400:lp50}\% for the default and \R{simclr_all_e400:lp50}\% for
\simclr. The best, \R{reg:best:name}, gains \R{reg:best:d}\pt (\lpfive: \R{reg:best:lp5}\% against
\R{supcon_lab_f0.1_e400:lp5}\%), and the stronger augmentation does not help
(\R{supcon_lab_f0.1_strongaug_e400:lp50}\% alone, \R{supcon_lab_f0.1_wd0.0005_strongaug_e400:lp50}\% with the
higher weight decay). In every run the final $k$NN accuracy is within \R{reg:knndrop}\pt of the best
checkpoint, so \supcon does not overfit and then decline; it stops improving. A regulariser counters
overfitting of the weights, whereas the plateau likely comes from a lack of new signal: the 5,000 labeled
images are already separated by class, and neither a penalty nor more distorted views of the same images
add images.

\emph{Early stopping.} The best checkpoint along the longest \supcon run, selected with all 50,000 labels and
therefore an upper bound on any early-stopping rule, reaches \R{bestknn:supcon}\% $k$NN accuracy, against
\R{bestknn:simclr}\% for \simclr.

\emph{Learning-rate schedule.} Every budget is a separate run with its own warm-up and cosine schedule, so
no point of \cref{fig:budget} is a truncated longer run.

None of these changes the conclusion that, with 5,000 labeled images, \supcon saturates several points below
where label-free pretraining on all images arrives.

\subsection{Label fraction and budget together}
\label{sec:fractions}
\begin{figure}[t]
\centering
\includegraphics[width=\linewidth]{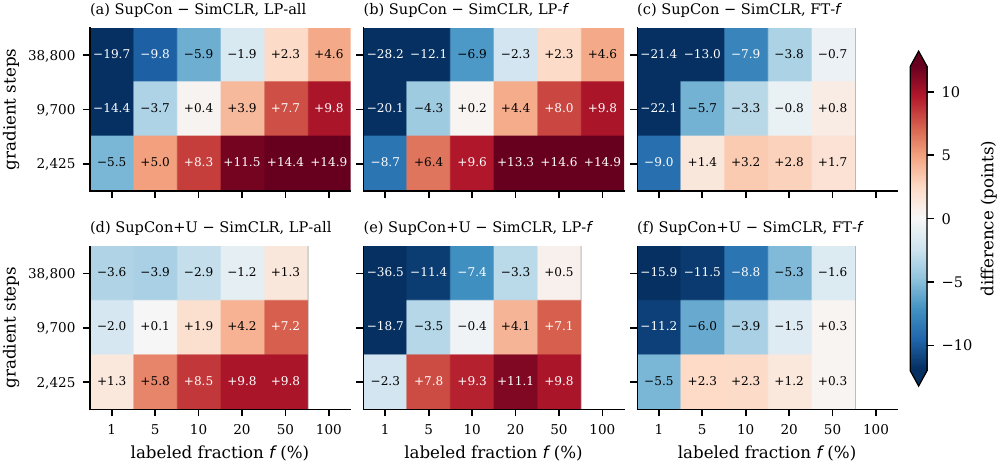}
\caption{Which method wins, by label fraction and budget (CIFAR-10, ResNet-18). Cells show the accuracy of
\supcon (a--c) or \union (d--f) minus that of \simclr at the same number of steps; red means that the
label-using method is ahead, and the colours saturate at $\pm12$ points. LP-all is the oracle-label probe;
LP-$f$ uses the same fraction of labels as pretraining; FT-$f$ fine-tunes on these labels (not run with all
labels). The label-using arms and fine-tuning use one seed except at $f=10\%$; the \simclr encoders have
three to five seeds. At $f=1\%$ the default fine-tuning recipe fails for \simclr (FT-$f$ below LP-$f$), so the
first column of (c) and (f) mostly reflects the recipe. The numbers behind the chart are in
\cref{tab:fraction}.}
\label{fig:wins}
\end{figure}

\Cref{fig:wins} extends the comparison to label fractions from 1\% to 100\% and to three budgets. Each cell
is the accuracy of the label-using method minus that of \simclr at the same number of steps, under the
all-label probe (LP-all), under a probe that sees only the fraction $f$ of the labels (LP-$f$), and after
fine-tuning the whole network on these labels (FT-$f$).

Three regions are visible. With 1\% of the labels (50 per class) \simclr is ahead of \supcon under every
protocol and at every budget, already at 2,425 steps (by \R{grid:supcon:lpall:e25:f0.01:abs} points under
LP-all). \supcon then trains on 500 images, and its accuracy barely depends on the budget
(\R{grid:supcon:lpall:e25:f0.01:acc}\% at 2,425 steps and \R{grid:supcon:lpall:e400:f0.01:acc}\% at 38,800
under LP-all): as with 5,000 labels (\cref{sec:plateau}), the labeled images are separated by class after a
few thousand steps and give no further signal. With half or all of the labels \supcon wins under both probes
at every budget, in line with the full-label result of \citet{khosla2020supcon}, but its lead shrinks as the
budget grows (with all labels from \R{grid:supcon:lpall:e25:f1:abs} to \R{grid:supcon:lpall:e400:f1:abs} points).
In between, the break-even fraction moves to the right with the budget: under LP-all it lies
\R{grid:supcon:lpall:e25:be} at 2,425 steps, \R{grid:supcon:lpall:e100:be} at 9,700 steps and
\R{grid:supcon:lpall:e400:be} at 38,800 steps, and LP-$f$ gives the same intervals for \supcon.

Fine-tuning moves every boundary towards \simclr (panels c and f). At 38,800 steps fine-tuned \simclr is
ahead of both label-using encoders at every fraction up to 50\% (by \R{grid:supcon:ftf:e400:f0.5:abs} points
over \supcon at 50\%), and at 9,700 steps the break-even fraction for \supcon lies
\R{grid:supcon:ftf:e100:be}. Only at 2,425 steps do the label-using encoders stay ahead from 5\% of the
labels on, and then by at most \R{grid:supcon:ftf:e25:max} points, against up to
\R{grid:supcon:lpf:e25:max} under LP-$f$. Fine-tuning gives the \simclr encoder the class information that
\supcon put into its features during pretraining, so what remains is the quality of the features themselves,
which favours the encoder trained on all images once the budget allows it. The column of 1\% is the exception
that says more about the recipe than about the encoders: there the default fine-tuning recipe fails for
\simclr (FT-$f$ \R{grid:simclr:ftf:e400:f0.01:acc}\% against \R{grid:simclr:lpf:e400:f0.01:acc}\% for LP-$f$ at
38,800 steps), so the 1\% cells of panels (c) and (f) mostly measure that failure.

\union follows the same pattern under LP-all, with a much smaller deficit at 1\% of the labels
(\R{grid:union:lpall:e400:f0.01:abs} points at 38,800 steps, against \R{grid:supcon:lpall:e400:f0.01:abs}
for \supcon), because its unlabeled images keep training the encoder on all 50,000 images. Under LP-$f$,
however, it falls to \R{grid:union:lpf:e400:f0.01:acc}\% at $f=1\%$ and 38,800 steps (LP-all:
\R{grid:union:lpall:e400:f0.01:acc}\%), \R{grid:union:lpf:e400:f0.01:abs} points behind \simclr. The gap
between the two probes is concentrated at the smallest fraction and grows with the budget; it is the protocol
effect of \cref{sec:protocol} in its strongest form. \union draws a quarter of every batch from the labeled
images, so with 500 of them each labeled image is seen about 33 times as often as an unlabeled one, and the
LP-$f$ probe is fitted on exactly these images, which are likely collapsed far more tightly than test images
(the seen/unseen gap of \cref{sec:geometry}). To separate this oversampling from the use of labels, we ran
\union at $f=1\%$ for 38,800 steps with a labeled share of 3\%, which keeps the oversampling of the 10\% setting
(about three times; one seed). LP-$f$ rises from \R{union_f0.01_e400:lpf}\% to \R{union_f0.01_sh0.03_e400:lpf}\%,
LP-all from \R{union_f0.01_e400:lpall}\% to \R{union_f0.01_sh0.03_e400:lpall}\% and FT-$f$ from
\R{union_f0.01_e400:ftf}\% to \R{union_f0.01_sh0.03_e400:ftf}\%. The oversampling therefore accounts for much of the
deficit at 1\%, but not all of it: under LP-$f$ the scaled variant still trails \simclr by
\R{d:simclr-union:f0.01:sh0.03:lpf}\pt (\R{grid:simclr:lpf:e400:f0.01:acc}\%).

\subsection{Other datasets and a larger encoder}
\label{sec:datasets}

\begin{table}[t]
\centering
\small
\caption{The four arms on CIFAR-100, STL-10 and Tiny-ImageNet and with a ResNet-50 (test accuracy in \%, mean $\pm$
standard deviation over seeds). LP-all uses all training labels and is not available on STL-10, whose
5,000 labels are the whole labeled set; LP-budget and FT-budget use the labels of the budget only.}
\label{tab:datasets}
\begin{adjustbox}{max width=\linewidth, max totalheight=0.8\textheight}
\input{generated/tab_datasets.tex}
\end{adjustbox}
\end{table}

\paragraph{CIFAR-100}
With 10\% labels there are 50 labeled images per class (three seeds). At 9,700 steps \union is the best arm
under the oracle-label probe (\R{c100_union_f0.1_e100:lp50}\%), ahead of \simclr
(\R{c100_simclr_all_e100:lp50}\%) and \supcon (\R{c100_supcon_lab_f0.1_e100:lp50}\%), and it is still first with
\lpfive (\R{c100_union_f0.1_e100:lp5}\% against \R{c100_simclr_all_e100:lp5}\%). After fine-tuning on the 5,000
labels the order is \simclr (\R{c100_simclr_all_e100:ft}\%), \union (\R{c100_union_f0.1_e100:ft}\%), \supcon
(\R{c100_supcon_lab_f0.1_e100:ft}\%). That \lpfive does not yet reverse the order matches CIFAR-10, where at
9,700 steps \simclr and \union are also within a point under \lpfive (\cref{tab:main}): \simclr is still far
from its end point at this budget, and the gap opens only with longer training. At 19,400 steps the crossover
appears on CIFAR-100 as well. \simclr climbs to \R{c100_simclr_all_e200:lp50}\% under the oracle-label probe
and \R{c100_simclr_all_e200:lp5}\% under \lpfive and is first under every protocol. \supcon does not improve
(\R{c100_supcon_lab_f0.1_e200:lp50}\% and \R{c100_supcon_lab_f0.1_e200:lp5}\%), and \union gains under the
oracle-label probe (\R{c100_union_f0.1_e200:lp50}\%) but loses under \lpfive (\R{c100_union_f0.1_e200:lp5}\%, from
\R{c100_union_f0.1_e100:lp5}\%) and after fine-tuning (\R{c100_union_f0.1_e200:ft}\%, from
\R{c100_union_f0.1_e100:ft}\%). After fine-tuning \simclr (\R{c100_simclr_all_e200:ft}\%) leads \supcon by
\R{d:c100:simclr-supcon:ft:e200}\pt and \union by \R{d:c100:simclr-union:ft:e200}\pt. Between the two budgets the CDNV of
\union on its labeled images falls from \R{c100_union_f0.1_e100:cdnv_lab} to \R{c100_union_f0.1_e200:cdnv_lab}, while on
test images it barely changes (\R{c100_union_f0.1_e100:cdnv_test} to \R{c100_union_f0.1_e200:cdnv_test}); for \supcon the
test value even grows (\R{c100_supcon_lab_f0.1_e100:cdnv_test} to \R{c100_supcon_lab_f0.1_e200:cdnv_test}). Probes and
fine-tuning trained on the 50 labeled images per class therefore likely fit a class structure that test
images share less and less (the seen/unseen gap of \cref{sec:geometry}).

\paragraph{STL-10}
STL-10 has no oracle labels, so every protocol uses its 5,000 labels, and its 100,000 unlabeled images are
not restricted to the ten classes. At 20,500 steps, about 100 passes over the 105,000 images and therefore
the counterpart of 9,700 steps on CIFAR, the linear probe does not separate the three arms: \simclr reaches
\R{stl_simclr_all_e100:lp5:pm}\%, \supcon \R{stl_supcon_lab_e100:lp5:pm}\% and \union
\R{stl_union_e100:lp5:pm}\%. The differences, \R{cmp:stl:simclr-supcon:lp50:e100:sdiff}\pt
(\R{cmp:stl:simclr-supcon:lp50:e100:ci}) and \R{cmp:stl:simclr-union:lp50:e100:sdiff}\pt
(\R{cmp:stl:simclr-union:lp50:e100:ci}), are not significant, as on CIFAR-10 at the same number of passes;
the intervals are still too wide to claim equivalence within one point. Fine-tuning
separates them clearly: \simclr reaches \R{stl_simclr_all_e100:ft:pm}\%, \R{cmp:stl:simclr-supcon:ft:e100:diff}\pt
above \supcon (\R{cmp:stl:simclr-supcon:ft:e100:ci}) and \R{cmp:stl:simclr-union:ft:e100:diff}\pt above \union.
$k$NN on the 5,000 labels favours the label-using encoders (\R{stl_supcon_lab_e100:knn}\% against
\R{stl_simclr_all_e100:knn}\% for \simclr), because a nearest-neighbour rule works best when the labeled
images form tight clusters, which is what \supcon makes of them. The seen/unseen gap of
\cref{sec:geometry} appears here too: the CDNV of \supcon is \R{stl_supcon_lab_e100:cdnv_lab} on its labeled
images and \R{stl_supcon_lab_e100:cdnv_test} on test images, against \R{stl_simclr_all_e100:cdnv_lab} and
\R{stl_simclr_all_e100:cdnv_test} for \simclr. The unlabeled images are worth
\R{cmp:stl:simclr-sub:lp50:e100:diff}\pt of \lpfive to \simclr (\simclrsub reaches
\R{stl_simclr_sub_e100:lp5}\%), although many of them show other classes. For reference, cross-entropy on the
5,000 labels reaches \R{stl_ce_e100:clf:pm}\% and FixMatch \R{stl_fixmatch:clf:pm}\%.
At 41,000 steps the crossover of \cref{sec:main} appears on STL-10 as well. \supcon and \union barely move
(\R{stl_supcon_lab_e200:lp5:pm}\% and \R{stl_union_e200:lp5:pm}\% with \lpfive), for the same reason as on
CIFAR-10: their 5,000 labeled images are already separated by class. \simclr climbs to
\R{stl_simclr_all_e200:lp5:pm}\%, \R{cmp:stl:simclr-supcon:lp50:e200:diff}\pt above \supcon
(\R{cmp:stl:simclr-supcon:lp50:e200:ci}) and \R{cmp:stl:simclr-union:lp50:e200:diff}\pt above \union
(\R{cmp:stl:simclr-union:lp50:e200:ci}). After fine-tuning its lead grows to
\R{cmp:stl:simclr-supcon:ft:e200:diff}\pt and \R{cmp:stl:simclr-union:ft:e200:diff}\pt
(\R{stl_simclr_all_e200:ft:pm}\%), and the $k$NN advantage of the label-using encoders is gone
(\R{stl_simclr_all_e200:knn}\% for \simclr against \R{stl_supcon_lab_e200:knn}\% for \supcon).
With the best fine-tuning recipe for each encoder (from a 24-recipe grid---linear-probe or random head, learning
rate 0.01, 0.03 or 0.1, 30 or 60 passes, none or mixup---chosen on the test set of seed 0 and applied to the
other seeds, as in \cref{sec:ftrobust}), \simclr reaches \R{stl_simclr_all_e200:fto:pm}\% and \supcon and
\union \R{stl_supcon_lab_e200:fto:pm}\% and \R{stl_union_e200:fto:pm}\%: as on CIFAR-10, the recipe halves the
lead, to \R{cmp:stl:simclr-supcon:fto:e200:diff}\pt (\R{cmp:stl:simclr-supcon:fto:e200:ci}) and
\R{cmp:stl:simclr-union:fto:e200:diff}\pt (\R{cmp:stl:simclr-union:fto:e200:ci}), and does not close it.
FixMatch started from the three encoders keeps the order, with much smaller gaps: \simclr reaches
\R{stl_simclr_all_e200:fm:pm}\%, \R{cmp:stl:simclr-supcon:fm:e200:diff}\pt above \supcon
(\R{cmp:stl:simclr-supcon:fm:e200:ci}) and \R{cmp:stl:simclr-union:fm:e200:diff}\pt above \union
(\R{cmp:stl:simclr-union:fm:e200:ci}). FixMatch trains the whole network on all 105,000 images with
pseudo-labels, which likely overwrites most of what distinguished the encoders. All three starts end above
FixMatch from scratch with the same FixMatch budget (\R{stl_fixmatch:clf:pm}\%), but only when the cost of
pretraining is not counted.

\paragraph{Tiny-ImageNet}
With 200 classes and 10\% labels there are again 50 labeled images per class (three seeds; 19,500 and 39,000
steps are about 100 and 200 passes over the 100,000 images). The picture is that of CIFAR-100. At 19,500 steps
\union is first under the oracle-label probe (\R{tin_union_f0.1_e100:lp50}\%, against \R{tin_simclr_all_e100:lp50}\% for
\simclr and \R{tin_supcon_lab_f0.1_e100:lp50}\% for \supcon) and level with \simclr under LP-10k
(\R{tin_union_f0.1_e100:lp5}\% and \R{tin_simclr_all_e100:lp5}\%), while fine-tuning on the 10,000 labels already ranks
\simclr first (\R{tin_simclr_all_e100:ft}\%, \R{d:tin:simclr-union:ft:e100}\pt above \union and
\R{d:tin:simclr-supcon:ft:e100}\pt above \supcon). At 39,000 steps \simclr is first under every protocol: it climbs to
\R{tin_simclr_all_e200:lp50}\% (LP-all), \R{tin_simclr_all_e200:lp5}\% (LP-10k) and \R{tin_simclr_all_e200:ft}\% (FT-10k),
\supcon stays where it was (\R{tin_supcon_lab_f0.1_e200:lp50}\%, \R{tin_supcon_lab_f0.1_e200:lp5}\% and
\R{tin_supcon_lab_f0.1_e200:ft}\%), and \union loses under the label-budget protocols (LP-10k
\R{tin_union_f0.1_e200:lp5}\%, from \R{tin_union_f0.1_e100:lp5}\%; FT-10k \R{tin_union_f0.1_e200:ft}\%, from
\R{tin_union_f0.1_e100:ft}\%). As on CIFAR-100, the CDNV of \union on its labeled images falls between the two
budgets (\R{tin_union_f0.1_e100:cdnv_lab} to \R{tin_union_f0.1_e200:cdnv_lab}) while that of test images changes little
(\R{tin_union_f0.1_e100:cdnv_test} to \R{tin_union_f0.1_e200:cdnv_test}), so a probe fitted on the labeled images likely
meets a class structure that test images do not share. \simclrsub gets worse with more steps
(\R{tin_simclr_sub_f0.1_e100:lp50}\% to \R{tin_simclr_sub_f0.1_e200:lp50}\% under LP-all; test CDNV
\R{tin_simclr_sub_f0.1_e100:cdnv_test} to \R{tin_simclr_sub_f0.1_e200:cdnv_test}): on 10,000 images, 39,000 steps are about
2,000 passes, and instance discrimination likely learns features of single images rather than of classes
(\cref{sec:coverage}).

\paragraph{ResNet-50}
With a ResNet-50 the crossover under the oracle-label probe comes later than with a ResNet-18, as expected
from the finding that label-free contrastive learning gains more than supervised training from larger
encoders and longer training \citep{chen2020simclr}. At 9,700
steps \supcon is still slightly ahead (\R{r50_supcon_lab_f0.1_e100:lp50}\% against
\R{r50_simclr_all_e100:lp50}\%, one seed); at 19,400 steps \simclr is clearly ahead
(\R{r50_simclr_all_e200:lp50:pm}\% against \R{r50_supcon_lab_f0.1_e200:lp50:pm}\%, three seeds). Under \ftfive
\simclr is ahead already at 9,700 steps (\R{r50_simclr_all_e100:ft}\% against
\R{r50_supcon_lab_f0.1_e100:ft}\%, one seed), and at 19,400 steps by \R{d:r50:simclr-supcon:ft:e200}\pt
(\R{r50_simclr_all_e200:ft:pm}\% against \R{r50_supcon_lab_f0.1_e200:ft:pm}\%). \union at 19,400 steps
(\R{r50_union_f0.1_e200:lp50:n} seeds) repeats the pattern of the ResNet-18: it lies between the two under the oracle-label
probe (\R{r50_union_f0.1_e200:lp50:pm}\%) and is last under \lpfive (\R{r50_union_f0.1_e200:lp5:pm}\%) and \ftfive
(\R{r50_union_f0.1_e200:ft:pm}\%). The larger encoder also makes very short budgets fragile: at 900 steps
\supcon reaches \R{r50_supcon_lab_f0.1_steps900:lp50}\% with learning rate 0.25 but only
\R{r50_supcon_lab_f0.1_steps900_lr0.05:lp50}\% with 0.05 (\cref{tab:r50}): with so few steps and a cosine
schedule, the smaller learning rate leaves the larger network far from convergence.

%% file: generated/tab_main.tex
\begin{tabular}{lccccc}
\toprule
 & & \multicolumn{2}{c}{oracle labels (50k)} & \multicolumn{2}{c}{label budget (5k)} \\
\cmidrule(lr){3-4}\cmidrule(lr){5-6}
method & seeds & LP-50k & $k$NN-50k & LP-5k & FT-5k \\
\midrule
\multicolumn{6}{l}{\emph{9,700 steps}} \\
\quad \simclrsub & 5 & 77.1{\scriptsize$\,\pm\,$0.4} & 74.0{\scriptsize$\,\pm\,$0.3} & 72.2{\scriptsize$\,\pm\,$0.5} & 80.9{\scriptsize$\,\pm\,$0.3} \\
\quad \simclr & 5 & 83.7{\scriptsize$\,\pm\,$0.2} & 79.8{\scriptsize$\,\pm\,$0.2} & 81.3{\scriptsize$\,\pm\,$0.2} & \textbf{85.7}{\scriptsize$\,\pm\,$0.3} \\
\quad \supcon & 5 & 84.1{\scriptsize$\,\pm\,$0.3} & 82.2{\scriptsize$\,\pm\,$0.4} & \textbf{81.5}{\scriptsize$\,\pm\,$0.5} & 82.4{\scriptsize$\,\pm\,$0.2} \\
\quad \union & 5 & \textbf{85.6}{\scriptsize$\,\pm\,$0.1} & \textbf{83.2}{\scriptsize$\,\pm\,$0.3} & 80.9{\scriptsize$\,\pm\,$0.5} & 81.9{\scriptsize$\,\pm\,$0.3} \\
\multicolumn{6}{l}{\emph{19,400 steps}} \\
\quad \simclrsub & 5 & 73.7{\scriptsize$\,\pm\,$0.2} & 71.2{\scriptsize$\,\pm\,$0.3} & 69.2{\scriptsize$\,\pm\,$0.9} & 79.3{\scriptsize$\,\pm\,$0.3} \\
\quad \simclr & 5 & \textbf{87.8}{\scriptsize$\,\pm\,$0.2} & \textbf{85.7}{\scriptsize$\,\pm\,$0.3} & \textbf{85.8}{\scriptsize$\,\pm\,$0.2} & \textbf{88.3}{\scriptsize$\,\pm\,$0.5} \\
\quad \supcon & 5 & 83.9{\scriptsize$\,\pm\,$0.3} & 82.4{\scriptsize$\,\pm\,$0.1} & 81.5{\scriptsize$\,\pm\,$0.3} & 82.5{\scriptsize$\,\pm\,$0.4} \\
\quad \union & 5 & 86.2{\scriptsize$\,\pm\,$0.4} & 84.3{\scriptsize$\,\pm\,$0.3} & 80.7{\scriptsize$\,\pm\,$0.6} & 81.6{\scriptsize$\,\pm\,$0.2} \\
\multicolumn{6}{l}{\emph{38,800 steps}} \\
\quad \simclrsub & 3 & 72.5{\scriptsize$\,\pm\,$0.1} & 67.9{\scriptsize$\,\pm\,$0.3} & 65.8{\scriptsize$\,\pm\,$0.2} & 79.7{\scriptsize$\,\pm\,$0.4} \\
\quad \simclr & 3 & \textbf{89.9}{\scriptsize$\,\pm\,$0.3} & \textbf{88.8}{\scriptsize$\,\pm\,$0.1} & \textbf{88.4}{\scriptsize$\,\pm\,$0.1} & \textbf{90.3}{\scriptsize$\,\pm\,$0.4} \\
\quad \supcon & 3 & 84.0{\scriptsize$\,\pm\,$0.2} & 82.4{\scriptsize$\,\pm\,$0.2} & 81.5{\scriptsize$\,\pm\,$0.4} & 82.4{\scriptsize$\,\pm\,$0.8} \\
\quad \union & 3 & 87.0{\scriptsize$\,\pm\,$0.2} & 85.3{\scriptsize$\,\pm\,$0.3} & 81.0{\scriptsize$\,\pm\,$0.4} & 81.5{\scriptsize$\,\pm\,$0.5} \\
\multicolumn{6}{l}{\emph{97,000 steps}} \\
\quad \simclrsub & 3 & 71.3{\scriptsize$\,\pm\,$0.3} & 66.1{\scriptsize$\,\pm\,$0.6} & 63.9{\scriptsize$\,\pm\,$1.8} & 80.5{\scriptsize$\,\pm\,$0.5} \\
\quad \simclr & 3 & \textbf{90.6}{\scriptsize$\,\pm\,$0.1} & \textbf{90.3}{\scriptsize$\,\pm\,$0.2} & \textbf{89.7}{\scriptsize$\,\pm\,$0.1} & \textbf{90.5}{\scriptsize$\,\pm\,$0.7} \\
\quad \supcon & 3 & 83.9{\scriptsize$\,\pm\,$0.2} & 82.0{\scriptsize$\,\pm\,$0.3} & 80.9{\scriptsize$\,\pm\,$0.3} & 82.2{\scriptsize$\,\pm\,$0.2} \\
\quad \union & 3 & 87.9{\scriptsize$\,\pm\,$0.2} & 86.7{\scriptsize$\,\pm\,$0.2} & 81.2{\scriptsize$\,\pm\,$0.2} & 82.5{\scriptsize$\,\pm\,$0.4} \\
\bottomrule
\end{tabular}

%% file: generated/tab_datasets.tex
\begin{tabular}{lrcccc}
\toprule
method & steps & seeds & LP-all & LP-budget & FT-budget \\
\midrule
\multicolumn{6}{l}{\emph{CIFAR-100, 10\% labels (5,000), ResNet-18}} \\
\quad \simclrsub & 9,700 & 3 & 44.5{\scriptsize$\,\pm\,$0.2} & 33.0{\scriptsize$\,\pm\,$0.1} & 42.6{\scriptsize$\,\pm\,$0.3} \\
\quad \simclr & 9,700 & 3 & 54.6{\scriptsize$\,\pm\,$0.4} & 43.5{\scriptsize$\,\pm\,$0.3} & \textbf{50.7}{\scriptsize$\,\pm\,$1.3} \\
\quad \supcon & 9,700 & 3 & 51.0{\scriptsize$\,\pm\,$0.7} & 41.8{\scriptsize$\,\pm\,$0.8} & 44.4{\scriptsize$\,\pm\,$0.6} \\
\quad \union & 9,700 & 3 & \textbf{56.1}{\scriptsize$\,\pm\,$0.7} & \textbf{44.9}{\scriptsize$\,\pm\,$0.2} & 47.7{\scriptsize$\,\pm\,$1.1} \\
\quad \simclr & 19,400 & 3 & \textbf{59.5}{\scriptsize$\,\pm\,$0.2} & \textbf{51.0}{\scriptsize$\,\pm\,$0.4} & \textbf{55.1}{\scriptsize$\,\pm\,$0.8} \\
\quad \supcon & 19,400 & 3 & 50.2{\scriptsize$\,\pm\,$0.2} & 40.3{\scriptsize$\,\pm\,$0.5} & 43.0{\scriptsize$\,\pm\,$0.7} \\
\quad \union & 19,400 & 3 & 57.5{\scriptsize$\,\pm\,$0.5} & 41.3{\scriptsize$\,\pm\,$0.5} & 43.7{\scriptsize$\,\pm\,$0.7} \\
\addlinespace
\multicolumn{6}{l}{\emph{STL-10, 5,000 labels + 100,000 unlabeled images, 96 px, ResNet-18}} \\
\quad \simclrsub & 20,500 & 3 & -- & 70.9{\scriptsize$\,\pm\,$0.4} & 82.3{\scriptsize$\,\pm\,$0.4} \\
\quad \simclr & 20,500 & 3 & -- & \textbf{84.4}{\scriptsize$\,\pm\,$0.7} & \textbf{89.4}{\scriptsize$\,\pm\,$0.4} \\
\quad \supcon & 20,500 & 3 & -- & 83.8{\scriptsize$\,\pm\,$0.2} & 84.1{\scriptsize$\,\pm\,$0.3} \\
\quad \union & 20,500 & 3 & -- & 83.7{\scriptsize$\,\pm\,$0.4} & 83.5{\scriptsize$\,\pm\,$0.4} \\
\quad \simclrsub & 41,000 & 3 & -- & 69.3{\scriptsize$\,\pm\,$0.4} & 82.6{\scriptsize$\,\pm\,$0.3} \\
\quad \simclr & 41,000 & 3 & -- & \textbf{86.9}{\scriptsize$\,\pm\,$1.1} & \textbf{90.8}{\scriptsize$\,\pm\,$0.2} \\
\quad \supcon & 41,000 & 3 & -- & 83.9{\scriptsize$\,\pm\,$0.6} & 84.5{\scriptsize$\,\pm\,$0.4} \\
\quad \union & 41,000 & 3 & -- & 84.3{\scriptsize$\,\pm\,$0.6} & 84.2{\scriptsize$\,\pm\,$0.4} \\
\addlinespace
\multicolumn{6}{l}{\emph{Tiny-ImageNet, 10\% labels (10,000), 64 px, ResNet-18}} \\
\quad \simclrsub & 19,500 & 3 & 24.4{\scriptsize$\,\pm\,$0.2} & 16.8{\scriptsize$\,\pm\,$0.4} & 26.7{\scriptsize$\,\pm\,$1.3} \\
\quad \simclr & 19,500 & 3 & 37.8{\scriptsize$\,\pm\,$0.4} & 28.5{\scriptsize$\,\pm\,$0.3} & \textbf{35.3}{\scriptsize$\,\pm\,$0.3} \\
\quad \supcon & 19,500 & 3 & 35.6{\scriptsize$\,\pm\,$0.2} & 26.6{\scriptsize$\,\pm\,$0.2} & 28.6{\scriptsize$\,\pm\,$1.0} \\
\quad \union & 19,500 & 3 & \textbf{40.2}{\scriptsize$\,\pm\,$0.2} & \textbf{28.9}{\scriptsize$\,\pm\,$0.3} & 33.6{\scriptsize$\,\pm\,$0.4} \\
\quad \simclrsub & 39,000 & 3 & 21.8{\scriptsize$\,\pm\,$0.1} & 14.2{\scriptsize$\,\pm\,$0.2} & 26.2{\scriptsize$\,\pm\,$0.5} \\
\quad \simclr & 39,000 & 3 & \textbf{42.1}{\scriptsize$\,\pm\,$0.2} & \textbf{33.2}{\scriptsize$\,\pm\,$0.4} & \textbf{37.3}{\scriptsize$\,\pm\,$0.2} \\
\quad \supcon & 39,000 & 3 & 35.3{\scriptsize$\,\pm\,$0.2} & 26.4{\scriptsize$\,\pm\,$0.4} & 28.4{\scriptsize$\,\pm\,$0.1} \\
\quad \union & 39,000 & 3 & 39.5{\scriptsize$\,\pm\,$0.2} & 21.5{\scriptsize$\,\pm\,$1.0} & 30.3{\scriptsize$\,\pm\,$0.9} \\
\addlinespace
\multicolumn{6}{l}{\emph{CIFAR-10, 10\% labels, ResNet-50}} \\
\quad \simclr & 9,700 & 1 & 85.8 & 82.6 & \textbf{85.6} \\
\quad \supcon & 9,700 & 1 & 86.4 & \textbf{82.9} & 83.6 \\
\quad \union & 9,700 & 1 & \textbf{87.2} & 81.2 & 82.4 \\
\quad \simclr & 19,400 & 3 & \textbf{90.0}{\scriptsize$\,\pm\,$0.1} & \textbf{87.8}{\scriptsize$\,\pm\,$0.1} & \textbf{89.4}{\scriptsize$\,\pm\,$0.3} \\
\quad \supcon & 19,400 & 3 & 85.7{\scriptsize$\,\pm\,$0.2} & 82.5{\scriptsize$\,\pm\,$0.2} & 83.2{\scriptsize$\,\pm\,$0.1} \\
\quad \union & 19,400 & 3 & 87.9{\scriptsize$\,\pm\,$0.1} & 79.4{\scriptsize$\,\pm\,$0.6} & 81.2{\scriptsize$\,\pm\,$0.5} \\
\bottomrule
\end{tabular}

%% file: sec_protocol.tex
\section{Results II: the protocol and the use of the labels change the comparison}
\label{sec:protocol}

The comparison of \cref{sec:results} used a probe that sees 50,000 labels. A practitioner with a 5,000-label
budget cannot run it. \Cref{tab:protocol} evaluates the same encoders at 19,400 steps with every protocol of
\cref{sec:protocols}, \cref{tab:reversal} compares the three main encoders at 9,700 and 19,400 steps with three
fine-tuning recipes, \cref{tab:heldout} repeats the label-using encoders with 1,000 labels held out of pretraining
to choose the recipe, and \cref{tab:main} gives \lpfive and \ftfive for the other budgets.

\begin{table}[t]
\centering
\small
\caption{One set of encoders, every protocol (CIFAR-10, 10\% labels, ResNet-18, 19,400 steps; test accuracy
in \%, mean $\pm$ standard deviation over seeds). The superscript is the rank of the encoder within the
column. \simclr{}$\to$\supcon is \simclr followed by 485 steps of \supcon on the 5,000 labels
(\cref{sec:where}). Fine-tuning recipes: ``default'' as in \cref{sec:protocols}; ``selected'' chosen on a split
of the 5,000 labels (for the label-using encoders, the recipe selected for \simclr; see the text); ``oracle'' the
best recipe of the grid on the test set of seed 0, evaluated on the other seeds (not a legitimate selection rule,
and not an upper bound on the other seeds either; widened grid of 120 recipes for \supcon and \union, 72 recipes
for the others).}
\label{tab:protocol}
\begin{adjustbox}{max width=\linewidth}
\input{generated/tab_protocol.tex}
\end{adjustbox}
\end{table}

\begin{table}[t]
\centering
\small
\caption{The three main encoders at two budgets under the oracle-label probe and the label-budget protocols
(CIFAR-10, 10\% labels, ResNet-18; test accuracy in \%, mean $\pm$ standard deviation over seeds; superscript:
rank within the budget and column). FT-5k recipes as in \cref{tab:protocol}. At 9,700 steps every encoder was searched on the same grid of 120
recipes, for the selected and for the oracle recipe (\cref{tab:ftsearch100}); at 19,400 steps the oracle grid has
120 recipes for \supcon and \union and 72 for \simclr, which can only favour the label-using encoders.}
\label{tab:reversal}
\begin{adjustbox}{max width=\linewidth}
\input{generated/tab_reversal.tex}
\end{adjustbox}
\end{table}

\paragraph{The oracle-label probe and fine-tuning disagree}
The clearest case is the pair \simclr and \union at 9,700 steps. The oracle-label probe puts \union ahead of
\simclr (\simclr $-$ \union: \R{cmp:simclr-union:lp50:e100:sdiff}\pt, \R{cmp:simclr-union:lp50:e100:ci}); fine-tuning
on the 5,000 labels with the default recipe puts it behind (\R{cmp:simclr-union:ft:e100:sdiff}\pt,
\R{cmp:simclr-union:ft:e100:ci}), and so does fine-tuning with the recipe a practitioner can select
(\R{cmp:simclr-union:fts:e100:sdiff}\pt, \R{cmp:simclr-union:fts:e100:ci}). Both fine-tuning results assume that all
5,000 labels went into pretraining; with 1,000 held out to choose the recipe, \union is still behind \simclr (below). \supcon lies between the two: it is
equivalent to \simclr under the oracle-label probe (TOST \R{cmp:simclr-supcon:lp50:e100:tost:expr}) and behind it
after fine-tuning (\R{cmp:simclr-supcon:ft:e100:sdiff}\pt, \R{cmp:simclr-supcon:ft:e100:ci}), and after fine-tuning
it is not separated from \union (\R{cmp:union-supcon:ft:e100:sdiff}\pt, \R{cmp:union-supcon:ft:e100:p:expr}). At
19,400 steps \simclr is first under every probe and fine-tuning recipe, and the advantage of \union over \supcon under the
oracle-label probe (\R{cmp:union-supcon:lp50:e200:sdiff}\pt, \R{cmp:union-supcon:lp50:e200:ci}) does not carry over
to the label budget: under \lpfive \union is \R{d:union-supcon:lp5:e200}\pt below \supcon, a difference that is
not significant after correction (\R{cmp:union-supcon:lp5:e200:p:expr}). The size of the advantage of \simclr over
\supcon also depends on the protocol: \R{cmp:simclr-supcon:lp50:e200:diff}\pt with \lpall,
\R{cmp:simclr-supcon:lp5:e200:diff}\pt with \lpfive and \R{cmp:simclr-supcon:ft:e200:diff}\pt with \ftfive.

A likely reason for the behaviour of \union lies in its loss. In \cref{eq:loss} an unlabeled image has no
positive except its own second view, so no term pulls it towards the images of its class, and its class
information can only come from features it happens to share with labeled images. The unlabeled images that
\union adds to \supcon can therefore improve what an oracle reads out of the features without improving what the
5,000 labels read out; the class tightness of \cref{sec:geometry} is consistent with this.

\paragraph{Why the probes disagree}
The label-budget protocols reuse the very labels that \supcon and \union were trained on. On their own 5,000
labeled images these encoders already separate the classes perfectly: the \lpfive probe reaches
\R{supcon_lab_f0.1_e200:lp5_train}\% training accuracy on them, against \R{simclr_all_e200:lp5_train}\% for
\simclr. A probe trained on images that the encoder has pulled into tight clusters is likely to learn a decision
rule that fits those images and transfers less well to new ones (\cref{sec:geometry}). The oracle-label probe
does not show this, because 45,000 of its 50,000 training images were not labeled during pretraining.

\paragraph{The fine-tuning recipe}
\label{sec:ftrobust}
There is a simple alternative explanation for the weak fine-tuning of the label-using encoders. Our default
recipe starts from the linear probe, which already fits the 5,000 labels perfectly; the cross-entropy
gradient is then close to zero and the encoder hardly moves. That would be a property of the recipe, not of
the encoder. We tested it with a grid of 72 recipes per encoder: head initialisation (linear probe or
random), learning rate (0.003, 0.01, 0.03, 0.1), number of passes (30, 60, 120) and a regulariser that keeps
the training loss above zero (none, label smoothing or mixup;
\citealp{szegedy2016rethinking,zhang2018mixup}). Because the best recipes of the label-using encoders lay at the largest learning rate
and number of passes, we widened their grid to learning rates up to 0.3 and up to 240 passes (120 recipes).

\emph{Selecting the recipe with the label budget.} We first selected the recipe with the 5,000 labels only:
4,000 for training and 1,000 for validation. For \simclr this works as intended. The validation accuracy
spreads over \R{ftgrid:simclr_all_e200:valrange}\pt across the grid, and the selected recipe (linear-probe head,
label smoothing) raises \ftfive from \R{simclr_all_e200:ftd}\% (default recipe on the same three seeds) to
\R{simclr_all_e200:ftt:pm}\%. For BYOL, the strongest label-free encoder under most protocols of
\cref{tab:protocol}, the selection matters more: it raises \ftfive from \R{byol_all_e200:ft:pm}\% to
\R{byol_all_e200:ftt:pm}\%. For \supcon and \union the selection fails: the 1,000 validation images were labeled
images during pretraining, the encoder has already separated them, and most recipes reach 100\% on them (the
best validation score is \R{ftgrid:supcon_lab_f0.1_e200:valmax}\% for \supcon and
\R{ftgrid:union_f0.1_e200:valmax}\% for \union). The validation score cannot rank the recipes, and the recipe it
returns is no better than the default (\R{supcon_lab_f0.1_e200:ftt}\% against \R{supcon_lab_f0.1_e200:ftd}\% for
\supcon). In \cref{tab:protocol,tab:reversal} the ``selected'' column therefore gives, for the label-using
encoders, the recipe selected for \simclr.

\emph{The best recipe of the grid.} To see how far the choice of recipe can move each encoder, we scored every
recipe on the test set of seed 0, took the best one for each encoder, and applied it to the other seeds
(``oracle'' column; \cref{tab:ftsearch}). This is not a legitimate selection rule, and because the recipe is
evaluated on seeds that did not choose it, it is not an upper bound either: on another seed a different recipe of
the grid can be better. At 19,400 steps the best recipe for \supcon (\R{ftx:fto:supcon_lab_f0.1_e200:recipe})
reaches \R{supcon_lab_f0.1_e200:fto:pm}\%, \R{d:fto-ft:supcon_lab_f0.1_e200}\pt above the default; for \union the
best recipe (\R{ftx:fto:union_f0.1_e200:recipe}) reaches \R{union_f0.1_e200:fto:pm}\%, and for \simclr
(\R{ftgrid:simclr_all_e200:recipe}) \R{simclr_all_e200:fto:pm}\%. Widening the grid barely matters: on seed 0 the
best of the 48 recipes outside the 72-recipe grid differs from the best inside it by \R{ftx:fto:supcon_lab_f0.1_e200:gain}\pt for
\supcon and \R{ftx:fto:union_f0.1_e200:gain}\pt for \union. A learning rate of 0.3 is worse than 0.1 for both, and
240 passes add at most a few tenths of a point to 120, so the accuracy has saturated in both directions, although
the best recipes use the largest number of passes. The concern is therefore partly justified: starting from the linear probe
without regularisation under-uses the label-using encoders, and about half of their fine-tuning deficit is the
recipe. With the best recipe for each encoder, the advantage of \simclr over \supcon shrinks from
\R{cmp:simclr-supcon:ft:e200:diff}\pt to \R{cmp:simclr-supcon:fto:e200:diff}\pt (\R{cmp:simclr-supcon:fto:e200:ci}),
and over \union to \R{cmp:simclr-union:fto:e200:diff}\pt (\R{cmp:simclr-union:fto:e200:ci}); it does not close.
The recipes that rescue \supcon and \union use a ten times larger learning rate than the one that suits
\simclr, together with mixup or label smoothing, and the recipe selected for \simclr does nothing for them
(\R{supcon_lab_f0.1_e200:ftx:pm}\% and \R{union_f0.1_e200:ftx:pm}\%).

At 9,700 steps every encoder was searched on the same grid of 120 recipes, both with the label budget and on the
test set (\cref{tab:ftsearch100}). The label-budget selection works for \simclr at this budget as well: the
validation accuracy spreads over \R{ftgrid:simclr_all_e100:valrange}\pt across the grid, and the selected recipe
(\R{ftx:ftt:simclr_all_e100:recipe}) raises \ftfive from \R{simclr_all_e100:ft:pm}\% with the default recipe to
\R{simclr_all_e100:fts:pm}\%, level with its oracle recipe (\R{ftgrid:simclr_all_e100:recipe},
\R{simclr_all_e100:fto:pm}\%). With the best recipe of the grid for each encoder, \supcon reaches
\R{supcon_lab_f0.1_e100:fto:pm}\% and \union \R{union_f0.1_e100:fto:pm}\% (\cref{tab:reversal}); \simclr is ahead
of \union (\R{cmp:simclr-union:fto:e100:sdiff}\pt, \R{cmp:simclr-union:fto:e100:ci},
\R{cmp:simclr-union:fto:e100:p:expr} after correction) and ahead of \supcon by a margin that is neither significant
after correction nor shown to lie within the $\pm1$-point equivalence margin (\R{cmp:simclr-supcon:fto:e100:sdiff}\pt,
\R{cmp:simclr-supcon:fto:e100:ci}, \R{cmp:simclr-supcon:fto:e100:p:expr}; TOST
\R{cmp:simclr-supcon:fto:e100:tost:expr}). For both label-using encoders the full grid found the recipe that the
earlier search of 36 recipes around their best recipes at 19,400 steps had found; rerunning that recipe on the same
four seeds changed single runs by up to \R{rerun:supcon_lab_f0.1_e100:maxdiff}\pt and the mean of \supcon by
\R{rerun:supcon_lab_f0.1_e100:meandiff}\pt, which gives a sense of the run-to-run variation of fine-tuning. With the
recipe a practitioner can select, \simclr is ahead of both (\R{cmp:simclr-supcon:fts:e100:sdiff}\pt,
\R{cmp:simclr-supcon:fts:e100:ci}; \R{cmp:simclr-union:fts:e100:sdiff}\pt, \R{cmp:simclr-union:fts:e100:ci}). The
oracle-label probe therefore overstates both label-using encoders at this budget: it puts \union
\R{cmp:simclr-union:lp50:e100:diff}\pt ahead of \simclr and \supcon level with it, whereas with the 5,000 labels
\simclr is ahead of \union under every fine-tuning recipe (by \R{cmp:simclr-union:fto:e100:diff}\pt with the oracle
recipe and \R{cmp:simclr-union:ft:e100:diff}\pt with the default) and not behind \supcon under any.

\paragraph{Holding out labels for selection}
The failure of the label-budget selection is a property of how the labels were spent, and a practitioner can
avoid it by holding out some labels before pretraining. We pretrained \supcon and \union for 9,700 and for 19,400
steps with 4,000 of the 5,000 labels in the loss and used the other 1,000, which the encoder saw at most as unlabeled
images, to choose the fine-tuning recipe (on the widened grid of 120 recipes, on seed 0, applied to the other seeds as
for the selected recipe of \simclr) and the regularisation strength of \lpfive; the final probe and fine-tuning
use all 5,000 labels (\cref{tab:heldout}, three seeds). The held-out
images behave like unseen images (at 19,400 steps CDNV \R{hold:hold_supcon_f0.1_e200:cdnv_heldout} for \supcon, against
\R{hold:hold_supcon_f0.1_e200:cdnv_fit} on the 4,000 labels in the loss and \R{hold:hold_supcon_f0.1_e200:cdnv_test}
on test images), so the validation score is informative again: it ranges up to
\R{hold:hold_supcon_f0.1_e200:valmax}\% for \supcon and \R{hold:hold_union_f0.1_e200:valmax}\% for \union, instead of
100\%.

At 9,700 steps, where every encoder was searched on the same 120-recipe grid, the recipe chosen on the held-out
labels gives \supcon \R{hold_supcon_f0.1_e100:ftt:pm}\% and \union \R{hold_union_f0.1_e100:ftt:pm}\% after fine-tuning,
against \R{simclr_all_e100:fts:pm}\% for \simclr with its own label-budget selection. \supcon is then equivalent to
\simclr (\simclr $-$ \supcon \R{cmp:simclr-holdsupcon:ftt:e100:sdiff}\pt, \R{cmp:simclr-holdsupcon:ftt:e100:ci}, TOST
\R{cmp:simclr-holdsupcon:ftt:e100:tost:expr}) and \union is behind (\R{cmp:simclr-holdunion:ftt:e100:sdiff}\pt,
\R{cmp:simclr-holdunion:ftt:e100:ci}, \R{cmp:simclr-holdunion:ftt:e100:p:expr} after correction). Holding out labels
thus removes most of the fine-tuning deficit of \supcon (\R{cmp:simclr-supcon:fts:e100:diff}\pt with all labels in the
loss and the recipe of \simclr), but it does not reverse the comparison. The recipe chosen on the held-out labels is
close to the best recipe of the grid for these encoders: their own oracle recipes reach
\R{hold_supcon_f0.1_e100:fto:pm}\% and \R{hold_union_f0.1_e100:fto:pm}\% on seeds 1--2 (\cref{tab:heldout}), and
against the oracle recipe of \simclr they are \R{cmp:simclr-holdsupcon:fto:e100:diff}\pt
(\R{cmp:simclr-holdsupcon:fto:e100:ci}, \R{cmp:simclr-holdsupcon:fto:e100:p:expr}) and
\R{cmp:simclr-holdunion:fto:e100:diff}\pt (\R{cmp:simclr-holdunion:fto:e100:ci},
\R{cmp:simclr-holdunion:fto:e100:p:expr}) behind. At 19,400
steps holding out labels does not close the gap either: \supcon reaches
\R{hold_supcon_f0.1_e200:ftt:pm}\% and \union \R{hold_union_f0.1_e200:ftt:pm}\%, against \R{simclr_all_e200:fts:pm}\% for
\simclr (\simclr $-$ \supcon \R{cmp:simclr-holdsupcon:ftt:sdiff}\pt, \R{cmp:simclr-holdsupcon:ftt:ci}; \simclr $-$ \union
\R{cmp:simclr-holdunion:ftt:sdiff}\pt, \R{cmp:simclr-holdunion:ftt:ci}). This is the speed-versus-end-point pattern of
\cref{sec:main} once more: \supcon reaches its plateau early, and by 19,400 steps \simclr has moved past it by more than
recipe selection can recover. Under \lpfive, with the regularisation chosen on the held-out labels, \simclr stays ahead of
\supcon at both budgets (\R{cmp:simclr-holdsupcon:lp5ho:e100:diff}\pt at 9,700 steps,
\R{cmp:simclr-holdsupcon:lp5ho:diff}\pt at 19,400) and ahead of \union at 19,400 steps
(\R{cmp:simclr-holdunion:lp5ho:diff}\pt); at 9,700 steps its lead over \union
(\R{cmp:simclr-holdunion:lp5ho:e100:diff}\pt, \R{cmp:simclr-holdunion:lp5ho:e100:ci}) is not significant after
correction. At 19,400 steps
\union with all 5,000 labels in the loss, whose probe regularisation was chosen on labels it had seen, reaches
\R{s3:union_f0.1_e200:lp5}\% on the same seeds; the difference from the held-out arm (\R{d:union-hold:lp5}\pt) is below
one point and within the spread of three seeds, so we cannot tell whether part of its \lpfive penalty came from how
the regularisation was chosen. Holding out labels costs a fifth of the labels in the loss (at 19,400 steps \lpall falls
from \R{s3:supcon_lab_f0.1_e200:lp50}\% to \R{s3:hold_supcon_f0.1_e200:lp50}\% for \supcon on the same seeds).

\begin{table}[t]
\centering
\small
\caption{Holding out labels for selection (CIFAR-10, ResNet-18, 9,700 and 19,400 steps; test accuracy in \%, mean $\pm$
standard deviation over the three common seeds 0--2, or seeds 1--2 for ``FT-5k (oracle)''; the \simclr comparisons
against the held-out arms in \cref{tab:stats} use all five \simclr seeds where available: 5/3 at 9,700 steps and for
\lpfive at 19,400 steps, and 4/2 for the 9,700-step oracle). In the rows marked ``1,000 held out'', 4,000 labels enter
the pretraining loss and the other 1,000 are used to choose the regularisation of \lpfive and the fine-tuning recipe
(widened grid, 120 recipes); the final probe and fine-tuning use all 5,000 labels. For \simclr, which uses no labels,
the probe and the recipe are chosen on a split of the 5,000 labels (from the 120-recipe grid at 9,700 steps, and from
the 72-recipe grid at 19,400 steps, where the asymmetry can only favour the label-using encoders). In the rows with all
5,000 labels in the loss, the selected recipe is the one selected for \simclr, because a selection on 1,000 of their
own labels fails: the encoder has already separated them (``best validation score'' 100\%; not run at 9,700 steps).
``FT-5k (oracle)'': the best recipe of the grid on the test set of seed 0, applied to seeds 1--2 (120 recipes, except
72 for \simclr at 19,400 steps; for the held-out arms, run at 9,700 steps only). ``Best validation score'': the
highest accuracy on the 1,000 validation labels over the recipe grid (seed 0).}
\label{tab:heldout}
\begin{adjustbox}{max width=\linewidth}
\input{generated/tab_heldout.tex}
\end{adjustbox}
\end{table}

\paragraph{Semi-supervised fine-tuning}
When unlabeled images are available, a practitioner would follow pretraining with semi-supervised training
\citep{chen2020simclrv2}. We therefore started FixMatch from each encoder, with the same FixMatch budget as
from scratch. The encoders end close together: \R{simclr_all_e200:fm:pm}\% from \simclr,
\R{supcon_lab_f0.1_e200:fm:pm}\% from \supcon and \R{union_f0.1_e200:fm:pm}\% from \union. The order is the
same as under \ftfive, but the differences shrink to \R{cmp:simclr-supcon:fm:e200:diff}\pt
(\R{cmp:simclr-supcon:fm:e200:ci}) and \R{cmp:simclr-union:fm:e200:diff}\pt (\R{cmp:simclr-union:fm:e200:ci});
both lie inside the $\pm1$-point equivalence margin (TOST \R{cmp:simclr-supcon:fm:e200:tost:expr} and
\R{cmp:simclr-union:fm:e200:tost:expr}). Pseudo-labeling the 45,000 unlabeled images likely recovers most of
what the label-using encoders did not learn about them. The cost of putting the labels inside the loss is
therefore large when the same 5,000 labels are reused in a supervised way with a recipe a practitioner can
select, and small when the unlabeled images are revisited after pretraining.

\paragraph{What we take from this}
A statement such as ``method A learns better representations than method B with 10\% labels'' needs the
protocol attached. In our experiments the oracle-label probe is the protocol most favourable to the
label-using methods. Measured as the change of their gap to \simclr between \lpall and fine-tuning, it
overstates \union by \R{ov:union:e100:fto}\pt (9,700 steps) and \R{ov:union:e200:fto}\pt (19,400 steps) even against
the best recipe of the grid, and by \R{ov:union:e100:fts}--\R{ov:union:e100:ft}\pt (9,700 steps) and
\R{ov:union:e200:ft}--\R{ov:union:e200:fts}\pt (19,400 steps) against the default and the selectable recipe; for
\supcon the overstatement is \R{ov:supcon:e100:fts}--\R{ov:supcon:e100:ft}\pt (9,700 steps) and
\R{ov:supcon:e200:ft}--\R{ov:supcon:e200:fts}\pt (19,400 steps) against these recipes, \R{ov:supcon:e100:fto}\pt against
the best recipe at 9,700 steps, and none against the best recipe at 19,400 steps
(\R{ov:supcon:e200:fto}\pt). We recommend
reporting at least one label-budget protocol next to the oracle-label probe whenever the pretraining method
itself uses labels, saying which one is meant and how its hyper-parameters were chosen: in our experiments the
gap between encoders is largest with \lpfive and \ftfive with a selectable recipe and smallest with the oracle
recipe and with FixMatch-init. How the labels are split matters too: when a label-using
method keeps some labels out of the loss to choose its recipe, its fine-tuning result can change by about a point
(at 9,700 steps, on the same three seeds, \supcon fine-tunes to \R{s3:supcon_lab_f0.1_e100:ftx}\% with all labels
in the loss and the recipe of \simclr and to \R{s3:hold_supcon_f0.1_e100:ftt}\% with 1,000 held out, against
\R{s3:simclr_all_e100:fts}\% for \simclr), so the split of the labels belongs to the protocol, and the split decides whether \supcon looks level with \simclr or behind it.

%% file: generated/tab_protocol.tex
\begin{tabular}{lccccccc}
\toprule
 & \multicolumn{2}{c}{oracle labels} & \multicolumn{5}{c}{label budget (5,000 labels)} \\
\cmidrule(lr){2-3}\cmidrule(lr){4-8}
 & & & & \multicolumn{3}{c}{FT-5k, by recipe} & \\
\cmidrule(lr){5-7}
encoder & LP-50k & $k$NN-50k & LP-5k & default & selected & oracle & FixMatch-init \\
\midrule
\simclr & 87.8{\scriptsize$\,\pm\,$0.2}\,\textsuperscript{(3)} & 85.7{\scriptsize$\,\pm\,$0.3}\,\textsuperscript{(3)} & 85.8{\scriptsize$\,\pm\,$0.2}\,\textsuperscript{(3)} & 88.3{\scriptsize$\,\pm\,$0.5}\,\textsuperscript{(1)} & 89.4{\scriptsize$\,\pm\,$0.1}\,\textsuperscript{(2)} & 89.7{\scriptsize$\,\pm\,$0.2}\,\textsuperscript{(3)} & 94.3{\scriptsize$\,\pm\,$0.1}\,\textsuperscript{(1)} \\
BYOL & 90.7{\scriptsize$\,\pm\,$0.3}\,\textsuperscript{(1)} & 88.9{\scriptsize$\,\pm\,$0.3}\,\textsuperscript{(1)} & 88.8{\scriptsize$\,\pm\,$0.4}\,\textsuperscript{(1)} & 86.7{\scriptsize$\,\pm\,$0.3}\,\textsuperscript{(3)} & 91.3{\scriptsize$\,\pm\,$0.2}\,\textsuperscript{(1)} & 91.1{\scriptsize$\,\pm\,$0.0}\,\textsuperscript{(1)} & 92.3{\scriptsize$\,\pm\,$0.2}\,\textsuperscript{(4)} \\
\simclrsub & 73.7{\scriptsize$\,\pm\,$0.2}\,\textsuperscript{(6)} & 71.2{\scriptsize$\,\pm\,$0.3}\,\textsuperscript{(6)} & 69.2{\scriptsize$\,\pm\,$0.9}\,\textsuperscript{(6)} & 79.3{\scriptsize$\,\pm\,$0.3}\,\textsuperscript{(6)} & -- & -- & -- \\
\supcon & 83.9{\scriptsize$\,\pm\,$0.3}\,\textsuperscript{(5)} & 82.4{\scriptsize$\,\pm\,$0.1}\,\textsuperscript{(5)} & 81.5{\scriptsize$\,\pm\,$0.3}\,\textsuperscript{(4)} & 82.5{\scriptsize$\,\pm\,$0.4}\,\textsuperscript{(4)} & 82.6{\scriptsize$\,\pm\,$0.1}\,\textsuperscript{(4)} & 87.1{\scriptsize$\,\pm\,$0.4}\,\textsuperscript{(4)} & 93.9{\scriptsize$\,\pm\,$0.2}\,\textsuperscript{(2)} \\
\union & 86.2{\scriptsize$\,\pm\,$0.4}\,\textsuperscript{(4)} & 84.3{\scriptsize$\,\pm\,$0.3}\,\textsuperscript{(4)} & 80.7{\scriptsize$\,\pm\,$0.6}\,\textsuperscript{(5)} & 81.6{\scriptsize$\,\pm\,$0.2}\,\textsuperscript{(5)} & 82.1{\scriptsize$\,\pm\,$0.2}\,\textsuperscript{(5)} & 86.5{\scriptsize$\,\pm\,$0.3}\,\textsuperscript{(5)} & 93.5{\scriptsize$\,\pm\,$0.1}\,\textsuperscript{(3)} \\
\simclr{}$\to$\supcon & 89.0{\scriptsize$\,\pm\,$0.2}\,\textsuperscript{(2)} & 88.2{\scriptsize$\,\pm\,$0.0}\,\textsuperscript{(2)} & 87.7{\scriptsize$\,\pm\,$0.3}\,\textsuperscript{(2)} & 88.0{\scriptsize$\,\pm\,$0.2}\,\textsuperscript{(2)} & 89.0{\scriptsize$\,\pm\,$0.3}\,\textsuperscript{(3)} & 89.7{\scriptsize$\,\pm\,$0.1}\,\textsuperscript{(2)} & -- \\
\bottomrule
\end{tabular}

%% file: generated/tab_reversal.tex
\begin{tabular}{lccccc}
\toprule
 & oracle labels & \multicolumn{4}{c}{label budget (5,000 labels)} \\
\cmidrule(lr){2-2}\cmidrule(lr){3-6}
 & & & \multicolumn{3}{c}{FT-5k, by recipe} \\
\cmidrule(lr){4-6}
encoder & LP-50k & LP-5k & default & selected & oracle \\
\midrule
\multicolumn{6}{l}{\emph{9,700 steps}} \\
\quad \simclr & 83.7{\scriptsize$\,\pm\,$0.2}\,\textsuperscript{(3)} & 81.3{\scriptsize$\,\pm\,$0.2}\,\textsuperscript{(2)} & 85.7{\scriptsize$\,\pm\,$0.3}\,\textsuperscript{(1)} & 87.5{\scriptsize$\,\pm\,$0.1}\,\textsuperscript{(1)} & 87.4{\scriptsize$\,\pm\,$0.4}\,\textsuperscript{(1)} \\
\quad \supcon & 84.1{\scriptsize$\,\pm\,$0.3}\,\textsuperscript{(2)} & 81.5{\scriptsize$\,\pm\,$0.5}\,\textsuperscript{(1)} & 82.4{\scriptsize$\,\pm\,$0.2}\,\textsuperscript{(2)} & 86.0{\scriptsize$\,\pm\,$0.3}\,\textsuperscript{(2)} & 86.8{\scriptsize$\,\pm\,$0.2}\,\textsuperscript{(2)} \\
\quad \union & 85.6{\scriptsize$\,\pm\,$0.1}\,\textsuperscript{(1)} & 80.9{\scriptsize$\,\pm\,$0.5}\,\textsuperscript{(3)} & 81.9{\scriptsize$\,\pm\,$0.3}\,\textsuperscript{(3)} & 85.7{\scriptsize$\,\pm\,$0.2}\,\textsuperscript{(3)} & 86.6{\scriptsize$\,\pm\,$0.2}\,\textsuperscript{(3)} \\
\multicolumn{6}{l}{\emph{19,400 steps}} \\
\quad \simclr & 87.8{\scriptsize$\,\pm\,$0.2}\,\textsuperscript{(1)} & 85.8{\scriptsize$\,\pm\,$0.2}\,\textsuperscript{(1)} & 88.3{\scriptsize$\,\pm\,$0.5}\,\textsuperscript{(1)} & 89.4{\scriptsize$\,\pm\,$0.1}\,\textsuperscript{(1)} & 89.7{\scriptsize$\,\pm\,$0.2}\,\textsuperscript{(1)} \\
\quad \supcon & 83.9{\scriptsize$\,\pm\,$0.3}\,\textsuperscript{(3)} & 81.5{\scriptsize$\,\pm\,$0.3}\,\textsuperscript{(2)} & 82.5{\scriptsize$\,\pm\,$0.4}\,\textsuperscript{(2)} & 82.6{\scriptsize$\,\pm\,$0.1}\,\textsuperscript{(2)} & 87.1{\scriptsize$\,\pm\,$0.4}\,\textsuperscript{(2)} \\
\quad \union & 86.2{\scriptsize$\,\pm\,$0.4}\,\textsuperscript{(2)} & 80.7{\scriptsize$\,\pm\,$0.6}\,\textsuperscript{(3)} & 81.6{\scriptsize$\,\pm\,$0.2}\,\textsuperscript{(3)} & 82.1{\scriptsize$\,\pm\,$0.2}\,\textsuperscript{(3)} & 86.5{\scriptsize$\,\pm\,$0.3}\,\textsuperscript{(3)} \\
\bottomrule
\end{tabular}

%% file: generated/tab_heldout.tex
\begin{tabular}{llcccccc}
\toprule
 & & oracle labels & \multicolumn{4}{c}{label budget (5,000 labels)} & \\
\cmidrule(lr){3-3}\cmidrule(lr){4-7}
encoder & labels in the loss & LP-50k & LP-5k & FT-5k (default) & FT-5k (selected) & FT-5k (oracle) & best validation score \\
\midrule
\multicolumn{8}{l}{\emph{9,700 steps}} \\
\quad \simclr & none & 83.8{\scriptsize$\,\pm\,$0.1} & 81.4{\scriptsize$\,\pm\,$0.1} & 85.9{\scriptsize$\,\pm\,$0.4} & 87.5{\scriptsize$\,\pm\,$0.1} & 87.3{\scriptsize$\,\pm\,$0.5} & 86.4 \\
\quad \supcon & all 5,000 & 83.9{\scriptsize$\,\pm\,$0.1} & 81.2{\scriptsize$\,\pm\,$0.3} & 82.3{\scriptsize$\,\pm\,$0.1} & 86.0{\scriptsize$\,\pm\,$0.4} & 86.7{\scriptsize$\,\pm\,$0.0} & -- \\
\quad \supcon & 4,000 (1,000 held out) & 82.6{\scriptsize$\,\pm\,$0.6} & 78.0{\scriptsize$\,\pm\,$0.2} & 82.6{\scriptsize$\,\pm\,$0.2} & 87.0{\scriptsize$\,\pm\,$0.3} & 86.8{\scriptsize$\,\pm\,$0.2} & 84.7 \\
\quad \union & all 5,000 & 85.6{\scriptsize$\,\pm\,$0.2} & 81.1{\scriptsize$\,\pm\,$0.5} & 81.9{\scriptsize$\,\pm\,$0.4} & 85.8{\scriptsize$\,\pm\,$0.1} & 86.6{\scriptsize$\,\pm\,$0.3} & -- \\
\quad \union & 4,000 (1,000 held out) & 84.5{\scriptsize$\,\pm\,$0.4} & 79.9{\scriptsize$\,\pm\,$1.4} & 82.9{\scriptsize$\,\pm\,$0.5} & 86.2{\scriptsize$\,\pm\,$0.1} & 86.2{\scriptsize$\,\pm\,$0.1} & 85.2 \\
\multicolumn{8}{l}{\emph{19,400 steps}} \\
\quad \simclr & none & 87.8{\scriptsize$\,\pm\,$0.2} & 85.8{\scriptsize$\,\pm\,$0.2} & 88.8{\scriptsize$\,\pm\,$0.4} & 89.4{\scriptsize$\,\pm\,$0.1} & 89.7{\scriptsize$\,\pm\,$0.2} & 89.6 \\
\quad \supcon & all 5,000 & 84.0{\scriptsize$\,\pm\,$0.3} & 81.6{\scriptsize$\,\pm\,$0.2} & 82.2{\scriptsize$\,\pm\,$0.2} & 82.6{\scriptsize$\,\pm\,$0.1} & 87.1{\scriptsize$\,\pm\,$0.4} & 100.0 \\
\quad \supcon & 4,000 (1,000 held out) & 82.7{\scriptsize$\,\pm\,$0.3} & 79.3{\scriptsize$\,\pm\,$1.1} & 82.6{\scriptsize$\,\pm\,$0.2} & 87.1{\scriptsize$\,\pm\,$0.3} & -- & 85.7 \\
\quad \union & all 5,000 & 86.3{\scriptsize$\,\pm\,$0.5} & 81.1{\scriptsize$\,\pm\,$0.3} & 81.7{\scriptsize$\,\pm\,$0.3} & 82.1{\scriptsize$\,\pm\,$0.2} & 86.5{\scriptsize$\,\pm\,$0.3} & 100.0 \\
\quad \union & 4,000 (1,000 held out) & 85.7{\scriptsize$\,\pm\,$0.0} & 82.0{\scriptsize$\,\pm\,$1.4} & 84.7{\scriptsize$\,\pm\,$0.1} & 85.6{\scriptsize$\,\pm\,$0.2} & -- & 85.4 \\
\bottomrule
\end{tabular}

%% file: sec_where.tex
\section{Results III: where the labels should go}
\label{sec:where}

\Cref{tab:where} puts every way of using 5,000 labels that we tested on one scale: the test accuracy of the
final classifier, with only those labels.

\begin{table}[t]
\centering
\small
\caption{Where the labels enter (CIFAR-10, 5,000 labels, ResNet-18). Test accuracy (\%) of the final
classifier, mean $\pm$ standard deviation over seeds. Pretraining is 19,400 steps where it applies.
FixMatch and MixMatch from scratch process as many views as a 9,700-step contrastive run, or three times as
many where stated; FixMatch after pretraining adds the same amount to the 19,400 pretraining steps.}
\label{tab:where}
\begin{adjustbox}{max width=\linewidth}
\input{generated/tab_where.tex}
\end{adjustbox}
\end{table}

\paragraph{Labels inside the loss from the first step}
\supcon followed by fine-tuning reaches \R{supcon_lab_f0.1_e200:ft:pm}\%, and \union
\R{union_f0.1_e200:ft:pm}\%. Plain cross-entropy training on the same 5,000 images for the same 19,400
steps reaches \R{ce_f0.1_e200:clf:pm}\%. With the default fine-tuning recipe, contrastive pretraining with
the labels is therefore no better than not pretraining at all
(\R{cmp:supconft-ce:e200:sdiff}\pt, \R{cmp:supconft-ce:e200:ci}). This is expected for \supcon: it sees the
same 5,000 images and labels as cross-entropy, so it can change how this information is used but cannot add
to it.

\paragraph{Labels after label-free pretraining}
\simclr followed by fine-tuning reaches \R{simclr_all_e200:ft:pm}\%, \R{cmp:simclrft-ce:e200:diff}\pt above
cross-entropy on the 5,000 labels. Two further arms keep the labels until after pretraining.

\emph{\simclr, then \supcon.} We continue the \simclr encoder with \supcon on the 5,000 labeled images, with
a small learning rate (0.02) and for a short time. Five passes of the full-data schedule (485 steps) raise
\lpfive from \R{simclr_all_e200:lp5}\% to \R{twostage_simclr200_supcon5:lp5:pm}\%
(\R{cmp:twostage-simclr:lp5:e200:ci}) and \lpall from \R{simclr_all_e200:lp50}\% to
\R{twostage_simclr200_supcon5:lp50}\%. Longer second stages are worse (\R{twostage_simclr200_supcon25:lp5}\%
\lpfive after 2,425 steps), and with the first-stage learning rate of 0.25 the benefit of pretraining is
largely lost. These settings were chosen by comparing test accuracies. The same choice made on the validation
split of \ref{app:pilot} (one seed; \cref{tab:valstage}) confirms the length: 485 steps are better than
2,425 and 9,700 at every learning rate. It prefers a learning rate of 0.005 to 0.02, by
\R{d:valstage:lr}\pt of \lpfive on the validation images; on the test set the stage with 0.005 reaches
\R{twostage_simclr200_supcon5_lr0.005:lp5:pm}\% \lpfive (three seeds), against
\R{twostage_simclr200_supcon5:lp5:pm}\% with 0.02, so the choice does not affect our conclusions; we report the
stage with 0.02 throughout. The second stage optimises only the 5,000 labeled images, so the longer or
stronger it is, the more it overwrites features learned from the other 45,000, which no term of its loss
maintains. The
labels thus help inside a contrastive loss when they arrive late and briefly; the same
loss applied from the first step ends \R{d:twostage-supcon:lp5}\pt lower. The short stage helps the linear
probe but not fine-tuning: fine-tuning after it gives \R{twostage_simclr200_supcon5:ft:pm}\% with the default
recipe and \R{twostage_simclr200_supcon5:fto:pm}\% with the best one, no better than fine-tuning \simclr
directly (\R{simclr_all_e200:ft:pm}\% and \R{simclr_all_e200:fto:pm}\%). Fine-tuning uses the same 5,000
labels to adapt the whole network, so it produces on its own the class structure that the \supcon stage
provides; the two steps use the same information twice.

\emph{\simclr, then fine-tuning, then self-distillation.} In the style of SimCLR~v2 \citep{chen2020simclrv2},
the fine-tuned network labels all 50,000 training images with class probabilities and a student, started
from the same \simclr encoder, is trained to match them. This reaches \R{simclr_all_e200:dist:pm}\%,
\R{d:dist-ft:simclr}\pt above the teacher's fine-tuning alone, at the cost of another 9,700 steps over all
images.

\paragraph{Labels in a semi-supervised objective}
FixMatch and MixMatch trained from scratch reach \R{fixmatch_f0.1:clf:pm}\% and
\R{mixmatch_f0.1:clf:pm}\% with the compute of a 9,700-step contrastive run. They use the labels from the
first step and still beat every pretrain-then-fine-tune pipeline in the table, including \simclr with
twice the pretraining budget. Pretraining does help FixMatch when its cost is not counted: started from the
\simclr encoder, FixMatch reaches \R{simclr_all_e200:fm:pm}\%, \R{d:fm-scratch:simclr}\pt above FixMatch from
scratch with the same FixMatch budget. At equal \emph{total} compute the picture changes. 19,400 pretraining
steps followed by FixMatch process three times the views of the reference budget (\cref{tab:compute}), and
FixMatch from scratch with three times its budget reaches \R{fixmatch_b3_f0.1:clf:pm}\%, which matches \simclr
followed by FixMatch: the difference is \R{cmp:fmb3-fmsimclr:sdiff}\pt (\R{cmp:fmb3-fmsimclr:ci},
\R{cmp:fmb3-fmsimclr:p:expr} after correction), and the equivalence test accepts a margin of $\pm1$ point
(\R{cmp:fmb3-fmsimclr:tost:expr}). A short
\supcon stage between \simclr and FixMatch gives \R{twostage_simclr200_supcon25:fm:pm}\%, and BYOL as the
starting point gives \R{byol_all_e200:fm:pm}\%, so no pretrained encoder we tested beats FixMatch from
scratch at the same total compute. The \supcon stage likely adds nothing because FixMatch's pseudo-labels
already impose class structure on all images. BYOL is the strongest label-free encoder under most protocols of
\cref{tab:protocol} but the weakest start for FixMatch, and we did not test why. One possibility is the learning
rate: its best fine-tuning recipe uses 0.003 (\cref{tab:ftsearch}), whereas FixMatch uses 0.03, a value that
suits the other encoders but may not suit it. That pretraining brings no gain at equal total compute is most likely because
FixMatch optimises the classification of all 50,000 images directly; given enough steps it learns the
features that pretraining would supply, whereas pretraining spends two thirds of the budget on an objective
that is only indirectly related to the task.

\paragraph{Summary}
The answer to the question in the title is: not inside a contrastive loss from the first step. Within the pipelines that end with supervised
fine-tuning, at the 19,400 pretraining steps of this section, the labels are better kept out of the contrastive loss
until a label-free encoder exists (with shorter pretraining, \cref{sec:protocol} shows that holding some labels out of
the loss to choose the recipe brings \supcon level with \simclr, not ahead); a
short \supcon stage is the best way to put them into a contrastive loss, but it helps only a frozen encoder
with a linear head. When semi-supervised training
follows, the choice of encoder matters by less than a point. Overall, the best place for scarce labels in
our experiments is not a contrastive loss at all but a pseudo-labeling objective: FixMatch is the strongest
method at every budget we ran, and at equal total compute it does as well from scratch as after contrastive
pretraining. This is consistent with the semi-supervised
literature \citep{sohn2020fixmatch,li2021comatch,zheng2022simmatch,wang2022usb}, and it bounds the claim of
this paper: we compare ways of using labels around contrastive pretraining, and we do not claim that
contrastive pretraining is the best use of a label budget.

%% file: generated/tab_where.tex
\begin{tabular}{llcc}
\toprule
pipeline & where the labels enter & seeds & test accuracy \\
\midrule
\multicolumn{4}{l}{\emph{labels inside the contrastive loss from the first step}} \\
\quad \supcon, then FT-5k & inside the loss & 5 & 82.5{\scriptsize$\,\pm\,$0.4} \\
\quad \supcon, then FT-5k (oracle recipe) & inside the loss & 2 & 87.1{\scriptsize$\,\pm\,$0.4} \\
\quad \union, then FT-5k & inside the loss & 5 & 81.6{\scriptsize$\,\pm\,$0.2} \\
\quad \union, then FT-5k (oracle recipe) & inside the loss & 2 & 86.5{\scriptsize$\,\pm\,$0.3} \\
\multicolumn{4}{l}{\emph{labels after label-free pretraining}} \\
\quad \simclr, then LP-5k & after & 5 & 85.8{\scriptsize$\,\pm\,$0.2} \\
\quad \simclr, then FT-5k & after & 5 & 88.3{\scriptsize$\,\pm\,$0.5} \\
\quad \simclr, then FT-5k (selected recipe) & after & 3 & 89.4{\scriptsize$\,\pm\,$0.1} \\
\quad \simclr, then FT-5k (oracle recipe) & after & 2 & 89.7{\scriptsize$\,\pm\,$0.2} \\
\quad BYOL, then FT-5k & after & 3 & 86.7{\scriptsize$\,\pm\,$0.3} \\
\quad \simclr, then \supcon on the 5k (485 steps), then LP-5k & after, contrastive & 3 & 87.7{\scriptsize$\,\pm\,$0.3} \\
\quad \simclr, then \supcon on the 5k (485 steps), then FT-5k & after, contrastive & 3 & 88.0{\scriptsize$\,\pm\,$0.2} \\
\quad \simclr, then FT-5k, then self-distillation & after & 3 & 90.0{\scriptsize$\,\pm\,$0.2} \\
\multicolumn{4}{l}{\emph{labels in a semi-supervised objective}} \\
\quad FixMatch from scratch & pseudo-labels & 3 & 90.6{\scriptsize$\,\pm\,$0.2} \\
\quad FixMatch from scratch, 3$\times$ budget & pseudo-labels & 3 & 94.8{\scriptsize$\,\pm\,$0.1} \\
\quad MixMatch from scratch & pseudo-labels & 3 & 92.4{\scriptsize$\,\pm\,$0.1} \\
\quad \simclr, then FixMatch & after, pseudo-labels & 3 & 94.3{\scriptsize$\,\pm\,$0.1} \\
\quad BYOL, then FixMatch & after, pseudo-labels & 3 & 92.3{\scriptsize$\,\pm\,$0.2} \\
\quad \supcon, then FixMatch & both & 3 & 93.9{\scriptsize$\,\pm\,$0.2} \\
\quad \union, then FixMatch & both & 3 & 93.5{\scriptsize$\,\pm\,$0.1} \\
\quad \simclr, then \supcon (2,425 steps), then FixMatch & both & 3 & 94.4{\scriptsize$\,\pm\,$0.2} \\
\multicolumn{4}{l}{\emph{references}} \\
\quad cross-entropy on the 5k, 9,700 steps & supervised only & 3 & 82.6{\scriptsize$\,\pm\,$0.3} \\
\quad cross-entropy on the 5k, 19,400 steps & supervised only & 3 & 83.5{\scriptsize$\,\pm\,$0.5} \\
\quad cross-entropy on all 50k labels & all labels & 1 & 94.8 \\
\bottomrule
\end{tabular}

%% file: sec_analysis.tex
\section{Analysis}
\label{sec:analysis}

\subsection{Classes are tightest on the labeled images}
\label{sec:geometry}

\paragraph{The diagnostic}
For a set of images $S$ with class labels, let $\mu_c$ be the mean encoder feature of class $c$ in $S$ and
$\sigma_c^2$ the mean squared distance of the features of class $c$ to $\mu_c$. The class-distance
normalised variance \citep{galanti2022role} of $S$ is
\begin{equation}
\label{eq:cdnv}
\mathrm{CDNV}(S) \;=\; \frac{1}{C(C-1)}\sum_{c\neq c'} \frac{\sigma_c^2+\sigma_{c'}^2}{2\,\lVert\mu_c-\mu_{c'}\rVert^2},
\end{equation}
the average over all ordered pairs of the $C$ classes; we compute it on the 512-dimensional encoder
features without normalisation. A small value means tight, well separated classes. We evaluate
\cref{eq:cdnv} on three disjoint sets, each with its own class means: the 5,000 \emph{labeled} training
images, the \emph{other} 45,000 training images, and the 10,000 \emph{test} images. The same three sets are
used for every method, so the numbers are comparable across methods. What differs is the role of the middle
set: \supcon, \simclrsub and cross-entropy on the 5,000 labels never see the other 45,000 images, while
\simclr and \union train on them without labels. The ground-truth labels of the 45,000 images are used only
for this measurement.

\begin{table}[t]
\centering
\small
\caption{Class tightness (CDNV, \cref{eq:cdnv}) on three sets of images, and accuracy of the \lpfive probe on
its own training images and on test images (CIFAR-10, 10\% labels, ResNet-18, 19,400 steps; mean $\pm$
standard deviation over seeds).}
\label{tab:geometry}
\begin{adjustbox}{max width=\linewidth}
\input{generated/tab_geometry.tex}
\end{adjustbox}
\end{table}

\begin{figure}[t]
\centering
\includegraphics[width=\linewidth]{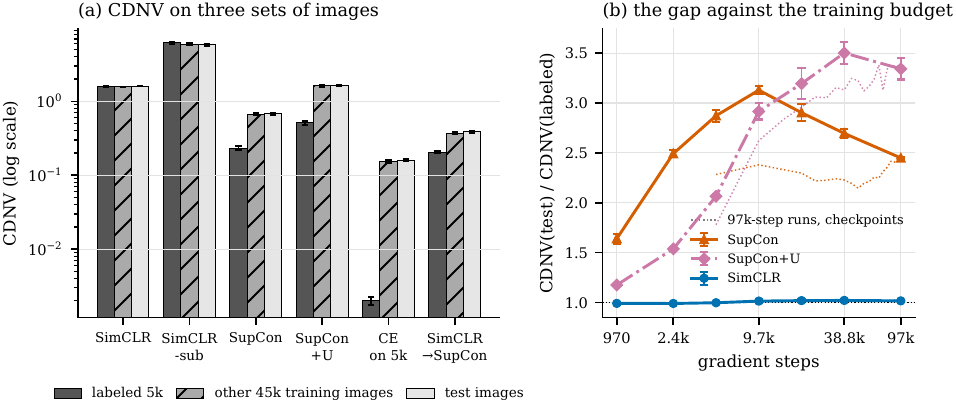}
\caption{(a) CDNV on the labeled images, on the other training images and on test images at 19,400 steps
(log scale, mean $\pm$ standard deviation over seeds). (b) Ratio of the CDNV on test images to the CDNV on
the images the method used with labels (\supcon, \union) or trained on (\simclr). Markers: separate runs at the
end of their own schedule (mean $\pm$ standard deviation over three to five seeds; the 19,400-step values are
those of \cref{tab:geometry}). Thin lines: checkpoints of the 97,000-step runs, taken while their learning rate
is still high.}
\label{fig:geometry}
\end{figure}

\paragraph{What the split shows}
\Cref{tab:geometry} and \cref{fig:geometry}(a) give three observations.

\emph{Label-free pretraining treats all images alike.} For \simclr the CDNV is the same on labeled images
(\R{simclr_all_e200:cdnv_lab}), other training images (\R{simclr_all_e200:cdnv_rest}) and test images
(\R{simclr_all_e200:cdnv_test}).

\emph{\supcon is tightest where it had labels.} Its CDNV is \R{supcon_lab_f0.1_e200:cdnv_lab} on the labeled
images and \R{supcon_lab_f0.1_e200:cdnv_test} on test images, a ratio of
\R{supcon_lab_f0.1_e200:cdnv_ratio}. The other 45,000 training images, which it never saw, behave like test
images (\R{supcon_lab_f0.1_e200:cdnv_rest}). \supcon does tighten unseen images too, more than \simclr does; what
the split shows is that it tightens the labeled images several times more.

\emph{In \union the labels do not spread.} \union trains on all 50,000 images, yet its CDNV is
\R{union_f0.1_e200:cdnv_lab} on the labeled 5,000 and \R{union_f0.1_e200:cdnv_rest} on the 45,000 images it
saw without labels, which is as loose as on test images (\R{union_f0.1_e200:cdnv_test}) and as loose as
\simclr. The joint loss makes the labeled images tight and leaves the unlabeled ones where instance
discrimination puts them. This is consistent with \union looking good to a probe that brings fresh labels for
the 45,000 images and gaining nothing for a probe restricted to the 5,000, although the measurement does not
show that the one causes the other.

\emph{The diagnostic is a relative measure.} Across methods, the CDNV of test images does not track accuracy.
At 19,400 steps \supcon is tighter on test images than \simclr (\R{supcon_lab_f0.1_e200:cdnv_test} against
\R{simclr_all_e200:cdnv_test}) and less accurate under every probe and fine-tuning recipe, and cross-entropy on the 5,000 labels has
by far the largest ratio between test and labeled images (\cref{tab:geometry}) and is still at least as
accurate as \supcon followed by fine-tuning (\cref{tab:where}). We therefore read the split within a method, as an indication of
how much of the label information stays on the labeled images, and not as a predictor of accuracy across
methods.

\paragraph{The gap is not specific to \supcon}
Cross-entropy training on the 5,000 labels shows the same pattern in a stronger form: the labeled images
collapse almost completely (CDNV \R{ce_f0.1_e200:cdnv_lab}) while test images stay at
\R{ce_f0.1_e200:cdnv_test}. The gap between seen and unseen images is therefore ordinary supervised
overfitting to a small labeled set, as described for neural collapse by \citet{hui2022limitations}, and not
a property of the contrastive loss. What is specific to the label-scarce contrastive setting is its
consequence: the labels have been used to fit 5,000 images, and reusing them in a probe or in fine-tuning
adds little. Cross-entropy on the 5,000 labels is in fact tighter on test images than \supcon
(\R{ce_f0.1_e200:cdnv_test} against \R{supcon_lab_f0.1_e200:cdnv_test}) and at least as accurate
(\cref{sec:where}).

\paragraph{Dynamics}
\Cref{fig:geometry}(b) shows the ratio between the CDNV on test images and on the labeled images in two ways.
The markers are separate runs, each evaluated at the end of its own cosine schedule, as in
\cref{tab:geometry}; the thin lines follow the checkpoints of the 97,000-step runs (\R{geomcurve:supcon:n}
seeds), whose learning rate is still high at intermediate checkpoints, which is why they differ from the
end-of-schedule values. For \supcon the end-of-schedule ratio rises from \R{geomend:supcon:e10} at 970 steps to
\R{geomend:supcon:e100} at 9,700 steps, the budget at which its accuracy stops improving, and then stays
between \R{geomend:supcon:min_after} and \R{geomend:supcon:max_after} (\R{geomend:supcon:e1000} at 97,000
steps); along the long runs it lies between \R{geomcurve:supcon:min} and \R{geomcurve:supcon:max}. For \union it
rises from \R{geomend:union:e10} to \R{geomend:union:max}, and for \simclr, which uses no labels, it stays at
\R{geomend:simclr:e1000}. The labeled images of \supcon thus become several times
tighter than new images within the first 9,700 steps, about when its accuracy saturates. This is consistent
with the plateau being reached once the labeled images are fitted; the evidence is correlational and we do
not claim more.

\subsection{Does the coverage of the labeled pool explain the limit of \supcon?}
\label{sec:coverage}
A natural hypothesis is that \supcon on a small pool is limited by how well the pool \emph{covers} the data:
low-budget active learning and data pruning find that coverage is what matters for small sets
\citep{hacohen2022active,yehuda2022active,sorscher2022beyond}. We test it with an intervention that keeps
the pool size at 5,000 images (500 per class) and changes only which images are in it.

\paragraph{Pools and statistics}
Features are taken from a reference encoder and $\ell_2$-normalised. For a pool $S$, the \emph{coverage
radius} is the mean, over test images $x$, of the cosine distance from $x$ to the nearest pool image of the
same class; the \emph{spread} is the mean cosine distance between two pool images of the same class. Both
are averaged over classes (formulas in \ref{app:pools}). We build three families of pools: random; mixtures
in which 25, 50, 75 or 100\% of each class is chosen by greedy $k$-center selection \citep{sener2018coreset},
which favours atypical images, and the rest at random; and mixtures in which 25, 50, 75 or 100\% consists of
groups of 50 near-duplicates in feature space (``redundant''), and the rest at random. Each pool is drawn
for three seeds, and \supcon and \simclr are trained on it for 9,700 steps. To check that the result does
not depend on measuring distances with a \simclr encoder, all statistics are computed in two reference
spaces: a \simclr encoder trained on all images and a supervised encoder trained on all labels.

\begin{figure}[t]
\centering
\includegraphics[width=\linewidth]{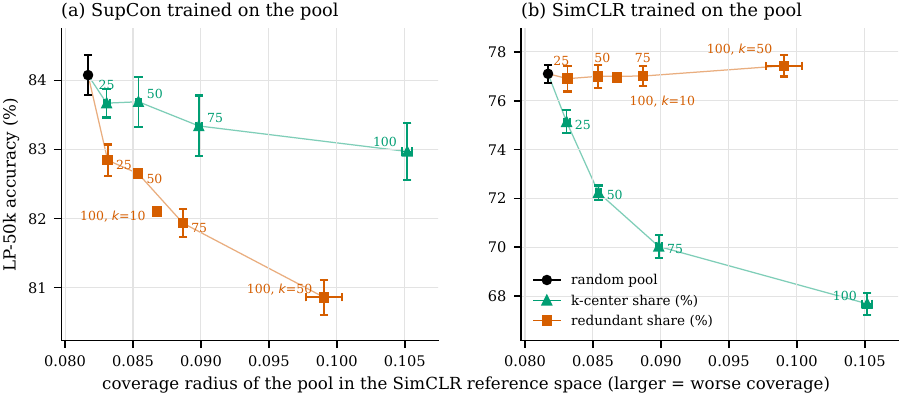}
\caption{Accuracy of (a) \supcon and (b) \simclr trained for 9,700 steps on pools of 5,000 images with
different coverage (CIFAR-10; mean $\pm$ standard deviation over seeds; coverage radius in the \simclr
reference space). Black: random pool; green: mixtures with $k$-center selection; red: mixtures with redundant
groups.}
\label{fig:coverage}
\end{figure}

\paragraph{Result}
Within the redundant family the picture is clean: as the share of near-duplicates grows, the
coverage radius grows and the accuracy of \supcon falls monotonically, from \R{supcon_lab_f0.1_e100:lp50}\%
for the random pool to \R{supcon_lab_cluster50_f0.1_e100:lp50}\% for the fully redundant one
(\lpfive: \R{supcon_lab_f0.1_e100:lp5}\% to \R{supcon_lab_cluster50_f0.1_e100:lp5}\%). \simclr on the same
pools does not move (\R{simclr_sub_f0.1_e100:lp50}\% and \R{simclr_sub_cluster50_f0.1_e100:lp50}\%; rank
correlation with the radius \R{rho:red:radius_simclr:sub}), likely because on 5,000 images it is limited by
features of single images (\cref{sec:main}) rather than by how much of each class the pool covers. The
$k$-center family behaves differently. In the \simclr space, where it was selected, its coverage radius is
the largest of all pools, yet \supcon loses little under the oracle-label probe
(\R{supcon_lab_kcenter_f0.1_e100:lp50}\%), while \simclr trained on the same pool drops from
\R{simclr_sub_f0.1_e100:lp50}\% to \R{simclr_sub_kcenter_f0.1_e100:lp50}\%. Under \lpfive \supcon does lose
on the $k$-center pool (\R{supcon_lab_kcenter_f0.1_e100:lp5}\%), because that probe is trained on the
pool's own atypical images. In the supervised space, whose classes are tight, the $k$-center pools have a
slightly \emph{smaller} radius than the random pool: images that are atypical for \simclr features are not
atypical there, so the two spaces disagree on this family. Across all pools the rank correlation between
coverage radius and the accuracy of \supcon is \R{rho:all:radius_simclr:supcon} (Spearman,
$n=\R{rho:all:radius_simclr:supcon:n}$ pools); within the random and redundant pools it is
\R{rho:nokc:radius_simclr:supcon}. The supervised reference space gives \R{rho:all:radius_supervised:supcon}
and \R{rho:nokc:radius_supervised:supcon}. Adding random pools of 1, 5 and 20\% of the data (one seed each) to the
\R{rho:all:radius_simclr:supcon:n} pools of 10\% gives \R{rho:partial:n} pools; across them the rank correlation
between coverage radius and the accuracy of \supcon is \R{rho:partial:raw}, and \R{rho:partial} after
controlling for the pool size (partial Spearman correlation; that it equals the correlation across the pools
of 10\% is a coincidence). The $k$-center pool is the kind of set that \citet{hacohen2022active} show to be a poor
choice at low budgets for \emph{supervised} learners; here the labels make the \supcon encoder largely
robust to it, and the label-free learner is the one that fails. $k$-center selection picks the images farthest from all others,
that is, atypical images and outliers. Without labels, each of them has few similar images in the pool, so
instance discrimination learns features specific to single images; with labels, the atypical images of a
class are positives of each other, and the class-level positives bridge the gaps between them.

We conclude that coverage explains part of the effect of pool composition, namely the cost of redundancy,
and that no single statistic of the pool predicts the accuracy of both learners. Spread, a natural
candidate, does not separate pools of different size (from 1\% to 100\% of the data it stays between
\R{poolsize:spread:simclr:min} and \R{poolsize:spread:simclr:max} in the \simclr space while the coverage radius
falls from \R{poolsize:radius:simclr:f0.01} to \R{poolsize:radius:simclr:f1}; \cref{tab:poolsize}) and ranks the
$k$-center pool best; it does decrease with redundancy, in line with the accuracy of \supcon.

\subsection{Labels make colour augmentation less necessary}
\label{sec:jitter}
\simclr is known to depend on colour distortion: without it, two crops of an image can be matched by their
colour histogram alone \citep{chen2020simclr,chen2021intriguing,robinson2021can}. Labels offer another way
out of this shortcut, because two different images of a class do not share a histogram. \Cref{tab:jitter}
removes colour jitter (keeping random grayscale) from the three methods. \simclr loses
\R{jitter:simclr_all_e100}\pt, and \supcon only \R{jitter:supcon_lab_f0.1_e100}\pt. \union loses \R{jitter:union_f0.1_e100}\pt, in between: only the quarter of each batch that is labeled has
class positives, while the unlabeled three quarters are trained by instance discrimination and are exposed to
the colour shortcut like \simclr. Where good augmentations are not
known, for example outside natural images, this is an argument for using labels in the loss that our
accuracy comparison does not capture. The full analysis of colour reliance in \simclr is in
\ref{app:colour}.

\begin{table}[t]
\centering
\small
\caption{Removing colour jitter from the augmentation (CIFAR-10, 10\% labels, 9,700 steps, \lpall accuracy
in \%, mean $\pm$ standard deviation over seeds; the change is computed per seed). Both columns use only the
seeds that have a run without colour jitter, so the first column can differ slightly from \cref{tab:main},
which averages five seeds.}
\label{tab:jitter}
\input{generated/tab_jitter.tex}
\end{table}

%% file: generated/tab_geometry.tex
\begin{tabular}{lcccccc}
\toprule
 & \multicolumn{3}{c}{CDNV ($\downarrow$ tighter classes)} & & \multicolumn{2}{c}{LP-5k accuracy} \\
\cmidrule(lr){2-4}\cmidrule(lr){6-7}
encoder (19,400 steps) & labeled 5k & other 45k & test 10k & test / labeled & on its 5k & test \\
\midrule
\simclr & 1.58{\scriptsize$\,\pm\,$0.02} & 1.57{\scriptsize$\,\pm\,$0.01} & 1.61{\scriptsize$\,\pm\,$0.01} & 1.0 & 90.7{\scriptsize$\,\pm\,$2.3} & 85.8{\scriptsize$\,\pm\,$0.2} \\
\simclrsub & 6.17{\scriptsize$\,\pm\,$0.16} & 5.92{\scriptsize$\,\pm\,$0.19} & 5.85{\scriptsize$\,\pm\,$0.19} & 0.9 & 81.1{\scriptsize$\,\pm\,$0.6} & 69.2{\scriptsize$\,\pm\,$0.9} \\
\supcon & 0.23{\scriptsize$\,\pm\,$0.01} & 0.67{\scriptsize$\,\pm\,$0.02} & 0.68{\scriptsize$\,\pm\,$0.02} & 2.9 & 100.0{\scriptsize$\,\pm\,$0.0} & 81.5{\scriptsize$\,\pm\,$0.3} \\
\union & 0.51{\scriptsize$\,\pm\,$0.03} & 1.62{\scriptsize$\,\pm\,$0.03} & 1.64{\scriptsize$\,\pm\,$0.03} & 3.2 & 100.0{\scriptsize$\,\pm\,$0.0} & 80.7{\scriptsize$\,\pm\,$0.6} \\
cross-entropy on 5k & 0.001{\scriptsize$\,\pm\,$0.000} & 0.15{\scriptsize$\,\pm\,$0.01} & 0.16{\scriptsize$\,\pm\,$0.00} & 165.2 & 100.0{\scriptsize$\,\pm\,$0.0} & 83.5{\scriptsize$\,\pm\,$0.5} \\
\simclr{}$\to$\supcon & 0.21{\scriptsize$\,\pm\,$0.01} & 0.37{\scriptsize$\,\pm\,$0.01} & 0.39{\scriptsize$\,\pm\,$0.01} & 1.9 & 100.0{\scriptsize$\,\pm\,$0.0} & 87.7{\scriptsize$\,\pm\,$0.3} \\
\bottomrule
\end{tabular}

%% file: generated/tab_jitter.tex
\begin{tabular}{lcccc}
\toprule
method & seeds & full augmentation & without colour jitter & change \\
\midrule
\simclr & 3 & 83.8{\scriptsize$\,\pm\,$0.1} & 77.3{\scriptsize$\,\pm\,$0.4} & \ensuremath{-}6.5{\scriptsize$\,\pm\,$0.3} \\
\supcon & 3 & 83.9{\scriptsize$\,\pm\,$0.1} & 82.7{\scriptsize$\,\pm\,$0.4} & \ensuremath{-}1.2{\scriptsize$\,\pm\,$0.4} \\
\union & 3 & 85.6{\scriptsize$\,\pm\,$0.2} & 81.0{\scriptsize$\,\pm\,$0.3} & \ensuremath{-}4.6{\scriptsize$\,\pm\,$0.4} \\
\bottomrule
\end{tabular}

%% file: sec_discussion.tex
\section{Discussion and limitations}
\label{sec:discussion}

\paragraph{Practical guidance, with its scope}
For a practitioner with a small labeled set, a large unlabeled set and a contrastive pretraining pipeline,
our results support three rules.
\begin{enumerate}[leftmargin=1.6em]
\item \emph{Given enough pretraining, do not spend scarce labels in a \supcon-style loss from the start; keep
them for fine-tuning or for semi-supervised training.} If the encoder will be used frozen with a linear head, a brief \supcon stage
after label-free pretraining is a good use of them; it does not help when the whole network is fine-tuned
or trained with FixMatch afterwards. If semi-supervised training follows pretraining, the choice of
pretraining matters little, and with a fixed compute budget semi-supervised training alone was as good as
any pretrained start we tried.
\item \emph{If pretraining compute is very limited, labels in the loss are the faster route, unless they are very
few.} Below roughly 5,000 steps, \supcon on the labeled subset is ahead under every protocol we ran with 5--50\%
of the CIFAR-10 labels; with 1\% (50 images per class) it is already behind at 2,425 steps
(\cref{sec:fractions}). At 9,700 steps, with the fine-tuning recipe searched on the same grid for every encoder, the
answer depends on how the labels are split: with all 5,000 labels in the loss, fine-tuning favours \simclr (by
\R{cmp:simclr-supcon:fts:e100:diff}\pt over \supcon with the selectable recipe); with 1,000 held out to choose the
recipe, \supcon is level with \simclr and \union \R{cmp:simclr-holdunion:ftt:e100:diff}\pt behind
(\cref{sec:protocol}). By 19,400 steps \simclr leads either way.
\item \emph{Evaluate with the labels you have.} Report a label-budget protocol next to the all-label probe,
say how its hyper-parameters were chosen (an encoder that used the labels cannot be tuned on them; hold some
out before pretraining), and state budgets in steps or processed images.
\end{enumerate}
``Enough pretraining'' in the first rule cannot be read off in advance. In our setup, with a ResNet-18 on
CIFAR-10, the crossover lies between 9,700 and 19,400 steps (about 100 and 200 passes over the 50,000 images) under
the oracle-label probe, and at or before 9,700 steps under label-budget fine-tuning with a searched recipe, where
\simclr is then level with or ahead of every label-using encoder. With a ResNet-50 it comes later: at 9,700 steps
\supcon is still ahead under the oracle-label probe (\cref{sec:datasets}). The threshold depends on the data, the
encoder, the augmentations and the label fraction, and will differ in other settings; a practitioner whose budget
is near it should compare both options on held-out labels rather than rely on our numbers.
These rules are supported for class-balanced data, unlabeled images from the same or a broader distribution
(CIFAR, STL-10, Tiny-ImageNet), ResNet-18 and ResNet-50 encoders, label fractions around 1--20\% and budgets up to
\R{long:steps} steps. With all labels \supcon is the better pretraining method \citep{khosla2020supcon};
in our grid the label fraction from which it overtakes \simclr grows with the budget, to
\R{grid:supcon:lpall:e400:be} under the probes at 38,800 steps, and after fine-tuning \simclr is still ahead at
50\% of the labels at that budget (\cref{sec:fractions}).

\paragraph{Limitations}
\emph{Scale.} All experiments use images of at most 96 px, at most 105,000 training images and ResNets. We
did not run ImageNet-scale data or vision transformers, and the budgets at which the crossover occurs will
differ there; for the ResNet-50 it already comes later than for the ResNet-18.

\emph{Balanced, curated labels.} The labeled subsets are class-balanced. Self-supervised pretraining is
reported to be more robust to class imbalance than supervised pretraining
\citep{liu2022self,yang2020rethinking}, which would favour our conclusion, but we did not test it.

\emph{Unlabeled data.} On CIFAR and Tiny-ImageNet the unlabeled images come from the same distribution as the
labeled ones.
STL-10 relaxes this, but its unlabeled set is still close to the labeled classes. With unlabeled data from
a different domain, the value of the ``all images'' column can be lower \citep{cole2022when}.

\emph{The label-using arms.} \union is the simplest way of mixing labeled and unlabeled images in a
contrastive loss. Methods that add pseudo-labels or a class-conditional instance term
\citep{li2021comatch,zheng2022simmatch,chen2022perfectly} address exactly the weakness we measure, and our
negative result for \union does not extend to them.

\emph{Fine-tuning.} The recipe search of \cref{sec:protocol} covers 72 recipes for one architecture, 120 for
every encoder at 9,700 steps and for the label-using encoders at 19,400 steps, where widening the grid changed the
best accuracy by at most a few tenths of a point. Augmentation policies such as RandAugment \citep{cubuk2020randaugment} could still move the
fine-tuning numbers of all encoders.

\emph{Statistics.} Three to five seeds give a coarse estimate of the between-seed variance; several
secondary results rest on one seed and are marked. The coverage analysis is an intervention on the pool,
but its link to the plateau of \supcon remains correlational.

\section{Conclusion}
\label{sec:conclusion}
We asked whether scarce labels should go inside a contrastive loss or be used after label-free pretraining,
and removed the two confounds that make the question hard: unequal compute and evaluation with labels that
are not available. At equal steps, labels inside the loss give a fast start and an early plateau, and
label-free pretraining on all images overtakes them. Which method looks better at the crossover depends on
the protocol: the all-label probe favours the label-using methods, and the protocols that respect the label
budget favour label-free pretraining when all labels went into pretraining, strongly under supervised fine-tuning
with a recipe a practitioner can choose and weakly under semi-supervised fine-tuning. Holding out a fifth of the
labels to choose the fine-tuning recipe narrows the gap at the crossover without reversing it: \supcon is then level
with label-free pretraining and \union still behind. With longer training label-free pretraining
leads under every probe and fine-tuning recipe, while after semi-supervised fine-tuning the encoders are
equivalent. The geometry of the features is consistent with this: the labels tighten the labeled images
far more than any other images. Given enough pretraining, the labels
are best spent last within contrastive pretraining; across all methods we tested, they are best spent in semi-supervised training.

%% file: statements.tex
\section*{CRediT authorship contribution statement}
\ifanon
Omitted for anonymous review.
\else
\textbf{Mahmoud Alyosify:} Conceptualization, Methodology, Software, Investigation, Formal analysis, Data
curation, Visualization, Writing -- original draft, Writing -- review \& editing. \textbf{Hazem M. Abbas:}
Conceptualization, Methodology, Supervision, Project administration, Writing -- review \& editing.
\textbf{Mirna Imbabi:} Software, Investigation, Validation, Writing -- review \& editing. \textbf{Natalie Nashed:}
Investigation, Visualization, Writing -- review \& editing.
\fi

\section*{Declaration of competing interest}
The authors declare that they have no known competing financial interests or personal relationships that
could have appeared to influence the work reported in this paper.

\section*{Funding}
This research did not receive any specific grant from funding agencies in the public, commercial, or
not-for-profit sectors.

\section*{Data and code availability}
CIFAR-10, CIFAR-100, STL-10 and Tiny-ImageNet are public datasets. The code, the job files of every run, the per-run
results (metrics and test-set predictions) and the scripts that generate every table and figure of this
paper are available at \repo. The code, the per-run results and the checkpoints of all pretraining runs are
archived at Zenodo, \ifanon (link withheld for anonymous review)\else\url{https://doi.org/10.5281/zenodo.24494137}
(this DOI always resolves to the latest version of the archive)\fi.

\section*{Compute}
All experiments ran on a single NVIDIA A40 GPU (48 GB). The \R{nruns} runs behind this paper took about
\R{gpuhours} GPU-hours of training in total; a 9,700-step ResNet-18 contrastive run on CIFAR takes about
\R{simclr_all_e100:time} minutes (\cref{tab:compute}).

\section*{Declaration of generative AI and AI-assisted technologies in the manuscript preparation process}
During the preparation of this work, the authors used Claude (Anthropic) as an assistant, in order to help
write and run the code for the experiments and to help draft and edit the text. It worked under the authors'
direction and supervision, and the authors critically reviewed all of its output. After using this tool, the authors reviewed
and edited the content as needed and take full responsibility for the content of the published article.

%% file: appendix.tex
\setcounter{table}{0}\setcounter{figure}{0}\setcounter{equation}{0}
\renewcommand{\thetable}{A.\arabic{table}}\renewcommand{\thefigure}{A.\arabic{figure}}\renewcommand{\theequation}{A.\arabic{equation}}

\section{Implementation checks}
\label{app:impl}

\paragraph{Augmentation on the GPU}
Every transform draws its random parameters per image, as \texttt{torchvision} does, but processes a whole
batch at once on the GPU. With fixed parameters we compared each operation with
\texttt{torchvision.transforms.functional} on 64 random images: brightness, saturation, hue and grayscale
match exactly; contrast to $6\times10^{-8}$; resized crop (bilinear) and crop with flip to
$1.2\times10^{-7}$. The test is part of the repository.

\paragraph{Loss}
\Cref{eq:loss} was compared with the official \supcon implementation on random embeddings. The maximum
absolute difference is $0$ when all images are labeled (\supcon), $4.8\times10^{-7}$ when none is (NT-Xent),
and $9.5\times10^{-7}$ when half of the batch is labeled (\union, compared with the official code and an
explicit mask).

\needspace{0.45\textheight}
\section{Hyper-parameters}
\label{app:hparams}
\Cref{tab:hparams} lists the hyper-parameters of every method and evaluation protocol.

\begin{table}[!h]
\centering
\small
\caption{Hyper-parameters of all methods (ResNet-18 on CIFAR unless stated). One contrastive step processes
1,024 augmented views.}
\label{tab:hparams}
\begin{adjustbox}{max width=\linewidth}
\begin{tabular}{l l}
\toprule
\simclr, \supcon, \union & SGD, momentum 0.9, lr 0.25 (batch 512), weight decay $10^{-4}$, 5\% warm-up + cosine; 970--97,000 steps \\
 & (9,700 unless stated); $\tau_u=0.5$, $\tau_\ell=0.1$; \union draws 25\% of each batch from the labeled images \\
projection head & Linear(512, 512, no bias)--BN--ReLU--Linear(512, 128); ResNet-50: 2,048 hidden units \\
augmentation & crop (scale 0.2--1), flip, colour jitter (0.4, 0.4, 0.4, 0.1; $p=0.8$), grayscale ($p=0.2$) \\
\simclr{}$\to$\supcon & second stage: \supcon on the labeled images, lr 0.02, 485 steps (2,425 and 9,700 also tested) \\
STL-10 & as above at 96 px; the max-pooling layer after the first convolution is kept; $N=105{,}000$ (205 steps per ``epoch'') \\
Tiny-ImageNet & as above at 64 px with the max-pooling layer; $N=100{,}000$ (195 steps per ``epoch''); 10,000 labels \\
BYOL & SGD, lr 0.24, weight decay $5\times10^{-4}$; projector and predictor 4096--256; target momentum 0.99$\to$1 (cosine) \\
SimSiam & SGD, lr 0.06, weight decay $5\times10^{-4}$; projector 2,048 with BN on the output; predictor 512 at constant lr \\
cross-entropy & SGD with Nesterov momentum, lr 0.2 (batch 512), weight decay $5\times10^{-4}$; crop with padding (size/8) + flip \\
FixMatch & 64 labeled + 448 unlabeled images per step, threshold 0.95, RandAugment + Cutout, SGD-Nesterov lr 0.03, \\
 & weight decay $5\times10^{-4}$, schedule $\cos(7\pi k/16K)$, EMA 0.999; $K=10{,}347$ steps at the reference budget \\
MixMatch & 64 labeled + 64 unlabeled images, two augmentations, $T=0.5$, $\alpha=0.75$, $\lambda_u=75$ (linear ramp), \\
 & Adam lr 0.002, weight decay $0.02\cdot$lr, EMA 0.999; 51,733 steps at the reference budget \\
linear probes & standardised features; multinomial logistic regression, L-BFGS; $\lambda\in\{10^{-6},\dots,10^{-1}\}$ selected \\
 & on 20\% of the labels available to the probe, then refitted on all of them \\
$k$NN & cosine similarity, $k=200$, weights $\exp(s/0.1)$ \\
\ftfive (default) & linear-probe initialisation, SGD-Nesterov lr 0.01, weight decay $5\times10^{-4}$, batch 128, \\
 & 60 passes over the labeled images, crop with padding + flip \\
\ftfive (tuned) & head: LP or random; lr: 0.003, 0.01, 0.03, 0.1; passes: 30, 60, 120; regulariser: none, label smoothing 0.1, \\
 & mixup ($\alpha=0.2$) (72 recipes); widened grid: lr also 0.3 and passes also 240 (120 recipes), used at 9,700 \\
 & steps for every encoder (label-split selection of \simclr, oracle recipe of all encoders, held-out arm) and at \\
 & 19,400 steps for \supcon, \union and the held-out arm; selected on 1,000 of the 5,000 labels (or chosen on the \\
 & test set of seed 0 for the oracle recipe), retrained on all 5,000 \\
self-distillation & teacher: \ftfive (default); student: same architecture, initialised from the pretrained encoder; \\
 & 9,700 steps on all images, batch 512, lr 0.1, weight decay $5\times10^{-4}$, temperature 1 \\
\bottomrule
\end{tabular}
\end{adjustbox}
\end{table}

\section{Choosing the \union variant on a validation split}
\label{app:pilot}
The two design choices of \union (temperatures and the share of labeled images per batch) were made on a
validation split: 5,000 training images were held out, the methods were trained for 4,850 steps on the
remaining 45,000, and the probes were evaluated on the held-out images (\cref{tab:pilot}, one seed). The
test set was not used. Uniform batches, in which about 10\% of the images are labeled, were the second-best
variant, and we kept it as an ablation. On the test set, with three seeds, it reaches \R{unionunif_f0.1_e100:lp50:pm}\%
and \R{unionunif_f0.1_e200:lp50:pm}\% \lpall at 9,700 and 19,400 steps (the chosen variant:
\R{union_f0.1_e100:lp50:pm}\% and \R{union_f0.1_e200:lp50:pm}\%) and \R{unionunif_f0.1_e100:ft:pm}\% and
\R{unionunif_f0.1_e200:ft:pm}\% \ftfive (\R{union_f0.1_e100:ft:pm}\% and \R{union_f0.1_e200:ft:pm}\%). Under the
oracle-label probe the two variants are close (\R{cmp:unionunif-union:lp50:e100:sdiff}\pt at 9,700 steps,
\R{cmp:unionunif-union:lp50:e100:ci}, equivalent within one point; \R{cmp:unionunif-union:lp50:e200:sdiff}\pt at
19,400), but after fine-tuning the uniform variant is better at both budgets
(\R{cmp:unionunif-union:ft:e100:sdiff}\pt, \R{cmp:unionunif-union:ft:e100:ci}, and
\R{cmp:unionunif-union:ft:e200:sdiff}\pt, \R{cmp:unionunif-union:ft:e200:ci}). The validation comparison scored the
variants with linear probes, which hardly separate them, so it could not anticipate this. A likely reason for the
difference is that uniform batches give about 90\% instead of 75\% of every batch to instance discrimination over
all images, the part of the loss that keeps improving the label-free arm. No conclusion changes: after fine-tuning
the uniform variant stays \R{d:simclr-unionunif:ft:e100}\pt (9,700 steps) and \R{d:simclr-unionunif:ft:e200}\pt
(19,400 steps) below \simclr, while under the oracle-label probe at 9,700 steps it is
\R{d:simclr-unionunif:lp50:e100}\pt above it, so with this variant the oracle-label probe would overstate
\union even more.

The same validation split serves to check the length and learning rate of the \simclr{}$\to$\supcon stage of
\cref{sec:where}, which were chosen on test accuracies. A \simclr encoder was
trained on the 45,000 remaining images for 19,400 steps, continued with \supcon on their 10\% labeled subset (4,500
images) for 485, 2,425 or 9,700 steps with three learning rates, and probed on the 5,000 held-out images
(\cref{tab:valstage}). The best setting is 485 steps with learning rate \R{valstage:best:lr}.

\begin{table}[h]
\centering
\small
\caption{Choosing the \simclr{}$\to$\supcon stage on the validation split (45,000 training images, 4,500 labels, one
seed; accuracy in \% on 5,000 held-out training images; the test set is not used). ``LP (4,500 labels)'' is the
counterpart of \lpfive, ``LP (45,000 labels)'' of \lpall.}
\label{tab:valstage}
\input{generated/tab_valstage.tex}
\end{table}

\begin{table}[h]
\centering
\small
\caption{Validation-split comparison used to fix the temperatures and the batch composition of \union.}
\label{tab:pilot}
\begin{adjustbox}{max width=\linewidth}
\input{generated/tab_pilot.tex}
\end{adjustbox}
\end{table}

\section{Two pitfalls when training \supcon}
\label{app:pitfalls}
Two failure modes cost us several runs and may save time for others.

\paragraph{Half precision overflows at $\tau=0.1$}
With $\tau=0.1$ each exponentiated logit can reach $e^{1/\tau}\approx 22{,}000$, and the denominator of
\cref{eq:loss} sums about a thousand of them. This is far above the largest float16 number (65,504), so a
loss computed under automatic mixed precision returns infinities. We run the forward pass in mixed
precision and compute the loss in float32.

\paragraph{Batch normalisation on the output of the projection head collapses \supcon}
With a batch-normalisation layer after the last linear layer of the head, followed by $\ell_2$
normalisation, all embeddings converged to one point and the loss stayed at $\log(2B-1)$. The official
\supcon head has batch normalisation in the hidden layer only, and we use it for all contrastive methods.

\section{Pool statistics and constructed pools}
\label{app:pools}

\paragraph{Definitions}
Let $\phi(x)$ be the $\ell_2$-normalised feature of image $x$ in the reference space, $S_c$ the pool images
of class $c$ and $T_c$ the test images of class $c$. Then
\begin{align}
\text{coverage radius}(S) &= \frac{1}{C}\sum_{c=1}^{C}\frac{1}{|T_c|}\sum_{x\in T_c}\;\min_{s\in S_c}\bigl(1-\phi(x)^\top\phi(s)\bigr), \\
\text{spread}(S) &= \frac{1}{C}\sum_{c=1}^{C}\frac{1}{|S_c|(|S_c|-1)}\sum_{s\neq s'\in S_c}\bigl(1-\phi(s)^\top\phi(s')\bigr).
\end{align}
The class means of the encoder features in \cref{sec:geometry} are also used for two neural-collapse
statistics that we report in the repository: the deviation from a simplex equiangular tight frame,
$\frac{1}{C(C-1)}\sum_{c\neq c'}\bigl|\cos(\tilde\mu_c,\tilde\mu_{c'})+\tfrac{1}{C-1}\bigr|$ with
$\tilde\mu_c=\mu_c-\frac1C\sum_{k}\mu_k$, and the coefficient of variation of the norms
$\lVert\tilde\mu_c\rVert$ (both are zero for a simplex ETF; \citealp{papyan2020neural}).

\paragraph{Reference spaces}
The \simclr reference encoder was trained on all images for 9,700 steps (seed 0) and never saw a label. The
supervised reference encoder was trained with cross-entropy on all 50,000 labels.

\paragraph{Constructed pools}
All pools contain exactly 500 images per class.
\emph{Redundant} ($k=10$ or $50$): the images of a class are visited in the random order that defines the
random subset; each visited image that is not yet taken becomes a seed and is added together with its
$k-1$ most similar untaken images of the same class, until 500 images are taken.
\emph{$k$-center}: starting from a random image, greedily add the image whose cosine distance to its nearest
chosen image is largest \citep{sener2018coreset}.
\emph{Mixtures}: a share of 25, 50 or 75\% of each class is chosen by one of the two constructions and the
rest is drawn at random from the remaining images of the class.
Pools are built in the \simclr reference space. \Cref{tab:coverage} lists their statistics and the
accuracies obtained on them.

\begin{table}[h]
\centering
\small
\caption{Pools of 5,000 images with controlled coverage: statistics of the pool and accuracy of \supcon and
\simclr trained on it for 9,700 steps (CIFAR-10; mean $\pm$ standard deviation over seeds).}
\label{tab:coverage}
\begin{adjustbox}{max width=\linewidth}
\input{generated/tab_coverage.tex}
\end{adjustbox}
\end{table}

\paragraph{Pool size}
For random pools the spread is flat in the pool size while the coverage radius decreases monotonically from
1\% of the data to all of it, in both reference spaces and in pixel space (\cref{tab:poolsize}). Spread therefore
cannot explain why a larger pool is better; the coverage radius can.

\begin{table}[h]
\centering
\small
\caption{Coverage radius and spread of random class-balanced pools of increasing size (CIFAR-10, mean over
seeds; cosine distances in the two reference spaces and in pixel space).}
\label{tab:poolsize}
\begin{adjustbox}{max width=\linewidth}
\input{generated/tab_poolsize.tex}
\end{adjustbox}
\end{table}

\section{Additional results}
\label{app:extra}

\begin{table}[h]
\centering
\small
\caption{All budgets of \cref{fig:budget} (CIFAR-10, 10\% labels, ResNet-18; accuracy in \%, mean $\pm$
standard deviation over seeds).}
\label{tab:budgets}
\begin{adjustbox}{max width=\linewidth}
\input{generated/tab_budgets.tex}
\end{adjustbox}
\end{table}

{\longtabfont
\setlength{\tabcolsep}{3pt}\setlength{\LTcapwidth}{\linewidth}
\begin{longtable}{@{}lccccc@{}}
\caption{Planned comparisons (CIFAR-10 with 10\% labels unless the group names STL-10; ResNet-18). $\Delta$ is the
difference in mean test accuracy with its hierarchical-bootstrap 95\% interval (100,000 replicates over seeds and
test images); $p$-values are Holm-adjusted over the whole table; the last column is the result of the equivalence
test with a margin of $\pm1$ point. $\Delta$ is computed from unrounded means, so it can differ by 0.1 from the
difference of the rounded means in other tables.}
\label{tab:stats}\\
\toprule
comparison & seeds & $\Delta$ (points) & 95\% CI & $p$ (Holm) & equiv.? \\
\midrule
\endfirsthead
\multicolumn{6}{@{}l}{\emph{\tablename~\thetable{} (continued)}} \\
\toprule
comparison & seeds & $\Delta$ (points) & 95\% CI & $p$ (Holm) & equiv.? \\
\midrule
\endhead
\midrule
\multicolumn{6}{r@{}}{\emph{continued on the next page}} \\
\endfoot
\bottomrule
\endlastfoot
\rawinput generated/tab_stats_rows.tex
\end{longtable}
}

\begin{table}[h]
\centering
\small
\caption{Numbers behind \cref{fig:wins}: accuracy (\%) by label fraction $f$ and budget. \supcon, \union
and fine-tuning use one seed except at $f=10\%$ (three seeds at 2,425 and 38,800 steps, five at 9,700; one for
fine-tuning at 2,425 steps); the \simclr probes use three to five seeds. FT-$f$ was not run with all
labels.}
\label{tab:fraction}
\begin{adjustbox}{max width=\linewidth}
\input{generated/tab_fraction.tex}
\end{adjustbox}
\end{table}

\begin{table}[h]
\centering
\small
\caption{Choosing the fine-tuning recipe (CIFAR-10, 5,000 labels, encoders at 19,400 steps; grid of 72
recipes, widened to 120 recipes, with learning rates up to 0.3 and up to 240 passes, for the oracle choice of
\supcon and \union). ``Label split'': recipe chosen on 1,000 of the 5,000 labels; the selection score is the validation
accuracy. ``Test set (oracle)'': the best recipe of the grid on the test set of seed 0; it is not a legitimate selection
rule and, evaluated on the other seeds, not an upper bound either; the selection score
is the test accuracy of seed 0, and the last column reports the other two seeds. ``Recipe of \simclr'': the
label-split choice for \simclr applied to another encoder. Test accuracy is the mean $\pm$ standard deviation
over seeds.}
\label{tab:ftsearch}
\begin{adjustbox}{max width=\linewidth}
\input{generated/tab_ftsearch.tex}
\end{adjustbox}
\end{table}

\begin{table}[h]
\centering
\small
\caption{Choosing the fine-tuning recipe at 9,700 steps (CIFAR-10, 5,000 labels). Every encoder was searched on
the same widened grid of 120 recipes, both for the label-split selection and for the oracle recipe. Columns as in
\cref{tab:ftsearch}. ``Label split'' for the held-out arm: recipe chosen on the 1,000 labels kept out of the
pretraining loss. Test accuracy: mean $\pm$ standard deviation over seeds (oracle recipe: the seeds other than 0,
that is seeds 1--4 for the main encoders and 1--2 for the held-out arm).}
\label{tab:ftsearch100}
\begin{adjustbox}{max width=\linewidth}
\input{generated/tab_ftsearch_e100.tex}
\end{adjustbox}
\end{table}

\begin{table}[h]
\centering
\small
\caption{Regularising \supcon at 38,800 steps (CIFAR-10, 10\% labels). The last column is the best $k$NN
accuracy over the checkpoints of the run, an upper bound on early stopping.}
\label{tab:reg}
\begin{adjustbox}{max width=\linewidth}
\input{generated/tab_reg.tex}
\end{adjustbox}
\end{table}

\begin{table}[h]
\centering
\small
\caption{Steps, architecture and learning rate (CIFAR-10, 10\% labels). 900 steps are ``100 epochs'' over the
5,000 labeled images; 970 steps are ``10 epochs'' over all images.}
\label{tab:r50}
\input{generated/tab_r50.tex}
\end{table}

\section{Colour reliance of \simclr}
\label{app:colour}
\Cref{tab:colour} removes the colour augmentations of \simclr one at a time. With crop and flip only, the
encoder reaches \R{simclr_exp2_e100:lp50}\% and loses most of it when the test images are converted to
grayscale (\R{simclr_exp2_e100:linear_acc_gray}\%); its features are closer to the colour histogram of the
image than to the class label (linear CKA \R{simclr_exp2_e100:cka_hist} against
\R{simclr_exp2_e100:cka_label}; \citealp{kornblith2019cka}). A linear classifier on the $8^3$-bin colour
histogram alone reaches \R{histprobe}\%. Random grayscale removes most of the dependence on colour, and
colour jitter and grayscale together give the default accuracy. These runs use one seed and confirm earlier
reports \citep{chen2020simclr,chen2021intriguing,robinson2021can,geirhos2020shortcut}.

\vspace{-10pt}
\begin{table}[h]
\centering
\small
\caption{Colour reliance of \simclr under four augmentation pipelines (CIFAR-10, 9,700 steps). ``Gray test''
evaluates the \lpall probe on grayscale test images. CKA is linear centred kernel alignment between the
features and the colour histogram or the one-hot label; histogram $R^2$ is the variance of the histogram
explained by a ridge regression on the features.}
\label{tab:colour}
\begin{adjustbox}{max width=\linewidth}
\input{generated/tab_color.tex}
\end{adjustbox}
\end{table}

\vspace{-10pt}
\section{How published comparisons state their budgets}
\label{app:audit}
To see whether unequal compute is a problem in practice, we read the experimental sections of 26 papers
(2019--2025) in which one arm is trained on a labeled subset, or with a labeled subset, and is compared with
an arm trained on a larger pool. Ten papers turned out not to make such a comparison; among them is
\citet{cole2022when}, whose pools of different size are all used for self-supervised pretraining without
labels. \Cref{tab:audit} classifies the other 16. The reading was done from the text of the papers only,
without their code, by one reader; ``unclear'' means that we could not recover the budget of at least one arm
from the paper, not that the comparison is unfair. The one paper in the category of unmatched comparisons
was read a second time in full (arXiv version 1), which confirmed the verdict: SupCon is trained on the 1\% of
the data that is labeled and SimCLR on 70\%, both for 50 epochs; the paper discusses the difference in the number
of images but not in gradient steps, and it does not state the batch size. The quotations behind every verdict,
with their location, are in the repository.

\begin{table}[h]
\centering
\small
\caption{Budget reporting in 16 published comparisons between a labeled-subset arm and a larger-pool arm.}
\label{tab:audit}
\begin{adjustbox}{max width=\linewidth}
\begin{tabular}{p{0.20\linewidth} p{0.46\linewidth} p{0.30\linewidth}}
\toprule
verdict & papers & typical statement of the budget \\
\midrule
matched or accounted for (7) &
\citet{assran2020suncet}, \citet{assran2021paws}, \citet{zheng2022simmatch}, \citet{fini2023semi},
\citet{newell2020useful}, \citet{liu2022self}, \citet{wang2022usb} &
iterations equalised, cost per iteration equalised, or separate columns for labeled and unlabeled epochs \\
\addlinespace
unequal but disclosed (3) &
\citet{zhai2019s4l}, \citet{Cai2022SemiViT}, \citet{zoph2020rethinking} &
epochs defined on the labeled set, or each arm trained to convergence \\
\addlinespace
equal epochs over pools of different size (1) &
\citet{Benato2023Linking} &
the same number of epochs for every pool, no discussion of steps \\
\addlinespace
unclear (5) &
\citet{chen2020simclrv2}, \citet{henaff2020data}, \citet{li2021comatch}, \citet{berthelot2019mixmatch},
\citet{Zhang2021CoCalibration} &
one ``epochs'' column without a definition, or no budget for the baseline \\
\bottomrule
\end{tabular}
\end{adjustbox}
\end{table}

The trap described in \cref{sec:compute} is therefore not common in this sample: most well-known papers
match iterations or report the two budgets separately. The more frequent issue is that the unit of the
budget is not stated in a way that lets a reader check the match. Our sample is small and leans towards
widely cited self- and semi-supervised papers, so it says little about application papers, where
\citet{Benato2023Linking} is an example of the unmatched comparison.

%% file: generated/tab_valstage.tex
\begin{tabular}{rccc}
\toprule
second-stage steps & learning rate & LP (4,500 labels) & LP (45,000 labels) \\
\midrule
no second stage & -- & 85.7 & 87.6 \\
485 & 0.005 & 87.2 & 88.7 \\
485 & 0.02 & 87.0 & 88.4 \\
485 & 0.25 & 84.1 & 86.3 \\
2,425 & 0.005 & 86.4 & 87.9 \\
2,425 & 0.02 & 85.5 & 87.5 \\
2,425 & 0.25 & 84.4 & 86.7 \\
9,700 & 0.005 & 84.9 & 86.6 \\
9,700 & 0.02 & 84.7 & 86.4 \\
9,700 & 0.25 & 82.9 & 85.2 \\
\bottomrule
\end{tabular}

%% file: generated/tab_pilot.tex
\begin{tabular}{lccc}
\toprule
configuration (validation split, 4,850 steps) & LP (all labels) & $k$NN & LP (10\% labels) \\
\midrule
\simclr, $\tau=0.5$ & 79.2 & 72.8 & -- \\
\simclr, $\tau=0.2$ & 79.8 & 73.8 & -- \\
\simclr, $\tau=0.1$ & 78.9 & 72.4 & -- \\
\supcon, $\tau=0.1$ & 83.0 & 80.9 & 79.7 \\
\supcon, $\tau=0.5$ & 82.4 & 79.6 & 79.3 \\
\union, $\tau=0.1$ for all anchors & 80.9 & 74.4 & 77.4 \\
\union, $\tau=0.5$ for all anchors & 82.5 & 77.7 & 80.2 \\
\union, $\tau_\ell=0.1$, $\tau_u=0.5$, uniform batches & 83.6 & 80.8 & 81.4 \\
\union, $\tau_\ell=0.1$, $\tau_u=0.5$, 50\% labeled per batch & 84.2 & 82.7 & 80.8 \\
\union, $\tau_\ell=0.1$, $\tau_u=0.5$, 25\% labeled per batch (chosen) & 84.5 & 82.8 & 81.6 \\
\bottomrule
\end{tabular}

%% file: generated/tab_coverage.tex
\begin{tabular}{lccccccc}
\toprule
 & & \multicolumn{2}{c}{coverage radius $\downarrow$} & spread & \multicolumn{2}{c}{\supcon on the pool} & \simclr on the pool \\
\cmidrule(lr){3-4}\cmidrule(lr){6-7}
pool (5,000 images) & seeds & \simclr space & supervised space & & LP-50k & LP-5k & LP-50k \\
\midrule
random & 5 & 0.082 & 0.023 & 0.352 & 84.1{\scriptsize$\,\pm\,$0.3} & 81.5{\scriptsize$\,\pm\,$0.5} & 77.1{\scriptsize$\,\pm\,$0.4} \\
25\% k-center & 3 & 0.083 & 0.022 & 0.389 & 83.7{\scriptsize$\,\pm\,$0.2} & 81.1{\scriptsize$\,\pm\,$0.4} & 75.1{\scriptsize$\,\pm\,$0.5} \\
50\% k-center & 3 & 0.085 & 0.022 & 0.411 & 83.7{\scriptsize$\,\pm\,$0.4} & 80.1{\scriptsize$\,\pm\,$0.3} & 72.2{\scriptsize$\,\pm\,$0.3} \\
75\% k-center & 3 & 0.090 & 0.021 & 0.422 & 83.3{\scriptsize$\,\pm\,$0.4} & 79.2{\scriptsize$\,\pm\,$0.3} & 70.0{\scriptsize$\,\pm\,$0.5} \\
k-center & 3 & 0.105 & 0.021 & 0.426 & 83.0{\scriptsize$\,\pm\,$0.4} & 76.3{\scriptsize$\,\pm\,$0.6} & 67.7{\scriptsize$\,\pm\,$0.5} \\
25\% redundant & 3 & 0.083 & 0.023 & 0.340 & 82.8{\scriptsize$\,\pm\,$0.2} & 80.1{\scriptsize$\,\pm\,$0.5} & 76.9{\scriptsize$\,\pm\,$0.5} \\
50\% redundant & 3 & 0.085 & 0.024 & 0.329 & 82.6{\scriptsize$\,\pm\,$0.0} & 78.8{\scriptsize$\,\pm\,$0.1} & 77.0{\scriptsize$\,\pm\,$0.5} \\
75\% redundant & 3 & 0.089 & 0.024 & 0.320 & 81.9{\scriptsize$\,\pm\,$0.2} & 77.4{\scriptsize$\,\pm\,$0.6} & 77.0{\scriptsize$\,\pm\,$0.4} \\
redundant (k=10) & 1 & 0.087 & 0.025 & 0.335 & 82.1 & 78.3 & 76.9 \\
redundant (k=50) & 3 & 0.099 & 0.025 & 0.311 & 80.9{\scriptsize$\,\pm\,$0.3} & 73.7{\scriptsize$\,\pm\,$0.7} & 77.4{\scriptsize$\,\pm\,$0.4} \\
\bottomrule
\end{tabular}

%% file: generated/tab_poolsize.tex
\begin{tabular}{rrccccccc}
\toprule
 & & & \multicolumn{2}{c}{\simclr space} & \multicolumn{2}{c}{supervised space} & \multicolumn{2}{c}{pixel space} \\
\cmidrule(lr){4-5}\cmidrule(lr){6-7}\cmidrule(lr){8-9}
random pool & images & seeds & radius & spread & radius & spread & radius & spread \\
\midrule
1\% & 500 & 5 & 0.125 & 0.352 & 0.033 & 0.025 & 0.443 & 0.919 \\
5\% & 2,500 & 5 & 0.092 & 0.352 & 0.025 & 0.026 & 0.378 & 0.921 \\
10\% & 5,000 & 5 & 0.082 & 0.352 & 0.023 & 0.025 & 0.356 & 0.920 \\
20\% & 10,000 & 5 & 0.073 & 0.352 & 0.021 & 0.025 & 0.337 & 0.920 \\
50\% & 25,000 & 5 & 0.063 & 0.352 & 0.018 & 0.025 & 0.313 & 0.921 \\
100\% & 50,000 & 1 & 0.057 & 0.351 & 0.016 & 0.025 & 0.296 & 0.920 \\
\bottomrule
\end{tabular}

%% file: generated/tab_budgets.tex
\begin{tabular}{rcccccccc}
\toprule
 & \multicolumn{2}{c}{\simclr} & \multicolumn{2}{c}{\simclrsub} & \multicolumn{2}{c}{\supcon} & \multicolumn{2}{c}{\union} \\
\cmidrule(lr){2-3}\cmidrule(lr){4-5}\cmidrule(lr){6-7}\cmidrule(lr){8-9}
steps & LP-50k & LP-5k & LP-50k & LP-5k & LP-50k & LP-5k & LP-50k & LP-5k \\
\midrule
970 & 67.1{\scriptsize$\,\pm\,$0.3} & 62.8{\scriptsize$\,\pm\,$0.4} & -- & -- & 80.5{\scriptsize$\,\pm\,$0.4} & 77.8{\scriptsize$\,\pm\,$0.4} & 77.0{\scriptsize$\,\pm\,$0.5} & 73.7{\scriptsize$\,\pm\,$0.4} \\
2,425 & 75.0{\scriptsize$\,\pm\,$0.1} & 71.4{\scriptsize$\,\pm\,$0.2} & -- & -- & 83.3{\scriptsize$\,\pm\,$0.4} & 81.0{\scriptsize$\,\pm\,$0.3} & 83.5{\scriptsize$\,\pm\,$0.4} & 80.7{\scriptsize$\,\pm\,$0.3} \\
4,850 & 79.6{\scriptsize$\,\pm\,$0.5} & 76.4{\scriptsize$\,\pm\,$0.1} & -- & -- & 83.8{\scriptsize$\,\pm\,$0.6} & 81.2{\scriptsize$\,\pm\,$0.4} & 85.0{\scriptsize$\,\pm\,$0.5} & 82.0{\scriptsize$\,\pm\,$0.2} \\
9,700 & 83.7{\scriptsize$\,\pm\,$0.2} & 81.3{\scriptsize$\,\pm\,$0.2} & 77.1{\scriptsize$\,\pm\,$0.4} & 72.2{\scriptsize$\,\pm\,$0.5} & 84.1{\scriptsize$\,\pm\,$0.3} & 81.5{\scriptsize$\,\pm\,$0.5} & 85.6{\scriptsize$\,\pm\,$0.1} & 80.9{\scriptsize$\,\pm\,$0.5} \\
19,400 & 87.8{\scriptsize$\,\pm\,$0.2} & 85.8{\scriptsize$\,\pm\,$0.2} & 73.7{\scriptsize$\,\pm\,$0.2} & 69.2{\scriptsize$\,\pm\,$0.9} & 83.9{\scriptsize$\,\pm\,$0.3} & 81.5{\scriptsize$\,\pm\,$0.3} & 86.2{\scriptsize$\,\pm\,$0.4} & 80.7{\scriptsize$\,\pm\,$0.6} \\
38,800 & 89.9{\scriptsize$\,\pm\,$0.3} & 88.4{\scriptsize$\,\pm\,$0.1} & 72.5{\scriptsize$\,\pm\,$0.1} & 65.8{\scriptsize$\,\pm\,$0.2} & 84.0{\scriptsize$\,\pm\,$0.2} & 81.5{\scriptsize$\,\pm\,$0.4} & 87.0{\scriptsize$\,\pm\,$0.2} & 81.0{\scriptsize$\,\pm\,$0.4} \\
97,000 & 90.6{\scriptsize$\,\pm\,$0.1} & 89.7{\scriptsize$\,\pm\,$0.1} & 71.3{\scriptsize$\,\pm\,$0.3} & 63.9{\scriptsize$\,\pm\,$1.8} & 83.9{\scriptsize$\,\pm\,$0.2} & 80.9{\scriptsize$\,\pm\,$0.3} & 87.9{\scriptsize$\,\pm\,$0.2} & 81.2{\scriptsize$\,\pm\,$0.2} \\
\bottomrule
\end{tabular}

%% file: generated/tab_fraction.tex
\begin{tabular}{rrccccccccc}
\toprule
 & & \multicolumn{3}{c}{\simclr} & \multicolumn{3}{c}{\supcon} & \multicolumn{3}{c}{\union} \\
\cmidrule(lr){3-5}\cmidrule(lr){6-8}\cmidrule(lr){9-11}
steps & $f$ & LP-all & LP-$f$ & FT-$f$ & LP-all & LP-$f$ & FT-$f$ & LP-all & LP-$f$ & FT-$f$ \\
\midrule
2,425 & 1\% & 75.0 & 64.6 & 64.8 & 69.5 & 55.9 & 55.8 & 76.3 & 62.3 & 59.3 \\
2,425 & 5\% & 75.0 & 68.9 & 74.8 & 80.0 & 75.3 & 76.2 & 80.8 & 76.7 & 77.2 \\
2,425 & 10\% & 75.0 & 71.4 & 79.6 & 83.3 & 81.0 & 82.8 & 83.5 & 80.7 & 81.9 \\
2,425 & 20\% & 75.0 & 72.5 & 84.0 & 86.5 & 85.8 & 86.8 & 84.8 & 83.6 & 85.2 \\
2,425 & 50\% & 75.0 & 74.3 & 89.2 & 89.4 & 88.9 & 90.9 & 84.8 & 84.1 & 89.5 \\
2,425 & 100\% & 75.0 & 75.0 & -- & 89.9 & 89.9 & -- & -- & -- & -- \\
\addlinespace
9,700 & 1\% & 83.7 & 76.2 & 76.6 & 69.3 & 56.2 & 54.5 & 81.7 & 57.5 & 65.4 \\
9,700 & 5\% & 83.7 & 79.9 & 82.4 & 80.0 & 75.7 & 76.7 & 83.8 & 76.5 & 76.4 \\
9,700 & 10\% & 83.7 & 81.3 & 85.7 & 84.1 & 81.5 & 82.4 & 85.6 & 80.9 & 81.9 \\
9,700 & 20\% & 83.7 & 82.1 & 88.7 & 87.6 & 86.5 & 87.9 & 87.9 & 86.2 & 87.2 \\
9,700 & 50\% & 83.7 & 83.2 & 91.9 & 91.4 & 91.2 & 92.7 & 90.9 & 90.4 & 92.1 \\
9,700 & 100\% & 83.7 & 83.7 & -- & 93.5 & 93.5 & -- & -- & -- & -- \\
\addlinespace
38,800 & 1\% & 89.9 & 84.6 & 75.6 & 70.2 & 56.4 & 54.2 & 86.3 & 48.1 & 59.7 \\
38,800 & 5\% & 89.9 & 87.3 & 88.5 & 80.1 & 75.2 & 75.5 & 86.0 & 75.9 & 76.9 \\
38,800 & 10\% & 89.9 & 88.4 & 90.3 & 84.0 & 81.5 & 82.4 & 87.0 & 81.0 & 81.5 \\
38,800 & 20\% & 89.9 & 89.1 & 91.8 & 88.0 & 86.8 & 87.9 & 88.7 & 85.9 & 86.5 \\
38,800 & 50\% & 89.9 & 89.7 & 93.8 & 92.2 & 91.9 & 93.1 & 91.2 & 90.2 & 92.2 \\
38,800 & 100\% & 89.9 & 89.9 & -- & 94.5 & 94.5 & -- & -- & -- & -- \\
\bottomrule
\end{tabular}

%% file: generated/tab_ftsearch.tex
\begin{tabular}{lllcc}
\toprule
encoder & recipe chosen on & chosen recipe & range of the selection score over the grid & test accuracy \\
\midrule
\simclr & label split & LP head, lr 0.01, 30 passes, label smoothing & 82.3--89.6 & 89.4{\scriptsize$\,\pm\,$0.1} \\
\simclr & test set (oracle) & LP head, lr 0.01, 120 passes, label smoothing & 85.4--89.8 & 89.7{\scriptsize$\,\pm\,$0.2} \\
\addlinespace
BYOL & label split & LP head, lr 0.003, 60 passes, label smoothing & 44.1--92.0 & 91.3{\scriptsize$\,\pm\,$0.2} \\
BYOL & test set (oracle) & LP head, lr 0.003, 120 passes, label smoothing & 67.2--91.4 & 91.1{\scriptsize$\,\pm\,$0.0} \\
\addlinespace
\addlinespace
\supcon & label split & LP head, lr 0.003, 30 passes, none & 93.2--100.0 & 81.3{\scriptsize$\,\pm\,$0.3} \\
\supcon & test set (oracle) & LP head, lr 0.1, 240 passes, mixup & 80.9--87.3 & 87.1{\scriptsize$\,\pm\,$0.4} \\
\supcon & recipe of \simclr & -- & -- & 82.6{\scriptsize$\,\pm\,$0.1} \\
\addlinespace
\union & label split & LP head, lr 0.003, 120 passes, label smoothing & 89.6--100.0 & 82.1{\scriptsize$\,\pm\,$0.1} \\
\union & test set (oracle) & random head, lr 0.1, 240 passes, mixup & 79.7--87.4 & 86.5{\scriptsize$\,\pm\,$0.3} \\
\union & recipe of \simclr & -- & -- & 82.1{\scriptsize$\,\pm\,$0.2} \\
\addlinespace
\simclr{}$\to$\supcon & test set (oracle) & LP head, lr 0.01, 120 passes, mixup & 84.8--89.7 & 89.7{\scriptsize$\,\pm\,$0.1} \\
\simclr{}$\to$\supcon & recipe of \simclr & -- & -- & 89.0{\scriptsize$\,\pm\,$0.3} \\
\bottomrule
\end{tabular}

%% file: generated/tab_ftsearch_e100.tex
\begin{tabular}{lllcc}
\toprule
encoder & recipe chosen on & chosen recipe & range of the selection score over the grid & test accuracy \\
\midrule
\simclr & label split & LP head, lr 0.03, 120 passes, mixup & 78.8--86.4 & 87.5{\scriptsize$\,\pm\,$0.1} \\
\simclr & test set (oracle) & LP head, lr 0.03, 240 passes, mixup & 63.3--88.0 & 87.4{\scriptsize$\,\pm\,$0.4} \\
\addlinespace
\supcon & test set (oracle) & random head, lr 0.1, 120 passes, mixup & 80.6--87.1 & 86.8{\scriptsize$\,\pm\,$0.2} \\
\supcon & recipe of \simclr & -- & -- & 86.0{\scriptsize$\,\pm\,$0.3} \\
\addlinespace
\union & test set (oracle) & LP head, lr 0.03, 240 passes, mixup & 79.0--86.9 & 86.6{\scriptsize$\,\pm\,$0.2} \\
\union & recipe of \simclr & -- & -- & 85.7{\scriptsize$\,\pm\,$0.2} \\
\addlinespace
\supcon (1,000 held out) & label split & random head, lr 0.1, 240 passes, mixup & 76.4--84.7 & 87.0{\scriptsize$\,\pm\,$0.3} \\
\supcon (1,000 held out) & test set (oracle) & LP head, lr 0.1, 240 passes, mixup & 79.1--87.5 & 86.8{\scriptsize$\,\pm\,$0.2} \\
\addlinespace
\union (1,000 held out) & label split & LP head, lr 0.03, 240 passes, mixup & 76.7--85.2 & 86.2{\scriptsize$\,\pm\,$0.1} \\
\union (1,000 held out) & test set (oracle) & random head, lr 0.1, 240 passes, mixup & 82.0--87.0 & 86.2{\scriptsize$\,\pm\,$0.1} \\
\bottomrule
\end{tabular}

%% file: generated/tab_reg.tex
\begin{tabular}{lccccc}
\toprule
\supcon, 38,800 steps & seeds & LP-50k & LP-5k & $k$NN-50k (final) & $k$NN-50k (best checkpoint) \\
\midrule
default (weight decay $10^{\ensuremath{-}4}$) & 3 & 84.0{\scriptsize$\,\pm\,$0.2} & 81.5{\scriptsize$\,\pm\,$0.4} & 82.4{\scriptsize$\,\pm\,$0.2} & 82.4 \\
weight decay $5\times10^{\ensuremath{-}4}$ & 1 & 84.2 & 81.8 & 82.1 & 82.2 \\
weight decay $10^{\ensuremath{-}3}$ & 1 & 84.4 & 82.2 & 82.8 & 82.9 \\
stronger augmentation & 1 & 83.8 & 81.1 & 82.4 & 82.4 \\
weight decay $5\times10^{\ensuremath{-}4}$ + stronger augmentation & 1 & 83.4 & 80.7 & 81.9 & 81.9 \\
\bottomrule
\end{tabular}

%% file: generated/tab_r50.tex
\begin{tabular}{llrcccc}
\toprule
encoder & method & steps & learning rate & seeds & LP-50k & LP-5k \\
\midrule
ResNet-18 & \supcon & 900 & 0.25 & 3 & 79.7{\scriptsize$\,\pm\,$0.8} & 77.2{\scriptsize$\,\pm\,$0.6} \\
ResNet-18 & \supcon & 970 & 0.25 & 3 & 80.5{\scriptsize$\,\pm\,$0.4} & 77.8{\scriptsize$\,\pm\,$0.4} \\
ResNet-18 & \supcon & 9,700 & 0.25 & 5 & 84.1{\scriptsize$\,\pm\,$0.3} & 81.5{\scriptsize$\,\pm\,$0.5} \\
ResNet-18 & \supcon & 19,400 & 0.25 & 5 & 83.9{\scriptsize$\,\pm\,$0.3} & 81.5{\scriptsize$\,\pm\,$0.3} \\
ResNet-18 & \simclr & 970 & 0.25 & 3 & 67.1{\scriptsize$\,\pm\,$0.3} & 62.8{\scriptsize$\,\pm\,$0.4} \\
ResNet-18 & \simclr & 9,700 & 0.25 & 5 & 83.7{\scriptsize$\,\pm\,$0.2} & 81.3{\scriptsize$\,\pm\,$0.2} \\
ResNet-18 & \simclr & 19,400 & 0.25 & 5 & 87.8{\scriptsize$\,\pm\,$0.2} & 85.8{\scriptsize$\,\pm\,$0.2} \\
ResNet-50 & \supcon & 900 & 0.25 & 1 & 73.2 & 68.9 \\
ResNet-50 & \supcon & 900 & 0.05 & 1 & 58.8 & 54.5 \\
ResNet-50 & \supcon & 9,700 & 0.25 & 1 & 86.4 & 82.9 \\
ResNet-50 & \supcon & 19,400 & 0.25 & 3 & 85.7{\scriptsize$\,\pm\,$0.2} & 82.5{\scriptsize$\,\pm\,$0.2} \\
ResNet-50 & \simclr & 970 & 0.25 & 1 & 61.7 & 54.7 \\
ResNet-50 & \simclr & 9,700 & 0.25 & 1 & 85.8 & 82.6 \\
ResNet-50 & \simclr & 19,400 & 0.25 & 3 & 90.0{\scriptsize$\,\pm\,$0.1} & 87.8{\scriptsize$\,\pm\,$0.1} \\
\bottomrule
\end{tabular}

%% file: generated/tab_color.tex
\begin{tabular}{lcccccc}
\toprule
 & & \multicolumn{2}{c}{LP-50k accuracy} & \multicolumn{3}{c}{colour reliance} \\
\cmidrule(lr){3-4}\cmidrule(lr){5-7}
\simclr augmentation & seeds & colour test & gray test & CKA(histogram) & CKA(label) & histogram $R^2$ \\
\midrule
crop + flip & 1 & 60.9 & 24.5 & 0.57 & 0.16 & 0.64 \\
crop + flip + colour jitter & 1 & 75.9 & 38.2 & 0.47 & 0.28 & 0.48 \\
crop + flip + grayscale & 3 & 77.3{\scriptsize$\,\pm\,$0.4} & 75.8{\scriptsize$\,\pm\,$0.2} & 0.31 & 0.34 & 0.33 \\
crop + flip + colour jitter + grayscale (default) & 5 & 83.7{\scriptsize$\,\pm\,$0.2} & 82.6{\scriptsize$\,\pm\,$0.2} & 0.22 & 0.47 & 0.25 \\
\bottomrule
\end{tabular}

%% file: arxiv.bbl
\begin{thebibliography}{61}
\expandafter\ifx\csname natexlab\endcsname\relax\def\natexlab#1{#1}\fi
\providecommand{\url}[1]{\texttt{#1}}
\providecommand{\href}[2]{#2}
\providecommand{\path}[1]{#1}
\providecommand{\DOIprefix}{doi:}
\providecommand{\ArXivprefix}{arXiv:}
\providecommand{\URLprefix}{URL: }
\providecommand{\Pubmedprefix}{pmid:}
\providecommand{\doi}[1]{\href{http://dx.doi.org/#1}{\path{#1}}}
\providecommand{\Pubmed}[1]{\href{pmid:#1}{\path{#1}}}
\providecommand{\bibinfo}[2]{#2}
\ifx\xfnm\relax \def\xfnm[#1]{\unskip,\space#1}\fi
\bibitem[{Assran et~al.(2020)Assran, Ballas, Castrejon and
  Rabbat}]{assran2020suncet}
\bibinfo{author}{Assran, M.}, \bibinfo{author}{Ballas, N.},
  \bibinfo{author}{Castrejon, L.}, \bibinfo{author}{Rabbat, M.},
  \bibinfo{year}{2020}.
\newblock \bibinfo{title}{Supervision accelerates pre-training in contrastive
  semi-supervised learning of visual representations}, in:
  \bibinfo{booktitle}{NeurIPS 2020 Workshop on Self-Supervised Learning}.
\newblock \bibinfo{note}{ArXiv:2006.10803}.
\bibitem[{Assran et~al.(2021)Assran, Caron, Misra, Bojanowski, Joulin, Ballas
  and Rabbat}]{assran2021paws}
\bibinfo{author}{Assran, M.}, \bibinfo{author}{Caron, M.},
  \bibinfo{author}{Misra, I.}, \bibinfo{author}{Bojanowski, P.},
  \bibinfo{author}{Joulin, A.}, \bibinfo{author}{Ballas, N.},
  \bibinfo{author}{Rabbat, M.}, \bibinfo{year}{2021}.
\newblock \bibinfo{title}{Semi-supervised learning of visual features by
  non-parametrically predicting view assignments with support samples}, in:
  \bibinfo{booktitle}{IEEE/CVF International Conference on Computer Vision
  (ICCV)}.
\bibitem[{Benato et~al.(2023)Benato, Falcão and Telea}]{Benato2023Linking}
\bibinfo{author}{Benato, B.C.}, \bibinfo{author}{Falcão, A.X.},
  \bibinfo{author}{Telea, A.C.}, \bibinfo{year}{2023}.
\newblock \bibinfo{title}{{Linking data separation, visual separation, and
  classifier performance using pseudo-labeling by contrastive learning}}, in:
  \bibinfo{booktitle}{Proceedings of the 18th International Joint Conference on
  Computer Vision, Imaging and Computer Graphics Theory and Applications
  (VISIGRAPP)}, \bibinfo{publisher}{SciTePress}.
\newblock \DOIprefix\doi{10.5220/0011856300003417}.
\bibitem[{Berthelot et~al.(2019)Berthelot, Carlini, Goodfellow, Papernot,
  Oliver and Raffel}]{berthelot2019mixmatch}
\bibinfo{author}{Berthelot, D.}, \bibinfo{author}{Carlini, N.},
  \bibinfo{author}{Goodfellow, I.}, \bibinfo{author}{Papernot, N.},
  \bibinfo{author}{Oliver, A.}, \bibinfo{author}{Raffel, C.},
  \bibinfo{year}{2019}.
\newblock \bibinfo{title}{{MixMatch}: A holistic approach to semi-supervised
  learning}, in: \bibinfo{booktitle}{Advances in Neural Information Processing
  Systems (NeurIPS)}.
\bibitem[{Cai et~al.(2022)Cai, Ravichandran, Favaro, Wang, Modolo, Bhotika, Tu
  and Soatto}]{Cai2022SemiViT}
\bibinfo{author}{Cai, Z.}, \bibinfo{author}{Ravichandran, A.},
  \bibinfo{author}{Favaro, P.}, \bibinfo{author}{Wang, M.},
  \bibinfo{author}{Modolo, D.}, \bibinfo{author}{Bhotika, R.},
  \bibinfo{author}{Tu, Z.}, \bibinfo{author}{Soatto, S.}, \bibinfo{year}{2022}.
\newblock \bibinfo{title}{{Semi-supervised Vision Transformers at Scale}}, in:
  \bibinfo{booktitle}{Advances in Neural Information Processing Systems 35
  (NeurIPS)}, pp. \bibinfo{pages}{25697--25710}.
\newblock \DOIprefix\doi{10.52202/068431-1863}.
\bibitem[{Chen et~al.(2022)Chen, Fu, Narayan, Zhang, Song, Fatahalian and
  R{\'e}}]{chen2022perfectly}
\bibinfo{author}{Chen, M.F.}, \bibinfo{author}{Fu, D.Y.},
  \bibinfo{author}{Narayan, A.}, \bibinfo{author}{Zhang, M.},
  \bibinfo{author}{Song, Z.}, \bibinfo{author}{Fatahalian, K.},
  \bibinfo{author}{R{\'e}, C.}, \bibinfo{year}{2022}.
\newblock \bibinfo{title}{Perfectly balanced: Improving transfer and robustness
  of supervised contrastive learning}, in: \bibinfo{booktitle}{International
  Conference on Machine Learning (ICML)}, pp. \bibinfo{pages}{3090--3122}.
\bibitem[{Chen et~al.(2020a)Chen, Kornblith, Norouzi and
  Hinton}]{chen2020simclr}
\bibinfo{author}{Chen, T.}, \bibinfo{author}{Kornblith, S.},
  \bibinfo{author}{Norouzi, M.}, \bibinfo{author}{Hinton, G.},
  \bibinfo{year}{2020}a.
\newblock \bibinfo{title}{A simple framework for contrastive learning of visual
  representations}, in: \bibinfo{booktitle}{International Conference on Machine
  Learning (ICML)}.
\bibitem[{Chen et~al.(2020b)Chen, Kornblith, Swersky, Norouzi and
  Hinton}]{chen2020simclrv2}
\bibinfo{author}{Chen, T.}, \bibinfo{author}{Kornblith, S.},
  \bibinfo{author}{Swersky, K.}, \bibinfo{author}{Norouzi, M.},
  \bibinfo{author}{Hinton, G.}, \bibinfo{year}{2020}b.
\newblock \bibinfo{title}{Big self-supervised models are strong semi-supervised
  learners}, in: \bibinfo{booktitle}{Advances in Neural Information Processing
  Systems (NeurIPS)}, pp. \bibinfo{pages}{22243--22255}.
\bibitem[{Chen et~al.(2021)Chen, Luo and Li}]{chen2021intriguing}
\bibinfo{author}{Chen, T.}, \bibinfo{author}{Luo, C.}, \bibinfo{author}{Li,
  L.}, \bibinfo{year}{2021}.
\newblock \bibinfo{title}{Intriguing properties of contrastive losses}, in:
  \bibinfo{booktitle}{Advances in Neural Information Processing Systems
  (NeurIPS)}, pp. \bibinfo{pages}{11834--11845}.
\bibitem[{Chen et~al.(2020c)Chen, Fan, Girshick and He}]{chen2020mocov2}
\bibinfo{author}{Chen, X.}, \bibinfo{author}{Fan, H.},
  \bibinfo{author}{Girshick, R.}, \bibinfo{author}{He, K.},
  \bibinfo{year}{2020}c.
\newblock \bibinfo{title}{Improved baselines with momentum contrastive
  learning}.
\newblock \bibinfo{journal}{arXiv preprint arXiv:2003.04297}
  \DOIprefix\doi{10.48550/arXiv.2003.04297}.
\bibitem[{Chen and He(2021)}]{chen2021simsiam}
\bibinfo{author}{Chen, X.}, \bibinfo{author}{He, K.}, \bibinfo{year}{2021}.
\newblock \bibinfo{title}{Exploring simple siamese representation learning},
  in: \bibinfo{booktitle}{IEEE/CVF Conference on Computer Vision and Pattern
  Recognition (CVPR)}.
\bibitem[{Coates et~al.(2011)Coates, Ng and Lee}]{coates2011analysis}
\bibinfo{author}{Coates, A.}, \bibinfo{author}{Ng, A.Y.}, \bibinfo{author}{Lee,
  H.}, \bibinfo{year}{2011}.
\newblock \bibinfo{title}{An analysis of single-layer networks in unsupervised
  feature learning}, in: \bibinfo{booktitle}{International Conference on
  Artificial Intelligence and Statistics (AISTATS)}, pp.
  \bibinfo{pages}{215--223}.
\bibitem[{Cole et~al.(2022)Cole, Yang, Wilber, Mac~Aodha and
  Belongie}]{cole2022when}
\bibinfo{author}{Cole, E.}, \bibinfo{author}{Yang, X.},
  \bibinfo{author}{Wilber, K.}, \bibinfo{author}{Mac~Aodha, O.},
  \bibinfo{author}{Belongie, S.}, \bibinfo{year}{2022}.
\newblock \bibinfo{title}{When does contrastive visual representation learning
  work?}, in: \bibinfo{booktitle}{IEEE/CVF Conference on Computer Vision and
  Pattern Recognition (CVPR)}.
\bibitem[{da~Costa et~al.(2022)da~Costa, Fini, Nabi, Sebe and
  Ricci}]{dacosta2022sololearn}
\bibinfo{author}{da~Costa, V.G.T.}, \bibinfo{author}{Fini, E.},
  \bibinfo{author}{Nabi, M.}, \bibinfo{author}{Sebe, N.},
  \bibinfo{author}{Ricci, E.}, \bibinfo{year}{2022}.
\newblock \bibinfo{title}{solo-learn: A library of self-supervised methods for
  visual representation learning}.
\newblock \bibinfo{journal}{Journal of Machine Learning Research}
  \bibinfo{volume}{23}, \bibinfo{pages}{1--6}.
\bibitem[{Cubuk et~al.(2020)Cubuk, Zoph, Shlens and Le}]{cubuk2020randaugment}
\bibinfo{author}{Cubuk, E.D.}, \bibinfo{author}{Zoph, B.},
  \bibinfo{author}{Shlens, J.}, \bibinfo{author}{Le, Q.V.},
  \bibinfo{year}{2020}.
\newblock \bibinfo{title}{{RandAugment}: Practical automated data augmentation
  with a reduced search space}, in: \bibinfo{booktitle}{IEEE/CVF Conference on
  Computer Vision and Pattern Recognition Workshops (CVPRW)}.
\bibitem[{Dehghani et~al.(2022)Dehghani, Arnab, Beyer, Vaswani and
  Tay}]{dehghani2022efficiency}
\bibinfo{author}{Dehghani, M.}, \bibinfo{author}{Arnab, A.},
  \bibinfo{author}{Beyer, L.}, \bibinfo{author}{Vaswani, A.},
  \bibinfo{author}{Tay, Y.}, \bibinfo{year}{2022}.
\newblock \bibinfo{title}{The efficiency misnomer}, in:
  \bibinfo{booktitle}{International Conference on Learning Representations
  (ICLR)}.
\bibitem[{Efron and Tibshirani(1993)}]{efron1993bootstrap}
\bibinfo{author}{Efron, B.}, \bibinfo{author}{Tibshirani, R.J.},
  \bibinfo{year}{1993}.
\newblock \bibinfo{title}{An Introduction to the Bootstrap}.
\newblock \bibinfo{publisher}{Chapman and Hall/CRC}.
\bibitem[{Fini et~al.(2023)Fini, Astolfi, Alahari, Alameda-Pineda, Mairal, Nabi
  and Ricci}]{fini2023semi}
\bibinfo{author}{Fini, E.}, \bibinfo{author}{Astolfi, P.},
  \bibinfo{author}{Alahari, K.}, \bibinfo{author}{Alameda-Pineda, X.},
  \bibinfo{author}{Mairal, J.}, \bibinfo{author}{Nabi, M.},
  \bibinfo{author}{Ricci, E.}, \bibinfo{year}{2023}.
\newblock \bibinfo{title}{Semi-supervised learning made simple with
  self-supervised clustering}, in: \bibinfo{booktitle}{IEEE/CVF Conference on
  Computer Vision and Pattern Recognition (CVPR)}, pp.
  \bibinfo{pages}{3187--3197}.
\bibitem[{Galanti et~al.(2022)Galanti, Gy{\"o}rgy and Hutter}]{galanti2022role}
\bibinfo{author}{Galanti, T.}, \bibinfo{author}{Gy{\"o}rgy, A.},
  \bibinfo{author}{Hutter, M.}, \bibinfo{year}{2022}.
\newblock \bibinfo{title}{On the role of neural collapse in transfer learning},
  in: \bibinfo{booktitle}{International Conference on Learning Representations
  (ICLR)}.
\bibitem[{Geirhos et~al.(2020)Geirhos, Jacobsen, Michaelis, Zemel, Brendel,
  Bethge and Wichmann}]{geirhos2020shortcut}
\bibinfo{author}{Geirhos, R.}, \bibinfo{author}{Jacobsen, J.H.},
  \bibinfo{author}{Michaelis, C.}, \bibinfo{author}{Zemel, R.},
  \bibinfo{author}{Brendel, W.}, \bibinfo{author}{Bethge, M.},
  \bibinfo{author}{Wichmann, F.A.}, \bibinfo{year}{2020}.
\newblock \bibinfo{title}{Shortcut learning in deep neural networks}.
\newblock \bibinfo{journal}{Nature Machine Intelligence} \bibinfo{volume}{2},
  \bibinfo{pages}{665--673}.
\bibitem[{Graf et~al.(2021)Graf, Hofer, Niethammer and
  Kwitt}]{graf2021dissecting}
\bibinfo{author}{Graf, F.}, \bibinfo{author}{Hofer, C.},
  \bibinfo{author}{Niethammer, M.}, \bibinfo{author}{Kwitt, R.},
  \bibinfo{year}{2021}.
\newblock \bibinfo{title}{Dissecting supervised contrastive learning}, in:
  \bibinfo{booktitle}{International Conference on Machine Learning (ICML)}, pp.
  \bibinfo{pages}{3821--3830}.
\bibitem[{Grill et~al.(2020)Grill, Strub, Altch{\'e}, Tallec, Richemond,
  Buchatskaya, Doersch, Pires, Guo, Azar, Piot, Kavukcuoglu, Munos and
  Valko}]{grill2020byol}
\bibinfo{author}{Grill, J.B.}, \bibinfo{author}{Strub, F.},
  \bibinfo{author}{Altch{\'e}, F.}, \bibinfo{author}{Tallec, C.},
  \bibinfo{author}{Richemond, P.H.}, \bibinfo{author}{Buchatskaya, E.},
  \bibinfo{author}{Doersch, C.}, \bibinfo{author}{Pires, B.A.},
  \bibinfo{author}{Guo, Z.D.}, \bibinfo{author}{Azar, M.G.},
  \bibinfo{author}{Piot, B.}, \bibinfo{author}{Kavukcuoglu, K.},
  \bibinfo{author}{Munos, R.}, \bibinfo{author}{Valko, M.},
  \bibinfo{year}{2020}.
\newblock \bibinfo{title}{Bootstrap your own latent: A new approach to
  self-supervised learning}, in: \bibinfo{booktitle}{Advances in Neural
  Information Processing Systems (NeurIPS)}.
\bibitem[{Hacohen et~al.(2022)Hacohen, Dekel and Weinshall}]{hacohen2022active}
\bibinfo{author}{Hacohen, G.}, \bibinfo{author}{Dekel, A.},
  \bibinfo{author}{Weinshall, D.}, \bibinfo{year}{2022}.
\newblock \bibinfo{title}{Active learning on a budget: Opposite strategies suit
  high and low budgets}, in: \bibinfo{booktitle}{International Conference on
  Machine Learning (ICML)}, pp. \bibinfo{pages}{8175--8195}.
\bibitem[{He et~al.(2020)He, Fan, Wu, Xie and Girshick}]{he2020moco}
\bibinfo{author}{He, K.}, \bibinfo{author}{Fan, H.}, \bibinfo{author}{Wu, Y.},
  \bibinfo{author}{Xie, S.}, \bibinfo{author}{Girshick, R.},
  \bibinfo{year}{2020}.
\newblock \bibinfo{title}{Momentum contrast for unsupervised visual
  representation learning}, in: \bibinfo{booktitle}{IEEE/CVF Conference on
  Computer Vision and Pattern Recognition (CVPR)}, pp.
  \bibinfo{pages}{9729--9738}.
\bibitem[{He et~al.(2016)He, Zhang, Ren and Sun}]{he2016resnet}
\bibinfo{author}{He, K.}, \bibinfo{author}{Zhang, X.}, \bibinfo{author}{Ren,
  S.}, \bibinfo{author}{Sun, J.}, \bibinfo{year}{2016}.
\newblock \bibinfo{title}{Deep residual learning for image recognition}, in:
  \bibinfo{booktitle}{IEEE/CVF Conference on Computer Vision and Pattern
  Recognition (CVPR)}.
\bibitem[{H{\'e}naff et~al.(2020)H{\'e}naff, Srinivas, De~Fauw, Razavi,
  Doersch, Eslami and van~den Oord}]{henaff2020data}
\bibinfo{author}{H{\'e}naff, O.J.}, \bibinfo{author}{Srinivas, A.},
  \bibinfo{author}{De~Fauw, J.}, \bibinfo{author}{Razavi, A.},
  \bibinfo{author}{Doersch, C.}, \bibinfo{author}{Eslami, S.M.A.},
  \bibinfo{author}{van~den Oord, A.}, \bibinfo{year}{2020}.
\newblock \bibinfo{title}{Data-efficient image recognition with contrastive
  predictive coding}, in: \bibinfo{booktitle}{International Conference on
  Machine Learning (ICML)}, pp. \bibinfo{pages}{4182--4192}.
\bibitem[{Holm(1979)}]{holm1979simple}
\bibinfo{author}{Holm, S.}, \bibinfo{year}{1979}.
\newblock \bibinfo{title}{A simple sequentially rejective multiple test
  procedure}.
\newblock \bibinfo{journal}{Scandinavian Journal of Statistics}
  \bibinfo{volume}{6}, \bibinfo{pages}{65--70}.
\bibitem[{Hui et~al.(2022)Hui, Belkin and Nakkiran}]{hui2022limitations}
\bibinfo{author}{Hui, L.}, \bibinfo{author}{Belkin, M.},
  \bibinfo{author}{Nakkiran, P.}, \bibinfo{year}{2022}.
\newblock \bibinfo{title}{Limitations of neural collapse for understanding
  generalization in deep learning}.
\newblock \bibinfo{journal}{arXiv preprint arXiv:2202.08384}
  \DOIprefix\doi{10.48550/arXiv.2202.08384}.
\bibitem[{Inoue and Goto(2020)}]{inoue2020semi}
\bibinfo{author}{Inoue, N.}, \bibinfo{author}{Goto, K.}, \bibinfo{year}{2020}.
\newblock \bibinfo{title}{Semi-supervised contrastive learning with generalized
  contrastive loss and its application to speaker recognition}, in:
  \bibinfo{booktitle}{Asia-Pacific Signal and Information Processing
  Association Annual Summit and Conference (APSIPA ASC)}.
\newblock \DOIprefix\doi{10.48550/arXiv.2006.04326}. \bibinfo{note}{preprint
  arXiv:2006.04326}.
\bibitem[{Islam et~al.(2021)Islam, Chen, Panda, Karlinsky, Radke and
  Feris}]{islam2021broad}
\bibinfo{author}{Islam, A.}, \bibinfo{author}{Chen, C.F.},
  \bibinfo{author}{Panda, R.}, \bibinfo{author}{Karlinsky, L.},
  \bibinfo{author}{Radke, R.}, \bibinfo{author}{Feris, R.},
  \bibinfo{year}{2021}.
\newblock \bibinfo{title}{A broad study on the transferability of visual
  representations with contrastive learning}, in: \bibinfo{booktitle}{IEEE/CVF
  International Conference on Computer Vision (ICCV)}, pp.
  \bibinfo{pages}{8845--8855}.
\bibitem[{Khosla et~al.(2020)Khosla, Teterwak, Wang, Sarna, Tian, Isola,
  Maschinot, Liu and Krishnan}]{khosla2020supcon}
\bibinfo{author}{Khosla, P.}, \bibinfo{author}{Teterwak, P.},
  \bibinfo{author}{Wang, C.}, \bibinfo{author}{Sarna, A.},
  \bibinfo{author}{Tian, Y.}, \bibinfo{author}{Isola, P.},
  \bibinfo{author}{Maschinot, A.}, \bibinfo{author}{Liu, C.},
  \bibinfo{author}{Krishnan, D.}, \bibinfo{year}{2020}.
\newblock \bibinfo{title}{Supervised contrastive learning}, in:
  \bibinfo{booktitle}{Advances in Neural Information Processing Systems
  (NeurIPS)}, pp. \bibinfo{pages}{18661--18673}.
\bibitem[{Kornblith et~al.(2021)Kornblith, Chen, Lee and
  Norouzi}]{kornblith2021better}
\bibinfo{author}{Kornblith, S.}, \bibinfo{author}{Chen, T.},
  \bibinfo{author}{Lee, H.}, \bibinfo{author}{Norouzi, M.},
  \bibinfo{year}{2021}.
\newblock \bibinfo{title}{Why do better loss functions lead to less
  transferable features?}, in: \bibinfo{booktitle}{Advances in Neural
  Information Processing Systems (NeurIPS)}, pp. \bibinfo{pages}{28648--28662}.
\bibitem[{Kornblith et~al.(2019)Kornblith, Norouzi, Lee and
  Hinton}]{kornblith2019cka}
\bibinfo{author}{Kornblith, S.}, \bibinfo{author}{Norouzi, M.},
  \bibinfo{author}{Lee, H.}, \bibinfo{author}{Hinton, G.},
  \bibinfo{year}{2019}.
\newblock \bibinfo{title}{Similarity of neural network representations
  revisited}, in: \bibinfo{booktitle}{International Conference on Machine
  Learning (ICML)}.
\bibitem[{Krizhevsky(2009)}]{krizhevsky2009cifar}
\bibinfo{author}{Krizhevsky, A.}, \bibinfo{year}{2009}.
\newblock \bibinfo{title}{Learning Multiple Layers of Features from Tiny
  Images}.
\newblock \bibinfo{type}{Technical Report}. University of Toronto.
\bibitem[{Kumar et~al.(2022)Kumar, Raghunathan, Jones, Ma and
  Liang}]{kumar2022lpft}
\bibinfo{author}{Kumar, A.}, \bibinfo{author}{Raghunathan, A.},
  \bibinfo{author}{Jones, R.}, \bibinfo{author}{Ma, T.},
  \bibinfo{author}{Liang, P.}, \bibinfo{year}{2022}.
\newblock \bibinfo{title}{Fine-tuning can distort pretrained features and
  underperform out-of-distribution}, in: \bibinfo{booktitle}{International
  Conference on Learning Representations (ICLR)}.
\bibitem[{Le and Yang(2015)}]{le2015tiny}
\bibinfo{author}{Le, Y.}, \bibinfo{author}{Yang, X.}, \bibinfo{year}{2015}.
\newblock \bibinfo{title}{Tiny {ImageNet} visual recognition challenge}.
\newblock \bibinfo{howpublished}{Stanford CS231N course project report}.
\bibitem[{Li et~al.(2021)Li, Xiong and Hoi}]{li2021comatch}
\bibinfo{author}{Li, J.}, \bibinfo{author}{Xiong, C.}, \bibinfo{author}{Hoi,
  S.C.H.}, \bibinfo{year}{2021}.
\newblock \bibinfo{title}{{CoMatch}: Semi-supervised learning with contrastive
  graph regularization}, in: \bibinfo{booktitle}{IEEE/CVF International
  Conference on Computer Vision (ICCV)}, pp. \bibinfo{pages}{9475--9484}.
\bibitem[{Li et~al.(2020)Li, Yumer and Ramanan}]{li2020budgeted}
\bibinfo{author}{Li, M.}, \bibinfo{author}{Yumer, E.},
  \bibinfo{author}{Ramanan, D.}, \bibinfo{year}{2020}.
\newblock \bibinfo{title}{Budgeted training: Rethinking deep neural network
  training under resource constraints}, in: \bibinfo{booktitle}{International
  Conference on Learning Representations (ICLR)}.
\bibitem[{Liu et~al.(2022)Liu, HaoChen, Gaidon and Ma}]{liu2022self}
\bibinfo{author}{Liu, H.}, \bibinfo{author}{HaoChen, J.Z.},
  \bibinfo{author}{Gaidon, A.}, \bibinfo{author}{Ma, T.}, \bibinfo{year}{2022}.
\newblock \bibinfo{title}{Self-supervised learning is more robust to dataset
  imbalance}, in: \bibinfo{booktitle}{International Conference on Learning
  Representations (ICLR)}.
\bibitem[{Newell and Deng(2020)}]{newell2020useful}
\bibinfo{author}{Newell, A.}, \bibinfo{author}{Deng, J.}, \bibinfo{year}{2020}.
\newblock \bibinfo{title}{How useful is self-supervised pretraining for visual
  tasks?}, in: \bibinfo{booktitle}{IEEE/CVF Conference on Computer Vision and
  Pattern Recognition (CVPR)}, pp. \bibinfo{pages}{7345--7354}.
\bibitem[{Oliver et~al.(2018)Oliver, Odena, Raffel, Cubuk and
  Goodfellow}]{oliver2018realistic}
\bibinfo{author}{Oliver, A.}, \bibinfo{author}{Odena, A.},
  \bibinfo{author}{Raffel, C.}, \bibinfo{author}{Cubuk, E.D.},
  \bibinfo{author}{Goodfellow, I.}, \bibinfo{year}{2018}.
\newblock \bibinfo{title}{Realistic evaluation of deep semi-supervised learning
  algorithms}, in: \bibinfo{booktitle}{Advances in Neural Information
  Processing Systems (NeurIPS)}.
\bibitem[{Papyan et~al.(2020)Papyan, Han and Donoho}]{papyan2020neural}
\bibinfo{author}{Papyan, V.}, \bibinfo{author}{Han, X.Y.},
  \bibinfo{author}{Donoho, D.L.}, \bibinfo{year}{2020}.
\newblock \bibinfo{title}{Prevalence of neural collapse during the terminal
  phase of deep learning training}.
\newblock \bibinfo{journal}{Proceedings of the National Academy of Sciences}
  \bibinfo{volume}{117}, \bibinfo{pages}{24652--24663}.
\bibitem[{Robinson et~al.(2021)Robinson, Sun, Yu, Batmanghelich, Jegelka and
  Sra}]{robinson2021can}
\bibinfo{author}{Robinson, J.}, \bibinfo{author}{Sun, L.}, \bibinfo{author}{Yu,
  K.}, \bibinfo{author}{Batmanghelich, K.}, \bibinfo{author}{Jegelka, S.},
  \bibinfo{author}{Sra, S.}, \bibinfo{year}{2021}.
\newblock \bibinfo{title}{Can contrastive learning avoid shortcut solutions?},
  in: \bibinfo{booktitle}{Advances in Neural Information Processing Systems
  (NeurIPS)}, pp. \bibinfo{pages}{4974--4986}.
\bibitem[{Schuirmann(1987)}]{schuirmann1987comparison}
\bibinfo{author}{Schuirmann, D.J.}, \bibinfo{year}{1987}.
\newblock \bibinfo{title}{A comparison of the two one-sided tests procedure and
  the power approach for assessing the equivalence of average bioavailability}.
\newblock \bibinfo{journal}{Journal of Pharmacokinetics and Biopharmaceutics}
  \bibinfo{volume}{15}, \bibinfo{pages}{657--680}.
\bibitem[{Sener and Savarese(2018)}]{sener2018coreset}
\bibinfo{author}{Sener, O.}, \bibinfo{author}{Savarese, S.},
  \bibinfo{year}{2018}.
\newblock \bibinfo{title}{Active learning for convolutional neural networks: A
  core-set approach}, in: \bibinfo{booktitle}{International Conference on
  Learning Representations (ICLR)}.
\bibitem[{Sohn et~al.(2020)Sohn, Berthelot, Li, Zhang, Carlini, Cubuk, Kurakin,
  Zhang and Raffel}]{sohn2020fixmatch}
\bibinfo{author}{Sohn, K.}, \bibinfo{author}{Berthelot, D.},
  \bibinfo{author}{Li, C.L.}, \bibinfo{author}{Zhang, Z.},
  \bibinfo{author}{Carlini, N.}, \bibinfo{author}{Cubuk, E.D.},
  \bibinfo{author}{Kurakin, A.}, \bibinfo{author}{Zhang, H.},
  \bibinfo{author}{Raffel, C.}, \bibinfo{year}{2020}.
\newblock \bibinfo{title}{{FixMatch}: Simplifying semi-supervised learning with
  consistency and confidence}, in: \bibinfo{booktitle}{Advances in Neural
  Information Processing Systems (NeurIPS)}.
\bibitem[{Sorscher et~al.(2022)Sorscher, Geirhos, Shekhar, Ganguli and
  Morcos}]{sorscher2022beyond}
\bibinfo{author}{Sorscher, B.}, \bibinfo{author}{Geirhos, R.},
  \bibinfo{author}{Shekhar, S.}, \bibinfo{author}{Ganguli, S.},
  \bibinfo{author}{Morcos, A.S.}, \bibinfo{year}{2022}.
\newblock \bibinfo{title}{Beyond neural scaling laws: Beating power law scaling
  via data pruning}, in: \bibinfo{booktitle}{Advances in Neural Information
  Processing Systems (NeurIPS)}, pp. \bibinfo{pages}{19523--19536}.
\bibitem[{Szegedy et~al.(2016)Szegedy, Vanhoucke, Ioffe, Shlens and
  Wojna}]{szegedy2016rethinking}
\bibinfo{author}{Szegedy, C.}, \bibinfo{author}{Vanhoucke, V.},
  \bibinfo{author}{Ioffe, S.}, \bibinfo{author}{Shlens, J.},
  \bibinfo{author}{Wojna, Z.}, \bibinfo{year}{2016}.
\newblock \bibinfo{title}{Rethinking the inception architecture for computer
  vision}, in: \bibinfo{booktitle}{IEEE/CVF Conference on Computer Vision and
  Pattern Recognition (CVPR)}, pp. \bibinfo{pages}{2818--2826}.
\bibitem[{Wang et~al.(2022)Wang, Chen, Fan, Sun, Tao, Hou, Wang, Yang, Zhou,
  Guo, Qi, Wu, Li, Nakamura, Ye, Savvides, Raj, Shinozaki, Schiele, Wang, Xie
  and Zhang}]{wang2022usb}
\bibinfo{author}{Wang, Y.}, \bibinfo{author}{Chen, H.}, \bibinfo{author}{Fan,
  Y.}, \bibinfo{author}{Sun, W.}, \bibinfo{author}{Tao, R.},
  \bibinfo{author}{Hou, W.}, \bibinfo{author}{Wang, R.}, \bibinfo{author}{Yang,
  L.}, \bibinfo{author}{Zhou, Z.}, \bibinfo{author}{Guo, L.Z.},
  \bibinfo{author}{Qi, H.}, \bibinfo{author}{Wu, Z.}, \bibinfo{author}{Li,
  Y.F.}, \bibinfo{author}{Nakamura, S.}, \bibinfo{author}{Ye, W.},
  \bibinfo{author}{Savvides, M.}, \bibinfo{author}{Raj, B.},
  \bibinfo{author}{Shinozaki, T.}, \bibinfo{author}{Schiele, B.},
  \bibinfo{author}{Wang, J.}, \bibinfo{author}{Xie, X.},
  \bibinfo{author}{Zhang, Y.}, \bibinfo{year}{2022}.
\newblock \bibinfo{title}{{USB}: A unified semi-supervised learning benchmark
  for classification}, in: \bibinfo{booktitle}{Advances in Neural Information
  Processing Systems (NeurIPS), Datasets and Benchmarks Track}, pp.
  \bibinfo{pages}{3938--3961}.
\bibitem[{Wu et~al.(2018)Wu, Xiong, Yu and Lin}]{wu2018instance}
\bibinfo{author}{Wu, Z.}, \bibinfo{author}{Xiong, Y.}, \bibinfo{author}{Yu,
  S.X.}, \bibinfo{author}{Lin, D.}, \bibinfo{year}{2018}.
\newblock \bibinfo{title}{Unsupervised feature learning via non-parametric
  instance discrimination}, in: \bibinfo{booktitle}{IEEE/CVF Conference on
  Computer Vision and Pattern Recognition (CVPR)}.
\bibitem[{Xue et~al.(2023)Xue, Joshi, Gan, Chen and
  Mirzasoleiman}]{xue2023which}
\bibinfo{author}{Xue, Y.}, \bibinfo{author}{Joshi, S.}, \bibinfo{author}{Gan,
  E.}, \bibinfo{author}{Chen, P.Y.}, \bibinfo{author}{Mirzasoleiman, B.},
  \bibinfo{year}{2023}.
\newblock \bibinfo{title}{Which features are learnt by contrastive learning?
  {O}n the role of simplicity bias in class collapse and feature suppression},
  in: \bibinfo{booktitle}{International Conference on Machine Learning (ICML)},
  pp. \bibinfo{pages}{38938--38970}.
\bibitem[{Yang et~al.(2022)Yang, Wu, Zhang, Jiang, Liu, Zheng, Zhang, Wang and
  Zeng}]{yang2022classaware}
\bibinfo{author}{Yang, F.}, \bibinfo{author}{Wu, K.}, \bibinfo{author}{Zhang,
  S.}, \bibinfo{author}{Jiang, G.}, \bibinfo{author}{Liu, Y.},
  \bibinfo{author}{Zheng, F.}, \bibinfo{author}{Zhang, W.},
  \bibinfo{author}{Wang, C.}, \bibinfo{author}{Zeng, L.}, \bibinfo{year}{2022}.
\newblock \bibinfo{title}{Class-aware contrastive semi-supervised learning},
  in: \bibinfo{booktitle}{IEEE/CVF Conference on Computer Vision and Pattern
  Recognition (CVPR)}, pp. \bibinfo{pages}{14421--14430}.
\bibitem[{Yang and Xu(2020)}]{yang2020rethinking}
\bibinfo{author}{Yang, Y.}, \bibinfo{author}{Xu, Z.}, \bibinfo{year}{2020}.
\newblock \bibinfo{title}{Rethinking the value of labels for improving
  class-imbalanced learning}, in: \bibinfo{booktitle}{Advances in Neural
  Information Processing Systems (NeurIPS)}, pp. \bibinfo{pages}{19290--19301}.
\bibitem[{Yehuda et~al.(2022)Yehuda, Dekel, Hacohen and
  Weinshall}]{yehuda2022active}
\bibinfo{author}{Yehuda, O.}, \bibinfo{author}{Dekel, A.},
  \bibinfo{author}{Hacohen, G.}, \bibinfo{author}{Weinshall, D.},
  \bibinfo{year}{2022}.
\newblock \bibinfo{title}{Active learning through a covering lens}, in:
  \bibinfo{booktitle}{Advances in Neural Information Processing Systems
  (NeurIPS)}, pp. \bibinfo{pages}{22354--22367}.
\bibitem[{Zhai et~al.(2019)Zhai, Oliver, Kolesnikov and Beyer}]{zhai2019s4l}
\bibinfo{author}{Zhai, X.}, \bibinfo{author}{Oliver, A.},
  \bibinfo{author}{Kolesnikov, A.}, \bibinfo{author}{Beyer, L.},
  \bibinfo{year}{2019}.
\newblock \bibinfo{title}{{S4L}: Self-supervised semi-supervised learning}, in:
  \bibinfo{booktitle}{IEEE/CVF International Conference on Computer Vision
  (ICCV)}.
\bibitem[{Zhang et~al.(2018)Zhang, Cisse, Dauphin and
  Lopez-Paz}]{zhang2018mixup}
\bibinfo{author}{Zhang, H.}, \bibinfo{author}{Cisse, M.},
  \bibinfo{author}{Dauphin, Y.N.}, \bibinfo{author}{Lopez-Paz, D.},
  \bibinfo{year}{2018}.
\newblock \bibinfo{title}{mixup: Beyond empirical risk minimization}, in:
  \bibinfo{booktitle}{International Conference on Learning Representations
  (ICLR)}.
\bibitem[{Zhang et~al.(2023)Zhang, Zhang, Li, Qiu, Xu and
  Tian}]{Zhang2021CoCalibration}
\bibinfo{author}{Zhang, Y.}, \bibinfo{author}{Zhang, X.}, \bibinfo{author}{Li,
  J.}, \bibinfo{author}{Qiu, R.C.}, \bibinfo{author}{Xu, H.},
  \bibinfo{author}{Tian, Q.}, \bibinfo{year}{2023}.
\newblock \bibinfo{title}{{Semi-supervised Contrastive Learning with Similarity
  Co-calibration}}.
\newblock \bibinfo{journal}{IEEE Transactions on Multimedia}
  \bibinfo{volume}{25}, \bibinfo{pages}{1749--1759}.
\newblock \DOIprefix\doi{10.1109/TMM.2022.3158069}.
\bibitem[{Zhao et~al.(2021)Zhao, Wu, Lau and Lin}]{zhao2021what}
\bibinfo{author}{Zhao, N.}, \bibinfo{author}{Wu, Z.}, \bibinfo{author}{Lau,
  R.W.H.}, \bibinfo{author}{Lin, S.}, \bibinfo{year}{2021}.
\newblock \bibinfo{title}{What makes instance discrimination good for transfer
  learning?}, in: \bibinfo{booktitle}{International Conference on Learning
  Representations (ICLR)}.
\bibitem[{Zheng et~al.(2023)Zheng, Liu, Lai and Prakash}]{zheng2023coverage}
\bibinfo{author}{Zheng, H.}, \bibinfo{author}{Liu, R.}, \bibinfo{author}{Lai,
  F.}, \bibinfo{author}{Prakash, A.}, \bibinfo{year}{2023}.
\newblock \bibinfo{title}{Coverage-centric coreset selection for high pruning
  rates}, in: \bibinfo{booktitle}{International Conference on Learning
  Representations (ICLR)}.
\bibitem[{Zheng et~al.(2022)Zheng, You, Huang, Wang, Qian and
  Xu}]{zheng2022simmatch}
\bibinfo{author}{Zheng, M.}, \bibinfo{author}{You, S.}, \bibinfo{author}{Huang,
  L.}, \bibinfo{author}{Wang, F.}, \bibinfo{author}{Qian, C.},
  \bibinfo{author}{Xu, C.}, \bibinfo{year}{2022}.
\newblock \bibinfo{title}{{SimMatch}: Semi-supervised learning with similarity
  matching}, in: \bibinfo{booktitle}{IEEE/CVF Conference on Computer Vision and
  Pattern Recognition (CVPR)}, pp. \bibinfo{pages}{14471--14481}.
\bibitem[{Zoph et~al.(2020)Zoph, Ghiasi, Lin, Cui, Liu, Cubuk and
  Le}]{zoph2020rethinking}
\bibinfo{author}{Zoph, B.}, \bibinfo{author}{Ghiasi, G.}, \bibinfo{author}{Lin,
  T.Y.}, \bibinfo{author}{Cui, Y.}, \bibinfo{author}{Liu, H.},
  \bibinfo{author}{Cubuk, E.D.}, \bibinfo{author}{Le, Q.V.},
  \bibinfo{year}{2020}.
\newblock \bibinfo{title}{Rethinking pre-training and self-training}, in:
  \bibinfo{booktitle}{Advances in Neural Information Processing Systems
  (NeurIPS)}, pp. \bibinfo{pages}{3833--3845}.

\end{thebibliography}
